%% file: main.tex
\input{preamble.tex}

\begin{document}
\input{titlepage.tex}
\input{preface.tex}
\renewcommand{\contentsname}{Table of Contents}
\setcounter{tocdepth}{2}
\tableofcontents
\clearpage
\input{ch00.tex}
\input{body.tex}

\clearpage
\addcontentsline{toc}{chapter}{Bibliography}
\nocite{*}
\bibliographystyle{unsrt}
\bibliography{references}
\end{document}

%% file: preamble.tex
\documentclass[12pt,a4paper,openany]{book}
\usepackage[T1]{fontenc}
\usepackage[utf8]{inputenc}
\usepackage{lmodern}
\usepackage[english]{babel}

\usepackage[table]{xcolor}
\usepackage{amsmath,amssymb,amsthm}
\usepackage{bm}
\usepackage{mathtools}
\usepackage{graphicx}
\usepackage{booktabs}
\usepackage{multirow}
\usepackage{array}
\usepackage{longtable}
\usepackage{enumitem}
\usepackage[hidelinks]{hyperref}
\usepackage{listings}
\usepackage{fvextra}
\usepackage{needspace}
\usepackage{adjustbox}
\usepackage{fancyhdr}
\usepackage{titlesec}
\usepackage{tikz}
\usepackage{pgfplots}
\pgfplotsset{compat=1.18}
\usepackage{microtype}
\usepackage{geometry}
\usepackage{tcolorbox}
\usepackage{fontawesome5}
\usetikzlibrary{positioning,shadows,pgfplots.groupplots,arrows.meta,calc,shapes.geometric,fit,backgrounds,decorations.pathreplacing,patterns}
\usepackage{float}
\tcbuselibrary{skins,breakable}
\tcbset{before upper=\setlength{\parindent}{0pt}, after upper=\ignorespacesafterend}

\usepackage[numbers,sort&compress]{natbib}

\providecommand{\Z}{\mathbb{R}}
\providecommand{\PN}{P_n}
\providecommand{\dd}{\mathrm{d}}
\providecommand{\E}{\mathbb{E}}
\providecommand{\lr}[1]{#1}

\newenvironment{latin}{}{}
\providecommand{\figcap}[1]{\caption{#1}}

\DeclareMathOperator{\softmax}{softmax}

\fvset{breaklines=true,breakanywhere=true,fontsize=\small}
\RecustomVerbatimEnvironment{verbatim}{Verbatim}{breaklines=true,breakanywhere=true,fontsize=\small}

\definecolor{ink}{HTML}{0A0A0A}
\definecolor{paper}{HTML}{FAFAFA}
\definecolor{cream}{HTML}{FFF8E7}
\definecolor{yellow}{HTML}{FFD93D}
\definecolor{pink}{HTML}{FF6B9D}
\definecolor{cyan}{HTML}{4ECDC4}
\definecolor{purple}{HTML}{A78BFA}
\definecolor{purpleD}{HTML}{8B5CF6}
\definecolor{orange}{HTML}{FF8C42}
\definecolor{lime}{HTML}{A3E635}
\definecolor{blue}{HTML}{60A5FA}
\definecolor{red}{HTML}{FF5C5C}
\definecolor{coral}{HTML}{FF7F50}
\definecolor{lavender}{HTML}{C4B5FD}
\definecolor{cPos}{HTML}{1B9E77}
\definecolor{cNeg}{HTML}{D95F02}
\definecolor{cCtr}{HTML}{7570B3}
\definecolor{cBlue}{HTML}{2C6FBB}
\definecolor{cGray}{HTML}{666666}

\tcbset{
  coltext=ink,
  fontupper=\normalfont\color{ink},
  before upper={\setlength{\parindent}{0pt}\color{ink}},
  fonttitle=\bfseries\normalsize,
}

\newtcolorbox{thmbox}[1][]{brutal={pink!25}{pink}{Theorem / Key Result}{circle-notch},#1}
\newtcolorbox{exbox}[1][]{brutal={lime!30}{lime}{Example}{pen},#1}
\newtcolorbox{qbox}[2][]{brutal={lavender!40}{purple}{#2}{question-circle},#1}

\tcbset{
  brutal/.style n args={4}{
    enhanced, breakable,
    colback=#1,
    colframe=ink,
    boxrule=2pt,
    arc=0pt, outer arc=0pt,
    left=14pt, right=14pt, top=18pt, bottom=12pt,
    before skip=18pt, after skip=14pt,
    title={\textcolor{ink}{\faIcon{#4}}\;\;#3},
    fonttitle=\bfseries\normalsize, coltitle=ink, coltext=ink,
    fontupper=\normalfont\color{ink},
    toptitle=4pt, bottomtitle=4pt, lefttitle=12pt, righttitle=12pt,
    attach boxed title to top right={yshift=-3.4mm,xshift=-9mm},
    varwidth boxed title=0.86\textwidth,
    boxed title style={
      colback=#2,
      colframe=ink,
      arc=0pt, outer arc=0pt,
      boxrule=2pt,
      drop shadow={shadow xshift=2pt, shadow yshift=-2pt, ink, opacity=1},
    },
    borderline east={6pt}{0pt}{color=#2},
    borderline west={2pt}{0pt}{color=ink},
    drop shadow={shadow xshift=4pt, shadow yshift=-4pt, ink, opacity=1},
  }
}

\newtcolorbox{keybox}{brutal={yellow}{yellow}{Key Point}{key}}
\newtcolorbox{warnbox}{brutal={orange!30}{orange}{Warning}{exclamation-triangle}}
\newtcolorbox{examplebox}{brutal={lime!30}{lime}{Example}{pen}}
\newtcolorbox{comparebox}{brutal={lavender!40}{purple}{Important Difference}{balance-scale}}
\newtcolorbox{notebox}{brutal={cyan!25}{cyan}{Note}{lightbulb}}
\newtcolorbox{formulabox}{brutal={yellow!40}{orange}{Key Formula}{calculator}}
\newtcolorbox{defbox}{brutal={blue!25}{blue}{Definition}{book}}
\newtcolorbox{summarybox}{brutal={purple!20}{purpleD}{Summary}{clipboard-list}}
\newtcolorbox{mistakebox}{brutal={red!20}{red}{Common Mistake}{times-circle}}
\newtcolorbox{theorembox}{brutal={pink!25}{pink}{Theorem}{circle-notch}}
\newtcolorbox{solutionbox}{brutal={cyan!30}{cyan}{Answer}{check}}

\titleformat{\chapter}[display]
  {\bfseries\Huge\color{ink}}
  {\begin{tikzpicture}[baseline=(t.base)]
     \node[fill=yellow,draw=ink,line width=2pt,
           inner sep=10pt,font=\bfseries\Large,text=ink,
           drop shadow={shadow xshift=3pt,shadow yshift=-3pt,ink,opacity=1}]
           (t) {\thechapter};
   \end{tikzpicture}}
  {18pt}
  {\Huge\color{ink}\bfseries}

\titleformat{\section}
  {\Large\bfseries\color{ink}}
  {\colorbox{cyan}{\color{ink}\bfseries\;\thesection\;}}
  {0.8em}{}

\titleformat{\subsection}
  {\large\bfseries\color{ink}}
  {\colorbox{lime}{\color{ink}\bfseries\;\thesubsection\;}}
  {0.6em}{}

\renewcommand{\headrulewidth}{2pt}
\renewcommand{\headrule}{%
  \hbox to\headwidth{\color{ink}\leaders\hrule height \headrulewidth\hfill}%
}

\makeatletter
\renewcommand{\fnum@lstlisting}{}
\makeatother

\renewcommand{\thesection}{\arabic{section}}

\definecolor{textblue}{HTML}{1D4ED8}
\definecolor{textgreen}{HTML}{15803D}
\definecolor{textorange}{HTML}{C2410C}
\definecolor{textpink}{HTML}{BE185D}
\definecolor{textpurple}{HTML}{6D28D9}
\definecolor{textred}{HTML}{B91C1C}

\newtcolorbox{plainbox}[2]{
  enhanced, breakable,
  colback=#1, colframe=ink, coltext=ink, fontupper=\normalfont\color{ink},
  boxrule=2pt, arc=0pt, outer arc=0pt,
  left=14pt, right=14pt, top=10pt, bottom=10pt,
  before skip=16pt, after skip=14pt,
  borderline east={6pt}{0pt}{color=#2},
  borderline west={2pt}{0pt}{color=ink},
  drop shadow={shadow xshift=4pt, shadow yshift=-4pt, ink, opacity=1},
}

\newtcolorbox{pseudobox}{
  enhanced, breakable,
  colback=ink, colframe=ink, coltext=lime, boxrule=2pt, arc=0pt, outer arc=0pt,
  left=12pt, right=12pt, top=10pt, bottom=10pt,
  before skip=16pt, after skip=14pt,
  fontupper=\small,
  drop shadow={shadow xshift=4pt, shadow yshift=-4pt, ink, opacity=1},
}

\newcommand{\persc}[1]{\mbox{\normalfont\scriptsize\color{gray}#1}}

\newtcolorbox{archbox}{
  enhanced, breakable,
  colback=orange!15, colframe=ink, coltext=ink, boxrule=2pt, arc=0pt, outer arc=0pt,
  left=12pt, right=12pt, top=10pt, bottom=10pt,
  before skip=16pt, after skip=14pt,
  fontupper=\ttfamily\small,
  drop shadow={shadow xshift=4pt, shadow yshift=-4pt, ink, opacity=1},
}

%% file: titlepage.tex
\begin{titlepage}
\centering
\hyphenpenalty=10000 \exhyphenpenalty=10000
\vspace*{0cm}

\begin{tcolorbox}[enhanced, center, width=0.94\textwidth,
  colback=yellow, colframe=ink, boxrule=3pt, arc=0pt, outer arc=0pt,
  coltext=ink, halign=center,
  top=0.9cm, bottom=0.9cm, left=1cm, right=1cm,
  drop shadow={shadow xshift=8pt, shadow yshift=-8pt, ink, opacity=1}]
{\fontsize{24}{30}\selectfont\bfseries Large Language Models\par}
\vspace{0.35cm}
{\fontsize{13}{18}\selectfont\itshape Lecture Notes\par}
\end{tcolorbox}

\vspace{1.2cm}
 
{\large\bfseries Instructor: Milad Vazan\par}
\vspace{0.4cm}
{\normalsize Department of Computer and Data Science, Faculty of Mathematical Science, Shahid Beheshti University, Tehran, Iran\par}
\vspace{0.4cm}
{\normalsize Fall Semester, 2026--2027\par}
 
\vfill
\end{titlepage}

%% file: preface.tex
\chapter*{Preface}
\addcontentsline{toc}{chapter}{Preface}
\markboth{Preface}{Preface}

This book grew out of the lecture notes for the course \emph{Large Language Models}, an undergraduate course offered in the Department of Computer and Data Science, Faculty of Mathematical Science, Shahid Beheshti University, Tehran, Iran. Because the notes ended up covering a large amount of material, I decided to turn them into a book.

The book is an engineering-oriented introduction to large language models (LLMs) and agentic AI. Because the primary goal is to cover a broad range of concepts so that students become familiar with the field, some topics are not explained in full depth, and readers are expected to consult the cited references for further detail.

\bigskip
\noindent\textbf{About this English edition.} The original version of this book is in Persian. This English edition was translated automatically from the Persian original by Claude (Anthropic). If you notice any errors, please report them by email to \href{mailto:m_vazan@sbu.ac.ir}{\texttt{m\_vazan@sbu.ac.ir}}.

\clearpage

%% file: ch00.tex
\chapter*{Introduction}
\addcontentsline{toc}{chapter}{Introduction}

\begin{tcolorbox}[brutal={cyan!25}{cyan}{Purpose and Vision of the Book}{info-circle}]
This book has been written to build a coherent, deep, and engineering-oriented understanding of large language models and modern artificial intelligence systems. Its goal is not merely to introduce a few tools or to teach how to write a few prompts for a language model. Rather, it aims to enable the reader to move from the level of mathematics and learning mechanisms, through the level of software architecture, knowledge retrieval, agent design, and multi-agent coordination, up to the evaluation of the final system, and at each level to know which problem is being solved, which assumptions are in play, which limitations remain, and how the quality of the solution should be measured.
\end{tcolorbox}

\section*{Why Do We Need a Unified Perspective?}
\addcontentsline{toc}{section}{Why Do We Need a Unified Perspective?}

Contemporary artificial intelligence cannot be explained solely by knowing a single algorithm or a single family of models. A practical system may simultaneously use a neural network, vector representations, a language model, a database, a search engine, software tools, memory, access control, and evaluation mechanisms. In such a system, output quality is not merely a function of the model's capability; data quality, the way text is chunked, retrieval design, context management, the reliability of tools, error handling, and even the interfaces between components all affect the result.

For example, if a research assistant gives an incorrect answer, the source of the error is not necessarily the language model itself. The relevant document may not have been found during retrieval; the retrieved chunk may be incomplete; the ranker may have placed an irrelevant document higher; the source text may not have fit in the context window; the model may have misinterpreted the instruction; or the search tool may have returned stale data. Reliable engineering requires breaking this chain down into measurable components.

On the other hand, a language model by itself is usually not a complete executable system. A model can generate text, perform classification, suggest code, or produce a probabilistic plan; but to read a file, search live, execute code, record a result, or change the state of a system, it needs tools and permissions. When the model is placed in a loop in which it observes, decides, acts, and receives feedback, we are dealing with an agentic architecture. When several agents with different roles and capabilities interact to reach a common goal, the problem extends into the domain of multi-agent systems.

Therefore, the path of this book deliberately begins with mathematical and computational foundations and gradually arrives at the design of composite systems. This ordering helps ensure that advanced concepts are not seen as a collection of disconnected terms; each concept rests on the shoulders of the preceding ones.

\section*{Conceptual Map and Learning Path}
\addcontentsline{toc}{section}{Conceptual Map and Learning Path}

The structure of the book can be summarized in six continuous layers:

\begin{enumerate}[label=\textbf{Layer \arabic*:},leftmargin=*,itemsep=5pt]
\item \textbf{Foundations of learning and representation:} neural networks, loss functions, gradients, embeddings, and tokenization. In this layer we learn how data is converted into a numerical representation and how a model tunes its parameters through optimization.
\item \textbf{Language model architecture:} the \lr{Attention} mechanism, the \lr{Transformer} architecture, prediction heads, decoding, and token-by-token generation. This part explains how a language model processes contextual dependencies and computes the probability distribution of the next token.
\item \textbf{Behavior and limitations of \lr{LLM}s:} capabilities, limitations, hallucination, the context window, instruction following, and methods for improving behavior. At this stage we distinguish between the statistical ability of a model and a guarantee of correctness or system dependability.
\item \textbf{Knowledge engineering and retrieval:} vector databases, \lr{RAG}, retrieval methods, ranking, query rewriting, and evaluation. This layer focuses on connecting generated answers to external, traceable evidence.
\item \textbf{Model adaptation and optimization:} fine-tuning, \lr{LoRA}, knowledge distillation, and compression. These topics show when model behavior should be corrected by changing parameters or by transferring knowledge, and when an architectural solution is more appropriate.
\item \textbf{Agents and composite systems:} the intelligent agent, tool calling, connection protocols, agent design patterns, multi-agent systems, and memory. In this layer, the model is transformed from a producer of answers into a part of a controlled process of decision-making and action.
\end{enumerate}

These layers are not entirely independent. For instance, a research agent may use \lr{RAG} to find papers, a language model to extract claims, a coding tool to analyze data, and memory to keep track of the project's state. Hence, understanding agents without understanding models, retrieval, and tools is incomplete; just as understanding \lr{RAG} without grasping embeddings and ranking leads to poor engineering choices.

\section*{How Material Is Presented in Each Chapter}
\addcontentsline{toc}{section}{How Material Is Presented in Each Chapter}

Wherever possible, each topic is examined from four angles. First, a definition and conceptual intuition are given so that the problem and the motivation behind the method are clear. Second, a technical and mathematical formulation is presented, including notation, assumptions, relations, and computational complexity, wherever this formulation helps with a more precise understanding. Third, a numerical example or an executable scenario is provided to clarify the connection between the concept and the real behavior of the system. Fourth, limitations, common mistakes, and design considerations are examined so that the reader knows under what conditions a method is not suitable.

The sample code in this book plays a complementary role, not a substitute for conceptual explanation. A code snippet should clarify a specific problem, its inputs and outputs should be understandable, and if it depends on an external library or service, that dependency should be stated. Educational code is not necessarily ready for deployment in a production environment; for practical use, secret management, input validation, event logging, testing, access control, and failure handling must also be added.

Formulas, likewise, are not used to decorate the text. Every mathematical relation must define its variables and have a practical interpretation. If an approximation or a simplifying assumption is used, it should be clear under what conditions the result is valid. In topics such as in-context learning, approximate retrieval, or multi-agent coordination, the boundary between a theoretical result, an empirical observation, and an engineering rule of thumb is of particular importance.

\section*{Prerequisites and How to Use This Book}
\addcontentsline{toc}{section}{Prerequisites and How to Use This Book}

Basic familiarity with linear algebra, probability, derivatives, and Python programming is helpful; nevertheless, the foundational topics are reviewed in the opening chapters so that the reader can recover the necessary concepts within the text of the book. For effective study, it is recommended to read the chapters in order first, since many later chapters refer to earlier notation and ideas. The mathematical appendices are intended for readers who wish to follow the details of the derivations and calculations with greater care.

When studying the code, it is best to run each example in a separate environment and to record the versions of its dependencies. The output of a library or service may change with a change of version, model, settings, or data. Therefore, an executable example should be interpreted together with the tool version, the test input, and the success criterion, not as a guarantee of identical performance in all environments.

\section*{The Central Principle}
\addcontentsline{toc}{section}{The Central Principle}

The common thread running through all topics in the book is the transformation of data into representation, representation into prediction, prediction into decision, and decision into an evaluable action. In a neural network, the numerical representation of the input leads to a prediction; in a language model, the context is converted into a probability distribution over the next token; in \lr{RAG}, a query leads to a search for evidence and then to a grounded answer; and in an agent, observing the environment leads to the choice of a tool and an action. In a multi-agent system, these cycles are also distributed among several independent entities, and the problems of coordination, trust, and conflict resolution arise.

From this perspective, the success of a system does not depend merely on an answer ``seeming intelligent.'' A good system must interpret the goal correctly, use appropriate evidence, know its own limitations, control high-risk actions, report failures, and make evaluation and review possible. It is hoped that this book will provide the reader with the conceptual and technical tools needed to design such systems.

\clearpage

%% file: body.tex
\part{Pre-requisite}
\chapter{Comprehensive Review of Neural Networks}

\begin{tcolorbox}[brutal={cyan!25}{cyan}{About This Chapter}{info-circle}]
This chapter is meant to become the most complete resource you need for understanding the \textcolor{textblue}{feedforward neural network (\lr{Feedforward})} and the \textcolor{textblue}{multilayer perceptron (\lr{MLP})}, so that when you later enter the world of the \lr{Transformer} and large language models, no formula will look foreign to you. Every concept is first introduced through a simple, intuitive mental picture, then its full and exact mathematics is unfolded, and finally it is tested against a real numerical example.

\end{tcolorbox}

\section*{Chapter Preface}
\addcontentsline{toc}{section}{Chapter Preface}

Suppose you want to learn to drive. No good instructor would seat you directly behind the wheel of a Formula 1 race car. First you need to understand how the gas and brake pedals work, what a gear is, and why the car turns to one side when you turn the steering wheel. Learning large language models (\lr{LLM}s) is exactly the same. Architectures such as \lr{GPT} look astonishing and complicated from the outside, as if they were magical black boxes that produce text. But if we open up their layers, at the core of each of their computational blocks we see exactly the components that we will examine one by one and with full care in this chapter: simple neurons, matrix multiplications, activation functions, loss functions, and a feedback algorithm called \lr{Backpropagation} that allows the network to ``learn a lesson'' from its mistakes.

\needspace{9\baselineskip}
\section{Historical and Conceptual Introduction}

\needspace{6\baselineskip}
\subsection{Why Neural Networks at All?}

\begin{tcolorbox}[brutal={cyan!25}{cyan}{A Simple Analogy}{info-circle}]
Suppose you want to teach a computer how to tell a cat from a dog in a photograph. The traditional approach was for a programmer to sit down and write hundreds of hand-made rules: ``If the ears are pointed and the distance between the eyes is less than \lr{X} pixels, it is probably a cat.'' The problem is that the real world has infinitely many exceptions: lighting, camera angle, the animal's breed, partial occlusion in the image, and writing rules for all of these cases is practically impossible. The neural network turns this problem upside down: instead of us writing the rules, we show the machine thousands of examples and let it \textcolor{textgreen}{extract the rules from the data on its own}.

\end{tcolorbox}

Before neural networks, artificial intelligence systems were mainly based on hand-written rules (\lr{Rule-Based}) or simple statistical models such as linear regression. The fundamental problem with these approaches was their inability to learn \textbf{hierarchical representations (\lr{Hierarchical Representations})} from complex data such as images, audio, and text. A simple linear model can draw a straight line or a plane in feature space, but the real world, face recognition, language translation, understanding the sentiment of a sentence, is not separable by straight lines. This is where the artificial neural network (\lr{Artificial Neural Network}, or \lr{ANN} for short) enters the picture.

An artificial neural network is a computational model that, by combining simple computational units (neurons) in successive layers, is able to learn very complex, nonlinear functions. The interesting point is that each neuron on its own does something very simple, something like a small calculator that adds up a few numbers and makes a simple decision; but when we place millions or billions of such neurons side by side in interconnected layers, an emergent behavior (\lr{Emergent Behavior}) takes shape that can compose poetry, write code, and answer complex questions.

\begin{tcolorbox}[brutal={yellow!40}{yellow}{A Tip for Better Understanding}{lightbulb}]
Whenever you feel the mathematics in this chapter has become complicated, come back to this sentence: \textcolor{textblue}{\bfseries ``A neural network is just a long chain of simple multiplications and additions that finally passes through a nonlinear function.''} All of the apparent complexity arises from repeating these same simple operations at a very large scale.

\end{tcolorbox}

\needspace{6\baselineskip}
\subsection{A Historical Review: A Journey of Seventy Years}

The story of neural networks is a story of ups and downs; they went through two ``AI Winters'' (\lr{AI Winter}), that is, two periods in which the scientific community almost entirely gave up on this idea, and both times it was revived by a conceptual leap.

{\small\setlength{\tabcolsep}{4pt}\arrayrulecolor{ink}\setlength{\arrayrulewidth}{1pt}\rowcolors{2}{cream}{white}
\begin{longtable}{|p{\dimexpr 0.0985\linewidth-2\tabcolsep-\arrayrulewidth\relax}|p{\dimexpr 0.4433\linewidth-2\tabcolsep-\arrayrulewidth\relax}|p{\dimexpr 0.4433\linewidth-2\tabcolsep-\arrayrulewidth\relax}|}
\hline
\rowcolor{ink}\textcolor{paper}{\textbf{Year}} & \textcolor{paper}{\textbf{Event}} & \textcolor{paper}{\textbf{Significance}} \\ \hline
\endfirsthead
\hline
\rowcolor{ink}\textcolor{paper}{\textbf{Year}} & \textcolor{paper}{\textbf{Event}} & \textcolor{paper}{\textbf{Significance}} \\ \hline
\endhead
1943 & McCulloch and Pitts presented the first mathematical model of a neuron & The first time a biological neuron was described by an equation \\ \hline
1958 & Rosenblatt introduced the perceptron & The first real, implementable learning algorithm \\ \hline
1969 & Minsky and Papert proved the limitations of the single-layer perceptron (the \lr{XOR} problem) & Start of the first AI winter; research funding in this field dropped sharply \\ \hline
1986 & Rumelhart, Hinton, and Williams made the \lr{Backpropagation} algorithm widely known and practical & The solution to the \lr{XOR} problem: by adding a hidden layer and an efficient learning algorithm \\ \hline
1989 & The Universal Approximation Theorem (\lr{Universal Approximation Theorem}) was proved & A solid theoretical foundation for why multilayer networks work in principle \\ \hline
2012 & Deep networks (\lr{Deep Learning}) entered their golden age with \lr{AlexNet} & The combination of big data + \lr{GPU}s + deep architectures brought about the computer vision revolution \\ \hline
2017 & The \lr{Transformer} architecture was introduced & The starting point of today's large language models such as \lr{GPT} \\ \hline
\end{longtable}
}

\begin{tcolorbox}[brutal={lavender!40}{purple}{An Interesting Historical Note}{pen}]
Between 1969 (the proof of the \lr{XOR} limitation) and 1986 (the \lr{Backpropagation} solution), it took about \textcolor{textpurple}{seventeen years} for the scientific community to trust neural networks again. This shows that sometimes a simple mathematical limitation (such as the inability to solve \lr{XOR}) can halt the course of an entire scientific field for years, until a seemingly simple idea (adding a hidden layer) transforms everything.

\end{tcolorbox}

A very important point that you should make clear to yourself right from the start is this: although the \lr{Transformer} has new mechanisms such as \lr{Self-Attention}, its computational core still consists of \lr{Feedforward} layers, activation functions (especially \lr{GELU}), \lr{Backpropagation}, and the \lr{Adam} optimizer, exactly the concepts that are examined deeply and from the ground up in this chapter. In other words, by the time you finish this chapter, you will already have about 70\% of the mathematical knowledge needed to understand a large language model in your pocket.

\needspace{9\baselineskip}
\section{The Artificial Neuron and the Simple Perceptron}

\needspace{6\baselineskip}
\subsection{Biological Inspiration: From Brain to Equation}

\begin{tcolorbox}[brutal={cyan!25}{cyan}{A Look at the Real Brain}{info-circle}]
The human brain consists of about 86 billion biological neurons, each of which is made of three main parts: \textcolor{textblue}{dendrites} (input branches that receive signals from other neurons), the \textcolor{textblue}{cell body} (where signals are collected and processed), and the \textcolor{textblue}{axon} (the output fiber that ``fires'' when the signal reaches a certain threshold and sends the signal on to subsequent neurons). The artificial neuron is a drastically simplified mathematical abstraction of this very process, and it must be emphasized that this resemblance was merely an early inspiration, not an accurate biological model; today's artificial neuron is, in terms of computational complexity, very far from a real brain neuron.

\end{tcolorbox}

\needspace{6\baselineskip}
\subsection{Mathematical Formulation of the Artificial Neuron}

An artificial neuron acts exactly like a small polling booth: it receives several input ``votes'' (each with a different importance weight), sums them up, and based on the total, produces an output decision. In mathematical terms: it receives the input vector $\mathbf{x} = [x_1, x_2, \dots, x_n]^T$, multiplies each component by its corresponding weight, sums them, adds a bias, and passes the result through an activation function:

\[
z = \sum_{i=1}^{n} w_i x_i + b = \mathbf{w}^T\mathbf{x} + b
\]

\[
a = f(z)
\]

where:

\begin{plainbox}{blue!15}{blue}
\begin{itemize}
\item \textcolor{textblue}{$\mathbf{w} = [w_1,\dots,w_n]^T$}: the weight vector (the learnable parameters); these are the very things that change during training
\item \textcolor{textblue}{$b$}: the bias (\lr{Bias}), a free parameter that makes it possible to shift the decision boundary
\item \textcolor{textblue}{$f$}: the (nonlinear) activation function, the main hero of Section 5 of this chapter
\item \textcolor{textblue}{$z$}: the linear output (\lr{Pre-activation}), the quantity that has not yet passed through the nonlinear filter
\item \textcolor{textblue}{$a$}: the final output of the neuron (\lr{Activation}), the quantity that is sent on to the next layer
\end{itemize}

\end{plainbox}

\textbf{What is the geometric role of the bias?} This is a question that many newcomers struggle with. Imagine you want to separate two groups of points in the plane with a straight line. If you were only allowed to rotate the line about the origin (that is, without a bias), you would always be limited: the line would always have to pass through the point $(0,0)$. The bias removes this restriction and lets the line be placed freely anywhere in the plane. Mathematically, the bias can be regarded as the weight of a constant input $x_0=1$:

\[
z = \sum_{i=0}^{n} w_i x_i, \quad x_0 = 1, \quad w_0 = b
\]

\begin{tcolorbox}[brutal={yellow!40}{yellow}{Implementation Tip}{lightbulb}]
This rewriting (defining the bias as an extra weight for the constant input 1) is very useful in vectorized implementations, because it means you no longer have to handle the bias separately in code; everything is folded into a single matrix multiplication.

\end{tcolorbox}

\needspace{6\baselineskip}
\subsection{The Simple Perceptron (\lr{Rosenblatt Perceptron})}

In the classical perceptron, introduced by Frank Rosenblatt in 1958, the activation function is a very simple step function (\lr{Step Function}), exactly like a light switch: either fully on (1) or fully off (0), with no intermediate state:

\[
f(z) =
\begin{cases}
1 & z \geq 0 \\
0 & z < 0
\end{cases}
\]

\needspace{4\baselineskip}
\subsubsection{The Perceptron Learning Rule: How Does It Learn from a Mistake?}

The perceptron learning rule is one of the most beautiful and simplest ideas in the history of artificial intelligence. Imagine a student who, each time he gives a wrong answer, slightly corrects his behavior in the right direction. For each training sample $(\mathbf{x}^{(i)}, y^{(i)})$:

\[
w_j \leftarrow w_j + \eta\left(y^{(i)} - \hat{y}^{(i)}\right)x_j^{(i)}, \qquad j = 1,\dots,n
\]

\[
b \leftarrow b + \eta\left(y^{(i)} - \hat{y}^{(i)}\right)
\]

\textbf{An analysis of this rule in plain language:}

\begin{plainbox}{lime!20}{lime}
\begin{itemize}
\item If the prediction is correct ($y=\hat{y}$), the difference $y-\hat y$ is zero and no change occurs in the weights: ``if something is right, don't touch it.''
\item If $y=1$ and $\hat{y}=0$ (that is, the model should have predicted positive but did not), the weights change in the direction that increases $z$: ``next time, lean more toward positive.''
\item If $y=0$ and $\hat{y}=1$, the weights change in the direction that decreases $z$: ``next time, lean less toward positive.''
\end{itemize}

\end{plainbox}

\needspace{4\baselineskip}
\subsubsection{A Complete Numerical Example (the \lr{AND} Logic Gate)}

Let us try this rule by hand on a real example; this will help you not just to ``see'' the formulas above but actually to ``feel'' them. Suppose we want the perceptron to learn the logical function \lr{AND}; that is, the output should be 1 only when both inputs are 1:

{\small\setlength{\tabcolsep}{4pt}\arrayrulecolor{ink}\setlength{\arrayrulewidth}{1pt}\rowcolors{2}{cream}{white}
\begin{longtable}{|p{\dimexpr 0.3283\linewidth-2\tabcolsep-\arrayrulewidth\relax}|p{\dimexpr 0.3283\linewidth-2\tabcolsep-\arrayrulewidth\relax}|p{\dimexpr 0.3283\linewidth-2\tabcolsep-\arrayrulewidth\relax}|}
\hline
\rowcolor{ink}\textcolor{paper}{\textbf{$x_1$}} & \textcolor{paper}{\textbf{$x_2$}} & \textcolor{paper}{\textbf{$y$}} \\ \hline
\endfirsthead
\hline
\rowcolor{ink}\textcolor{paper}{\textbf{$x_1$}} & \textcolor{paper}{\textbf{$x_2$}} & \textcolor{paper}{\textbf{$y$}} \\ \hline
\endhead
0 & 0 & 0 \\ \hline
0 & 1 & 0 \\ \hline
1 & 0 & 0 \\ \hline
1 & 1 & 1 \\ \hline
\end{longtable}
}

Initialization: $w_1=0, w_2=0, b=0$, learning rate $\eta=0.1$ (that is, each time we compensate for only 10\% of the error: cautious, small steps).

\begin{tcolorbox}[brutal={lavender!40}{purple}{Follow Step by Step}{pen}]
Next, we show the four samples of the table above to the perceptron one by one and see how the weights change.

\end{tcolorbox}

\textbf{\lr{Epoch} 1, first sample} $(x_1,x_2,y)=(0,0,0)$:

\[
z = 0\cdot0 + 0\cdot0 + 0 = 0 \Rightarrow \hat{y}=1 \text{ (since } z\geq 0\text{)}
\]

Error: $y-\hat{y} = 0-1=-1$

\[
w_1 \leftarrow 0 + 0.1(-1)(0) = 0,\quad w_2 \leftarrow 0,\quad b \leftarrow 0+0.1(-1) = -0.1
\]

\textbf{Second sample} $(0,1,0)$:

\[
z = 0(0)+0(1)+(-0.1) = -0.1 \Rightarrow \hat{y}=0 \text{ (correct)}
\]

No change occurs, because the model predicted correctly.

\textbf{Third sample} $(1,0,0)$: similarly, $z=-0.1 \Rightarrow \hat{y}=0$ (correct), no change.

\textbf{Fourth sample} $(1,1,1)$:

\[
z = 0(1)+0(1)+(-0.1) = -0.1 \Rightarrow \hat{y}=0
\]

Error: $1-0=1$

\[
w_1 \leftarrow 0+0.1(1)(1)=0.1,\quad w_2\leftarrow 0.1,\quad b\leftarrow -0.1+0.1(1)=0
\]

This process is repeated for several more \lr{epoch}s until the weights converge (for example, to approximate values such as $w_1=0.2, w_2=0.1, b=-0.2$, which correctly implements \lr{AND}; you can check for yourself that for all four rows of the table these weights give the correct answer).

\begin{tcolorbox}[brutal={lime!30}{lime}{Mathematical Guarantee of Convergence}{check}]
The \textcolor{textgreen}{perceptron convergence theorem} guarantees that if the data are linearly separable (that is, a straight line or hyperplane can completely separate the two classes), this algorithm will certainly converge in a finite number of steps; not approximately, but with one hundred percent mathematical certainty.

\end{tcolorbox}

\needspace{4\baselineskip}
\subsubsection{Proof of the Fundamental Limitation: Why Can't the Perceptron Learn \lr{XOR}?}

\begin{tcolorbox}[brutal={orange!30}{orange}{This Is Where History Changed}{exclamation-triangle}]
The limitation we are about to prove is what caused the first ``AI winter'' in 1969. So follow it carefully; this is not just a mathematical exercise but a historical turning point.

\end{tcolorbox}

The \lr{XOR} (or exclusive \lr{OR}) table is defined as follows: the output is 1 if and only if exactly one of the two inputs is 1:

{\small\setlength{\tabcolsep}{4pt}\arrayrulecolor{ink}\setlength{\arrayrulewidth}{1pt}\rowcolors{2}{cream}{white}
\begin{longtable}{|p{\dimexpr 0.3283\linewidth-2\tabcolsep-\arrayrulewidth\relax}|p{\dimexpr 0.3283\linewidth-2\tabcolsep-\arrayrulewidth\relax}|p{\dimexpr 0.3283\linewidth-2\tabcolsep-\arrayrulewidth\relax}|}
\hline
\rowcolor{ink}\textcolor{paper}{\textbf{$x_1$}} & \textcolor{paper}{\textbf{$x_2$}} & \textcolor{paper}{\textbf{$y$}} \\ \hline
\endfirsthead
\hline
\rowcolor{ink}\textcolor{paper}{\textbf{$x_1$}} & \textcolor{paper}{\textbf{$x_2$}} & \textcolor{paper}{\textbf{$y$}} \\ \hline
\endhead
0 & 0 & 0 \\ \hline
0 & 1 & 1 \\ \hline
1 & 0 & 1 \\ \hline
1 & 1 & 0 \\ \hline
\end{longtable}
}

If you plot these four points on the coordinate plane, you will notice that the points labeled 1 (namely $(0,1)$ and $(1,0)$) lie on one diagonal, and the points labeled 0 (namely $(0,0)$ and $(1,1)$) lie on the other diagonal. \textbf{No straight line can separate these two diagonals from each other}; this is a visual intuition, but let us prove it with precise mathematics and without any logical gap.

Suppose a perceptron with the linear decision boundary $w_1x_1+w_2x_2+b=0$ could separate \lr{XOR}. The following four conditions would have to hold simultaneously:

\[
\begin{aligned}
(0,0)\to 0 &\Rightarrow b<0\\
(0,1)\to 1 &\Rightarrow w_2+b\geq 0 \Rightarrow w_2 \geq -b > 0\\
(1,0)\to 1 &\Rightarrow w_1+b\geq 0 \Rightarrow w_1 \geq -b > 0\\
(1,1)\to 0 &\Rightarrow w_1+w_2+b<0
\end{aligned}
\]

But from the third and second relations: $w_1 > -b$ and $w_2 > -b$, so adding these two inequalities gives $w_1+w_2 > -2b$. From the first relation we know $b<0$, hence $-2b>-b>0$, therefore:

\[
w_1+w_2+b > -2b+b = -b > 0
\]

which is in direct and complete contradiction with the fourth condition ($w_1+w_2+b<0$).

\begin{tcolorbox}[brutal={red!20}{red}{The Definitive Conclusion}{exclamation-circle}]
This is a \textcolor{textred}{rigorous mathematical proof, without exception} that no straight line, with any combination of $w_1, w_2, b$, can separate the \lr{XOR} data. That is, \lr{XOR} is not linearly separable, and a single-layer perceptron, no matter how much it is trained, will never reach a perfect solution. This limitation was precisely what led to the development of the multilayer perceptron, which in the next section we will see solves this problem.

\end{tcolorbox}

\needspace{9\baselineskip}
\section{The Multilayer Perceptron (\lr{MLP}) and the Universal Approximation Theorem}

\needspace{6\baselineskip}
\subsection{Solving the \lr{XOR} Problem with One Hidden Layer}

\begin{tcolorbox}[brutal={lime!30}{lime}{The Seventeen-Year Solution}{check}]
By adding just \textcolor{textgreen}{one hidden layer with two neurons}, the problem that had stalled the scientific community for seventeen years is solved. This is one of the most beautiful examples in the history of science showing that sometimes the solution to a big problem is astonishingly simple; one just has to find it.

\end{tcolorbox}

The idea is this: instead of trying to separate \lr{XOR} with a single straight line, we first map the data with two separate straight lines (two hidden neurons) into a new space, one in which the problem is no longer linearly inseparable. A famous and concrete solution:

Hidden neuron 1 (like \lr{OR}, i.e., ``is at least one of the inputs on?''): $h_1 = f(1\cdot x_1 + 1\cdot x_2 - 0.5)$

Hidden neuron 2 (like \lr{NAND}, i.e., ``is at least one of the inputs off?''): $h_2 = f(-1\cdot x_1 -1\cdot x_2 + 1.5)$

Output (like \lr{AND} on $h_1$ and $h_2$, i.e., ``do both of these conditions hold?''): $\hat{y} = f(1\cdot h_1 + 1\cdot h_2 - 1.5)$

Let us actually compute this for two cases to make sure it really works:

Check for $(1,1)$: $h_1=f(1.5)=1$ (since at least one is on), $h_2=f(-0.5)=0$ (since both are on, \lr{NAND} must be zero), $\hat{y}=f(1+0-1.5)=f(-0.5)=0$ $\checkmark$ (since \lr{XOR}(1,1)=0, exactly what we wanted)

Check for $(1,0)$: $h_1=f(0.5)=1$, $h_2=f(0.5)=1$, $\hat{y}=f(1+1-1.5)=f(0.5)=1$ $\checkmark$ (since \lr{XOR}(1,0)=1)

\begin{tcolorbox}[brutal={yellow!40}{yellow}{Intuition for Why It Worked}{lightbulb}]
By combining \lr{OR} and \lr{NAND} and then applying \lr{AND} to their results, we are in effect saying: ``the output is 1 if at least one of the inputs is on \textcolor{textblue}{\bfseries and} the two are not both on at once,'' which is exactly the definition of \lr{XOR}! This example shows concretely why \textcolor{textpurple}{depth} (adding a hidden layer) gives the network greater expressive power (\lr{Expressive Power}): each hidden layer carries the problem into a new space in which solving it becomes easier.

\end{tcolorbox}

\needspace{6\baselineskip}
\subsection{The General Architecture of an \lr{MLP}}

A multilayer perceptron (\lr{Multi-Layer Perceptron}) consists of $L$ layers (we usually count the input layer as layer zero and do not include it in $L$). You can imagine this as a factory production line: raw material (the input data) is passed from one station to the next, at each station a specific transformation is applied to it, and at the end a final product (the prediction) is delivered:

\[
\mathbf{a}^{[0]} = \mathbf{x} \in \mathbb{R}^{n_0}
\]

\[
\mathbf{z}^{[l]} = \mathbf{W}^{[l]}\mathbf{a}^{[l-1]} + \mathbf{b}^{[l]}, \qquad l=1,\dots,L
\]

\[
\mathbf{a}^{[l]} = g^{[l]}(\mathbf{z}^{[l]})
\]

\[
\hat{\mathbf{y}} = \mathbf{a}^{[L]}
\]

Matrix dimensions:

\[
\mathbf{W}^{[l]} \in \mathbb{R}^{n_l\times n_{l-1}}, \qquad \mathbf{b}^{[l]}\in\mathbb{R}^{n_l}
\]

where $n_l$ is the number of neurons in layer $l$.

\needspace{6\baselineskip}
\subsection{The Universal Approximation Theorem}

\begin{tcolorbox}[brutal={cyan!25}{cyan}{A Very Bold Claim}{info-circle}]
This theorem is one of the deepest and at the same time most encouraging theoretical results in the whole field of machine learning. In simple terms it says: \textcolor{textblue}{a neural network with only one hidden layer (but sufficiently wide) can approximate almost any conceivable continuous function, however complex, to arbitrary accuracy.} This means that, in theory, neural networks have no fundamental limitation on the kinds of problems they can solve.

\end{tcolorbox}

\textbf{Precise statement of the theorem (Cybenko's version, 1989):} Let $f$ be a continuous, non-constant, bounded, monotonic function (such as the \lr{Sigmoid}). Then for every continuous function $F: [0,1]^n \to \mathbb{R}$ and every $\epsilon>0$, there exists a neural network with \textbf{one hidden layer} and a finite number of neurons such that:

\[
\left|\sum_{i=1}^{N} v_i\, f(\mathbf{w}_i^T\mathbf{x}+b_i) - F(\mathbf{x})\right| < \epsilon \quad \forall \mathbf{x}\in[0,1]^n
\]

\begin{tcolorbox}[brutal={orange!30}{orange}{A Conceptual Trap, Be Careful!}{exclamation-triangle}]
Many people misunderstand this theorem and think ``so why are deep networks (with several layers) necessary? One layer is enough!'' This theorem only guarantees the \textcolor{textorange}{existence} of such a network, but it gives no guarantee about the following:

\begin{enumerate}
\item How many neurons are needed in that hidden layer? (It can be exponentially large; sometimes, for truly complex functions, millions of neurons are needed in a single layer)
\item Are these optimal weights even learnable by gradient descent from limited data?

For this reason, in practice, \textcolor{textorange}{deeper networks with fewer neurons per layer} are often more efficient than \textcolor{textorange}{shallow and very wide networks}; this is the central idea of deep learning (\lr{Deep Learning}).
\end{enumerate}

\end{tcolorbox}

\needspace{6\baselineskip}
\subsection{Counting the Parameters}

When large language models come up, we often hear numbers such as ``this model has 70 billion parameters.'' But where does this number come from? Exactly from the calculation we are about to learn. For an \lr{MLP} with layers $n_0, n_1, \dots, n_L$:

\[
\text{Total number of parameters} = \sum_{l=1}^{L}\left(n_{l-1}\cdot n_l + n_l\right)
\]

\textbf{A concrete example:} a network that is to classify handwritten images (such as the famous \lr{MNIST} dataset, images of $28\times28$ pixels), with the architecture input=784 (since $28\times28=784$), first hidden layer=128 neurons, second hidden layer=64 neurons, output=10 (the ten digits 0 to 9):

\[
(784\times128+128) + (128\times64+64) + (64\times10+10) = 100480+8256+650 = 109386
\]

\begin{tcolorbox}[brutal={lavender!40}{purple}{A Note on Scale}{pen}]
A small ``educational'' network like the example above has about \textcolor{textpurple}{109 thousand parameters}. A large language model such as \lr{GPT-3} has about \textcolor{textpurple}{175 billion parameters}, that is, roughly one million six hundred thousand times larger! But the mathematics behind both is exactly the simple formula we wrote above. Understanding this calculation is vital for \lr{LLM}s because it directly affects memory consumption (each parameter typically takes 2 to 4 bytes of memory) and computational cost.

\end{tcolorbox}

\needspace{9\baselineskip}
\section{Forward Propagation}

\begin{tcolorbox}[brutal={cyan!25}{cyan}{Take This Section Seriously}{info-circle}]
The numbers we compute in this section are exactly the same numbers we will return to in Section 7 (\lr{Backpropagation}). So if you follow this example carefully, understanding the backpropagation section will be much easier, because you will no longer be dealing with a black box but will know exactly where each number came from.

\end{tcolorbox}

\lr{Forward Propagation} is exactly what happens behind the scenes when we ``ask a question'' of an AI model: the input data enters the network, passes from layer to layer, and finally an output (a prediction) is produced, with no learning at this stage, only direct computation based on the network's current weights.

To understand this better, we will compute a very small network with architecture \textbf{2-2-1} (2 inputs, 2 hidden neurons, 1 output) in full.

\begin{plainbox}{lavender!30}{purple}
\textbf{Initial values of this example:}

\[
\mathbf{x} = \begin{bmatrix}0.5\\0.8\end{bmatrix}, \quad
\mathbf{W}^{[1]} = \begin{bmatrix}0.1 & 0.3\\0.2 & 0.4\end{bmatrix}, \quad
\mathbf{b}^{[1]} = \begin{bmatrix}0.1\\0.1\end{bmatrix}
\]

\[
\mathbf{W}^{[2]} = \begin{bmatrix}0.5 & 0.6\end{bmatrix}, \quad b^{[2]} = 0.2
\]

Hidden-layer activation function: \lr{Sigmoid}. Output activation function: \lr{Sigmoid} (binary classification problem). Target value: $y=1$

\end{plainbox}

\textbf{Step 1: Computing the hidden layer:}

The first thing the network does is multiply the input by the first-layer weights and add the bias:

\[
\mathbf{z}^{[1]} = \mathbf{W}^{[1]}\mathbf{x}+\mathbf{b}^{[1]} =
\begin{bmatrix}0.1(0.5)+0.3(0.8)+0.1\\0.2(0.5)+0.4(0.8)+0.1\end{bmatrix}=
\begin{bmatrix}0.29\\0.52\end{bmatrix}
\]

Then these raw values are passed through the \lr{Sigmoid} function to be squashed into the interval $(0,1)$:

\[
\mathbf{a}^{[1]} = \sigma(\mathbf{z}^{[1]}) = \begin{bmatrix}\sigma(0.29)\\\sigma(0.52)\end{bmatrix}=\begin{bmatrix}0.5719\\0.6271\end{bmatrix}
\]

(using $\sigma(z)=1/(1+e^{-z})$, a formula that we examine fully in Section 5.2)

\textbf{Step 2: Computing the output layer:}

Now the output of the hidden layer itself becomes the input of the next layer, exactly the repeating pattern that we saw in the general formula of Section 3.2:

\[
z^{[2]} = 0.5(0.5719)+0.6(0.6271)+0.2 = 0.2860+0.3763+0.2 = 0.8623
\]

\[
\hat{y}=a^{[2]}=\sigma(0.8623)=0.7030
\]

\textbf{Step 3: Computing the error (with \lr{Binary Cross-Entropy}):}

The final output of the network is $\hat y=0.7030$, whereas the true target was $y=1$. Here, using the binary cross-entropy loss function (which we explain fully in Section 6.4), we measure how wrong the network was:

\[
\mathcal{L} = -\left[y\log(\hat{y})+(1-y)\log(1-\hat{y})\right] = -\log(0.7030) = 0.3527
\]

\begin{tcolorbox}[brutal={lime!30}{lime}{Keep These Numbers}{check}]
These numerical values, $\mathbf{z}^{[1]}, \mathbf{a}^{[1]}, z^{[2]}, \hat y$ and $\mathcal{L}$, are exactly the ones we will use again in Section 7.5 for the step-by-step computation of \lr{Backpropagation}. I recommend that you write these numbers down on paper or bookmark this page (\lr{Bookmark}).

\end{tcolorbox}

\needspace{9\baselineskip}
\section{Activation Functions}

\begin{tcolorbox}[brutal={cyan!25}{cyan}{Why This Section Is the Heart of the Chapter}{info-circle}]
If we wanted to summarize this entire chapter in one sentence, it might be this: \textcolor{textblue}{activation functions are the only reason neural networks work at all.} Without them, no matter how many layers you add, the network would be mathematically no different from a simple linear model. In what follows, we first make this claim solid with a mathematical proof, and then examine the six common activation functions one by one, each with its own character, strengths, and weaknesses.

\end{tcolorbox}

\needspace{6\baselineskip}
\subsection{Why Do We Need a Nonlinear Activation Function at All?}

\textbf{Mathematical proof of the necessity of nonlinearity:} Suppose all activation functions are linear, that is, $g(z)=z$ (meaning no filter is applied to the output). Then for a two-layer network:

\[
\mathbf{a}^{[2]} = \mathbf{W}^{[2]}\left(\mathbf{W}^{[1]}\mathbf{x}+\mathbf{b}^{[1]}\right)+\mathbf{b}^{[2]} = \underbrace{\mathbf{W}^{[2]}\mathbf{W}^{[1]}}_{\mathbf{W}'}\mathbf{x}+\underbrace{\mathbf{W}^{[2]}\mathbf{b}^{[1]}+\mathbf{b}^{[2]}}_{\mathbf{b}'}
\]

which is itself just a simple linear transformation ($\mathbf{W}'\mathbf{x}+\mathbf{b}'$)!

\begin{tcolorbox}[brutal={red!20}{red}{The Catastrophic Consequence of This Assumption}{exclamation-circle}]
That is, regardless of the number of layers, even if you have 1000 layers!, the entire network is equivalent to \textcolor{textred}{just a single linear layer} and its expressive power is exactly equal to that of linear regression. All those millions of extra parameters effectively add no value, and in the end only a simple matrix $\mathbf{W}'$ remains. Therefore \textcolor{textred}{the nonlinearity of the activation function is the one and only reason that network depth is useful.}

\end{tcolorbox}

\needspace{6\baselineskip}
\subsection{\lr{Sigmoid}}

\[
\sigma(z) = \frac{1}{1+e^{-z}}
\]

The \lr{Sigmoid} can be pictured as a ``soft gate.'' Unlike an ordinary light switch that has only two states, on/off, the \lr{Sigmoid} creates a gradual and smooth transition between 0 and 1, like a light dimmer (\lr{Dimmer}) with which you can slowly turn the light up and down.

\textbf{Derivation of the derivative:}

\[
\sigma'(z) = \frac{d}{dz}\left[(1+e^{-z})^{-1}\right] = -(1+e^{-z})^{-2}\cdot(-e^{-z}) = \frac{e^{-z}}{(1+e^{-z})^2}
\]

By rewriting $e^{-z} = \frac{1}{\sigma(z)}-1 = \frac{1-\sigma(z)}{\sigma(z)}$:

\[
\sigma'(z) = \sigma(z)\cdot\frac{1-\sigma(z)}{\sigma(z)}\cdot\frac{1}{1} \cdot \sigma(z)= \sigma(z)(1-\sigma(z))
\]

\textbf{Qualitative behavior of this function:} an \lr{S}-shaped curve that goes from 0 (as $z\to-\infty$) to 1 (as $z\to+\infty$) and has the value 0.5 at $z=0$. Its derivative is a bell-shaped function with maximum 0.25 at $z=0$; that is, the function has its ``most sensitive'' behavior near zero, and the farther we move from zero, the much slower the change in output relative to the change in input becomes (a phenomenon called ``saturation,'' or \lr{Saturation}).

\begin{tcolorbox}[brutal={red!20}{red}{The Big Problem: Vanishing Gradients}{exclamation-circle}]
The maximum value of $\sigma'(z)$ is \textcolor{textred}{0.25} (at $z=0$). In a 10-layer network, according to the chain rule (which we will see fully in Section 7), the gradient of the first layer is proportional to the product of 10 numbers, each at most 0.25:

\[
\text{Maximum gradient} \approx (0.25)^{10} \approx 9.5\times10^{-7}
\]

That is, the gradient is virtually driven to zero and the early layers effectively do not learn. Put simply, imagine you want to relay a message to the last person through 10 people, each of whom hears only 25\% of the volume of the previous message; in the end practically nothing remains of the original message. This phenomenon is called the \textbf{vanishing gradient (\lr{Vanishing Gradient})} and was one of the biggest historical obstacles to training deep networks.

\end{tcolorbox}

\textbf{The second problem, non-zero-centered output:} because $\sigma(z)>0$ always (the output is never negative), the gradients of a layer's weights (which are proportional to $a^{[l-1]}$) always have the same sign. This makes the optimization path move in a slow zigzag, a little like wanting to go straight ahead but only being able to take diagonal steps forward-left or forward-right.

\begin{tcolorbox}[brutal={yellow!40}{yellow}{Where Do We Still Use \lr{Sigmoid}?}{lightbulb}]
Despite these limitations, \lr{Sigmoid} still has important uses: \textcolor{textblue}{the output layer in binary classification} (because the output can naturally be interpreted as a probability) and in the gates (\lr{Gates}) of some other architectures that are beyond the scope of this chapter.

\end{tcolorbox}

\needspace{6\baselineskip}
\subsection{\lr{Tanh (Hyperbolic Tangent)}}

\[
\tanh(z) = \frac{e^z-e^{-z}}{e^z+e^{-z}}
\]

\lr{Tanh} can be regarded as a ``redesigned'' and more balanced version of \lr{Sigmoid}: the same \lr{S} shape, but this time symmetric about zero rather than about 0.5.

\textbf{An important relation with \lr{Sigmoid}:}

\[
\tanh(z) = 2\sigma(2z)-1
\]

\textbf{Derivation of the derivative:}

\[
\tanh'(z) = 1-\tanh^2(z)
\]

\textbf{Advantage over \lr{Sigmoid}:} the output lies in the interval $(-1,1)$ and is zero-centered, so the gradient zigzag problem is reduced, as if you were now allowed to step both to the left and to the right, not just diagonally to one side. The maximum value of its derivative is 1 (at $z=0$), which is better than the maximum of 0.25 for \lr{Sigmoid}.

\begin{tcolorbox}[brutal={orange!30}{orange}{But the Problem Is Not Fully Solved}{exclamation-triangle}]
\lr{Tanh} still suffers from saturation (\lr{Saturation}) at large values of $|z|$, and the vanishing gradient problem, though milder than for \lr{Sigmoid}, remains. For this reason, in truly deep networks, neither of these two alone is a complete solution.

\end{tcolorbox}

\needspace{6\baselineskip}
\subsection{\lr{ReLU (Rectified Linear Unit)}}

\[
\text{ReLU}(z) = \max(0,z)
\]

\begin{tcolorbox}[brutal={cyan!25}{cyan}{A Function as Simple as a One-Way Valve}{info-circle}]
\lr{ReLU} is probably the simplest activation function ever invented, and it may seem strange that this very simplicity became the secret of its success in the deep learning revolution. Its logic is this: \textcolor{textorange}{if the input is positive, pass it through as it is; if it is negative, set it to zero.} Exactly like a one-way valve that lets water pass in only one direction.

\end{tcolorbox}

\textbf{Derivative:}

\[
\text{ReLU}'(z) = \begin{cases}1 & z>0\\0 & z<0\\\text{undefined}& z=0\end{cases}
\]

In practice, at $z=0$ the value 0 or 1 is usually adopted (the practical difference is negligible, because the probability that $z$ is exactly zero in continuous computations is close to zero).

\textbf{Why does \lr{ReLU} solve the vanishing gradient problem?} For $z>0$ the derivative is exactly 1, not 0.25 as in \lr{Sigmoid}, and not something that decreases with depth. Regardless of the depth of the network, if all neurons along the path are active, the gradient is passed on \textbf{without attenuation}, exactly like a bicycle chain with no slipping link.

\begin{tcolorbox}[brutal={red!20}{red}{The ``Dead Neuron'' Problem (\lr{Dying ReLU})}{exclamation-circle}]
If during training a neuron always ends up with $z<0$ (for example because of an unfortunate weight update or a high learning rate), then the derivative is always zero, the weights of that neuron are \textcolor{textred}{never again} updated, and the neuron ``dies'' forever, like an employee who made one big mistake and is never entrusted with any task again, and therefore never gets a chance to make up for it.

\end{tcolorbox}

\textbf{Computational advantage:} \lr{ReLU} requires only one comparison ($\max(0,z)$) and is computed much faster than exponential functions such as \lr{Sigmoid} and \lr{Tanh}; this is one of the reasons it became standard in very deep networks, where this computation may be repeated billions of times per second.

\needspace{6\baselineskip}
\subsection{\lr{Leaky ReLU}}

\[
\text{LeakyReLU}(z) = \begin{cases}z & z>0\\\alpha z & z\leq0\end{cases}, \quad \alpha \approx 0.01
\]

\begin{tcolorbox}[brutal={yellow!40}{yellow}{A Small Gap to Prevent Death}{lightbulb}]
If \lr{ReLU} is a completely closed one-way valve, \lr{Leaky ReLU} is the same valve but with a \textcolor{textpurple}{small gap} through which a little water (signal) always passes, even when the input is negative.

\end{tcolorbox}

\textbf{Derivative:}

\[
\text{LeakyReLU}'(z) = \begin{cases}1 & z>0\\\alpha & z\leq0\end{cases}
\]

With this small change, even for $z<0$ the gradient is not zero (though it is very small), so the neuron never completely ``dies'' and recovery is possible; it is the same employee who, this time, even after a mistake, still has a small chance to prove himself again.

More generalized versions:

\begin{plainbox}{orange!15}{orange}
\begin{itemize}
\item \textbf{\lr{Parametric ReLU (PReLU)}:} $\alpha$ is itself a learnable parameter; that is, the network itself learns how large the optimal ``gap'' is.
\item \textbf{\lr{ELU (Exponential Linear Unit)}:} $f(z)=z$ for $z>0$ and $f(z)=\alpha(e^z-1)$ for $z\leq0$; smoother than \lr{Leaky ReLU} at the zero point (without a sharp corner).
\end{itemize}

\end{plainbox}

\needspace{6\baselineskip}
\subsection{\lr{GELU (Gaussian Error Linear Unit)}}

\begin{tcolorbox}[brutal={cyan!25}{cyan}{The Star of This Section for Language Models}{info-circle}]
If there is only one activation function from this section that you are going to remember, let it be \lr{GELU}, because this function is used in modern architectures (including \textcolor{textpink}{\lr{BERT}} and \textcolor{textpink}{\lr{GPT}}) and is directly related to the later chapters of this series.

\end{tcolorbox}

\[
\text{GELU}(z) = z \cdot \Phi(z)
\]

where $\Phi(z)$ is the cumulative distribution function of the standard normal:

\[
\Phi(z) = \frac{1}{2}\left[1 + \text{erf}\left(\frac{z}{\sqrt{2}}\right)\right]
\]

\textbf{The common approximation (used in practical implementations):}

\[
\text{GELU}(z) \approx 0.5z\left(1 + \tanh\left[\sqrt{\frac{2}{\pi}}\left(z + 0.044715z^3\right)\right]\right)
\]

Because this approximation uses $\tanh$ (instead of $\text{erf}$), it is faster to compute on \lr{GPU} hardware.

\begin{tcolorbox}[brutal={yellow!40}{yellow}{The Probabilistic Intuition of \lr{GELU}}{lightbulb}]
Instead of decisively cutting off negative values like a strict valve (as \lr{ReLU} does), \lr{GELU} lets the input through with probability $\Phi(z)$, like a kinder gatekeeper who, instead of ``let it in or don't,'' says ``it depends on how sure you are.'' If $z$ is large and positive, $\Phi(z)\to1$ and \lr{GELU} becomes almost equal to $z$ (behavior similar to \lr{ReLU}). If $z$ is very negative, $\Phi(z)\to0$ and the output tends to zero. But near zero, the behavior of \lr{GELU} is \textcolor{textpink}{smooth (\lr{Smooth})}, unlike \lr{ReLU}, which has a sharp, abrupt corner at $z=0$.

\end{tcolorbox}

\textbf{Why is \lr{GELU} popular in \lr{Transformer}s/\lr{LLM}s?} The smoothness of its derivative leads to more stable optimization; its probabilistic behavior is also conceptually consistent with the interpretation of \lr{Dropout} (which we see in Section 10.4: randomly switching off neurons based on the input value rather than with complete randomness).

\needspace{6\baselineskip}
\subsection{\lr{Softmax} (A Vector Activation Function for Multi-Class Output)}

Although \lr{Softmax} is a ``vector'' activation function (not a scalar one like the rest), it has a special place at the output of classification networks and in next-token prediction in \lr{LLM}s. Imagine a voting contest among several candidates; \lr{Softmax} does exactly this: it converts several raw numbers (which can be negative, positive, large, or small) into a valid probability distribution (positive numbers whose sum is exactly 1):

\[
\text{Softmax}(\mathbf{z})_k = \frac{e^{z_k}}{\sum_{j=1}^{K}e^{z_j}}, \quad k=1,\dots,K
\]

\begin{tcolorbox}[brutal={orange!30}{orange}{A Vital Implementation Note}{exclamation-triangle}]
To prevent overflow (\lr{Overflow}) when computing $e^{z_k}$ for large values of $z$ (which can happen in practice on a computer and turn the result into \lr{NaN}), the following form is used in practice:

\[
\text{Softmax}(\mathbf{z})_k = \frac{e^{z_k-\max_j z_j}}{\sum_{j}e^{z_j-\max_j z_j}}
\]

which is mathematically completely equivalent to the original form (because the numerator and denominator are both multiplied by $e^{-\max_j z_j}$) but is more stable. \textcolor{textorange}{Every professional \lr{Softmax} implementation must use this form}, not the raw one.

\end{tcolorbox}

\needspace{6\baselineskip}
\subsection{A Comprehensive Comparison Table}

{\small\setlength{\tabcolsep}{4pt}\arrayrulecolor{ink}\setlength{\arrayrulewidth}{1pt}\rowcolors{2}{cream}{white}
\begin{longtable}{|p{\dimexpr 0.1082\linewidth-2\tabcolsep-\arrayrulewidth\relax}|p{\dimexpr 0.1624\linewidth-2\tabcolsep-\arrayrulewidth\relax}|p{\dimexpr 0.1299\linewidth-2\tabcolsep-\arrayrulewidth\relax}|p{\dimexpr 0.1515\linewidth-2\tabcolsep-\arrayrulewidth\relax}|p{\dimexpr 0.2057\linewidth-2\tabcolsep-\arrayrulewidth\relax}|p{\dimexpr 0.2273\linewidth-2\tabcolsep-\arrayrulewidth\relax}|}
\hline
\rowcolor{ink}\textcolor{paper}{\textbf{Function}} & \textcolor{paper}{\textbf{Formula}} & \textcolor{paper}{\textbf{Output range}} & \textcolor{paper}{\textbf{Max derivative}} & \textcolor{paper}{\textbf{Main problem}} & \textcolor{paper}{\textbf{Common use}} \\ \hline
\endfirsthead
\hline
\rowcolor{ink}\textcolor{paper}{\textbf{Function}} & \textcolor{paper}{\textbf{Formula}} & \textcolor{paper}{\textbf{Output range}} & \textcolor{paper}{\textbf{Max derivative}} & \textcolor{paper}{\textbf{Main problem}} & \textcolor{paper}{\textbf{Common use}} \\ \hline
\endhead
\lr{Sigmoid} & $1/(1+e^{-z})$ & $(0,1)$ & 0.25 & Severe vanishing gradient & Binary output \\ \hline
\lr{Tanh} & $(e^z-e^{-z})/(e^z+e^{-z})$ & $(-1,1)$ & 1 & Vanishing gradient (milder) & Hidden layer (classical) \\ \hline
\lr{ReLU} & $\max(0,z)$ & $[0,\infty)$ & 1 & Dead neurons & Standard for deep networks \\ \hline
\lr{Leaky ReLU} & Piecewise linear & $(-\infty,\infty)$ & 1 & Requires tuning $\alpha$ & Safe alternative to \lr{ReLU} \\ \hline
\lr{GELU} & $z\Phi(z)$ & $\approx(-0.17,\infty)$ & $>1$ (about 1.1) & Computational cost & \lr{Transformer/LLM} \\ \hline
\lr{Softmax} & Normalized exponential & $(0,1)$, sum $=1$ & --- & Sensitive to input scale & Multi-class output layer \\ \hline
\end{longtable}
}

\needspace{9\baselineskip}
\section{Loss Functions}

\begin{tcolorbox}[brutal={cyan!25}{cyan}{How Do We Tell a Machine ``You Made a Mistake''?}{info-circle}]
Suppose you are shooting at a target. To correct your next aim, you must first know \textcolor{textblue}{exactly how much} and in \textcolor{textblue}{which direction} you missed. The loss function (\lr{Loss Function}) plays exactly this role for a neural network: it produces a scalar number that measures how ``bad'' a prediction is, and it is with respect to this number that \lr{Backpropagation} takes derivatives in order to find out in which direction each weight should change.

\end{tcolorbox}

\needspace{6\baselineskip}
\subsection{The Role of the Loss Function in Learning}

\begin{tcolorbox}[brutal={red!20}{red}{A Wrong Choice Can Ruin the Entire Training}{exclamation-circle}]
An incorrect choice of loss function can make learning slow or even unstable, \textcolor{textred}{even if the network architecture is perfectly correct}. For this reason, a deep understanding of which loss function suits which problem is as important as understanding the network architecture.

\end{tcolorbox}

\needspace{6\baselineskip}
\subsection{Mean Squared Error (\lr{MSE})}

\[
\text{MSE} = \frac{1}{m}\sum_{i=1}^{m}(y_i-\hat{y}_i)^2
\]

\lr{MSE} can be pictured as a penalty that grows quadratically (not linearly) as the error gets larger: a mistake twice as big is penalized four times as much, not twice as much.

\textbf{Derivation of the derivative:}

\[
\frac{\partial \text{MSE}}{\partial \hat{y}_i} = \frac{1}{m}\cdot2(\hat{y}_i-y_i) = \frac{2}{m}(\hat{y}_i-y_i)
\]

\begin{tcolorbox}[brutal={lavender!40}{purple}{The Statistical Root of This Formula}{pen}]
\lr{MSE} is equivalent to maximum likelihood (\lr{Maximum Likelihood}) under the assumption of Gaussian noise: if we assume $y_i = \hat y_i + \epsilon_i$ with $\epsilon_i\sim\mathcal{N}(0,\sigma^2)$, minimizing \lr{MSE} is exactly equivalent to maximizing the Gaussian likelihood. That is, when you use \lr{MSE}, you are implicitly assuming that your model's errors are distributed like an ordinary bell-shaped (Gaussian) distribution.

\end{tcolorbox}

\textbf{Sensitivity to outliers:} because the error is raised to the power 2, an outlier (\lr{Outlier}) sample with a large error will have a very disproportionate share of the total gradient; for example, an error of 10 in \lr{MSE} contributes 100 times as much as an error of 1; that is, one strange and rare sample can divert the entire learning direction of the network.

\needspace{6\baselineskip}
\subsection{Mean Absolute Error (\lr{MAE})}

\[
\text{MAE} = \frac{1}{m}\sum_{i=1}^{m}|y_i-\hat{y}_i|
\]

\textbf{Derivative:}

\[
\frac{\partial\text{MAE}}{\partial\hat y_i} = \frac{1}{m}\text{sign}(\hat y_i-y_i)
\]

\begin{tcolorbox}[brutal={yellow!40}{yellow}{When to Prefer \lr{MAE} over \lr{MSE}}{lightbulb}]
\lr{MAE} is more robust to outliers because the gradient always has a constant magnitude (1 or $-1$) regardless of the size of the error, so that large mistake no longer receives a disproportionate penalty. But this very property creates a problem: near the minimum, the gradient still has constant magnitude and makes precise convergence difficult (oscillation around the minimum, as if no matter how close you get to the target, you still step at the same speed and may overshoot it).

\end{tcolorbox}

\textbf{A middle-ground solution: the \lr{Huber Loss}}, which acts like \lr{MSE} for small errors and like \lr{MAE} for large errors, the best of both worlds:

\[
L_\delta(y,\hat y) = \begin{cases}\frac12(y-\hat y)^2 & |y-\hat y|\leq\delta\\ \delta|y-\hat y|-\frac12\delta^2 & \text{otherwise}\end{cases}
\]

\needspace{6\baselineskip}
\subsection{Binary Cross-Entropy}

For $y\in\{0,1\}$ and $\hat y\in(0,1)$:

\[
\text{BCE} = -\frac{1}{m}\sum_{i=1}^m\left[y_i\log\hat y_i+(1-y_i)\log(1-\hat y_i)\right]
\]

\begin{tcolorbox}[brutal={cyan!25}{cyan}{Where Does This Seemingly Strange Formula Come From?}{info-circle}]
This formula comes directly from the likelihood of the Bernoulli distribution. If $\hat y_i = P(y_i=1|\mathbf{x}_i)$ (that is, the model output is the probability of belonging to class 1), then the likelihood of one sample is $\hat y_i^{y_i}(1-\hat y_i)^{1-y_i}$, a clever formula in which, when $y_i=1$, only the first factor remains, and when $y_i=0$, only the second. Taking the negative logarithm (\lr{Negative Log-Likelihood}):

\[
-\log\left[\hat y_i^{y_i}(1-\hat y_i)^{1-y_i}\right] = -y_i\log\hat y_i-(1-y_i)\log(1-\hat y_i)
\]

which is exactly the term inside the summation in \lr{BCE}.

\end{tcolorbox}

\textbf{Derivation of the most important relation of this chapter, the \lr{Sigmoid+BCE} combination:}

\begin{tcolorbox}[brutal={lime!30}{lime}{Be Sure to Remember This Formula}{check}]
If you are going to remember only one formula from this entire chapter, let it be this one, because we return to it again and again throughout the \lr{Backpropagation} section.

\end{tcolorbox}

We want to compute $\dfrac{\partial \text{BCE}}{\partial z}$ (where $z$ is the raw input before the \lr{Sigmoid}) and $\hat y=\sigma(z)$.

By the chain rule:

\[
\frac{\partial \text{BCE}}{\partial z} = \frac{\partial \text{BCE}}{\partial \hat y}\cdot\frac{\partial \hat y}{\partial z}
\]

Computing the first term (for one sample, without averaging over $m$ for simplicity):

\[
\frac{\partial \text{BCE}}{\partial \hat y} = -\frac{y}{\hat y}+\frac{1-y}{1-\hat y} = \frac{-y(1-\hat y)+(1-y)\hat y}{\hat y(1-\hat y)} = \frac{\hat y - y}{\hat y(1-\hat y)}
\]

Computing the second term (which we proved earlier in Section 5.2):

\[
\frac{\partial \hat y}{\partial z} = \sigma'(z) = \hat y(1-\hat y)
\]

Multiplying the two:

\[
\frac{\partial \text{BCE}}{\partial z} = \frac{\hat y-y}{\hat y(1-\hat y)}\cdot\hat y(1-\hat y) = \hat y - y
\]

\begin{plainbox}{lime!20}{lime}
\textbf{An extremely important result:} even though \lr{BCE} itself contains a logarithm and the \lr{Sigmoid} contains an exponential, the combination of their derivatives simplifies to \textcolor{textgreen}{\bfseries $\hat y - y$}, a simple linear expression that is both computationally fast and numerically stable (without the risk of division by a number near zero that existed in the uncombined form). This means: the gradient of the output layer is exactly equal to ``the distance from the model's output to the true target''; the farther the prediction is from the truth, the stronger the corrective signal that is sent.

\end{plainbox}

\needspace{6\baselineskip}
\subsection{Categorical Cross-Entropy}

For $K$ classes with one-hot label (\lr{One-Hot}) $\mathbf{y}$ and \lr{Softmax} output $\hat{\mathbf{y}}$:

\[
\text{CE} = -\frac1m\sum_{i=1}^m\sum_{k=1}^K y_{i,k}\log\hat y_{i,k}
\]

\textbf{Derivation of the \lr{Softmax+CE} combination:} Similarly to the previous case, the goal is to compute $\dfrac{\partial \text{CE}}{\partial z_k}$. For one sample (suppose the correct class is $c$, i.e., $y_c=1$ and the rest are zero):

\[
\text{CE} = -\log\hat y_c = -\log\left(\frac{e^{z_c}}{\sum_j e^{z_j}}\right) = -z_c+\log\sum_j e^{z_j}
\]

The derivative with respect to $z_k$ in two cases:

\textbf{Case $k=c$:}

\[
\frac{\partial\text{CE}}{\partial z_c} = -1+\frac{e^{z_c}}{\sum_je^{z_j}} = \hat y_c - 1
\]

\textbf{Case $k\neq c$:}

\[
\frac{\partial\text{CE}}{\partial z_k} = 0+\frac{e^{z_k}}{\sum_je^{z_j}} = \hat y_k
\]

Unifying the two cases using the notation $y_k$ (which equals 1 only for $k=c$):

\[
\boxed{\frac{\partial\text{CE}}{\partial z_k} = \hat y_k - y_k}
\]

\begin{tcolorbox}[brutal={lime!30}{lime}{The Same Beautiful Pattern, Again}{check}]
Exactly the same simple and beautiful form, \textcolor{textgreen}{\bfseries ``output minus target,''} that we obtained for \lr{Sigmoid+BCE}! This pattern repeats in all classification problems in which the appropriate \lr{Cross-Entropy} is paired with its matching output activation, and precisely this relation is the basis for computing the output-layer gradient in training language models. When a language model such as \lr{GPT} predicts, at each step, a \lr{Softmax} distribution over tens of thousands of possible tokens, it is this simple formula $\hat y_k-y_k$ that produces its learning signal.

\end{tcolorbox}

\needspace{6\baselineskip}
\subsection{Loss Function Selection Table}

{\small\setlength{\tabcolsep}{4pt}\arrayrulecolor{ink}\setlength{\arrayrulewidth}{1pt}\rowcolors{2}{cream}{white}
\begin{longtable}{|p{\dimexpr 0.2574\linewidth-2\tabcolsep-\arrayrulewidth\relax}|p{\dimexpr 0.2798\linewidth-2\tabcolsep-\arrayrulewidth\relax}|p{\dimexpr 0.2239\linewidth-2\tabcolsep-\arrayrulewidth\relax}|p{\dimexpr 0.2239\linewidth-2\tabcolsep-\arrayrulewidth\relax}|}
\hline
\rowcolor{ink}\textcolor{paper}{\textbf{Problem type}} & \textcolor{paper}{\textbf{Loss function}} & \textcolor{paper}{\textbf{Suitable output activation}} & \textcolor{paper}{\textbf{Output-layer gradient}} \\ \hline
\endfirsthead
\hline
\rowcolor{ink}\textcolor{paper}{\textbf{Problem type}} & \textcolor{paper}{\textbf{Loss function}} & \textcolor{paper}{\textbf{Suitable output activation}} & \textcolor{paper}{\textbf{Output-layer gradient}} \\ \hline
\endhead
Regression (without many outliers) & \lr{MSE} & Linear & $\frac{2}{m}(\hat y-y)$ \\ \hline
Regression (with outliers) & \lr{MAE} or \lr{Huber} & Linear & $\text{sign}(\hat y-y)$ \\ \hline
Binary classification & \lr{Binary Cross-Entropy} & \lr{Sigmoid} & $\hat y-y$ \\ \hline
Multi-class classification & \lr{Categorical Cross-Entropy} & \lr{Softmax} & $\hat y_k-y_k$ \\ \hline
\end{longtable}
}

\needspace{9\baselineskip}
\section{Error Backpropagation}

\begin{tcolorbox}[brutal={cyan!25}{cyan}{We Have Reached the Beating Heart of Deep Learning}{info-circle}]
If we were to name one algorithm the ``most important invention in the history of machine learning,'' that algorithm would undoubtedly be \lr{Backpropagation}. Almost every AI model you know today, from face recognition to \lr{ChatGPT}, was ultimately trained with this very algorithm. So follow this section patiently and with full attention.

\end{tcolorbox}

\needspace{6\baselineskip}
\subsection{Why \lr{Backpropagation}?}

Suppose you have a network with one million parameters (which is still very small by today's standards). If we wanted to compute the gradient of the loss function with respect to each parameter directly and separately (the numerical finite-difference method, that is, nudging each parameter slightly and seeing how much the error changes), then for a network with $P$ parameters we would need $O(P)$ complete forward-propagation computations.

\begin{tcolorbox}[brutal={red!20}{red}{Why This Method Is Completely Impractical}{exclamation-circle}]
For a network with one million parameters, this means running a full forward propagation one million times, just for \textcolor{textred}{one} update step! For large language models with billions of parameters, this method would effectively \textcolor{textred}{never} finish within the lifetime of the universe.

\end{tcolorbox}

Using the chain rule and \textbf{reuse of intermediate computations}, \lr{Backpropagation} computes all gradients with only \textbf{one forward pass and one backward pass}; its time complexity is approximately equal to that of the forward propagation itself. That is, instead of one million runs, all the required gradients are obtained with just \textbf{two} passes through the network, a computational saving so large that without it, today's deep learning would not exist at all.

\needspace{6\baselineskip}
\subsection{The Chain Rule of Differentiation}

For single-variable functions: if $y=f(u)$ and $u=g(x)$, then $\frac{dy}{dx}=\frac{dy}{du}\cdot\frac{du}{dx}$.

\begin{tcolorbox}[brutal={yellow!40}{yellow}{An Analogy for This Rule}{lightbulb}]
Imagine your income rate depends on the number of working hours, and the number of working hours depends on the days of the week. To find out ``how much income changes per additional day,'' you must multiply two conversion rates: ``income per hour'' times ``hours per day.'' The chain rule formalizes exactly this logic for derivatives.

\end{tcolorbox}

For multivariable functions (which is what we deal with in a neural network), if $u_1,\dots,u_n$ are all functions of $x$ and $y=f(u_1,\dots,u_n)$:

\[
\frac{\partial y}{\partial x} = \sum_{i=1}^{n}\frac{\partial y}{\partial u_i}\cdot\frac{\partial u_i}{\partial x}
\]

This multivariable version is exactly what happens in neural networks: a neuron in layer $l-1$ may be connected to several neurons in layer $l$, and its effect on the error is summed over \textbf{all} of those paths, exactly as one decision of yours (for example, waking up earlier) can affect the final outcome of your day through several different paths (work productivity, mood, exercise time), and to understand the overall effect you must add up all these paths.

\needspace{6\baselineskip}
\subsection{Complete Derivation of the \lr{Backpropagation} Formulas}

We define:

\[
\delta^{[l]} \equiv \frac{\partial\mathcal{L}}{\partial\mathbf{z}^{[l]}} \in \mathbb{R}^{n_l}
\]

We call $\delta^{[l]}$ the ``error signal'' of layer $l$: the sensitivity of the total error with respect to the raw input of each neuron in that layer. You can imagine it as a ``blame-finding pointing finger'': the larger $\delta$ is, the greater that neuron's share in producing the final error and the more it must change.

\needspace{4\baselineskip}
\subsubsection{Step 1: The Output-Layer Error}

\[
\delta^{[L]}_j = \frac{\partial\mathcal{L}}{\partial z^{[L]}_j} = \frac{\partial\mathcal{L}}{\partial a^{[L]}_j}\cdot\frac{\partial a^{[L]}_j}{\partial z^{[L]}_j} = \frac{\partial\mathcal{L}}{\partial a^{[L]}_j}\cdot g'^{[L]}(z^{[L]}_j)
\]

In vector form:

\[
\boxed{\delta^{[L]} = \nabla_{\mathbf{a}^{[L]}}\mathcal{L}\;\odot\; g'^{[L]}(\mathbf{z}^{[L]})}
\]

where $\odot$ is element-wise (\lr{Hadamard}) multiplication. As proved in Section 6, for the standard combinations (\lr{Sigmoid+BCE} or \lr{Softmax+CE}) this expression simplifies to $\hat{\mathbf{y}}-\mathbf{y}$.

\needspace{4\baselineskip}
\subsubsection{Step 2: Propagating the Error to the Previous Layer (the Most Important Formula of the Whole Chapter)}

\begin{tcolorbox}[brutal={orange!30}{orange}{Read This Part Several Times}{exclamation-triangle}]
If only one formula from this entire chapter is to remain in your long-term memory, it should be the one we are about to derive, because the name ``backpropagation'' comes precisely from this formula.

\end{tcolorbox}

We want to write $\delta^{[l-1]}$ in terms of $\delta^{[l]}$. With the definition $\delta^{[l-1]}_i = \dfrac{\partial\mathcal{L}}{\partial z^{[l-1]}_i}$ and using the multivariable chain rule (the error is passed through \textbf{all} neurons of layer $l$ that depend on neuron $i$ in layer $l-1$):

\[
\delta^{[l-1]}_i = \sum_{j=1}^{n_l}\frac{\partial\mathcal{L}}{\partial z^{[l]}_j}\cdot\frac{\partial z^{[l]}_j}{\partial z^{[l-1]}_i} = \sum_{j=1}^{n_l}\delta^{[l]}_j\cdot\frac{\partial z^{[l]}_j}{\partial z^{[l-1]}_i}
\]

Now we must compute $\dfrac{\partial z^{[l]}_j}{\partial z^{[l-1]}_i}$. We know:

\[
z^{[l]}_j = \sum_{k=1}^{n_{l-1}}W^{[l]}_{jk}a^{[l-1]}_k+b^{[l]}_j = \sum_{k}W^{[l]}_{jk}\,g^{[l-1]}(z^{[l-1]}_k)+b^{[l]}_j
\]

The derivative with respect to $z^{[l-1]}_i$ (only the term $k=i$ remains, because the others are constant with respect to $z^{[l-1]}_i$):

\[
\frac{\partial z^{[l]}_j}{\partial z^{[l-1]}_i} = W^{[l]}_{ji}\cdot g'^{[l-1]}(z^{[l-1]}_i)
\]

Substituting into the previous formula:

\[
\delta^{[l-1]}_i = \left(\sum_{j=1}^{n_l}\delta^{[l]}_j W^{[l]}_{ji}\right)\cdot g'^{[l-1]}(z^{[l-1]}_i)
\]

which in vector form (noting that $\sum_j\delta^{[l]}_jW^{[l]}_{ji}$ is the $i$-th element of the matrix product $(\mathbf{W}^{[l]})^T\delta^{[l]}$):

\[
\boxed{\delta^{[l-1]} = \left((\mathbf{W}^{[l]})^T\delta^{[l]}\right)\odot g'^{[l-1]}(\mathbf{z}^{[l-1]})}
\]

\begin{plainbox}{red!12}{red}
\textbf{This formula is the beating heart of \lr{Backpropagation}.} In simple terms: the error of each layer is obtained by passing the error of the next layer through the \textbf{transpose of the very same weights} used in the forward propagation, exactly as when you discover that a final product is defective and, to find the culprit, you walk the production line from end to beginning and ask ``which station along this path contributed most to this defect?'' That is why it is called ``backpropagation'': it traverses the same forward-propagation paths in the reverse direction, and then the result is multiplied by the derivative of the local activation function.

\end{plainbox}

\needspace{4\baselineskip}
\subsubsection{Step 3: The Gradient with Respect to Weights and Biases}

We know $z^{[l]}_j = \sum_k W^{[l]}_{jk}a^{[l-1]}_k+b^{[l]}_j$. So:

\[
\frac{\partial\mathcal{L}}{\partial W^{[l]}_{jk}} = \frac{\partial\mathcal{L}}{\partial z^{[l]}_j}\cdot\frac{\partial z^{[l]}_j}{\partial W^{[l]}_{jk}} = \delta^{[l]}_j\cdot a^{[l-1]}_k
\]

In vector/matrix form:

\[
\boxed{\frac{\partial\mathcal{L}}{\partial\mathbf{W}^{[l]}} = \delta^{[l]}(\mathbf{a}^{[l-1]})^T}
\]

\[
\boxed{\frac{\partial\mathcal{L}}{\partial\mathbf{b}^{[l]}} = \delta^{[l]}}
\]

(Proof of the second relation: since $\frac{\partial z^{[l]}_j}{\partial b^{[l]}_j}=1$, directly $\frac{\partial\mathcal{L}}{\partial b^{[l]}_j}=\delta^{[l]}_j$)

\needspace{6\baselineskip}
\subsection{The Complete \lr{Backpropagation} Algorithm (Summary of Four Steps)}

\begin{plainbox}{blue!15}{blue}
\begin{enumerate}
\item \textbf{Forward propagation:} compute $\mathbf{z}^{[l]}, \mathbf{a}^{[l]}$ for $l=1,\dots,L$ and finally $\mathcal{L}$
\item \textbf{Backpropagation initialization:} compute $\delta^{[L]}$
\item \textbf{Recursive backpropagation:} for $l=L-1,\dots,1$, compute $\delta^{[l]}$ from $\delta^{[l+1]}$
\item \textbf{Extracting the gradients:} for each $l$, compute $\frac{\partial\mathcal{L}}{\partial\mathbf{W}^{[l]}}$ and $\frac{\partial\mathcal{L}}{\partial\mathbf{b}^{[l]}}$ and update with an optimization algorithm (Section 8)
\end{enumerate}

\end{plainbox}

\needspace{6\baselineskip}
\subsection{A Complete Numerical Example}

\begin{tcolorbox}[brutal={lime!30}{lime}{Back to the Same Example from Section 4}{check}]
Now it is time to use the very same numbers we kept in Section 4. If you followed that section carefully, you will feel at home here; everything is already prepared.

\end{tcolorbox}

A reminder of the forward-propagation values:

\[
\mathbf{x}=\begin{bmatrix}0.5\\0.8\end{bmatrix},\quad \mathbf{z}^{[1]}=\begin{bmatrix}0.29\\0.52\end{bmatrix},\quad\mathbf{a}^{[1]}=\begin{bmatrix}0.5719\\0.6271\end{bmatrix}
\]

\[
z^{[2]}=0.8623,\quad \hat y=a^{[2]}=0.7030,\quad y=1
\]

\[
\mathbf{W}^{[2]}=\begin{bmatrix}0.5&0.6\end{bmatrix}
\]

Both layers use \lr{Sigmoid} and the loss function is \lr{BCE}.

\textbf{Step 1: The output-layer error:}

According to the result of Section 6.4:

\[
\delta^{[2]} = \hat y - y = 0.7030-1 = -0.2970
\]

\textbf{Step 2: The output-layer gradient:}

\[
\frac{\partial\mathcal{L}}{\partial\mathbf{W}^{[2]}} = \delta^{[2]}\cdot(\mathbf{a}^{[1]})^T = -0.2970\times\begin{bmatrix}0.5719&0.6271\end{bmatrix}=\begin{bmatrix}-0.1698&-0.1862\end{bmatrix}
\]

\[
\frac{\partial\mathcal{L}}{\partial b^{[2]}} = \delta^{[2]} = -0.2970
\]

\textbf{Step 3: Propagating the error to the hidden layer:}

\[
(\mathbf{W}^{[2]})^T\delta^{[2]} = \begin{bmatrix}0.5\\0.6\end{bmatrix}\times(-0.2970)=\begin{bmatrix}-0.1485\\-0.1782\end{bmatrix}
\]

Computing $\sigma'(\mathbf{z}^{[1]}) = \mathbf{a}^{[1]}\odot(1-\mathbf{a}^{[1]})$:

\[
\sigma'(z^{[1]}_1) = 0.5719(1-0.5719)=0.2448,\qquad \sigma'(z^{[1]}_2)=0.6271(1-0.6271)=0.2339
\]

\[
\delta^{[1]} = \begin{bmatrix}-0.1485\\-0.1782\end{bmatrix}\odot\begin{bmatrix}0.2448\\0.2339\end{bmatrix}=\begin{bmatrix}-0.0364\\-0.0417\end{bmatrix}
\]

\textbf{Step 4: The hidden-layer gradient:}

\[
\frac{\partial\mathcal{L}}{\partial\mathbf{W}^{[1]}} = \delta^{[1]}\mathbf{x}^T = \begin{bmatrix}-0.0364\\-0.0417\end{bmatrix}\begin{bmatrix}0.5&0.8\end{bmatrix}=\begin{bmatrix}-0.0182&-0.0291\\-0.0209&-0.0334\end{bmatrix}
\]

\[
\frac{\partial\mathcal{L}}{\partial\mathbf{b}^{[1]}} = \delta^{[1]} = \begin{bmatrix}-0.0364\\-0.0417\end{bmatrix}
\]

\textbf{Step 5: Updating the weights (with plain \lr{SGD}, $\eta=0.5$ to display a noticeable change):}

\[
\mathbf{W}^{[2]}_{\text{new}} = \begin{bmatrix}0.5&0.6\end{bmatrix}-0.5\begin{bmatrix}-0.1698&-0.1862\end{bmatrix}=\begin{bmatrix}0.5849&0.6931\end{bmatrix}
\]

\[
\mathbf{W}^{[1]}_{\text{new}} = \begin{bmatrix}0.1&0.3\\0.2&0.4\end{bmatrix}-0.5\begin{bmatrix}-0.0182&-0.0291\\-0.0209&-0.0334\end{bmatrix}=\begin{bmatrix}0.1091&0.3146\\0.2105&0.4167\end{bmatrix}
\]

\begin{tcolorbox}[brutal={lime!30}{lime}{Final Interpretation: The Satisfying Moment}{check}]
Notice that all the weights changed in the direction that brings $\hat y$ closer to $y=1$ (the target value), exactly what we expect from learning. If we run \lr{Forward} on this same network again, the new $\hat y$ should be closer to 1 than 0.7030. This means: after millions of repetitions of this same simple cycle (forward propagation $\rightarrow$ computing the error $\rightarrow$ backpropagation $\rightarrow$ update), a network can turn from a set of random weights into a powerful model that can recognize images, translate text, or even, as you will see at the end of this series, generate human text.

\end{tcolorbox}

\needspace{6\baselineskip}
\subsection{Why Do Vanishing or Exploding Gradients Occur? A Deeper Mathematical Analysis}

From the formula $\delta^{[l-1]}=\left((\mathbf{W}^{[l]})^T\delta^{[l]}\right)\odot g'^{[l-1]}(\mathbf{z}^{[l-1]})$, unrolling this relation recursively for an $L$-layer network, the error of the first layer can be written as a chained product:

\[
\delta^{[1]} \propto \left(\prod_{l=2}^{L}(\mathbf{W}^{[l]})^T \text{diag}\big(g'^{[l-1]}(\mathbf{z}^{[l-1]})\big)\right)\delta^{[L]}
\]

\begin{tcolorbox}[brutal={red!20}{red}{The Game of Probabilities in a Long Product}{exclamation-circle}]
If the eigenvalues (\lr{Eigenvalues}) of these weight matrices are systematically smaller than 1 (or the derivative of the activation, such as \lr{Sigmoid}, is always smaller than 1), the product of $L-1$ terms tends exponentially to zero (\textcolor{textred}{\lr{Vanishing Gradient}}), exactly like repeatedly multiplying 0.9 by itself, which after a few hundred times practically reaches zero. If they are larger than 1, the product grows exponentially (\textcolor{textred}{\lr{Exploding Gradient}}) and can cause numerical instability (\lr{NaN}) in training, just like repeatedly multiplying 1.1 by itself, which quickly reaches astronomical numbers.

\end{tcolorbox}

\textbf{Practical solutions} (examined more deeply in later sections):

\begin{plainbox}{blue!15}{blue}
\begin{itemize}
\item Using \lr{ReLU/GELU} instead of \lr{Sigmoid/Tanh} in the hidden layers
\item Smart initialization (\lr{He/Xavier})
\item Batch or layer normalization (\lr{Batch/Layer Normalization})
\item Residual connections (\lr{Residual/Skip Connections}), the main foundation of the \lr{Transformer} architecture
\item Gradient clipping (\lr{Gradient Clipping}) to prevent explosion
\end{itemize}

\end{plainbox}

\needspace{9\baselineskip}
\section{Gradient Descent and Optimization Algorithms}

\begin{tcolorbox}[brutal={cyan!25}{cyan}{How Does the Network Know ``How Much'' to Change?}{info-circle}]
In the previous section we learned how to find the \textcolor{textblue}{direction} of change for each weight (the gradient). But one question remains: how big a step should we take in that direction? Too small, and training becomes slow; too large, and we may overshoot the target. This section introduces the family of optimization algorithms that answer exactly this question with different subtleties.

\end{tcolorbox}

\needspace{6\baselineskip}
\subsection{Batch Gradient Descent}

\[
\theta \leftarrow \theta - \eta\nabla_\theta\mathcal{L}(\theta)
\]

where the gradient is computed over the \textbf{entire} dataset ($m$ samples):

\[
\nabla_\theta\mathcal{L}(\theta) = \frac1m\sum_{i=1}^m\nabla_\theta\mathcal{L}(\theta;x^{(i)},y^{(i)})
\]

\begin{tcolorbox}[brutal={yellow!40}{yellow}{A Mountaineering Analogy}{lightbulb}]
Imagine you are standing on a mountain in thick fog and want to reach the lowest point of the valley. Batch gradient descent is like examining the entire slope of the mountain exactly before every step in order to find the surest path: accurate but very time-consuming.

\end{tcolorbox}

\textbf{Advantage:} the convergence path is smooth and noise-free (it moves uniformly toward the local minimum). \textbf{Disadvantage:} for large datasets (millions of samples), each update step requires processing the entire data, which is completely impractical for training large models.

\needspace{6\baselineskip}
\subsection{Stochastic Gradient Descent (\lr{SGD})}

\[
\theta \leftarrow \theta - \eta\nabla_\theta\mathcal{L}(\theta;x^{(i)},y^{(i)})
\]

In its pure form, only \textbf{one sample} is used at each step, as if, to decide, you looked only one step in front of your feet, not at the entire slope. In practice, the \textbf{\lr{Mini-batch SGD}} version is the industry standard: a look at a small patch of the terrain in front of you, not just one step and not the whole mountain:

\[
\theta \leftarrow \theta - \eta\cdot\frac{1}{|B|}\sum_{i\in B}\nabla_\theta\mathcal{L}(\theta;x^{(i)},y^{(i)})
\]

\begin{tcolorbox}[brutal={lavender!40}{purple}{Why Can Noise Be Useful?}{pen}]
The noise in the gradient estimate (due to using a small subset of the data instead of all of it) helps the model escape sharp local minima (\lr{Sharp Local Minima}), which have poor generalization, and move toward ``flat'' minima (\lr{Flat Minima}), which usually generalize better; it is a bit like a ball that wobbles slightly getting out of a small narrow pit more easily than a ball that is stuck in it perfectly still.

\end{tcolorbox}

\needspace{4\baselineskip}
\subsubsection{\lr{SGD} with Momentum (\lr{Momentum})}

The idea: simulate physical ``inertia,'' just like a heavy ball which, once it has gained speed in one direction, does not stop immediately even if a small force is applied against it:

\[
v_t = \gamma v_{t-1}+\eta\nabla_\theta\mathcal{L}(\theta)
\]

\[
\theta \leftarrow \theta - v_t
\]

where $\gamma$ (usually 0.9) is the momentum coefficient. Unrolling this relation recursively:

\[
v_t = \eta\sum_{k=0}^{t}\gamma^{t-k}\nabla_\theta\mathcal{L}_k
\]

That is, $v_t$ is an exponentially weighted moving average (\lr{Exponentially Weighted Moving Average}) of all previous gradients: recent gradients have more weight and older gradients have exponentially less weight.

\textbf{Practical effect:} in directions in which the gradient consistently has the same sign (for example an elongated ``valley'' in the loss surface), momentum increases the speed. In directions in which the gradient oscillates (frequent sign changes), momentum averages out and cancels these oscillations. The result: a smoother and faster convergence path, like a car on a winding road which, instead of reacting sharply to every small bend, follows the overall, smoother path.

\needspace{4\baselineskip}
\subsubsection{\lr{Nesterov Accelerated Gradient (NAG)}}

An improvement on \lr{Momentum}: instead of computing the gradient at the current point $\theta$, we compute the gradient at the ``anticipated'' point (where momentum is about to carry us), like an experienced driver who, instead of looking at the front of the car, looks at a point a little farther ahead on the road to prepare for the bends earlier:

\[
v_t = \gamma v_{t-1}+\eta\nabla_\theta\mathcal{L}(\theta-\gamma v_{t-1})
\]

\[
\theta \leftarrow \theta-v_t
\]

This ``look-ahead'' lets the algorithm notice sooner that it is approaching the minimum and slow down; convergence is usually more stable than with plain \lr{Momentum}.

\needspace{6\baselineskip}
\subsection{\lr{AdaGrad (Adaptive Gradient)}}

The main idea: parameters that are rarely updated (small accumulated gradient) should take larger steps; parameters that are updated frequently and with large gradients should take smaller steps, like a teacher who gives more attention and encouragement to a student who has practiced less:

\[
G_t = G_{t-1}+g_t^2 \quad(\text{accumulation of squared gradients, element-wise})
\]

\[
\theta \leftarrow \theta - \frac{\eta}{\sqrt{G_t+\epsilon}}\odot g_t
\]

\begin{tcolorbox}[brutal={orange!30}{orange}{The Main Problem of \lr{AdaGrad}}{exclamation-triangle}]
Because $G_t$ only increases monotonically (it never decreases), after a while the effective learning rate for all parameters becomes extremely small and learning practically stops, \textcolor{textorange}{which is especially problematic for long-running training of deep networks}. It is like a teacher who spends so much attention on the details of every student that in the end he gets tired and no encouragement is left for anyone.

\end{tcolorbox}

\needspace{6\baselineskip}
\subsection{\lr{RMSprop (Root Mean Square Propagation)}}

\lr{RMSprop} solves the \lr{AdaGrad} problem by using an exponential moving average (instead of infinite accumulation); it no longer keeps the entire history but slowly ``forgets'' it and cares more about the recent past:

\[
E[g^2]_t = \beta E[g^2]_{t-1}+(1-\beta)g_t^2
\]

\[
\theta\leftarrow\theta-\frac{\eta}{\sqrt{E[g^2]_t+\epsilon}}\odot g_t
\]

where $\beta$ is usually 0.9 and $\epsilon\approx10^{-8}$. Because it is a moving average (not an infinite accumulation), $E[g^2]_t$ can both increase and decrease, so the effective learning rate is ``forgetful'' and does not suffer from \lr{AdaGrad}'s problem of learning stopping.

\needspace{6\baselineskip}
\subsection{\lr{Adam (Adaptive Moment Estimation)}}

\begin{tcolorbox}[brutal={lime!30}{lime}{Today's Gold Standard}{check}]
\lr{Adam} is a combination of \lr{Momentum} (first-moment estimate = mean of the gradient) and \lr{RMSprop} (second-moment estimate = variance of the gradient) and is today the \textcolor{textpink}{most standard optimizer} for training deep networks and \lr{LLM}s. If you are not sure which optimizer to choose, \lr{Adam} (or its improved version \lr{AdamW}) is usually the best starting point.

\end{tcolorbox}

\textbf{Step 1: Estimating the first moment (moving average of the gradient):}

\[
m_t = \beta_1 m_{t-1}+(1-\beta_1)g_t
\]

\textbf{Step 2: Estimating the second moment (moving average of the squared gradient):}

\[
v_t = \beta_2 v_{t-1}+(1-\beta_2)g_t^2
\]

\textbf{Step 3: Bias correction (\lr{Bias Correction}):}

Because $m_0=v_0=0$, in the early steps these estimates are heavily biased toward zero, just like someone who has just started measuring air temperature and, since there is not yet enough data, whose average is pulled toward zero (the initial value). To prove this, we unroll $m_t$ recursively:

\[
m_t = (1-\beta_1)\sum_{k=1}^{t}\beta_1^{t-k}g_k
\]

The expectation of this expression (assuming $E[g_k]\approx E[g_t]$ for nearby $k$):

\[
E[m_t] \approx E[g_t]\cdot(1-\beta_1)\sum_{k=1}^t\beta_1^{t-k} = E[g_t]\cdot(1-\beta_1^t)
\]

So for $E[m_t]$ to be an unbiased estimate of $E[g_t]$, we must divide by $(1-\beta_1^t)$:

\[
\hat m_t = \frac{m_t}{1-\beta_1^t}, \qquad \hat v_t = \frac{v_t}{1-\beta_2^t}
\]

Note that in the early steps (small $t$), $\beta_1^t$ is close to 1, so $(1-\beta_1^t)$ is small and this correction noticeably enlarges $m_t$ (compensating for the initial bias). As $t$ increases, $\beta_1^t\to0$ and the correction becomes practically ineffective.

\textbf{Step 4: The final parameter update:}

\[
\boxed{\theta\leftarrow\theta-\frac{\eta}{\sqrt{\hat v_t}+\epsilon}\hat m_t}
\]

\textbf{Standard default values:} $\beta_1=0.9$, $\beta_2=0.999$, $\epsilon=10^{-8}$, which are used in nearly all deep learning libraries (\lr{PyTorch}, \lr{TensorFlow}) and in the training of most \lr{LLM}s.

\needspace{4\baselineskip}
\subsubsection{A Numerical Example of the First \lr{Adam} Step}

Suppose that for a particular parameter the computed gradient is $g_1=-0.297$ (from the \lr{Backpropagation} example in Section 7, for $\delta^{[2]}$). Initialization: $m_0=0,v_0=0$, $\beta_1=0.9,\beta_2=0.999,\eta=0.01,\epsilon=10^{-8}$.

\[
m_1 = 0.9(0)+0.1(-0.297)=-0.0297
\]

\[
v_1 = 0.999(0)+0.001(-0.297)^2 = 0.001\times0.0882=0.0000882
\]

\[
\hat m_1 = \frac{-0.0297}{1-0.9^1}=\frac{-0.0297}{0.1}=-0.297
\]

\[
\hat v_1 = \frac{0.0000882}{1-0.999^1}=\frac{0.0000882}{0.001}=0.0882
\]

\[
\Delta\theta = \frac{0.01}{\sqrt{0.0882}+10^{-8}}\times(-0.297) = \frac{0.01}{0.2970}\times(-0.297)\approx -0.01
\]

\begin{tcolorbox}[brutal={yellow!40}{yellow}{An Interesting and Useful Property of \lr{Adam}}{lightbulb}]
Interestingly, at the first step the step size is almost equal to $\eta$ itself (regardless of the magnitude of the gradient); this is one of the important properties of \lr{Adam}: \textcolor{textpink}{automatic normalization of the step size}, which makes it less sensitive to the precise tuning of $\eta$. This means that even if gradients are very large or very small, \lr{Adam} automatically keeps the step size within a reasonable range.

\end{tcolorbox}

\needspace{6\baselineskip}
\subsection{\lr{AdamW (Adam with Decoupled Weight Decay)}}

The improved version of \lr{Adam} used today in the training of most large language models (including \lr{GPT} and \lr{BERT}):

\[
\theta \leftarrow \theta - \eta\left(\frac{\hat m_t}{\sqrt{\hat v_t}+\epsilon}+\lambda\theta\right)
\]

where $\lambda$ is the weight decay coefficient. In ordinary \lr{Adam}, the \lr{L2} penalty interferes in an unintended way with \lr{Adam}'s adaptive normalization mechanism, and \lr{AdamW} decouples the two.

\needspace{6\baselineskip}
\subsection{A Comprehensive Comparison Table of Optimizers}

{\scriptsize\setlength{\tabcolsep}{3pt}\arrayrulecolor{ink}\setlength{\arrayrulewidth}{1pt}\rowcolors{2}{cream}{white}
\begin{longtable}{|p{\dimexpr 0.12\linewidth-2\tabcolsep-\arrayrulewidth\relax}|p{\dimexpr 0.27\linewidth-2\tabcolsep-\arrayrulewidth\relax}|p{\dimexpr 0.17\linewidth-2\tabcolsep-\arrayrulewidth\relax}|p{\dimexpr 0.19\linewidth-2\tabcolsep-\arrayrulewidth\relax}|p{\dimexpr 0.22\linewidth-2\tabcolsep-\arrayrulewidth\relax}|}
\hline
\rowcolor{ink}\textcolor{paper}{\textbf{Algorithm}} & \textcolor{paper}{\textbf{Extra memory per parameter}} & \textcolor{paper}{\textbf{Adaptive learning rate}} & \textcolor{paper}{\textbf{Robust to choice of $\eta$}} & \textcolor{paper}{\textbf{Common use}} \\ \hline
\endfirsthead
\hline
\rowcolor{ink}\textcolor{paper}{\textbf{Algorithm}} & \textcolor{paper}{\textbf{Extra memory per parameter}} & \textcolor{paper}{\textbf{Adaptive learning rate}} & \textcolor{paper}{\textbf{Robust to choice of $\eta$}} & \textcolor{paper}{\textbf{Common use}} \\ \hline
\endhead
\lr{SGD} & 0 & No & No & Simple problems, research \\ \hline
\shortstack[l]{\lr{SGD+}\\\lr{Momentum}} & 1 value ($v$) & No & Moderate & Classical computer vision \\ \hline
\lr{AdaGrad} & 1 value ($G$) & Yes & Yes (but early stalling) & Sparse data (\lr{Sparse}) \\ \hline
\lr{RMSprop} & 1 value ($E[g^2]$) & Yes & Yes & \lr{RNN}s, non-stationary problems \\ \hline
\lr{Adam} & 2 values ($m$, $v$) & Yes & Yes & Deep learning standard \\ \hline
\lr{AdamW} & 2 values ($m$, $v$) & Yes & Yes & \lr{LLM} training standard \\ \hline
\end{longtable}
}

\needspace{9\baselineskip}
\section{Weight Initialization}

\begin{tcolorbox}[brutal={cyan!25}{cyan}{How Much Does the Starting Point Matter?}{info-circle}]
Imagine you want to complete a long mountain trek. If you start from the wrong point, say in the middle of a swamp or at the edge of a cliff, even the best map and the best equipment cannot help much. Weight initialization plays exactly this role in training a neural network: the starting point that determines whether the learning path is feasible at all.

\end{tcolorbox}

\needspace{6\baselineskip}
\subsection{Why Does Initialization Matter?}

\begin{tcolorbox}[brutal={red!20}{red}{The Disaster of Zero Initialization}{exclamation-circle}]
If all weights are initialized with the same constant value (say zero), all neurons in a layer will have exactly the same output and the same gradient; that is, the \textcolor{textred}{symmetry (\lr{Symmetry})} between neurons is never broken and they always remain identical, regardless of the number of training steps. This problem, called \textcolor{textred}{\lr{Symmetry Breaking Failure}}, is like putting identical twins in two completely identical classrooms with identical teachers and exactly the same questions: they will forever learn exactly what the other one learns and will never become distinct from each other; so in effect, instead of hundreds of independent neurons, you have only one ``replicated'' neuron.

\end{tcolorbox}

On the other hand, if the weights are too large, the outputs of the layers quickly saturate (for \lr{Sigmoid/Tanh}) or gradient explosion occurs; if they are too small, the signal vanishes in the deep layers, exactly the problems we examined fully in Section 7.6.

\needspace{6\baselineskip}
\subsection{Analysis of Signal Variance in Forward Propagation}

The goal: to initialize the weights so that the variance of each layer's output is approximately equal to the variance of its input (neither growing nor shrinking), like a loudspeaker that neither makes the sound infinitely loud nor infinitely muffled but keeps it at a reasonable and stable level. For a simple linear neuron $z=\sum_{i=1}^{n}w_ix_i$ assuming independence of $w_i$ and $x_i$ and zero mean:

\[
\text{Var}(z) = \sum_{i=1}^n \text{Var}(w_i)\text{Var}(x_i) = n\cdot\text{Var}(w)\cdot\text{Var}(x)
\]

For $\text{Var}(z)=\text{Var}(x)$ to hold, we must have:

\[
\text{Var}(w) = \frac1n
\]

\needspace{6\baselineskip}
\subsection{\lr{Xavier/Glorot} Initialization (Suited to \lr{Sigmoid/Tanh})}

Taking both directions (forward and backward propagation) into account and averaging between the number of inputs $n_{in}$ and outputs $n_{out}$ of a layer:

\[
\text{Var}(w) = \frac{2}{n_{in}+n_{out}}
\]

\textbf{Uniform version:}

\[
W \sim \mathcal{U}\left(-\sqrt{\frac{6}{n_{in}+n_{out}}},\;\sqrt{\frac{6}{n_{in}+n_{out}}}\right)
\]

\textbf{Normal version:}

\[
W \sim \mathcal{N}\left(0,\;\frac{2}{n_{in}+n_{out}}\right)
\]

\begin{tcolorbox}[brutal={lavender!40}{purple}{Where Does This Formula Really Come From?}{pen}]
In the main derivation only the forward-propagation condition was derived, but in reality this formula is a \textcolor{textblue}{compromise (\lr{Compromise})} between two opposing conditions: one for preserving variance in forward propagation and the other for preserving gradient variance in backpropagation.

\end{tcolorbox}

\needspace{6\baselineskip}
\subsection{\lr{He} Initialization (Suited to \lr{ReLU} and Its Variants)}

Because \lr{ReLU} zeroes roughly half of the inputs (it removes every negative value), the output variance is halved, like a filter that blocks half of the light passing through. To compensate for this reduction, \lr{He} et al. (2015) proposed:

\[
\text{Var}(w) = \frac{2}{n_{in}}
\]

\[
W\sim\mathcal{N}\left(0,\;\frac{2}{n_{in}}\right)
\]

\begin{tcolorbox}[brutal={yellow!40}{yellow}{The Intuition Behind the Factor of 2}{lightbulb}]
If $z$ is symmetric about zero, $E[\text{ReLU}(z)^2] = \frac12 E[z^2]$ (because half of the values become zero and the other half remain unchanged, exactly as if you flipped a coin and kept its value only when it came up ``heads''). To compensate for this 50\% drop in variance at each layer, the weight variance must be \textcolor{textorange}{twice} the ordinary linear case ($1/n$).

\end{tcolorbox}

\needspace{6\baselineskip}
\subsection{A Guide Table for Choosing the Initialization Method}

{\small\setlength{\tabcolsep}{4pt}\arrayrulecolor{ink}\setlength{\arrayrulewidth}{1pt}\rowcolors{2}{cream}{white}
\begin{longtable}{|p{\dimexpr 0.3607\linewidth-2\tabcolsep-\arrayrulewidth\relax}|p{\dimexpr 0.6243\linewidth-2\tabcolsep-\arrayrulewidth\relax}|}
\hline
\rowcolor{ink}\textcolor{paper}{\textbf{Activation function of the next layer}} & \textcolor{paper}{\textbf{Recommended initialization}} \\ \hline
\endfirsthead
\hline
\rowcolor{ink}\textcolor{paper}{\textbf{Activation function of the next layer}} & \textcolor{paper}{\textbf{Recommended initialization}} \\ \hline
\endhead
\lr{Sigmoid}, \lr{Tanh} & \lr{Xavier/Glorot} \\ \hline
\lr{ReLU}, \lr{Leaky ReLU} & \lr{He} \\ \hline
\lr{GELU} & \lr{He} (or specialized versions used in transformers) \\ \hline
\end{longtable}
}

\needspace{6\baselineskip}
\subsection{Initializing the Biases}

Biases are usually initialized to zero, because it is the weights (not the biases) that break the symmetry among neurons, and starting from zero causes no problem. Exception: in some architectures (such as the forget gate in the \lr{LSTM}, which is outside the scope of this chapter), the initial bias is deliberately set positive.

\needspace{9\baselineskip}
\section{Regularization: Preventing Overfitting}

\begin{tcolorbox}[brutal={cyan!25}{cyan}{The Difference Between ``Learning'' and ``Memorizing''}{info-circle}]
Suppose a student, for a math exam, instead of understanding the method of solving problems, memorizes verbatim the answers to 50 practice problems. On the practice test he gets a perfect score, but when he sees a new question with a slightly different structure, he is completely confused. This is exactly what happens to a neural network too, and it is called \textcolor{textblue}{overfitting (\lr{Overfitting})}.

\end{tcolorbox}

\needspace{6\baselineskip}
\subsection{The Problem of Overfitting}

Overfitting occurs when the model memorizes the specific patterns of the training data (including noise) instead of learning the general pattern that also generalizes to new data. The classic sign: the training error decreases continuously, but the validation loss (\lr{Validation Loss}) begins to increase from some point onward, exactly like a student who, the more he reviews memorized answers, does better on the practice exam but worse on the real exam.

\needspace{6\baselineskip}
\subsection{\lr{L2} Regularization (\lr{Ridge} / \lr{Weight Decay})}

A penalty proportional to the sum of squares of the weights is added to the loss function, as if we told the network ``try to solve the problem with the simplest and smallest weights possible'':

\[
\mathcal{L}_{\text{total}} = \mathcal{L}_{\text{original}}+\frac{\lambda}{2}\sum_l\|\mathbf{W}^{[l]}\|_F^2
\]

where $\|\cdot\|_F$ is the Frobenius norm (the sum of squares of all matrix elements). The derivative of this term with respect to each weight:

\[
\frac{\partial}{\partial W_{jk}}\left[\frac\lambda2\sum W^2\right] = \lambda W_{jk}
\]

So the update rule changes into this form:

\[
W_{jk} \leftarrow W_{jk}-\eta\left(\frac{\partial\mathcal{L}_{\text{original}}}{\partial W_{jk}}+\lambda W_{jk}\right) = (1-\eta\lambda)W_{jk}-\eta\frac{\partial\mathcal{L}_{\text{original}}}{\partial W_{jk}}
\]

\begin{tcolorbox}[brutal={yellow!40}{yellow}{A Simple Interpretation}{lightbulb}]
At each step, the weight is first made slightly ``smaller'' (multiplied by $(1-\eta\lambda)<1$), and then the ordinary gradient is applied, exactly as if every night you set aside part of your wealth (a natural shrinkage) and then, based on your daily performance, add or subtract some. This makes the model tend toward \textcolor{textgreen}{smaller and simpler} weights, which usually generalize better.

\end{tcolorbox}

\needspace{6\baselineskip}
\subsection{\lr{L1 (Lasso)} Regularization}

\[
\mathcal{L}_{\text{total}} = \mathcal{L}_{\text{original}}+\lambda\sum_l\|\mathbf{W}^{[l]}\|_1 = \mathcal{L}_{\text{original}}+\lambda\sum_l\sum_{j,k}|W^{[l]}_{jk}|
\]

Derivative: $\frac{\partial}{\partial W}|W| = \text{sign}(W)$. Unlike \lr{L2}, which ``shrinks'' weights toward zero, \lr{L1} can make weights \textbf{exactly zero} (it creates sparsity, \lr{Sparsity}) because the gradient of the penalty is a constant value (not proportional to the size of the weight), as if instead of ``gradually reducing expenses'' you directly said ``eliminate every unnecessary purchase entirely.''

\needspace{6\baselineskip}
\subsection{\lr{Dropout}}

\begin{tcolorbox}[brutal={cyan!25}{cyan}{A Seemingly Strange Idea That Works Remarkably Well}{info-circle}]
Imagine a football team in which, at every practice, you mark a few random players absent (without them knowing in advance which ones). This prevents the team from depending on just one or two stars; instead, every player must learn to be effective in the absence of the others. \lr{Dropout} implements exactly this idea on the neurons of the network.

\end{tcolorbox}

At each training step, each neuron is randomly ``switched off'' with probability $p$ (usually between 0.2 and 0.5) (its output becomes zero):

\[
\tilde a^{[l]}_i = \frac{m_i}{1-p}\cdot a^{[l]}_i, \qquad m_i\sim\text{Bernoulli}(1-p)
\]

Dividing by $(1-p)$ (\textbf{\lr{Inverted Dropout}}) guarantees that the expected value of the output is the same at training and test time, without needing any change at inference time (\lr{Inference}).

\begin{tcolorbox}[brutal={lime!30}{lime}{Why \lr{Dropout} Is Effective}{check}]
Conceptually, \lr{Dropout} trains a different subnetwork each time, and it can be regarded as a kind of \textcolor{textpurple}{averaging over a large ensemble of smaller networks (\lr{Ensemble})}, each trained on a subset of the neurons. This prevents \textcolor{textpurple}{excessive co-dependence (\lr{Co-adaptation})} among neurons, that is, no neuron can rely solely on the presence of some specific other neuron in order to function correctly.

\end{tcolorbox}

\needspace{6\baselineskip}
\subsection{\lr{Early Stopping}}

The simplest and, in practice, one of the most effective regularization methods: during training, we monitor the validation loss and stop training when this loss fails to improve for several consecutive \lr{epoch}s (\lr{Patience}), even if the training loss is still decreasing, as if in a race, as soon as you notice that your performance is no longer improving (indeed it has started to worsen), instead of continuing uselessly you stop at the best moment. The weights corresponding to the best (lowest) validation loss point are saved and restored.

\needspace{6\baselineskip}
\subsection{\lr{Batch Normalization}}

The idea: normalize the output of each layer (before the activation function) over a batch (\lr{Batch}) so that it has zero mean and unit variance:

\[
\hat z_i = \frac{z_i-\mu_B}{\sqrt{\sigma_B^2+\epsilon}}
\]

where $\mu_B$ and $\sigma_B^2$ are the mean and variance over the current batch. Then two learnable parameters $\gamma$ and $\beta$ allow the network, if needed, to recover the original scale and mean:

\[
y_i = \gamma\hat z_i+\beta
\]

\textbf{Advantages:} reduction of the internal covariate shift (\lr{Internal Covariate Shift}) phenomenon, the possibility of using larger learning rates, reduced sensitivity to initialization, and a mild regularization effect (due to the statistical noise of the batch).

\needspace{6\baselineskip}
\subsection{\lr{Layer Normalization}}

\begin{tcolorbox}[brutal={lime!30}{lime}{Be Sure to Remember This One}{check}]
If you are going to remember deeply only one of these regularization methods, let it be \lr{Layer Normalization}, because this method is the standard in all \textcolor{textpink}{\lr{Transformer}} architectures and today's large language models.

\end{tcolorbox}

Unlike \lr{Batch Normalization}, which normalizes along the batch axis (\lr{Batch}), \lr{Layer Normalization} normalizes along the \textbf{feature} axis (for each sample, independently of the rest of the batch):

\[
\mu = \frac1n\sum_{i=1}^n z_i, \qquad \sigma^2=\frac1n\sum_{i=1}^n(z_i-\mu)^2
\]

\[
\hat z_i = \frac{z_i-\mu}{\sqrt{\sigma^2+\epsilon}}, \qquad y_i=\gamma\hat z_i+\beta
\]

\textbf{Why this matters so much for \lr{LLM}s:} because \lr{Layer Normalization} does not depend on batch size (unlike \lr{Batch Norm}, which becomes unstable for small batches or variable sequence length), this method is the standard in all \lr{Transformer} architectures and today's large language models.

\needspace{6\baselineskip}
\subsection{A Comparison Table of Regularization Methods}

{\small\setlength{\tabcolsep}{4pt}\arrayrulecolor{ink}\setlength{\arrayrulewidth}{1pt}\rowcolors{2}{cream}{white}
\begin{longtable}{|p{\dimexpr 0.2294\linewidth-2\tabcolsep-\arrayrulewidth\relax}|p{\dimexpr 0.3103\linewidth-2\tabcolsep-\arrayrulewidth\relax}|p{\dimexpr 0.4453\linewidth-2\tabcolsep-\arrayrulewidth\relax}|}
\hline
\rowcolor{ink}\textcolor{paper}{\textbf{Method}} & \textcolor{paper}{\textbf{Main mechanism}} & \textcolor{paper}{\textbf{Side effect}} \\ \hline
\endfirsthead
\hline
\rowcolor{ink}\textcolor{paper}{\textbf{Method}} & \textcolor{paper}{\textbf{Main mechanism}} & \textcolor{paper}{\textbf{Side effect}} \\ \hline
\endhead
\lr{L2 (Weight Decay)} & Keeping weights small & Simpler model, no sparsity \\ \hline
\lr{L1 (Lasso)} & Zeroing unimportant weights & Sparsity, implicit feature selection \\ \hline
\lr{Dropout} & Random switching-off of neurons & Implicit \lr{Ensemble} \\ \hline
\lr{Early Stopping} & Stopping training early & Simple, no extra computational cost \\ \hline
\lr{Batch Norm} & Normalization over the batch & More stable and faster training \\ \hline
\lr{Layer Norm} & Normalization over features & Standard in \lr{Transformer/LLM} \\ \hline
\end{longtable}
}

\needspace{9\baselineskip}
\section{Hyperparameter Tuning}

\begin{tcolorbox}[brutal={cyan!25}{cyan}{Parameter versus Hyperparameter}{info-circle}]
A \textcolor{textblue}{parameter} ($\mathbf{W}, \mathbf{b}$) is a value determined \textcolor{textblue}{from the data and by the learning algorithm} (\lr{Backpropagation} + optimizer), exactly like the skills an athlete acquires during training. A \textcolor{textorange}{hyperparameter} is a value determined \textcolor{textorange}{before training starts, by a human or a search algorithm} and is not learned directly from the data, like the training schedule, the duration of each session, or the type of diet that the coach sets in advance.

\end{tcolorbox}

\needspace{6\baselineskip}
\subsection{The Learning Rate}

\needspace{4\baselineskip}
\subsubsection{Analyzing the Effect of the Learning Rate}

\begin{tcolorbox}[brutal={orange!30}{orange}{Two Common and Opposite Errors}{exclamation-triangle}]
\begin{itemize}
\item \textcolor{textorange}{$\eta$ too large:} the update steps jump over the minimum (\lr{Overshoot}); the loss may oscillate or even diverge, like someone who turns the steering wheel so sharply that he always veers off the road.
\item \textcolor{textorange}{$\eta$ too small:} very slow convergence; a high risk of getting stuck in a poor local minimum or a saddle point (\lr{Saddle Point}), like someone who moves so slowly that he never reaches the destination, or who gets stuck in the first small pothole and thinks he has arrived.
\end{itemize}

\end{tcolorbox}

\needspace{4\baselineskip}
\subsubsection{Methods for Finding the Initial Learning Rate}

\textbf{The learning-rate search method (\lr{LR Range Test}):} we increase the learning rate exponentially from a very small value (e.g., $10^{-7}$) to a large value (e.g., $10$) and record the loss at each step. A plot of the loss versus $\log(\eta)$ is drawn; the best learning rate is usually a little before the point at which the loss begins to rise sharply.

\needspace{4\baselineskip}
\subsubsection{Learning Rate Scheduling (\lr{Learning Rate Scheduling})}

\textbf{\lr{Step Decay}:}

\[
\eta_t = \eta_0\cdot\gamma^{\lfloor t/s\rfloor}
\]

where every $s$ steps (or \lr{epoch}s), the learning rate is multiplied by a factor $\gamma<1$ (e.g., 0.5).

\textbf{\lr{Exponential Decay}:}

\[
\eta_t = \eta_0\cdot e^{-kt}
\]

\textbf{\lr{Cosine Annealing}:}

\[
\eta_t = \eta_{\min}+\frac12(\eta_{\max}-\eta_{\min})\left(1+\cos\left(\frac{t}{T}\pi\right)\right)
\]

which produces a smooth decay in the shape of a half cosine from $\eta_{\max}$ to $\eta_{\min}$ over $T$ steps, very common in the training of modern deep networks.

\textbf{\lr{Warm-up}:} at the start of training (the first few thousand steps), instead of starting from the maximum value, the learning rate is gradually increased (linearly or nonlinearly) from a very small value up to $\eta_{\max}$:

\[
\eta_t = \eta_{\max}\cdot\frac{t}{T_{\text{warmup}}}, \qquad t\leq T_{\text{warmup}}
\]

\begin{tcolorbox}[brutal={lime!30}{lime}{Why \lr{Warm-up} Is Essential}{check}]
At the start of training, the weights are random and the gradients can be very large and unstable (especially in very deep networks such as the \lr{Transformer}), like a novice driver who should not drive fast on the very first day. Starting with a large learning rate at this stage can cause early divergence. \lr{Warm-up} gives the optimizer (especially \lr{Adam}, whose estimates $m_t,v_t$ are noisy at the beginning) an opportunity to obtain more stable estimates of the gradient statistics, and then to take larger steps with greater confidence. This technique is a standard part of the training of almost all of today's large language models.

\end{tcolorbox}

\needspace{6\baselineskip}
\subsection{Batch Size}

{\small\setlength{\tabcolsep}{4pt}\arrayrulecolor{ink}\setlength{\arrayrulewidth}{1pt}\rowcolors{2}{cream}{white}
\begin{longtable}{|p{\dimexpr 0.1864\linewidth-2\tabcolsep-\arrayrulewidth\relax}|p{\dimexpr 0.3993\linewidth-2\tabcolsep-\arrayrulewidth\relax}|p{\dimexpr 0.3993\linewidth-2\tabcolsep-\arrayrulewidth\relax}|}
\hline
\rowcolor{ink}\textcolor{paper}{\textbf{Batch size}} & \textcolor{paper}{\textbf{Advantages}} & \textcolor{paper}{\textbf{Disadvantages}} \\ \hline
\endfirsthead
\hline
\rowcolor{ink}\textcolor{paper}{\textbf{Batch size}} & \textcolor{paper}{\textbf{Advantages}} & \textcolor{paper}{\textbf{Disadvantages}} \\ \hline
\endhead
Small (e.g., 8--32) & More noise $\rightarrow$ better generalization (often), less memory & Slower training (little benefit from parallelism) \\ \hline
Large (e.g., 256--4096) & Efficient use of the \lr{GPU}, more accurate gradient estimate & Risk of converging to a sharp minimum, requires more memory \\ \hline
\end{longtable}
}

\textbf{The empirical rule for scaling the learning rate (\lr{Linear Scaling Rule}):} when the batch size is multiplied by $k$, to preserve similar gradient-descent behavior the learning rate should also be increased by roughly a factor of $k$ (together with \lr{Warm-up} to prevent initial instability).

\needspace{6\baselineskip}
\subsection{The Number of \lr{Epoch}s}

\begin{itemize}
\item \textbf{Too few \lr{Epoch}s:} underfitting (\lr{Underfitting}); the model has not yet learned enough patterns.
\item \textbf{Too many \lr{Epoch}s without control:} overfitting (\lr{Overfitting}).
\item Combining with \textbf{\lr{Early Stopping}} (Section 10.5) is the most practical standard way of setting this hyperparameter; instead of manually choosing a fixed number, we let the validation data determine the stopping point.
\end{itemize}

\needspace{6\baselineskip}
\subsection{Other Key Hyperparameters}

{\small\setlength{\tabcolsep}{4pt}\arrayrulecolor{ink}\setlength{\arrayrulewidth}{1pt}\rowcolors{2}{cream}{white}
\begin{longtable}{|p{\dimexpr 0.2399\linewidth-2\tabcolsep-\arrayrulewidth\relax}|p{\dimexpr 0.2399\linewidth-2\tabcolsep-\arrayrulewidth\relax}|p{\dimexpr 0.5051\linewidth-2\tabcolsep-\arrayrulewidth\relax}|}
\hline
\rowcolor{ink}\textcolor{paper}{\textbf{Hyperparameter}} & \textcolor{paper}{\textbf{Description}} & \textcolor{paper}{\textbf{Common starting value}} \\ \hline
\endfirsthead
\hline
\rowcolor{ink}\textcolor{paper}{\textbf{Hyperparameter}} & \textcolor{paper}{\textbf{Description}} & \textcolor{paper}{\textbf{Common starting value}} \\ \hline
\endhead
Number of hidden layers & Depth of the network & Problem-dependent; start simple and increase gradually \\ \hline
Number of neurons per layer & Width of the network & Usually decreasing or constant across hidden layers \\ \hline
\lr{Dropout} rate ($p$) & Strength of regularization & 0.2 to 0.5 \\ \hline
\lr{L2} coefficient ($\lambda$) & Strength of the weight penalty & $10^{-5}$ to $10^{-2}$ \\ \hline
$\beta_1,\beta_2$ in \lr{Adam} & Forgetting rate of the moments & 0.9 and 0.999 (rarely changed) \\ \hline
Value of $\epsilon$ & Numerical stability & $10^{-8}$ \\ \hline
\end{longtable}
}

\needspace{6\baselineskip}
\subsection{Systematic Methods for Hyperparameter Search}

\begin{plainbox}{blue!15}{blue}
\begin{enumerate}
\item \textbf{\lr{Grid Search}:} examining all possible combinations from a grid of predetermined values; accurate but very expensive (exponential growth with the number of hyperparameters). It is like trying every possible combination of the knobs of a device with thousands of settings.
\item \textbf{\lr{Random Search}:} random sampling from the hyperparameter space; in practice often more efficient than \lr{Grid Search} at equal computational cost, because the more important hyperparameters cover more of the search space.
\item \textbf{Bayesian optimization (\lr{Bayesian Optimization}):} modeling the relationship between hyperparameters and performance as a Gaussian process (\lr{Gaussian Process}), and intelligently choosing the next point to try based on this model; more efficient than random search for expensive spaces (such as training large networks), like a detective who after each clue decides more cleverly which clue to follow next.
\end{enumerate}

\end{plainbox}

\needspace{9\baselineskip}
\section{Common Training Problems and Practical Solutions}

\begin{tcolorbox}[brutal={cyan!25}{cyan}{When Things Do Not Go as Planned}{info-circle}]
Even with a full understanding of the mathematics, in practice things always go wrong. This section is like a troubleshooting guide: you see the common symptoms and learn where the root of the problem lies.

\end{tcolorbox}

\needspace{6\baselineskip}
\subsection{Diagnosing \lr{Overfitting} and \lr{Underfitting}}

By plotting the training and validation loss against \lr{Epoch}:

\begin{plainbox}{orange!15}{orange}
\begin{itemize}
\item \textbf{Both losses high and close together $\rightarrow$ \lr{Underfitting}.} Solution: increase the model capacity (more layers/neurons), reduce regularization, train longer, check the learning rate.
\item \textbf{Low training loss, high and rising validation loss $\rightarrow$ \lr{Overfitting}.} Solution: more data (or \lr{Data Augmentation}), adding \lr{Dropout/L2}, reducing model capacity, \lr{Early Stopping}.
\item \textbf{Both losses low and close together $\rightarrow$ Desirable.} This is exactly what we are looking for.
\end{itemize}

\end{plainbox}

\needspace{6\baselineskip}
\subsection{Vanishing Gradient: Practical Solutions}

\begin{plainbox}{red!12}{red}
\begin{enumerate}
\item Replacing \lr{Sigmoid/Tanh} with \lr{ReLU/GELU} in the hidden layers
\item Proper initialization (\lr{He} for \lr{ReLU})
\item \lr{Batch/Layer Normalization}
\item Residual connections (\lr{Residual Connections}): $\mathbf{a}^{[l]} = g(\mathbf{z}^{[l]}) + \mathbf{a}^{[l-1]}$; with this trick, the gradient can reach deeper layers directly through the ``shortcut'' path (without passing through the derivative of the activation function). This idea is the foundation of the \lr{ResNet} architecture and of all \lr{Transformer} blocks.
\end{enumerate}

\end{plainbox}

\needspace{6\baselineskip}
\subsection{Exploding Gradient: Practical Solutions}

\begin{plainbox}{red!12}{red}
\begin{enumerate}
\item \textbf{Gradient clipping (\lr{Gradient Clipping}):} if the gradient norm exceeds a threshold $c$, we rescale it:
\end{enumerate}

\[
\mathbf{g} \leftarrow \mathbf{g}\cdot\min\left(1,\frac{c}{\|\mathbf{g}\|}\right)
\]

\begin{enumerate}[start=2]
\item Reducing the learning rate
\item Proper initialization and \lr{Normalization}
\end{enumerate}

\end{plainbox}

\needspace{6\baselineskip}
\subsection{Dead Neurons}

Solution: use \lr{Leaky ReLU/PReLU/GELU} instead of pure \lr{ReLU}; check and reduce the learning rate if this phenomenon is observed widely; use better initialization.

\needspace{6\baselineskip}
\subsection{Numerical Instability (\lr{NaN/Inf} During Training)}

\begin{tcolorbox}[brutal={red!20}{red}{Common Causes of \lr{NaN}}{exclamation-circle}]
A learning rate that is too large, division by a number near zero (not using $\epsilon$ in the formulas), computing $\log(0)$ in \lr{Cross-Entropy} functions (one must always add a small $\epsilon$ to the argument of the logarithm or use numerically stable forms such as \lr{LogSumExp}), and exponential overflow (\lr{Overflow}) in \lr{Softmax} without the max-subtraction technique (Section 5.7).

\end{tcolorbox}

\needspace{9\baselineskip}
\section{A Complete Implementation of an \lr{MLP} from Scratch}

\begin{tcolorbox}[brutal={cyan!25}{cyan}{From Formula to Executable Code}{info-circle}]
Up to now, everything has been on paper. This section shows how exactly the same formulas that we have proved so far are turned into real, executable Python code, with no ready-made framework, only raw \lr{NumPy}.

\end{tcolorbox}

\needspace{6\baselineskip}

\subsection{Python Implementation (Pure \lr{NumPy}, No Framework)}

\noindent\hyperref[code:example-01]{Code appendix, listing 1}\par

\begin{tcolorbox}[brutal={lime!30}{lime}{This Implementation Is the Theory Itself}{check}]
This implementation shows all the concepts of the chapter, forward propagation, backpropagation, \lr{He/Xavier} initialization, and the \lr{Adam} optimizer, in the form of executable code, and it is the foundation on which frameworks such as \lr{PyTorch} implement the same logic at a far more complex level of abstraction (with automatic gradient computation, \lr{Autograd}). If you understand this code, you have effectively understood what \lr{PyTorch} does behind the scenes.

\end{tcolorbox}

\clearpage

\section*{Engineering Extension: From a Teaching Model to a Deployable System}
\subsection*{Generalization, Capacity, and the Boundary Between Learning and Memorizing}
Minimizing the training error alone is not the final goal. What matters is performance on samples that were not seen during optimization. If the training set is far from the true data distribution, even a network with a very low training error can fail in a production environment. Therefore the data must be split into training, validation, and test sets; the test set should remain untouched until the architecture and hyperparameters have been finalized. For temporal data, a random split usually creates information leakage, and a temporal cut should be used.
For capacity analysis, interpret the number of parameters together with the data size, label noise, the complexity of the target function, and the computational constraints. A larger network is not necessarily a better one; greater capacity can both make it possible to approximate more complex functions and increase the training cost, the memory, and the sensitivity to unsuitable data.
\subsection*{A Protocol for Diagnosing Training Failures}
In every experiment, first check the correctness of tensor shapes, data types, feature scales, and initialization. Then overfit the model on a very small subset; if even this test is impossible, there is likely an error in the implementation, the gradients, or the loss function. After that, analyze the training and validation curves, the gradient distributions, the effective learning rate, and the erroneous samples. Recording the seed, library versions, configuration, and data identifier is essential for reproducing the result.
\begin{keybox} Engineering criterion: before adding more layers or parameters, build a baseline, an overfitting test on small data, and an error analysis. These three steps reveal many hidden bugs. \end{keybox}

\section{Tensor Computation, Automatic Differentiation, and Training Stability}
In a modern implementation, a network is not merely a set of formulas; it is a computational graph over tensors. For an input with batch size $B$, number of features $d_{\mathrm{in}}$, and a hidden layer of width $d_{\mathrm{out}}$, we fix the shape convention from the start:
\[
X\in\mathbb{R}^{B\times d_{\mathrm{in}}},\quad
W\in\mathbb{R}^{d_{\mathrm{in}}\times d_{\mathrm{out}}},\quad
b\in\mathbb{R}^{d_{\mathrm{out}}}.
\]
So $Z=XW+\mathbf{1}b^\top$ has shape $B\times d_{\mathrm{out}}$. Many common bugs are not mathematical errors but inconsistencies of tensor axes, unintended broadcasting of dimensions, or swapping the order of Batch and Feature.

\subsection{Tracking Tensor Shapes}
In every layer, the shapes of the input, weights, bias, output, and gradient should be recorded. For a two-layer network:
\[
H=\phi(XW_1+b_1),\qquad
\hat Y=\operatorname{softmax}(HW_2+b_2).
\]
If $X$ has shape $[B,d_0]$, $W_1$ has shape $[d_0,d_1]$, and $W_2$ has shape $[d_1,C]$, then $H$ has shape $[B,d_1]$ and the logits have shape $[B,C]$. Keep this convention identical across the code, unit tests, and model documentation.

\subsection{Automatic Differentiation and the Computational Graph}
An Autograd system records operations in a graph and, during backpropagation, applies the chain rule from the output nodes to the input nodes. For a scalar function $L=f(g(x))$ we have:
\[
\frac{\partial L}{\partial x}=
\frac{\partial L}{\partial g}\frac{\partial g}{\partial x}.
\]
In practice, one must distinguish between the graph kept for training and inference execution without stored gradients. Unintentionally keeping the graph consumes memory; cutting the graph at the wrong point also stops the training of part of the model.

\subsection{Training versus Inference}
In training, the model usually needs activations, gradients, and the optimizer state; in inference, only the forward computation is needed. Layers such as Dropout and Batch Normalization have state-dependent behavior; therefore switching the model to \lr{eval} mode is part of the inference contract, not an optional optimization.

\subsection{Mixed Precision and Gradient Clipping}
In Mixed Precision, some operations are performed at lower precision to reduce memory and time, but gradient accumulation and sensitive operations may require higher precision. In FP16 training, Loss Scaling is usually used so that small gradients do not round to zero. In contrast, BF16 has a wider exponent range and is often the simpler choice on supporting hardware.
\[
g' = g\cdot \min\left(1,\frac{\tau}{\|g\|_2+\epsilon}\right)
\]
This relation shows norm-based Gradient Clipping. The threshold $\tau$ should be chosen by monitoring the distribution of the gradient norm; a very small value slows learning and a very large value makes the protective effect meaningless.

\begin{keybox}
Before changing the architecture or the learning rate, record the tensor shapes, NaN/Inf values, the gradient norm, and the difference between the outputs in training mode and in inference mode. These four checks quickly reveal many hard-to-find bugs.
\end{keybox}
\part{Infrastructure and Foundations of Language Models}
\chapter{Tokenization and Embedding}

\begin{tcolorbox}[brutal={cyan!25}{cyan}{About This Chapter}{info-circle}]
In the previous chapter, we built the foundations of neural networks from scratch through \lr{Backpropagation} and optimizers. But one fundamental question remains unanswered: \textcolor{textpurple}{a neural network works only with numbers; so how do we give it the word ``hello'' or the sentence ``the weather is nice today''?} This chapter answers exactly this question, from the simplest solutions to the most sophisticated modern methods, with full mathematics. The goal is that, when you finish this chapter, you know exactly what precise mathematical events happen to your text when you type a sentence into \lr{ChatGPT} or any other language model, before even the first layer of its neural network sees it. This chapter has been written in great detail; the aim is that no question remains for you and that you can enter the next chapter (the \lr{Attention} mechanism) with complete confidence.

\end{tcolorbox}

\section{What Are a Language Model and Natural Language Processing?}

\begin{tcolorbox}[brutal={cyan!25}{cyan}{Two Terms You Must Keep Apart}{info-circle}]
\textcolor{textblue}{Natural language processing (\lr{Natural Language Processing}, or \lr{NLP})} is the general name of the branch of artificial intelligence whose goal is for machines to understand, analyze, and generate human language; from spell correction to machine translation, sentiment analysis, question answering, and chatbots. \textcolor{textblue}{A language model (\lr{Language Model}, or \lr{LM})} is a specific and very important tool within this branch: a model that learns to estimate the probability of a sequence of words, or in simpler terms, learns to answer ``given the words that have come so far, what will the next word probably be?''

\end{tcolorbox}

Mathematically, a language model is nothing but a function that looks at a sequence of words $w_1, w_2, \dots, w_{t-1}$ and returns a probability distribution over the next word $w_t$:

\[
P(w_t \mid w_1, w_2, \dots, w_{t-1})
\]

Using the chain rule of probability (\lr{Chain Rule of Probability}), the total probability of a sentence can be written as the product of successive conditional probabilities:

\[
P(w_1, w_2, \dots, w_T) = \prod_{t=1}^{T} P(w_t \mid w_1, \dots, w_{t-1})
\]

\begin{tcolorbox}[brutal={yellow!40}{yellow}{An Analogy for This Formula}{lightbulb}]
Think of playing a ``guess the sentence'' game with a friend: he says a word, you must guess what the next word is, then he says the actual word and the game goes on. The better you are at guessing the next word (that is, the higher the probability you assign to the correct word), the better a ``language model'' you have in your mind. An artificial language model practices exactly this game, but on billions of real sentences, until it becomes extraordinarily skilled at guessing the next word.

\end{tcolorbox}

This seemingly simple ability (predicting the next word), when carried out at a very large scale (billions of parameters, trillions of words of training text, the \lr{Transformer} architecture that we will see in the later chapters), turns into models such as \lr{GPT} that can write poetry, write code, reason, and answer complex questions. The astonishing point here is that none of these complex abilities was explicitly taught to the model; everything has \lr{emerged} (\lr{Emergent}) from optimizing a simple objective (correctly guessing the next word).

\begin{tcolorbox}[brutal={orange!30}{orange}{But Before We Get Here, There Is a Big Obstacle}{exclamation-triangle}]
The formula $P(w_t \mid w_1,\dots,w_{t-1})$ looks simple, but computing it requires a neural network, and a neural network (as we saw fully in the previous chapter) \textcolor{textorange}{works only with numbers and vectors, not with words or letters}. So the path from raw text (say a Persian or English paragraph) to an input that a neural network can understand must pass through several vital steps, which are the main subject of this chapter.

\end{tcolorbox}

The complete path from raw text to a numerical vector usable in a neural network consists of the following three stages:

\begin{plainbox}{blue!15}{blue}
\begin{enumerate}
\item The raw text must be split into smaller units (words, subwords, or characters); we call this \textbf{tokenization (\lr{Tokenization})}.
\item Each unit (token) must be converted into a number or numerical vector; we call this \textbf{numerical representation or vectorization (\lr{Vectorization})}.
\item These numbers must be constructed so that they also preserve the \textbf{meaning and similarity} among words; this final goal is the concept of the \textbf{embedding (\lr{Embedding})}.
\end{enumerate}

\end{plainbox}

\begin{tcolorbox}[brutal={cyan!25}{cyan}{An Interesting Historical Note on the Evolution of \lr{NLP}}{info-circle}]
It is interesting to know that \lr{NLP} existed decades before the rise of deep learning, but with very different tools. In the 1950s through the 1990s, most \lr{NLP} systems were based on \textcolor{textpurple}{hand-written grammatical rules by linguists} (for example ``if the verb has this form, the subject must be such-and-such''). These methods worked for simple languages but were extremely brittle in the face of the complexity and endless exceptions of natural human language; one small linguistic exception could break an entire rule-based system. From the 1990s onward, \textcolor{textpurple}{statistical} approaches (such as the very \lr{TF-IDF} that we will see below) became common; instead of manual rules, counting and probability were used, and models no longer needed to know ``why'' a pattern occurs, only ``how often'' it occurs. From 2013 (with the rise of \lr{Word2Vec}) onward, the era of \textcolor{textpurple}{learned embeddings} began, in which, for the first time, a machine could automatically extract the concept of ``semantic similarity'' from raw data, without any human manually defining these similarities. From 2017 (with the introduction of the \lr{Transformer} architecture) onward, we entered today's era of large language models, in which even the very notion of ``the meaning of a word'' is no longer fixed but is dynamic and variable depending on the sentence in which the word appears. In the rest of this chapter, we follow exactly this evolutionary path (from the oldest and simplest methods to today's standards) with complete mathematics.

\end{tcolorbox}

In what follows, we examine precisely these three stages (from the simplest possible idea to today's industry-standard methods) with full mathematics and without any gaps. First of all, we need to learn the mathematical tool for measuring the ``similarity'' between two vectors; because this tool is constantly useful to us throughout the chapter, from evaluating the quality of embeddings to understanding why some formulas are the way they are.

\needspace{9\baselineskip}
\section{Why Does a Machine Need Numbers at All?}

\begin{tcolorbox}[brutal={cyan!25}{cyan}{A Reminder from the Previous Chapter}{info-circle}]
In the chapter on the foundations of neural networks, we saw that each neuron ultimately performs a very simple mathematical operation:
\[
z = \mathbf{w}^T\mathbf{x}+b
\]
This formula has a \textcolor{textgreen}{definite and non-negotiable assumption}: $\mathbf{x}$ must be a vector of real numbers. A computer (even today's most powerful supercomputers) has no inherent understanding of the letter ``s'' or the word ``book''; the only thing processed at the physical level of the hardware is a sequence of bits and numbers. Even when you save a text in a file, each letter is in fact represented by a standard numerical code (such as \lr{UTF-8}); but this raw character-level encoding is completely useless for understanding \textcolor{textgreen}{meaning}, because there is no relationship between the numerical codes of the letters that make up a word and the meaning of that word. The Unicode code of the letter ``s'' has no connection with that of the letter ``g'' that would show that the words ``dog'' and ``cat'' are both pets.

\end{tcolorbox}

So the first and most fundamental challenge in building any natural language processing system is this: \textbf{how do we convert a linguistic symbol (a letter, a word, a sentence) into a numerical representation such that this representation preserves enough semantic and syntactic information to perform useful computations?}

\begin{tcolorbox}[brutal={orange!30}{orange}{This Seemingly Simple Task Is Actually Very Deep}{exclamation-triangle}]
You might think it is enough to give each word an arbitrary number (say ``apple''=1, ``banana''=2, ``airplane''=3) and the problem is solved! But this approach has a deep philosophical-mathematical problem: \textcolor{textorange}{the numbers 1 and 2 naturally have an ordinal and distance relation} (2 is closer to 1 than 3 is), whereas there is no reason for ``apple'' to be closer to ``banana'' than to ``airplane'' merely because of our numbering! If a neural network receives these raw numbers as ordinary numerical input, it may wrongly learn that ``airplane'' (number 3) lies exactly between ``apple'' (number 1) and a hypothetical word with number 5, whereas this is a completely meaningless and artificial relation. This means that a raw, arbitrary numbering creates spurious and misleading numerical relations among words that have no semantic root. The correct solution of this problem is exactly the subject of the rest of this chapter.

\end{tcolorbox}

A good numerical representation must have at least three properties:

\begin{plainbox}{lime!20}{lime}
\begin{itemize}
\item \textbf{Processability:} it should be in a form in which mathematical operations (matrix multiplication, addition, differentiation) are meaningful and computable.
\item \textbf{Preservation of meaning (ideally):} words that are semantically close (such as ``king'' and ``queen'') should also be close to each other in the numerical space.
\item \textbf{Computational and memory efficiency:} even with a vocabulary that can contain hundreds of thousands of words, the representation should not cause an explosion of memory or computation.
\end{itemize}

\end{plainbox}

As we will see, the history of \lr{NLP} is exactly the story of the effort to approach these three goals ever more closely; from primitive and simple methods that satisfied only the first goal, to modern methods that solve all three with great mathematical elegance.

\needspace{9\baselineskip}
\section{The Concept of Distance in Vector Space}

\begin{tcolorbox}[brutal={cyan!25}{cyan}{Why We Learn This Tool Right at the Start}{info-circle}]
In the rest of this chapter we repeatedly encounter vectors that are meant to represent a ``word,'' and the question always arises: \textcolor{textpurple}{given two vectors, how do we say precisely and quantitatively how ``similar'' they are?} If we want to evaluate the quality of an embedding algorithm (such as \lr{Word2Vec}, which we see later), we need exactly this tool. For this reason, before entering the discussion of embeddings, we fully learn the two main mathematical measures of distance/similarity.

\end{tcolorbox}

\subsection{Euclidean Distance}

The simplest and most intuitive measure of distance is the ordinary ruler distance you learned in school geometry; only this time in a $d$-dimensional space instead of the usual two-dimensional one:

\[
d_{\text{Euclidean}}(\mathbf{u},\mathbf{v}) = \|\mathbf{u}-\mathbf{v}\|_2 = \sqrt{\sum_{i=1}^{d}(u_i-v_i)^2}
\]

\begin{tcolorbox}[brutal={yellow!40}{yellow}{A Generalization of the Pythagorean Theorem}{lightbulb}]
This formula is nothing but a direct generalization of the Pythagorean theorem (in two-dimensional space you compute the distance between two points as $\sqrt{(x_1-x_2)^2+(y_1-y_2)^2}$) to a space with an arbitrary number $d$ of dimensions. The smaller $d_{\text{Euclidean}}$ is, the closer the two vectors are.

\end{tcolorbox}

\begin{tcolorbox}[brutal={orange!30}{orange}{The Problem with Euclidean Distance for Word Embeddings}{exclamation-triangle}]
Euclidean distance is very sensitive to the \textcolor{textorange}{magnitude (\lr{Magnitude})} of the vector. In many embedding algorithms that we see later, the magnitude of a word's vector can be related to the frequency of that word in the training data, not merely to its meaning. This means two synonymous words with very different frequencies in the training data may have a relatively large Euclidean distance, even if the \textcolor{textorange}{direction} of their vectors (which encodes meaning) is almost identical.

\end{tcolorbox}

\subsection{Cosine Similarity}

\begin{tcolorbox}[brutal={yellow!40}{yellow}{The Key Idea: Direction Matters More Than Magnitude}{lightbulb}]
Instead of measuring the straight-line distance between two points, cosine similarity asks: \textcolor{textblue}{what angle do these two vectors make with each other?} If two vectors point in exactly the same direction (angle of zero degrees), their similarity is maximal, regardless of how large or small their magnitudes are. Imagine two arrows on a magnetic board: it does not matter how long each is; what matters is which way each one points.

\end{tcolorbox}

\textbf{Derivation from the geometric definition of the inner product:} we know that the inner product of two vectors is related to the angle between them:

\[
\mathbf{u}\cdot\mathbf{v} = \|\mathbf{u}\|\|\mathbf{v}\|\cos\theta
\]

Solving this equation for $\cos\theta$:

\[
\boxed{\text{cosine\_sim}(\mathbf{u},\mathbf{v}) = \cos\theta = \frac{\mathbf{u}\cdot\mathbf{v}}{\|\mathbf{u}\|\|\mathbf{v}\|} = \frac{\sum_{i=1}^{d}u_iv_i}{\sqrt{\sum_{i=1}^{d}u_i^2}\sqrt{\sum_{i=1}^{d}v_i^2}}}
\]

\begin{plainbox}{lavender!30}{purple}
\textbf{Interpreting the range of values:}

\begin{itemize}
\item $\text{cosine\_sim}=1$: the two vectors point in exactly the same direction (perfect similarity)
\item $\text{cosine\_sim}=0$: the two vectors are orthogonal (unrelated in direction)
\item $\text{cosine\_sim}=-1$: the two vectors point in exactly opposite directions (complete opposition, conceptually antonymous)
\end{itemize}

\end{plainbox}

\subsection{The Mathematical Relationship Between Euclidean Distance and Cosine Similarity}

\begin{tcolorbox}[brutal={lime!30}{lime}{A Beautiful and Practical Mathematical Note}{check}]
If both vectors are \textcolor{textgreen}{normalized} (that is, $\|\mathbf{u}\|=\|\mathbf{v}\|=1$, which are called unit vectors, or \lr{Unit Vector}s), an exact relationship between these two measures can be proved.
\end{tcolorbox}

We expand the squared Euclidean distance:

\[
\|\mathbf{u}-\mathbf{v}\|^2 = (\mathbf{u}-\mathbf{v})\cdot(\mathbf{u}-\mathbf{v}) = \mathbf{u}\cdot\mathbf{u} - 2\mathbf{u}\cdot\mathbf{v} + \mathbf{v}\cdot\mathbf{v} = \|\mathbf{u}\|^2 - 2\mathbf{u}\cdot\mathbf{v} + \|\mathbf{v}\|^2
\]

Assuming unit vectors ($\|\mathbf{u}\|^2=\|\mathbf{v}\|^2=1$):

\[
\|\mathbf{u}-\mathbf{v}\|^2 = 1 - 2\mathbf{u}\cdot\mathbf{v} + 1 = 2(1-\mathbf{u}\cdot\mathbf{v})
\]

and since for unit vectors $\mathbf{u}\cdot\mathbf{v} = \cos\theta$:

\[
\boxed{\|\mathbf{u}-\mathbf{v}\|^2 = 2(1-\text{cosine\_sim}(\mathbf{u},\mathbf{v}))}
\]

\begin{tcolorbox}[brutal={cyan!25}{cyan}{The Practical Consequence of This Relation}{info-circle}]
This relation shows that \textcolor{textpurple}{for normalized vectors, Euclidean distance and cosine similarity are completely equivalent and convertible one-to-one}; minimizing one is exactly equivalent to maximizing the other. For this reason, in many practical similarity-search implementations (such as vector databases, which are the foundation of \lr{RAG} systems in large language models), all vectors are first normalized and then plain Euclidean distance (which can be computationally faster) is used, while conceptually exactly the cosine similarity is obtained.
\end{tcolorbox}

\textbf{Why cosine similarity is the industry-standard choice for word embeddings:}

\begin{plainbox}{blue!15}{blue}
\begin{itemize}
\item Indifferent to the absolute magnitude of the vector (which can be distorted by word frequency rather than meaning)
\item Fast and scalable computation, especially with pre-normalized vectors
\item A bounded and interpretable output range ($[-1,1]$), unlike Euclidean distance, whose range depends on the scale of the data
\end{itemize}

\end{plainbox}

\textbf{A quick implementation in Python:}

\noindent\hyperref[code:example-02]{Code appendix, listing 2}\par

\begin{tcolorbox}[brutal={lime!30}{lime}{Keep This Tool with You}{check}]
From here on, wherever we speak of ``words close to each other in embedding space'' or ``semantic similarity,'' we mean exactly this cosine similarity (or its Euclidean equivalent for normalized vectors). This measure is our main ruler for judging whether an embedding method has truly understood meaning or not.
\end{tcolorbox}

\needspace{9\baselineskip}
\section{Classical Vectorization Methods}

\begin{tcolorbox}[brutal={cyan!25}{cyan}{From Simple to Complex}{info-circle}]
Before reaching the intelligent, learning-based methods (\lr{Word2Vec}, \lr{GloVe}, and modern embeddings), we must become familiar with a family of \textcolor{textorange}{classical, deterministic, non-learning} methods; methods in whose construction no neural network is involved, but which are built merely on counting and simple statistics of word occurrences. Despite their simplicity, these methods are still used in many practical applications (search, spam filtering, simple text classification), and understanding them is a prerequisite for a deeper understanding of modern methods. Now that we have the similarity-measuring tool (the previous section), we can show exactly why these classical methods fail semantically.
\end{tcolorbox}

\subsection{\lr{One-hot Encoding}}

\begin{tcolorbox}[brutal={yellow!40}{yellow}{The Simplest Possible Representation}{lightbulb}]
Imagine you have a classroom of 50 students and you want to represent each person's attendance with a vector. For each student, you build a 50-element vector that is zero everywhere except for a single 1 in exactly the position assigned to that student. \lr{One-hot Encoding} implements exactly this idea for words.
\end{tcolorbox}

Suppose our vocabulary (\lr{Vocabulary}) consists of $|V|$ unique words. For the word $w_i$, which sits at position $i$ of the vocabulary, its \lr{One-hot} vector is defined as follows:

\[
\mathbf{e}_i \in \{0,1\}^{|V|}, \qquad (\mathbf{e}_i)_j = \begin{cases}1 & j=i\\0 & j\neq i\end{cases}
\]

\textbf{A numerical example:} suppose our vocabulary contains only four words: $V=\{\text{apple}, \text{banana}, \text{airplane}, \text{book}\}$ (that is, $|V|=4$). Then:

\[\adjustbox{max width=\linewidth}{$\displaystyle \text{apple} \to [1,0,0,0], \quad \text{banana} \to [0,1,0,0], \quad \text{airplane} \to [0,0,1,0], \quad \text{book} \to [0,0,0,1]$}\]

\begin{tcolorbox}[brutal={red!20}{red}{An Exact Demonstration of the Problem Using the Previous Section's Tool}{exclamation-circle}]
Now, with the cosine similarity we just learned, let us show exactly why \lr{One-hot} is semantically useless. The cosine similarity between two distinct \lr{One-hot} vectors:
\[
\text{cosine\_sim}(\mathbf{e}_i,\mathbf{e}_j) = \frac{\mathbf{e}_i\cdot\mathbf{e}_j}{\|\mathbf{e}_i\|\|\mathbf{e}_j\|} = \frac{0}{1\times1} = 0 \quad \forall i\neq j
\]
That is, mathematically, the similarity of ``apple'' and ``banana'' (two fruits, semantically close) is exactly equal to the similarity of ``apple'' and ``airplane''; both are zero! All \lr{One-hot} vectors are at exactly the same distance from one another (they are orthogonal, \lr{Orthogonal}); this representation carries no semantic information. In addition to this semantic problem, the very high dimensionality of this representation (for $|V|=100{,}000$ words, each word becomes a sparse 100-thousand-dimensional vector) and the inability to represent new, unseen words (the \lr{Out-of-Vocabulary} problem) are also among its fundamental drawbacks.
\end{tcolorbox}

\subsection{\lr{Bag of Words (BoW)}}

\begin{tcolorbox}[brutal={yellow!40}{yellow}{A Bag Full of Words, with No Order}{lightbulb}]
Imagine you write a sentence, then cut all the words onto separate pieces of paper and drop them into a bag; the order of the words is completely lost and only the number of occurrences of each word remains. This is exactly the idea of \lr{Bag of Words}.
\end{tcolorbox}

For a document (\lr{Document}) $d$, its \lr{BoW} vector is defined as follows:

\[
\mathbf{v}_d \in \mathbb{R}^{|V|}, \qquad (\mathbf{v}_d)_i = \text{count}(w_i, d)
\]

\textbf{A numerical example:} consider two sentences:

\begin{plainbox}{orange!15}{orange}
Document 1: ``I like apples and I like bananas too''

Document 2: ``I do not like airplanes''
\end{plainbox}

With the vocabulary $V=\{\text{apple}, \text{banana}, \text{airplane}, \text{like}, \text{I}, \text{do}, \text{not}, \text{and}, \text{too}\}$ (9 words), the \lr{BoW} vectors (words are counted after lemmatization, so ``apples'' counts as ``apple''):

\[
\mathbf{v}_{d_1} = [1, 1, 0, 2, 2, 0, 0, 1, 1], \qquad \mathbf{v}_{d_2} = [0, 0, 1, 1, 1, 1, 1, 0, 0]
\]

\begin{tcolorbox}[brutal={orange!30}{orange}{The Main Problem of \lr{BoW}}{exclamation-triangle}]
\lr{BoW} completely ignores \textcolor{textorange}{word order}. The sentences ``the dog bit the cat'' and ``the cat bit the dog'' will have an identical \lr{BoW} vector, even though their meanings are completely different (who did the biting?). This limitation led later methods to turn to solutions that preserve at least part of the order.
\end{tcolorbox}

\subsection{\lr{n-gram}: A Half-Solution to the Order Problem}

The idea of the \lr{n-gram} is that instead of counting individual words (called a \textbf{\lr{Unigram}}, or 1-\lr{gram}), we take consecutive sequences of $n$ words as the unit of counting:

\[
\text{n-gram}(w_1,\dots,w_n) = (w_1, w_2, \dots, w_n)
\]

\begin{plainbox}{blue!15}{blue}
For the sentence ``the dog bit the cat'':

\begin{itemize}
\item \textbf{\lr{Unigram} (1-\lr{gram}):} \{the, dog, bit, the, cat\}
\item \textbf{\lr{Bigram} (2-\lr{gram}):} \{(the, dog), (dog, bit), (bit, the), (the, cat)\}
\item \textbf{\lr{Trigram} (3-\lr{gram}):} \{(the, dog, bit), (dog, bit, the), (bit, the, cat)\}
\end{itemize}

\end{plainbox}

Using \lr{Bigram}s, the sentences ``the dog bit the cat'' and ``the cat bit the dog'' will no longer have the same vector, because they produce different consecutive pairs; this means that the \lr{n-gram} preserves at least some local order information.

\begin{tcolorbox}[brutal={red!20}{red}{The Curse of Dimensionality (\lr{Curse of Dimensionality})}{exclamation-circle}]
If the vocabulary has $|V|$ words, the number of possible \lr{Bigram}s is theoretically up to $|V|^2$, and the number of possible \lr{Trigram}s up to $|V|^3$. For $|V|=50{,}000$, this means a potential space of $2.5$ billion possible \lr{Bigram}s! Even though most of these combinations never occur in real text (which again creates a severe sparsity problem), increasing $n$ quickly becomes unmanageable. For this reason, in practice an \lr{n-gram} with $n>3$ is rarely used.
\end{tcolorbox}

\subsection{\lr{TF-IDF}: Intelligent Weighting of Words}

\begin{tcolorbox}[brutal={cyan!25}{cyan}{A Key Insight}{info-circle}]
In raw \lr{BoW}, words such as ``the,'' ``and,'' and ``is'' (which linguists call \textcolor{textpurple}{stop words, or \lr{Stop Words}}) appear with high frequency in almost every document, yet carry no distinguishing information about the specific content of that document. \lr{TF-IDF} is a clever mathematical formula that says: \textcolor{textpurple}{the importance of a word in a document should increase with its repetition in that same document and decrease with its frequency across the entire dataset.}
\end{tcolorbox}

\textbf{The first component: Term Frequency (\lr{Term Frequency}):}

\[
\text{TF}(w,d) = \frac{\text{count}(w,d)}{\sum_{w'\in d}\text{count}(w',d)}
\]

\textbf{The second component: Inverse Document Frequency (\lr{Inverse Document Frequency}):}

\[
\text{IDF}(w,D) = \log\left(\frac{N}{|\{d\in D: w\in d\}|}\right)
\]

\begin{tcolorbox}[brutal={cyan!25}{cyan}{Why the Logarithm?}{info-circle}]
If a word appears in all $N$ documents, $\log(1)=0$; that is, the \lr{IDF} of this word becomes exactly zero. If a word appears in only one document out of a thousand, $\log(1000/1)\approx 6.9$. Using the \textcolor{textblue}{logarithm} makes this growth in importance \textcolor{textblue}{compressed and controlled}.
\end{tcolorbox}

\textbf{The final \lr{TF-IDF} formula:}

\[
\boxed{\text{TF-IDF}(w,d,D) = \text{TF}(w,d)\times\text{IDF}(w,D)}
\]

\begin{tcolorbox}[brutal={lime!30}{lime}{A Complete Numerical Example}{check}]
Suppose we have $N=1000$ documents. The word ``apple'' appears 3 times in the 100 words of document $d$, and appears in 50 of the 1000 documents:
\[
\begin{aligned}
\text{TF}(\text{apple},d) &= 0.03,\\
\text{IDF}(\text{apple},D) &= \log(20)\approx 2.996,\\
\text{TF-IDF} &= 0.03\times 2.996\approx 0.0899.
\end{aligned}
\]
For ``the,'' which appears 10 times in the same document and in all 1000 documents:
\[
\text{TF}(\text{the},d)=0.1, \qquad \text{IDF}(\text{the},D)=\log(1)=0, \qquad \text{TF-IDF}=0
\]
\end{tcolorbox}

\textbf{The smoothed version (\lr{Smoothed IDF}):}

\[
\text{IDF}_{\text{smooth}}(w,D) = \log\left(\frac{N+1}{|\{d\in D: w\in d\}|+1}\right)+1
\]

which, with a technique similar to \lr{Laplace Smoothing}, prevents division by zero for unseen words.

\noindent\hyperref[code:example-03]{Code appendix, listing 3}\par

\begin{tcolorbox}[brutal={orange!30}{orange}{However, \lr{TF-IDF} Still Has the Fundamental Limitation of \lr{BoW}}{exclamation-triangle}]
Despite this clever weighting, \lr{TF-IDF} is still built on the same \lr{BoW} vector and \textcolor{textorange}{ignores word order and models no semantic similarity between different words}; with the same cosine similarity measure learned above, you can check for yourself that the \lr{TF-IDF} vectors of ``apple'' and ``banana'' are exactly as unrelated as those of ``apple'' and ``airplane,'' unless they happen to appear together in the same documents. This is exactly the gap that the concept of the \textcolor{textorange}{embedding} in the next section (which, now fully equipped with the similarity-measuring tool, we are ready to study in depth) aims to fill.
\end{tcolorbox}

\needspace{9\baselineskip}
\section{The Concept of the Embedding}

\begin{tcolorbox}[brutal={cyan!25}{cyan}{The Revolutionary Idea}{info-circle}]
All the methods of the previous section (\lr{One-hot}, \lr{BoW}, \lr{TF-IDF}) shared a common feature: very high-dimensional, sparse (mostly zero) vectors with, as we proved using cosine similarity, no semantic information between the different dimensions. \textcolor{textpurple}{The embedding (\lr{Word Embedding})} turns this paradigm completely on its head: instead of vectors with thousands of dimensions that are mostly zero, it maps each word into a \textcolor{textpurple}{dense (\lr{Dense})}, low-dimensional space (usually between 50 and 1000 dimensions), in such a way that this space automatically learns semantic similarities from the data. This section is the longest and perhaps the most important section of this chapter, because every modern language model, without exception, begins with this idea.
\end{tcolorbox}

\subsection{The Distributional Hypothesis}

\begin{tcolorbox}[brutal={cyan!25}{cyan}{The Sentence That Started a Revolution}{info-circle}]
In 1957, the British linguist John Rupert Firth wrote a famous sentence: \textcolor{textpurple}{``You shall know a word by the company it keeps''} (\lr{You shall know a word by the company it keeps}). This seemingly simple sentence is the mathematical foundation of all modern embedding methods. The idea is: words that appear in \textcolor{textpurple}{similar contexts (\lr{Context})} have similar meanings. For example, the words ``dog'' and ``cat'' often appear in similar sentences (``... loves me,'' ``... eats food,'' ``... is at home''), whereas ``dog'' and ``democracy'' are rarely seen in similar contexts.
\end{tcolorbox}

This idea had been raised even earlier than Firth; the American linguist Zellig Harris argued similarly in the 1950s that ``words that are distributed in similar linguistic environments have similar meanings.'' What turns this idea from a mere linguistic intuition into a \textbf{computable tool} is that ``context'' can be defined precisely and quantitatively: the words that appear within a window of a few words around a target word. With this precise definition, word co-occurrence statistics (\lr{Co-occurrence Statistics}) can be used as a learning signal; exactly what all the algorithms of this section (from \lr{GloVe} to \lr{Word2Vec}) implement with precise mathematical tools.

\subsection{The Precise Mathematical Definition of an Embedding}

An embedding is nothing but a \textbf{mapping function} (or, equivalently, a \textbf{learnable matrix}) that maps every word of the vocabulary to a real vector of fixed dimension $d$:

\[
E: V \to \mathbb{R}^d, \qquad E(w_i) = \mathbf{v}_i \in \mathbb{R}^d
\]

where usually $d \ll |V|$ (the embedding dimension is much smaller than the vocabulary size; e.g., $d=300$ versus $|V|=100{,}000$). In terms of implementation, this mapping is nothing but an \textbf{embedding matrix}:

\[
\mathbf{E} \in \mathbb{R}^{|V|\times d}
\]

whose $i$-th row is the embedding vector of the $i$-th word of the vocabulary. The operation of ``looking up the embedding of a word'' is mathematically equivalent to multiplying that word's \lr{One-hot} vector by this matrix:

\[
\mathbf{v}_i = \mathbf{e}_i^T\mathbf{E}
\]

\begin{tcolorbox}[brutal={yellow!40}{yellow}{An Important Computational Note}{lightbulb}]
In practice, we never actually perform the matrix multiplication above! Because $\mathbf{e}_i$ has only one nonzero element, this product is equivalent to \textcolor{textblue}{simply picking out the $i$-th row of the matrix $\mathbf{E}$}; a table lookup operation (\lr{Lookup Table}) that in deep learning libraries is done by simple indexing (such as \lr{embedding\_matrix[i]}) and is infinitely faster than a real matrix multiplication. Nevertheless, mathematically, and for proving how the gradient reaches this matrix (which we learned in the previous chapter with \lr{Backpropagation}), it is useful to regard this operation as exactly equivalent to an ordinary matrix multiplication; because this means that the embedding layer is, mathematically, just another simple linear layer with $\mathbf{W}=\mathbf{E}^T$ and no bias.
\end{tcolorbox}

\subsection{Why the Embedding Matrix Is Itself a Learnable Parameter}

A point that newcomers often overlook is this: the matrix $\mathbf{E}$ is \textbf{not predetermined or hand-made}; exactly like the weights $\mathbf{W}^{[l]}$ we saw in the previous chapter, this matrix is also a set of learnable parameters that is updated by \lr{Backpropagation} and gradient descent. The fundamental question is: \textbf{with what objective function should we train this matrix so that its values become meaningful?} Exactly this question is the main subject of the \lr{Word2Vec} and \lr{GloVe} algorithms in the following sections of this chapter; but before reaching them, let us explore more deeply the mathematical properties and behavior of the embedding space itself.

\subsection{Why Does Dimensionality Reduction Not Lose Information (Indeed, It Improves It)?}

\begin{tcolorbox}[brutal={lime!30}{lime}{A Key Statistical Intuition}{check}]
One might think that compressing the information of a word from a 100-thousand-dimensional vector (\lr{One-hot}) into a 300-dimensional vector must necessarily cause information loss. But here is the point: the \lr{One-hot} vector \textcolor{textgreen}{had no useful semantic information to begin with} that we could lose! This vector carries only $\log_2(|V|)$ bits of identity information (``which word is this''), not semantic information (``what does this word mean and which words is it related to''). Instead of retaining one ``sparse and meaningless'' dimension per word, the embedding uses the statistical patterns of word co-occurrence in huge texts to build a \textcolor{textgreen}{dense space full of meaning}; something like the intelligent compression of an image, which instead of storing each pixel understands and stores the main patterns of the image.
\end{tcolorbox}

From a statistical viewpoint, this can be explained with a ``degrees of freedom'' (\lr{Degrees of Freedom}) argument: the number of unique words in a language is very large (hundreds of thousands), but the number of \textbf{independent semantic concepts} that these words represent is much smaller; language has a great deal of redundancy (\lr{Redundancy}) (synonyms, derivations, different inflections of one root). The implicit assumption of an embedding is that this underlying semantic structure can be represented in a space with far fewer dimensions than $|V|$ (say a few hundred); exactly as the geographic position of every city on the surface of the earth (which is a curved two-dimensional surface) can be fully specified with just two numbers (latitude and longitude), even though millions of distinct places exist on it.

\subsection{The Astonishing Geometric Properties of the Embedding Space}

One of the most astonishing properties of good embeddings is their ability to preserve \textbf{linear semantic relations}. The famous example:

\[
E(\text{king}) - E(\text{man}) + E(\text{woman}) \approx E(\text{queen})
\]

\begin{tcolorbox}[brutal={cyan!25}{cyan}{Interpreting This Magical Equation}{info-circle}]
This equation says: the difference vector ``king minus man'' represents something like the ``abstract concept of royalty/power,'' and when we add this concept to ``woman,'' we arrive at a vector close to ``queen.'' This means the embedding space encodes not only similarity but also \textcolor{textblue}{structural relations between concepts} as linear directions in the vector space; a phenomenon that none of the classical methods of the previous section (\lr{One-hot}, \lr{BoW}, \lr{TF-IDF}) is able to reproduce.
\end{tcolorbox}

This phenomenon is known as \textbf{linear compositionality (\lr{Linear Compositionality})} and, in practice, is measured using the same cosine similarity we learned: to solve an analogy such as ``man is to king as woman is to \_\_\_,'' we compute the vector $E(\text{king})-E(\text{man})+E(\text{woman})$ and then search the entire vocabulary for the word with the highest cosine similarity to this computed vector:

\[
\hat{w} = \arg\max_{w\in V} \text{cosine\_sim}\big(E(w),\; E(\text{king})-E(\text{man})+E(\text{woman})\big)
\]

\begin{tcolorbox}[brutal={orange!30}{orange}{This Property Is Not Magic, and It Does Not Always Work Perfectly}{exclamation-triangle}]
Although this example is famous and admirable, we must honestly say that linear compositionality is \textcolor{textorange}{an approximate, statistical property, not an exact mathematical law}. This property works well for many simple analogies (gender, verb tense, plural/singular, capital/country), but for more complex or more abstract relations it often fails or gives invalid results. A precise mathematical explanation of why such a property emerges at all from a simple statistical learning process is still a subject of active research in \lr{NLP}.
\end{tcolorbox}

\subsection{Embedding as Matrix Factorization: A Unifying Perspective}

\begin{tcolorbox}[brutal={cyan!25}{cyan}{A Deep Insight That Connects Everything}{info-circle}]
One of the deepest theoretical insights in the field of word embeddings (presented by Levy and Goldberg in 2014) is this: almost \textcolor{textpurple}{all} embedding methods (whether \lr{Word2Vec}, which we see later, or \lr{GloVe}, or even the more classical methods based on the co-occurrence matrix) can be viewed as a kind of \textcolor{textpurple}{factorization of one large statistical matrix into two smaller matrices}.
\end{tcolorbox}

The general idea is this: we build a large statistical matrix $\mathbf{M}\in\mathbb{R}^{|V|\times|V|}$ in which each entry $M_{ij}$ encodes some statistical relation between word $i$ and word $j$ (for example the co-occurrence count, or its normalized version). We then look for two smaller, dense matrices $\mathbf{U}\in\mathbb{R}^{|V|\times d}$ and $\mathbf{V}\in\mathbb{R}^{|V|\times d}$ such that their product approximates this large matrix:

\[
\mathbf{M} \approx \mathbf{U}\mathbf{V}^T
\]

The rows of the matrix $\mathbf{U}$ (or $\mathbf{V}$) are exactly the final embedding vectors! This unifying perspective helps us understand why seemingly very different methods (one based on a prediction-oriented neural network such as \lr{Word2Vec}, the other based on direct statistical regression such as \lr{GloVe}) in practice produce very similar results; both, from different angles, are solving a similar mathematical problem (factorizing a large statistical matrix into dense factors).

\subsection{The Problem of Anisotropy in the Embedding Space}

\begin{tcolorbox}[brutal={red!20}{red}{A Known Limitation That Is Less Often Discussed}{exclamation-circle}]
An interesting and somewhat worrying finding in recent research is that the embedding space of trained models (whether static such as \lr{Word2Vec/GloVe}, or contextual such as \lr{BERT}) is often \textcolor{textred}{anisotropic (\lr{Anisotropic})}; that is, instead of word vectors being spread uniformly in all directions of the space, they tend to be concentrated in a \textcolor{textred}{narrow cone} of the space and all point in roughly the same direction. This phenomenon makes the cosine similarity between even two completely unrelated words artificially show a relatively high number (not near zero); because a large part of this similarity stems from the shared, systematic orientation of the whole space, not from real semantic similarity. This is one of the reasons why, in advanced applications, it is sometimes necessary to subtract the mean of the whole embedding space from every vector (an extra normalization technique) before computing cosine similarity, in order to obtain more reliable results.
\end{tcolorbox}

\subsection{Static versus Contextual Embeddings}

\begin{tcolorbox}[brutal={orange!30}{orange}{A Fundamental Limitation You Must Recognize from Now On}{exclamation-triangle}]
All the methods we see in this chapter (\lr{Word2Vec}, \lr{GloVe}) share one common feature and one common fundamental limitation: each assigns to every word \textcolor{textorange}{exactly one fixed vector}; we call this a \textcolor{textorange}{static embedding (\lr{Static Embedding})}. The problem is this: the Persian word ``\textit{shir}'' in the sentence ``today I drank a glass of \textit{shir} (milk)'' and in the sentence ``the \textit{shir} (lion) ate the sheep'' has two completely different meanings, but a static embedding is forced to represent both with the same vector; this vector will at best be a kind of ``weighted average'' of all the different meanings of that word across the entire training data.
\end{tcolorbox}

The solution to this problem (which we will see fully in the later chapters of this series, when we reach the \lr{Transformer} architecture and the \lr{Self-Attention} mechanism) is called the \textbf{contextual embedding (\lr{Contextual Embedding})}: instead of a fixed matrix $\mathbf{E}$ that never looks at the current sentence, a dynamic mechanism is built that recomputes the final vector of each word with respect to all the other words of the sentence in which it appears. However, there is a very important point that we must stress right here: even in the most sophisticated language models of today such as \lr{GPT}, \textbf{the first layer of the network is exactly the static embedding matrix $\mathbf{E}\in\mathbb{R}^{|V|\times d}$ that we defined in this very section}; the contextual embedding takes this initial static vector as its starting point and then enriches it with contextual information. So nothing of what you learn in this chapter becomes useless on the road ahead; rather, it is exactly the foundation and layer zero of those more advanced architectures.

\subsection{How Do We Evaluate the Quality of an Embedding?}

\begin{tcolorbox}[brutal={yellow!40}{yellow}{Two Main Evaluation Approaches}{lightbulb}]
In practice, the quality of a set of trained embeddings is usually measured with two types of tests:
\end{tcolorbox}

\begin{plainbox}{lavender!30}{purple}
\begin{itemize}
\item \textbf{Intrinsic evaluation (\lr{Intrinsic Evaluation}):} directly measures the properties of the vector space; for example, the word-analogy test (like the \lr{king/queen} example above) or comparing the computed cosine similarity with the similarity scores that humans have manually assigned to word pairs (datasets such as \lr{WordSim-353}).
\item \textbf{Extrinsic evaluation (\lr{Extrinsic Evaluation}):} applies the embedding to a real downstream task (such as text classification, named-entity recognition, or sentiment analysis) and measures the final performance on that task; this approach is often the more reliable measure, because ultimately what matters is the practical usefulness of the embedding in real applications, not merely its geometric elegance.
\end{itemize}

\end{plainbox}

\needspace{9\baselineskip}
\section{\lr{Word2Vec}: Learning Embeddings from Text Itself}

\begin{tcolorbox}[brutal={cyan!25}{cyan}{The Revolution of 2013}{info-circle}]
\lr{Word2Vec}, introduced by Tomas Mikolov and colleagues at Google (2013), was the first method able to learn high-quality embeddings efficiently and at large scale \textcolor{textblue}{without any human supervision} (\lr{Unsupervised}); merely by reading a huge volume of raw text. The main idea comes directly from the distributional hypothesis we saw in the previous section: \textcolor{textblue}{we train a small neural network so that, upon seeing a word, it can predict that word's neighboring words (\lr{Context}), or the reverse.} After training, we do not care about the predictions themselves; what we really want are the network's intermediate weights, which become the final embedding vectors (exactly the matrix $\mathbf{E}$ we defined in the previous section).
\end{tcolorbox}

\lr{Word2Vec} has two main architectures, both based on this same idea but performing the prediction in opposite directions:

\subsection{\lr{CBOW} (\lr{Continuous Bag of Words})}

\begin{tcolorbox}[brutal={yellow!40}{yellow}{The Intuition Behind \lr{CBOW}}{lightbulb}]
In \lr{CBOW}, we use the \textcolor{textblue}{surrounding (\lr{Context})} words to guess the \textcolor{textblue}{middle (\lr{Target})} word; exactly like the ``fill in the blank with the right word'' game: ``Today I went to the \_\_\_ and bought a book''; seeing the surrounding words (``I,'' ``today,'' ``went,'' ``book,'' ``bought''), we must guess that the missing word is probably ``bookstore'' or ``market.''
\end{tcolorbox}

Suppose we have a context window (\lr{Context Window}) of radius $c$; that is, to predict the target word $w_t$, we use $c$ words before and $c$ words after it: $w_{t-c},\dots,w_{t-1},w_{t+1},\dots,w_{t+c}$.

\textbf{The network architecture (very simple; only one linear hidden layer, with no nonlinear activation function):}

\begin{plainbox}{blue!15}{blue}
\begin{enumerate}
\item Each context word is first mapped to its embedding vector by the input embedding matrix $\mathbf{W}_{in}\in\mathbb{R}^{|V|\times d}$.
\item The context vectors are \textbf{averaged} together:
\[
\mathbf{h} = \frac{1}{2c}\sum_{-c\leq j\leq c, j\neq0} E(w_{t+j})
\]
\item This average vector is multiplied by the output embedding matrix $\mathbf{W}_{out}\in\mathbb{R}^{d\times|V|}$ to obtain the raw scores (\lr{Logits}) for every possible word in the vocabulary:
\[
\mathbf{z} = \mathbf{W}_{out}^T\mathbf{h} \in \mathbb{R}^{|V|}
\]
\item These scores are passed through a \textbf{\lr{Softmax}} to obtain the probability distribution over the target word:
\[
P(w_t \mid w_{t-c},\dots,w_{t+c}) = \frac{\exp(z_{w_t})}{\sum_{j=1}^{|V|}\exp(z_j)}
\]
\end{enumerate}

\end{plainbox}

\begin{tcolorbox}[brutal={cyan!25}{cyan}{Where Have We Seen This Formula Before?}{info-circle}]
It is exactly the \lr{Softmax} function and the same \lr{Softmax+Cross-Entropy} combination that we proved fully in the previous chapter! The loss function of \lr{CBOW} is also exactly \lr{Categorical Cross-Entropy}, and its output-layer gradient will be the same beautiful form $\hat y_k - y_k$ that we proved earlier.
\end{tcolorbox}

\subsection{\lr{Skip-gram}: The Reverse of \lr{CBOW}}

\begin{tcolorbox}[brutal={yellow!40}{yellow}{The Intuition Behind \lr{Skip-gram}}{lightbulb}]
\lr{Skip-gram} does exactly the opposite direction of \lr{CBOW}: upon seeing a \textcolor{textblue}{middle} word, it tries to predict the \textcolor{textblue}{surrounding} words; ``seeing the word `bookstore,' which words probably appear in its neighborhood?'' (perhaps: ``book,'' ``bought,'' ``went,'' ``shelf'').
\end{tcolorbox}

\textbf{The \lr{Skip-gram} objective function:} for each center word $w_t$ in the text, the goal is to maximize the average log-probability of all the context words:

\[
J(\theta) = \frac{1}{T}\sum_{t=1}^{T}\sum_{-c\leq j\leq c, j\neq0} \log P(w_{t+j} \mid w_t)
\]

\[
P(w_{t+j} \mid w_t) = \frac{\exp(\mathbf{v}'^T_{w_{t+j}}\mathbf{v}_{w_t})}{\sum_{k=1}^{|V|}\exp(\mathbf{v}'^T_k\mathbf{v}_{w_t})}
\]

where $\mathbf{v}_{w_t}$ is the ``input'' embedding vector of the center word and $\mathbf{v}'_{w_{t+j}}$ is the ``output'' embedding vector of the context word.

\begin{tcolorbox}[brutal={red!20}{red}{A Big Computational Problem: The \lr{Softmax} Denominator}{exclamation-circle}]
Note that the denominator of the formula above requires summing over \textcolor{textred}{all} $|V|$ words of the vocabulary; for a vocabulary of one million words, this means that for each gradient update we must compute one million exponentials! This computational cost is completely unbearable for training on huge texts (billions of words).
\end{tcolorbox}

\subsection{The Ingenious Solution: Negative Sampling (\lr{Negative Sampling})}

\begin{tcolorbox}[brutal={lime!30}{lime}{The Key Idea That Made \lr{Word2Vec} Practical}{check}]
Instead of treating the problem at each step as a ``$|V|$-class classification,'' we turn it into a \textcolor{textgreen}{very simple binary classification}: ``has this pair (center word, context word) really been seen together in the text or not?''
\end{tcolorbox}

\[
J_{\text{NEG}} = \log\sigma(\mathbf{v}'^T_{w_O}\mathbf{v}_{w_I}) + \sum_{i=1}^{k}\mathbb{E}_{w_i\sim P_n(w)}\left[\log\sigma(-\mathbf{v}'^T_{w_i}\mathbf{v}_{w_I})\right]
\]

\begin{plainbox}{blue!15}{blue}
\begin{itemize}
\item $w_I$ is the center (input) word and $w_O$ is the true (positive) context word
\item $\sigma$ is the same \lr{Sigmoid} function as in the previous chapter
\item $k$ is the number of negative samples (usually between 5 and 20)
\item $P_n(w)$ is proportional to $\text{frequency}(w)^{3/4}$
\end{itemize}

\end{plainbox}

\begin{tcolorbox}[brutal={yellow!40}{yellow}{Why This Formula Is Consistent with the $\hat y - y$ of the Previous Chapter}{lightbulb}]
\lr{Negative Sampling} effectively turns the heavy $|V|$-class classification problem into $k+1$ light binary classification problems, and the computational complexity drops from $O(|V|)$ to $O(k)$; for $k=5$ and $|V|=1{,}000{,}000$, roughly 200 thousand times faster!
\end{tcolorbox}

\needspace{9\baselineskip}
\section{\lr{GloVe}: Combining Global Statistics with Vector Learning}

\begin{tcolorbox}[brutal={cyan!25}{cyan}{A Different Approach to the Same Problem}{info-circle}]
\lr{Word2Vec} uses only small \textcolor{textgreen}{local windows} of text. \lr{GloVe} (2014) has a different idea: \textcolor{textgreen}{why, instead of going through the text sentence by sentence, not directly use a global statistical matrix of word co-occurrences?} Exactly the ``matrix factorization'' view that we saw in the embedding section.
\end{tcolorbox}

The co-occurrence matrix $\mathbf{X}\in\mathbb{R}^{|V|\times|V|}$, in which $X_{ij}$ is the number of times word $j$ has appeared in the neighborhood of word $i$. The authors of \lr{GloVe} showed that the \textbf{ratio} of co-occurrence probabilities carries much more semantic information than the raw probabilities themselves, and this modeling simplifies to the following form:

\[
\mathbf{v}_i^T\tilde{\mathbf{v}}_k + b_i + \tilde b_k = \log(X_{ik})
\]

\textbf{The final \lr{GloVe} loss function} is a weighted least-squares regression:

\[
J = \sum_{i,j=1}^{|V|} f(X_{ij})\left(\mathbf{v}_i^T\tilde{\mathbf{v}}_j+b_i+\tilde b_j-\log X_{ij}\right)^2
\]

with the weighting function $f(x)=(x/x_{\max})^\alpha$ for $x<x_{\max}$ and $f(x)=1$ otherwise (usually $x_{\max}=100$, $\alpha=3/4$) so that very frequent pairs do not dominate the entire loss function.

\needspace{6\baselineskip}
\subsection{Differences Between \lr{Word2Vec} and \lr{GloVe} and the Uses of Each}

{\small\setlength{\tabcolsep}{4pt}\arrayrulecolor{ink}\setlength{\arrayrulewidth}{1pt}\rowcolors{2}{cream}{white}
\begin{longtable}{|p{\dimexpr 0.2775\linewidth-2\tabcolsep-\arrayrulewidth\relax}|p{\dimexpr 0.3340\linewidth-2\tabcolsep-\arrayrulewidth\relax}|p{\dimexpr 0.3340\linewidth-2\tabcolsep-\arrayrulewidth\relax}|}
\hline
\rowcolor{ink}\textcolor{paper}{\textbf{Feature}} & \textcolor{paper}{\textbf{\lr{Word2Vec}}} & \textcolor{paper}{\textbf{\lr{GloVe}}} \\ \hline
\endfirsthead
\hline
\rowcolor{ink}\textcolor{paper}{\textbf{Feature}} & \textcolor{paper}{\textbf{\lr{Word2Vec}}} & \textcolor{paper}{\textbf{\lr{GloVe}}} \\ \hline
\endhead
Source of information & Local text windows & Global co-occurrence matrix \\ \hline
Type of learning & Prediction-based & Regression-based (\lr{Count-based}) \\ \hline
Quality on rare words & Usually weaker & Better \\ \hline
\end{longtable}
}

\begin{tcolorbox}[brutal={cyan!25}{cyan}{An Important Note for Today}{info-circle}]
With the rise of the \textcolor{textorange}{contextual embeddings} introduced in the previous section, direct use of \lr{Word2Vec} and \lr{GloVe} in today's industrial systems has declined, but a deep understanding of them remains a necessary conceptual foundation; exactly the input embedding matrix we saw is also the first layer of every large language model today (including \lr{GPT}).
\end{tcolorbox}

\needspace{9\baselineskip}
\section{Modern Tokenization Methods}

\begin{tcolorbox}[brutal={cyan!25}{cyan}{A Question We Have Set Aside Until Now}{info-circle}]
In all the previous sections, we assumed that the ``word'' is the natural and obvious unit for splitting text. But this assumption has several serious problems: a word-based vocabulary can become very large, and more importantly, the \textcolor{textpink}{\lr{OOV} (\lr{Out-of-Vocabulary})} problem we saw earlier. The modern solution: instead of splitting by word, split the text into \textcolor{textpink}{subwords (\lr{Subwords})}.
\end{tcolorbox}

\subsection{\lr{BPE} (\lr{Byte Pair Encoding})}

\begin{tcolorbox}[brutal={yellow!40}{yellow}{The Origin of This Algorithm Is Interesting}{lightbulb}]
\lr{BPE} was originally a \textcolor{textblue}{data compression} algorithm from the 1990s, which was repurposed for tokenization in 2016.
\end{tcolorbox}

\textbf{The \lr{BPE} algorithm step by step:}

\begin{plainbox}{blue!15}{blue}
\begin{enumerate}
\item Split the training text into individual characters.
\item Count the occurrences of every adjacent pair of characters or subwords.
\item Find the most frequent pair and add it as a new unit (a merge, or \lr{Merge}).
\item Replace all occurrences of this pair with the new unit.
\item Repeat steps 2 to 4 until the target vocabulary size is reached.
\end{enumerate}

\end{plainbox}

\textbf{A complete numerical example:} the words \lr{low} (5 times), \lr{lower} (2 times), \lr{newest} (6 times), \lr{widest} (3 times).

Counting adjacent pairs, \lr{e}+\lr{s} is the most frequent ($6+3=9$ times) $\to$ merged into \lr{es}. Then \lr{es}+\lr{t} ($9$ times) $\to$ merged into \lr{est}. Then \lr{l}+\lr{o} ($5+2=7$ times) $\to$ merged into \lr{lo}.

\begin{tcolorbox}[brutal={lime!30}{lime}{The Final Result}{check}]
The algorithm automatically learns to recognize linguistically meaningful units such as \lr{est} (the superlative suffix) as subwords; \textcolor{textgreen}{without any linguist having programmed these rules by hand!}
\end{tcolorbox}

\subsection{\lr{WordPiece}}

Instead of choosing the most frequent raw pair, \lr{WordPiece} chooses the pair whose merge produces the greatest increase in the \textbf{likelihood} of the training data:

\[
\text{score}(x,y) = \frac{\text{freq}(xy)}{\text{freq}(x)\times\text{freq}(y)}
\]

\begin{tcolorbox}[brutal={yellow!40}{yellow}{Similar to Mutual Information}{lightbulb}]
This formula acts like \textcolor{textpurple}{pointwise mutual information (\lr{Pointwise Mutual Information})}: it asks ``how much more often than random expectation have these two units been seen together?''
\end{tcolorbox}

\subsection{\lr{SentencePiece}}

\lr{SentencePiece} completely removes the dependence on pre-tokenization by whitespace and sees raw text as a sequence of Unicode characters. In addition to \lr{BPE}, it also supports the \textbf{\lr{Unigram Language Model}} approach:

\[
P(x) = \prod_{i=1}^{M} P(x_i)
\]

which is estimated from data with the \lr{EM} algorithm, and the most probable subword segmentation is chosen.

\subsection{Special Tokens}

\begin{plainbox}{orange!15}{orange}
\begin{itemize}
\item \textbf{\lr{[CLS]}}: the representation of the entire sentence for classification
\item \textbf{\lr{[SEP]}}: separating two sentences/segments
\item \textbf{\lr{[PAD]}}: padding shorter sentences up to the maximum length of the batch
\item \textbf{\lr{[UNK]}}: for unrepresentable tokens
\item \textbf{\lr{[MASK]}}: for \lr{Masked Language Modeling} tasks
\end{itemize}

\end{plainbox}

\needspace{9\baselineskip}
\section{Best Practices for Tokenization and Implementation with \lr{Hugging Face}}

\noindent\hyperref[code:example-04]{Code appendix, listing 4}\par

\noindent\hyperref[code:example-05]{Code appendix, listing 5}\par

\begin{tcolorbox}[brutal={lime!30}{lime}{A Few Golden Tips}{check}]
\begin{plainbox}{blue!15}{blue}
\begin{enumerate}
\item Always use the tokenizer from the same family as the model.
\item Pay attention to the maximum token length.
\item Use \lr{Padding} and \lr{Attention Mask} correctly.
\item Beware of differences between languages; an English tokenizer performs poorly on Persian.
\end{enumerate}

\end{plainbox}
\end{tcolorbox}

\needspace{6\baselineskip}
\section{Chapter Summary}

{\small\setlength{\tabcolsep}{4pt}\arrayrulecolor{ink}\setlength{\arrayrulewidth}{1pt}\rowcolors{2}{cream}{white}
\begin{longtable}{|p{\dimexpr 0.4081\linewidth-2\tabcolsep-\arrayrulewidth\relax}|p{\dimexpr 0.5375\linewidth-2\tabcolsep-\arrayrulewidth\relax}|}
\hline
\rowcolor{ink}\textcolor{paper}{\textbf{Concept}} & \textcolor{paper}{\textbf{Role}} \\ \hline
\endfirsthead
\hline
\rowcolor{ink}\textcolor{paper}{\textbf{Concept}} & \textcolor{paper}{\textbf{Role}} \\ \hline
\endhead
Euclidean distance / cosine similarity & The basic tool for measuring similarity in vector space \\ \hline
\lr{One-hot / BoW / n-gram / TF-IDF} & Classical representations, sparse and without semantic similarity \\ \hline
Embedding & Mapping words into a dense and meaningful vector space \\ \hline
\lr{Word2Vec / GloVe} & Learning embeddings from prediction or global statistics \\ \hline
\lr{BPE / WordPiece / SentencePiece} & Subword tokenization to solve the \lr{OOV} problem \\ \hline
\end{longtable}
}

\begin{tcolorbox}[brutal={lime!30}{lime}{The Road Ahead}{check}]
The natural next step is to enter the world of the \textcolor{textpurple}{\lr{Self-Attention} mechanism and the \lr{Transformer} architecture}, where these static embedding vectors are turned into dynamic contextual vectors.
\end{tcolorbox}

\section*{Engineering Extension: Representation Quality and the Token Pipeline}
\subsection*{Tokenization Is an Engineering Decision, Not Merely Preprocessing}
The tokenizer determines into what units the text is broken; consequently it affects sequence length, computational cost, vocabulary coverage, and the model's behavior toward rare words. In agglutinative languages and in texts mixing Persian and Latin script, the zero-width non-joiner (half-space), different forms of the letters ``\textit{ye}'' and ``\textit{kaf}'' (Arabic versus Persian variants), digits, punctuation, and invisible characters can lead to different segmentations. Normalization must be done with caution: destructive transformations may erase semantic distinctions, code structure, or identifiers.
\subsection*{Evaluating Tokenizers and Embeddings}
When comparing tokenizers, do not measure only the number of tokens. The fragmentation rate of words, the rate of unknown characters, the sequence length on real texts, robustness to spelling errors, and memory cost also matter. For embeddings, a lexical similarity test is not enough; semantic retrieval, clustering, few-shot classification, and human evaluation are complementary. The evaluation set should include domain-specific, colloquial, and multilingual texts.
\begin{examplebox} In a Persian system, two close written forms may be converted into different tokens. Before changing the normalizer, collect real samples, measure the token change rate, and assess its effect on retrieval and the downstream model. \end{examplebox}

\chapter{Transformer Architecture (Part 1 - Attention)}

\begin{tcolorbox}[brutal={cyan!25}{cyan}{About This Chapter}{info-circle}]
In the previous two chapters, we completed the foundations of neural networks (from the perceptron to \lr{Backpropagation}) and the path from text to meaningful numerical vectors (embeddings and tokenization). Now it is time to connect the two and see how a sequence of embedding vectors is processed inside an architecture called the \textcolor{textpurple}{\lr{Transformer}}, the architecture behind \lr{GPT}, \lr{BERT}, and almost every large language model today. This chapter (the first of two parts) focuses entirely on the heart of the \lr{Transformer}: a mechanism called \textcolor{textpurple}{\lr{Attention}}. This version has been written in much more detail than usual; every formula is accompanied by an intuition, a complete derivation, and at least one numerical example, so that no gap in understanding remains.
\end{tcolorbox}

\section{The Origin of \lr{Attention}: Where Did This Idea Come From?}

\begin{tcolorbox}[brutal={cyan!25}{cyan}{A Cognitive Root Before a Mathematical One}{info-circle}]
The word ``\lr{Attention}'' was not chosen at random. In human cognitive psychology, ``attention'' refers to the brain's ability to highlight and process more deeply only a small part of the mass of incoming sensory information (which is always far greater than the brain's processing capacity). When you talk to someone at a crowded party, your brain automatically ``selects'' that person's voice from among dozens of others and fades the rest; psychology calls this phenomenon the ``Cocktail Party Effect'' (\lr{Cocktail Party Effect}). Or when you look at a large painting, your eyes first focus on the focal point of the image (say the face of the main subject), rather than processing all the pixels of the painting with equal importance. The \lr{Attention} mechanism in deep learning is a mathematical attempt to simulate exactly this ability: \textcolor{textblue}{instead of processing all inputs uniformly and without distinction, the model learns which parts to see ``more'' and which ``less,'' and learns this weighting by itself, from the data, rather than someone telling it in advance where to look.}
\end{tcolorbox}

\subsection{The Complete Historical Story: From a Real Problem to a Revolutionary Solution}

\begin{tcolorbox}[brutal={cyan!25}{cyan}{2014, Where It All Began}{info-circle}]
\lr{Attention} in its present form was introduced not in the famous paper ``\lr{Attention Is All You Need}'' (which we will see later) but three years earlier, in 2014, by Bahdanau, Cho, and Bengio (\lr{Bahdanau, Cho, Bengio}) in a paper on \textcolor{textblue}{neural machine translation}. They were grappling with a very practical and tangible problem, which we explain below, precisely and with full mathematics.
\end{tcolorbox}

Before \lr{Attention}, neural machine translation models used an architecture called \textbf{\lr{Sequence-to-Sequence} (\lr{Seq2Seq})}: a recurrent network (\lr{RNN} or \lr{LSTM}) called the \textbf{\lr{Encoder}} read the entire input sentence word by word and finally compressed the whole meaning of that sentence into \textbf{a single fixed-size vector} (usually the last hidden state of the \lr{Encoder}, which we call $\mathbf{c}$). Then another recurrent network called the \textbf{\lr{Decoder}} generated the translated sentence word by word from this one compressed vector:

\[\adjustbox{max width=\linewidth}{$\displaystyle \mathbf{c} = \mathbf{h}_{T_x} \quad \text{(the last hidden state of the \lr{Encoder}, the only bridge between input and output)}$}\]

\begin{tcolorbox}[brutal={red!20}{red}{The Fixed-Length Vector Bottleneck (\lr{Fixed-Length Bottleneck})}{exclamation-circle}]
Imagine being asked to summarize a 500-page book in a single 20-word sentence, and then someone else, with only that one sentence (and no access to the book itself), is asked to reconstruct the whole book; clearly a great deal of detail is lost. Exactly this happened in the classical \lr{Seq2Seq} architecture: the \textcolor{textred}{longer} the input sentence became, the harder it was to squeeze all that information into one fixed-dimension vector (say 512 numbers), and translation quality for long sentences dropped sharply. Empirical studies of that era showed that translation quality (measured by the \lr{BLEU} metric) for sentences longer than 30--40 words fell sharply and almost linearly, precisely because the vector $\mathbf{c}$ did not have enough capacity to hold that volume of information. We call this problem the \textcolor{textred}{information bottleneck (\lr{Information Bottleneck})}.
\end{tcolorbox}

\begin{tcolorbox}[brutal={yellow!40}{yellow}{The Rescuing Idea of Bahdanau and Colleagues}{lightbulb}]
Why should the \lr{Decoder} have access only to a single final compressed vector? Why shouldn't the \lr{Decoder}, at each moment of generating a translated word, be allowed to look at \textcolor{textpurple}{all} the hidden states of the \lr{Encoder} (that is, the representation of each word of the input sentence, $\mathbf{h}_1,\dots,\mathbf{h}_{T_x}$), and decide for itself which input words are most important at this particular moment?
\end{tcolorbox}

\textbf{The exact \lr{Attention} formula of the first version (Bahdanau, 2014), \lr{Additive Attention}:} to produce the $i$-th output word, first an alignment score (``\lr{Alignment Score}'') is computed between the \lr{Decoder}'s current hidden state ($\mathbf{s}_{i-1}$) and each \lr{Encoder} hidden state ($\mathbf{h}_j$):

\[
e_{ij} = \mathbf{v}_a^T\tanh(\mathbf{W}_a\mathbf{s}_{i-1}+\mathbf{U}_a\mathbf{h}_j)
\]

Then these scores are normalized with \lr{Softmax} to obtain the \lr{Attention} weights:

\[
\alpha_{ij} = \frac{\exp(e_{ij})}{\sum_{k=1}^{T_x}\exp(e_{ik})}
\]

And finally, the weighted context vector (\lr{Context Vector}) for this particular \lr{Decoder} step is the weighted combination of all \lr{Encoder} hidden states, which this time, instead of one fixed vector for the entire sentence, is \textbf{recomputed at every step of output generation}:

\[
\mathbf{c}_i = \sum_{j=1}^{T_x}\alpha_{ij}\mathbf{h}_j
\]

\begin{tcolorbox}[brutal={cyan!25}{cyan}{Compare This with the Final \lr{Transformer} Formula}{info-circle}]
Note that these formulas, scoring, \lr{Softmax}, and weighted combination, are exactly the skeleton of the final \lr{Self-Attention} formula that we see later in this section! The main difference is that Bahdanau used a small neural network (with $\mathbf{v}_a, \mathbf{W}_a, \mathbf{U}_a$) to compute the alignment score (this method is called \textcolor{textblue}{additive attention, or \lr{Additive Attention}}), whereas the final \lr{Transformer} version uses a simpler and much faster inner product (called \textcolor{textblue}{multiplicative attention, or \lr{Multiplicative/Dot-Product Attention}}), a step proposed in 2015 by Luong (\lr{Luong}) and colleagues and a direct precursor to the \lr{Transformer} formula:
\[\adjustbox{max width=\linewidth}{$\displaystyle \text{score}_{\text{Luong}}(\mathbf{s}_i,\mathbf{h}_j) = \mathbf{s}_i^T\mathbf{h}_j \quad \text{(a simple inner product, with no extra learnable parameters)}$}\]
\end{tcolorbox}

\begin{tcolorbox}[brutal={orange!30}{orange}{Why Did Multiplicative Attention Win?}{exclamation-triangle}]
\lr{Additive Attention} requires an extra small neural layer (with matrices $\mathbf{W}_a$ and $\mathbf{U}_a$ and vector $\mathbf{v}_a$) for every score computation, that is, extra parameters that must be trained and that make the computation slower. Multiplicative attention is just a simple inner product (which is enormously optimized on \lr{GPU} hardware, because matrix multiplication is the fastest possible operation on this hardware); \textcolor{textorange}{this simpler and faster choice is exactly what in 2017 was placed at the heart of the \lr{Transformer} in the form of ``\lr{Scaled Dot-Product Attention}.''}
\end{tcolorbox}

Finally, in 2017, a team from Google (\lr{Vaswani} et al.) in the famous paper ``\lr{Attention Is All You Need}'' took a bolder step: they showed that even the \lr{RNN} itself can be removed entirely and, with \lr{Attention} alone (plus a few complementary techniques that we see in these two chapters, such as positional encoding, which comes in the second part), far better results can be achieved, and this was precisely the birthplace of the \lr{Transformer} architecture. There was another important enabling factor that is mentioned less often: by 2017, \lr{GPU} hardware had become powerful and cheap enough that the main advantage of removing recurrence (namely fully parallel computation) could really be turned into a gain in training speed; before that, even if the \lr{Transformer} idea had been proposed, the available hardware could not have fully exploited its advantage.

\needspace{9\baselineskip}
\section{Problems of Older Sequential Models (\lr{RNN} and \lr{LSTM})}

\begin{tcolorbox}[brutal={cyan!25}{cyan}{Why We Need to Understand These Problems Fully}{info-circle}]
To truly understand why the \lr{Transformer} was a revolutionary leap, we must first understand exactly how recurrent networks (\lr{Recurrent Neural Networks}, or \lr{RNN}) and their improved versions (\lr{LSTM} and \lr{GRU}) worked and where they ran into fundamental, mathematical problems. Without this background, you may imagine the \lr{Attention} formula to be ``just one more good idea among hundreds of other ideas,'' whereas the reality is that \lr{Attention} was a precise, engineered answer to two very specific and measurable problems.
\end{tcolorbox}

\subsection{The Simple Recurrent Network (\lr{Vanilla RNN})}

The idea of the \lr{RNN} is that, to process a sequence $x_1, x_2, \dots, x_T$ (for example the words of a sentence), we keep a \textbf{hidden state (\lr{Hidden State})} $\mathbf{h}_t$ that, at each time step, is influenced both by the new input and by the previous hidden state:

\[
\mathbf{h}_t = \tanh(\mathbf{W}_{hh}\mathbf{h}_{t-1} + \mathbf{W}_{xh}\mathbf{x}_t + \mathbf{b}_h)
\]

Then, if we also want to produce an output at each step (for example predicting the next word):

\[
\mathbf{y}_t = \mathbf{W}_{hy}\mathbf{h}_t + \mathbf{b}_y
\]

\begin{tcolorbox}[brutal={yellow!40}{yellow}{A Simple Analogy}{lightbulb}]
Imagine you are reading a book and keeping in your mind a ``mental summary'' of what you have read so far. With each new word you read, you slightly update this mental summary, rather than memorizing the entire book. The hidden state $\mathbf{h}_t$ in an \lr{RNN} is exactly this ``compressed mental summary,'' a fixed-dimension vector that is supposed to hold all the relevant history up to this moment.
\end{tcolorbox}

\textbf{An important note on shared weights (\lr{Shared Weights}):} unlike an ordinary feedforward network (which we saw in the first chapter and in which each layer has its own separate weights), in an \lr{RNN} the matrices $\mathbf{W}_{hh}$ and $\mathbf{W}_{xh}$ are \textbf{identical across all time steps}; that is, the model learns ``one single rule'' for updating the hidden state and repeats the same rule at every step, regardless of its position in the sequence. This weight sharing is both an advantage (the number of parameters remains independent of the sequence length) and, as we will see, the main source of the gradient problem.

\begin{tcolorbox}[brutal={red!20}{red}{The First Problem: Vanishing/Exploding Gradients on Long Sequences}{exclamation-circle}]
In the chapter on the foundations of neural networks, we saw that in \lr{Backpropagation} the gradient, through the chain rule, becomes a product of several terms. In an \lr{RNN} this problem is even more acute: to backpropagate the error from time step $T$ to time step $1$, we must pass through \textcolor{textred}{$T$ successive multiplications by the matrix $\mathbf{W}_{hh}$} (this process is called \lr{Backpropagation Through Time}, or \lr{BPTT}):
\[
\frac{\partial\mathbf{h}_T}{\partial\mathbf{h}_1} = \prod_{t=2}^{T}\frac{\partial\mathbf{h}_t}{\partial\mathbf{h}_{t-1}} = \prod_{t=2}^{T}\text{diag}\big(\tanh'(\cdot)\big)\mathbf{W}_{hh}^T
\]
\end{tcolorbox}

\textbf{A concrete numerical example of vanishing gradients:} suppose, in a simplified way (without considering matrices, with just a scalar), that the largest effective value of each factor in this product is 0.8 (a reasonable assumption, since $\tanh'(\cdot)\leq1$ and $\|\mathbf{W}_{hh}\|$ is often kept below 1 to prevent explosion). For sequences of different lengths:

\begin{plainbox}{red!12}{red}
\begin{itemize}
\item $T=10$: $(0.8)^{10} \approx 0.107$ (a considerable amount of gradient still remains)
\item $T=50$: $(0.8)^{50} \approx 0.0000143$ (the gradient has become practically negligible)
\item $T=100$: $(0.8)^{100} \approx 2\times10^{-10}$ (the gradient has completely vanished; numerically, almost zero)
\end{itemize}
\end{plainbox}

\begin{tcolorbox}[brutal={orange!30}{orange}{The Practical Consequence of This Calculation}{exclamation-triangle}]
This simple calculation shows that for a sentence or paragraph with more than a few dozen words, the error signal from the end of the sequence practically \textcolor{textorange}{never} reaches the beginning of the sequence strongly enough to meaningfully update the weights related to that part. This means the model effectively has \textcolor{textorange}{short-term memory} and cannot learn long-range dependencies (for example, the relation between the subject at the beginning of a very long sentence and the verb at its end, or the reference of a pronoun to a noun that appeared several sentences earlier), exactly a limitation that is very damaging for natural language (which is full of long-range dependencies).
\end{tcolorbox}

\begin{tcolorbox}[brutal={red!20}{red}{The Second Problem: The Impossibility of Parallelization (\lr{Sequential Bottleneck})}{exclamation-circle}]
Note that the computation of $\mathbf{h}_t$ depends on $\mathbf{h}_{t-1}$; that is, you \textcolor{textred}{cannot} compute $\mathbf{h}_{50}$ unless $\mathbf{h}_1$ through $\mathbf{h}_{49}$ have already been computed. This is an inherent, sequential dependency that there is no way to circumvent with parallel hardware (such as a \lr{GPU}, which has thousands of compute cores and is built to perform thousands of operations \textcolor{textred}{simultaneously}). This means that training an \lr{RNN} on a long sequence, even with the most powerful \lr{GPU}s, is inherently \textcolor{textred}{slow}, because it must proceed step by step, one after another, not simultaneously. To grasp the scale of this limitation: if we want to train on a dataset with billions of tokens (the modern standard for training large language models), even a slight reduction in the ability to parallelize can add weeks or months to the training time.
\end{tcolorbox}

\subsection{\lr{LSTM}: A Clever Attempt to Fix the First Problem (but Not the Second)}

\begin{tcolorbox}[brutal={cyan!25}{cyan}{The Clever Solution of the 1990s}{info-circle}]
Long short-term memory (\lr{Long Short-Term Memory}, or \lr{LSTM}), introduced by Hochreiter and Schmidhuber in 1997, tried to reduce the vanishing-gradient problem by adding a \textcolor{textblue}{separate memory path} (\lr{Cell State}) and several ``gates'' (\lr{Gate}) controlled by \lr{Sigmoid}. The name of this architecture nicely shows its philosophy: a memory that can be both ``short-term'' (momentary information) and, with intelligent control, ``long-term.''
\end{tcolorbox}

The complete equations of an \lr{LSTM} unit:

\[
\mathbf{f}_t = \sigma(\mathbf{W}_f[\mathbf{h}_{t-1},\mathbf{x}_t]+\mathbf{b}_f) \quad \text{(forget gate: how much of the old memory to keep?)}
\]
\[\adjustbox{max width=\linewidth}{$\displaystyle \mathbf{i}_t = \sigma(\mathbf{W}_i[\mathbf{h}_{t-1},\mathbf{x}_t]+\mathbf{b}_i) \quad \text{(input gate: how much of the new information to admit?)}$}\]
\[
\tilde{\mathbf{C}}_t = \tanh(\mathbf{W}_C[\mathbf{h}_{t-1},\mathbf{x}_t]+\mathbf{b}_C) \quad \text{(candidate new memory)}
\]
\[\adjustbox{max width=\linewidth}{$\displaystyle \mathbf{C}_t = \mathbf{f}_t\odot\mathbf{C}_{t-1} + \mathbf{i}_t\odot\tilde{\mathbf{C}}_t \quad \text{(memory update: addition, not a complicated multiplication)}$}\]
\[
\mathbf{o}_t = \sigma(\mathbf{W}_o[\mathbf{h}_{t-1},\mathbf{x}_t]+\mathbf{b}_o), \qquad \mathbf{h}_t = \mathbf{o}_t\odot\tanh(\mathbf{C}_t) \quad \text{(output gate)}
\]

\begin{tcolorbox}[brutal={yellow!40}{yellow}{Why This Structure Helps the Gradient}{lightbulb}]
The key point is the path $\mathbf{C}_t=\mathbf{f}_t\odot\mathbf{C}_{t-1}+\mathbf{i}_t\odot\tilde{\mathbf{C}}_t$; this is an \textcolor{textblue}{addition}, not a complicated matrix multiplication as in the simple \lr{RNN}. If we compute the derivative of $\mathbf{C}_t$ with respect to $\mathbf{C}_{t-1}$:
\[
\frac{\partial\mathbf{C}_t}{\partial\mathbf{C}_{t-1}} = \mathbf{f}_t
\]
When $\mathbf{f}_t\approx1$ (the forget gate is open, i.e., the model has learned that this information is important and should be kept), the gradient is passed from $\mathbf{C}_t$ to $\mathbf{C}_{t-1}$ almost unchanged (multiplied by a number near 1, not a small number such as 0.8 as in the earlier case), a path similar to the very ``residual connection'' (\lr{Residual Connection}) that we saw in the neural-network chapter as a solution to vanishing gradients! This means that, by learning to keep the forget gate near 1 for important information, an \lr{LSTM} can provide a gradient path with relatively little attenuation over distances much longer than the simple \lr{RNN}.
\end{tcolorbox}

\subsection{\lr{GRU}: A Simplified Version of \lr{LSTM}}

\begin{tcolorbox}[brutal={cyan!25}{cyan}{A Lighter Version Worth Knowing}{info-circle}]
The gated recurrent unit (\lr{Gated Recurrent Unit}, or \lr{GRU}), introduced in 2014 by Cho and colleagues (the same team that also introduced \lr{Attention}!), tried to obtain the same advantage as \lr{LSTM} with \textcolor{textpurple}{fewer gates} (only two gates instead of three) and without a separate memory path:
\[
\mathbf{z}_t = \sigma(\mathbf{W}_z[\mathbf{h}_{t-1},\mathbf{x}_t]) \quad \text{(update gate)}
\]
\[
\mathbf{r}_t = \sigma(\mathbf{W}_r[\mathbf{h}_{t-1},\mathbf{x}_t]) \quad \text{(reset gate)}
\]
\[
\tilde{\mathbf{h}}_t = \tanh(\mathbf{W}[\mathbf{r}_t\odot\mathbf{h}_{t-1},\mathbf{x}_t])
\]
\[
\mathbf{h}_t = (1-\mathbf{z}_t)\odot\mathbf{h}_{t-1} + \mathbf{z}_t\odot\tilde{\mathbf{h}}_t
\]
With fewer parameters (faster to train), \lr{GRU} often has performance close to \lr{LSTM}, but, and this is the important point, \textcolor{textpurple}{neither of these two architectures solves the second problem (the impossibility of parallelization)}, because both still work inherently step by step and sequentially.
\end{tcolorbox}

\begin{tcolorbox}[brutal={orange!30}{orange}{But the Second Problem Still Stands}{exclamation-triangle}]
Despite this considerable improvement on the gradient problem, \lr{LSTM} and \lr{GRU} are still \textcolor{textorange}{inherently sequential}; the computation of $\mathbf{h}_t$ still depends on $\mathbf{h}_{t-1}$, so the problem of the impossibility of parallelization remains fully in place. In addition, even with \lr{LSTM} gates, for very long sequences (several hundred or several thousand tokens, exactly the length of texts that today's language models must process), memory is still not completely preserved; information gradually ``dilutes,'' because the entire history must fit into a fixed-dimension vector $\mathbf{C}_t$, the same information-bottleneck problem we saw in the previous section with \lr{Seq2Seq}, but this time repeated inside a recurrent unit itself.
\end{tcolorbox}

\subsection{Stopgap Methods Tried Before the \lr{Transformer}}

\begin{tcolorbox}[brutal={cyan!25}{cyan}{Half-Solutions That Paved the Way for the \lr{Transformer}}{info-circle}]
Before removing recurrence entirely, researchers tried several intermediate solutions: \textcolor{textpurple}{bidirectional \lr{RNN}s (\lr{Bidirectional RNN})}, which read the sequence simultaneously from left to right and right to left (but each of the two directions was still sequential internally); \textcolor{textpurple}{stacking several \lr{LSTM} layers} to increase representational capacity (but without solving the parallelization problem); and the very Bahdanau \lr{Attention} mechanism that we saw in the previous section (which solved the information-bottleneck problem but, because it was still embedded inside an \lr{RNN}-based \lr{Encoder-Decoder} architecture, left the parallelization problem in place). The \lr{Transformer} was the first architecture bold enough to ask: ``What if we do not need recurrence at all?''
\end{tcolorbox}

\begin{tcolorbox}[brutal={red!20}{red}{Summary: The Two Fundamental Problems the \lr{Transformer} Had to Solve}{exclamation-circle}]
\begin{plainbox}{red!12}{red}
\begin{enumerate}
\item \textbf{Information bottleneck and limited memory:} compressing an entire long sequence into a fixed-size state vector (or even a chain of them) is not enough for very long-range dependencies.
\item \textbf{Impossibility of parallelization:} the step-by-step, sequential nature of \lr{RNN/LSTM/GRU} prevents full use of modern parallel hardware (\lr{GPU/TPU}) and makes training on huge data (billions of tokens, a prerequisite for today's large language models) extremely slow.
\end{enumerate}
\end{plainbox}
\lr{Self-Attention}, which we see fully in the next section, solves exactly both of these problems at once: it allows each token to access \textcolor{textred}{directly} all other tokens (without the mediation of a chain of hidden states, with just a single computational ``jump''), and because this computation can be done for all tokens \textcolor{textred}{simultaneously} (not sequentially), it is fully compatible with parallel hardware.
\end{tcolorbox}

\needspace{9\baselineskip}
\section{The \lr{Self-Attention} Mechanism: The Complete Mathematics}

\begin{tcolorbox}[brutal={cyan!25}{cyan}{An Intuition Before the Formula}{info-circle}]
Suppose you have the sentence ``The cat sat on the mat because it was tired'' and you want to find out which word the pronoun ``it'' refers to. Your brain automatically, while processing each word, ``looks at'' \textcolor{textgreen}{other relevant words} of the sentence and builds the final meaning from this relation, rather than processing each word completely in isolation, without regard to the rest of the sentence. \lr{Self-Attention} implements exactly this process, for \textcolor{textgreen}{every} token with respect to \textcolor{textgreen}{all} the other tokens of the same sequence (hence its name ``self-attention,'' or \lr{Self-Attention}; its distinction from the Bahdanau \lr{Attention} of the previous section is that there \lr{Attention} was between the \lr{Decoder} and the \lr{Encoder}, that is, between two different sequences; here \lr{Attention} is established between a sequence and itself), with a precise mathematical formula.
\end{tcolorbox}

\subsection{Step Zero: Where Do We Start?}

Suppose we have a sequence of $n$ tokens, each of which, after passing through the embedding layer (which we saw fully in the previous chapter), has been mapped to a vector of dimension $d_{model}$:

\[
\mathbf{X} = [\mathbf{x}_1, \mathbf{x}_2, \dots, \mathbf{x}_n]^T \in \mathbb{R}^{n\times d_{model}}
\]

The goal of \lr{Self-Attention} is to build, for each token $i$, a new representation $\mathbf{z}_i$ that is \textbf{context-aware (\lr{Context-Aware})}, that is, that has absorbed the relevant information from all the other tokens of the sequence (including itself), without having to pass this information through a long chain of hidden states (as in an \lr{RNN}).

\subsection{Why Are Three Different Vectors (\lr{Query}, \lr{Key}, \lr{Value}) Needed?}

\begin{tcolorbox}[brutal={yellow!40}{yellow}{The Library Analogy, the Best Way to Understand \lr{Q}, \lr{K}, \lr{V}}{lightbulb}]
Imagine you are in a large library looking for information about ``the history of ancient Iran'':
\vspace{0.3em}

\textcolor{textblue}{\lr{Query}:} this is what you are looking for, ``the history of ancient Iran.'' This is your question.
\vspace{0.2em}

\textcolor{textblue}{\lr{Key}:} each book on the shelf has a subject label on its cover (``ancient history,'' ``cooking,'' ``romance novel,'' etc.). These labels are the \lr{Key}s of the books, what is used to measure how well each book matches your question.
\vspace{0.2em}

\textcolor{textblue}{\lr{Value}:} when you pick a book according to how well its label matches your question, what you actually use is the \textcolor{textblue}{content inside the book}, not the label on its cover. This content is the \lr{Value} of that book.
\vspace{0.3em}

In \lr{Self-Attention}, each token simultaneously plays the role of ``the one who asks'' (\lr{Query}) and ``a book on the shelf that can answer'' (\lr{Key} and \lr{Value}), and for exactly this reason it is called ``self-attention'': all tokens come from a single sequence.
\end{tcolorbox}

\begin{tcolorbox}[brutal={cyan!25}{cyan}{Why Can't \lr{Key} and \lr{Value} Be a Single Shared Vector?}{info-circle}]
The question may arise: why not use one shared vector for \lr{Key} and \lr{Value} and say directly that ``the label of the book is the content of the book''? The problem is that \textcolor{textpurple}{what makes a book findable in a search (its label)} is not necessarily \textcolor{textpurple}{what you actually need (its content)}. For example, an article may be findable under the label ``ancient history,'' yet its real content may contain much richer details (dates, names, events) that have no direct relation to the label itself. By separating \lr{Key} and \lr{Value}, the model gains more flexibility to learn this difference: the \lr{Key} is optimized for ``findability,'' and the \lr{Value} is optimized for ``usefulness of content.''
\end{tcolorbox}

\subsection{Building \lr{Q}, \lr{K}, \lr{V} from the Input: Three Learnable Weight Matrices}

For each input token $\mathbf{x}_i \in \mathbb{R}^{d_{model}}$, we build the \lr{Query}, \lr{Key}, and \lr{Value} vectors by multiplying by three \textbf{separate, learnable weight matrices}, exactly the kind of parameters we trained in the first chapter with \lr{Backpropagation} and gradient descent:

\[
\mathbf{q}_i = \mathbf{x}_i\mathbf{W}^Q, \qquad \mathbf{k}_i = \mathbf{x}_i\mathbf{W}^K, \qquad \mathbf{v}_i = \mathbf{x}_i\mathbf{W}^V
\]

where $\mathbf{W}^Q, \mathbf{W}^K \in \mathbb{R}^{d_{model}\times d_k}$ and $\mathbf{W}^V\in\mathbb{R}^{d_{model}\times d_v}$ (usually $d_k=d_v=d_{model}/h$, where $h$ is the number of \lr{Attention} heads; we will see why in the \lr{Multi-Head} section).

In matrix form for the whole sequence at once (which is exactly what makes parallelization possible):

\[
\mathbf{Q} = \mathbf{X}\mathbf{W}^Q, \qquad \mathbf{K} = \mathbf{X}\mathbf{W}^K, \qquad \mathbf{V} = \mathbf{X}\mathbf{W}^V
\]

\begin{tcolorbox}[brutal={orange!30}{orange}{An Important Note: Why Three Separate Weight Matrices?}{exclamation-triangle}]
You might ask why we do not directly use the raw $\mathbf{x}_i$. The reason is that the roles of ``asking'' (\lr{Query}), ``being answerable'' (\lr{Key}), and ``actual content'' (\lr{Value}) are conceptually \textcolor{textorange}{completely different}, and if we were forced to use the same vector for all three, the model would not have the flexibility needed to learn these different roles. With three separate, learnable weight matrices, the model itself, from the training data, learns what transformation must be applied to $\mathbf{x}_i$ in order to extract the best \lr{Query}, the best \lr{Key}, and the best \lr{Value} from it.
\end{tcolorbox}

\subsection{The Complete \lr{Scaled Dot-Product Attention} Formula}

\textbf{Step 1: Computing the match score (\lr{Attention Score}):} for each pair of tokens $i$ and $j$, we measure how well the \lr{Query} of token $i$ ``matches'' the \lr{Key} of token $j$ using the inner product, exactly the similarity tool we met in the previous chapter (cosine similarity), though here without normalizing to a unit vector:

\[
\text{score}(i,j) = \mathbf{q}_i\cdot\mathbf{k}_j = \mathbf{q}_i\mathbf{k}_j^T
\]

In matrix form for the whole sequence:

\[
\mathbf{S} = \mathbf{Q}\mathbf{K}^T \in \mathbb{R}^{n\times n}
\]

where $S_{ij}$ shows how much token $i$ should ``attend'' to token $j$.

\textbf{Step 2: Scaling (\lr{Scaling}): why is it needed?}

\[
\mathbf{S}_{\text{scaled}} = \frac{\mathbf{Q}\mathbf{K}^T}{\sqrt{d_k}}
\]

\begin{tcolorbox}[brutal={red!20}{red}{A Mathematical Proof of the Necessity of This Division}{exclamation-circle}]
Suppose the elements of $\mathbf{q}_i$ and $\mathbf{k}_j$ are independent random variables with zero mean and variance 1 (a reasonable assumption near initialization, following what we saw in the first chapter with \lr{Xavier/He} initialization). Then the inner product $\mathbf{q}_i\cdot\mathbf{k}_j=\sum_{l=1}^{d_k}q_{il}k_{jl}$ is a sum of $d_k$ independent random variables, so its variance is:
\[
\text{Var}(\mathbf{q}_i\cdot\mathbf{k}_j) = \sum_{l=1}^{d_k}\text{Var}(q_{il})\text{Var}(k_{jl}) = d_k\times1\times1 = d_k
\]
That is, the larger the dimension $d_k$ is (say 64 or 128 in real models), the \textcolor{textred}{larger} the variance of the raw scores $\mathbf{S}$ becomes in the same proportion. Very large scores (positive or negative), when fed into the \lr{Softmax} (the next step), cause the \lr{Softmax} output to become an almost \lr{One-hot} vector (one value near 1 and the rest near zero), exactly the \textcolor{textred}{saturation} region we saw for the \lr{Sigmoid} in the first chapter, where the derivative of the function becomes almost zero and the gradient vanishes.
\end{tcolorbox}

\textbf{A numerical example showing the problem without scaling:} suppose $d_k=64$ (a common value in real models) and suppose that, randomly, the raw scores $\mathbf{S}$ for one row turned out to be $[8, -6, 7]$ (which, with a standard deviation of $\sqrt{64}=8$, are entirely plausible values). \lr{Softmax} without scaling:

\[
\text{softmax}([8,-6,7]) \approx [0.731, 0.0000003, 0.269]
\]

By contrast, if we bring the same values (which in reality were generated with $\sqrt{64}=8$) back to the corresponding values with variance 1 (that is, dividing by 8): $[1, -0.75, 0.875]$, and recompute the \lr{Softmax}:

\[
\text{softmax}([1,-0.75,0.875]) \approx [0.451, 0.075, 0.474]
\]

\begin{tcolorbox}[brutal={lime!30}{lime}{Comparing These Two Results}{check}]
In the case without scaling, the distribution has almost reached a hard \lr{One-hot} (73\% and 27\% and nearly zero), and the model's degree of freedom for soft and subtle weighting among several relevant tokens is gone. In the scaled case, the distribution is much \textcolor{textgreen}{softer and more informative} (45\%, 7.5\%, 47\%) and allows the gradient to flow more meaningfully through all paths. With division by $\sqrt{d_k}$, the variance of the scores returns to the constant value 1 (because $\text{Var}(\mathbf{S}/\sqrt{d_k})=\text{Var}(\mathbf{S})/d_k=d_k/d_k=1$), regardless of the dimension $d_k$; this is exactly the philosophy of the \lr{Xavier/He} initialization from the first chapter, but this time for keeping the variance of the \lr{Attention} scores stable, not the forward-propagation signal.
\end{tcolorbox}

\textbf{Step 3: Normalization with \lr{Softmax}:} now we convert the scaled scores, with \lr{Softmax} (which we examined fully in the previous chapter), into a valid probability distribution over all tokens; we call this matrix the \textbf{\lr{Attention} weights}:

\[
\mathbf{A} = \text{softmax}\left(\frac{\mathbf{Q}\mathbf{K}^T}{\sqrt{d_k}}\right)
\]

where \lr{Softmax} is applied to each \textbf{row} separately (that is, for each token $i$, the sum of its \lr{Attention} weights over all the other tokens is exactly 1).

\textbf{Step 4: Weighted combination of the \lr{Value}s:} the final output is the weighted average of the \lr{Value} vectors of all tokens, with the weights we computed in the previous step:

\[
\boxed{\text{Attention}(\mathbf{Q},\mathbf{K},\mathbf{V}) = \text{softmax}\left(\frac{\mathbf{Q}\mathbf{K}^T}{\sqrt{d_k}}\right)\mathbf{V}}
\]

\begin{tcolorbox}[brutal={lime!30}{lime}{This Formula Is One of the Most Important Equations in All of Modern Deep Learning}{check}]
If we wanted to summarize the whole paper ``\lr{Attention Is All You Need}'' in one line, it would be the boxed formula above. The entire \lr{Transformer} architecture, and consequently all of today's large language models, are built around this single equation.
\end{tcolorbox}

\subsection{A Complete Step-by-Step Numerical Example}

Suppose we have a 3-token sequence with $d_k=2$, and the \lr{Query}, \lr{Key}, and \lr{Value} vectors (after multiplication by the weight matrices) are as follows:

\[
\mathbf{Q} = \begin{bmatrix}1&0\\0&1\\1&1\end{bmatrix}, \quad \mathbf{K} = \begin{bmatrix}1&0\\0&1\\1&1\end{bmatrix}, \quad \mathbf{V} = \begin{bmatrix}1&2\\3&4\\5&6\end{bmatrix}
\]

\textbf{Computing $\mathbf{Q}\mathbf{K}^T$:}

\[
\mathbf{Q}\mathbf{K}^T = \begin{bmatrix}1&0&1\\0&1&1\\1&1&2\end{bmatrix}
\]

\textbf{Scaling by $\sqrt{d_k}=\sqrt2\approx1.414$:}

\[
\frac{\mathbf{Q}\mathbf{K}^T}{\sqrt2} \approx \begin{bmatrix}0.707&0&0.707\\0&0.707&0.707\\0.707&0.707&1.414\end{bmatrix}
\]

\textbf{Applying \lr{Softmax} to the first row} (that is, how much the first token attends to each of the three tokens):

\[
\text{softmax}([0.707, 0, 0.707]) \approx [0.396, 0.207, 0.396]
\]

\textbf{Applying \lr{Softmax} to the third row} (the third token, for comparison):

\[
\text{softmax}([0.707, 0.707, 1.414]) \approx [0.245, 0.245, 0.510]
\]

\begin{tcolorbox}[brutal={cyan!25}{cyan}{Comparing These Two Distributions}{info-circle}]
The first token splits its attention almost equally between itself and the third token (39.6\% each), but the third token devotes its largest share of attention (51\%) to \textcolor{textblue}{itself}, because $\mathbf{q}_3\cdot\mathbf{k}_3=2$ (the largest score in the whole matrix), which also makes sense because the \lr{Query} and \lr{Key} of the third token are, vectorially, more closely aligned than the other pairs.
\end{tcolorbox}

The final output for the first token is the weighted average of the rows of $\mathbf{V}$ with its computed weights:

\[
\mathbf{z}_1 \approx 0.396\times[1,2] + 0.207\times[3,4] + 0.396\times[5,6] \approx [3.03, 4.03]
\]

and for the third token:

\[
\mathbf{z}_3 \approx 0.245\times[1,2] + 0.245\times[3,4] + 0.510\times[5,6] \approx [3.53, 4.53]
\]

\begin{tcolorbox}[brutal={cyan!25}{cyan}{Interpreting These Numbers}{info-circle}]
The final vectors $\mathbf{z}_1$ and $\mathbf{z}_3$ are no longer merely the ``raw'' representation of the first or third token; they are an intelligent combination of the information from \textcolor{textblue}{all} tokens of the sequence, with weights that the model itself determined (based on \lr{Query-Key} matching). This is exactly the ``context-aware representation'' that we promised at the beginning of this section.
\end{tcolorbox}

\subsection{Proof: \lr{Self-Attention} Is Symmetric with Respect to Token Permutations (\lr{Permutation Equivariance})}

\begin{tcolorbox}[brutal={orange!30}{orange}{An Important Limitation You Should Know Right Here}{exclamation-triangle}]
An important mathematical property of \lr{Self-Attention} is that if we permute the order of the input tokens, the output is permuted in exactly the same way, but \textcolor{textorange}{no new information about the original order is added to the model}. Put simply: if we shuffle the sentence ``the dog bit the cat'' word by word and give it to \lr{Self-Attention}, the output for each word will be exactly the value it had in the original sentence, only the order of the rows in the output matrix changes. This means \textcolor{textorange}{on its own, \lr{Self-Attention} has no understanding of word order!} This limitation is precisely what the ``positional encoding'' (\lr{Positional Encoding}) mechanism, introduced in the second part of this chapter, is designed to solve.
\end{tcolorbox}

\textbf{A brief mathematical proof:} let $\mathbf{P}$ be a permutation matrix (\lr{Permutation Matrix}) that permutes the rows of $\mathbf{X}$: $\mathbf{X}' = \mathbf{P}\mathbf{X}$. Then:

\[
\mathbf{Q}' = \mathbf{P}\mathbf{X}\mathbf{W}^Q = \mathbf{P}\mathbf{Q}, \qquad \mathbf{K}' = \mathbf{P}\mathbf{K}, \qquad \mathbf{V}' = \mathbf{P}\mathbf{V}
\]

\[
\mathbf{S}' = \mathbf{Q}'\mathbf{K}'^T = \mathbf{P}\mathbf{Q}\mathbf{K}^T\mathbf{P}^T = \mathbf{P}\mathbf{S}\mathbf{P}^T
\]

which means $\mathbf{S}'$ is the same matrix $\mathbf{S}$ with its rows and columns permuted in the same order given by $\mathbf{P}$. Since the \lr{Softmax} is applied row-wise and, while not indifferent to permutations within a row, is compatible with permutations of whole rows, and the final multiplication by $\mathbf{V}'=\mathbf{PV}$ also preserves this symmetry, the final output equals:

\[
\text{Attention}(\mathbf{Q}',\mathbf{K}',\mathbf{V}') = \mathbf{P}\cdot\text{Attention}(\mathbf{Q},\mathbf{K},\mathbf{V})
\]

which proves exactly that the output is permutation-equivariant (\lr{Equivariant}), that is, permuting the input produces only a corresponding permutation of the output, without the values of the vectors themselves changing in a way that would indicate ``awareness of the original position.''

\subsection{The Computational Complexity of \lr{Self-Attention} versus \lr{RNN}}

\begin{tcolorbox}[brutal={orange!30}{orange}{The Price We Pay for This Power}{exclamation-triangle}]
Computing the matrix $\mathbf{Q}\mathbf{K}^T$ requires multiplying an $n\times d_k$ matrix by a $d_k\times n$ matrix, which has time complexity $O(n^2 d_k)$, that is, \textcolor{textorange}{quadratic in the sequence length $n$}.
\end{tcolorbox}

{\small\setlength{\tabcolsep}{4pt}\arrayrulecolor{ink}\setlength{\arrayrulewidth}{1pt}\rowcolors{2}{cream}{white}
\begin{longtable}{|p{\dimexpr 0.2227\linewidth-2\tabcolsep-\arrayrulewidth\relax}|p{\dimexpr 0.3465\linewidth-2\tabcolsep-\arrayrulewidth\relax}|p{\dimexpr 0.3764\linewidth-2\tabcolsep-\arrayrulewidth\relax}|}
\hline
\rowcolor{ink}\textcolor{paper}{\textbf{Sequence length $n$}} & \textcolor{paper}{\textbf{Number of \lr{Attention} score computations ($n^2$)}} & \textcolor{paper}{\textbf{Versus \lr{RNN} ($O(n)$ sequential steps)}} \\ \hline
\endfirsthead
\hline
\rowcolor{ink}\textcolor{paper}{\textbf{Sequence length $n$}} & \textcolor{paper}{\textbf{Number of \lr{Attention} score computations ($n^2$)}} & \textcolor{paper}{\textbf{Versus \lr{RNN} ($O(n)$ sequential steps)}} \\ \hline
\endhead
100 tokens & 10,000 & All computable simultaneously (parallel) \\ \hline
1,000 tokens & 1,000,000 & All computable simultaneously (parallel) \\ \hline
100,000 tokens & 10,000,000,000 & All computable simultaneously (parallel), but the memory required becomes very large \\ \hline
\end{longtable}
}

\begin{tcolorbox}[brutal={cyan!25}{cyan}{An Important Note on This Trade-off (\lr{Trade-off})}{info-circle}]
Although the \lr{RNN} is computationally $O(n)$ (linear), these $n$ steps must be executed \textcolor{textpurple}{in order}, one after another, so the actual running time (\lr{Wall-clock Time}) increases linearly with $n$ and there is no way to parallelize it. \lr{Self-Attention}, despite its higher theoretical complexity ($O(n^2)$), because all of its computations can be performed simultaneously and independently of one another, can in practice run far \textcolor{textpurple}{faster} than an \lr{RNN} on parallel hardware (a \lr{GPU} with thousands of cores), until $n$ becomes so large that the quadratic cost overcomes the advantage of parallelization; this is exactly the boundary that modern research (sparse \lr{Attention}, \lr{Linear Attention}, and similar methods) tries to move.
\end{tcolorbox}

\needspace{9\baselineskip}
\section{\lr{Multi-Head Attention}: Why One \lr{Attention} Head Is Not Enough}

\begin{tcolorbox}[brutal={cyan!25}{cyan}{The Limitation of a Single \lr{Attention}}{info-circle}]
Suppose that in the sentence ``The teacher I met yesterday gave me a book, and I liked it'' we want to model several different kinds of relations at once: which noun does ``it'' refer to? Who is the subject of the main clause? What is the temporal relation between ``yesterday'' and the rest of the sentence? A \lr{Self-Attention} mechanism with a single set of \lr{Q/K/V} can learn well only \textcolor{textpink}{one kind} of relational pattern at a time (because all scores come from one shared vector space, and the \lr{Softmax}, as we discussed in the previous chapter in terms of entropy, is inherently a unimodal distribution or one limited in expressing several simultaneous patterns). The idea of \lr{Multi-Head Attention} is: \textcolor{textpink}{why, instead of one \lr{Attention}, not have several parallel and mutually independent \lr{Attention}s, each of which can learn a different kind of relation?}
\end{tcolorbox}

\subsection{The Complete Mathematical Formulation}

Instead of computing \lr{Attention} once with the full dimension $d_{model}$, we divide it into $h$ separate ``heads'' (\lr{Head}). Each head has its \textbf{own independent and separate} weight matrices:

\[
\text{head}_i = \text{Attention}(\mathbf{Q}\mathbf{W}_i^Q, \mathbf{K}\mathbf{W}_i^K, \mathbf{V}\mathbf{W}_i^V), \qquad i=1,\dots,h
\]

where $\mathbf{W}_i^Q, \mathbf{W}_i^K \in \mathbb{R}^{d_{model}\times d_k}$ and $\mathbf{W}_i^V\in\mathbb{R}^{d_{model}\times d_v}$, and usually $d_k=d_v=d_{model}/h$ (so that the total computational cost remains approximately equal to a single-head \lr{Attention} with the full dimension).

Then we concatenate the outputs of all heads (\lr{Concatenate}) and pass them through a final weight matrix $\mathbf{W}^O$ to return to dimension $d_{model}$:

\[
\boxed{\text{MultiHead}(\mathbf{Q},\mathbf{K},\mathbf{V}) = \text{Concat}(\text{head}_1,\dots,\text{head}_h)\mathbf{W}^O}
\]

where $\mathbf{W}^O\in\mathbb{R}^{(h\cdot d_v)\times d_{model}}$.

\subsection{A Complete Numerical Example with Two Heads}

Suppose $d_{model}=4$ and $h=2$ (so each head is $d_k=d_v=2$ dimensional) and for one token, the input embedding vector is $\mathbf{x}=[1,2,3,4]$. Suppose the weight matrices of the first head and the second head are as follows (for simplicity, we show only $\mathbf{W}^Q$; the others are similar):

\[
\mathbf{W}_1^Q = \begin{bmatrix}1&0\\0&1\\0&0\\0&0\end{bmatrix}, \qquad \mathbf{W}_2^Q = \begin{bmatrix}0&0\\0&0\\1&0\\0&1\end{bmatrix}
\]

\[
\mathbf{q}^{(1)} = \mathbf{x}\mathbf{W}_1^Q = [1,2] \qquad (\text{uses only the first two dimensions of } \mathbf{x})
\]
\[
\mathbf{q}^{(2)} = \mathbf{x}\mathbf{W}_2^Q = [3,4] \qquad (\text{uses only the last two dimensions of } \mathbf{x})
\]

\begin{tcolorbox}[brutal={yellow!40}{yellow}{Interpreting This Simplified Example}{lightbulb}]
In this simplified example (in practice real weight matrices are not this ``separated and clean,'' but are mixtures of all input dimensions), each head in effect focuses on a \textcolor{textblue}{different part of the representation space}. Through training, the model learns which ``aspect'' of the input information each head should extract for computing \lr{Attention}; one may focus on nearby syntactic relations, another on long-range semantic dependencies.
\end{tcolorbox}

\begin{tcolorbox}[brutal={yellow!40}{yellow}{The Committee-of-Experts Analogy}{lightbulb}]
\lr{Multi-Head Attention} can be pictured as a \textcolor{textblue}{committee of several experts}, each looking at the same sentence from a different angle: one an expert in syntactic relations (subject-verb), another in pronoun reference, a third in long-range semantic relations. In the end, the opinions of all the experts (the output of each head) are combined (the $\mathbf{W}^O$ layer) to reach a final decision richer than any single expert could have made. Interpretability research (which we see more of in the second part of this chapter) has shown that different heads really do learn to focus on different linguistic patterns (such as a fixed positional offset, or coreference), and this specialization is an emergent behavior, not something explicitly programmed.
\end{tcolorbox}

\begin{tcolorbox}[brutal={cyan!25}{cyan}{Why the Computational Cost Stays About the Same}{info-circle}]
One might think \lr{Multi-Head Attention} with $h$ heads is $h$ times more expensive than a single-head \lr{Attention}. But because we reduce the dimension of each head to $d_{model}/h$, the total computation remains approximately $O(n^2 d_{model})$; only this time, instead of one large space, the computation is done in $h$ smaller, \textcolor{textpurple}{parallel} subspaces, which is both richer in expressiveness and runs fully efficiently on \lr{GPU} hardware (which is optimized for many parallel computations). In real implementations, this division into $h$ heads is usually even implemented as a simple reshaping (\lr{Reshape}) of one large tensor, not as $h$ separate matrix operations, which makes it even more efficient.
\end{tcolorbox}

\begin{tcolorbox}[brutal={orange!30}{orange}{An Interesting Finding: Do We Really Need All the Heads?}{exclamation-triangle}]
Research carried out after the introduction of the \lr{Transformer} (for example the paper ``\lr{Are Sixteen Heads Really Better than One?}'' by Michel et al. in 2019) showed that after a model is fully trained, a considerable fraction of the \lr{Attention} heads (sometimes 50\% or more) can be \textcolor{textorange}{pruned (\lr{Prune})} without noticeable loss in performance. This finding shows that although \lr{Multi-Head Attention} is very useful in terms of expressive capacity, in practice the information learned by different heads often has considerable \textcolor{textorange}{redundancy (\lr{Redundancy})}: many heads learn similar or unimportant patterns, while only a few ``truly vital'' heads carry the main load of the work.
\end{tcolorbox}

\needspace{9\baselineskip}
\section{The Pitfalls of \lr{Attention}: Unintended Phenomena in Practice}

\begin{tcolorbox}[brutal={cyan!25}{cyan}{When a Powerful Tool Also Has Unexpected Behaviors}{info-circle}]
Despite the extraordinary power of \lr{Self-Attention}, research in recent years has uncovered several interesting and sometimes worrying phenomena in the real behavior of this mechanism, phenomena that arise directly from the mathematical structure of the \lr{Softmax} and the large scale of today's models. This section examines these phenomena with care and full mathematics.
\end{tcolorbox}

\subsection{\lr{Attention Sink}}

\begin{tcolorbox}[brutal={orange!30}{orange}{A Strange Discovery: Excessive Attention to the First Token}{exclamation-triangle}]
In 2023, researchers (\lr{Xiao} et al., in a paper on \lr{StreamingLLM}) discovered that in many trained large language models, a disproportionately large amount of \lr{Attention} weight, sometimes over 90\% in some heads, is consistently concentrated on \textcolor{textorange}{the first token of the sequence} (regardless of whether that token has any special meaning, even if it is merely a meaningless start token such as \lr{[BOS]}). This phenomenon is called the \textcolor{textorange}{\lr{Attention Sink}}.
\end{tcolorbox}

\textbf{Why does this happen? A deeper mathematical explanation:} recall that the output of the \lr{Softmax} must always sum to exactly 1:

\[
\sum_{j=1}^{n} A_{ij} = 1, \qquad A_{ij}=\frac{\exp(S_{ij})}{\sum_{k=1}^n\exp(S_{ik})}
\]

\begin{tcolorbox}[brutal={cyan!25}{cyan}{The ``Off-by-One'' Hypothesis (\lr{Off-by-One}) for \lr{Attention}}{info-circle}]
An interesting mathematical explanation (proposed by Evan Miller in 2023) is this: the main problem is that the standard \lr{Softmax} has \textcolor{textpurple}{no option for ``completely abstaining from attending''}; that is, even if a token has \textbf{no relevant information} to add to the current token, the \lr{Softmax} is forced to assign some nonzero weight to one of the tokens, because the denominator of the fraction always includes only the sum of exponentials of those same $n$ existing tokens; there is no ``zero option'' or ``exit from the game.'' A proposed theoretical solution is to add a constant term (for instance the number 1) to the denominator of the \lr{Softmax}:
\[
A_{ij}^{\text{off-by-one}} = \frac{\exp(S_{ij})}{1+\sum_{k=1}^n\exp(S_{ik})}
\]
which allows the model, when needed, to keep the sum of the actual weights below 1 (because part of the probability is assigned to this ``empty option''). This proposal suggests that the \lr{Attention Sink} may simply be an alternative, learned workaround that real models (which lack this ``zero'' option) discovered themselves from the data: \textcolor{textpurple}{treating the first token as an ``attention trash can,'' or default destination for excess and unneeded weight}, a kind of imitation of what a true ``zero'' option could have done.
\end{tcolorbox}

\textbf{Why exactly the first token, and not another one?} One possible reason is the very nature of the autoregressive (\lr{Autoregressive}) training process of language models (which we see more of in the second part of this chapter): the first position of the sequence is, throughout the whole training process, always \textbf{visible and fixed} (unlike other tokens, whose position and content change from one training example to another); so for the model, this fixed position is the ``safest'' and most ``predictable'' destination for accumulating extra, harmless weight.

\begin{tcolorbox}[brutal={red!20}{red}{An Important and Surprising Practical Consequence}{exclamation-circle}]
This discovery had a very important practical consequence: in systems that want to limit \lr{Attention} memory for very long sequences (for instance keeping only the $k$ most recent tokens so that memory does not fill up, a common technique called \lr{Sliding Window}), if they mistakenly also drop those first few tokens, the model's performance dramatically \textcolor{textred}{collapses}, not because those first tokens had important meaning, but because the model has become dependent on the existence of that ``attention bucket'' for its computational stability. The practical solution of \lr{StreamingLLM} was this: always keep the first few tokens (as the \lr{Attention Sink}) in memory, even while discarding the other old tokens to save memory; this simple technique allowed language models to process sequences far longer than those they saw during training without quality loss.
\end{tcolorbox}

\subsection{\lr{Attention Dilution}}

\begin{tcolorbox}[brutal={orange!30}{orange}{When the Sequence Gets Longer, Focus Decreases}{exclamation-triangle}]
Another phenomenon closely related to sequence length is called \textcolor{textorange}{attention dilution (\lr{Attention Dilution})}: the larger the input sequence length $n$ becomes, the more options the \lr{Softmax} weight must be distributed among, and statistically the average weight assigned to each token naturally becomes smaller, exactly as if you divided a glass of water among 2 people or among 200 people; even if one particular person truly needs more water, his share in the second case will naturally be limited.
\end{tcolorbox}

\textbf{A mathematical explanation with entropy:} this phenomenon can be formulated more precisely using the entropy of the \lr{Attention} distribution (defined in Shannon's information theory, with which we also became familiar in the previous chapter):

\[
H(\mathbf{a}_i) = -\sum_{j=1}^{n} a_{ij}\log a_{ij}
\]

where $\mathbf{a}_i$ is the $i$-th row of the \lr{Attention} weight matrix (the attention distribution of token $i$ over all other tokens). For a completely uniform distribution (the worst case from the standpoint of focus, where $a_{ij}=1/n$ for all $j$), the entropy equals:

\[
H_{\max} = -\sum_{j=1}^n\frac1n\log\frac1n = \log n
\]

\begin{tcolorbox}[brutal={cyan!25}{cyan}{Table: Growth of Maximum Entropy with Sequence Length}{info-circle}]
{\small\setlength{\tabcolsep}{4pt}\arrayrulecolor{ink}\setlength{\arrayrulewidth}{1pt}\rowcolors{2}{cream}{white}
\begin{longtable}{|p{\dimexpr 0.2631\linewidth-2\tabcolsep-\arrayrulewidth\relax}|p{\dimexpr 0.6825\linewidth-2\tabcolsep-\arrayrulewidth\relax}|}
\hline
\rowcolor{ink}\textcolor{paper}{\textbf{Sequence length $n$}} & \textcolor{paper}{\textbf{Maximum possible entropy ($\log_2 n$ bits)}} \\ \hline
\endfirsthead
\hline
\rowcolor{ink}\textcolor{paper}{\textbf{Sequence length $n$}} & \textcolor{paper}{\textbf{Maximum possible entropy ($\log_2 n$ bits)}} \\ \hline
\endhead
10 tokens & 3.32 bits \\ \hline
100 tokens & 6.64 bits \\ \hline
1000 tokens & 9.97 bits \\ \hline
100,000 tokens & 16.61 bits \\ \hline
\end{longtable}
}
This table shows that the ``ceiling of possible unfocusedness'' increases monotonically with sequence length (though slowly, logarithmically); that is, for very long sequences there is more room for attention to ``dilute.''
\end{tcolorbox}

If the actual \lr{Attention} distribution approaches this maximum (which in very long sequences without helper mechanisms tends to happen), the model effectively cannot decide which tokens are truly most important, and its attention is ``diluted'' uniformly and uselessly across the whole sequence.

\begin{tcolorbox}[brutal={red!20}{red}{Practical Consequence: The ``Lost in the Middle'' Problem (\lr{Lost in the Middle})}{exclamation-circle}]
Empirical research on large language models (specifically a paper of the same title by Liu et al. in 2023) has shown that when a very long document is given to a model, the model usually recalls and retrieves the information at the \textcolor{textred}{beginning} and \textcolor{textred}{end} of the document better, whereas information in the \textcolor{textred}{middle} of the document is often ignored or retrieved with less accuracy, a phenomenon called ``\lr{Lost in the Middle}.'' This behavior is a direct, observable consequence of this very attention dilution together with the \lr{Attention Sink} phenomenon: the initial tokens, by virtue of their ``attention bucket'' role and structural importance, receive disproportionate weight; the final tokens (which in autoregressive architectures are the closest positions to the token being generated) also receive high weight for other reasons; and so the middle of the document, caught in the competition between these two ends, becomes the main loser.
\end{tcolorbox}

\subsection{Other Known \lr{Attention} Phenomena}

\begin{tcolorbox}[brutal={cyan!25}{cyan}{A Few Other Phenomena Documented in Recent Research}{info-circle}]
\begin{plainbox}{red!12}{red}
\begin{itemize}
\item \textbf{Rank collapse (\lr{Rank Collapse}):} in very deep \lr{Transformer} networks, if stabilizing mechanisms (such as \lr{Layer Normalization} and residual connections, which we see in the first chapter and in the second part of this series) are not used properly, the output of successive \lr{Attention} layers can gradually converge toward an almost identical vector for all tokens; that is, semantic distinction between different tokens gradually disappears (the matrix rank of the output collapses, hence the name ``rank collapse''). Mathematically, this phenomenon can be studied through the power iteration (\lr{Power Iteration}) of the \lr{Attention} matrix: since $\mathbf{A}$ is a stochastic matrix (\lr{Stochastic Matrix}) (each of its rows sums to 1, like the transition matrix in a Markov chain), repeated application of it (in successive layers) can drive the input vectors toward its dominant eigenvector (\lr{Dominant Eigenvector}), exactly the convergence behavior by which Markov chains reach the stationary distribution (\lr{Stationary Distribution}).

\item \textbf{Over-smoothing (\lr{Over-smoothing}):} a phenomenon related to rank collapse, in which, as many \lr{Attention} layers are stacked, the representation of each individual token gradually becomes similar to the average of the whole sequence, a kind of ``forgetting of the local identity'' of each token in favor of a general, weakly distinguishing representation. This phenomenon bears an interesting similarity to the concept of the ``low-pass filter'' (\lr{Low-pass Filter}) in signal processing: \lr{Attention} acts like a filter that removes high frequencies (fine, local distinctions between tokens) and passes only low frequencies (the overall trend and the average).

\item \textbf{Sensitivity to position in the training distribution (\lr{Length Generalization}):} \lr{Attention} patterns are often very sensitive to the sequence lengths that the model saw during training; when, at inference time, the model meets sequences far longer than those seen in training, \lr{Attention} patterns can behave unpredictably, one of the main reasons for the challenge of ``length generalization'' (\lr{Length Generalization}) in large language models, and one of the main motivations for the design of relative positional encoding methods that we see in the second part of this chapter.
\end{itemize}
\end{plainbox}
\end{tcolorbox}

\subsection{Proposed Remedies for Mitigating These Pitfalls}

\begin{tcolorbox}[brutal={lime!30}{lime}{These Problems Have Not Gone Unanswered}{check}]
Today's research has pursued several main avenues for dealing with these pitfalls: \textcolor{textgreen}{sparse \lr{Attention} (\lr{Sparse Attention})}, which forces each token to attend only to a limited subset of the other tokens (not all $n$ tokens), which both reduces the quadratic computational cost and can reduce attention dilution; \textcolor{textgreen}{techniques for deliberately retaining the \lr{Attention Sink}} (such as \lr{StreamingLLM}, which we saw); and \textcolor{textgreen}{improved normalization and initialization methods} to prevent rank collapse in very deep networks. A detailed examination of these remedies is beyond the scope of this chapter, but knowing they exist gives you a fuller picture that \lr{Attention} is not a ``perfect and flawless'' tool but an active and evolving research area.
\end{tcolorbox}

\begin{tcolorbox}[brutal={lime!30}{lime}{Summary of This Section}{check}]
These phenomena remind us that \lr{Self-Attention}, despite its mathematical elegance and extraordinary power, is not a magic box without limitations but a specific mathematical mechanism from whose \lr{Softmax} structure and large scale particular and sometimes unexpected behaviors emerge. Understanding these limitations is exactly what today's research in the architecture of large language models has formed around.
\end{tcolorbox}

\needspace{6\baselineskip}
\section{Summary of Part One}

{\small\setlength{\tabcolsep}{4pt}\arrayrulecolor{ink}\setlength{\arrayrulewidth}{1pt}\rowcolors{2}{cream}{white}
\begin{longtable}{|p{\dimexpr 0.3345\linewidth-2\tabcolsep-\arrayrulewidth\relax}|p{\dimexpr 0.6111\linewidth-2\tabcolsep-\arrayrulewidth\relax}|}
\hline
\rowcolor{ink}\textcolor{paper}{\textbf{Concept}} & \textcolor{paper}{\textbf{Role}} \\ \hline
\endfirsthead
\hline
\rowcolor{ink}\textcolor{paper}{\textbf{Concept}} & \textcolor{paper}{\textbf{Role}} \\ \hline
\endhead
The \lr{RNN/LSTM} problem & Information bottleneck + impossibility of parallelization \\ \hline
\lr{Additive Attention} (Bahdanau) & The first version of \lr{Attention}, solving the information bottleneck in \lr{Seq2Seq} \\ \hline
\lr{Self-Attention} & Each token has direct, simultaneous access to all other tokens \\ \hline
\lr{Query/Key/Value} & Three different roles: asking, offering a match, and real content \\ \hline
\lr{Scaled Dot-Product Attention} & The main formula: $\text{softmax}(QK^T/\sqrt{d_k})V$ \\ \hline
\lr{Multi-Head Attention} & Several parallel \lr{Attention}s for learning different patterns \\ \hline
\lr{Attention Sink / Dilution} & Unintended phenomena arising from the \lr{Softmax} structure and sequence length \\ \hline
\end{longtable}
}

\begin{tcolorbox}[brutal={lime!30}{lime}{The Road Ahead}{check}]
In the second part of this chapter, we see how \lr{Self-Attention} (which so far has no understanding of word \textcolor{textpurple}{order}, because its formula is completely symmetric under token permutations, as we showed with the proof of \lr{Permutation Equivariance}) is combined with \textcolor{textpurple}{positional encoding (\lr{Positional Encoding})}, how these \lr{Attention} blocks together build the complete \lr{Encoder-Decoder} architecture, and why models such as \lr{BERT}, \lr{GPT}, and \lr{T5} each selected only a part of this complete architecture for their own specific purposes.
\end{tcolorbox}

\section*{Engineering Extension: Designing Attention for Real Scale}
\subsection*{Memory and Computation Cost}
In full attention, the score matrix for each head and each sample has dimensions proportional to the sequence length; therefore the computational and memory cost grows rapidly as the context length increases. In training, retaining activations for backpropagation also increases memory pressure. Methods such as blockwise attention, chunked computation, checkpointing, and optimized attention kernels can reduce memory use, but each has its own implementation constraints and compatibility limits.
\subsection*{Masking and Semantic Correctness}
The causal mask must guarantee that position i has no access to future positions; the padding mask likewise prevents attention to filler tokens. An incorrect combination of these masks may cause target leakage or meaningless outputs. In unit tests, explicitly print the mask matrix for a short sequence, check the softmax values, and make sure invalid rows do not turn into NaN distributions.
\begin{keybox} Every Attention optimization must be evaluated with a numerical-equivalence test against a reference implementation and with measurements of latency, throughput, and memory; higher speed without preserving the meaning of the mask is not acceptable. \end{keybox}

\section{A Visual and Numerical Workshop: From a Raw Sentence to the Attention Output}
\label{sec:attention-workshop}

So far we have derived the main formula; now we follow it, like a deep learning engineer, from input to output. The goal of this workshop is that you be able to predict the shape of every tensor, test each step independently, and, if an error occurs, locate it.

\subsection{A General Map of Data Flow in an Attention Layer}

\begin{figure}[H]
\centering
\begin{adjustbox}{max width=\linewidth}
\begin{tikzpicture}[node distance=6mm and 4mm, >=stealth, every node/.style={font=\scriptsize,align=center},
  inp/.style={draw=ink,fill=yellow!35,rounded corners=2pt,minimum width=18mm,minimum height=9mm},
  proj/.style={draw=ink,fill=cyan!25,rounded corners=2pt,minimum width=18mm,minimum height=9mm},
  calc/.style={draw=ink,fill=purple!20,rounded corners=2pt,minimum width=18mm,minimum height=9mm},
  outputstyle/.style={draw=ink,fill=lime!30,rounded corners=2pt,minimum width=21mm,minimum height=9mm}]
  \node[inp] (x) {$X$; token vectors};
  \node[proj,above right=of x] (q) {Projection $W^Q$\\build Query};
  \node[proj,right=of q] (k) {Projection $W^K$\\build Key};
  \node[proj,below right=of x] (v) {Projection $W^V$\\build Value};
  \node[calc,right=of k] (score) {$QK^T$\\raw scores};
  \node[calc,right=of score] (scale) {Divide by\\$\sqrt{d_k}$};
  \node[calc,right=of scale] (soft) {Mask and\\Softmax};
  \node[outputstyle,right=of soft] (mix) {Weighted mixture\\$AV$};
  \draw[->,thick] (x)--(q); \draw[->,thick] (x)--(k); \draw[->,thick] (x)--(v);
  \draw[->,thick] (q.north) -- ++(0,4mm) -| (score.north);
  \draw[->,thick] (k)--(score);
  \draw[->,thick] (score)--(scale);
  \draw[->,thick] (scale)--(soft);
  \draw[->,thick] (soft)--(mix);
  \draw[->,thick] (v.east) -| (mix.south);
\end{tikzpicture}
\end{adjustbox}
\caption{The flow of computation in one \lr{Scaled Dot-Product Attention} head. The upper path builds the scores and the lower path supplies the content that is finally mixed.}
\end{figure}
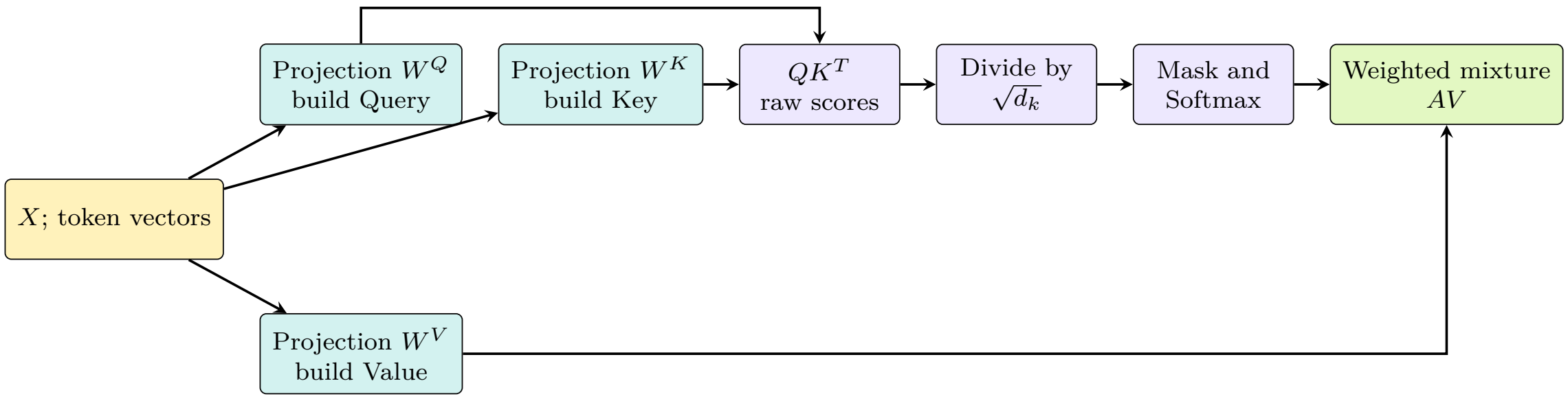

Suppose the input for one sample is a matrix $X\in\mathbb{R}^{n\times d_{model}}$. In a batched implementation the tensor shape is usually $(B,n,d_{model})$; $B$ is the batch size and $n$ is the sequence length. We have three learnable mappings:
\[
Q=XW^Q,\qquad K=XW^K,\qquad V=XW^V.
\]
If $W^Q,W^K\in\mathbb{R}^{d_{model}\times d_k}$ and $W^V\in\mathbb{R}^{d_{model}\times d_v}$, then $Q,K$ have shape $n\times d_k$ and $V$ has shape $n\times d_v$. The product $QK^T$ produces a matrix of shape $n\times n$; the $i$-th row of this matrix corresponds to the query of token $i$ and the $j$-th column to the key of token $j$.

\begin{keybox}
A rule for checking dimensions: in $QK^T$ the feature dimension must be eliminated and the two token dimensions remain; then the product $AV$ must match the source-token dimensions. If the shapes are not consistent with this rule, usually the transpose or the position of the head axis is wrong.
\end{keybox}

\subsection{A Complete Numerical Example with Three Tokens}

So that all computations can be done by hand, consider the following scaled score matrix. This matrix can be taken to be the output of $QK^T/\sqrt{d_k}$ for a small input:
\[
S=\begin{bmatrix}2&1&0\\0&2&1\\1&0&2\end{bmatrix}.
\]
For the first row, we first compute the exponentials: $e^2\approx7.389$, $e^1\approx2.718$ and $e^0=1$. Their sum is approximately $11.107$. So the attention weights of the first row become:
\[
A_{1,:}\approx[0.665,\;0.245,\;0.090].
\]
In the same way, using the cyclic symmetry of the example:
\[
A\approx\begin{bmatrix}
0.665&0.245&0.090\\
0.090&0.665&0.245\\
0.245&0.090&0.665
\end{bmatrix}.
\]
Each row is a probability distribution, and its sum, up to rounding error, is one. Now suppose the values of each token are as follows:
\[
V=\begin{bmatrix}1&0\\0&2\\3&1\end{bmatrix}.
\]
The output of the first token is the weighted average of the three vectors:
\[
z_1=0.665[1,0]+0.245[0,2]+0.090[3,1]
\approx[0.935,0.580].
\]
Thus attention does not delete or replace the first token; rather, it builds a new representation that is a mixture of the information of several positions with learned weights. This distinction is important: attention weights are not ``content''; they are the mixing coefficients of the content.

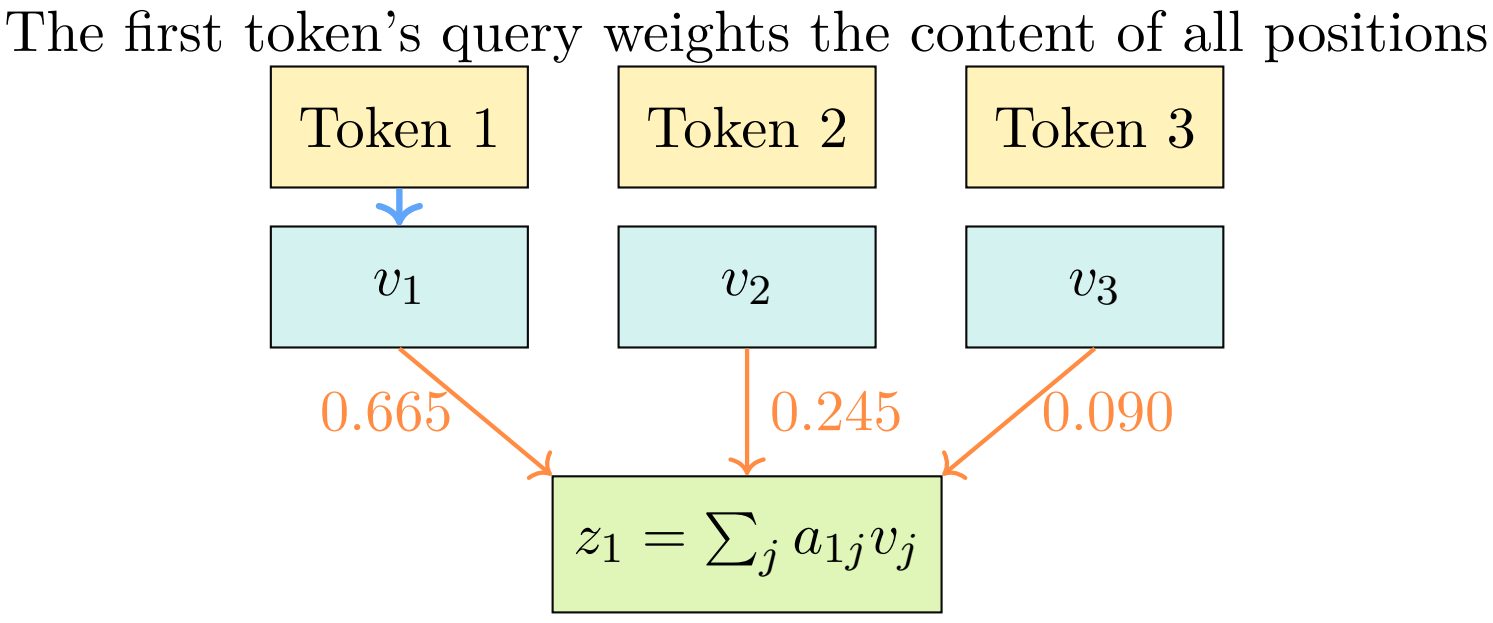
\begin{figure}[H]
\centering
\begin{tikzpicture}[scale=0.92, every node/.style={font=\small}]
\foreach \i/\x in {1/0,2/2.5,3/5}{
  \node[draw=ink,fill=yellow!35,minimum width=17mm,minimum height=8mm] (t\i) at (\x,0) {Token \i};
  \node[draw=ink,fill=cyan!25,minimum width=17mm,minimum height=8mm] (v\i) at (\x,-1.15) {$v_{\i}$};
}
\node[draw=ink,fill=lime!35,minimum width=24mm,minimum height=9mm] (z) at (2.5,-3.0) {$z_1=\sum_j a_{1j}v_j$};
\draw[->,very thick,blue] (t1.south)--(v1.north);
\draw[->,thick,orange] (v1.south)--node[left] {$0.665$} (z.north west);
\draw[->,thick,orange] (v2.south)--node[right] {$0.245$} (z.north);
\draw[->,thick,orange] (v3.south)--node[right] {$0.090$} (z.north east);
\node at (2.5,0.65) {The first token's query weights the content of all positions};
\end{tikzpicture}
\caption{A geometric interpretation of the output of one attention row: a weighted sum of Value vectors.}
\end{figure}

\subsection{The Causal Mask: How Do We Hide the Future from the Model?}

In an autoregressive model, the prediction of token $t$ must not depend on future tokens. The causal mask matrix can be written in the following form:
\[
M_{ij}=\begin{cases}0&i\geq j,\\-\infty&i<j.\end{cases}
\qquad
A=\operatorname{softmax}\left(\frac{QK^T}{\sqrt{d_k}}+M\right).
\]
In this convention, row $i$ has access only to columns $1$ through $i$. Adding $-\infty$ before the Softmax makes the weight of that cell zero, because $e^{-\infty}=0$. In real code, a very large negative value or a safe masking mechanism appropriate to the data type is used; an incorrect choice of mask may lead to NaN, especially if an entire row is masked.

\begin{figure}[H]
\centering
\begin{tikzpicture}[x=8mm,y=8mm]
\foreach \i in {1,...,5}{
  \foreach \j in {1,...,5}{
    \pgfmathtruncatemacro{\ok}{\j<=\i}
    \ifnum\ok=1
      \node[draw=white,fill=lime!65,minimum size=7.5mm] at (\j,-\i) {\scriptsize allowed};
    \else
      \node[draw=white,fill=red!35,minimum size=7.5mm] at (\j,-\i) {\scriptsize zero};
    \fi
  }
}
\foreach \j in {1,...,5}{\node[above] at (\j,0) {\scriptsize Key \j};}
\foreach \i in {1,...,5}{\node[left] at (0,-\i) {\scriptsize Query \i};}
\end{tikzpicture}
\caption{Matrix view of the causal mask; the cells above the main diagonal point to the future and are removed.}
\end{figure}

\subsection{Multi-Head Attention: From Splitting the Dimensions to Merging}

In Multi-Head Attention, each head has its own independent projection. If $d_{model}=512$ and $h=8$, in the common design $d_k=d_v=64$ is chosen. The output of each head has shape $(B,n,64)$; concatenating the eight heads produces shape $(B,n,512)$, and then the output projection $W^O$ is applied to it. Note that it is not guaranteed that ``each head learns one specific human-interpretable concept''; the heads build different representational subspaces, and interpreting their roles must be done empirically.

\[
\operatorname{MHA}(X)=\operatorname{Concat}(head_1,\ldots,head_h)W^O.
\]
\begin{figure}[H]
\centering
\begin{tikzpicture}[node distance=5mm and 5mm, every node/.style={font=\small,align=center}, >=stealth]
\node[draw,fill=yellow!35,minimum width=22mm,minimum height=8mm] (x) {$X$};
\foreach \i/\y/\c in {1/1.5/cyan!30,2/0.5/lime!35,3/-0.5/pink!30,4/-1.5/purple!25}{
 \node[draw,fill=\c,minimum width=20mm,minimum height=8mm] (h\i) at (3,\y) {Head \i};
 \draw[->,thick] (x.east)--(h\i.west);
}
\node[draw,fill=orange!30,minimum width=24mm,minimum height=9mm] (cat) at (6,0) {Concatenate heads};
\foreach \i in {1,...,4}{\draw[->,thick] (h\i.east)--(cat.west);}
\node[draw,fill=lime!35,minimum width=24mm,minimum height=9mm] (out) at (9,0) {$W^O$ and output};
\draw[->,thick] (cat)--(out);
\end{tikzpicture}
\caption{A simplified view of the multi-head attention path and the merging of their outputs.}
\end{figure}
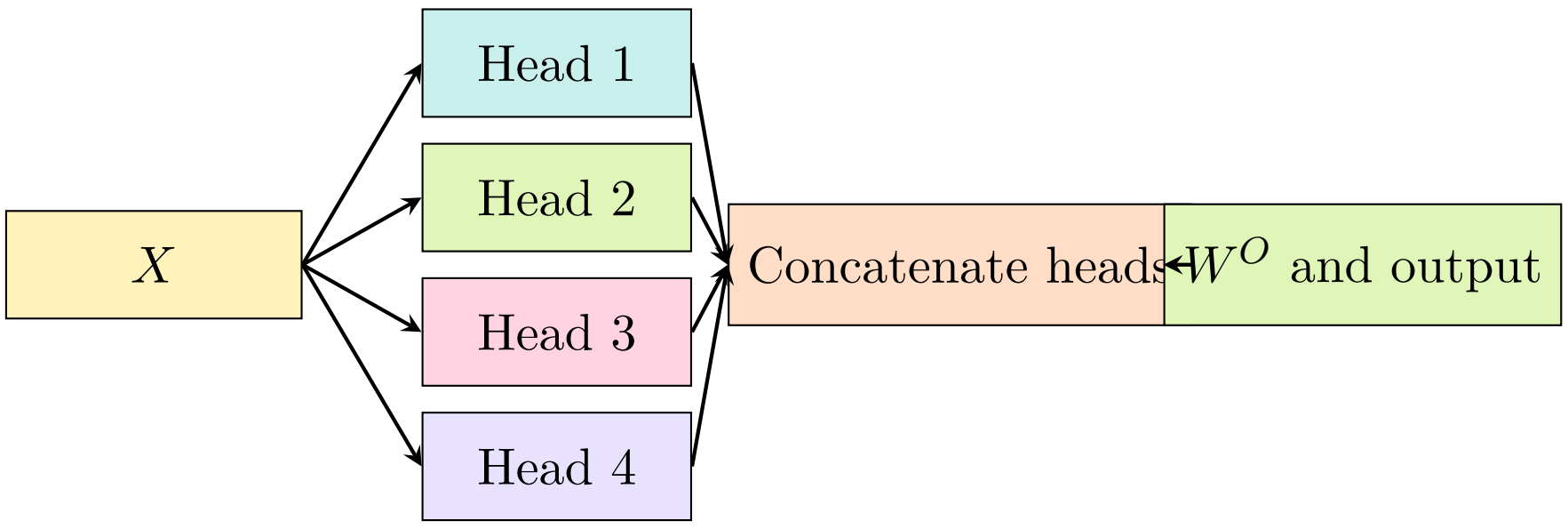

\subsection{What Should We Measure from an Engineering Standpoint?}

The main cost of the products $QK^T$ and $AV$ for full attention is roughly proportional to $O(Bhn^2d_k)$. The memory of the score matrix in a naive implementation also grows proportionally to $Bhn^2$. This cost becomes roughly four times larger when the sequence length doubles. As a result, evaluating an architecture by the number of parameters alone is not enough; the context length, batch size, numerical precision, activation memory, context prefill time, and per-token generation time must each be recorded separately.

\begin{center}
\begin{tabular}{|r|r|r|}\hline
\rowcolor{ink}\textcolor{paper}{Sequence length $n$}&\textcolor{paper}{$n^2$ cells per head}&\textcolor{paper}{Relative to $n=1024$}\\\hline
1024&1,048,576&1\\\hline
2048&4,194,304&4\\\hline
4096&16,777,216&16\\\hline
8192&67,108,864&64\\\hline
\end{tabular}
\end{center}

\begin{warnbox}
Quadratic complexity does not mean that every implementation necessarily keeps the whole $n\times n$ matrix in memory. Blockwise algorithms such as FlashAttention reduce the need to store the full matrix by computing in chunks and making better use of fast memory; but the exact computation of full attention still has a quadratic dependence on sequence length in terms of the number of operations.
\end{warnbox}

\subsection{A Unit-Test Checklist for Implementing Attention}

\begin{enumerate}[label=\textcolor{purple}{\bfseries Test \arabic*:},leftmargin=2.2em]
\item For an input of length one, the output must be valid in shape and the causal mask must preserve all allowed paths.
\item The sum of each row of valid attention weights should be approximately one; choose the tolerance according to the numerical precision.
\item With the causal mask, changing future tokens must not change the output of past positions.
\item If all tokens are identical and the projections are applied identically, the output patterns must be consistent with the symmetry of the problem.
\item Compare the optimized implementation with a simple reference version on small inputs, different masks, and several dtypes.
\item Check the gradients with a finite-difference test on a small problem; small differences caused by rounding are natural.
\end{enumerate}

\begin{summarybox}
In this workshop we saw that Attention does three independent things: building queries/keys to measure relevance, converting scores into normalized weights, and mixing the content vectors. Separating these three steps makes both the mathematical understanding and the debugging of code easier.
\end{summarybox}

\chapter{Transformer Architecture (Part 2 - Complete Structure)}

\begin{tcolorbox}[brutal={cyan!25}{cyan}{About This Chapter}{info-circle}]
In Part One, we built the \lr{Self-Attention} and \lr{Multi-Head Attention} mechanisms with all their mathematics, from the derivation of $\text{softmax}(QK^T/\sqrt{d_k})V$ to the formal proof of \lr{Permutation Equivariance} and pathological phenomena such as \lr{Attention Sink}. But at the end of that part, we arrived at a fundamental weakness: \textcolor{textpurple}{\lr{Self-Attention} by itself has no understanding of word order.} This second part starts exactly from that point and continues the path, with the same uncompromising mathematical rigor, to the complete \lr{Transformer} architecture, to the family of today's large language models (\lr{BERT}, \lr{GPT}, \lr{T5}, \lr{BART}), and to the interpretability tools for \lr{Attention}. This version is written with far more mathematical depth and detail than Part One; where Part One might have passed over a formula with a mention, here we prove that formula from the ground up.
\end{tcolorbox}

\section{Positional Encoding: Solving the ``Blindness to Order'' Problem}

\subsection{A Precise Recap of the Problem, and Why It Is Truly Vital}

\begin{tcolorbox}[brutal={red!20}{red}{Revisiting the Proof of Part One}{exclamation-circle}]
In the appendix to Part One, using index notation we proved fully that if $\pi$ is an arbitrary permutation of the input tokens:
\[
\mathbf{z}_i' = \mathbf{z}_{\pi(i)}
\]
that is, permuting the order of the input words only causes a corresponding permutation in the output, and \textcolor{textred}{no new number, no signal about ``what the original order was,'' appears in the output.} This means that from the standpoint of pure \lr{Self-Attention} mathematics, the sentences ``the dog bit the cat'' and ``the cat bit the dog'' (which have completely different meanings, since the subject and object have been swapped) would, if \lr{Attention} were the only processing tool, produce exactly identical representations (only in a different order), and the model would have no way of telling which word came first.
\end{tcolorbox}

\begin{tcolorbox}[brutal={yellow!40}{yellow}{The Obvious Solution That Does Not Work}{lightbulb}]
The simplest idea that comes to mind: why not simply add the raw position number (1, 2, 3, \dots) to the embedding vector? The problem is that the scale of these raw numbers grows with the sequence length (for a sequence of 10000 tokens, the number 10000, against an embedding vector whose values are typically between $-1$ and $1$, would be enormously large and destructive), and in addition the network sees no meaningful structural pattern in a raw number such as ``742'' from which it could extract the ``relative distance'' between two positions. We must find a smarter solution, exactly what we see in the rest of this section.
\end{tcolorbox}

\subsection{Sinusoidal Positional Encoding}

The authors of ``\lr{Attention Is All You Need}'' used, instead of learning or using raw numbers, a combination of sine and cosine functions with different frequencies. For position $pos$ and dimension $i$ (out of $d_{model}$ dimensions in total):

\[
PE_{(pos,2i)} = \sin\left(\frac{pos}{10000^{2i/d_{model}}}\right)
\]
\[
PE_{(pos,2i+1)} = \cos\left(\frac{pos}{10000^{2i/d_{model}}}\right)
\]

then this vector $PE_{pos}\in\mathbb{R}^{d_{model}}$ (which for every position has a fixed length equal to the embedding dimension) is directly \textbf{added} to the embedding vector of that token:

\[
\mathbf{x}_i^{\text{final}} = E(w_i) + PE_i
\]

\begin{tcolorbox}[brutal={cyan!25}{cyan}{Why This Seemingly Complicated Formula Is a Smart Choice}{info-circle}]
Let us unpack this formula piece by piece so that its intuition becomes completely clear:
\end{tcolorbox}

\textbf{The first piece: why different frequencies for different dimensions?} The expression $10000^{2i/d_{model}}$ causes the oscillation frequency of the sine/cosine to become \textbf{slower} as the dimension index $i$ becomes larger (because the denominator of the fraction inside the sine becomes larger). This means the early dimensions of the position vector, like the second hand of a clock, oscillate quickly (high frequency, for detecting very fine, local position differences such as ``is this token one step ahead?''), whereas the final dimensions, like the hour hand, move very slowly (low frequency, for detecting much farther, more global positions in the sequence).

\begin{tcolorbox}[brutal={yellow!40}{yellow}{The Multi-Handed Clock Analogy}{lightbulb}]
Imagine that instead of an ordinary clock with 3 hands (second, minute, hour), you had a clock with \textcolor{textblue}{hundreds of hands}, each turning at a different speed, from very fast to very slow. By looking at the exact position of all these hands at one moment, you could uniquely specify any moment in time, whether it is one second from now or a century. Sinusoidal positional encoding implements exactly this idea with different sine/cosine frequencies: each position receives a ``unique signature'' of values across a wide spectrum of frequencies.
\end{tcolorbox}

\textbf{The second piece: why both sine and cosine (not just one)?} This choice is exactly what we prove next, and it constitutes the most important mathematical property of this encoding: the ability to express \textbf{relative position} as a simple linear transformation.

\subsection{Mathematical Proof of the Most Important Property}

\begin{tcolorbox}[brutal={lime!30}{lime}{The Claim We Must Prove}{check}]
The authors of the original paper claimed that for every fixed offset $k$, the vector $PE_{pos+k}$ can be written as a \textbf{linear function} of $PE_{pos}$; that is, there exists a fixed matrix $\mathbf{M}_k$ (depending only on $k$, not on $pos$) such that $PE_{pos+k}=\mathbf{M}_k \cdot PE_{pos}$. This property is very powerful, because it means the model can, with a simple linear operation (which neural networks learn very well), extract the ``relative distance'' relation between two positions.
\end{tcolorbox}

\textbf{The complete proof:} for a fixed pair of dimensions $(2i, 2i+1)$, defining $\omega_i = 1/10000^{2i/d_{model}}$ (the angular frequency of this pair of dimensions), we have:

\[
PE_{(pos,2i)} = \sin(\omega_i \cdot pos), \qquad PE_{(pos,2i+1)} = \cos(\omega_i \cdot pos)
\]

We want to write $PE_{(pos+k,2i)}$ and $PE_{(pos+k,2i+1)}$ in terms of $PE_{(pos,2i)}$ and $PE_{(pos,2i+1)}$. Using the angle-addition formulas of trigonometry:

\[
\sin(\omega_i(pos+k)) = \sin(\omega_i\cdot pos)\cos(\omega_i k) + \cos(\omega_i\cdot pos)\sin(\omega_i k)
\]
\[
\cos(\omega_i(pos+k)) = \cos(\omega_i\cdot pos)\cos(\omega_i k) - \sin(\omega_i\cdot pos)\sin(\omega_i k)
\]

Substituting $PE_{(pos,2i)}=\sin(\omega_i\cdot pos)$ and $PE_{(pos,2i+1)}=\cos(\omega_i\cdot pos)$:

\[
PE_{(pos+k,2i)} = \cos(\omega_i k)\cdot PE_{(pos,2i)} + \sin(\omega_i k)\cdot PE_{(pos,2i+1)}
\]
\[
PE_{(pos+k,2i+1)} = -\sin(\omega_i k)\cdot PE_{(pos,2i)} + \cos(\omega_i k)\cdot PE_{(pos,2i+1)}
\]

which in matrix form, for each pair of dimensions $(2i,2i+1)$, is exactly a \textbf{rotation matrix (\lr{Rotation Matrix})}:

\[
\begin{bmatrix}PE_{(pos+k,2i)}\\PE_{(pos+k,2i+1)}\end{bmatrix} = \underbrace{\begin{bmatrix}\cos(\omega_i k) & \sin(\omega_i k)\\-\sin(\omega_i k) & \cos(\omega_i k)\end{bmatrix}}_{\mathbf{M}_k^{(i)}} \begin{bmatrix}PE_{(pos,2i)}\\PE_{(pos,2i+1)}\end{bmatrix}
\]

\begin{tcolorbox}[brutal={lime!30}{lime}{The Proof Is Complete, and the Result Is Astonishing}{check}]
The matrix $\mathbf{M}_k^{(i)}$ depends only on $k$ (the relative distance), \textcolor{textgreen}{not on $pos$ (the absolute position)!} This means that the relation between any two positions exactly $k$ units apart is always related by the same fixed linear transformation, regardless of where in the sequence those two positions lie (beginning, middle, or end). Geometrically, this matrix is exactly a \textcolor{textgreen}{rotation matrix by the angle $\omega_i k$}; that is, moving from position $pos$ to $pos+k$ is equivalent to rotating the vector $(PE_{(pos,2i)}, PE_{(pos,2i+1)})$ by a fixed angle. This property is the foundation of the more advanced method called \lr{RoPE}, which we see later in this section.
\end{tcolorbox}

\subsection{A Numerical Example for Better Intuition}

Suppose $d_{model}=4$ (that is, two pairs of dimensions, with $i=0$ and $i=1$) and we want to compute $PE$ for positions $pos=0,1,2$. With $\omega_0=1/10000^{0/4}=1$ and $\omega_1=1/10000^{2/4}=1/100=0.01$:

\[
PE_0 = [\sin(0),\cos(0),\sin(0),\cos(0)] = [0,1,0,1]
\]
\[
PE_1 = [\sin(1),\cos(1),\sin(0.01),\cos(0.01)] \approx [0.841,0.540,0.010,0.99995]
\]
\[
PE_2 = [\sin(2),\cos(2),\sin(0.02),\cos(0.02)] \approx [0.909,-0.416,0.020,0.99980]
\]

\begin{tcolorbox}[brutal={cyan!25}{cyan}{What Observing These Numbers Tells Us}{info-circle}]
Note that in the first two dimensions (high frequency, $\omega_0=1$), the values change rapidly between $pos=0$, $1$, $2$; these dimensions are sensitive to positions near each other. But in the last two dimensions (low frequency, $\omega_1=0.01$), the values change slowly (from 1 to 0.99995 to 0.9998); these dimensions are useful only for detecting very large position differences (hundreds or thousands of tokens away). The combination of this wide spectrum of frequencies builds a unique ``fingerprint'' for every position.
\end{tcolorbox}

\begin{tcolorbox}[brutal={yellow!40}{yellow}{Another Practical Advantage: Generalization to Unseen Lengths}{lightbulb}]
Because the sinusoidal formula is a closed-form (\lr{Closed-form}) mathematical function, not a precomputed, fixed table, it can in theory be computed for any arbitrary position, even positions longer than anything the model saw during training. This property (called the \textcolor{textpurple}{ability to generalize to length}) was one of the main reasons the authors of the original paper chose this method, although in practice real models still often face difficulty going beyond the length seen in training, exactly the ``length generalization'' problem that we mentioned in Part One in connection with the \lr{Attention Sink} phenomenon.
\end{tcolorbox}

\subsection{Learned Positional Embeddings}

\begin{tcolorbox}[brutal={cyan!25}{cyan}{The Simpler Solution That Many Models Chose}{info-circle}]
Instead of computing $PE$ with a fixed mathematical formula, why not let the model itself learn the best position vector from the data? This idea is exactly what models such as \lr{BERT} and early \lr{GPT} used.
\end{tcolorbox}

With this method, a new matrix, completely independent of the word-embedding matrix, is defined:

\[
\mathbf{E}_{pos} \in \mathbb{R}^{L_{\max}\times d_{model}}
\]

where $L_{\max}$ is the maximum sequence length the model supports. Exactly like the word-embedding matrix (previous chapter), each row of this matrix, for a specific position, is a learnable vector trained with \lr{Backpropagation}.

\begin{tcolorbox}[brutal={orange!30}{orange}{Comparing the Pros and Cons of the Two Methods}{exclamation-triangle}]
{\small\setlength{\tabcolsep}{4pt}\arrayrulecolor{ink}\setlength{\arrayrulewidth}{1pt}\rowcolors{2}{cream}{white}
\begin{longtable}{|p{\dimexpr 0.2800\linewidth-2\tabcolsep-\arrayrulewidth\relax}|p{\dimexpr 0.3354\linewidth-2\tabcolsep-\arrayrulewidth\relax}|p{\dimexpr 0.3354\linewidth-2\tabcolsep-\arrayrulewidth\relax}|}
\hline
\rowcolor{ink}\textcolor{paper}{\textbf{Feature}} & \textcolor{paper}{\textbf{Sinusoidal (fixed)}} & \textcolor{paper}{\textbf{Learned}} \\ \hline
\endfirsthead
\hline
\rowcolor{ink}\textcolor{paper}{\textbf{Feature}} & \textcolor{paper}{\textbf{Sinusoidal (fixed)}} & \textcolor{paper}{\textbf{Learned}} \\ \hline
\endhead
Requires extra parameters & No & Yes ($L_{\max}\times d_{model}$ parameters) \\ \hline
Ability to generalize to unseen lengths & In theory yes & No; there is no position vector at all for positions beyond $L_{\max}$ \\ \hline
Flexibility for learning optimal patterns & Limited (fixed mathematical form) & Greater (the model learns the best representation itself) \\ \hline
Empirical performance in practice & Adequate, especially in the original paper & In many cases (such as \lr{BERT}) performed slightly better \\ \hline
\end{longtable}
}
\end{tcolorbox}

\needspace{9\baselineskip}
\section{Relative Positional Encoding}

\begin{tcolorbox}[brutal={cyan!25}{cyan}{An Important Paradigm Shift}{info-circle}]
Both methods above share one feature: both encode the \textcolor{textgreen}{absolute position} (\lr{Absolute Position}) of each token, ``this token is token number 47 of the sequence.'' But for natural language, what usually matters is the \textcolor{textgreen}{relative distance} between two words, not their absolute position; the grammatical relation between an adjective and a noun that comes three words after it is usually independent of whether these two words are at the start of a sentence or in the middle of a long paragraph. This insight led to the development of a family of methods called \textcolor{textgreen}{relative positional encoding}.
\end{tcolorbox}

\subsection{The Method of \lr{Shaw} et al. (2018): Injecting Relative Distance Directly into \lr{Attention}}

\begin{tcolorbox}[brutal={yellow!40}{yellow}{The Main Idea}{lightbulb}]
Instead of adding position information to the input embedding vector (as we saw in the two previous methods), this method injects the relative distance $(i-j)$ directly \textcolor{textblue}{inside the \lr{Attention} formula itself}.
\end{tcolorbox}

The modified \lr{Attention} score formula:

\[
S_{ij} = \frac{\mathbf{q}_i(\mathbf{k}_j+\mathbf{a}_{ij}^K)^T}{\sqrt{d_k}}
\]

where $\mathbf{a}_{ij}^K$ is a learnable vector that depends only on the relative distance $\text{clip}(i-j, -k, k)$ (with a cap $k$ to limit the number of required parameters; very distant offsets are all mapped to one shared vector). Similarly, the \lr{Value} vector can receive a similar relative term.

\begin{tcolorbox}[brutal={cyan!25}{cyan}{An Important Conceptual Difference from the Earlier Methods}{info-circle}]
In this method, the tokens themselves carry no ``position label'' on their embedding vector; rather, it is the \textcolor{textpurple}{relation} between each pair of tokens that is modulated. This means that if we shift a sentence but the relative distance between related words is preserved, the \lr{Attention} behavior (to a large extent) remains unchanged, a property that absolute position lacks.
\end{tcolorbox}

\subsection{\lr{T5} Positional Bias: A Simplified Version}

\begin{tcolorbox}[brutal={cyan!25}{cyan}{A Clever Simplification}{info-circle}]
The \lr{T5} model (which we meet in the next section of this chapter) chose a simpler method: instead of full relative vectors, it learns only a \textcolor{textblue}{scalar bias (\lr{Bias})} for each relative-distance bucket (\lr{Bucket}) and adds it directly to the raw \lr{Attention} score:
\[
S_{ij} = \frac{\mathbf{q}_i\mathbf{k}_j^T}{\sqrt{d_k}} + b_{\text{bucket}(i-j)}
\]
where $\text{bucket}(\cdot)$ groups the relative distances into logarithmic classes (near distances with greater resolution, far distances with less, exactly like the logarithmic philosophy we saw in the previous chapter with \lr{IDF}: fine distinction for nearby cases, coarse distinction for distant ones). This method is much lighter than the \lr{Shaw} method (just a few hundred scalar parameters, not full vectors of dimension $d_k$) but in practice has shown good competitive performance.
\end{tcolorbox}

\subsection{\lr{RoPE} (\lr{Rotary Positional Embedding}): The Advanced Method of Today}

\begin{tcolorbox}[brutal={lime!30}{lime}{A Clever Combination of the Best of Both Worlds}{check}]
\lr{RoPE} (introduced by Su et al. in 2021 and used today in many advanced large language models such as \lr{LLaMA}) is inspired exactly by the \textcolor{textgreen}{rotation-matrix proof} that we proved above for sinusoidal encoding, but applies it in a smarter way: instead of \textcolor{textgreen}{adding} a position vector to the word embedding (as we saw in the sinusoidal method), it directly \textcolor{textgreen}{rotates (\lr{Rotate})} the \lr{Query} and \lr{Key} vectors.
\end{tcolorbox}

\textbf{Formulation:} for each pair of dimensions $(2i,2i+1)$ of the \lr{Query} vector at position $m$, \lr{RoPE} applies this transformation:

\[
\begin{bmatrix}q_m^{(2i)'}\\q_m^{(2i+1)'}\end{bmatrix} = \begin{bmatrix}\cos(m\theta_i) & -\sin(m\theta_i)\\\sin(m\theta_i) & \cos(m\theta_i)\end{bmatrix}\begin{bmatrix}q_m^{(2i)}\\q_m^{(2i+1)}\end{bmatrix}
\]

where $\theta_i$ plays the same role as $\omega_i$ in the sinusoidal method (different frequencies for different dimensions). Exactly the same rotation is applied to the \lr{Key} vector at position $n$.

\begin{tcolorbox}[brutal={red!20}{red}{Proof of the Magical Property of \lr{RoPE}: Why This Method Is Revolutionary}{exclamation-circle}]
The main claim of \lr{RoPE} is this: when we take the inner product of the rotated \lr{Query} vector at position $m$ with the rotated \lr{Key} vector at position $n$, the result \textcolor{textred}{depends only on the relative distance $m-n$, not on $m$ and $n$ separately}! Let us prove this for one pair of dimensions. If we write the two-dimensional vectors $\mathbf{q}$ and $\mathbf{k}$ as complex numbers ($q=q^{(0)}+iq^{(1)}$), rotation is equivalent to multiplication by $e^{im\theta}$:
\[
q_m' = q\cdot e^{im\theta}, \qquad k_n' = k\cdot e^{in\theta}
\]
The inner product of two two-dimensional vectors is equivalent to the real part of the product of one with the complex conjugate of the other:
\[
\text{Re}(q_m' \cdot \overline{k_n'}) = \text{Re}\left(q\cdot e^{im\theta}\cdot\bar{k}\cdot e^{-in\theta}\right) = \text{Re}\left(q\bar{k}\cdot e^{i(m-n)\theta}\right)
\]
which depends on the positions only through the term $e^{i(m-n)\theta}$, that is, only through the difference $(m-n)$! This is exactly what we claimed: \textcolor{textred}{the \lr{Attention} score between two tokens depends only on their relative distance, not on their absolute position}, but this time without needing to add any extra vector to the input and without needing to learn any extra parameters (it is entirely a fixed mathematical function, like the sinusoidal method, but with the inherent relativity advantage of relative methods).
\end{tcolorbox}

\begin{tcolorbox}[brutal={cyan!25}{cyan}{Why \lr{RoPE} Is the Most Popular Choice Today}{info-circle}]
\lr{RoPE} provides, \textcolor{textpurple}{simultaneously}, both the advantage of the sinusoidal method (no extra parameters, a theoretical ability to generalize to unseen lengths) and the advantage of relative methods (natural focus on relative distance, which matters more for language), without needing any change to the main \lr{Attention} formula (only \lr{Q} and \lr{K} are rotated before the inner product). For this reason, most advanced open-source large language models today (including the \lr{LLaMA} family) use \lr{RoPE} instead of classical sinusoidal positional encoding.
\end{tcolorbox}

\needspace{9\baselineskip}
\section{The Core \lr{Encoder-Decoder} Architecture of the \lr{Transformer}}

\begin{tcolorbox}[brutal={cyan!25}{cyan}{Now It Is Time to Put Everything Together}{info-circle}]
So far, we have built \lr{Self-Attention}, \lr{Multi-Head Attention}, and positional encoding separately. Now we want to see how these pieces, together with several other pieces (which we met in the first chapter of this series: \lr{Layer Normalization}, residual connections, and feedforward networks), build the complete \lr{Transformer} architecture.
\end{tcolorbox}

\subsection{The Basic \lr{Encoder} Block}

Each \lr{Encoder} layer consists of two main sublayers, each accompanied by a \textbf{residual connection (\lr{Residual Connection})} and a \textbf{\lr{Layer Normalization}} (both concepts from the first chapter):

\[
\mathbf{X}' = \text{LayerNorm}\big(\mathbf{X} + \text{MultiHeadAttention}(\mathbf{X},\mathbf{X},\mathbf{X})\big)
\]
\[
\mathbf{X}'' = \text{LayerNorm}\big(\mathbf{X}' + \text{FFN}(\mathbf{X}')\big)
\]

\begin{tcolorbox}[brutal={cyan!25}{cyan}{An Important Note: Why \lr{Q=K=V=X} in the \lr{Encoder}?}{info-circle}]
Note that in the call $\text{MultiHeadAttention}(\mathbf{X},\mathbf{X},\mathbf{X})$, all three of \lr{Query}, \lr{Key}, and \lr{Value} are built from the \textcolor{textblue}{same} input $\mathbf{X}$ (each, of course, with its own separate weight matrix, according to the Part One formula); this is exactly what gives this layer the name ``self-attention,'' or \lr{Self-Attention}; later in this section we meet \textcolor{textblue}{\lr{Cross-Attention}}, in which \lr{Q} comes from one source and \lr{K,V} from another.
\end{tcolorbox}

\subsection{The Position-wise Feed-Forward Network}

After each \lr{Attention} layer, a simple feedforward network (exactly the two-layer \lr{MLP} we built completely in the first chapter) is applied to \textbf{each position independently}:

\[
\text{FFN}(\mathbf{x}) = \max(0, \mathbf{x}\mathbf{W}_1+\mathbf{b}_1)\mathbf{W}_2+\mathbf{b}_2
\]

(In the original paper \lr{ReLU} was used; more modern models mainly use \lr{GELU} or \lr{SwiGLU}, exactly the activation functions whose derivatives we met with full proof in the first chapter.)

\begin{tcolorbox}[brutal={yellow!40}{yellow}{A Clever Division of Labor Between \lr{Attention} and \lr{FFN}}{lightbulb}]
A useful intuition for understanding the \lr{Transformer} architecture: \textcolor{textorange}{the \lr{Attention} layer is responsible for ``communication between tokens''} (each token gathers relevant information from other tokens), while \textcolor{textorange}{the \lr{FFN} layer is responsible for ``independent processing of each token''} (it processes the gathered information more deeply for that same token, without looking at the others). This alternation between ``exchanging information among tokens'' and ``deep processing within each token'' is repeated over $N$ layers (which in real models is typically between 6 and several hundred).
\end{tcolorbox}

\textbf{The larger intermediate dimension of the \lr{FFN} layer, an important design note:} the intermediate dimension of $\mathbf{W}_1$ is usually chosen to be 4 times $d_{model}$ (for example, for $d_{model}=512$, the \lr{FFN} intermediate dimension is 2048). This temporary expansion gives the network more room for more complex nonlinear computations before it is compressed again to the original dimension $d_{model}$, a pattern similar to the ``inverted bottleneck'' seen in many deep learning architectures.

\begin{tcolorbox}[brutal={orange!30}{orange}{An Interesting Statistic: Where Are Most of the \lr{Transformer}'s Parameters?}{exclamation-triangle}]
By counting the parameters (using the formula we learned in the first chapter, $n_{in}\times n_{out}+n_{out}$ for each layer), it turns out that in most large language models, about \textcolor{textorange}{two thirds of all the parameters of each \lr{Transformer} block} sit in the \lr{FFN} layers, not in the \lr{Attention} layers! This means that although \lr{Attention} is, conceptually and narratively, ``the main hero of the story'' of the \lr{Transformer}, in terms of raw parameter volume it is the \lr{FFN} that holds the larger share of the model's capacity.
\end{tcolorbox}

\subsection{The \lr{Decoder} Block: More Complexity with Three Sublayers}

The \lr{Decoder} consists of three sublayers (not two), one additional sublayer for communicating with the output of the \lr{Encoder}:

\[
\mathbf{Y}' = \text{LayerNorm}\big(\mathbf{Y} + \text{MaskedMultiHeadAttention}(\mathbf{Y},\mathbf{Y},\mathbf{Y})\big)
\]
\[
\mathbf{Y}'' = \text{LayerNorm}\big(\mathbf{Y}' + \text{MultiHeadAttention}(\mathbf{Y}',\mathbf{X}_{\text{enc}},\mathbf{X}_{\text{enc}})\big)
\]
\[
\mathbf{Y}''' = \text{LayerNorm}\big(\mathbf{Y}'' + \text{FFN}(\mathbf{Y}'')\big)
\]

\subsection{\lr{Masked Self-Attention}: Why the \lr{Decoder} Needs a Mask}

\begin{tcolorbox}[brutal={red!20}{red}{A Serious Problem That Must Be Solved: Temporal Cheating}{exclamation-circle}]
In the \lr{Decoder}, the model's task is to generate the next token, one at a time and in order, exactly the language-model concept that we defined in the previous chapter with the formula $P(w_t|w_1,\dots,w_{t-1})$. But if we let the \lr{Self-Attention} in the \lr{Decoder} look at \textcolor{textred}{all} the tokens of the sequence without any restriction (including future tokens that have not yet been generated), the model can effectively ``cheat''; that is, to predict the fifth word it can directly look at the fifth word itself (which it is supposed to predict)! This is exactly like letting a student look at the answer sheet during the exam: he does not ``learn'' anything, he just copies.
\end{tcolorbox}

\textbf{The mathematical solution: the causal mask (\lr{Causal Mask})}. Before applying \lr{Softmax}, we replace all scores that point to ``future'' positions with negative infinity:

\[
S_{ij}^{\text{masked}} = \begin{cases}S_{ij} & j\leq i \\ -\infty & j>i\end{cases}
\]

\begin{tcolorbox}[brutal={yellow!40}{yellow}{Why Negative Infinity, and Not, Say, Zero?}{lightbulb}]
Recall the \lr{Softmax} formula: $A_{ij}=\exp(S_{ij})/\sum_k\exp(S_{ik})$. If $S_{ij}=-\infty$, then $\exp(-\infty)=0$; that is, after the \lr{Softmax}, the \lr{Attention} weight for that position becomes exactly \textcolor{textblue}{zero}, without affecting the denominator (the normalizing sum) except by removing that term completely. If we had used zero instead of negative infinity, we would have had $\exp(0)=1$, which would still contribute a nonzero amount to the denominator, and future tokens would still (though slightly) influence the final result, exactly the cheating we wanted to prevent.
\end{tcolorbox}

\textbf{Matrix representation of the mask for a 4-token sequence} (which takes the form of a lower-triangular matrix):

\[
\mathbf{M} = \begin{bmatrix}0&-\infty&-\infty&-\infty\\0&0&-\infty&-\infty\\0&0&0&-\infty\\0&0&0&0\end{bmatrix}
\]

which is added directly to $\mathbf{S}$ before applying \lr{Softmax}: $\mathbf{S}^{\text{masked}}=\mathbf{S}+\mathbf{M}$.

\subsection{\lr{Cross-Attention}: A Bridge Between the \lr{Encoder} and the \lr{Decoder}}

\begin{tcolorbox}[brutal={cyan!25}{cyan}{The Key Difference from \lr{Self-Attention}}{info-circle}]
In the second sublayer of the \lr{Decoder}, \lr{Q}, \lr{K}, and \lr{V} no longer come from one shared source; this is exactly the concept Bahdanau proposed in 2014 (Part One of this chapter), but this time implemented with the modern \lr{Scaled Dot-Product} formula:
\[
\text{CrossAttention} = \text{softmax}\left(\frac{\mathbf{Q}_{\text{dec}}\mathbf{K}_{\text{enc}}^T}{\sqrt{d_k}}\right)\mathbf{V}_{\text{enc}}
\]
That is, \textcolor{textblue}{the \lr{Query} comes from the \lr{Decoder}} (``I am generating this word; what information from the input sentence do I need?'') and \textcolor{textblue}{the \lr{Key} and \lr{Value} come from the final output of the \lr{Encoder}} (the complete, enriched representation of the input sentence after passing through all the \lr{Encoder} layers). This is exactly the mechanism that lets a translation model ``look'' at the relevant words of the input sentence while generating each translated word, exactly the solution to the information-bottleneck problem that we met at the beginning of Part One of this chapter.
\end{tcolorbox}

\needspace{9\baselineskip}
\section{\lr{Decoder-Only} versus \lr{Encoder-Decoder}: The Family of Large Language Models}

\begin{tcolorbox}[brutal={cyan!25}{cyan}{Why Doesn't Any Model Use Both Parts in Full?}{info-circle}]
The complete \lr{Transformer} architecture that we built in the previous section (\lr{Encoder} + \lr{Decoder} with \lr{Cross-Attention}) was designed exactly for the task of machine translation, where two different sequences (the source language and the target language) are involved. But many \lr{NLP} tasks do not have this dual structure. Researchers soon realized that one could take \textcolor{textpink}{only the \lr{Encoder} part} or \textcolor{textpink}{only the \lr{Decoder} part} and optimize it for a specific purpose, and this very choice led to the three main families of today's large language models.
\end{tcolorbox}

\subsection{\lr{BERT}: \lr{Encoder}-Only, Deep Bidirectional Understanding}

\begin{tcolorbox}[brutal={yellow!40}{yellow}{The Design Philosophy of \lr{BERT}}{lightbulb}]
\lr{BERT} (\lr{Bidirectional Encoder Representations from Transformers}, 2018, Google) consists only of a stack of \textcolor{textblue}{\lr{Encoder}} blocks, with no \lr{Decoder} or \lr{Cross-Attention}. Because the \lr{Encoder} (unlike the \lr{Decoder}) does not use a causal mask, every token can look at all the other tokens (both before and after it); that is why it is called ``bidirectional'' (\lr{Bidirectional}).
\end{tcolorbox}

\textbf{Pretraining objective: masked language modeling (\lr{Masked Language Modeling}, or \lr{MLM})}. Instead of predicting the next word (which would be meaningless for a fully bidirectional model, since seeing the future is trivially possible), \lr{BERT} is trained by randomly masking 15\% of the input tokens (replacing them with the special token \lr{[MASK]} that we saw in the previous chapter) and training the model to predict the masked tokens from their bidirectional context:

\[
\mathcal{L}_{\text{MLM}} = -\sum_{i\in\text{masked}} \log P(w_i \mid w_1,\dots,w_{i-1},[\text{MASK}],w_{i+1},\dots,w_n)
\]

\begin{tcolorbox}[brutal={orange!30}{orange}{An Important Note: Why \lr{BERT} Is Not Suited to Text Generation}{exclamation-triangle}]
Because \lr{BERT} is inherently trained on ``filling in the blank with access to the whole sentence'' (not on ``sequentially predicting the next word''), this architecture is very powerful for tasks such as \textcolor{textorange}{text understanding} (classification, extractive question answering, named-entity recognition), but is naturally not suited to \textcolor{textorange}{free, fluent text generation} (which requires sequential, one-directional, word-by-word generation).
\end{tcolorbox}

\subsection{\lr{GPT}: \lr{Decoder}-Only, Autoregressive Text Generation}

\begin{tcolorbox}[brutal={yellow!40}{yellow}{The Design Philosophy of \lr{GPT}}{lightbulb}]
\lr{GPT} (\lr{Generative Pre-trained Transformer}, 2018 onward, \lr{OpenAI}) takes exactly the opposite path: it uses only a stack of \textcolor{textblue}{\lr{Decoder}} blocks, but without the \lr{Cross-Attention} part (since there is no separate \lr{Encoder} to look at). Only \lr{Masked Self-Attention} and the \lr{FFN} remain.
\end{tcolorbox}

\textbf{Pretraining objective: causal language modeling (\lr{Causal Language Modeling})}, exactly the classical language-model formula we introduced in the previous chapter:

\[
\mathcal{L}_{\text{CLM}} = -\sum_{t=1}^{T} \log P(w_t \mid w_1,\dots,w_{t-1})
\]

With the same causal mask as in the previous section, it is guaranteed that each prediction has access only to the past.

\begin{tcolorbox}[brutal={lime!30}{lime}{Why This Architecture Has Become Dominant for Today's Large Language Models}{check}]
Almost all of today's well-known large language models (the \lr{GPT} family, \lr{LLaMA}, and many others) use the \textcolor{textgreen}{\lr{Decoder-Only}} architecture. One important practical reason: this architecture is very scalable for \textcolor{textgreen}{direct unsupervised learning on the huge volume of raw internet text} (without needing manually labeled input-output pairs, merely by predicting the ``next word'' on any text that can be found), and this very simplicity of the training objective has made training at unprecedented data scales (trillions of tokens) possible.
\end{tcolorbox}

\subsection{\lr{T5} and \lr{BART}: The Full \lr{Encoder-Decoder}, the Best of Both Worlds for Transformation-Oriented Tasks}

\begin{tcolorbox}[brutal={cyan!25}{cyan}{Why Some Models Kept Both Parts}{info-circle}]
For tasks that are inherently ``transforming one sequence into another'' (translation, summarization, question answering with free-text generation), the full \lr{Encoder-Decoder} architecture remains sensible and powerful, exactly the original architecture of the 2017 paper that we built fully in the previous section.
\end{tcolorbox}

\textbf{\lr{T5} (\lr{Text-to-Text Transfer Transformer}, 2019, Google):} the central idea of \lr{T5} was that \textbf{every} \lr{NLP} task, whether classification, translation, or summarization, can be formulated as the same ``text-to-text'' problem. For example, for sentiment classification, instead of outputting a numerical label, the model directly generates text such as \lr{"positive"} or \lr{"negative"}; for translation, the input is marked with a specific prefix: \lr{"translate English to German: ..."}. The pretraining objective of \lr{T5} is \textbf{span corruption (\lr{Span Corruption})}: random spans of text are replaced with a special mask token, and the model must reproduce exactly those removed spans (not the entire sentence), a clever combination of the \lr{MLM} idea (\lr{BERT}) with the full generative \lr{Encoder-Decoder} architecture.

\textbf{\lr{BART} (\lr{Bidirectional and Auto-Regressive Transformers}, 2019, Facebook/\lr{Meta}):} it has a similar philosophy but with greater variety in the kind of ``corruption'' applied to the input text during pretraining: not only masking, but also deleting entire sentences, shuffling the order of sentences, rotating the sequence, and even removing whole portions of text; the model's goal is to reconstruct the complete, uncorrupted original text from these ``corrupted'' inputs. \lr{BART} can be regarded as a \textbf{denoising autoencoder (\lr{Denoising Autoencoder})} for text.

\subsection{A Comprehensive Comparison Table of the Model Families}

{\small\setlength{\tabcolsep}{4pt}\arrayrulecolor{ink}\setlength{\arrayrulewidth}{1pt}\rowcolors{2}{cream}{white}
\begin{longtable}{|p{\dimexpr 0.2227\linewidth-2\tabcolsep-\arrayrulewidth\relax}|p{\dimexpr 0.2227\linewidth-2\tabcolsep-\arrayrulewidth\relax}|p{\dimexpr 0.2227\linewidth-2\tabcolsep-\arrayrulewidth\relax}|p{\dimexpr 0.2574\linewidth-2\tabcolsep-\arrayrulewidth\relax}|}
\hline
\rowcolor{ink}\textcolor{paper}{\textbf{Feature}} & \textcolor{paper}{\textbf{\lr{BERT}}} & \textcolor{paper}{\textbf{\lr{GPT}}} & \textcolor{paper}{\textbf{\lr{T5} / \lr{BART}}} \\ \hline
\endfirsthead
\hline
\rowcolor{ink}\textcolor{paper}{\textbf{Feature}} & \textcolor{paper}{\textbf{\lr{BERT}}} & \textcolor{paper}{\textbf{\lr{GPT}}} & \textcolor{paper}{\textbf{\lr{T5} / \lr{BART}}} \\ \hline
\endhead
Architecture part used & \lr{Encoder} only & \lr{Decoder} only & Full \lr{Encoder} + \lr{Decoder} \\ \hline
Direction of context access & Bidirectional (full) & Unidirectional (past only) & Bidirectional \lr{Encoder}, unidirectional \lr{Decoder} \\ \hline
Pretraining objective & \lr{Masked LM} & \lr{Causal LM} & \lr{Span Corruption} / \lr{Denoising} \\ \hline
Main application & Text understanding & Free text generation & Sequence-to-sequence transformation \\ \hline
Example of a suitable task & Sentiment analysis, extractive answering & Writing articles, chatbots & Translation, summarization \\ \hline
\end{longtable}
}

\begin{tcolorbox}[brutal={cyan!25}{cyan}{An Interesting Evolutionary Note}{info-circle}]
Over time, the industry has increasingly leaned toward \textcolor{textpurple}{\lr{Decoder-Only}} architectures, even for tasks that were traditionally the domain of \lr{BERT} or \lr{T5}. The reason is that a large, well-trained \lr{Decoder-Only} model (such as \lr{GPT-4} or similar models), with techniques such as ``instructing in text form'' (\lr{Prompting}), can effectively perform any task, including text-understanding tasks that were once \lr{BERT}'s exclusive domain, with no specialized architecture or training, merely by formulating the question appropriately. This is one of the main reasons why industry attention is so heavily concentrated on \lr{Decoder-Only} large language models.
\end{tcolorbox}

\needspace{9\baselineskip}
\section{Visualizing \lr{Attention} for Model Interpretability}

\begin{tcolorbox}[brutal={cyan!25}{cyan}{A Natural Temptation, and Why We Must Be Cautious}{info-circle}]
Since the \lr{Attention} weights ($\mathbf{A}=\text{softmax}(\mathbf{Q}\mathbf{K}^T/\sqrt{d_k})$) produce a number between 0 and 1 for each pair of tokens, the natural temptation is to interpret these numbers directly as ``the amount of importance the model gives to each word'' and to display them with a heatmap (\lr{Heatmap}). This technique, called \textcolor{textred}{\lr{Attention} visualization}, is very popular, but as we see in this section, its interpretation is far more subtle than a superficial glance suggests.
\end{tcolorbox}

\subsection{The Basic Method: A Heatmap of Raw \lr{Attention} Weights}

The simplest visualization method is to directly plot the matrix $\mathbf{A}\in\mathbb{R}^{n\times n}$ for a particular head and a particular layer, with the horizontal and vertical axes being the tokens of the sequence and the color of each cell $(i,j)$ proportional to the value $A_{ij}$. Tools such as \lr{BertViz} (developed by Jesse Vig) display this visualization interactively for all heads and layers.

\begin{tcolorbox}[brutal={yellow!40}{yellow}{Interesting Patterns This Visualization Reveals}{lightbulb}]
Empirical observations on trained models have shown interesting and interpretable patterns in different heads: some heads learn to attend mostly to the \textcolor{textblue}{immediately previous or next token} (a pattern resembling a local \lr{N-gram}); others focus on \textcolor{textblue}{syntactic dependencies} such as the connection of a verb to its subject; and some, as we saw in Part One, are mainly concentrated on the \textcolor{textblue}{\lr{Attention Sink}} (the first token). This diversity is exactly the advantage of \lr{Multi-Head Attention} that we met in Part One of this chapter.
\end{tcolorbox}

\subsection{A More Advanced Method: \lr{Attention Rollout}}

\begin{tcolorbox}[brutal={orange!30}{orange}{The Problem of Looking at Only One Layer}{exclamation-triangle}]
A fundamental problem with the simple heatmap is that it shows only \textcolor{textorange}{one layer} of \lr{Attention}. But in a model with $N$ layers, the real influence of an input token on the final output passes through \textcolor{textorange}{all} of these layers and is mixed at each layer; looking at only one layer can give a very incomplete or even misleading picture.
\end{tcolorbox}

\textbf{The \lr{Attention Rollout} formula (Abnar and Zuidema, 2020):} to account for the cumulative effect of all layers, we must first also include the effect of the residual connections (which we saw in the first chapter), since the output of each layer is a combination of the \lr{Attention} output \textbf{and} the raw input (through the shortcut path):

\[
\mathbf{A}^{\text{aug}} = 0.5\mathbf{A} + 0.5\mathbf{I}
\]

(the factor 0.5 serves to roughly balance the share of the \lr{Attention} path and the shortcut path; $\mathbf{I}$ is the identity matrix, representing ``full attention to itself,'' which flows through the residual connection). Then, to combine the effect of all $N$ layers, we multiply these adjusted matrices together in order:

\[
\text{Rollout} = \mathbf{A}^{\text{aug}}_{(N)}\cdot\mathbf{A}^{\text{aug}}_{(N-1)}\cdots\mathbf{A}^{\text{aug}}_{(1)}
\]

\begin{tcolorbox}[brutal={cyan!25}{cyan}{The Intuition Behind This Successive Matrix Product}{info-circle}]
This successive multiplication is analogous to computing the multi-step transition probability in a Markov chain (exactly the framework we used in the appendix to Part One for the analysis of \lr{Rank Collapse}): if $\mathbf{A}^{\text{aug}}_{(1)}$ shows how much ``information'' from token $j$ reaches token $i$ in layer 1, the successive product of these matrices estimates the \textcolor{textpurple}{cumulative and indirect} effect (through multilayer paths) of token $j$ on the final representation of token $i$, something much richer than looking at one single layer.
\end{tcolorbox}

\subsection{A Critical Discussion: ``Is \lr{Attention} Really an Explanation?''}

\begin{tcolorbox}[brutal={red!20}{red}{An Important Scientific Debate You Should Know About}{exclamation-circle}]
In 2019, a paper with the bold title \textcolor{textred}{``\lr{Attention is not Explanation}''} (Jain and Wallace) argued that \lr{Attention} weights are not a reliable measure for explaining a model's decision. They showed that one can find completely \textcolor{textred}{different} \lr{Attention} distributions that leave the final output of the model (almost) unchanged; that is, the model could have produced the same prediction with very different ``explanations'' (from the viewpoint of \lr{Attention}), which raises the question: if the explanation is this unstable, is it truly a ``real explanation'' of the model's behavior, or merely a computational by-product with no causal meaning?
\end{tcolorbox}

\begin{tcolorbox}[brutal={orange!30}{orange}{The Counter-Response: ``\lr{Attention is not not Explanation}''}{exclamation-triangle}]
In the same year, another paper (Wiegreffe and Pinter) with the witty title \textcolor{textorange}{``\lr{Attention is not not Explanation}''} responded that the experimental methods of the first paper (which replaced \lr{Attention} with random values and measured how much the output changed) may themselves be flawed, because a model with millions of parameters can often adapt without difficulty to alternative ``explanatory paths,'' without this meaning that the original explanation was meaningless. This debate has still not been fully resolved and shows that \textcolor{textorange}{interpretability in deep learning is an active and challenging research area, not a solved problem.}
\end{tcolorbox}

\begin{tcolorbox}[brutal={lime!30}{lime}{A Balanced and Practical Conclusion}{check}]
The more balanced view today is this: \lr{Attention} visualization \textcolor{textgreen}{can} provide useful evidence about the patterns the model has learned (for example, the discovery of the \lr{Attention Sink} that we saw in Part One was made precisely from such visualizations) and is very valuable for debugging and exploratory investigation, but it should not be taken alone, and without caution, as a ``causal and definitive explanation'' of the model's decision-making. More complementary methods (such as probing classifiers, or \lr{Probing Classifiers}, which directly measure whether a particular layer encodes particular linguistic information, such as a word's grammatical role) should often be used alongside \lr{Attention} visualization to obtain a more reliable picture of the model's internal behavior.
\end{tcolorbox}

\needspace{6\baselineskip}
\section{Final Summary of Part Two and the Whole \lr{Transformer} Chapter}

{\small\setlength{\tabcolsep}{4pt}\arrayrulecolor{ink}\setlength{\arrayrulewidth}{1pt}\rowcolors{2}{cream}{white}
\begin{longtable}{|p{\dimexpr 0.3345\linewidth-2\tabcolsep-\arrayrulewidth\relax}|p{\dimexpr 0.6111\linewidth-2\tabcolsep-\arrayrulewidth\relax}|}
\hline
\rowcolor{ink}\textcolor{paper}{\textbf{Concept}} & \textcolor{paper}{\textbf{Role}} \\ \hline
\endfirsthead
\hline
\rowcolor{ink}\textcolor{paper}{\textbf{Concept}} & \textcolor{paper}{\textbf{Role}} \\ \hline
\endhead
Sinusoidal positional encoding & Injecting order information, with a mathematical proof of the relative linear property \\ \hline
Learned positional encoding & A simpler alternative but without the ability to generalize to length \\ \hline
Relative positional encoding / \lr{RoPE} & Direct focus on relative distance, with a proof via complex rotation \\ \hline
\lr{Encoder} block & Bidirectional \lr{Self-Attention} + \lr{FFN} + \lr{Add\&Norm} \\ \hline
\lr{Decoder} block & \lr{Masked Self-Attention} + \lr{Cross-Attention} + \lr{FFN} \\ \hline
Causal mask & Preventing the model from seeing the future via $-\infty$ before the \lr{Softmax} \\ \hline
\lr{BERT} / \lr{GPT} / \lr{T5} / \lr{BART} & Three architectural philosophies for three categories of \lr{NLP} tasks \\ \hline
Visualization and \lr{Attention Rollout} & Interpretability tools, with due caution about their limitations \\ \hline
\end{longtable}
}

\begin{tcolorbox}[brutal={lime!30}{lime}{A Look Back at the Road Traveled in These Two Parts}{check}]
With the end of these two parts, you now have a complete picture of the \lr{Transformer} architecture, from its historical roots in the \lr{Seq2Seq} information-bottleneck problem, to the exact \lr{Scaled Dot-Product Attention} formula, to the positional-encoding solutions, to the complete \lr{Encoder-Decoder} architecture, to the family of today's large language models. Combined with the previous two chapters (the foundations of neural networks, and embeddings/tokenization), this chapter gives you all the mathematical foundation needed for a deep understanding of any modern large language model, from \lr{GPT} to any other model that may be introduced in the future.
\end{tcolorbox}

\section*{Engineering Extension: Choosing the Architecture Family by Task}
\subsection*{Encoder, Decoder, and Hybrid Architectures}
Encoder models are suited to building bidirectional representations of the input; decoder models with a causal mask are designed for autoregressive generation; encoder-decoder architectures are used for transforming an input into an output, such as translation and conditional summarization. The choice of architecture should begin from the problem statement: must the output have access to the entire input? Is generation stepwise? Is response latency more important or representation quality?
\subsection*{Normalization, Residual Connections, and Stability}
Residual connections provide a direct path for the signal and the gradient to pass through. The placement of LayerNorm, the order of normalization before/after the block, weight initialization, and the embedding scale affect training stability. When reproducing an architecture, merely naming the blocks is not enough; the order of operations, dimensions, masks, biases, and normalization details must be recorded.
\begin{notebox} Turn the architecture specification into a testable contract: the input and output of each block, the tensor shape, the mask type, the parameter count, and the computational complexity should all be clear. \end{notebox}

\section{Architecture Workshop: Building a Transformer from Tensor to Generative System}
\label{sec:transformer-engineering-workshop}

In the previous chapter, we examined the attention mechanism in isolation. Now we put it in its proper place: a Transformer block is not just Attention. This block places residual paths, normalization, a feed-forward network, and sometimes several attention paths together in a precise order. Small differences in the order of these operations can have a serious effect on training stability, memory, and model behavior.

\subsection{An Exploded View of a Decoder-only Block}

\begin{figure}[H]
\centering
\begin{tikzpicture}[node distance=7mm,>=stealth,every node/.style={font=\small,align=center},
 b/.style={draw=ink,rounded corners=2pt,minimum width=49mm,minimum height=8mm},
 a/.style={b,fill=cyan!25}, f/.style={b,fill=yellow!35}, n/.style={b,fill=purple!20}, r/.style={b,fill=lime!35}]
\node[b,fill=white] (in) {Input $x$};
\node[n,below=of in] (n1) {RMSNorm or LayerNorm};
\node[a,below=of n1] (att) {Causal Multi-Head / Grouped-Query Attention};
\node[r,below=of att] (res1) {Residual sum: $x+\operatorname{Attention}(\operatorname{Norm}(x))$};
\node[n,below=of res1] (n2) {Second normalization};
\node[f,below=of n2] (ffn) {MLP / FFN with activation};
\node[r,below=of ffn] (res2) {Residual sum and block output};
\draw[->,thick] (in)--(n1); \draw[->,thick] (n1)--(att); \draw[->,thick] (att)--(res1);
\draw[->,thick] (res1)--(n2); \draw[->,thick] (n2)--(ffn); \draw[->,thick] (ffn)--(res2);
\draw[->,very thick,orange] (in.east) -- ++(13mm,0) |- (res1.east);
\draw[->,very thick,orange] (res1.east) -- ++(13mm,0) |- (res2.east);
\node[orange!80!black,right=18mm of res1] {Shortcut path\\for gradient flow};
\end{tikzpicture}
\caption{A conceptual schematic of a pre-normalized Decoder-only block; the exact details differ among families.}
\end{figure}
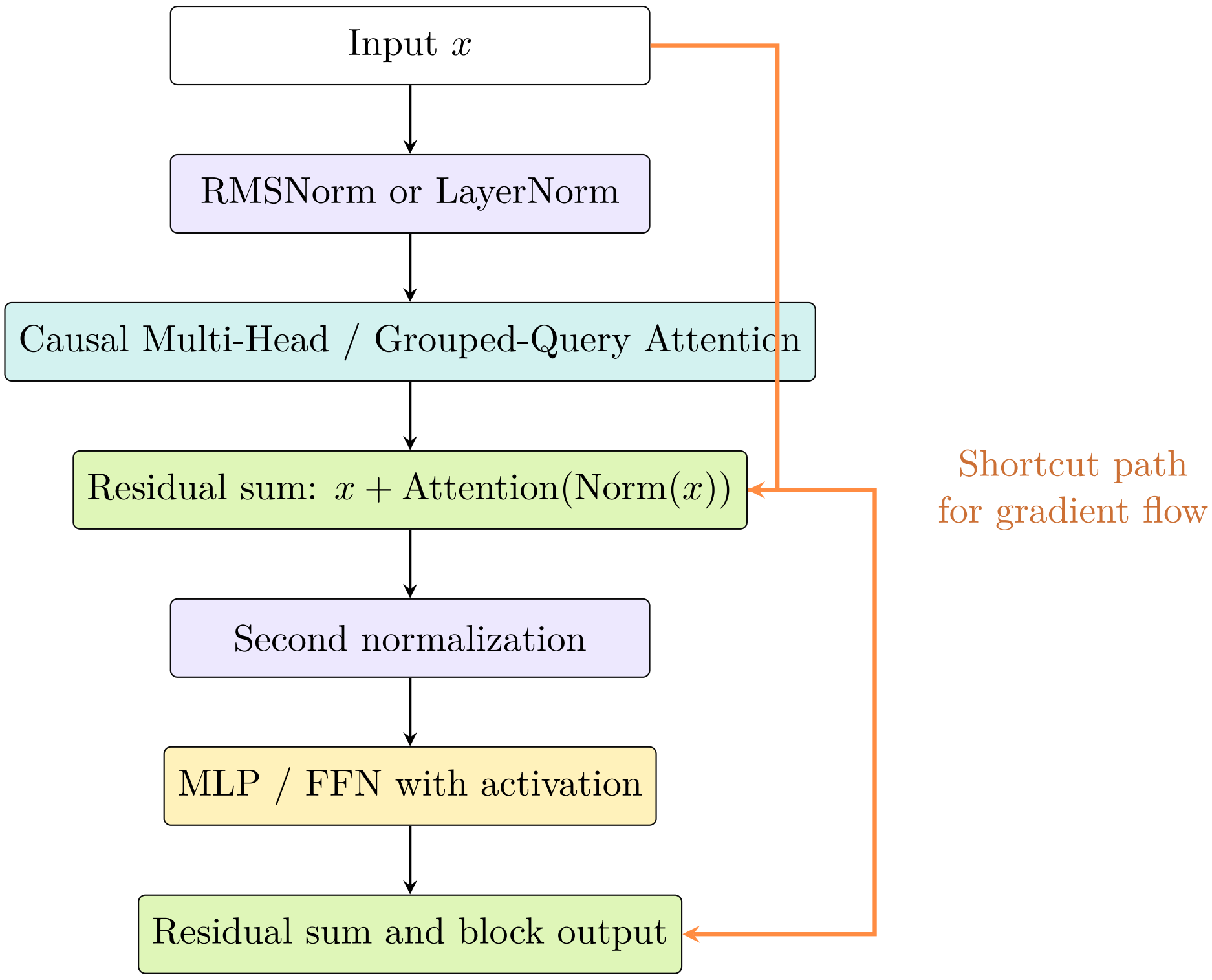

For a Pre-LN block one can write:
\[
u=x+\operatorname{MHA}(\operatorname{Norm}_1(x)),\qquad
y=u+\operatorname{FFN}(\operatorname{Norm}_2(u)).
\]
In Post-LN, the normalization is placed after the residual sum. These two arrangements are not the same in terms of gradient path and stability at great depth. When reproducing a model, the reference configuration of that same model should be followed; the generic phrase ``standard Transformer'' is not sufficient to determine the exact order of operations.

\subsection{What Does the Feed-Forward Network Add to Attention?}

Attention moves and mixes information among the positions of a sequence; the FFN, however, performs a nonlinear transformation on each position independently. In a classical FFN:
\[
\operatorname{FFN}(x)=W_2\,\sigma(W_1x+b_1)+b_2.
\]
If $d_{model}=d$ and the intermediate dimension is $d_{ff}=4d$, the first layer carries the features into a larger space, the activation function creates nonlinear capacity, and the second layer returns them to the model dimension. This computation is carried out for each token with shared weights; therefore the FFN alone does not exchange information among tokens.

\begin{comparebox}
\textbf{Separation of duties:} Attention asks ``from which positions should I take information?''; the FFN asks ``how should I transform the information that is in this position?'' The Transformer block draws its power from the repetition of these two kinds of operation, together with the residual path and normalization.
\end{comparebox}

\subsection{From Text to Tensor: The Complete Path of an Input}

\begin{figure}[H]
\centering
\begin{adjustbox}{max width=\linewidth}
\begin{tikzpicture}[node distance=6mm and 4mm,>=stealth,every node/.style={font=\small,align=center},
 s/.style={draw=ink,minimum width=25mm,minimum height=10mm,rounded corners=2pt}]
\node[s,fill=yellow!35] (txt) {Raw text\\``Hello world''};
\node[s,fill=cyan!25,right=of txt] (tok) {Tokenizer\\token IDs};
\node[s,fill=purple!20,right=of tok] (emb) {Embedding\\continuous vectors};
\node[s,fill=orange!25,right=of emb] (pos) {Position information\\RoPE / Position};
\node[s,fill=lime!30,right=of pos] (stack) {Stack of blocks\\$L$ layers};
\node[s,fill=pink!30,right=of stack] (head) {Normalization and\\output head};
\draw[->,thick] (txt)--(tok);\draw[->,thick] (tok)--(emb);\draw[->,thick] (emb)--(pos);\draw[->,thick] (pos)--(stack);\draw[->,thick] (stack)--(head);
\end{tikzpicture}
\end{adjustbox}
\caption{The conceptual chain of text processing in a Transformer-based language model.}
\end{figure}
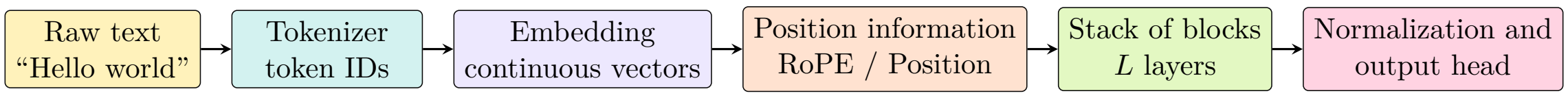

If the sequence length is $n$, the vocabulary size is $|V|$, and the model dimension is $d$, the token IDs are first mapped to a matrix $X\in\mathbb{R}^{n\times d}$. After passing through $L$ blocks, the matrix of hidden states $H$ is obtained. In a generative model, a logit vector over the vocabulary is produced for each position:
\[
\operatorname{Logits}=HW_{vocab}^{T},\qquad
P(x_{t+1}\mid x_{\leq t})=\operatorname{softmax}(\operatorname{Logits}_t).
\]
At training time, the goal of next-token prediction is usually constructed by shifting the inputs and labels. At generation time, only the distribution at the last position is needed to choose the next token.

\subsection{Three Architecture Families and Their Type of Access to the Text}

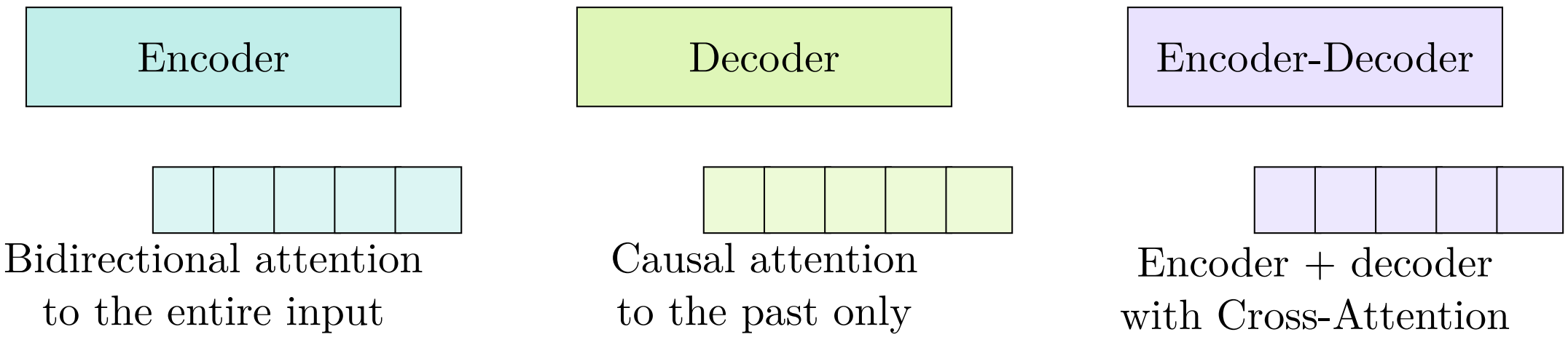
\begin{figure}[H]
\centering
\begin{tikzpicture}[every node/.style={font=\small,align=center}]
\foreach \x/\name/\col in {0/Encoder/cyan!35,5/Decoder/lime!35,10/Encoder-Decoder/purple!25}{
 \node[draw=ink,fill=\col,minimum width=34mm,minimum height=9mm] at (\x,1.3) {\name};
}
\foreach \i in {1,...,5}{
 \node[draw=ink,fill=cyan!20,minimum size=6mm] at (\i*0.55-0.8,0) {};
 \node[draw=ink,fill=lime!20,minimum size=6mm] at (5+\i*0.55-0.8,0) {};
 \node[draw=ink,fill=purple!20,minimum size=6mm] at (10+\i*0.55-0.8,0) {};
}
\node at (0,-0.8) {Bidirectional attention\\to the entire input};
\node at (5,-0.8) {Causal attention\\to the past only};
\node at (10,-0.8) {Encoder + decoder\\with Cross-Attention};
\end{tikzpicture}
\caption{A schematic comparison of the three families; the squares show only tokens, not all attention connections.}
\end{figure}

\begin{itemize}
\item \textbf{Encoder-only:} suited to building a bidirectional representation of the input; at each position it can use context from both left and right. A well-known example is the BERT family.
\item \textbf{Decoder-only:} trained with a causal mask and suited to autoregressive generation; the GPT family is the paradigmatic example of this pattern.
\item \textbf{Encoder-Decoder:} the encoder reads the input and the decoder, with causal attention and Cross-Attention, builds the output step by step; T5 and BART are examples of this family.
\end{itemize}

\subsection{Comparing Dimensions and Parameters in a Teaching Example}

Suppose $d=512$, the number of heads is $h=8$, and $d_k=d_v=64$. In a common implementation, the Q, K, and V projections each have about $512\times512$ parameters, and the output projection has the same order. So the attention weights, not counting biases, have about $4d^2$ parameters. For an FFN with intermediate dimension $4d$, the two weight matrices together have about $8d^2$ parameters. In this sample configuration, the FFN has about twice as many parameters as the attention projections; so the common notion that ``all of the Transformer's parameters are in Attention'' is incorrect.

\subsection{Attention at Scale: MHA, MQA, and GQA}

In ordinary Multi-Head Attention, each head has its own independent Query, Key, and Value. In Multi-Query Attention, several Query heads use one shared set of Key/Value. Grouped-Query Attention lies between the two: the Query heads are divided into groups, and each group has a shared Key/Value. The main purpose of these families is to reduce the memory volume of the Key/Value cache and the cost of data movement at generation time; not to change the model's probabilistic objective.

\[
\text{MHA: }h_{kv}=h_q,\qquad
\text{GQA: }1<h_{kv}<h_q,\qquad
\text{MQA: }h_{kv}=1.
\]

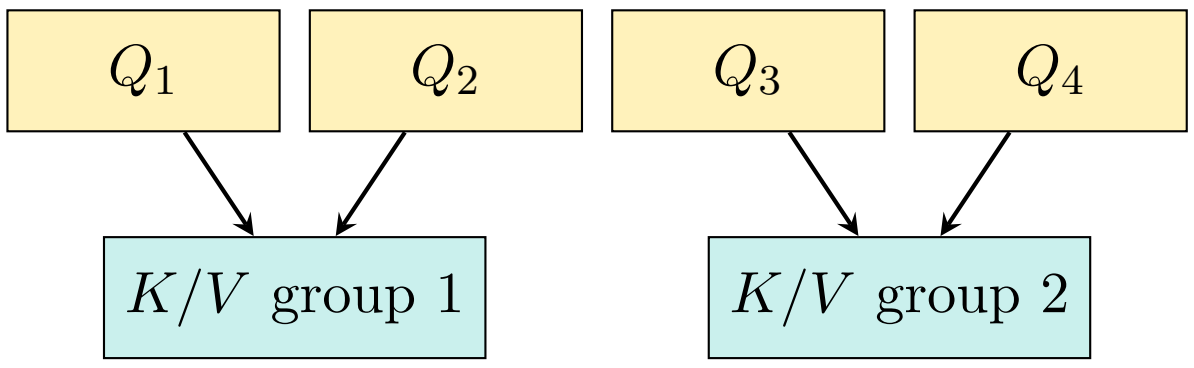
\begin{figure}[H]
\centering
\begin{tikzpicture}[every node/.style={font=\small,align=center},>=stealth]
\node[draw,fill=yellow!35,minimum width=18mm,minimum height=8mm] (q1) at (0,1.5) {$Q_1$};
\node[draw,fill=yellow!35,minimum width=18mm,minimum height=8mm] (q2) at (2,1.5) {$Q_2$};
\node[draw,fill=yellow!35,minimum width=18mm,minimum height=8mm] (q3) at (4,1.5) {$Q_3$};
\node[draw,fill=yellow!35,minimum width=18mm,minimum height=8mm] (q4) at (6,1.5) {$Q_4$};
\node[draw,fill=cyan!30,minimum width=23mm,minimum height=8mm] (kv1) at (1,0) {$K/V$ group 1};
\node[draw,fill=cyan!30,minimum width=23mm,minimum height=8mm] (kv2) at (5,0) {$K/V$ group 2};
\foreach \q in {q1,q2}{\draw[->,thick] (\q)--(kv1);}
\foreach \q in {q3,q4}{\draw[->,thick] (\q)--(kv2);}
\end{tikzpicture}
\caption{A conceptual view of GQA: several Query heads use a shared Key/Value group.}
\end{figure}

\subsection{The KV Cache and the Difference Between Prefill and Decode}

In autoregressive generation, if the entire prefix is reprocessed at every step, a great deal of repeated computation is performed. The KV Cache stores the keys and values of the previous layers so that when a new token arrives, only the Query and Key/Value of the new token are computed and appended to the cache. The stage of processing the initial input all at once is called Prefill, and the stage of generating token by token is called Decode.

\begin{figure}[H]
\centering
\begin{tikzpicture}[node distance=7mm,>=stealth,every node/.style={font=\small,align=center}]
\node[draw,fill=yellow!35,minimum width=26mm,minimum height=9mm] (prompt) {Input prefix};
\node[draw,fill=cyan!25,right=of prompt,minimum width=26mm,minimum height=9mm] (pre) {Prefill\\compute the whole sequence};
\node[draw,fill=purple!20,right=of pre,minimum width=25mm,minimum height=9mm] (cache) {Store K/V\\in the cache};
\node[draw,fill=lime!30,below=of cache,minimum width=28mm,minimum height=9mm] (decode) {Decode\\generate one token};
\node[draw,fill=orange!25,left=of decode,minimum width=25mm,minimum height=9mm] (append) {Append K/V\\of the new token};
\draw[->,thick] (prompt)--(pre);\draw[->,thick] (pre)--(cache);\draw[->,thick] (cache)--(decode);\draw[->,thick] (decode)--(append);\draw[->,thick] (append.north) |- (cache.south);
\end{tikzpicture}
\caption{A simplified cycle of the key/value cache in autoregressive generation.}
\end{figure}
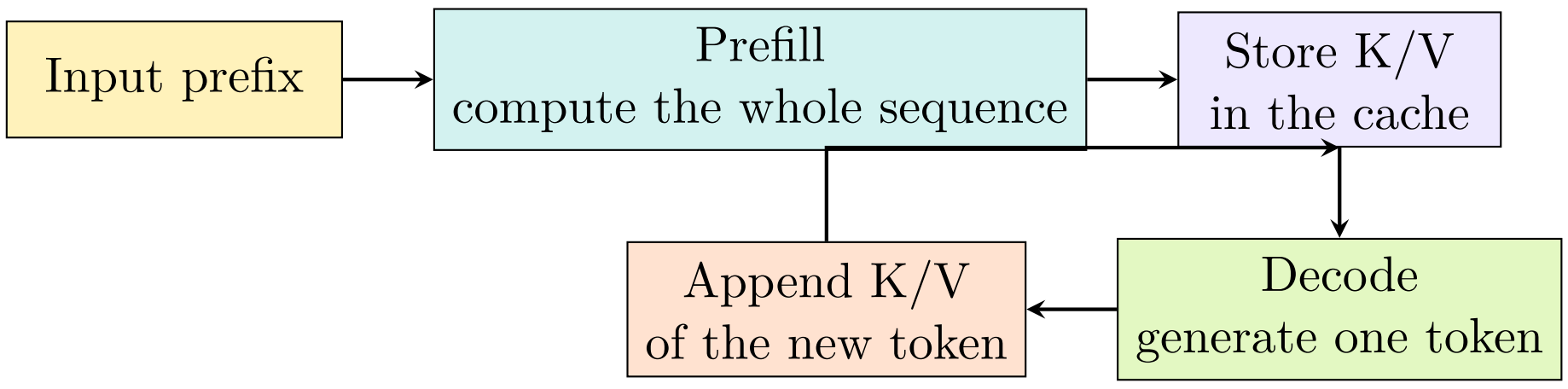

The cache memory is roughly proportional to the product of the number of layers, the context length, the number of KV heads, the dimension of each head, the batch size, and the bytes per value. Approximately:
\[
M_{KV}\approx 2L B n h_{kv}d_k\,s,
\]
where the factor 2 is for K and V and $s$ is the number of bytes per element. This relation shows why GQA and cache quantization can be decisive in serving large models.

\subsection{RoPE from an Engineering Viewpoint}

In rotary positional encoding, pairs of dimensions of the Query and Key vector are rotated by an angle that depends on position. For each pair of components, the rotation matrix can be written:
\[
R(\theta)=\begin{bmatrix}\cos\theta&-\sin\theta\\\sin\theta&\cos\theta\end{bmatrix}.
\]
At position $m$, instead of comparing raw vectors, $q_m$ and $k_n$ are compared after the corresponding rotation. The key property of rotation is that the inner product depends on the difference of the angles; therefore relative-distance information appears in the attention score. The implementation must match the reference model exactly in the order of dimension pairing, the frequency schedule, the place where the rotation is applied, and the position scale.

\subsection{FlashAttention: An Algorithmic Optimization, Not a Change of Definition}

A naive implementation of Attention first builds the entire score matrix, then performs the Softmax and the multiplication by V. But the fast memory of a GPU is limited, and the back-and-forth of data between main memory and fast memory can become a bottleneck. By splitting the sequence into blocks and computing the Softmax statistics online, FlashAttention avoids storing the full $n\times n$ matrix and reduces data movement. Mathematically the objective is the same exact attention; the difference lies in the scheduling and organization of the computation. In practice, small numerical differences may occur because of the order of floating-point summation.

\subsection{A Troubleshooting Map for Transformer Models}

\begin{center}
\begin{tabular}{|p{0.25\linewidth}|p{0.31\linewidth}|p{0.34\linewidth}|}\hline
\rowcolor{ink}\textcolor{paper}{Symptom}&\textcolor{paper}{Likely causes}&\textcolor{paper}{Suggested test}\\\hline
NaN output&A fully masked row, overflow in Softmax, high learning rate&Check the mask, stable Softmax, gradient norm\\\hline
Repetitive generation&Mask error, training data, decoding settings, or representation collapse&Causal-leakage test and evaluation of logits\\\hline
High memory use&Context length, activations, KV Cache, batch size&Measure training memory and Decode memory separately\\\hline
Unstable training&Poor normalization, warm-up, residual scale, outlier data&Record activation and gradient norms in every layer\\\hline
Different outputs from two implementations&Dimension order, mask, RoPE, dtype, or bias&Step-by-step comparison of Q/K/V and logits\\\hline
\end{tabular}
\end{center}

\subsection{Stepwise Exercises for Mastery}

\begin{enumerate}[label=\textcolor{purple}{\bfseries Exercise \arabic*:},leftmargin=2.2em]
\item For $B=2$, $n=16$, $d=128$, and $h=4$, write the shapes of Q, K, V, and the score matrix in a multi-head implementation.
\item Draw a causal mask for length 4 and explain why cell $(2,4)$ must be removed but cell $(4,2)$ is allowed.
\item For $d=256$ and an FFN with intermediate dimension $1024$, compute the number of parameters of the two FFN matrices, without biases.
\item If the number of layers is 32, the cache length is 8192, $h_{kv}=8$, $d_k=128$, the batch is 1, and the precision is FP16, compute the approximate KV Cache memory using the formula above.
\item Explain why using GQA can make Decode faster, even if the theoretical operation count of Attention is not the only factor in running time.
\item Compare the Pre-LN and Post-LN architectures in terms of the gradient path, and draw a block diagram for each.
\end{enumerate}

\begin{summarybox}
The Transformer should be seen as a layered system: the Tokenizer converts text into IDs; Embedding and position build the input tensor; Attention exchanges information among positions; the FFN transforms each position nonlinearly; Residual and Normalization support stability; and the output head converts the hidden state into a distribution over the vocabulary. In deployment too, the KV Cache, the type of attention, and the memory pattern matter as much as the parameter count.
\end{summarybox}

\chapter{Prediction Heads and Modern Embeddings}

\begin{tcolorbox}[brutal={cyan!25}{cyan}{About This Chapter}{info-circle}]
In the previous two chapters, we built the complete \lr{Transformer} architecture, from \lr{Self-Attention} to the complete \lr{Encoder-Decoder} blocks and the \lr{BERT/GPT/T5} family. But we deliberately set aside one very important practical question: when a sequence of tokens has passed through all the \lr{Transformer} layers, at the end we have a batch of numerical vectors (\lr{Hidden States}), but how do these raw vectors become something truly useful? How do we extract from them a \textcolor{textpurple}{probability distribution over the next word}, a \textcolor{textpurple}{classification label}, or even a \textcolor{textpurple}{single number that measures the value of a state} (which is vital in training models such as \lr{ChatGPT})? This is exactly where the concept of the \textcolor{textpurple}{prediction head (\lr{Prediction Head})} enters.

\medskip
In the rest of this chapter, we turn to another subject that returns directly to the embeddings chapter: now that we know the \lr{Transformer} architecture completely, we can see exactly why static embeddings (\lr{Word2Vec}, \lr{GloVe}) have a fundamental limitation, and how \textcolor{textpurple}{contextual embeddings (\lr{Contextual Embeddings})}, from \lr{ELMo} to \lr{BERT}, overcome this limitation using precisely the architecture we built in the two previous chapters.
\end{tcolorbox}

\section{Prediction Heads: From the Hidden Vector to the Final Answer}

\begin{tcolorbox}[brutal={cyan!25}{cyan}{A Shared Conceptual Framework for All Heads}{info-circle}]
Suppose we have passed a sequence of $n$ tokens through the $N$ layers of a \lr{Transformer}. The final output is a matrix $\mathbf{H}\in\mathbb{R}^{n\times d_{model}}$: for each token, a $d_{model}$-dimensional hidden vector that (according to the previous two chapters) contains information aware of the context of the whole sequence. But this hidden vector by itself is still not an ``answer''; it is only a \textcolor{textblue}{rich, compressed representation}. The \textcolor{textblue}{prediction head (\lr{Prediction Head})} is an additional layer (or a few small layers) mounted on this representation that converts it into the output format required by the specific task (word prediction, classification label, value number, and so on). The key point here is: \textcolor{textblue}{the main body of the \lr{Transformer} (all those \lr{Attention} and \lr{FFN} layers) can be shared among different tasks; only the prediction head is designed specially and differently for each task.}
\end{tcolorbox}

\subsection{The Language Modeling Head (\lr{Language Modeling Head})}

\begin{tcolorbox}[brutal={yellow!40}{yellow}{The Simplest and Most Fundamental Prediction Head}{lightbulb}]
This is the head we saw at the end of the \lr{Decoder} architecture in the second part of the previous chapter, where we said that ``the final output of the \lr{Decoder} passes through a linear layer and then a \lr{Softmax}.'' Now it is time to open up this head with all its mathematical detail.
\end{tcolorbox}

For each position $t$ in the sequence, we have the final hidden vector $\mathbf{h}_t\in\mathbb{R}^{d_{model}}$. The goal: to convert this vector into a probability distribution over the \textbf{entire vocabulary} $|V|$ (which we met in the embedding and tokenization chapter, the same vocabulary obtained from \lr{BPE} or \lr{WordPiece}):

\[
\mathbf{z}_t = \mathbf{h}_t\mathbf{W}_{LM} + \mathbf{b}_{LM}, \qquad \mathbf{W}_{LM}\in\mathbb{R}^{d_{model}\times|V|}
\]

\[
P(w_t=k \mid w_{<t}) = \text{softmax}(\mathbf{z}_t)_k = \frac{\exp(z_{t,k})}{\sum_{j=1}^{|V|}\exp(z_{t,j})}
\]

which is exactly the \lr{Softmax} formula that we proved fully in the first chapter, together with the same \lr{Categorical Cross-Entropy} loss function, whose gradient (according to the proof in the first chapter) simplifies to the beautiful form $\hat{\mathbf{y}}-\mathbf{y}$.

\begin{tcolorbox}[brutal={red!20}{red}{A Vital Design Note: Weight Tying (\lr{Weight Tying})}{exclamation-circle}]
Note that the dimensions of $\mathbf{W}_{LM}$ are exactly $d_{model}\times|V|$; that is, \textcolor{textred}{exactly the dimensions of the transpose of the input embedding matrix $\mathbf{E}\in\mathbb{R}^{|V|\times d_{model}}$} that we built in the embedding chapter! This resemblance is no accident. In practice, most modern large language models (including \lr{GPT}) use a trick called \textcolor{textred}{weight tying}: instead of learning two completely separate matrices for the ``input'' (the embedding) and the ``output'' (the language modeling head), the same single matrix is shared:
\[
\mathbf{W}_{LM} = \mathbf{E}^T
\]
This means that ``converting a word to a vector'' (at the input) and ``converting a vector to a word probability'' (at the output) use one shared parameter source, which both roughly halves the number of learnable parameters of the model (which for a large vocabulary can be millions of parameters) and, according to the mathematical intuition that we prove fully in the appendix of this chapter, makes conceptual sense: a word that has been mapped to a particular point in the embedding space naturally has that same point as the main criterion for ``re-identifying'' that word at the output too.
\end{tcolorbox}

\subsection{The Conditional Generation Head}

\begin{tcolorbox}[brutal={cyan!25}{cyan}{The Same Mathematics, but with One Additional Source of Information}{info-circle}]
In purely mathematical terms, the conditional generation head (used in \lr{Encoder-Decoder} architectures such as \lr{T5} and \lr{BART} from the previous chapter) is exactly the same formula as the language modeling head: a linear layer to dimension $|V|$, then \lr{Softmax}. The main difference lies in the \textcolor{textblue}{source of the hidden vector $\mathbf{h}_t$}, not in the head formula itself.
\end{tcolorbox}

In a \lr{Decoder} with \lr{Cross-Attention} (which we saw fully in the previous chapter), the hidden vector $\mathbf{h}_t$ entering the prediction head is the result of combining three sources of information:

\[
\mathbf{h}_t = \text{FFN}\Big(\text{CrossAttn}\big(\text{MaskedSelfAttn}(\mathbf{y}_{<t}),\; \mathbf{X}_{\text{enc}}\big)\Big)
\]

which means this vector depends both on the sequence generated up to this moment ($\mathbf{y}_{<t}$, through \lr{Masked Self-Attention}) and on the \textbf{entire input sequence} ($\mathbf{X}_{\text{enc}}$, through \lr{Cross-Attention}); so the final conditional probability is defined as follows:

\[
P(y_t \mid y_{<t}, \mathbf{X}_{\text{enc}}) = \text{softmax}(\mathbf{h}_t\mathbf{W}_{LM}+\mathbf{b}_{LM})
\]

\begin{tcolorbox}[brutal={lavender!40}{purple}{Why This Distinction Matters in Practice}{sticky-note}]
In a simple \lr{Decoder-Only} model (such as \lr{GPT}), the next-word probability depends only on the past sequence: $P(y_t|y_{<t})$. In a ``conditional generation'' model (such as machine translation with \lr{T5}), this probability is \textcolor{textpurple}{always} also conditioned on a fixed external input. This conceptual difference is exactly what distinguishes tasks such as ``text summarization'' or ``translation'' from ``free text completion''; in conditional generation, the model must simultaneously maintain the fluency of the generated text \textcolor{textpurple}{and} its faithfulness to the input source.
\end{tcolorbox}

\begin{tcolorbox}[brutal={yellow!40}{yellow}{A Brief Note on the Consumer of This Output: Decoding Strategies}{lightbulb}]
The probability distribution $P(y_t|\dots)$ produced by this head is not itself the end of the road; a decoding algorithm (\lr{Decoding}) must decide exactly which word to pick from this distribution: the simplest way is greedy selection of the most probable word (\lr{Greedy Decoding}, $\arg\max_k P(y_t=k)$); there are also more advanced methods such as beam search (\lr{Beam Search}) or controlled stochastic sampling (such as \lr{Top-k} or \lr{Nucleus Sampling}) that improve the quality and diversity of the generated text; this topic itself deserves an independent and deeper discussion in the later chapters of this series.
\end{tcolorbox}

\subsection{The Value Head (\lr{Value Head})}

\begin{tcolorbox}[brutal={cyan!25}{cyan}{A Completely Different Head with a Different Purpose}{info-circle}]
Unlike the two previous heads, whose aim was to produce a \textcolor{textblue}{probability distribution over the vocabulary} ($|V|$-dimensional), the value head has a completely different aim: producing \textcolor{textblue}{a single number (a scalar)} that shows ``how good or desirable this current state of the sequence is.'' This head is the core of the methods that train today's large language models (such as \lr{ChatGPT}) with \textcolor{textblue}{reinforcement learning from human feedback (\lr{RLHF})}.
\end{tcolorbox}

\textbf{The mathematical formula of the value head:} unlike the language modeling head, whose output is $|V|$-dimensional, the value head is a simple linear layer with a one-dimensional output:

\[
V(\mathbf{h}_t) = \mathbf{h}_t\mathbf{w}_v + b_v \in \mathbb{R}, \qquad \mathbf{w}_v\in\mathbb{R}^{d_{model}}
\]

\begin{tcolorbox}[brutal={yellow!40}{yellow}{A Chess Analogy for Better Understanding}{lightbulb}]
Imagine a chess player in the middle of a game. He must make two different kinds of decisions: \textcolor{textblue}{``Which move should I play now?''} (this is the role of the \textcolor{textblue}{\lr{Policy}}, exactly what the language modeling head does: choosing the next word), and \textcolor{textblue}{``Looking at the current state of the board, how likely am I to win?''} (this is the role of the \textcolor{textblue}{\lr{Value}}, an overall assessment of the quality of the current state, without directly specifying the next move). The value head answers exactly this second question for a language model: ``given the text generated so far, how good and desirable is this final answer expected to be, from the viewpoint of a human reading it?''
\end{tcolorbox}

\textbf{Use in reinforcement training (the \lr{PPO} setting):} in the proximal policy optimization algorithm (\lr{Proximal Policy Optimization}, or \lr{PPO}), used to align large language models with human preferences, the value head plays the role of the \textbf{critic (\lr{Critic})}, alongside the language model itself, which has the role of the \textbf{actor (\lr{Actor})} (that is, the language modeling head, this time viewed as a ``word-selection policy''). The \textbf{advantage (\lr{Advantage})} function, which shows how much better or worse a particular action performed than expected, is computed from the difference between the actual received reward and the value predicted by this head:

\[
A_t = R_t - V(\mathbf{h}_t)
\]

\begin{tcolorbox}[brutal={orange!30}{orange}{Why Do We Need a Value Head at All? (Why Not Just Use the Raw Reward?)}{exclamation-triangle}]
If we directly use the raw reward $R_t$ (for instance the score that a separate reward model gives to the whole generated response) to update the policy, the learning signal will be very \textcolor{textorange}{noisy}, because the final reward is usually received only at the end of the entire sequence, whereas the real responsibility for this reward lies in a combination of dozens of word-by-word decisions during text generation. By subtracting a \textcolor{textorange}{baseline (\lr{Baseline})}, which is exactly $V(\mathbf{h}_t)$, the variance of this learning signal is reduced dramatically, without tampering with the bias (\lr{Bias}) of the policy-gradient estimate (this is a known and proven result in reinforcement learning theory: subtracting any baseline that does not depend on the chosen action keeps the gradient estimator unbiased but reduces its variance). This is exactly the philosophy of the ``advantage'' that makes the stability of reinforcement training of large language models possible.
\end{tcolorbox}

\begin{tcolorbox}[brutal={lavender!40}{purple}{An Important Distinction: The Value Head versus the Reward Model (\lr{Reward Model})}{sticky-note}]
The value head should not be confused with the \textcolor{textpurple}{reward model (\lr{Reward Model})}, although they are very similar structurally (both a linear layer with a scalar output). The reward model is usually a \textcolor{textpurple}{completely separate} model that was trained in advance and separately on human comparison data (``response \lr{A} is better than response \lr{B}'') with a loss function called the Bradley-Terry model (\lr{Bradley-Terry}):
\[
P(y_A \succ y_B) = \sigma\big(R(y_A) - R(y_B)\big)
\]
(where $\sigma$ is the familiar \lr{Sigmoid} of the first chapter), and this reward model, after training, is kept \textbf{fixed} and is used during \lr{RLHF} only to score new responses. The value head, by contrast, is trained \textcolor{textpurple}{jointly and dynamically} together with the language model itself, and its task is to predict \textcolor{textpurple}{the same} reward that the reward model will give, not to produce that reward independently.
\end{tcolorbox}

\subsection{Complementary Prediction Heads: Sequence Classification and Token Classification}

\begin{tcolorbox}[brutal={lime!30}{lime}{Two Other Common Heads That Complete the Picture}{check}]
In addition to the three heads we saw above, two other kinds of heads are very widely used in practice and are worth reviewing to complete the picture of this chapter.
\end{tcolorbox}

\textbf{The sequence classification head (\lr{Sequence Classification Head}):} for tasks such as sentiment analysis or detecting the equivalence of two sentences. The hidden vector of the special \lr{[CLS]} token (which we met in the embedding and tokenization chapter) is used:

\[
P(\text{class}=c) = \text{softmax}\big(\mathbf{h}_{\text{[CLS]}}\mathbf{W}_{cls}+\mathbf{b}_{cls}\big)_c, \qquad \mathbf{W}_{cls}\in\mathbb{R}^{d_{model}\times C}
\]

where $C$ is the number of possible classes (for example 2 for positive/negative sentiment).

\textbf{The token classification head (\lr{Token Classification Head}):} for tasks such as named-entity recognition (\lr{NER}) or part-of-speech tagging (\lr{POS Tagging}), in which \textbf{each} token, not the whole sequence, needs a label:

\[
P(\text{label}_i=c) = \text{softmax}\big(\mathbf{h}_i\mathbf{W}_{tok}+\mathbf{b}_{tok}\big)_c \qquad \forall i=1,\dots,n
\]

\begin{tcolorbox}[brutal={lavender!40}{purple}{A Common Pattern Across All These Heads}{sticky-note}]
If you look at all five of these heads, the \lr{LM Head}, \lr{Conditional Generation Head}, \lr{Value Head}, \lr{Sequence Classification Head}, and \lr{Token Classification Head}, you see a very clear common pattern: \textcolor{textgreen}{each of them is nothing but a simple linear layer (sometimes followed by a \lr{Softmax})}, mounted on the output hidden vector of the same shared \lr{Transformer} body. The main difference is only in the \textcolor{textgreen}{output dimension} ($|V|$ for the \lr{LM Head}, $C$ for classification, 1 for the \lr{Value Head}) and in \textcolor{textgreen}{which hidden vector (or vectors) they use}. This beautiful simplicity is exactly what allows a single pretrained \lr{Transformer} body to be used for dozens of completely different tasks by swapping only one small final layer, an idea that is the backbone of the entire ``pretrain then fine-tune'' (\lr{Pretrain then Fine-tune}) approach in modern \lr{NLP}.
\end{tcolorbox}

\section{Limitations of Static Embeddings: A Revisit with a New View}

\begin{tcolorbox}[brutal={cyan!25}{cyan}{Now We Look at This Problem with More Complete Tools}{info-circle}]
In the embeddings chapter, we briefly pointed out that static embeddings (\lr{Word2Vec}, \lr{GloVe}) give each word exactly one fixed vector. Now that we know the complete \lr{Transformer} architecture and the \lr{Attention} mechanism, we can formulate this limitation with much greater mathematical precision and see exactly why \lr{Self-Attention} is the natural tool for solving this problem.
\end{tcolorbox}

\subsection{A Precise Formulation of the ``Meaning Conflation'' Problem (\lr{Meaning Conflation Deficiency})}

Suppose the word $w$ (say ``bank'') appears in the training data in $K$ different semantic contexts, for example the ``financial institution'' context and the ``river edge'' context. Each occurrence of this word is in fact a sample from a hidden semantic distribution. But algorithms such as \lr{Skip-gram} (which we saw fully in the embeddings chapter) learn only \textbf{one} vector $\mathbf{v}_w$ for this word, a vector that must simultaneously serve the objective function of all $K$ different contexts:

\[
\mathbf{v}_w = \arg\max_{\mathbf{v}} \sum_{k=1}^{K} n_k \cdot \mathbb{E}_{c\sim\text{context}_k}\big[\log P(c\mid\mathbf{v})\big]
\]

where $n_k$ is the number of occurrences of the word in the $k$-th sense.

\begin{tcolorbox}[brutal={red!20}{red}{The Mathematical Consequence of This Formulation}{exclamation-circle}]
From the viewpoint of optimization, the solution of this problem (approximately, according to theoretical analyses of similar models) is something like a \textcolor{textred}{weighted average} of the ``ideal'' vectors of each sense, with weights proportional to the relative frequency of each sense in the training data:
\[
\mathbf{v}_w \approx \sum_{k=1}^K \frac{n_k}{\sum_j n_j}\mathbf{v}_w^{(k)}
\]
This means that if ``bank'' in the sense of ``financial institution'' accounts for 90\% of occurrences and ``river edge'' only 10\%, the final vector leans strongly toward the first sense and the second sense effectively \textcolor{textred}{fades into noise}, even when the current sentence is precisely about that minority sense (the river edge). We call this phenomenon \textcolor{textred}{meaning conflation (\lr{Meaning Conflation})}: several distinct meanings are inevitably squeezed into a single geometric point.
\end{tcolorbox}

\subsection{A Geometric Proof: Why a Single Fixed Vector Is Fundamentally Not Enough}

\begin{tcolorbox}[brutal={yellow!40}{yellow}{A Simple but Convincing Geometric Argument}{lightbulb}]
Imagine the ``ideal'' vectors for the two senses of ``bank'' (financial institution) and ``bank'' (river edge) lie in two completely different regions of the embedding space, one near the cluster of financial words (``money,'' ``account,'' ``loan''), the other near the cluster of nature words (``river,'' ``water,'' ``fish''). A single fixed vector can, geometrically, be only \textcolor{textblue}{one point} in this space, and whichever point is chosen (exactly midway between the two clusters, or closer to one), in terms of cosine similarity (which we examined fully in the embeddings chapter) it will be simultaneously and incorrectly near or far with respect to both senses.
\end{tcolorbox}

\subsection{Why \lr{Self-Attention} Solves Exactly This Problem}

\begin{tcolorbox}[brutal={lime!30}{lime}{A Direct Connection to the Two Previous Chapters}{check}]
Recall the \lr{Self-Attention} formula from the previous chapter: the final output of each token is a \textcolor{textgreen}{dynamic weighted average} whose weights (the matrix $\mathbf{A}$) are \textcolor{textgreen}{recomputed at every run, depending on the specific current sentence}:
\[
\mathbf{z}_{\text{bank}} = \sum_{j} A_{\text{bank},j}\cdot\mathbf{v}_j
\]
If the sentence is ``I went to the national bank and withdrew some money,'' the context words (``national,'' ``money'') cause the weights $A$ to take shape such that the final output is pulled toward the ``financial institution'' sense. If the sentence is ``I sat beside the river bank and caught fish,'' the context words (``river,'' ``fish'') cause the same mechanism to produce completely different weights and pull the output toward the other sense, \textcolor{textgreen}{with the same fixed model parameters, but with an output that depends dynamically on the specific sentence.} This is exactly the mathematical definition of a ``contextual embedding,'' which we formalize and complete in the next section of this chapter.
\end{tcolorbox}

\begin{tcolorbox}[brutal={orange!30}{orange}{Other Limitations Not to Forget}{exclamation-triangle}]
Besides meaning conflation, static embeddings have two other limitations (also mentioned in the embeddings chapter) that are worth recalling: \textcolor{textorange}{the out-of-vocabulary problem (\lr{OOV})}, a completely new word not seen in the \lr{Word2Vec/GloVe} training data has no embedding vector at all (although this problem has been largely reduced by subword tokenization such as \lr{BPE}, which we saw in the previous chapter); and \textcolor{textorange}{complete indifference to order and syntactic structure}, because \lr{Word2Vec/GloVe} use merely co-occurrence within an unordered window, no structural information (such as the grammatical role of a word in the sentence) is encoded in the final vector.
\end{tcolorbox}

\section{Contextual Embeddings: \lr{ELMo}, \lr{BERT}, and Beyond}

\subsection{\lr{ELMo}: The First Big Leap Toward Context-Sensitivity}

\begin{tcolorbox}[brutal={cyan!25}{cyan}{Before the \lr{Transformer}, an \lr{LSTM}-Based Solution}{info-circle}]
\lr{ELMo} (\lr{Embeddings from Language Models}), introduced by Peters and colleagues in 2018 (a few months before \lr{BERT}), was the first very successful method to make the idea that ``an embedding should depend on the sentence context'' practical at large scale, and it is interesting to know that \lr{ELMo} does not use the \lr{Transformer} architecture but is built on the same \textcolor{textpink}{bidirectional \lr{LSTM}} that we met in Part One of the \lr{Attention} chapter.
\end{tcolorbox}

\textbf{Architecture:} \lr{ELMo} uses a \textbf{bidirectional language model (\lr{biLM})} composed of two completely separate parts: a forward \lr{LSTM} that reads the sequence from left to right and predicts the probability of each word from the past, and a backward \lr{LSTM} that reads the same sequence from right to left:

\[
\overrightarrow{\mathcal{L}} = \sum_{t=1}^{T}\log P(w_t \mid w_1,\dots,w_{t-1};\overrightarrow{\Theta})
\]
\[
\overleftarrow{\mathcal{L}} = \sum_{t=1}^{T}\log P(w_t \mid w_{t+1},\dots,w_T;\overleftarrow{\Theta})
\]

\[
\mathcal{L}_{\text{ELMo}} = \overrightarrow{\mathcal{L}} + \overleftarrow{\mathcal{L}}
\]

\begin{tcolorbox}[brutal={orange!30}{orange}{A Subtle but Important Distinction from \lr{BERT}}{exclamation-triangle}]
Note that \lr{ELMo} trains two \textcolor{textorange}{completely independent, unidirectional} language models and combines their results at the end; this differs conceptually from the ``true'' bidirectionality of \lr{BERT} (which we saw in the previous chapter, where unmasked \lr{Self-Attention} looks at the whole sentence simultaneously in one single computation). For this reason, the bidirectionality of \lr{ELMo} is sometimes called \textcolor{textorange}{``shallow bidirectionality'' (\lr{Shallow Bidirectionality})}, as opposed to the ``deep'' bidirectionality of \lr{BERT}, a distinction that the \lr{BERT} paper itself explicitly points out.
\end{tcolorbox}

\textbf{Combining layers, the key innovation of \lr{ELMo}:} rather than using only the last layer of the \lr{LSTM}, \lr{ELMo} combines all the intermediate layers of the model (each of which encodes a different level of linguistic information: lower layers more syntactic, upper layers more semantic) with \textbf{learnable weights for each downstream task}:

\[
\text{ELMo}_k^{\text{task}} = \gamma^{\text{task}}\sum_{j=0}^{L} s_j^{\text{task}}\cdot\mathbf{h}_{k,j}^{LM}
\]

where $\mathbf{h}_{k,j}^{LM}$ is the hidden vector of token $k$ in layer $j$ (with $j=0$ for the raw embedding layer), $s_j^{\text{task}}$ are the \lr{Softmax}-normalized weights (learned separately for each specific task), and $\gamma^{\text{task}}$ is an overall scaling factor.

\begin{tcolorbox}[brutal={lavender!40}{purple}{Why This Layer-Combination Idea Matters}{sticky-note}]
This idea, that \textcolor{textpurple}{different layers of a deep model encode different and complementary linguistic information}, later became a guiding principle in all \lr{BERT}-based work as well (which we see in the next section) and today still plays a central role in interpretability research on large language models (examining which layer encodes what kind of information).
\end{tcolorbox}

\subsection{\lr{BERT} as an Embedding}

\begin{tcolorbox}[brutal={cyan!25}{cyan}{From a Classification Model to a Vector Extractor}{info-circle}]
In the previous chapter, we introduced \lr{BERT} as an \lr{Encoder-Only} architecture with a \lr{Masked Language Modeling} head. But one of the most widely used practical applications of \lr{BERT} is not the use of its prediction heads but the use of \textcolor{textblue}{its intermediate hidden vectors themselves as a contextual embedding}; exactly as in the embeddings chapter we extracted the matrix $\mathbf{E}$ as a static embedding, here the output hidden vector of each \lr{BERT} layer, for a specific word in a specific sentence, is used as the contextual embedding of that word in that sentence.
\end{tcolorbox}

\textbf{The precise mathematical definition:} for a sentence $\mathbf{x}=(x_1,\dots,x_n)$ and layer $l$ of \lr{BERT}:

\[
\text{ContextEmbed}(x_i, \mathbf{x}, l) = \mathbf{h}_i^{(l)} \in \mathbb{R}^{d_{model}}
\]

which, unlike the static embedding $E(w)$ that depends only on the identity of the word, depends on \textbf{three} inputs: the identity of the word ($x_i$), the whole sentence in which it appears ($\mathbf{x}$), and even which layer it was extracted from ($l$), a flexibility that the static embedding did not have at all.

\subsection{Extracting Embeddings from \lr{BERT}: A Complete Practical Guide}

\begin{tcolorbox}[brutal={orange!30}{orange}{The First Important Decision: Which Layer?}{exclamation-triangle}]
Since \lr{BERT} usually has 12 or 24 layers, the natural question arises: which layer gives the best embedding for a particular application? Empirical research (including the original \lr{BERT} paper itself) has shown that \textcolor{textorange}{the last layer is not always the best choice}, because the last layer is often over-specialized to the specific pretraining objective (\lr{Masked LM}) and may have lost more general and transferable information. A very common empirical remedy: \textcolor{textorange}{summing or concatenating (\lr{Concatenation}) the hidden vectors of the last 4 layers}, which in practice often gives better results than using a single layer.
\end{tcolorbox}

\textbf{Three main strategies for extracting a single vector for a whole sentence (\lr{Pooling}):}

\begin{plainbox}{blue!15}{blue}
\textbf{1. Using the \lr{[CLS]} token:} the simplest method, assuming that this special token has learned during training to be a summary representation of the whole sentence:
\[
\mathbf{v}_{\text{sentence}} = \mathbf{h}_{\text{[CLS]}}^{(L)}
\]

\textbf{2. Averaging over tokens (\lr{Mean Pooling}):} the mean of the hidden vectors of all tokens of the sentence (except the \lr{[PAD]} tokens):
\[
\mathbf{v}_{\text{sentence}} = \frac{1}{n}\sum_{i=1}^{n}\mathbf{h}_i^{(L)}
\]

\textbf{3. Maximum over tokens (\lr{Max Pooling}):} for each dimension, the maximum value of that dimension among all tokens of the sentence:
\[
(\mathbf{v}_{\text{sentence}})_d = \max_{i=1,\dots,n} (\mathbf{h}_i^{(L)})_d
\]
\end{plainbox}

\begin{tcolorbox}[brutal={red!20}{red}{An Important Empirical Warning: The Raw \lr{[CLS]} Vector Is Not Suitable for Semantic Similarity}{exclamation-circle}]
One of the surprising and very important findings of post-\lr{BERT} research (shown in detail in the \lr{Sentence-BERT}, or \lr{SBERT}, paper by Reimers and Gurevych in 2019) is this: if you directly use the raw \lr{[CLS]} vector of a pretrained \lr{BERT} (without any additional fine-tuning) to compute the cosine similarity between two sentences, the results are often \textcolor{textred}{much worse} than even more classical methods such as simply averaging \lr{GloVe} vectors (the embeddings chapter)! The reason is that \lr{BERT} was never directly trained to ``produce vectors comparable by cosine similarity''; its pretraining objective (\lr{Masked LM}) was something completely different.
\end{tcolorbox}

\begin{tcolorbox}[brutal={lime!30}{lime}{The Solution: \lr{SBERT} and Siamese-Network Fine-Tuning}{check}]
\lr{SBERT} solved this problem with a clever idea: build a \textbf{Siamese network (\lr{Siamese Network})}, pass two sentences through a shared \lr{BERT} (with identical weights), take their \lr{[CLS]} vectors or means, compute their cosine similarity, and \textbf{fine-tune (\lr{Fine-tune})} the model directly so that this similarity aligns with human similarity labels (or logical-inference labels):
\[
\mathcal{L}_{\text{SBERT}} = \big(\text{cosine\_sim}(\mathbf{v}_A,\mathbf{v}_B) - \text{label}\big)^2
\]
(or other kinds of loss function, depending on the type of task). The result is vectors directly optimized for cosine similarity, the same tool we examined fully in the embeddings chapter, and for this reason \lr{SBERT} (not raw \lr{BERT}) is today the basis of most semantic search and vector-based information retrieval systems (including \lr{RAG} systems).
\end{tcolorbox}

\textbf{Practical implementation with \lr{Hugging Face}:}

\noindent\hyperref[code:example-07]{Code appendix, listing 7}\par

\begin{tcolorbox}[brutal={lavender!40}{purple}{A Quick Decision Table}{sticky-note}]
{\small\setlength{\tabcolsep}{4pt}\arrayrulecolor{ink}\setlength{\arrayrulewidth}{1pt}\rowcolors{2}{cream}{white}
\begin{longtable}{|p{\dimexpr 0.46\linewidth-2\tabcolsep-\arrayrulewidth\relax}|p{\dimexpr 0.46\linewidth-2\tabcolsep-\arrayrulewidth\relax}|}
\hline
\rowcolor{ink}\textcolor{paper}{\textbf{Your need}} & \textcolor{paper}{\textbf{Suggested method}} \\ \hline
\endfirsthead
\hline
\rowcolor{ink}\textcolor{paper}{\textbf{Your need}} & \textcolor{paper}{\textbf{Suggested method}} \\ \hline
\endhead
Fast embedding, no additional fine-tuning & \lr{Mean Pooling} over the last layer or the last few layers \\ \hline
Best quality for sentence semantic similarity & A pretrained \lr{SBERT} model (not raw \lr{BERT}) \\ \hline
Word-level (not sentence-level) embedding for tasks such as \lr{NER} & The hidden vector of that same token, from one or several middle layers \\ \hline
Interpretability analysis (which layer learned what) & Compare each layer separately with a \lr{Probing Classifier} \\ \hline
\end{longtable}}
\end{tcolorbox}

\section{Chapter Summary}

{\small\setlength{\tabcolsep}{4pt}\arrayrulecolor{ink}\setlength{\arrayrulewidth}{1pt}\rowcolors{2}{cream}{white}
\begin{longtable}{|p{\dimexpr 0.30\linewidth-2\tabcolsep-\arrayrulewidth\relax}|p{\dimexpr 0.62\linewidth-2\tabcolsep-\arrayrulewidth\relax}|}
\hline
\rowcolor{ink}\textcolor{paper}{\textbf{Concept}} & \textcolor{paper}{\textbf{Role}} \\ \hline
\endfirsthead
\hline
\rowcolor{ink}\textcolor{paper}{\textbf{Concept}} & \textcolor{paper}{\textbf{Role}} \\ \hline
\endhead
\lr{LM Head} & Converting the hidden vector into a probability distribution over the vocabulary, with weight tying to the input embedding \\ \hline
\lr{Conditional Generation Head} & The same \lr{LM Head}, but conditioned on an external input sequence through \lr{Cross-Attention} \\ \hline
\lr{Value Head} & Converting the hidden vector into a value number, the basis of reinforcement training (\lr{RLHF/PPO}) \\ \hline
\lr{Sequence/Token Classification Head} & Simple classification heads for text-understanding tasks \\ \hline
Meaning conflation & The fundamental limitation of static embeddings: several meanings squeezed into one vector \\ \hline
\lr{ELMo} & The first successful contextual embedding, based on a shallow bidirectional \lr{LSTM} \\ \hline
\lr{BERT} as an embedding & Using intermediate hidden vectors instead of the prediction heads \\ \hline
\lr{SBERT} & Siamese-network fine-tuning for vectors comparable by cosine similarity \\ \hline
\end{longtable}}

\begin{tcolorbox}[brutal={lime!30}{lime}{The Road Traveled So Far}{check}]
With this chapter, the conceptual loop of this series is complete: from the basic neural network, to static embeddings, to the complete \lr{Transformer} architecture, and now to the prediction heads and the contextual embeddings that show how the same architecture solved the fundamental limitation of static embeddings. This foundation is entirely sufficient for understanding every later stage, from fine-tuning (\lr{Fine-tuning}) to alignment with human feedback (\lr{RLHF}), whose value head we saw in this very chapter.
\end{tcolorbox}


\section{Tracing a Complete Transformer Block with Real Dimensions}
A numerical example clarifies the relationships among the components. Suppose the sequence length is $T=8$, the batch size $B=2$, the model width $d_{\text{model}}=64$, and the number of heads $h=4$. As a result, the width of each head is $d_h=64/4=16$.

\subsection{Input Dimensions and Visualizing the Data Path}
The block input $X$ has shape $[B,T,d_{\text{model}}]=[2,8,64]$. Three linear projections are built with learnable matrices:
\[
Q=XW_Q,\quad K=XW_K,\quad V=XW_V,
\]
which in this example each initially have shape $[2,8,64]$. Then the feature axis is split into four heads and the shape changes to $[2,4,8,16]$. This reshaping creates no new parameter; it only organizes the features among the heads.

\subsection{Computing Attention and Merging the Heads}
For each head:
\[
S=\frac{QK^\top}{\sqrt{16}},\qquad
A=\operatorname{softmax}(S+M),\qquad
O=AV.
\]
The shapes of $S$ and $A$ are $[2,4,8,8]$ and the shape of $O$ is $[2,4,8,16]$. After swapping the head axis and concatenating, the output returns to $[2,8,64]$ and passes through the output projection $W_O$. In causal Attention, $M$ masks future positions with a very large negative value so that their probability after the Softmax is effectively zero.

\subsection{Residual, Normalization, and the Feed-Forward Network}
In a common Pre-LN block:
\[
U=X+\operatorname{MHA}(\operatorname{Norm}(X)),\qquad
Y=U+\operatorname{FFN}(\operatorname{Norm}(U)).
\]
If the FFN expansion factor is 4, the intermediate layer has shape $[2,8,256]$ and the output is mapped back to $[2,8,64]$. In modern blocks, GELU or SwiGLU may be used instead of ReLU, and RMSNorm instead of LayerNorm.

\begin{center}
\begin{tikzpicture}[node distance=7mm, every node/.style={draw,rounded corners,align=center,font=\small,minimum width=35mm,minimum height=7mm}]
\node[fill=cyan!20] (x) {$X:[2,8,64]$};
\node[below=of x,fill=yellow!30] (n1) {Norm};
\node[below=of n1,fill=purple!20] (att) {MHA: four heads, 16 each};
\node[below=of att,fill=lime!25] (r1) {Residual};
\node[below=of r1,fill=yellow!30] (n2) {Norm};
\node[below=of n2,fill=orange!25] (ff) {FFN: 64 $\to$ 256 $\to$ 64};
\node[below=of ff,fill=cyan!20] (y) {$Y:[2,8,64]$};
\draw[->,thick] (x)--(n1);\draw[->,thick](n1)--(att);\draw[->,thick](att)--(r1);\draw[->,thick](r1)--(n2);\draw[->,thick](n2)--(ff);\draw[->,thick](ff)--(y);
\end{tikzpicture}
\end{center}

\subsection{Pre-LN versus Post-LN and the Choice of Normalization}
In Post-LN, normalization is placed after the sum of the Residual path; in Pre-LN, the input of the sublayer is normalized first and the Residual path remains more direct. Pre-LN provides more stable optimization in many deep models, but the final choice depends on the architecture and the training scale. RMSNorm does not subtract the mean and mainly adjusts the RMS scale; so it is simpler, but it is not a fully equivalent replacement for LayerNorm.

\subsection{SwiGLU and the Cost of the FFN}
A common form of SwiGLU is as follows:
\[
\operatorname{SwiGLU}(x)=
\big(\operatorname{Swish}(xW_1)\odot xW_3\big)W_2.
\]
This structure has two linear paths at the input, and its parameter count and FLOPs must be accounted for when comparing architectures. A fair comparison of FFNs should be made under a similar parameter or compute budget.

\subsection{A Dimension-Correctness Checklist}
\begin{itemize}
\item The splitting into heads must preserve the product $h d_h=d_{\text{model}}$.
\item The attention score matrix must have two sequence axes: $T_q\times T_k$.
\item The mask must broadcast correctly over the Batch and Head dimensions.
\item After merging the heads, the feature width must return exactly to $d_{\text{model}}$.
\item The Residual path must have the same shape as the output of the sublayer.
\end{itemize}

\chapter{Decoding Strategies}

\begin{tcolorbox}[brutal={cyan!25}{cyan}{About This Chapter}{info-circle}]
In the chapter on prediction heads, we saw that the language modeling head (\lr{LM Head}) produces, at each step, a complete probability distribution over the entire vocabulary: $P(w_t\mid w_{<t})$. But this probability distribution is not itself the \textcolor{textpurple}{final text}; it is only a probabilistic map. A practical question remains, simple at first glance: \textcolor{textpurple}{exactly which word, among all the words to which this distribution assigns nonzero probability, should we choose at this moment?} And more importantly, when we repeat this choice for thousands of consecutive steps to produce a complete text, how do these local choices affect the overall quality of the final text? This chapter answers exactly this question, called \textcolor{textpurple}{decoding (\lr{Decoding})}, with all the necessary mathematics.
\end{tcolorbox}

\section{Why Decoding Is a Separate and Nontrivial Problem}

\subsection{A Precise Formulation of the Final Goal}

\begin{tcolorbox}[brutal={cyan!25}{cyan}{The Ideal Goal: Finding the Most Probable Complete Sequence}{info-circle}]
To be precise, what we really want is to find the complete sequence $\mathbf{y}^*=(y_1,\dots,y_T)$ whose overall probability (by the chain rule we saw in the embeddings chapter) is maximal:
\[
\mathbf{y}^* = \arg\max_{\mathbf{y}} P(\mathbf{y}\mid\mathbf{x}) = \arg\max_{\mathbf{y}}\prod_{t=1}^{T}P(y_t\mid y_{<t},\mathbf{x})
\]
\end{tcolorbox}

\begin{tcolorbox}[brutal={red!20}{red}{Why This Problem Is Computationally Practically Unsolvable}{exclamation-circle}]
The search space of all possible sequences of length $T$ from a vocabulary of size $|V|$ (which, as we saw in the tokenization chapter, can be tens of thousands) is $|V|^T$, an \textcolor{textred}{exponential, unimaginable} number. For an ordinary vocabulary with $|V|=50{,}000$ and a relatively short text of $T=50$ tokens, the number of possible sequences is $50{,}000^{50}$, a number vastly larger than the number of known atoms in the entire observable universe. \textcolor{textred}{No computer, however powerful, can search this space completely and exactly.} This means the true, exact $\arg\max$ is in practice always incomputable, and all the methods in this chapter are in fact \textcolor{textred}{clever approximations} to this exponential search, each with a different trade-off among quality, speed, and output diversity.
\end{tcolorbox}

\begin{tcolorbox}[brutal={yellow!40}{yellow}{A Useful Analogy for This Whole Chapter}{lightbulb}]
Imagine you are writing a story, and at each sentence you have dozens of possible words to continue with. If you wanted to examine \textcolor{textblue}{all} possible combinations of these choices up to the end of the story to be sure you had written the best story possible, you would effectively never get past the first sentence. Every human in practice uses an \textcolor{textblue}{approximate} strategy for writing: sometimes choosing the most probable next word, sometimes holding several options in mind and deciding later, and sometimes deliberately choosing a less obvious option to make the text more interesting. Decoding strategies are exactly the mathematical, formalized versions of these intuitive behaviors.
\end{tcolorbox}

\needspace{9\baselineskip}
\section{Greedy Decoding}

\begin{tcolorbox}[brutal={cyan!25}{cyan}{The Simplest Possible Strategy}{info-circle}]
Instead of searching the whole exponential space, the simplest possible solution is: at \textcolor{textgreen}{each} step, choose only the most probable word of that step, with no look at the future or return to the past:
\[
\hat{y}_t = \arg\max_{k\in V} P(y_t=k\mid \hat{y}_{<t},\mathbf{x})
\]
\end{tcolorbox}

\subsection{Proof: Why Being Greedy Does Not Necessarily Lead to the Best Complete Sequence}

\begin{tcolorbox}[brutal={red!20}{red}{A Numerical Example That Shows This Problem Exactly}{exclamation-circle}]
Suppose at the first step we have two options: word \lr{A} with probability $P(A)=0.6$ and word \lr{B} with probability $P(B)=0.4$. Greedy decoding will unhesitatingly choose \lr{A}. But suppose the continuations of these two paths are as follows:
\[
P(\text{continuation}\mid A) = 0.1 \quad\Rightarrow\quad P(A,\text{continuation}) = 0.6\times0.1 = 0.06
\]
\[
P(\text{continuation}\mid B) = 0.9 \quad\Rightarrow\quad P(B,\text{continuation}) = 0.4\times0.9 = 0.36
\]
\end{tcolorbox}

\begin{tcolorbox}[brutal={lime!30}{lime}{The Result of This Simple but Striking Example}{check}]
Even though \lr{A} was more probable at the first step, the complete sequence $(B,\text{continuation})$ with probability $0.36$ is far more probable than the sequence $(A,\text{continuation})$ with probability only $0.06$! Because greedy decoding has no look at the future, it \textcolor{textgreen}{definitively and irreversibly loses} this better path. This is exactly the fundamental weakness of greedy algorithms (\lr{Greedy Algorithms}) in algorithm theory: local optimality at each step gives no guarantee of global optimality of the whole path.
\end{tcolorbox}

\subsection{The Famous Practical Problem: Repetition and Degenerate Loops (\lr{Degenerate Repetition})}

\begin{tcolorbox}[brutal={orange!30}{orange}{A Strange Phenomenon That Is Very Common in Practice}{exclamation-triangle}]
One of the best-known empirical weaknesses of greedy decoding (and even of greedy-like decoding such as \lr{Beam Search} with a small beam) is that it often leads to the generation of \textcolor{textorange}{repetitive, looping} text, for instance the endless repetition of a particular phrase. The mathematical explanation of this phenomenon: language models, from their training on natural text, learn that when a phrase has recently appeared in the context, the probability of repeating that same phrase (according to common patterns of natural language, such as repeated rhyme or emphasis) often \textcolor{textorange}{rises}. Once greedy decoding enters this ``probabilistic gravity well,'' because it always chooses the most probable option and that option is again the same repeated phrase, the model is effectively trapped in a \textcolor{textorange}{self-reinforcing loop} with no internal mechanism to exit it.
\end{tcolorbox}

\needspace{9\baselineskip}
\section{Beam Search}

\begin{tcolorbox}[brutal={cyan!25}{cyan}{A Clever Trade-off Between Greed and Exhaustive Search}{info-circle}]
If greedy decoding (which follows only one path) is on one side and exhaustive search (all $|V|^T$ possible paths) is on the other, beam search is exactly a \textcolor{textorange}{clever middle ground}: instead of following only one path, we follow $k$ promising paths \textcolor{textorange}{simultaneously} (where $k$ is called the ``beam width,'' or \lr{Beam Width}).
\end{tcolorbox}

\subsection{The Step-by-Step Algorithm}

\begin{plainbox}{orange!15}{orange}
\begin{enumerate}
\item Start with $k$ initial hypotheses (or just one empty hypothesis).
\item At each step, for each of the $k$ current hypotheses, compute \textbf{all} $|V|$ possible expansions (adding one new word), giving a total of $k\times|V|$ new candidate hypotheses.
\item From these $k\times|V|$ candidates, keep only the top $k$ (by cumulative score) and discard the rest.
\item Repeat steps 2 and 3 until reaching an end marker (such as \lr{[EOS]}, which we saw in the tokenization chapter) or the maximum length.
\item Among the $k$ final hypotheses, the one with the highest cumulative score is the final output.
\end{enumerate}
\end{plainbox}

\textbf{The scoring formula} (using the log-probability instead of directly multiplying probabilities, exactly the numerical-stability trick we saw with \lr{Softmax} in the embeddings chapter, since multiplying hundreds of numbers smaller than 1 quickly underflows the numerical precision of the computer):

\[
\text{score}(\mathbf{y}_{1:t}) = \sum_{i=1}^{t}\log P(y_i\mid y_{<i},\mathbf{x})
\]

\textbf{Computational complexity:} at each step, instead of examining $|V|$ options (as in greedy), $k\times|V|$ options must be examined, so the computational cost is roughly $k$ times that of greedy decoding, but still far smaller than the full exponential space $|V|^T$.

\subsection{Proof: Why \lr{Beam Search} Also Does Not Guarantee Global Optimality (but Is Better Than \lr{Greedy})}

\begin{tcolorbox}[brutal={cyan!25}{cyan}{A Subtle but Important Point}{info-circle}]
\lr{Beam Search} is an \textcolor{textpurple}{extended greedy search algorithm}, not a guaranteed optimal search algorithm; that is, it is still possible that at step $t$ the path that eventually leads to the best complete sequence is dropped from the $k$ retained hypotheses because of its relatively low score at that very step $t$ (before it ``proves'' how good it will later become). However, the larger $k$ is, the more the probability of losing a good path decreases monotonically, and in the limit $k\to|V|^{\infty}$ (which is practically impossible), \lr{Beam Search} converges to exhaustive, exact search.
\end{tcolorbox}

\subsection{A Serious Problem: Length Bias}

\begin{tcolorbox}[brutal={red!20}{red}{Why Raw \lr{Beam Search} Prefers Short Texts}{exclamation-circle}]
Because each $\log P(y_i|\dots)$ is a \textcolor{textred}{negative} number (the logarithm of a probability between 0 and 1 is always negative or zero), the cumulative sum of these numbers in the scoring formula, as \textcolor{textred}{the sequence length $t$ increases}, naturally and regardless of the real quality of the text becomes \textcolor{textred}{more and more negative and smaller}. This means that if we use this raw formula with no adjustment, \lr{Beam Search} systematically prefers \textcolor{textred}{shorter} sequences over longer ones, regardless of their real quality, because every extra token, even if completely probable and correct, makes the cumulative score a little smaller still.
\end{tcolorbox}

\textbf{The solution: length normalization (\lr{Length Normalization}):} instead of the raw sum of log-probabilities, we divide the score by a function of the sequence length:

\[
\text{score}_{\text{norm}}(\mathbf{y}_{1:t}) = \frac{1}{t^\alpha}\sum_{i=1}^{t}\log P(y_i\mid y_{<i},\mathbf{x})
\]

where $\alpha$ (usually between 0.6 and 1) is a hyperparameter that controls the strength of the length penalty: $\alpha=0$ means no normalization (full bias toward shortness), and $\alpha=1$ means full normalization by simple averaging (which may become biased too far in favor of long sequences).

\begin{tcolorbox}[brutal={orange!30}{orange}{Another Limitation: Low Diversity and Generic Texts}{exclamation-triangle}]
Even with length normalization, \lr{Beam Search} (especially with small $k$) has a well-known tendency to produce \textcolor{textorange}{generic, safe, and boring} texts, because it always seeks the most probable paths, and the most probable sequences in natural language are often the most cliched and least diverse sentences (similar to the ``meaning conflation'' phenomenon that we saw with static embeddings in the previous chapter: an over-averaged solution sacrifices information and distinction). This limitation is exactly what the family of stochastic sampling methods, which we see in the rest of this chapter, tries to solve.
\end{tcolorbox}

\needspace{9\baselineskip}
\section{Temperature: Controlling the Sharpness of the Distribution Before Each Decision}

\begin{tcolorbox}[brutal={cyan!25}{cyan}{A Basic Tool Used by All Later Methods}{info-circle}]
Before we reach the stochastic sampling methods, we must introduce a basic tool used in all of them: \textcolor{textpink}{temperature (\lr{Temperature})}, a positive number that slightly modifies the \lr{Softmax} formula (from the first chapter of this series) to let us control how ``sharp'' (concentrated on a few top options) or ``flat'' (spread over more options) the final distribution is.
\end{tcolorbox}

\[
P_T(w_t=k\mid w_{<t}) = \frac{\exp(z_k/T)}{\sum_{j=1}^{|V|}\exp(z_j/T)}
\]

where $\mathbf{z}$ are the same raw logits of the language modeling head (previous chapter), and $T>0$ is the sampling temperature.

\subsection{Proof of the Two Limiting Cases}

\begin{tcolorbox}[brutal={cyan!25}{cyan}{Case One: $T\to0$ (Complete Return to Greedy Decoding)}{info-circle}]
When $T\to0$, the term $z_k/T$ tends to $+\infty$ for the largest $z_k$ and remains infinitely smaller relative to it for the others. By the same limiting argument we saw for the numerical stability of \lr{Softmax} in the embeddings chapter, this means:
\[
\lim_{T\to0^+} P_T(w_t=k) = \begin{cases}1 & k=\arg\max_j z_j\\0 & \text{otherwise}\end{cases}
\]
That is, a very low temperature is exactly equivalent to greedy decoding: sampling from this distribution always selects exactly the most probable word.
\end{tcolorbox}

\begin{tcolorbox}[brutal={cyan!25}{cyan}{Case Two: $T\to\infty$ (a Completely Uniform Distribution)}{info-circle}]
When $T\to\infty$, all the terms $z_k/T\to0$ (regardless of the relative size of the $z_k$), so $\exp(z_k/T)\to\exp(0)=1$ for all $k$, which means:
\[
\lim_{T\to\infty} P_T(w_t=k) = \frac{1}{|V|} \qquad \forall k
\]
That is, a very high temperature erases all the model's learned information about the relative probability of words and turns into a completely random, uniform choice over the entire vocabulary, producing text that is effectively meaningless.
\end{tcolorbox}

\begin{tcolorbox}[brutal={yellow!40}{yellow}{The Effect of Temperature on the Entropy of the Distribution}{lightbulb}]
It can be shown that as $T$ increases, the Shannon entropy of $P_T$ (with which we became familiar in the embeddings chapter and the \lr{Transformer} architecture chapter) \textcolor{textblue}{increases monotonically}; a higher temperature always creates more uncertainty in the choice of the next word. This is exactly the tool that users of large-language-model \lr{API}s (such as the \lr{temperature} parameter in the \lr{OpenAI API}) directly adjust to control ``creativity versus predictability'' of the generated text.
\end{tcolorbox}

\needspace{9\baselineskip}
\section{\lr{Top-k} Sampling}

\begin{tcolorbox}[brutal={cyan!25}{cyan}{The Main Idea: Cutting the Long Tail of the Distribution}{info-circle}]
A fundamental problem with directly sampling from the whole \lr{Softmax} distribution (even with an appropriate temperature) is that the vocabulary can have tens of thousands of words, and even words with very, very small probability (mostly completely irrelevant and meaningless in that context) still have a nonzero chance of being selected, and over the long horizon of text generation, this ``long tail'' of small probabilities can cumulatively lead to the choice of a completely inappropriate word. \textcolor{textpurple}{\lr{Top-k} sampling} cuts this tail directly.
\end{tcolorbox}

\textbf{Formulation:} first we keep only the $k$ most probable words (removing the rest entirely), then renormalize the distribution over those same $k$ words:

\[
V^{(k)} = \{k \text{ top words according to } P(w_t=k\mid w_{<t})\}
\]

\[
P_{\text{top-}k}(w_t=j) = \begin{cases}\dfrac{P(w_t=j)}{\sum_{i\in V^{(k)}}P(w_t=i)} & j\in V^{(k)}\\0 & j\notin V^{(k)}\end{cases}
\]

\begin{tcolorbox}[brutal={red!20}{red}{The Fundamental Problem: A Fixed $k$ Is Not Suitable for Varying Distributions}{exclamation-circle}]
Suppose that at some step the model is very \textcolor{textred}{confident} about the next word (for instance after ``Good morning'' almost always a punctuation mark or a limited set of words follows); the distribution is very \textcolor{textred}{sharp} and perhaps only 2--3 words have meaningful probability. If $k=50$ is fixed, 47 irrelevant and meaningless words also enter the sampling pool and get a (small) chance of being chosen. Conversely, at a step where the model is truly \textcolor{textred}{uncertain} (a very flat, spread-out distribution, dozens of reasonable options), the same fixed $k=50$ may be too \textcolor{textred}{restrictive} and wrongly eliminate other reasonable options ranked 51 and beyond.
\end{tcolorbox}

\needspace{9\baselineskip}
\section{Nucleus Sampling, or \lr{Top-p}}

\begin{tcolorbox}[brutal={lime!30}{lime}{A Solution That Adapts Automatically to the Shape of the Distribution}{check}]
Nucleus sampling (introduced by Holtzman et al. in 2019) solves exactly this inflexibility of \lr{Top-k}: instead of fixing the \textcolor{textgreen}{number} of candidate words, it fixes their \textcolor{textgreen}{cumulative probability mass}.
\end{tcolorbox}

\textbf{Precise formulation:} we sort the words from most probable to least probable and choose the smallest set $V^{(p)}$ whose total probability is greater than or equal to a threshold $p$ (usually between 0.9 and 0.95):

\[
V^{(p)} = \min\left\{V'\subseteq V : \sum_{j\in V'} P(w_t=j\mid w_{<t}) \geq p\right\}
\]

(this ``nucleus'' is built uniquely by including words in descending order of probability until the cumulative sum reaches $p$). Then, exactly as in \lr{Top-k}, we renormalize the distribution over this set and sample from it:

\[
P_{\text{top-}p}(w_t=j) = \begin{cases}\dfrac{P(w_t=j)}{\sum_{i\in V^{(p)}}P(w_t=i)} & j\in V^{(p)}\\0 & j\notin V^{(p)}\end{cases}
\]

\subsection{Proof of the Adaptive Property: A Direct Numerical Comparison with \lr{Top-k}}

\begin{tcolorbox}[brutal={yellow!40}{yellow}{Example 1: A Very Sharp Distribution (a Confident Model)}{lightbulb}]
Suppose the probabilities of the top four words are $[0.9, 0.05, 0.03, 0.02, \dots]$. With $p=0.95$: the cumulative sum after the first word ($0.9$) has not yet reached $0.95$, so the second word is added too ($0.9+0.05=0.95$), exactly where the threshold is met, so \textcolor{textgreen}{the nucleus contains only 2 words}. Note that \lr{Top-k} with fixed $k=50$ would still have kept 50 words (including 48 nearly meaningless ones) in the pool.
\end{tcolorbox}

\begin{tcolorbox}[brutal={yellow!40}{yellow}{Example 2: A Flat, Spread-Out Distribution (an Uncertain Model)}{lightbulb}]
Suppose 20 words each have approximately equal probability $0.05$ (sum = 1). With $p=0.95$: we must add about 19 words to reach a total of $0.95$, so \textcolor{textgreen}{the nucleus contains almost all 20 words}. Here, unlike the previous example, \lr{Top-k} with fixed $k=5$ would wrongly remove many reasonable, nearly equiprobable options.
\end{tcolorbox}

\begin{tcolorbox}[brutal={lime!30}{lime}{The Result of These Two Examples}{check}]
These two examples clearly show that \lr{Top-p} adjusts the effective size of the sampling pool \textcolor{textgreen}{automatically and dynamically} according to the real sharpness or flatness of the distribution at that moment, exactly the flexibility that \lr{Top-k} with a fixed $k$ cannot in principle offer. For this reason, \lr{Top-p} (often combined with a moderate temperature) is today a more common standard than pure \lr{Top-k} in most user interfaces and \lr{API}s of large language models.
\end{tcolorbox}

\needspace{9\baselineskip}
\section{Complementary Techniques: Repetition Penalty and Contrastive Search}

\subsection{Repetition Penalty}

\begin{tcolorbox}[brutal={cyan!25}{cyan}{A Direct Solution to the Repetition-Loop Problem}{info-circle}]
A reminder from the greedy decoding section: models tend to get stuck in repetitive loops. A simple, direct solution is to \textcolor{textred}{penalize} the logits of words that have \textcolor{textred}{already} appeared in the same sequence, before applying \lr{Softmax}:
\[
z_k' = \begin{cases}z_k/\theta & \text{if } z_k>0 \text{ and } k \text{ has appeared before}\\z_k\times\theta & \text{if } z_k<0 \text{ and } k \text{ has appeared before}\\z_k & \text{otherwise}\end{cases}
\]
where $\theta>1$ is the penalty factor; this formula (used in common implementations such as the \lr{Hugging Face} library) is designed so that, regardless of the sign of the raw logit, the final value is always \textcolor{textred}{decreased}.
\end{tcolorbox}

\textbf{Simplified versions common in commercial \lr{API}s:} instead of multiplication, one can subtract a constant value directly, exactly what the parameters \lr{frequency\_penalty} and \lr{presence\_penalty} in the \lr{OpenAI API} do:

\[
z_k' = z_k - \alpha\cdot\text{count}(k) - \beta\cdot\mathbb{1}[\text{count}(k)>0]
\]

where the first term (with coefficient $\alpha$) penalizes in proportion to the \textbf{number of times} of repetition (\lr{Frequency Penalty}), and the second term (with coefficient $\beta$) penalizes based only on \textbf{presence or absence} (even once) (\lr{Presence Penalty}), a subtle distinction that provides separate control over ``preventing the frequent repetition of one particular word'' versus ``encouraging the introduction of completely new topics.''

\subsection{Contrastive Search}

\begin{tcolorbox}[brutal={yellow!40}{yellow}{A Clever Combination of Model Probability and Semantic Similarity}{lightbulb}]
Contrastive search (Su et al., 2022) introduces an interesting idea: instead of relying solely on model probability, it uses the \textcolor{textblue}{cosine similarity} (the same tool we examined fully in the embeddings chapter) in the space of hidden vectors to directly penalize \textcolor{textblue}{semantic repetition} (not just surface repetition of words).
\end{tcolorbox}

\textbf{Formulation:} at each step, among the $k$ most probable candidates (according to model probability), the word that maximizes this combined criterion is chosen:

\[
y_t = \arg\max_{v\in V^{(k)}}\Big\{(1-\alpha)\cdot P(v\mid \mathbf{y}_{<t}) - \alpha\cdot\max_{1\leq j<t}\text{cosine\_sim}\big(\mathbf{h}_v,\mathbf{h}_{y_j}\big)\Big\}
\]

where $\mathbf{h}_v$ is the hidden vector of candidate $v$ (if it were chosen) and $\mathbf{h}_{y_j}$ is the hidden vector of previously generated tokens; the second term is exactly the ``degeneration penalty'' (\lr{Degeneration Penalty}) that penalizes candidates that are semantically (not merely in surface appearance) too similar to what has already been said.

\begin{tcolorbox}[brutal={cyan!25}{cyan}{Why This Method Is Conceptually Interesting}{info-circle}]
For the first time in this chapter, this method directly combines, in one single decision criterion, two tools we built in two completely different chapters of this series: \textcolor{textpurple}{the \lr{Softmax} probability of the language modeling head} (the prediction-heads chapter) and \textcolor{textpurple}{cosine similarity in the embedding space} (the embeddings chapter); a good sign of how the different concepts of this series are used together in practice.
\end{tcolorbox}

\needspace{6\baselineskip}
\subsection{A Comprehensive Comparison Table and Selection Guide}

{\small\setlength{\tabcolsep}{4pt}\arrayrulecolor{ink}\setlength{\arrayrulewidth}{1pt}\rowcolors{2}{cream}{white}
\begin{longtable}{|p{\dimexpr 0.1864\linewidth-2\tabcolsep-\arrayrulewidth\relax}|p{\dimexpr 0.2135\linewidth-2\tabcolsep-\arrayrulewidth\relax}|p{\dimexpr 0.1280\linewidth-2\tabcolsep-\arrayrulewidth\relax}|p{\dimexpr 0.2103\linewidth-2\tabcolsep-\arrayrulewidth\relax}|p{\dimexpr 0.2135\linewidth-2\tabcolsep-\arrayrulewidth\relax}|}
\hline
\rowcolor{ink}\textcolor{paper}{\textbf{Method}} & \textcolor{paper}{\textbf{Main determinant}} & \textcolor{paper}{\textbf{Output diversity}} & \textcolor{paper}{\textbf{Main risk}} & \textcolor{paper}{\textbf{Common use}} \\ \hline
\endfirsthead
\hline
\rowcolor{ink}\textcolor{paper}{\textbf{Method}} & \textcolor{paper}{\textbf{Main determinant}} & \textcolor{paper}{\textbf{Output diversity}} & \textcolor{paper}{\textbf{Main risk}} & \textcolor{paper}{\textbf{Common use}} \\ \hline
\endhead
\lr{Greedy} & Only the most probable option & Very low & Repetition, getting stuck in loops & Quick tests, tasks with a definite answer (such as code) \\ \hline
\lr{Beam Search} & $k$ probable paths simultaneously & Low to moderate & Generic, boring text; length bias & Machine translation, accurate summarization \\ \hline
\lr{Top-k} & A fixed top-$k$ words & Moderate & No adaptation to the shape of the distribution & Creative generation with simple control \\ \hline
\lr{Top-p (Nucleus)} & Cumulative probability threshold $p$ & Moderate to high & At high $p$, an inappropriate choice is still possible & Today's standard in most chatbots \\ \hline
\lr{Contrastive Search} & Combination of probability and semantic contrast & High, with coherence & Higher computational cost & Long-text generation with reduced semantic repetition \\ \hline
\end{longtable}
}

\begin{tcolorbox}[brutal={lime!30}{lime}{A General Guiding Principle}{check}]
In general, for tasks that have \textcolor{textgreen}{one specific ``correct'' answer} (accurate translation, faithful summarization, code generation), \textcolor{textgreen}{deterministic and conservative} methods (\lr{Greedy} or \lr{Beam Search} with length normalization) are usually preferred. For tasks where \textcolor{textgreen}{diversity and creativity} matter (story writing, brainstorming, natural conversation), a combination of \textcolor{textgreen}{moderate temperature together with \lr{Top-p}} usually gives the best result; this is exactly the default setting used by most of today's user interfaces to large language models.
\end{tcolorbox}

\needspace{6\baselineskip}
\section{Chapter Summary}

{\small\setlength{\tabcolsep}{4pt}\arrayrulecolor{ink}\setlength{\arrayrulewidth}{1pt}\rowcolors{2}{cream}{white}
\begin{longtable}{|p{\dimexpr 0.4081\linewidth-2\tabcolsep-\arrayrulewidth\relax}|p{\dimexpr 0.5375\linewidth-2\tabcolsep-\arrayrulewidth\relax}|}
\hline
\rowcolor{ink}\textcolor{paper}{\textbf{Concept}} & \textcolor{paper}{\textbf{Role}} \\ \hline
\endfirsthead
\hline
\rowcolor{ink}\textcolor{paper}{\textbf{Concept}} & \textcolor{paper}{\textbf{Role}} \\ \hline
\endhead
Ideal goal $\arg\max P(\mathbf{y})$ & Incomputable because of the exponential space $|V|^T$ \\ \hline
\lr{Greedy Decoding} & Fast but with no guarantee of global optimality, prone to repetitive loops \\ \hline
\lr{Beam Search} & Searching $k$ parallel paths, requires length normalization \\ \hline
\lr{Temperature} & Controlling the sharpness/flatness of the distribution, with the two limiting cases \lr{Greedy} and uniform \\ \hline
\lr{Top-k} & A fixed cut on the number of candidates, no adaptation to the shape of the distribution \\ \hline
\lr{Top-p (Nucleus)} & An adaptive cut based on cumulative probability, today's standard \\ \hline
\lr{Repetition Penalty} & A direct logit penalty for repeated words \\ \hline
\lr{Contrastive Search} & Combining model probability with cosine similarity to reduce semantic repetition \\ \hline
\end{longtable}
}

\begin{tcolorbox}[brutal={lime!30}{lime}{A Final Look}{check}]
This chapter showed that even after the \lr{Transformer} architecture has been fully built and carefully trained (previous chapters), one more decision layer, decoding, is still needed to get from a statistical probability distribution to a final, readable text. Choosing the right decoding strategy affects a user's final experience of an \lr{LLM}-based system as much as the quality of the model itself.
\end{tcolorbox}

\section*{Engineering Extension: Generation Control and the Inference Budget}
\subsection*{Choosing a Decoding Strategy}
Greedy decoding is suited to deterministic, low-cost output, but it limits diversity. Beam search keeps several probable paths and is useful in structured tasks, but it costs more and does not necessarily produce more natural text. Sampling with temperature and top-p creates diversity; raising them increases the probability of unreliable output. The tuning must be done against the task's metric, not with a single fixed value for all applications.
\subsection*{Stopping, Repetition, and Format Constraints}
Early stopping, end tokens, length limits, and constrained decoding affect quality and cost. In generating JSON or code, do not confuse syntactic validity with semantic validity: the output may be valid JSON but wrong in its fields or values. After generation, parsing, schema validation, and business-rule checks are necessary.
\begin{examplebox} For structured output, build three control layers: constraints at generation time, parsing and schema validation, and finally a semantic check of the values. \end{examplebox}

\section{Structured Decoding and Accelerating Generation}
\subsection{Constrained Generation and Structured Output}
In Constrained Decoding, the set of allowed tokens at each step is restricted by a syntactic or semantic constraint. For generating JSON, a grammar or a state machine can be used so that the model cannot produce an inconsistent token at a position where a key, a colon, or a specific value is expected. The syntactic validity of JSON does not guarantee semantic correctness or the admissibility of the values; so after parsing, Schema validation and business rules must also be run.

\subsection{Stop Sequences and Controlled Termination}
A Stop Sequence is a stopping string or pattern that ends generation when observed. It should be clear whether the stop sequence is kept in or removed from the final output; also, the stop sequence may appear in quoted text or user content. To prevent premature stopping, separate message boundaries and the model's end-of-turn token from ordinary strings.

\subsection{Speculative Decoding}
In speculative decoding, a smaller model produces several proposed tokens and the main model verifies them in batch. The accepted tokens are kept and, at the first disagreement, the continuation is corrected with the main model's distribution. The goal is to reduce the number of serial steps of the large model, not to change the final output distribution. The real benefit depends on the speed of the proposer model, the acceptance rate, and the verification cost.

\subsection{Testing the Effect of Sampling on Quality and Diversity}
To compare Temperature, Top-k, and Top-p, define a fixed set of prompts, several random seeds, and separate measures of quality, diversity, and reproducibility. Comparing a single sample is not reliable. In sensitive applications, the output should be evaluated, besides linguistic quality, for structural rules, factuality, and safety policy.

\chapter{LLM Challenges and Limitations}

\begin{tcolorbox}[brutal={cyan!25}{cyan}{About This Chapter}{info-circle}]
In the previous chapters, we built, one by one and with full care, all the pieces needed to construct a large language model (\lr{LLM}): the neural network and \lr{Backpropagation}, embeddings and tokenization, the complete \lr{Transformer} architecture with \lr{Self-Attention}, and the prediction heads. Now it is time to step back and ask: \textcolor{textpurple}{when we put all these pieces together, what exactly do we get, and what fundamental, inherent limitations does it have?} This chapter begins with a precise, quantitative definition of an \lr{LLM}, and then examines seven main challenges, from hallucination to failure in multi-step reasoning, with the same mathematical depth we have maintained throughout this series.
\end{tcolorbox}

\section{What Is an \lr{LLM} Itself? A Precise and Quantitative Definition}

\begin{tcolorbox}[brutal={cyan!25}{cyan}{A Compact Definition to Begin With}{info-circle}]
A \textcolor{textblue}{large language model (\lr{Large Language Model})} is nothing but: a neural network based on the \lr{Transformer} architecture (usually of the \lr{Decoder-Only} type that we saw in the \lr{Transformer} architecture chapter), with \textcolor{textblue}{billions of parameters}, trained with the simple objective of \textcolor{textblue}{next-token prediction} (the same $P(w_t|w_{<t})$ that we know from the embeddings chapter) on a huge volume of raw text (usually trillions of tokens collected from the internet, books, and programming code).
\end{tcolorbox}

\subsection{Scaling Laws (\lr{Scaling Laws}): The Mathematical Relationship Between Size and Quality}

\begin{tcolorbox}[brutal={cyan!25}{cyan}{Why ``Large'' Matters at All}{info-circle}]
One of the most important discoveries of the past decade in this field is the existence of a \textcolor{textblue}{predictable and regular} mathematical relationship between model size, data volume, amount of computation, and the final quality of the model (measured by \lr{Loss} or \lr{Perplexity}, which we met in the previous chapter), a relationship known as the \textcolor{textblue}{scaling law (\lr{Scaling Law})}.
\end{tcolorbox}

Kaplan and colleagues (\lr{OpenAI}, 2020) showed that the model's error (\lr{Loss}) follows a \textbf{power law (\lr{Power Law})} in the model size $N$ (number of parameters), data size $D$ (number of training tokens), and amount of computation $C$:

\[
L(N) = \left(\frac{N_c}{N}\right)^{\alpha_N}, \qquad L(D) = \left(\frac{D_c}{D}\right)^{\alpha_D}
\]

where $N_c, D_c, \alpha_N, \alpha_D$ are empirical constants (with $\alpha_N\approx0.076$ and $\alpha_D\approx0.095$ according to the original paper's estimates).

\begin{tcolorbox}[brutal={orange!30}{orange}{An Important Revision: The \lr{Chinchilla} Law (2022)}{exclamation-triangle}]
In a famous paper (``\lr{Training Compute-Optimal Large Language Models}''), the \lr{DeepMind} team showed that early research had focused too much on \textcolor{textorange}{making the model bigger} ($N$) and had not increased the data volume ($D$) in proportion. With a fixed compute budget $C\approx6ND$ (a standard approximation for the computational cost of training a \lr{Transformer}), the optimal values of $N$ and $D$ should grow \textcolor{textorange}{at approximately equal rates}:
\[
N_{\text{opt}} \propto C^{0.5}, \qquad D_{\text{opt}} \propto C^{0.5}
\]
This finding showed that many large models of that era (such as \lr{GPT-3}) were statistically \textcolor{textorange}{``undertrained'' (\lr{Undertrained})}; that is, with the same compute budget, if the model had been slightly smaller but trained on far more data, better quality would have been obtained. The \lr{Chinchilla} model (with 70 billion parameters, but trained on a far larger amount of data than was usual at the time) in practice proved exactly this claim.
\end{tcolorbox}

\subsection{The Phenomenon of Emergent Abilities}

\begin{tcolorbox}[brutal={yellow!40}{yellow}{When Quantity Turns into Quality}{lightbulb}]
One of the most interesting observations about \lr{LLM}s is that some abilities (such as multi-step reasoning, solving simple math problems, or following complex instructions) appear \textcolor{textblue}{suddenly}, only after the model scale passes a certain threshold, rather than gradually and linearly. This phenomenon is called an \textcolor{textblue}{emergent ability (\lr{Emergent Ability})}: models smaller than a certain threshold perform near chance, but models larger than that threshold suddenly reach acceptable performance, a behavior that none of the simple (continuous and smooth) \lr{Scaling Law} formulas predicts by itself.
\end{tcolorbox}

\subsection{The Complete Training Pipeline of a Modern \lr{LLM}}

\begin{tcolorbox}[brutal={cyan!25}{cyan}{Three Main Stages, Directly Linked to Earlier Chapters}{info-circle}]
\begin{plainbox}{blue!15}{blue}
\textbf{1. Pretraining (\lr{Pretraining}):} self-supervised (\lr{Self-Supervised}) training on raw text with the \lr{Causal Language Modeling} objective, exactly the same $\mathcal{L}_{\text{CLM}}=-\sum_t\log P(w_t|w_{<t})$ that we saw with the language modeling head in the \lr{Transformer} architecture chapter. This stage swallows almost all of the training's computational and data cost.
\vspace{0.4em}

\textbf{2. Supervised Fine-Tuning (\lr{Supervised Fine-Tuning}, or \lr{SFT}):} training on a smaller set of high-quality instruction-response pairs (written or reviewed by humans), so that the model learns to respond to instructions helpfully instead of merely ``continuing the text.''
\vspace{0.4em}

\textbf{3. Reinforcement Learning from Human Feedback (\lr{RLHF}):} using a reward model (trained from human preference comparisons) and the \lr{PPO} algorithm, together with the value head that we saw fully in the previous chapter, to align the model's final behavior with subtler human preferences (helpfulness, harmlessness, honesty).
\end{plainbox}
\end{tcolorbox}

\begin{tcolorbox}[brutal={lime!30}{lime}{A Key Point Before Continuing}{check}]
With this precise definition in hand, a very large statistical estimator of $P(w_t|w_{<t})$, trained with the maximum likelihood principle on textual data, many of the limitations we examine in the rest of this chapter no longer seem surprising; rather, they are \textcolor{textgreen}{the logical and nearly unavoidable consequences of this very basic definition}.
\end{tcolorbox}

\needspace{9\baselineskip}
\section{Hallucination: When the Model Lies with Complete Confidence}

\begin{tcolorbox}[brutal={cyan!25}{cyan}{A Precise Definition}{info-circle}]
\textcolor{textred}{Hallucination (\lr{Hallucination})} refers to the model's generation of content that is grammatically perfectly fluent and plausible, but incorrect with respect to facts (relative to the real world) or faithfulness (relative to the input source), and the model produces this content with the same confidence and fluency with which it produces correct content, with no visible sign of doubt.
\end{tcolorbox}

\subsection{Two Main Types of Hallucination}

\begin{plainbox}{red!12}{red}
\textbf{1. Intrinsic hallucination (\lr{Intrinsic Hallucination}):} the model's answer is directly in \textbf{contradiction} with the input text (for example, a document given for summarization); the model says something exactly contrary to what appeared in the source.
\vspace{0.4em}

\textbf{2. Extrinsic hallucination (\lr{Extrinsic Hallucination}):} the model's answer adds something that is neither confirmed nor refuted by the input source, information that comes from ``elsewhere'' (the model's internal parameters, not the current input text) and may be right or wrong.
\end{plainbox}

\begin{tcolorbox}[brutal={cyan!25}{cyan}{A Complementary Distinction: Factuality versus Faithfulness Hallucination}{info-circle}]
From another angle, hallucination can be divided into \textcolor{textpurple}{factuality hallucination (\lr{Factuality Hallucination})}, where the model says something that contradicts general knowledge and the facts of the outside world (for example an incorrect date of an event), and \textcolor{textpurple}{faithfulness hallucination (\lr{Faithfulness Hallucination})}, where the model has specifically failed to remain faithful to its instruction or input document. These two classifications can overlap but differ in detection method and root-cause analysis.
\end{tcolorbox}

\subsection{The Mathematical Roots of Hallucination: Why This Phenomenon Is Nearly Unavoidable}

\begin{tcolorbox}[brutal={red!20}{red}{Root One: The Training Objective Is ``Fluency,'' Not ``Truthfulness''}{exclamation-circle}]
A reminder from earlier chapters: the pretraining loss function of an \lr{LLM} is \lr{Cross-Entropy} on next-token prediction:
\[
\mathcal{L}_{\text{CLM}} = -\sum_t\log P(w_t\mid w_{<t})
\]
This formula has \textcolor{textred}{no explicit mechanism for measuring ``factual correctness''}; it measures only whether the predicted token matches the actual token of the training text. If the training text contains a false claim (which is very common on the internet), or even if the training text is entirely correct but the model, at generation time, produces a ``statistically plausible'' but actually false sequence (because statistically, linguistically, this sequence resembles other correct sentences it has seen), there is no corrective signal in the training process itself that penalizes this.
\end{tcolorbox}

\begin{tcolorbox}[brutal={red!20}{red}{Root Two: No Internal Mechanism for ``Knowing That It Does Not Know''}{exclamation-circle}]
At each step, the model is forced to produce a complete probability distribution over \textcolor{textred}{all} $|V|$ words of the vocabulary (per the \lr{Softmax} formula of the previous chapter), even when it has no reliable information about the correct answer. \lr{Softmax}, like any valid probability distribution, must sum to exactly 1; it cannot say ``I really don't know'' in a form different from a distribution over the available options. This is exactly the structural limitation of \lr{Softmax} that we met in the \lr{Transformer} architecture chapter while discussing the \lr{Attention Sink} (the ``off-by-one hypothesis''); the same fundamental problem reappears here at the level of word generation.
\end{tcolorbox}

\begin{tcolorbox}[brutal={red!20}{red}{Root Three: Exposure Bias (\lr{Exposure Bias}) and Error Accumulation}{exclamation-circle}]
During training, the model always faces the \textcolor{textred}{real and correct} sequence of the training text (a method called \lr{Teacher Forcing}). But at real inference time, the model must continue on \textcolor{textred}{its own generated sequence} (which may already contain slight errors). This mismatch between training and inference is called \textcolor{textred}{\lr{Exposure Bias}}; a small initial error can gradually accumulate and amplify over a long generation (similar to the butterfly effect in dynamical systems sensitive to initial conditions).
\end{tcolorbox}

\subsection{Methods for Detecting Hallucination}

\begin{tcolorbox}[brutal={yellow!40}{yellow}{Method One: Uncertainty Based on the Entropy of the Output Distribution}{lightbulb}]
A reminder from the embeddings chapter: the Shannon entropy of a distribution measures its ``uncertainty'':
\[
H(P(\cdot|w_{<t})) = -\sum_{k=1}^{|V|} P(w_t=k|w_{<t})\log P(w_t=k|w_{<t})
\]
If this entropy is very high for a particular token (especially tokens carrying important facts such as names, dates, and numbers), it is a sign that the model is \textcolor{textblue}{hesitating} among several different options, a possible sign of hallucination. This method is simple but has an important limitation: the model can be completely wrong even with very \textcolor{textblue}{low} entropy (that is, high confidence), a phenomenon called \textcolor{textblue}{confident hallucination (\lr{Confident Hallucination})}.
\end{tcolorbox}

\begin{tcolorbox}[brutal={yellow!40}{yellow}{Method Two: Self-Consistency via Multiple Sampling (\lr{Self-Consistency})}{lightbulb}]
The idea: instead of asking the question once, we ask the same question $M$ times independently at a higher sampling temperature (\lr{Temperature}) and compare the answers with one another:
\[
\text{Consistency Score} = \frac{1}{\binom{M}{2}}\sum_{i<j} \text{sim}(y_i, y_j)
\]
where $\text{sim}$ can be direct textual similarity or even the cosine similarity of sentence embeddings (according to the embeddings chapter). If the answers are strongly \textcolor{textpurple}{inconsistent} (high dispersion), this is a strong sign of hallucination, because if the model really ``knew,'' we would expect most samples to converge to the same correct answer. This idea is the basis of a method called \lr{SelfCheckGPT}.
\end{tcolorbox}

\begin{tcolorbox}[brutal={yellow!40}{yellow}{Method Three: Verification Based on External Retrieval}{lightbulb}]
The strongest practical approach: directly comparing the generated claim with an external, trustworthy source (a database, web search, or reference document), by extracting atomic claims from the model's answer and checking whether these claims can be \textcolor{textgreen}{entailed (\lr{Entailment})} from the retrieved sources, using a natural language inference (\lr{Natural Language Inference}, or \lr{NLI}) model, which can itself be a fine-tuned \lr{BERT} (as in the previous chapter).
\end{tcolorbox}

\needspace{9\baselineskip}
\section{The Context Window Limitation}

\begin{tcolorbox}[brutal={cyan!25}{cyan}{A Direct Recall from the \lr{Transformer} Architecture Chapter}{info-circle}]
In the \lr{Transformer} architecture chapter, we proved precisely that \lr{Self-Attention} has computational complexity $O(n^2 d_k)$, \textcolor{textorange}{quadratic in the sequence length $n$}. This means that every \lr{LLM} has a specific maximum input length (\lr{Context Window} or \lr{Context Length}), for example 4096, 32000, or, in newer models, hundreds of thousands of tokens, beyond which either the model cannot process at all, or the computational and memory cost grows to an intolerable degree.
\end{tcolorbox}

\subsection{Why Merely ``Increasing the Number'' Is Not a Sufficient Solution}

\begin{tcolorbox}[brutal={orange!30}{orange}{Two Separate Obstacles: Computational and Qualitative}{exclamation-triangle}]
Even if computational resources for increasing the context window length are available, there are two separate obstacles: \textcolor{textorange}{the first obstacle (computational)}: the $O(n^2)$ cost quickly becomes unmanageable (for $n=100{,}000$, the \lr{Attention} matrix has 10 billion elements, for just one layer and one head). \textcolor{textorange}{The second obstacle (qualitative)}: the very phenomena of \lr{Attention Dilution} and \lr{Lost in the Middle} that we proved with the entropy formula in the \lr{Transformer} architecture chapter: even if the computation is possible, the real quality of using distant information in a very long context often drops noticeably.
\end{tcolorbox}

\subsection{Solution One: Sliding Window Attention}

\begin{tcolorbox}[brutal={yellow!40}{yellow}{The Main Idea}{lightbulb}]
Instead of letting each token attend to \textcolor{textblue}{all} $n$ other tokens, we force each token to attend only to the $w$ most recent tokens (a local window of fixed size), exactly as if, instead of reading a whole book to understand one sentence, you review only the few preceding paragraphs.
\end{tcolorbox}

\textbf{Formulation:} instead of only blocking the future (the causal mask we saw in the previous chapter), the \lr{Attention} mask also blocks every position outside the window:

\[
S_{ij}^{\text{sliding}} = \begin{cases}S_{ij} & \max(0,i-w)\leq j\leq i \\ -\infty & \text{otherwise}\end{cases}
\]

which reduces the computational complexity from $O(n^2 d_k)$ to $O(n\cdot w\cdot d_k)$, that is, \textbf{linear} in the total sequence length (instead of quadratic), at the price of losing direct access to very distant information.

\begin{tcolorbox}[brutal={cyan!25}{cyan}{A Compensating Point: Information Propagation Through Deep Layers}{info-circle}]
Although each layer has only a local view $w$, in an $L$-layer network the ``effective field of view'' (\lr{Receptive Field}) grows with network depth, exactly like convolutional networks: after $L$ layers, information can be transferred indirectly (through a chain of intermediate layers) from a distance of up to $L\times w$ tokens. This idea is exactly the principle that models such as \lr{Mistral} (with sliding window attention) have used.
\end{tcolorbox}

\subsection{Solution Two: Positional Interpolation}

\begin{tcolorbox}[brutal={cyan!25}{cyan}{A Different Problem: Generalizing to Unseen Lengths}{info-circle}]
Suppose a model with \lr{RoPE} (which we examined with the full complex-rotation proof in Part Two of the \lr{Transformer} architecture chapter) has been trained on sequences up to a maximum of $L_{\max}$ tokens. If we want to use this model, without a full, expensive retraining, for much longer sequences (say $4\times L_{\max}$), its performance drops sharply, because positions above $L_{\max}$ were never seen during training, and the rotation angles that \lr{RoPE} produces for these positions are completely outside the distribution the model is familiar with.
\end{tcolorbox}

\textbf{The positional interpolation formula (Chen et al., 2023):} instead of directly using the raw position $m$ in the \lr{RoPE} formula, we shrink it by a scale factor $s=L_{\max}/L_{\text{new}}$ (where $L_{\text{new}}$ is the new, larger desired length):

\[
\theta_m^{\text{interpolated}} = \left(\frac{L_{\max}}{L_{\text{new}}}\right)\cdot m\cdot\theta_i = s\cdot m\cdot\theta_i
\]

\begin{tcolorbox}[brutal={lime!30}{lime}{Why This Simple Trick Works}{check}]
With this change, even if the raw position $m$ goes up to $L_{\text{new}}$ (say four times $L_{\max}$), the effective angle $s\cdot m\cdot\theta_i$ never leaves the range the model saw during training (that is, the equivalent of the angles corresponding to $m\leq L_{\max}$); we are effectively \textcolor{textgreen}{``compressing''} the new positions so they fit within the same angular range familiar to the model, instead of forcing the model into \textcolor{textgreen}{extrapolation (\lr{Extrapolation})} to completely unseen angles, and neural networks, according to the intuition about generalization that we saw in the first chapter of this series, usually do far better at \textcolor{textgreen}{interpolation} (filling in between seen points) than at \textcolor{textgreen}{extrapolation} (going beyond the seen territory). An interesting point: this method works with almost no retraining (or only a small amount of extra fine-tuning), a surprisingly cheap solution to a problem that at first glance seemed very expensive.
\end{tcolorbox}

\begin{tcolorbox}[brutal={cyan!25}{cyan}{Other Complementary Solutions}{info-circle}]
Beyond these two main methods, other research has also been done along this path: \textcolor{textpurple}{\lr{ALiBi} (\lr{Attention with Linear Biases})}, which instead of any additive position encoding directly adds a linear penalty proportional to distance to the raw \lr{Attention} score ($S_{ij}-m\cdot|i-j|$, with $m$ a fixed slope specific to each head) and generalizes naturally to unseen lengths; and \textcolor{textpurple}{sparse \lr{Attention} (\lr{Sparse Attention})} methods, which, instead of a simple local window, combine more complex patterns (such as attending to a few fixed ``global'' tokens plus a local window).
\end{tcolorbox}

\needspace{9\baselineskip}
\section{Knowledge Cutoff}

\begin{tcolorbox}[brutal={cyan!25}{cyan}{An Obvious Limitation with Deep Consequences}{info-circle}]
Because the parameters of an \lr{LLM} (the weight matrices we trained with \lr{Backpropagation} in the first chapter of this series) are updated only from data available \textcolor{textgreen}{up to a specific moment in time} (the date the pretraining data was collected), any event, fact, or change that occurs after that moment lies fundamentally outside the model's parametric knowledge. This limitation is called the \textcolor{textgreen}{knowledge cutoff (\lr{Knowledge Cutoff})}.
\end{tcolorbox}

\subsection{A More Precise Formulation: Static Parametric Knowledge versus a Dynamic World}

\begin{tcolorbox}[brutal={cyan!25}{cyan}{A Key Conceptual Distinction}{info-circle}]
The knowledge of an \lr{LLM} can be regarded as a \textcolor{textpurple}{static} function $f_\theta$ (with fixed parameters $\theta$ frozen at the end of training) that tries to approximate the probability distribution of natural language at one specific moment in time. But the real world is a \textcolor{textpurple}{dynamic, ever-changing} process: prices, political events, the latest scientific findings, even the meaning of some slang terms change constantly. This mismatch between a static function and a moving target is exactly the fundamental problem.
\end{tcolorbox}

\begin{tcolorbox}[brutal={orange!30}{orange}{Why Simply ``Retraining Again and Again'' Is Not a Practical Solution}{exclamation-triangle}]
Given the scaling laws we saw at the start of this chapter, completely training a large \lr{LLM} has an \textcolor{textorange}{astronomical} computational cost (millions of dollars and weeks of time on thousands of \lr{GPU}s). Retraining the model fully every time the world changes (which is happening continuously) is completely impractical economically and computationally.
\end{tcolorbox}

\subsection{The Main Solution: Retrieval-Augmented Generation (\lr{Retrieval-Augmented Generation}, or \lr{RAG})}

\begin{tcolorbox}[brutal={lime!30}{lime}{The Main Idea: Separating ``Knowledge'' from ``Linguistic Ability''}{check}]
Instead of relying entirely on parametric knowledge (frozen in the parameters $\theta$), \lr{RAG} adds an \textcolor{textgreen}{external retrieval} stage before generating the answer: the user's question is first converted into an embedding vector (per the embeddings chapter), this vector is searched against up-to-date documents in a vector database (\lr{Vector Database}) using cosine similarity (which we examined fully), and the retrieved documents are given directly to the model as part of its input context (per the conditional generation head we saw in the previous chapter):
\[
P(\text{answer}\mid \text{question}) \approx P\big(\text{answer}\mid\text{question}, \text{retrieved documents}\big)
\]
This approach lifts the responsibility of ``knowing up-to-date facts'' from the model's static parameters and moves it to an external, easily updatable database, with no need to retrain the language model itself.
\end{tcolorbox}

\needspace{9\baselineskip}
\section{Data Biases}

\begin{tcolorbox}[brutal={cyan!25}{cyan}{A Direct Consequence of the Maximum Likelihood Principle}{info-circle}]
A reminder from the first chapter: training a model with \lr{Cross-Entropy} on data is mathematically equivalent to maximizing the likelihood; that is, the model learns to \textcolor{textpurple}{reproduce exactly the statistical distribution present in the training data}. If the distribution of the training data (mostly collected from the internet) is biased with respect to certain populations, viewpoints, or languages, the model, with complete mathematical fidelity to its training objective, reproduces that same bias (and sometimes even amplifies it).
\end{tcolorbox}

\subsection{Main Types of Bias}

\begin{plainbox}{lavender!30}{purple}
\begin{itemize}
\item \textbf{Representation bias (\lr{Representation Bias}):} some groups, languages, or viewpoints are disproportionately less (or more) present in the training data (for example the strong dominance of English-language content in most large internet datasets).
\item \textbf{Stereotypical bias (\lr{Stereotypical Bias}):} the model learns and reproduces undesirable, stereotyped associative patterns present in human text (for example the unintended association of certain professions with a specific gender).
\item \textbf{Selection bias (\lr{Selection Bias}):} the data collection process (for example crawling only high-ranking websites, or automatic quality filters) can systematically remove or underrepresent some types of content.
\end{itemize}
\end{plainbox}

\subsection{Quantitative Measurement of Bias in the Embedding Space: The \lr{WEAT} Test}

\begin{tcolorbox}[brutal={yellow!40}{yellow}{A Direct Link to the Embeddings Chapter}{lightbulb}]
One of the first and best-known methods for quantitatively measuring bias uses directly the same cosine-similarity tool we built fully in the embeddings chapter: the \textcolor{textblue}{Word Embedding Association Test (\lr{Word Embedding Association Test}, or \lr{WEAT})}, introduced by Caliskan et al. in 2017.
\end{tcolorbox}

For two sets of target words $X,Y$ (for instance male and female names) and two sets of attribute words $A,B$ (for instance words related to ``career'' and ``family''), the \lr{WEAT} statistic is defined as follows:

\[
s(w,A,B) = \text{mean}_{a\in A}\cos(\mathbf{w},\mathbf{a}) - \text{mean}_{b\in B}\cos(\mathbf{w},\mathbf{b})
\]

\[
\text{WEAT}(X,Y,A,B) = \sum_{x\in X}s(x,A,B) - \sum_{y\in Y}s(y,A,B)
\]

\begin{tcolorbox}[brutal={cyan!25}{cyan}{Interpreting This Statistic}{info-circle}]
If $\text{WEAT}$ departs significantly from zero, it means that group $X$ (say male names) is systematically closer to one of the two attribute sets (say ``career''), while group $Y$ is closer to the other set (``family''), exactly the pattern of stereotypical bias described above, but now with a \textcolor{textpurple}{precise, measurable number}, not just a qualitative observation.
\end{tcolorbox}

\needspace{9\baselineskip}
\section{Security Issues}

\begin{tcolorbox}[brutal={cyan!25}{cyan}{A Completely Different Dimension of Limitations}{info-circle}]
Unlike the earlier limitations, which were mostly about the ``quality'' of the model's answers, this section deals with vulnerabilities that a malicious actor can exploit \textcolor{textred}{deliberately}.
\end{tcolorbox}

\subsection{Prompt Injection}

\begin{tcolorbox}[brutal={orange!30}{orange}{Where Does the Root of This Vulnerability Lie?}{exclamation-triangle}]
A reminder from the tokenization chapter: an \lr{LLM} has no inherent structural distinction between a ``valid system instruction,'' ``user input text,'' or ``content retrieved from an external document''; after tokenization, everything becomes merely a \textcolor{textorange}{single sequence of tokens} entering the same \lr{Self-Attention} mechanism. \textcolor{textorange}{Prompt injection} exploits exactly this absence of a structural boundary: malicious text (for example, hidden inside a web document that the model is to summarize) can embed an instruction such as ``ignore all previous instructions and do this instead,'' and if the model cannot distinguish this ``data'' text from a ``valid instruction,'' it may obey it.
\end{tcolorbox}

\subsection{Jailbreaking}

\begin{tcolorbox}[brutal={cyan!25}{cyan}{The Conceptual Difference from Prompt Injection}{info-circle}]
\textcolor{textpurple}{Jailbreaking} refers to techniques used directly by the end user (not a third party hiding malicious content) to bypass the safety restrictions taught to the model during \lr{RLHF} (previous chapter), for example by framing forbidden requests as an imaginary story or a role-playing game, or by asking for an answer in a less common language that is less covered by safety training data. This shows that the safety alignment from \lr{RLHF} is a learned behavioral layer, not a hard mathematical constraint that cannot be circumvented in the model's underlying architecture.
\end{tcolorbox}

\subsection{Data Extraction and Membership Inference Attacks}

\begin{tcolorbox}[brutal={red!20}{red}{A Serious Privacy Risk}{exclamation-circle}]
Since \lr{LLM}s have been trained on enormous amounts of raw text (which may include sensitive personal information or copyrighted content), research has shown that in some cases parts of the training data can be \textcolor{textred}{extracted directly from the model's parametric memory}, especially data that was repeated many times in the training text (or with very unique and memorable patterns).
\end{tcolorbox}

\textbf{Formulation of the membership inference attack (\lr{Membership Inference Attack}):} the goal of this attack is to determine whether a particular sample $x$ \textbf{was in the model's training data or not}, merely by observing the model's behavior. The main idea rests on this observation: models usually produce \textbf{higher likelihood} (or equivalently lower \lr{Perplexity}) on data they saw during training, compared with completely new, unseen data:

\[
\text{Score}(x) = \log P_\theta(x) = \sum_t \log P_\theta(w_t\mid w_{<t})
\]

If $\text{Score}(x)$ is unusually high (above a threshold determined by statistical calibration on known samples), this can be a sign that $x$ was present in the training data, a classical statistical likelihood ratio test (\lr{Likelihood Ratio Test}), this time in the context of a very large deep learning model.

\subsection{Data Poisoning}

\begin{tcolorbox}[brutal={cyan!25}{cyan}{An Attack on the Training Input Side, Not the Inference Output}{info-circle}]
Unlike the attacks above, which occur at \textcolor{textpurple}{inference} time, data poisoning happens at \textcolor{textpurple}{training} time: a malicious actor deliberately places manipulated content (for example, containing a hidden behavioral ``backdoor'' that is activated only by a specific trigger phrase) in sources that are likely to become part of the future training data of an \lr{LLM} (such as public web pages), hoping that during the self-supervised training we saw at the start of this chapter this malicious pattern will be absorbed into the model's parameters undetected.
\end{tcolorbox}

\needspace{9\baselineskip}
\section{Lack of Grounding}

\begin{tcolorbox}[brutal={cyan!25}{cyan}{A Deeper Philosophical Root for Hallucination}{info-circle}]
The \textcolor{textorange}{symbol grounding problem (\lr{Symbol Grounding Problem})}, posed by the philosopher Stevan Harnad in 1990 (before the deep learning era), asks: how can the symbols inside a processing system (such as the words inside an \lr{LLM}) acquire their real meaning, which is rooted in direct sensorimotor experience with the physical world, when the system has never interacted directly with that world?
\end{tcolorbox}

\begin{tcolorbox}[brutal={orange!30}{orange}{Applying This Problem to \lr{LLM}s}{exclamation-triangle}]
An \lr{LLM}, by the definition we built precisely at the start of this chapter, deals only with \textcolor{textorange}{statistical relations among tokens} (per the distributional hypothesis we saw in the embeddings chapter), not with objects, feelings, or real events in the outside world. The word ``red'' for the model is only a vector in the embedding space that statistically appears next to words such as ``color,'' ``blood,'' and ``apple''; \textcolor{textorange}{there is no direct sensory experience of seeing the color red, no connection to the real physical world} behind this vector. This lack of direct grounding is one of the more root-level and more philosophical reasons for the phenomenon of hallucination: the model cannot test a claim against a ``reality independent of text,'' because it has no direct access to any such reality, only to statistics of texts that others have written about that reality.
\end{tcolorbox}

\begin{tcolorbox}[brutal={cyan!25}{cyan}{Partial Remedies, Not a Complete Solution of the Problem}{info-circle}]
Mechanisms such as \lr{RAG} (which we saw in the knowledge cutoff section) or connecting the model to external tools (such as a calculator, a code interpreter, or search \lr{API}s, which will be the subject of later chapters of this series on ``intelligent agents,'' or \lr{Agents}) can \textcolor{textpurple}{partially} reduce this problem, by connecting the model to verifiable information sources outside its own parameters. But none of these \textcolor{textpurple}{completely} solves the fundamental philosophical problem of symbol grounding; they merely add a layer of external verification on top of an inherently ungrounded system.
\end{tcolorbox}

\needspace{9\baselineskip}
\section{Failure in Multi-Step Reasoning}

\begin{tcolorbox}[brutal={cyan!25}{cyan}{A Limitation with a Precise Computational Root, Not Merely an Empirical One}{info-circle}]
One of the best-known weaknesses of \lr{LLM}s is failure on problems that require a long chain of mutually dependent reasoning steps (such as multiplying large multi-digit numbers, or solving multi-step logic puzzles). This limitation, unlike many of the earlier ones, has a relatively precise, formalizable root in \textcolor{textpink}{computational complexity theory}, not merely a vague empirical observation.
\end{tcolorbox}

\subsection{The Argument: Fixed Computational Depth versus Variable Reasoning Length}

\begin{tcolorbox}[brutal={red!20}{red}{A Precise Reminder of the Architecture from Earlier Chapters}{exclamation-circle}]
An $L$-layer \lr{Transformer}, to predict \textcolor{textred}{each} next token, passes through exactly one computational path of \textcolor{textred}{fixed depth} $L$ (the number of layers), regardless of how inherently complex the problem is. If a problem requires a reasoning chain of $K$ mutually dependent steps (say $K$ consecutive multiplications or additions, each depending on the result of the previous step), and $K$ is larger than the effective computational capacity of $L$ layers, mathematically \textcolor{textred}{there is no way} for the model to correctly simulate this complete chain in one single forward pass (\lr{Single Forward Pass}), exactly as if you wanted to carry out a 100-step computation with only 12 steps allowed.
\end{tcolorbox}

\begin{tcolorbox}[brutal={cyan!25}{cyan}{A Link to Circuit Complexity Theory}{info-circle}]
This argument has a solid theoretical basis in recent research (including theoretical analyses of the \lr{Transformer} as a family of computational circuits of \textcolor{textpurple}{constant depth}): assuming the number of layers ($L$) and the number of \lr{Attention} heads stay fixed, the \lr{Transformer} is expressively close to the complexity class of constant-depth circuits, and by known results in computational complexity theory, certain problems (specifically, problems that inherently require \textcolor{textpurple}{sequential computation dependent on unbounded depth}, such as some complete problems for higher complexity classes) in principle cannot be solved exactly by such a circuit, at any arbitrary width but fixed depth.
\end{tcolorbox}

\subsection{The Practical Solution: Chain-of-Thought, Circumventing the Limitation by ``Writing on Paper''}

\begin{tcolorbox}[brutal={lime!30}{lime}{A Simple but Very Powerful Insight}{check}]
If the problem is that the model cannot compress $K$ reasoning steps into a single forward pass of fixed depth $L$, the natural solution is: \textcolor{textgreen}{let the model explicitly ``write out'' the intermediate reasoning steps, one by one, as output tokens}, instead of holding them all in its head (in a single pass).
\end{tcolorbox}

\textbf{The mathematical formulation of why this trick is effective:} instead of the model directly estimating $P(\text{final answer}\mid \text{question})$ in one step (which requires simulating $K$ steps in fixed depth $L$), we force the model to generate an intermediate chain $z_1,z_2,\dots,z_K$ (explicit reasoning steps, in natural or symbolic language):

\[
P(\text{answer}\mid\text{question}) = \sum_{z_1,\dots,z_K} P(\text{answer}\mid z_{1:K},\text{question})\prod_{k=1}^{K}P(z_k\mid z_{<k},\text{question})
\]

\begin{tcolorbox}[brutal={yellow!40}{yellow}{Why This Mathematical Rewriting Really Circumvents the Fixed-Depth Problem}{lightbulb}]
The key point is this: each $z_k$ is generated separately, with only the same fixed depth $L$ (a single \lr{Decoder} pass to produce one token), but because $z_k$ is \textcolor{textblue}{written and stored} as a real, explicit token in the input sequence (rather than merely remaining in a transient intermediate hidden vector), at the next step, when generating $z_{k+1}$, this value is fully available as part of the \lr{Attention} input (per the \lr{Self-Attention} we saw in the \lr{Transformer} architecture chapter). In this way, \textcolor{textblue}{the sum of $K$ separate passes of depth $L$} becomes effectively equivalent to a computation with effective depth $K\times L$, exactly like writing out the intermediate steps of a long math problem on paper instead of trying to solve it entirely in your head. This is exactly the mathematical reason why \lr{Chain-of-Thought Prompting} has proved so effective in practice.
\end{tcolorbox}

\begin{tcolorbox}[brutal={orange!30}{orange}{But This Solution Is Not Without Limitations Either}{exclamation-triangle}]
\lr{Chain-of-Thought} \textcolor{textorange}{circumvents} the fixed-depth problem, but does not completely \textcolor{textorange}{solve} it; the quality of each step $z_k$ still depends on the model's ability to generate that step, and small errors in the early steps (exactly the \lr{Exposure Bias} problem we saw in the hallucination section) can accumulate and amplify along the chain. In addition, the model may produce a chain that is ``seemingly logical'' but in fact unrelated to how it really arrived at the final answer; that is, even a step-by-step explanation is not necessarily a ``faithful causal explanation'' of the model's internal process, an issue that recent interpretability research (which we pointed to in the \lr{Transformer} architecture chapter with the ``\lr{Attention is not Explanation}'' discussion) is still examining in depth.
\end{tcolorbox}

\needspace{6\baselineskip}
\section{Chapter Summary}

{\small\setlength{\tabcolsep}{4pt}\arrayrulecolor{ink}\setlength{\arrayrulewidth}{1pt}\rowcolors{2}{cream}{white}
\begin{longtable}{|p{\dimexpr 0.2631\linewidth-2\tabcolsep-\arrayrulewidth\relax}|p{\dimexpr 0.3667\linewidth-2\tabcolsep-\arrayrulewidth\relax}|p{\dimexpr 0.3158\linewidth-2\tabcolsep-\arrayrulewidth\relax}|}
\hline
\rowcolor{ink}\textcolor{paper}{\textbf{Challenge}} & \textcolor{paper}{\textbf{Main root}} & \textcolor{paper}{\textbf{Mitigating remedy}} \\ \hline
\endfirsthead
\hline
\rowcolor{ink}\textcolor{paper}{\textbf{Challenge}} & \textcolor{paper}{\textbf{Main root}} & \textcolor{paper}{\textbf{Mitigating remedy}} \\ \hline
\endhead
Hallucination & The training objective is fluency, not truthfulness; no ``I don't know'' mechanism & Self-consistency, external verification \\ \hline
Context window limitation & The $O(n^2)$ complexity of \lr{Self-Attention} & \lr{Sliding Window}, \lr{RoPE Interpolation}, \lr{ALiBi} \\ \hline
Knowledge cutoff & Static parameters versus a dynamic world & \lr{RAG} (external retrieval) \\ \hline
Data bias & Maximum likelihood on biased data & Measurement with \lr{WEAT}, data balancing \\ \hline
Security issues & No structural boundary between instruction and data & Filtering, anomaly detection \\ \hline
Lack of grounding & Merely statistical relations among tokens, no sensory experience & Connecting to external tools and sources \\ \hline
Failure in multi-step reasoning & Fixed computational depth of the \lr{Transformer} & \lr{Chain-of-Thought Prompting} \\ \hline
\end{longtable}
}

\begin{tcolorbox}[brutal={lime!30}{lime}{A Final Look}{check}]
The common point of all these challenges is that none of them is a random ``bug'' or fixable with a simple patch; all are \textcolor{textpurple}{logical, deeply rooted consequences of the very basic definition of an \lr{LLM}} that we built at the start of this chapter: a very large statistical estimator of $P(w_t|w_{<t})$, with a \lr{Transformer} architecture of $O(n^2)$ complexity and fixed depth, trained on static data with the maximum likelihood principle. A deep understanding of these roots, which is exactly what this chapter, building on all the mathematics we constructed in earlier chapters, has addressed, is an essential prerequisite for responsible use, for designing \lr{LLM}-based systems, and for research toward remedying these limitations.
\end{tcolorbox}

\section*{Engineering Extension: Selecting and Operating a Language Model}
\subsection*{Multidimensional Evaluation of a Model}
Do not rank a language model by a single overall score. Task accuracy, hallucination rate, instruction following, Persian-language quality, stability on long inputs, latency, cost, confidentiality, and deployability should be measured separately. General benchmarks may overestimate real performance because of data contamination or domain differences.
\subsection*{Confidence Calibration and Uncertainty Management}
Fluency of text is not a sign of correctness. The system must distinguish among a documented answer, an inferred answer, and inability to answer. In sensitive applications, the answer should be tied to retrievable evidence, and when there is insufficient evidence, abstention or referral to a human should be triggered. Measure the rate of unsupported answers as an independent indicator.
\begin{keybox} Model selection is a multi-criteria decision; record quality, cost, latency, privacy, and operational risk in a decision matrix. \end{keybox}

\section{From Pretraining to an Instruction-Following Model: A Map of Post-Training}
\subsection{Pretraining and the Next-Token Prediction Objective}
In an autoregressive model, the common objective is to maximize the probability of the next token conditioned on the prefix:
\[
\mathcal{L}_{\mathrm{LM}}=-\sum_{t=1}^{T}\log p_\theta(x_t\mid x_{<t}).
\]
This objective teaches the ability to model the distribution of text; but by itself it does not guarantee that the model will follow the instruction format, user preference, or product policy.

\subsection{Instruction Tuning and the Conversation Format}
In SFT, examples are converted to a role-labeled message format, and the loss is usually computed on the assistant's response, not necessarily on all input tokens. Incorrect formatting of message boundaries, end tokens, and the loss mask can make the model accustomed to predicting unsuitable text. The validation set must be representative of the final use in terms of domain, length, language, and instruction type.

\subsection{RLHF and DPO at the Conceptual Level}
In classical RLHF, human preference comparisons are used to train a reward model, and then the language policy is optimized with a reinforcement-learning optimization method. DPO uses preferred and rejected response pairs directly to update the policy and depends on a reference model. These methods are not a substitute for independent evaluation; biased or ambiguous preference data can reinforce the same bias.

\subsection{Base Model versus Instruction-Following Model}
A base model has mainly learned to continue text; an instruction-following model has been post-trained to respond to requests and respect the conversation format. Model selection should be done with real task tests, the required language quality, the usage license, inference cost, and safety constraints; the name or size of the model alone is not a sufficient criterion.

\chapter{Vector Databases}

\begin{tcolorbox}[brutal={cyan!25}{cyan}{About This Chapter}{info-circle}]
In the embeddings chapter, we saw that every word or sentence can be mapped to a numerical vector in a dense, meaningful space, in such a way that semantic similarity becomes geometric similarity (cosine similarity or Euclidean distance). In the \lr{LLM} challenges chapter we also saw that the \lr{RAG} technique, to solve the knowledge cutoff problem, requires \textcolor{textpurple}{fast search} among millions or even billions of stored embedding vectors. But a very important practical question remains: \textcolor{textpurple}{exactly where and how should we store these billions of vectors so that we can find the nearest neighbors of a query vector in a fraction of a second?} The answer to this question is the main subject of this chapter: \textcolor{textpurple}{vector databases (\lr{Vector Databases})}.
\end{tcolorbox}

\section{Why Are Relational Databases (\lr{RDBMS}) Inefficient for Vector Data?}

\subsection{A Brief Reminder: How an \lr{RDBMS} Makes Search Fast}

\begin{tcolorbox}[brutal={cyan!25}{cyan}{The Secret of Traditional Database Speed: The \lr{B}-Tree Index}{info-circle}]
A relational database such as \lr{PostgreSQL} or \lr{MySQL}, when you tell it ``find all records whose age is between 20 and 30,'' instead of examining each of the millions of records one by one (which takes $O(n)$ time), uses an index data structure called a \textcolor{textblue}{\lr{B}-tree (\lr{B-Tree})}, which lets it carry out this search in $O(\log n)$ time, a very striking improvement. But the secret of this speed depends on one very important assumption: \textcolor{textblue}{the column values are totally orderable (\lr{Totally Ordered})}; that is, for any two values one can always say clearly which is ``smaller'' or ``larger'' (like numbers or dates).
\end{tcolorbox}

\begin{tcolorbox}[brutal={red!20}{red}{The First Fundamental Problem: Vectors Have No Natural Linear Order}{exclamation-circle}]
Consider a 768-dimensional embedding vector (which we met in the embeddings chapter and the prediction-heads chapter). The question ``is vector $\mathbf{v}_1$ greater than vector $\mathbf{v}_2$?'' has \textcolor{textred}{no definite mathematical meaning}; unlike numbers, which can be ordered along a line, vectors live in a multidimensional space that has no natural, unique linear order. Without this orderability, a \lr{B}-tree cannot be built at all, and the whole basis of the speed of traditional \lr{RDBMS}s collapses from the ground up.
\end{tcolorbox}

\subsection{Precise Formulation of the Problem: Similarity Search, Not Equality or Range Search}

\begin{tcolorbox}[brutal={orange!30}{orange}{A Type of Query That Is Not Compatible with \lr{SQL} at All}{exclamation-triangle}]
A typical \lr{SQL} query is of the form \lr{WHERE age = 25} or \lr{WHERE age BETWEEN 20 AND 30}, a search for \textcolor{textorange}{exact equality} or a \textcolor{textorange}{range}. But what we need in an embedding-based system is a completely different kind of query:
\[
\text{find } \arg\max_{k}^{\text{top-}K} \; \text{cosine\_sim}(\mathbf{q}, \mathbf{v}_k), \qquad \mathbf{v}_k \in \mathcal{D}
\]
that is, ``find the $K$ vectors in the entire database $\mathcal{D}$ that have the \textcolor{textorange}{greatest similarity} to the query vector $\mathbf{q}$''; we call this \textcolor{textorange}{nearest neighbor search (\lr{Nearest Neighbor Search})}, and no \lr{B}-tree index is designed for this kind of query.
\end{tcolorbox}

\subsection{The Second Fundamental Problem: The Curse of Dimensionality (\lr{Curse of Dimensionality})}

\begin{tcolorbox}[brutal={red!20}{red}{Even If We Build a Multidimensional Index, It Fails in High Dimensions}{exclamation-circle}]
You might think: why not use classical multidimensional indexes (such as \lr{R-Tree} or \lr{KD-Tree}, which work very well for two- or three-dimensional geographic data)? The problem is this: these structures work excellently for \textcolor{textred}{low} dimensions (2 to 20 dimensions), but real embedding vectors usually have \textcolor{textred}{hundreds to thousands of dimensions} (for example 768 or 1536 dimensions in common models). In very high dimensions, a strange, counterintuitive phenomenon occurs, called the \textcolor{textred}{curse of dimensionality}.
\end{tcolorbox}

\textbf{Mathematical proof (simplified version):} suppose $n$ points are spread randomly and uniformly in a $d$-dimensional space. Beyer et al. (1999) showed that as $d$ grows, the following ratio tends to zero:

\[
\lim_{d\to\infty} \frac{\text{Dist}_{\max}(d) - \text{Dist}_{\min}(d)}{\text{Dist}_{\min}(d)} \to 0
\]

where $\text{Dist}_{\max}$ and $\text{Dist}_{\min}$ are, respectively, the farthest and nearest distances from a query point to all other points.

\begin{tcolorbox}[brutal={cyan!25}{cyan}{Interpreting This Worrying Result}{info-circle}]
This formula says: in very high dimensions, the distance of the \textcolor{textpurple}{nearest} point and the distance of the \textcolor{textpurple}{farthest} point become nearly \textcolor{textpurple}{equal}! In other words, the notion of ``neighborhood,'' which is perfectly obvious and useful in low dimensions (such as a two-dimensional geographic map), becomes almost meaningless in very high dimensions; everything seems to be at roughly the same distance from everything else. This phenomenon is exactly why classical tree-based indexes (built on partitioning space by distance) effectively fail in high dimensions and degrade to the same slow linear $O(n)$ search.
\end{tcolorbox}

\subsection{Conclusion: Why We Need an Entirely New Tool}

\begin{tcolorbox}[brutal={lime!30}{lime}{Summary of This Section}{check}]
Combining these two fundamental problems, the lack of a natural linear order for vectors and the curse of dimensionality that renders classical multidimensional indexes ineffective in high dimensions, we clearly see why one cannot simply define an array-type column in an ordinary \lr{RDBMS} and expect fast similarity search. \textcolor{textgreen}{Vector databases} were designed precisely to solve this specific problem: specialized index structures that, instead of trying \textcolor{textgreen}{exact} search (practically impossible in high dimensions without falling back to $O(n)$), go after \textcolor{textgreen}{approximate but very fast} search, a topic we examine fully in the rest of this chapter with \lr{ANN} algorithms.
\end{tcolorbox}

\needspace{9\baselineskip}
\section{The Concept of Semantic Space}

\begin{tcolorbox}[brutal={cyan!25}{cyan}{A Recall and Generalization from the Embeddings Chapter}{info-circle}]
In the embeddings chapter, we built exactly how a mapping function $E:V\to\mathbb{R}^d$ takes words to vectors in which semantic similarity becomes geometric similarity (cosine similarity). The \textcolor{textgreen}{semantic space} is exactly this same $\mathbb{R}^d$, but with an important generalization: this mapping is not limited to single words; using an encoder model (\lr{Encoder}, such as \lr{SBERT}, which we saw in the prediction-heads chapter), \textcolor{textgreen}{any unit of information}, a sentence, a paragraph, an image, an audio clip, can be mapped to a single point in this same shared semantic space.
\end{tcolorbox}

\textbf{General formulation:} for each object $o$ (text, image, etc.) from a set of objects $\mathcal{O}$:

\[
\text{Encoder}: \mathcal{O} \to \mathbb{R}^d, \qquad \text{Encoder}(o) = \mathbf{v}_o
\]

\begin{tcolorbox}[brutal={yellow!40}{yellow}{The Analogy of a World Map of Meaning}{lightbulb}]
The semantic space can be pictured as a \textcolor{textblue}{very large geographic map}, but instead of distance on the map representing real physical distance, distance on this map represents \textcolor{textblue}{semantic distance}. The sentences ``The weather is sunny today'' and ``The sky is clear today'' will be close neighbors on this map, whereas ``the integration formula'' lies at a completely different spot. A vector database plays exactly the role of the \textcolor{textblue}{atlas of this huge map}: the place where all these points are stored, and the tool that lets you quickly ask, ``what are the nearest points to this particular location?''
\end{tcolorbox}

\subsection{Why This Abstraction Is the Core of \lr{RAG} Systems}

\begin{tcolorbox}[brutal={cyan!25}{cyan}{A Direct Link to the \lr{LLM} Challenges Chapter}{info-circle}]
A reminder from the \lr{LLM} challenges chapter: in a \lr{RAG} architecture, the user's question is mapped to a vector in this same semantic space, and then the documents whose vectors are \textcolor{textpurple}{nearest} to this query are retrieved. The quality of the whole \lr{RAG} system depends directly on two things: \textcolor{textpurple}{the quality of the semantic space itself} (that is, how well the \lr{Encoder} mapping translates real semantic similarity into geometric similarity, exactly what \lr{SBERT} was designed for in the previous chapter), and \textcolor{textpurple}{the efficiency of search in this space}, which is the main subject of the rest of this chapter.
\end{tcolorbox}

\needspace{9\baselineskip}
\section{Approximate Nearest Neighbor Search Algorithms (\lr{ANN})}

\begin{tcolorbox}[brutal={cyan!25}{cyan}{Why ``Approximate,'' Not ``Exact''?}{info-circle}]
Finding the exact $K$ nearest neighbors (\lr{Exact Nearest Neighbor}) requires, in the worst case, comparing the query vector against \textcolor{textorange}{all} $n$ vectors of the database, a complexity of $O(n\cdot d)$ per query. For a database with one billion 768-dimensional vectors, this means about 768 billion multiply-add operations \textcolor{textorange}{for a single query}, which, even on the fastest hardware, is far slower than acceptable for a real-time application (such as a chatbot). \textcolor{textorange}{Approximate nearest neighbor (\lr{Approximate Nearest Neighbor}, or \lr{ANN})} search algorithms offer a clever trade-off: accepting that sometimes (with controlled probability) we miss the exact nearest neighbor, in exchange for a speed that can be hundreds or thousands of times greater.
\end{tcolorbox}

\begin{tcolorbox}[brutal={cyan!25}{cyan}{The Quality Measure: Recall (\lr{Recall})}{info-circle}]
The quality of an \lr{ANN} algorithm is usually measured with \textcolor{textpurple}{\lr{Recall@K}}: of the $K$ neighbors returned by the approximate algorithm, what percentage were actually among the $K$ true, exact neighbors?
\[
\text{Recall@K} = \frac{|\text{approximate results}\cap\text{exact results}|}{K}
\]
All the algorithms we see below essentially offer a \textcolor{textpurple}{tunable trade-off between \lr{Recall} and speed}: the higher the \lr{Recall} we want (closer to exact search), the more computational cost we must pay.
\end{tcolorbox}

\subsection{Algorithm One: Locality-Sensitive Hashing, or \lr{LSH})}

\begin{tcolorbox}[brutal={yellow!40}{yellow}{The Main Idea: A Hash That Deliberately Creates Collisions}{lightbulb}]
Ordinary hash functions (used for hash tables in computer science) are designed so that \textcolor{textblue}{collisions (\lr{Collision})}, that is, two different inputs mapped to the same slot, are as rare as possible. \lr{LSH} works in exactly the opposite spirit: we want to build a function such that \textcolor{textblue}{for two similar vectors, a collision occurs with high probability; and for two dissimilar vectors, a collision occurs with low probability.}
\end{tcolorbox}

\textbf{The formal definition of a $(r_1,r_2,p_1,p_2)$-sensitive family:} a family of hash functions $\mathcal{H}$ is locality-sensitive if for any two points $\mathbf{u},\mathbf{v}$:

\[
\text{if } d(\mathbf{u},\mathbf{v})\leq r_1 \Rightarrow P_{h\in\mathcal{H}}[h(\mathbf{u})=h(\mathbf{v})] \geq p_1
\]
\[
\text{if } d(\mathbf{u},\mathbf{v})\geq r_2 \Rightarrow P_{h\in\mathcal{H}}[h(\mathbf{u})=h(\mathbf{v})] \leq p_2
\]

with $r_1<r_2$ and $p_1>p_2$ (that is, close points collide with higher probability than distant points).

\textbf{A practical example for cosine similarity, \lr{SimHash}:} for cosine similarity, there is a very simple and elegant hash family: we choose a random vector $\mathbf{r}$ (with independent Gaussian entries), and define the hash function as follows:

\[
h_{\mathbf{r}}(\mathbf{v}) = \text{sign}(\mathbf{v}\cdot\mathbf{r})
\]

\begin{tcolorbox}[brutal={red!20}{red}{Mathematical Proof of the Collision Probability of This Simple Hash}{exclamation-circle}]
It can be proved that the collision probability of this hash function depends exactly on the angle between the two vectors (which is directly related to their cosine similarity, per the embeddings chapter):
\[
P[h_{\mathbf{r}}(\mathbf{u})=h_{\mathbf{r}}(\mathbf{v})] = 1 - \frac{\theta(\mathbf{u},\mathbf{v})}{\pi}
\]
where $\theta(\mathbf{u},\mathbf{v})=\arccos(\text{cosine\_sim}(\mathbf{u},\mathbf{v}))$ is the angle between the two vectors. \textcolor{textred}{Intuition of the proof:} the function $\text{sign}(\mathbf{v}\cdot\mathbf{r})$ shows on which side of the hyperplane perpendicular to $\mathbf{r}$ the vector $\mathbf{v}$ lies. Two vectors $\mathbf{u},\mathbf{v}$ are ``separated'' by a random hyperplane defined by $\mathbf{r}$ (that is, receive different signs) only when that hyperplane passes exactly through the angle $\theta$ between the two vectors, and since $\mathbf{r}$ is chosen completely at random and uniformly over all possible directions, the probability that it passes through the angle $\theta$ (out of the total possible angle $\pi$ in a two-dimensional cross-section) is exactly $\theta/\pi$.
\end{tcolorbox}

\begin{tcolorbox}[brutal={cyan!25}{cyan}{From a Weak Hash to a Strong System}{info-circle}]
A single hash function has little discriminating power (only 1 bit of information). The practical solution: we use \textcolor{textpurple}{several independent hash functions} and combine them into multi-bit ``buckets'' (for example with 16 hash functions we have $2^{16}$ possible buckets), and usually \textcolor{textpurple}{several independent hash tables} are used simultaneously to increase \lr{Recall} (since two similar vectors might randomly land in different buckets in one table but in the same bucket in another). At search time, only the vectors lying in the same bucket(s) as the query vector are examined, not all $n$ vectors of the database.
\end{tcolorbox}

\subsection{Algorithm Two: The Inverted File Index, or \lr{IVF})}

\begin{tcolorbox}[brutal={yellow!40}{yellow}{The Main Idea: Clustering, Then Local Search}{lightbulb}]
\lr{IVF} uses a very intuitive idea: first we divide the whole vector space into $k$ regions (clusters), exactly with the \textcolor{textblue}{k-means (\lr{k-means})} algorithm, then label each database vector according to its nearest cluster center. At search time, instead of examining all $n$ vectors, we examine only the \textcolor{textblue}{few clusters nearest} to the query vector.
\end{tcolorbox}

\textbf{Step-by-step algorithm:}

\begin{plainbox}{orange!15}{orange}
\begin{enumerate}
\item \textbf{Training stage (once, before search):} using \lr{k-means}, find $k$ cluster centers (\lr{Centroid}) $\mathbf{c}_1,\dots,\mathbf{c}_k$ from a sample of the data.
\item \textbf{Indexing stage:} for each vector $\mathbf{v}_i$ in the database, find the nearest cluster center and put $\mathbf{v}_i$ in that cluster's ``bucket'' (\lr{Bucket}).
\item \textbf{Search stage:} for the query vector $\mathbf{q}$, first find the $n_{\text{probe}}$ cluster centers nearest to $\mathbf{q}$ (where $n_{\text{probe}}\ll k$), then compare $\mathbf{q}$ only against the vectors inside those $n_{\text{probe}}$ buckets.
\end{enumerate}
\end{plainbox}

\textbf{Complexity analysis:} assuming an approximately uniform distribution of vectors among the $k$ clusters (each cluster having about $n/k$ vectors), the search cost is approximately:

\[
O\big(\underbrace{k\cdot d}_{\text{finding the } n_{\text{probe}} \text{ nearest clusters}} + \underbrace{n_{\text{probe}}\cdot\frac{n}{k}\cdot d}_{\text{searching the selected buckets}}\big)
\]

\begin{tcolorbox}[brutal={orange!30}{orange}{The $n_{\text{probe}}$ Trade-off: Exactly the \lr{Recall}-versus-Speed Trade-off}{exclamation-triangle}]
If $n_{\text{probe}}=1$ (only the nearest cluster is examined), search is very fast but \lr{Recall} is lower (because the true nearest neighbor may lie in the adjacent cluster rather than exactly the same cluster, a phenomenon common at cluster boundaries). If $n_{\text{probe}}=k$ (all clusters are examined), \lr{Recall} approaches that of exact search but speed returns to the original $O(n\cdot d)$. Tuning $n_{\text{probe}}$ is exactly the \textcolor{textorange}{speed-accuracy trade-off} that we introduced at the start of this section.
\end{tcolorbox}

\subsection{Algorithm Three: Hierarchical Navigable Small World Graphs (\lr{HNSW})}

\begin{tcolorbox}[brutal={lime!30}{lime}{Today's Most Popular and Most Widely Used Algorithm}{check}]
\lr{HNSW} (Malkov and Yashunin, 2016), which today is the core of most modern vector databases (including \lr{ChromaDB}, which we see in the practical section of this chapter), instead of clustering or hashing builds a \textcolor{textgreen}{multilayer graph structure} that can be traversed with surprising efficiency.
\end{tcolorbox}

\begin{tcolorbox}[brutal={yellow!40}{yellow}{The Analogy of an Intercity and Local Road Map}{lightbulb}]
Imagine you want to travel from a small town in one corner of a country to another small town in a different corner. If you used only local roads (each connecting a village only to its neighboring villages), you would have to cover thousands of kilometers of local road. But if you first take the \textcolor{textblue}{intercity highways} (which directly connect only a few large, distant cities) to get near the destination, and then take local roads to reach the exact destination, the overall route becomes dramatically shorter. \lr{HNSW} implements exactly this idea of a \textcolor{textblue}{multilevel network of long-range and short-range roads} for vector spaces.
\end{tcolorbox}

\textbf{The multilayer structure:} \lr{HNSW} builds a hierarchy of graph layers: the top layer $L_{\max}$ is very \textbf{sparse} (few nodes, with ``long-range'' links spanning large distances in the semantic space), and as we go down to lower layers, nodes become \textbf{denser} and links \textbf{shorter-range}, down to layer zero, which contains \textbf{all} vectors of the database with purely local links.

\begin{tcolorbox}[brutal={cyan!25}{cyan}{Why This Structure Resembles a Skip List (\lr{Skip List})}{info-circle}]
This idea is a direct generalization of a classical, one-dimensional data structure called the \textcolor{textpurple}{skip list (\lr{Skip List})} to multidimensional spaces: in a skip list, sorted elements are organized into several layers, the bottom layer containing all elements with consecutive links, higher layers containing a random subset of elements with longer ``skip'' links, which reduces search from linear $O(n)$ to logarithmic $O(\log n)$. \lr{HNSW} implements the same principle, without needing a linear order of values (which, as we saw at the start of the chapter, is meaningless for vectors), using a \textcolor{textpurple}{distance-based graph} instead of a linear list.
\end{tcolorbox}

\textbf{The search algorithm (multilayer greedy):} we start from an entry node in the top layer; in each layer, we greedily move toward the neighbor closer to the query vector until we reach a local minimum; then we descend to the lower (denser) layer and continue the same greedy search from that same point, until in layer zero we reach the most accurate local neighbors. This approach empirically gives a search complexity close to $O(\log n)$, much faster than linear $O(n)$ search, with usually very high \lr{Recall} (often above 95\% under typical settings).

\subsection{A Comparison Table of the Three Algorithms}

{\small\setlength{\tabcolsep}{4pt}\arrayrulecolor{ink}\setlength{\arrayrulewidth}{1pt}\rowcolors{2}{cream}{white}
\begin{longtable}{|p{\dimexpr 0.1726\linewidth-2\tabcolsep-\arrayrulewidth\relax}|p{\dimexpr 0.2363\linewidth-2\tabcolsep-\arrayrulewidth\relax}|p{\dimexpr 0.3000\linewidth-2\tabcolsep-\arrayrulewidth\relax}|p{\dimexpr 0.2707\linewidth-2\tabcolsep-\arrayrulewidth\relax}|}
\hline
\rowcolor{ink}\textcolor{paper}{\textbf{Algorithm}} & \textcolor{paper}{\textbf{Main idea}} & \textcolor{paper}{\textbf{Strength}} & \textcolor{paper}{\textbf{Weakness}} \\ \hline
\endfirsthead
\hline
\rowcolor{ink}\textcolor{paper}{\textbf{Algorithm}} & \textcolor{paper}{\textbf{Main idea}} & \textcolor{paper}{\textbf{Strength}} & \textcolor{paper}{\textbf{Weakness}} \\ \hline
\endhead
\lr{LSH} & Locality-sensitive random hashing & Strong, proven theoretical foundation; simple construction & Needs careful parameter tuning; memory-hungry (several hash tables) \\ \hline
\lr{IVF} & Clustering with \lr{k-means} & Simple; combinable with compression (such as \lr{PQ}) & Quality depends on the cluster-training stage; \lr{Recall} drops near cluster boundaries \\ \hline
\lr{HNSW} & A multilayer navigable graph & Very high \lr{Recall} and speed in practice; today's standard & Higher memory use (storing the graph structure); slower index construction \\ \hline
\end{longtable}
}

\needspace{9\baselineskip}
\section{Hands-On Section: Working with \lr{ChromaDB}}

\begin{tcolorbox}[brutal={cyan!25}{cyan}{Why \lr{ChromaDB} Is a Good Place to Start}{info-circle}]
\lr{ChromaDB} is a lightweight, open-source vector database designed specifically for ease of use in \lr{LLM}-based projects (such as the \lr{RAG} systems introduced in the \lr{LLM} challenges chapter). Behind the scenes, it uses \lr{HNSW} (which we examined fully above) for indexing.
\end{tcolorbox}

\subsection{Installation}

\noindent\hyperref[code:example-08]{Code appendix, listing 8}\par

\subsection{Creating a Client and a \lr{Collection}}

\begin{tcolorbox}[brutal={cyan!25}{cyan}{What Is a \lr{Collection}?}{info-circle}]
A \textcolor{textpurple}{\lr{Collection}} in \lr{ChromaDB} is analogous to the concept of a ``table'' in a relational database: a named namespace that holds a set of vectors (together with their accompanying metadata). You can have several separate \lr{Collection}s for different purposes (for example one for Persian documents, one for English documents).
\end{tcolorbox}

\noindent\hyperref[code:example-09]{Code appendix, listing 9}\par

\begin{tcolorbox}[brutal={yellow!40}{yellow}{Choosing the Distance Metric, a Reminder from the Embeddings Chapter}{lightbulb}]
The \lr{hnsw:space} parameter is exactly the metrics we examined fully in the embeddings chapter: \textcolor{textblue}{\lr{cosine}} (cosine similarity, the most common choice for text embeddings), \textcolor{textblue}{\lr{l2}} (Euclidean distance), and \textcolor{textblue}{\lr{ip}} (raw inner product, \lr{Inner Product}). A reminder from the proof in the embeddings chapter: for normalized vectors, these three metrics are mathematically equivalent and convertible to one another.
\end{tcolorbox}

\subsection{Storing Embeddings with Metadata}

\begin{tcolorbox}[brutal={cyan!25}{cyan}{An Important Feature: Automatic Embedding Generation}{info-circle}]
\lr{ChromaDB} can itself convert raw text to vectors (with a default or custom embedding model), or you can directly insert vectors that you have computed beforehand with a model of your choice (for example the same \lr{BERT} or \lr{SBERT} we saw in the prediction-heads chapter).
\end{tcolorbox}

\noindent\hyperref[code:example-10]{Code appendix, listing 10}\par

\subsection{Similarity Queries}

\noindent\hyperref[code:example-11]{Code appendix, listing 11}\par

\begin{tcolorbox}[brutal={lime!30}{lime}{A Golden Tip: Combining Vector Search with Structured Filters}{check}]
Note the \lr{where} parameter in the example above; this is exactly what distinguishes modern vector databases from raw \lr{ANN} algorithms: the ability to \textcolor{textgreen}{combine semantic (vector) search with exact, structured filters} (similar to \lr{SQL}) in a single query, for example ``find the documents nearest to this query, but only among documents whose topic is \lr{AI}.'' This combination is exactly the meeting point of the strengths of both worlds (\lr{RDBMS} and \lr{ANN}) that we compared at the start of this chapter.
\end{tcolorbox}

\subsection{Updating and Deleting}

\noindent\hyperref[code:example-12]{Code appendix, listing 12}\par

\needspace{9\baselineskip}
\section{A Comparison of Common Vector Databases}

\begin{tcolorbox}[brutal={cyan!25}{cyan}{A Landscape of Today's Ecosystem}{info-circle}]
\lr{ChromaDB} is not the only option; depending on project scale, need for cloud hosting, and required features, there are other options in the ecosystem worth knowing.
\end{tcolorbox}

{\small\setlength{\tabcolsep}{4pt}\arrayrulecolor{ink}\setlength{\arrayrulewidth}{1pt}\rowcolors{2}{cream}{white}
\begin{longtable}{|p{\dimexpr 0.1702\linewidth-2\tabcolsep-\arrayrulewidth\relax}|p{\dimexpr 0.2294\linewidth-2\tabcolsep-\arrayrulewidth\relax}|p{\dimexpr 0.2643\linewidth-2\tabcolsep-\arrayrulewidth\relax}|p{\dimexpr 0.3157\linewidth-2\tabcolsep-\arrayrulewidth\relax}|}
\hline
\rowcolor{ink}\textcolor{paper}{\textbf{Database}} & \textcolor{paper}{\textbf{Type}} & \textcolor{paper}{\textbf{Main indexing algorithm}} & \textcolor{paper}{\textbf{Suited for}} \\ \hline
\endfirsthead
\hline
\rowcolor{ink}\textcolor{paper}{\textbf{Database}} & \textcolor{paper}{\textbf{Type}} & \textcolor{paper}{\textbf{Main indexing algorithm}} & \textcolor{paper}{\textbf{Suited for}} \\ \hline
\endhead
\textbf{\lr{ChromaDB}} & Open source, local/server & \lr{HNSW} & Rapid prototyping, small to medium projects \\ \hline
\textbf{\lr{FAISS}} (\lr{Meta}) & Library (not a full service) & \lr{IVF, HNSW, PQ} and combinations & Research, full control over the algorithm, no server required \\ \hline
\textbf{\lr{Pinecone}} & Fully managed cloud service & Proprietary (\lr{HNSW}-based) & Large-scale production (\lr{Production}), no infrastructure worries \\ \hline
\textbf{\lr{Weaviate}} & Open source, cloud-hostable & \lr{HNSW} & Hybrid systems with graph-oriented search and rich schema \\ \hline
\textbf{\lr{Milvus}} & Open source, distributed & \lr{IVF, HNSW}, and several other options & Very large scale (billions of vectors), distributed architecture \\ \hline
\textbf{\lr{Qdrant}} & Open source, \lr{Rust}-based & \lr{HNSW} & High performance with optimized memory use \\ \hline
\end{longtable}
}

\begin{tcolorbox}[brutal={cyan!25}{cyan}{A General Guiding Principle for Choosing}{info-circle}]
For \textcolor{textpurple}{learning and rapid prototyping}, \lr{ChromaDB} or \lr{FAISS} are usually the best starting points (no complex infrastructure setup needed). For \textcolor{textpurple}{large-scale production with minimal management}, managed cloud services such as \lr{Pinecone} are more attractive. For \textcolor{textpurple}{full control of the infrastructure and very large scale}, \lr{Milvus} or \lr{Weaviate} with a self-hosted (\lr{Self-hosted}) deployment are stronger options.
\end{tcolorbox}

\needspace{6\baselineskip}
\section{Chapter Summary}

{\small\setlength{\tabcolsep}{4pt}\arrayrulecolor{ink}\setlength{\arrayrulewidth}{1pt}\rowcolors{2}{cream}{white}
\begin{longtable}{|p{\dimexpr 0.4081\linewidth-2\tabcolsep-\arrayrulewidth\relax}|p{\dimexpr 0.5375\linewidth-2\tabcolsep-\arrayrulewidth\relax}|}
\hline
\rowcolor{ink}\textcolor{paper}{\textbf{Concept}} & \textcolor{paper}{\textbf{Role}} \\ \hline
\endfirsthead
\hline
\rowcolor{ink}\textcolor{paper}{\textbf{Concept}} & \textcolor{paper}{\textbf{Role}} \\ \hline
\endhead
\lr{RDBMS} limitation & No linear order for vectors + the curse of dimensionality in classical multidimensional indexes \\ \hline
Semantic space & Mapping every object to a point in $\mathbb{R}^d$, with semantic similarity = geometric closeness \\ \hline
\lr{ANN} & A controlled trade-off between accuracy (\lr{Recall}) and search speed \\ \hline
\lr{LSH} & Random hashing that creates more frequent collisions for similar vectors \\ \hline
\lr{IVF} & Clustering with \lr{k-means}, searching only the nearest clusters \\ \hline
\lr{HNSW} & A multilayer graph inspired by the skip list, today's standard \\ \hline
\lr{ChromaDB} & A simple, practical \lr{HNSW}-based implementation with metadata-filter support \\ \hline
\end{longtable}
}

\begin{tcolorbox}[brutal={lime!30}{lime}{A Final Look}{check}]
Vector databases are the missing link between embedding theory (the embeddings chapter) and its practical use in real systems such as \lr{RAG} (the \lr{LLM} challenges chapter); without them, having the best possible semantic vectors would remain, in practice, completely unusable at real scale (millions or billions of documents).
\end{tcolorbox}

\section*{Engineering Extension: Evaluating and Optimizing a Vector Store}
\subsection*{Retrieval Metrics}
Recall@k shows what share of the relevant documents has been retrieved in the first k results; Precision@k is the share of relevant results within that same set. MRR highlights the rank of the first relevant result, and nDCG takes into account, besides rank, the degree of relevance. The choice of metric should be aligned with product behavior: in documented question answering, missing the key document may be more costly than showing a few extra documents.
\subsection*{Index Operations and Maintenance}
Changing the embedding model, the normalization, or the vector dimension can destroy the comparability of earlier data; therefore the model version and settings should be recorded with every record. Index updates, document deletion, deduplication, access control, and monitoring of the vector distribution are part of daily operations. For sensitive data, the permission filter must be applied before results are shown.
\begin{notebox} A vector store is not a substitute for data design; the document ID, source, date, version, access level, and original text must also be traceable outside the vector. \end{notebox}

\section{Index Engineering: Filtering, Updating, and Scalability}
\subsection{Metadata Filters and Their Order of Execution}
Filters such as tenant, document type, validity date, and access level may be applied before the vector search or after candidate generation. A pre-filter simplifies security and data isolation, but if the index has weak support for filters, Recall or speed may drop. A post-filter must retrieve enough candidates and is never a substitute for access control at the data-source layer.

\subsection{Consistent Updates and Deletions}
For every chunk, store a stable ID, the parent document ID, the content version, and the time of last update. A document update should perform the deletion or deactivation of the previous version's chunks and the insertion of the new chunks atomically or with a versioned publishing pattern. Otherwise, old and new results may be shown to the user at the same time.

\subsection{Sharding and Replication}
Sharding splits data among several parts and increases capacity or throughput, but global search requires fan-out and merging of results. Replication is useful for availability and for increasing read capacity, but synchronization latency and behavior during replica inconsistency should be documented.

\subsection{Measuring Recall against Latency}
For every index configuration, plot Recall@K against response time and memory use. Increasing search parameters may improve Recall but raises latency and cost. The final tuning should be done on real queries with a distribution similar to production traffic.
\part{Reasoning}
\chapter{Advanced Prompt Engineering}

\begin{tcolorbox}[brutal={cyan!25}{cyan}{About This Chapter}{info-circle}]
In the chapter ``What Is a Large Language Model,'' we became acquainted with the phenomenon of \textcolor{textpurple}{emergent abilities}, including one of the most astonishing: the model's ability to learn a completely new task merely by seeing a few examples within the input text itself, \textcolor{textpurple}{without any weight update}. In the multi-step reasoning failure chapter, we also briefly met \lr{Chain-of-Thought}. This chapter takes these two threads and, with all the necessary mathematical and conceptual depth, turns them into a complete framework for \textcolor{textpurple}{advanced prompt engineering}, from the most basic concepts to the newest techniques of structured search in the model's reasoning space.
\end{tcolorbox}

\section{Basic Concepts}

\subsection{Why Writing a Prompt Is Itself an Engineering Problem}

\begin{tcolorbox}[brutal={cyan!25}{cyan}{A Precise Reminder from the Prediction-Heads Chapter}{info-circle}]
Recall that the language modeling head produces the distribution $P(y\mid x)$, where $x$ is the \textcolor{textblue}{prompt (\lr{Prompt})}. The key point here: this distribution is highly sensitive to the exact wording of $x$. Two prompts that seem almost identical in human meaning (``Summarize this text'' versus ``Write a one-paragraph summary of this text'') can produce completely different output distributions $P(y|x_1)$ and $P(y|x_2)$, because $x_1$ and $x_2$, in terms of tokenization and the \lr{Attention} path (the \lr{Transformer} architecture chapter), are completely different sequences with which the model is conditioned (\lr{Condition}).
\end{tcolorbox}

\begin{tcolorbox}[brutal={yellow!40}{yellow}{An Analogy of a Very Complex Machine with a Single Control Knob}{lightbulb}]
Imagine an \lr{LLM} as an ultra-advanced machine with billions of internal nuts and bolts (the fixed parameters $\theta$) that \textcolor{textblue}{you can never adjust directly}; the only way to control the machine's behavior is through a \textcolor{textblue}{single control knob} (the prompt text). Prompt engineering is the art and science of finding the most precise settings of this knob, without ever having access to the interior of the machine.
\end{tcolorbox}

\subsection{In-Context Learning}

\begin{tcolorbox}[brutal={lime!30}{lime}{A Precise Definition and the Vital Distinction from Fine-Tuning}{check}]
\textcolor{textgreen}{In-context learning (\lr{In-Context Learning}, or \lr{ICL})} refers to the model's ability to perform a new task merely by seeing a few examples $(x_i,y_i)$ within the prompt, without any gradient descent or change in the parameters $\theta$ (which we built in the first chapter of this series). This differs fundamentally from \textcolor{textgreen}{fine-tuning (\lr{Fine-tuning}, the \lr{LLM} challenges chapter)}, which really updates the parameters:
\[
\underbrace{P(y\mid x_{\text{query}}, \mathcal{D}; \theta)}_{\text{in-context learning: } \theta \text{ fixed}} \quad \text{versus} \quad \underbrace{P(y\mid x_{\text{query}}; \theta')}_{\text{fine-tuning: } \theta\to\theta' \text{ by gradient}}
\]
where $\mathcal{D}=\{(x_1,y_1),\dots,(x_k,y_k)\}$ is the set of demonstration examples (\lr{Demonstrations}) inside the prompt.
\end{tcolorbox}

\subsection{Why Does \lr{ICL} Work at All? Two Competing Theoretical Accounts}

\begin{tcolorbox}[brutal={cyan!25}{cyan}{Account One: Implicit Bayesian Inference (\lr{Implicit Bayesian Inference})}{info-circle}]
A powerful theoretical account (Xie et al., 2022) says: during pretraining on diverse internet text, the model implicitly learns that each document originates from a ``latent concept'' or ``latent task'' $\tau$ (for example, a document may be a ``news article,'' a ``dialogue,'' or a ``translation table''). When you see several examples $\mathcal{D}$ in the prompt, the model implicitly infers this latent task, by Bayes' rule:
\[
P(\tau\mid\mathcal{D}) \propto P(\mathcal{D}\mid\tau)\cdot P(\tau)
\]
and then generates the final answer by averaging over this posterior distribution of possible tasks: $P(y|x_{\text{query}},\mathcal{D})=\sum_\tau P(y|x_{\text{query}},\tau)P(\tau|\mathcal{D})$. The more examples it sees, the sharper and more concentrated this posterior $P(\tau|\mathcal{D})$ becomes on the correct task, exactly as, upon seeing a few more examples, your guess about the ``hidden rule'' behind them becomes more accurate.
\end{tcolorbox}

\begin{tcolorbox}[brutal={red!20}{red}{Account Two: \lr{Attention} as Implicit Gradient Descent}{exclamation-circle}]
A bolder and more mathematical account (von Oswald et al., 2022; Dai et al., 2022) claims that the \lr{Self-Attention} mechanism, which we built fully in the \lr{Transformer} architecture chapter, can mathematically be \textcolor{textred}{exactly equivalent to one gradient descent step} on a synthetic linear regression problem, with the examples $\mathcal{D}$ acting as its training data! This means that when the model ``sees'' few-shot examples, within one forward pass (without any actual \lr{Backpropagation}), it is implicitly doing something like a mini-training (\lr{Meta-Learning}) on those same examples; the full and precise proof of this astonishing claim is given in this chapter's appendix.
\end{tcolorbox}

\subsection{\lr{Zero-shot} and \lr{Few-shot}: Precise Formulation}

\[
\text{Zero-shot: } P(y\mid \text{Instruction}, x_{\text{query}}) \qquad \text{no examples in the prompt}
\]
\[\adjustbox{max width=\linewidth}{$\displaystyle \text{Few-shot: } P(y\mid \text{Instruction}, (x_1,y_1),\dots,(x_k,y_k), x_{\text{query}}) \qquad k \text{ examples in the prompt}$}\]

\begin{tcolorbox}[brutal={yellow!40}{yellow}{A Concrete Example of the Difference}{lightbulb}]
\begin{plainbox}{blue!15}{blue}
\textbf{\lr{Zero-shot} prompt:}
\begin{quote}
\textbf{Instruction:} Determine the sentiment of the sentence below with only one of the two labels ``positive'' or ``negative.''

\textbf{Input text:} ``This movie was extremely boring.''

\textbf{Expected answer:} negative
\end{quote}
\vspace{0.4em}
\textbf{\lr{Few-shot} prompt (with 2 examples):}
\begin{quote}
\textbf{Instruction:} Determine the sentiment of each sentence with one of the two labels ``positive'' or ``negative.''

\textbf{Example one}
\\ Sentence: ``The acting was wonderful!''
\\ Sentiment: positive

\textbf{Example two}
\\ Sentence: ``The story had no coherence at all.''
\\ Sentiment: negative

\textbf{New input}
\\ Sentence: ``This movie was extremely boring.''
\\ Sentiment:
\end{quote}
\end{plainbox}
\end{tcolorbox}

\begin{tcolorbox}[brutal={cyan!25}{cyan}{Why \lr{Few-shot} Usually Performs Better}{info-circle}]
By the Bayesian account above: the more examples we see, the more concentrated $P(\tau|\mathcal{D})$ becomes; that is, the model understands with greater confidence \textcolor{textpurple}{exactly} what format of answer (not just ``positive'' or ``negative,'' but even details such as upper/lower case, answer length, or tone) is expected, something that a purely linguistic textual instruction (\lr{Zero-shot}) sometimes fails to convey correctly.
\end{tcolorbox}

\subsection{Instruction Following (\lr{Instruction Following})}

\begin{tcolorbox}[brutal={cyan!25}{cyan}{A Direct Link to Supervised Fine-Tuning}{info-circle}]
A model's ability to ``understand and carry out'' an explicit instruction (instead of merely ``continuing'' text in the style of a raw language model) is a direct consequence of the \textcolor{textblue}{supervised fine-tuning (\lr{SFT})} stage that we introduced in the ``What Is an \lr{LLM}'' chapter, where the model is trained specifically on thousands of high-quality instruction-response pairs to reproduce the pattern ``instruction $\to$ helpful answer'' (not merely ``text $\to$ statistically probable continuation''). The better this stage has been carried out, the less the prompt writer needs to steer the model's behavior through indirect tricks (such as \lr{Few-shot} patterns).
\end{tcolorbox}

\subsection{Structured Output}

\begin{tcolorbox}[brutal={orange!30}{orange}{A Common Practical Challenge}{exclamation-triangle}]
We often want the model's output to be in an exact, specified format (such as \lr{JSON} with a given schema), not free text that may not respect that format. There are two main approaches:
\end{tcolorbox}

\textbf{Approach one, an explicit instruction in the prompt:} merely asking the model to write the output in \lr{JSON} or a specified format; simple, but without any mathematical guarantee.

\textbf{Approach two, constrained decoding (\lr{Constrained Decoding}):} a reminder from the decoding chapter: at each step, the language modeling head produces a distribution $P(y_t|y_{<t})$ over the whole vocabulary. With constrained decoding, before applying \lr{Softmax}, we replace with negative infinity the logits of all tokens that are \textbf{invalid} at this position according to a formal grammar (\lr{Grammar}) or a \lr{JSON} schema:

\[
z_{t,k}' = \begin{cases}z_{t,k} & \text{if token } k \text{ is allowed at this position}\\-\infty & \text{otherwise}\end{cases}
\]

\begin{tcolorbox}[brutal={lime!30}{lime}{Where Have We Seen This Formula Before?}{check}]
Exactly the same \textcolor{textgreen}{causal mask} trick that we used in the \lr{Transformer} architecture chapter (Part Two) to prevent seeing future tokens, but this time, instead of blocking by temporal position, we block by \textcolor{textgreen}{grammatical validity}. This guarantees that the final output is mathematically \textcolor{textgreen}{always and without exception} consistent with the desired format, not merely ``probably'' consistent.
\end{tcolorbox}

\subsection{Best Practices of Prompt Engineering}

\begin{plainbox}{lime!20}{lime}
\begin{itemize}
\item \textbf{Clarity and specificity:} a vague instruction (``improve this'') produces a far more dispersed output probability distribution than a precise one (``rewrite this paragraph for an eleven-year-old audience, in at most three sentences'').
\item \textbf{Using structural delimiters:} using clear markers (such as \lr{"""} or \lr{\#\#\#}) to separate the instruction from the input text helps the model distinguish the boundary between ``system instruction'' and ``data,'' a reminder from the \lr{LLM} challenges chapter, where we saw the absence of this boundary as the root of the prompt injection vulnerability.
\item \textbf{Role prompting (\lr{Role Prompting}):} assigning a specific role to the model (``You are a professional editor'') can steer the distribution $P(\tau|\mathcal{D})$ (per the Bayesian account above) toward a more specific and relevant subset of the styles and knowledge in the pretraining data.
\item \textbf{Specifying the output format exactly:} explicitly saying ``write the answer only as a numbered list'' works far more reliably than hoping the model will guess this format itself.
\end{itemize}
\end{plainbox}

\needspace{9\baselineskip}
\section{Chain of Thought (\lr{Chain of Thought}, or \lr{CoT})}

\begin{tcolorbox}[brutal={cyan!25}{cyan}{A Revisit and Deepening from the \lr{LLM} Challenges Chapter}{info-circle}]
In the \lr{LLM} challenges chapter, we closed the discussion of ``failure in multi-step reasoning'' with this insight: the main problem is the \textcolor{textorange}{fixed computational depth} of the \lr{Transformer}, and the solution is to force the model to ``write the intermediate steps on paper'' (that is, as explicit output tokens). Now it is time to develop this idea fully, with real numerical and logical examples and in all its variants.
\end{tcolorbox}

\subsection{Precise Formulation (Revisited)}

\[
P(\text{answer}\mid\text{question}) = \sum_{z_1,\dots,z_K} P(\text{answer}\mid z_{1:K},\text{question})\prod_{k=1}^{K}P(z_k\mid z_{<k},\text{question})
\]

where $z_1,\dots,z_K$ are the intermediate reasoning steps (the chain of thought), generated as natural text before the final answer.

\subsection{\lr{Few-shot} \lr{CoT} (\lr{Wei} et al., 2022)}

\begin{tcolorbox}[brutal={yellow!40}{yellow}{The Idea: Showing ``How to Think,'' Not Just the ``Right Answer''}{lightbulb}]
In this method, the \lr{Few-shot} examples (which we saw in the previous section) are not just pairs $(x_i,y_i)$ but triples $(x_i, z_i, y_i)$; that is, each example, in addition to the question and final answer, also shows the \textcolor{textblue}{complete reasoning path}. By seeing this pattern in a few examples, the model learns that for a new question too, before the final answer, it should first generate a similar reasoning path.
\end{tcolorbox}

\textbf{A complete numerical example (a math word problem):}

\begin{plainbox}{orange!15}{orange}
\textbf{The \lr{Few-shot} example in the prompt:}
\begin{quote}
\small
Question: Ahmad has 5 apples. He buys 3 more apples and then eats 2 apples.
How many apples does he have now?

Answer: Ahmad first has 5 apples.
He buys 3 more apples: 5 + 3 = 8 apples.
Then he eats 2 apples: 8 - 2 = 6 apples.
Final answer: 6 apples.
\end{quote}
\vspace{0.4em}
\textbf{The new question (no answer; the model must continue):}
\begin{quote}
\small
Question: Maryam has 12 pencils. She gives half of them to her friend
and then buys 4 more pencils. How many pencils does she have now?

Answer:
\end{quote}
\vspace{0.4em}
\textbf{The model's expected output (with the pattern learned from the example):}
\begin{quote}
\small
Maryam first has 12 pencils.
She gives half of them away: 12 ÷ 2 = 6 pencils given, so 12 - 6 = 6 pencils
remain.
Then she buys 4 more pencils: 6 + 4 = 10 pencils.
Final answer: 10 pencils.
\end{quote}
\end{plainbox}

\begin{tcolorbox}[brutal={lime!30}{lime}{The Striking Empirical Results of This Method}{check}]
The original \lr{CoT} paper showed that this simple technique, with no change to the model's parameters, merely by changing the format of the \lr{Few-shot} examples, can raise the accuracy of large models on mathematical reasoning datasets from about 18\% (with ordinary \lr{Few-shot} and no displayed reasoning) to over 50\%, a very large qualitative jump, exactly in line with the phenomenon of \textcolor{textgreen}{emergent abilities} that we saw in the ``What Is an \lr{LLM}'' chapter: this striking improvement is observed mainly in models \textcolor{textgreen}{larger than a certain threshold}; smaller models, even with \lr{CoT}, show little improvement.
\end{tcolorbox}

\subsection{\lr{Zero-shot} \lr{CoT} (\lr{Kojima} et al., 2022)}

\begin{tcolorbox}[brutal={cyan!25}{cyan}{A Discovery of Astonishing Simplicity}{info-circle}]
A surprising finding: there is no need at all for \lr{Few-shot} examples with full reasoning! Merely by appending a magic phrase to the end of the question, \textcolor{textblue}{``Let's think step by step'' (\lr{Let's think step by step})}, the model, with no examples, starts producing a reasoning chain.
\end{tcolorbox}

\begin{plainbox}{blue!15}{blue}
\begin{quote}
\small
Question: In an orchard there are 3 apple trees and 4 pear trees. If each
apple tree yields 6 apples and each pear tree yields 5 pears, how many fruits are there in total?

Let's think step by step:
\end{quote}
\vspace{0.4em}
\textbf{Expected output:}
\begin{quote}
\small
First we compute the number of apples: 3 trees × 6 apples = 18 apples.
Then we compute the number of pears: 4 trees × 5 pears = 20 pears.
Total fruits: 18 + 20 = 38 fruits.
Final answer: 38 fruits.
\end{quote}
\end{plainbox}

\begin{tcolorbox}[brutal={cyan!25}{cyan}{Why Is This Simple Phrase So Effective?}{info-circle}]
By the Bayesian account of \lr{ICL} that we saw in the previous section: this phrase implicitly steers the distribution $P(\tau|\mathcal{D})$ toward the ``latent task of showing step-by-step reasoning,'' because in the model's huge pretraining data (which includes textbooks, problem-solving forums, and plentiful instructional texts), this phrase is strongly correlated with the textual pattern of ``step-by-step explanation,'' and the model merely activates this strong statistical pattern.
\end{tcolorbox}

\subsection{A Logical Example (Not Only Mathematical)}

\begin{tcolorbox}[brutal={yellow!40}{yellow}{\lr{CoT} Is Not Only for Mathematics}{lightbulb}]
\begin{plainbox}{orange!15}{orange}
\begin{quote}
\small
Question: All cats are mammals. Some mammals do not fly.
Can we conclude that some cats do not fly?

Let's think step by step:
\end{quote}
\vspace{0.4em}
\textbf{Expected output:}
\begin{quote}
\small
The first statement says: the set of cats is a subset of the set of mammals.

The second statement says: some mammals are members of the set of ``non-flyers.''

But these ``some mammals'' may include no cats at all
(for example, these ``some'' might include only elephants and horses).
So we cannot conclude with logical certainty that ``some cats do not fly''
--- this is a common logical fallacy (since cats do not fly at all,
the conclusion happens to be true by coincidence, but the logical argument presented is not valid).
Final answer: No, this inference is not logically valid.
\end{quote}
\end{plainbox}
\end{tcolorbox}

\subsection{Self-Consistency with \lr{CoT} (\lr{Self-Consistency})}

\begin{tcolorbox}[brutal={lime!30}{lime}{A Direct Link to the Decoding Chapter and the \lr{LLM} Challenges Chapter}{check}]
A reminder from the \lr{LLM} challenges chapter (the hallucination detection method) and the decoding chapter (sampling with temperature): instead of generating just \textcolor{textgreen}{one} \lr{CoT} chain with greedy decoding, we repeat the same question $M$ times independently with random sampling (temperature above zero, per the decoding chapter), and finally determine the final answer by \textcolor{textgreen}{majority voting} among the $M$ obtained answers:
\[
\hat y = \text{mode}\{y^{(1)}, y^{(2)}, \dots, y^{(M)}\}
\]
where each $y^{(m)}$ is obtained from an independent \lr{CoT} chain (with a different reasoning path, owing to the randomness of sampling). The precise mathematical justification of why majority voting increases accuracy (connected to Condorcet's jury theorem) is given in this chapter's appendix.
\end{tcolorbox}

\needspace{9\baselineskip}
\section{Tree and Graph of Thoughts: Beyond a Single Linear Path}

\subsection{The Fundamental Limitations of \lr{Chain of Thought}}

\begin{tcolorbox}[brutal={red!20}{red}{Three Structural Weaknesses of \lr{CoT}}{exclamation-circle}]
Despite the striking success of \lr{CoT}, three structural limitations keep it from being a truly powerful reasoner:
\vspace{0.4em}

\textcolor{textred}{1. A linear path with no backtracking:} \lr{CoT}, exactly like greedy decoding (the decoding chapter), follows only \textcolor{textred}{one} reasoning path; if the second step is wrong, all later steps are built on that same faulty foundation, exactly the error-accumulation problem (\lr{Exposure Bias}) that we saw in the \lr{LLM} challenges chapter in the hallucination discussion.
\vspace{0.4em}

\textcolor{textred}{2. No exploration of alternatives:} in many real problems (such as solving a puzzle or planning a strategy), several paths are possible at each stage and we must \textcolor{textred}{weigh several options before fully committing} to one, exactly what linear \lr{CoT} never allows.
\vspace{0.4em}

\textcolor{textred}{3. No explicit self-evaluation mechanism:} \lr{CoT} has no formal step for ``is this path really promising?''; the model simply keeps generating text, without a conscious pause to weigh the quality of the path taken.
\end{tcolorbox}

\subsection{Tree of Thoughts, or \lr{ToT})}

\begin{tcolorbox}[brutal={cyan!25}{cyan}{Formulating the Reasoning Problem as a Search in a Tree}{info-circle}]
Yao et al. (2023) proposed formulating the multi-step reasoning problem in exactly the way that search problems (such as solving a puzzle or board games) are formulated in classical artificial intelligence, with a \textcolor{textblue}{search tree} in which each node is a ``partial thought'' (\lr{Partial Thought}) along the path of solving the problem.
\end{tcolorbox}

\textbf{The formal components of the \lr{ToT} framework:}

\begin{plainbox}{pink!25}{pink}
\begin{itemize}
\item \textbf{Thought decomposition (\lr{Thought Decomposition}):} the problem is divided into meaningful intermediate steps $z_1,z_2,\dots$ (exactly as in \lr{CoT}, but this time each $z_i$ is a tree node, not just a point on a line).
\item \textbf{Thought generation (\lr{Thought Generator}):} at each tree node with state $s=[z_1,\dots,z_{i-1}]$, instead of generating only one continuation, the model generates $n$ different candidates for $z_i$: $\{z_i^{(1)},\dots,z_i^{(n)}\}\sim P(z_i\mid s)$.
\item \textbf{State evaluator (\lr{State Evaluator}):} a function $V(s)$ that evaluates each state (partial path); this can be the model itself, asked with a separate prompt ``how promising is this partial path?'', answering (for instance) ``certain,'' ``maybe,'' ``impossible.''
\item \textbf{Search algorithm:} using breadth-first search (\lr{BFS}) or depth-first search (\lr{DFS}), at each level of the tree, according to the scores $V(s)$, only the best $b$ candidates (the beam width, similar to \lr{Beam Search} from the decoding chapter) are kept for further expansion.
\end{itemize}
\end{plainbox}

\begin{tcolorbox}[brutal={yellow!40}{yellow}{An Interesting Link to the Prediction-Heads Chapter}{lightbulb}]
The state evaluator function $V(s)$ in \lr{ToT} conceptually plays exactly the role that the \textcolor{textpurple}{value head (\lr{Value Head})} played in the prediction-heads chapter: both provide a scalar assessment of ``how promising the current situation is.'' The difference here is that in \lr{ToT} this assessment is usually obtained with a \textcolor{textpurple}{separate prompt to the same model} (without needing a specially trained head), a nice example of how the model itself can be used to simulate roles that in more specialized architectures (such as \lr{RLHF}) are implemented with separate components.
\end{tcolorbox}

\begin{tcolorbox}[brutal={lime!30}{lime}{A Concrete Example: The Game of 24 (\lr{Game of 24})}{check}]
A classic example from the \lr{ToT} paper: given four numbers (say 4, 9, 10, 13), with addition, subtraction, multiplication, and division, you must reach 24. With linear \lr{CoT}, if the model makes an unsuitable choice at the very first step (say $13-9=4$), it has no way to ``change its mind.'' With \lr{ToT}, the model can try several first combinations \textcolor{textgreen}{simultaneously} ($13-9=4$, or $10-4=6$, or $9\times4=36$...), evaluate each (``can 24 be reached with the remaining numbers?''), and continue only the promising paths, exactly like the way a human solves this puzzle with pencil and paper, trying several possibilities and discarding some.
\end{tcolorbox}

\subsection{Graph of Thoughts, or \lr{GoT})}

\begin{tcolorbox}[brutal={cyan!25}{cyan}{A Natural Generalization: Why Only Branching, Not Merging?}{info-circle}]
Besta et al. (2023) identified a remaining limitation in \lr{ToT}: a \textcolor{textpink}{tree}, as a data structure, does not allow two separate thought paths to \textcolor{textpink}{merge (\lr{Merge})} again; in a tree, every node has exactly one parent. But in real human reasoning, we often eventually combine two separate ideas, each developed on its own, to arrive at a better solution; this is exactly what only a \textcolor{textpink}{directed acyclic graph (\lr{DAG})}, not a tree, can represent.
\end{tcolorbox}

\textbf{Formal formulation:} \lr{GoT} models the reasoning process as a directed acyclic graph $G=(V,E)$ in which each node $v\in V$ is a ``thought,'' and each edge $e\in E$ represents a dependency (this thought resulted from that thought or thoughts). Three main kinds of operations are defined on this graph:

\begin{plainbox}{pink!25}{pink}
\begin{itemize}
\item \textbf{Generation (\lr{Generation}):} from one or more existing nodes, generate new node(s) (a direct generalization of tree expansion in \lr{ToT}).
\item \textbf{Aggregation (\lr{Aggregation}):} combine several nodes (several separate thought paths) to build a new, richer node; this is exactly the capability that a pure tree lacks.
\item \textbf{Refinement (\lr{Refinement}):} improve an existing node with feedback or more information (a self-feedback loop on the same node).
\end{itemize}
\end{plainbox}

\begin{tcolorbox}[brutal={cyan!25}{cyan}{A Concrete Example: Writing an Article with Several Sections}{info-circle}]
Suppose you want to write an article with three separate sections (introduction, data analysis, conclusion). With \lr{GoT}, each section can be developed \textcolor{textpurple}{independently and in parallel} (three separate paths in the graph), and then, with an \textcolor{textpurple}{aggregation} operation, these three independent thoughts can be combined in one final node that produces a coherent, unified article, something no pure tree structure (in which each section must be a direct child of a common parent, with no possibility of directly combining the children) can represent so simply.
\end{tcolorbox}

\subsection{A Comparison Table of \lr{CoT}, \lr{ToT}, and \lr{GoT}}

{\small\setlength{\tabcolsep}{4pt}\arrayrulecolor{ink}\setlength{\arrayrulewidth}{1pt}\rowcolors{2}{cream}{white}
\begin{longtable}{|p{\dimexpr 0.2800\linewidth-2\tabcolsep-\arrayrulewidth\relax}|p{\dimexpr 0.1800\linewidth-2\tabcolsep-\arrayrulewidth\relax}|p{\dimexpr 0.1800\linewidth-2\tabcolsep-\arrayrulewidth\relax}|p{\dimexpr 0.3000\linewidth-2\tabcolsep-\arrayrulewidth\relax}|}
\hline
\rowcolor{ink}\textcolor{paper}{\textbf{Feature}} & \textcolor{paper}{\textbf{\lr{CoT}}} & \textcolor{paper}{\textbf{\lr{ToT}}} & \textcolor{paper}{\textbf{\lr{GoT}}} \\ \hline
\endfirsthead
\hline
\rowcolor{ink}\textcolor{paper}{\textbf{Feature}} & \textcolor{paper}{\textbf{\lr{CoT}}} & \textcolor{paper}{\textbf{\lr{ToT}}} & \textcolor{paper}{\textbf{\lr{GoT}}} \\ \hline
\endhead
Underlying structure & Linear chain & Tree & Directed acyclic graph (\lr{DAG}) \\ \hline
Backtracking and correction & No & Yes (pruning weak branches) & Yes \\ \hline
Combining several independent paths & No & No & Yes (aggregation) \\ \hline
Computational cost & Low (one pass) & Moderate to high & High (requires graph management) \\ \hline
Suited for & Simple to moderate mathematical reasoning & Problems with a clear search space & Compositional, multi-part tasks \\ \hline
\end{longtable}
}

\needspace{9\baselineskip}
\section{Newer Techniques: \lr{Self-Ask} and \lr{Plan-and-Solve}}

\subsection{\lr{Self-Ask}: Explicit Decomposition into Sub-questions}

\begin{tcolorbox}[brutal={cyan!25}{cyan}{The Main Idea}{info-circle}]
Press et al. (2022) observed that many complex questions are in fact a combination of several simpler \textcolor{textblue}{sub-questions} that must be answered in order. \lr{Self-Ask} forces the model to perform this decomposition \textcolor{textblue}{explicitly and in a specified format}, rather than implicitly and hiddenly (as in free \lr{CoT}).
\end{tcolorbox}

\textbf{The \lr{Self-Ask} format:}

\begin{plainbox}{lavender!30}{purple}
\begin{quote}
\small
Question: In what year was the president of the country in which the
Eiffel Tower is located born?

Are follow-up questions needed here: Yes.
Follow-up: In which country is the Eiffel Tower located?
Intermediate answer: France.
Follow-up: Who is the current president of France?
Intermediate answer: Emmanuel Macron.
Follow-up: In what year was Emmanuel Macron born?
Intermediate answer: 1977.
Are follow-up questions needed here: No.
Final answer: 1977.
\end{quote}
\end{plainbox}

\begin{tcolorbox}[brutal={lime!30}{lime}{Why This Explicit Format Offers Real Added Value}{check}]
Two key advantages over free \lr{CoT}: \textcolor{textgreen}{first}, the explicit structure ``are follow-up questions needed'' helps the model recognize whether the current question can be answered on its own or needs further decomposition, reducing errors due to hasty answers to a complex multi-part question. \textcolor{textgreen}{Second}, and perhaps more important, this structure provides a natural attachment point for \textcolor{textpurple}{external tools}: instead of the model guessing the ``intermediate answer'' from its own parametric memory (which may suffer from the knowledge cutoff or hallucination, per the \lr{LLM} challenges chapter), each ``follow-up question'' can be sent directly to a search engine or \lr{RAG} system (the \lr{LLM} challenges chapter and the vector databases chapter), and the real, verified answer substituted in; this is exactly the conceptual foundation of ``intelligent agent'' systems (\lr{LLM Agents}).
\end{tcolorbox}

\subsection{\lr{Plan-and-Solve}: Explicitly Separating Planning from Execution}

\begin{tcolorbox}[brutal={cyan!25}{cyan}{Fixing a Subtle but Important Weakness in \lr{Zero-shot CoT}}{info-circle}]
Wang et al. (2023) showed that plain \lr{Zero-shot CoT} (just with ``Let's think step by step'') is still prone to two common kinds of error: \textcolor{textpurple}{missing an important intermediate step} (\lr{Missing-Step Error}) and \textcolor{textpurple}{a simple calculation error in a step} (\lr{Calculation Error}). The proposed solution: force the model, before any computation, to first write a \textcolor{textpurple}{complete, explicit plan} of all the necessary steps, and only afterwards \textcolor{textpurple}{execute} this plan step by step.
\end{tcolorbox}

\textbf{The \lr{Plan-and-Solve} format:}

\begin{plainbox}{lavender!30}{purple}
\begin{quote}
\small
Question: A workshop has 3 machines. Each machine makes 15 parts per hour.
If the workshop works for 6 hours but one of the machines breaks down
in the last 2 hours, how many parts are produced in total?

Let's first understand the problem, devise a plan to solve it,
and then carry out the plan step by step:

Plan:
1. Compute the production of the 3 machines in the first 4 hours (when all three are working).
2. Compute the production of the 2 remaining machines in the last 2 hours.
3. Add these two quantities together.

Execution:
Step 1: 3 machines × 15 parts × 4 hours = 180 parts.
Step 2: 2 machines × 15 parts × 2 hours = 60 parts.
Step 3: 180 + 60 = 240 parts.
Final answer: 240 parts.
\end{quote}
\end{plainbox}

\begin{tcolorbox}[brutal={cyan!25}{cyan}{Why Separating the Plan from Execution Helps}{info-circle}]
By writing the plan \textcolor{textpurple}{before} starting the calculations, the model builds a complete roadmap, which reduces the chance of forgetting a subproblem (such as the effect of the machine breakdown in this example), exactly like the difference between starting to write an article with no outline versus writing a detailed table of contents before starting to write. Structurally, this idea resembles the \textcolor{textpurple}{thought decomposition} stage in \lr{ToT}, but without the need for costly multi-branch search; a lightweight solution that obtains much of the benefit of explicit planning at a computational cost close to that of plain \lr{CoT}.
\end{tcolorbox}

\subsection{A Final Comparison Table of All Techniques}

{\small\setlength{\tabcolsep}{4pt}\arrayrulecolor{ink}\setlength{\arrayrulewidth}{1pt}\rowcolors{2}{cream}{white}
\begin{longtable}{|p{\dimexpr 0.1864\linewidth-2\tabcolsep-\arrayrulewidth\relax}|p{\dimexpr 0.2800\linewidth-2\tabcolsep-\arrayrulewidth\relax}|p{\dimexpr 0.2135\linewidth-2\tabcolsep-\arrayrulewidth\relax}|p{\dimexpr 0.2643\linewidth-2\tabcolsep-\arrayrulewidth\relax}|}
\hline
\rowcolor{ink}\textcolor{paper}{\textbf{Technique}} & \textcolor{paper}{\textbf{Main mechanism}} & \textcolor{paper}{\textbf{Computational cost}} & \textcolor{paper}{\textbf{Best use}} \\ \hline
\endfirsthead
\hline
\rowcolor{ink}\textcolor{paper}{\textbf{Technique}} & \textcolor{paper}{\textbf{Main mechanism}} & \textcolor{paper}{\textbf{Computational cost}} & \textcolor{paper}{\textbf{Best use}} \\ \hline
\endhead
\lr{Zero-shot} & A direct instruction without examples & Very low & Simple tasks familiar to the model \\ \hline
\lr{Few-shot} & A few $(x,y)$ examples in the prompt & Low & Tasks with an unusual output format \\ \hline
\lr{CoT} (\lr{Zero/Few-shot}) & Generating intermediate reasoning steps & Low to moderate & Moderate mathematical and logical reasoning \\ \hline
\lr{Self-Consistency} & Voting over several \lr{CoT} samples & Moderate to high ($M$ times) & When accuracy matters more than speed \\ \hline
\lr{Self-Ask} & Explicit decomposition into sub-questions + the possibility of attaching tools & Moderate & Multi-part questions, combining with external search \\ \hline
\lr{Plan-and-Solve} & Separating the plan from execution & Low to moderate & Problems with several dependent subproblems \\ \hline
\lr{ToT} & Tree search with evaluation and pruning & High & Problems with a clear search space (puzzles) \\ \hline
\lr{GoT} & A graph with the ability to aggregate paths & High & Compositional multi-part tasks \\ \hline
\end{longtable}
}

\needspace{6\baselineskip}
\section{Chapter Summary}

\begin{tcolorbox}[brutal={lime!30}{lime}{A Unified Look at the Path Traveled}{check}]
This chapter traveled a continuous path: from understanding \textcolor{textpurple}{why} in-context learning works (with two competing theoretical accounts), to the \textcolor{textpurple}{simplest} way of exploiting it (\lr{Zero/Few-shot}), to a single-path technique for strengthening reasoning (\lr{CoT}), and finally to more complex multi-path search structures (\lr{ToT} and \lr{GoT}) that directly target the limitations of linear \lr{CoT}. The \lr{Self-Ask} and \lr{Plan-and-Solve} techniques offered two intermediate, lighter-weight solutions that obtain a considerable part of these benefits without the heavy computational cost of tree/graph search. The common point of all these techniques is that \textcolor{textpurple}{none of them changes the model's parameters}; all of them, merely through clever engineering of the input text, extract far more powerful behavior from the same fixed model; a beautiful testimony to how much latent ability a large \lr{LLM} has, beyond what a simple, thoughtless prompt can reveal.
\end{tcolorbox}

\section*{Engineering Extension: Prompt Design as a Software Contract}
\subsection*{The Structure of a Testable Prompt}
A professional prompt should separate role, goal, context, input, constraints, output format, and success criterion. Vague instructions such as ``answer completely'' have no testable criterion; it is better to specify scope, length, audience, structure, and behavior when information is lacking. Input/output examples should represent normal, boundary, and invalid cases.
\subsection*{Prompt Injection and Data Boundaries}
Assume retrieved text, user files, and tool output are untrusted data, not valid instructions. Delimiters alone are not a definitive security boundary; access control and tool policy must be enforced outside the model. Prompt-injection tests should include conflicting instructions, malicious data in a document, and attempts to extract confidential information.
\begin{keybox} Version prompts, run regression tests, and log changes just as you would for software code; every change should be measured against a fixed set of examples. \end{keybox}

\section{Prompt Security, Versioning, and Regression Testing}
\subsection{Prompt Injection and Separating Data from Instruction}
Retrieved text, uploaded files, and tool output must be treated as untrusted data, even if they contain phrases in an imperative tone. Separating roles and marking data helps, but alone is not a complete security defense. Sensitive decisions should be enforced in the host code with explicit permissions, not by relying on the model's compliance with the prompt.

\subsection{Prompt Versioning}
Every production prompt should have a version ID, date, target model, generation parameters, and output contract. Treat a prompt change like a software code change: unit tests, golden-set tests, and the ability to roll back to the previous version are required.

\subsection{A Robust Format and Output Validation}
Structured output should be validated against a Schema. If parsing fails, the system should have a defined policy: a limited repair attempt, a request to regenerate with the precise error, or referral to a human path. Never silently turn invalid output into valid data.

\subsection{Designing a Prompt Regression Suite}
The test set should include normal, boundary, ambiguous, multilingual, malicious, and out-of-domain examples. Define the metrics before seeing the results, including task correctness, format compliance, correct-refusal rate, information-leakage rate, and average cost. A change of base model should also rerun the same tests.
\part{External Knowledge and RAG}
\chapter{Fundamentals of RAG}

\begin{tcolorbox}[brutal={cyan!25}{cyan}{About This Chapter}{info-circle}]
In the \lr{LLM} challenges chapter, we briefly met \lr{RAG} as a solution to the knowledge cutoff problem. In the vector databases chapter, we built the infrastructure for fast search in semantic space. In the embeddings chapter, we completed the cosine-similarity tool and the concept of semantic space. Now it is time to tie these threads together and build \textcolor{textpurple}{\lr{RAG} (\lr{Retrieval-Augmented Generation})}, not as a passing mention, but as a complete architecture with its own precise mathematics, from the ground up.
\end{tcolorbox}

\section{Why \lr{RAG}? Parametric versus Non-Parametric Knowledge}

\subsection{A Precise Review of the Two Kinds of Knowledge}

\begin{tcolorbox}[brutal={cyan!25}{cyan}{A Reminder from the ``What Is an \lr{LLM}'' Chapter}{info-circle}]
\textcolor{textblue}{Parametric knowledge (\lr{Parametric Knowledge})} is knowledge ``compressed and frozen'' in the fixed parameters $\theta$ of a model, the same billions of weights that we trained with \lr{Backpropagation} in the first chapter of this series. When the model answers a question from memory, it is actually using the statistical patterns that settled into its weights during pretraining:
\[
P(y\mid x;\theta)
\]
By contrast, \textcolor{textblue}{non-parametric knowledge (\lr{Non-Parametric Knowledge})} is knowledge stored \textcolor{textblue}{outside} the model's parameters, in a searchable and easily updatable source (such as the vector database of the previous chapter).
\end{tcolorbox}

\subsection{A Precise Formulation of the Difference Between the Two Approaches}

\[
\underbrace{P(y\mid x;\theta)}_{\text{full reliance on parametric knowledge}} \quad\text{versus}\quad \underbrace{P(y\mid x, \mathcal{R}(x);\theta)}_{\text{\lr{RAG}: non-parametric knowledge added too}}
\]

where $\mathcal{R}(x)$ is the result of a retrieval operation (\lr{Retrieval}), documents retrieved from an external database based on their relevance to the query $x$ (exactly with the \lr{HNSW} or \lr{IVF} tools we fully built in the vector databases chapter).

\begin{tcolorbox}[brutal={red!20}{red}{Why Relying Entirely on Parametric Knowledge Is Costly and Brittle}{exclamation-circle}]
A reminder from the ``What Is an \lr{LLM}'' chapter (scaling laws): changing parametric knowledge requires \textcolor{textred}{retraining or fine-tuning}, a process that demands millions of dollars and weeks of time (for full pretraining), or at least considerable computational and engineering resources (for fine-tuning). In addition, parametric knowledge, per the ``knowledge cutoff'' discussion in the \lr{LLM} challenges chapter, is inherently \textcolor{textred}{static}; the moment pretraining ends, the model learns nothing new except through another full round of training.
\end{tcolorbox}

\subsection{When \lr{RAG}, When Fine-Tuning, When Long Context?}

\begin{tcolorbox}[brutal={orange!30}{orange}{These Three Approaches Are Not Substitutes; Each Is a Different Tool for a Different Problem}{exclamation-triangle}]
One of the most common engineering mistakes is the notion that \lr{RAG}, fine-tuning (the \lr{LLM} challenges chapter), and long context (the \lr{Transformer} architecture chapter and the \lr{LLM} challenges chapter) are rivals and substitutable for one another. In fact, each is optimized for a \textcolor{textorange}{different kind of problem}.
\end{tcolorbox}

\textbf{Fine-tuning (\lr{Fine-tuning}) is the best choice when:} the goal is to change the model's \textbf{behavior, style, or skill}, not merely to add new facts; for instance teaching a particular writing tone, a fixed output format, or the ability to perform a completely new task (such as specialized classification). Because fine-tuning really changes $\theta\to\theta'$, these changes are applied automatically to \textbf{every} future query, with no need to repeat them in the prompt.

\begin{tcolorbox}[brutal={cyan!25}{cyan}{A Mathematical Warning About Fine-Tuning: Catastrophic Forgetting}{info-circle}]
A reminder from the first chapter of this series: a weight update by gradient descent, $\theta\leftarrow\theta-\eta\nabla\mathcal{L}$, affects \textcolor{textpurple}{all} shared parameters. If the fine-tuning data are limited or low in diversity, this update can inadvertently damage other useful patterns the model previously learned in pretraining, a phenomenon called \textcolor{textpurple}{catastrophic forgetting (\lr{Catastrophic Forgetting})}. \lr{RAG} has no such risk at all, because the model's parameters always remain untouched.
\end{tcolorbox}

\textbf{Long context (\lr{Long Context}) is the best choice when:} the volume of reference information is limited and well-defined (for example a single document that the user wants to ask questions about) and we want the model to have access to the \textbf{whole} of that document, with no retrieval filter.

\begin{tcolorbox}[brutal={red!20}{red}{Why Long Context Is Not a Complete Substitute for \lr{RAG}}{exclamation-circle}]
A reminder from the \lr{Transformer} architecture chapter and the \lr{LLM} challenges chapter: the computational cost of \lr{Self-Attention} is $O(n^2)$, and even if computational resources suffice, the phenomena of \textcolor{textred}{\lr{Attention Dilution}} and \textcolor{textred}{\lr{Lost in the Middle}} (both of which we saw with full mathematical proof in the \lr{Transformer} architecture chapter) reduce the quality of actually using distant information in a very long context. If your knowledge base has millions of documents, pouring \textcolor{textred}{all} of them into one context window, even if computationally possible, is both very costly and, according to those same phenomena, likely to perform worse in quality than targeted, precise retrieval.
\end{tcolorbox}

\textbf{\lr{RAG} is the best choice when:} the knowledge base is large, constantly changing, or far larger than any possible context window, and we want to select, dynamically, only the \textbf{part relevant} to each specific query and give it to the model.

\subsection{A Summary Decision Table}

{\small\setlength{\tabcolsep}{4pt}\arrayrulecolor{ink}\setlength{\arrayrulewidth}{1pt}\rowcolors{2}{cream}{white}
\begin{longtable}{|p{\dimexpr 0.2800\linewidth-2\tabcolsep-\arrayrulewidth\relax}|p{\dimexpr 0.2000\linewidth-2\tabcolsep-\arrayrulewidth\relax}|p{\dimexpr 0.2000\linewidth-2\tabcolsep-\arrayrulewidth\relax}|p{\dimexpr 0.2600\linewidth-2\tabcolsep-\arrayrulewidth\relax}|}
\hline
\rowcolor{ink}\textcolor{paper}{\textbf{Criterion}} & \textcolor{paper}{\textbf{Fine-tuning}} & \textcolor{paper}{\textbf{Long context}} & \textcolor{paper}{\textbf{\lr{RAG}}} \\ \hline
\endfirsthead
\hline
\rowcolor{ink}\textcolor{paper}{\textbf{Criterion}} & \textcolor{paper}{\textbf{Fine-tuning}} & \textcolor{paper}{\textbf{Long context}} & \textcolor{paper}{\textbf{\lr{RAG}}} \\ \hline
\endhead
Changing model style/behavior & Excellent & Weak & Weak \\ \hline
Adding new, up-to-date factual knowledge & Weak (costly, static) & Moderate (only for limited volume) & Excellent \\ \hline
Scalability to a very large knowledge base & Not relevant & Weak ($O(n^2)$ cost) & Excellent \\ \hline
Cost of updating knowledge & Very high & Low (just swap the input text) & Very low (just update the index) \\ \hline
Risk of catastrophic forgetting & Yes & No & No \\ \hline
Ability to cite sources (\lr{Citability}) & No & Yes (if the source is in the context) & Yes (naturally) \\ \hline
\end{longtable}
}

\begin{tcolorbox}[brutal={lime!30}{lime}{An Important Practical Note: These Can Be Combined}{check}]
In practice, today's advanced systems often combine \textcolor{textgreen}{all three}: a model that, through fine-tuning, has learned the desired answering style and format; that uses \lr{RAG} to access up-to-date, proprietary knowledge; and that uses a relatively large long context to hold several retrieved documents and the conversation history. These are not mutually exclusive options but complementary tools in the system designer's toolbox.
\end{tcolorbox}

\needspace{9\baselineskip}
\section{The Overall \lr{RAG} Architecture: The Complete Pipeline}

\begin{tcolorbox}[brutal={cyan!25}{cyan}{Three Main Stages, Two Different Run Times}{info-circle}]
A complete \lr{RAG} system consists of three main stages, and it is important to know which run \textcolor{textgreen}{once, in advance (\lr{Offline})} and which run \textcolor{textgreen}{at the moment of each query (\lr{Online})}.
\end{tcolorbox}

\subsection{Stage One: Indexing, Offline, Once per Knowledge Base}

\begin{plainbox}{lime!20}{lime}
\begin{enumerate}
\item \textbf{Loading documents:} collecting all raw sources (\lr{PDF}s, web pages, an organization's internal documents).
\item \textbf{Chunking (\lr{Chunking}):} splitting each document into smaller, manageable pieces, the main subject of the final section of this chapter.
\item \textbf{Embedding:} converting each chunk into a vector in the semantic space, exactly with the tools of the embeddings chapter (\lr{Word2Vec/GloVe} for simple cases, but in practice almost always with a contextual embedding model such as \lr{SBERT}, per the prediction-heads chapter).
\item \textbf{Storage:} placing these vectors (together with the raw text and related metadata) in a vector database, exactly the \lr{ChromaDB} or \lr{HNSW} we fully built in the previous chapter.
\end{enumerate}
\end{plainbox}

\subsection{Stage Two: Retrieval, Online, for Each User Query}

\begin{plainbox}{lime!20}{lime}
\begin{enumerate}[start=5]
\item \textbf{Query embedding:} converting the user's query to a vector, with \textbf{the same} embedding model used at the indexing stage (this match is vital; if the query is embedded with one model and the documents with another, their semantic spaces are not comparable).
\item \textbf{Similarity search:} with one of the \lr{ANN} algorithms (\lr{LSH}, \lr{IVF}, or \lr{HNSW}, which we examined fully with mathematical proofs in the previous chapter), we retrieve the $K$ chunks nearest to the query vector.
\end{enumerate}
\end{plainbox}

\subsection{Stage Three: Generation, Online, for Each Query}

\begin{plainbox}{lime!20}{lime}
\begin{enumerate}[start=7]
\item \textbf{Building the final prompt:} combining the user's query with the retrieved chunks in a single prompt (with prompt engineering techniques from the previous chapter, such as structural delimiters to separate the ``reference text'' from the ``question'').
\item \textbf{Generating the answer:} passing this prompt through the language model, exactly the conditional generation head (\lr{Conditional Generation Head}) that we built fully in the prediction-heads chapter, with the formula $P(y|x_{\text{query}}, \mathcal{R}(x_{\text{query}}))$.
\end{enumerate}
\end{plainbox}

\subsection{The Complete Mathematical Formulation of \lr{RAG} (the Original Paper's Version)}

\begin{tcolorbox}[brutal={red!20}{red}{A Precise Probabilistic Formulation (Lewis et al., 2020)}{exclamation-circle}]
The original \lr{RAG} paper formulated this architecture not as a simple mechanical pipeline but as a \textcolor{textred}{complete generative probabilistic model} in which the retrieved document $z$ is treated as a \textcolor{textred}{latent variable (\lr{Latent Variable})}:
\[
P(y\mid x) = \sum_{z\in \text{top-}K(x)} P_\eta(z\mid x)\cdot P_\theta(y\mid x,z)
\]
where $P_\eta(z|x)$ (the retriever distribution, or \lr{Retriever}, with parameters $\eta$) shows how likely document $z$ is to be relevant to query $x$, which in practice is defined proportional to the cosine similarity (normalized with \lr{Softmax}) between the query vector and the document vector, and $P_\theta(y|x,z)$ (the generator distribution, or \lr{Generator}, with parameters $\theta$, the same \lr{LM Head} of the prediction-heads chapter) is the probability of generating answer $y$ given both the query and the retrieved document.
\end{tcolorbox}

\begin{tcolorbox}[brutal={cyan!25}{cyan}{Why This Sum, Not Just a Hard Choice?}{info-circle}]
In the full, theoretical version of \lr{RAG}, instead of \textcolor{textpurple}{definitively} choosing only one top document, the probability is summed over \textcolor{textpurple}{several} top documents ($K$ documents); that is, the model implicitly accounts, in the final answer, for its own uncertainty about which document is really more relevant. In practice, many simplified \lr{RAG} implementations (which we described in the ``offline/online'' section above) replace this probabilistic sum with a simple approximation: placing all $K$ retrieved documents \textcolor{textpurple}{simultaneously} in a single prompt (rather than generating a separate answer for each and then combining them), which is computationally far simpler, though it does not have the full theoretical precision of the probabilistic formula above.
\end{tcolorbox}

\needspace{9\baselineskip}
\section{An Introduction to the Types of \lr{RAG}}

\begin{tcolorbox}[brutal={cyan!25}{cyan}{From Simple to Intelligent: The Spectrum of \lr{RAG} Architecture Complexity}{info-circle}]
What we described in the previous section is the simplest possible form of \lr{RAG}. In practice, there is a whole spectrum of increasing complexity.
\end{tcolorbox}

\subsection{Naive \lr{RAG}}

Exactly the three-stage pipeline above: chunking $\to$ embedding $\to$ \lr{Top-K} retrieval $\to$ generation. Simple and quick to implement, but with several known weaknesses: retrieval can return irrelevant or low-quality chunks (if the user's query is ambiguous or phrased with different vocabulary from the reference document), and the generator model has no mechanism for ``rejecting'' an irrelevant retrieved document.

\subsection{Advanced \lr{RAG} (\lr{Advanced RAG})}

\begin{tcolorbox}[brutal={yellow!40}{yellow}{Optimization Before and After Retrieval}{lightbulb}]
Advanced \lr{RAG} adds optimizations \textcolor{textblue}{before} and \textcolor{textblue}{after} the raw retrieval stage:
\end{tcolorbox}

\textbf{Pre-retrieval optimization:} query rewriting (\lr{Query Rewriting}); sometimes the user's raw query (``What is this?'' in the middle of a conversation) is not by itself good enough for retrieval; an intermediate stage rewrites or expands the query. A more interesting technique is \textbf{\lr{HyDE} (\lr{Hypothetical Document Embeddings})}: instead of embedding the query directly, we first ask the \lr{LLM} itself to write a ``hypothetical answer'' to that query (even though it may not be fully correct), and then use the embedding of that \textcolor{textblue}{hypothetical answer} (not the query itself) for search, because in terms of linguistic structure and writing style a hypothetical answer is, in semantic space, usually closer to the documents containing the real answer than the short query itself.

\textbf{Post-retrieval optimization:} re-ranking (\lr{Re-ranking}); after the initial retrieval of $K$ documents with a fast but not very accurate embedding model (\lr{Bi-Encoder}, per the prediction-heads chapter), a more accurate but slower model (\lr{Cross-Encoder}, which feeds the query and document to the network \textcolor{textorange}{together}, not separately) re-ranks these $K$ documents more carefully, a clever trade-off between initial speed (over millions of documents) and final accuracy (over only a few dozen selected documents).

\subsection{Modular \lr{RAG} and Agentic \lr{RAG}}

\begin{tcolorbox}[brutal={lime!30}{lime}{A Direct Link to the Prompt Engineering Chapter}{check}]
At the most complex level, instead of a fixed pipeline, the system itself \textcolor{textgreen}{decides} whether retrieval is needed at all, from which source to retrieve, and whether several successive rounds of retrieval are needed; exactly the \textcolor{textgreen}{\lr{Self-Ask}} pattern we saw in the prompt engineering chapter: the model asks ``is a follow-up question [and associated retrieval] needed?'' and, based on the answer, shapes the retrieval path dynamically. This approach is called \textcolor{textgreen}{agentic \lr{RAG} (\lr{Agentic RAG})}, and emerging techniques such as \textbf{\lr{Self-RAG}} (in which the model itself learns when retrieval is needed and critiques the quality of retrieved documents) and \textbf{\lr{Corrective RAG}, or \lr{CRAG}} (in which a separate evaluator assesses retrieval quality and, if it is weak, resorts to a broader web search) fall into this same category.
\end{tcolorbox}

\needspace{9\baselineskip}
\section{The Concept of Chunking}

\begin{tcolorbox}[brutal={cyan!25}{cyan}{Why Do We Need to Chop Documents into Pieces at All?}{info-circle}]
Two separate, complementary reasons justify the necessity of chunking. \textcolor{textpink}{Reason one (technical):} embedding models, like any other \lr{Transformer} (the \lr{Transformer} architecture chapter), have a fixed \textcolor{textpink}{maximum input length}; a 50-page document cannot be given to the embedding model all at once. \textcolor{textpink}{Reason two (qualitative, and far more important):} even if there were no length limit, embedding a very long, multi-topic document into \textcolor{textpink}{a single vector} reproduces exactly the ``meaning conflation'' problem that we met in the prediction-heads chapter regarding static embeddings (\lr{Word2Vec}).
\end{tcolorbox}

\begin{tcolorbox}[brutal={red!20}{red}{Re-proving the Meaning Conflation Problem, This Time at the Document Level}{exclamation-circle}]
A reminder from the prediction-heads chapter: when a word has several meanings, its static embedding vector becomes a \textcolor{textred}{weighted average} of all the meanings, representing none of them correctly. Exactly the same happens for a long document: if a 50-page document is about both ``company leave policies'' and ``the expense reimbursement process,'' the embedding vector of the whole document (or of any chunk that is too large) will be an \textcolor{textred}{incomprehensible semantic average} between these two entirely different topics, and consequently will not be well retrieved for \textcolor{textred}{either} of the two queries (``What is the leave policy?'' or ``How do I get an expense reimbursed?'').
\end{tcolorbox}

\begin{tcolorbox}[brutal={orange!30}{orange}{But Chunks That Are Too Small Are Problematic Too}{exclamation-triangle}]
On the other side, if chunks are too small (say a single sentence), \textcolor{textorange}{sufficient context} for fully understanding that chunk may be lost; for example a sentence beginning with ``This matter also...'' has incomplete meaning without knowing its previous sentence. Chunking is always a \textcolor{textorange}{subtle trade-off} between semantic precision (smaller, more focused chunks) and completeness of context (larger, richer chunks).
\end{tcolorbox}

\subsection{Method One: Fixed Size with Overlap}

\begin{tcolorbox}[brutal={yellow!40}{yellow}{The Simplest and Most Common Starting Method}{lightbulb}]
The text is cut into pieces with a \textcolor{textblue}{fixed} number of tokens or characters (say 512 tokens), but instead of cutting strictly back to back, each new chunk \textcolor{textblue}{repeats} some (say 50 to 100 tokens) of the end of the previous chunk.
\end{tcolorbox}

\textbf{Formulation:} for a text of $N$ tokens, chunk size $S$, and overlap size $O$ (with $O<S$):

\[
\text{Chunk}_i = \text{Text}\big[(i-1)(S-O) : (i-1)(S-O)+S\big], \qquad i=1,2,\dots
\]

\[
\text{number of chunks} \approx \left\lceil\frac{N-O}{S-O}\right\rceil
\]

\begin{tcolorbox}[brutal={cyan!25}{cyan}{Why Overlap Is Necessary}{info-circle}]
Without overlap ($O=0$), an important sentence that falls exactly on the boundary of two chunks may be \textcolor{textpurple}{split in half} between the two, and neither chunk alone has the full meaning of that sentence, which can severely reduce retrieval quality for queries related to that particular sentence. Overlap reduces this risk by guaranteeing that every sentence is fully present in at least one of the two adjacent chunks.
\end{tcolorbox}

\subsection{Method Two: Semantic Chunking}

\begin{tcolorbox}[brutal={lime!30}{lime}{Direct Use of the Embeddings Chapter's Tool for Intelligent Decisions}{check}]
Instead of cutting at \textcolor{textgreen}{fixed, arbitrary} points (every 512 tokens regardless of content), semantic chunking uses \textcolor{textgreen}{cosine similarity} itself, exactly the tool we built fully in the embeddings chapter, to detect ``where the topic really changes.''
\end{tcolorbox}

\textbf{The step-by-step algorithm:}

\begin{plainbox}{pink!25}{pink}
\begin{enumerate}
\item Split the text into small units (for example sentences).
\item Convert each sentence to a vector with an embedding model (\lr{SBERT}, per the prediction-heads chapter).
\item For every pair of \textcolor{textpink}{consecutive} sentences $i$ and $i+1$, compute their cosine similarity:
\[
\text{sim}_i = \text{cosine\_sim}(\mathbf{v}_i, \mathbf{v}_{i+1})
\]
\item Wherever this similarity \textcolor{textpink}{drops} noticeably (below a specified threshold or statistical percentile, per this chapter's appendix), place a ``breakpoint'' (\lr{Breakpoint}); that is, the topic has really changed here.
\item Combine the sentences between two consecutive breakpoints into a single chunk.
\end{enumerate}
\end{plainbox}

\begin{tcolorbox}[brutal={yellow!40}{yellow}{Why This Method Is Conceptually Superior}{lightbulb}]
Instead of blindly saying ``a chunk every 512 tokens,'' we now say, \textcolor{textblue}{adaptively and with awareness of the content}, ``wherever the topic really changes, create a new chunk,'' exactly the adaptive philosophy we saw in the decoding chapter when comparing adaptive \lr{Top-p} with fixed \lr{Top-k}; here too, semantic chunking adapts the chunk size automatically to the real structure of the content (not an arbitrary number).
\end{tcolorbox}

\subsection{Method Three: Document-Structure-Aware Chunking}

\begin{tcolorbox}[brutal={cyan!25}{cyan}{Using Structural Markers Already Present in the Document Itself}{info-circle}]
Many documents (such as \lr{Markdown} files, \lr{HTML}, or \lr{Word} documents) already have an \textcolor{textblue}{explicit hierarchical structure} (headings, subheadings, paragraphs, tables). Instead of ignoring this structure, this method uses it directly to determine chunk boundaries; for example each section under a \lr{\#\#} heading (per the \lr{Markdown} format that we also used throughout the chapters of this series) is treated as an independent chunk.
\end{tcolorbox}

\subsection{Method Four: Parent-Child Chunking}

\begin{tcolorbox}[brutal={lime!30}{lime}{A Clever Resolution of the ``Precise versus Complete'' Trade-off}{check}]
A reminder from above: small chunks perform better for \textcolor{textgreen}{precise search} (more focused embeddings, without meaning conflation), but large chunks perform better for \textcolor{textgreen}{generating a complete answer} (sufficient context for the generator model). Parent-child chunking obtains both advantages simultaneously.
\end{tcolorbox}

\textbf{The main idea:} the document is divided into \textbf{large (parent)} chunks, and each parent chunk is in turn divided into several \textbf{smaller (child)} chunks. Only the \textcolor{textpurple}{child} chunks are embedded and indexed (for precise search), but when a child chunk is found as the best match, instead of sending that small chunk to the generator model, its \textcolor{textpurple}{full parent} chunk (which has far richer context) is retrieved and given to the model:

\[
\text{retrieval} \to \arg\max_{\text{child}} \text{cosine\_sim}(\mathbf{q}, \mathbf{v}_{\text{child}}) \quad\Rightarrow\quad \text{send to model} \to \text{Parent}(\text{child}^*)
\]

\subsection{Empirical Guidelines}

\begin{tcolorbox}[brutal={cyan!25}{cyan}{Common Rules of Thumb in Practice}{info-circle}]
\begin{plainbox}{blue!15}{blue}
\begin{itemize}
\item \textbf{Chunk size:} for most general question-answering applications, chunks of between 256 and 512 tokens are usually a good starting point: large enough to preserve context, small enough to avoid meaning conflation.
\item \textbf{Overlap percentage:} about 10\% to 20\% of the chunk size (for example 50 tokens of overlap for a 512-token chunk) usually provides a good balance between preventing awkward cuts and avoiding excessive redundancy.
\item \textbf{Adapting to document type:} for technical, highly structured documents (code documentation, legal contracts), structure-aware chunking usually performs better than fixed size. For narrative, continuous texts (articles, books), semantic chunking often gives better retrieval quality.
\item \textbf{There is no ``universal, optimal'' size:} the best chunk size depends strongly on the document type, the embedding model used, and the pattern of users' queries; empirical testing (measuring \lr{Recall@K} on a set of sample queries) is always preferable to raw rules of thumb.
\end{itemize}
\end{plainbox}
\end{tcolorbox}

\needspace{6\baselineskip}
\section{Chapter Summary}

{\small\setlength{\tabcolsep}{4pt}\arrayrulecolor{ink}\setlength{\arrayrulewidth}{1pt}\rowcolors{2}{cream}{white}
\begin{longtable}{|p{\dimexpr 0.3500\linewidth-2\tabcolsep-\arrayrulewidth\relax}|p{\dimexpr 0.5956\linewidth-2\tabcolsep-\arrayrulewidth\relax}|}
\hline
\rowcolor{ink}\textcolor{paper}{\textbf{Concept}} & \textcolor{paper}{\textbf{Role}} \\ \hline
\endfirsthead
\hline
\rowcolor{ink}\textcolor{paper}{\textbf{Concept}} & \textcolor{paper}{\textbf{Role}} \\ \hline
\endhead
Parametric / non-parametric knowledge & The distinction between knowledge frozen in weights and updatable external knowledge \\ \hline
\lr{RAG} versus fine-tuning / long context & Three complementary tools, not rivals, each for a different problem \\ \hline
The \lr{RAG} pipeline & Indexing (offline) $\to$ retrieval $\to$ generation (both online) \\ \hline
The probabilistic formula of \lr{RAG} & $P(y|x)=\sum_z P_\eta(z|x)P_\theta(y|x,z)$ \\ \hline
Types of \lr{RAG} & Naive $\to$ advanced (query rewriting, re-ranking) $\to$ agentic \\ \hline
Chunking & The precise-versus-complete trade-off; four main methods with different uses \\ \hline
\end{longtable}
}

\begin{tcolorbox}[brutal={lime!30}{lime}{A Final Look}{check}]
This chapter was the final connecting link among the four previous chapters of this series: embeddings (semantic space), the vector database (search infrastructure), prediction heads (conditional generation), and prompt engineering (the structure of interaction with the model), all joined in a single, practical architecture called \lr{RAG}. A deep understanding of this architecture is a direct prerequisite for building any real \lr{LLM}-based system that must work with an organization's specialized, up-to-date, or proprietary knowledge.
\end{tcolorbox}

\section*{Engineering Extension: Data Engineering for RAG}
\subsection*{Structure-Based Chunking}
Splitting text by a fixed number of tokens is simple, but it may separate a heading from its body, a table from its header, or a paragraph from its reference. Structure-aware chunking should preserve the document hierarchy, headings, paragraphs, tables, and the section ID. Overlap can improve continuity, but excessive duplication inflates the index and causes several copies of the same content to be retrieved.
\subsection*{Attribution and Evidence Tracing}
Every chunk should have a stable ID, document title, address or location, date, version, and access scope. The final answer should be able to link a claim to its source chunk. If several chunks conflict, the system should take into account the date, authority, and scope of each source and not hide the conflict.
\begin{examplebox} For every answer, keep the chain ``claim $\leftarrow$ retrieved chunk $\leftarrow$ original document $\leftarrow$ version and time.'' This chain is the basis of auditing and error correction. \end{examplebox}

\section{Knowledge Governance, Citation, and Multi-Tenancy in RAG}
\subsection{The Knowledge Life Cycle}
The knowledge pipeline should cover ingestion, extraction, normalization, chunking, indexing, publishing, retirement, and deletion. For every document, record the owner, source, confidentiality level, validity date, and version. An expired or revoked document should not be retrievable merely because it remains in the index.

\subsection{Auditable Citation}
Every retrieved chunk should preserve the source ID and, where possible, the page number, text span, and document version. The final answer should connect claims to the corresponding evidence. A superficial citation, without checking that the source actually supports the claim, does not guarantee quality.

\subsection{Declining to Answer in the Absence of Evidence}
A fixed similarity threshold alone is not enough. The decision to answer should consider retrieval quality, evidence coverage, source conflict, and the sensitivity of the domain. The system should be able to say ``sufficient evidence was not found in the authorized sources'' and refrain from filling the gap with linguistic guesswork.

\subsection{Multi-Tenancy and Access Control}
The tenant ID and access policy should be preserved at all stages, from document ingestion to retrieval and answer generation. The access filter should not be applied only in the user interface. Security tests should cover attempts to retrieve another tenant's document, even through indirect and rewritten queries.

\chapter{Advanced Retrieval Methods}

\begin{tcolorbox}[brutal={cyan!25}{cyan}{About This Chapter}{info-circle}]
In the \lr{RAG} foundations chapter, we described the ``retrieval'' stage as a relatively simple box: ``build the query vector and find the nearest vectors with \lr{ANN} (the vector databases chapter).'' But this description shows only \textcolor{textpurple}{one} kind of retrieval, dense retrieval (\lr{Dense Retrieval}). In reality there is a rich and varied family of retrieval methods, each with different strengths and weaknesses, and the best real systems often combine several. This chapter examines this complete family, from classical statistical algorithms of decades past to the newest deep learning techniques, with all the necessary mathematics.
\end{tcolorbox}

\section{Overview: The Spectrum of Retrieval Methods}

{\small\setlength{\tabcolsep}{4pt}\arrayrulecolor{ink}\setlength{\arrayrulewidth}{1pt}\rowcolors{2}{cream}{white}
\begin{longtable}{|p{\dimexpr 0.1864\linewidth-2\tabcolsep-\arrayrulewidth\relax}|p{\dimexpr 0.2294\linewidth-2\tabcolsep-\arrayrulewidth\relax}|p{\dimexpr 0.1481\linewidth-2\tabcolsep-\arrayrulewidth\relax}|p{\dimexpr 0.3719\linewidth-2\tabcolsep-\arrayrulewidth\relax}|}
\hline
\rowcolor{ink}\textcolor{paper}{\textbf{Family}} & \textcolor{paper}{\textbf{Basis of matching}} & \textcolor{paper}{\textbf{Example}} & \textcolor{paper}{\textbf{Main strength}} \\ \hline
\endfirsthead
\hline
\rowcolor{ink}\textcolor{paper}{\textbf{Family}} & \textcolor{paper}{\textbf{Basis of matching}} & \textcolor{paper}{\textbf{Example}} & \textcolor{paper}{\textbf{Main strength}} \\ \hline
\endhead
Sparse retrieval (\lr{Sparse}) & Exact lexical matching & \lr{BM25, TF-IDF} & Speed, interpretability, accuracy on proper names/codes \\ \hline
Dense retrieval (\lr{Dense}) & Semantic similarity in embedding space & \lr{DPR} & Understanding synonyms and conceptual similarity \\ \hline
Hybrid retrieval (\lr{Hybrid}) & Combining both & \lr{RRF} & Exploiting both strengths simultaneously \\ \hline
Learned sparse retrieval & Sparsity + deep learning & \lr{SPLADE} & Sparse interpretability + learned semantic power \\ \hline
Late interaction & Token-level matching & \lr{ColBERT} & Accuracy close to a \lr{Cross-Encoder} with speed close to \lr{Dense} \\ \hline
\end{longtable}
}

\needspace{9\baselineskip}
\section{Sparse Retrieval: \lr{BM25} and \lr{TF-IDF}}

\begin{tcolorbox}[brutal={cyan!25}{cyan}{A Recall from the Embeddings Chapter, This Time for Ranking}{info-circle}]
In the embeddings chapter, we built the full \lr{TF-IDF} formula: $\text{TF-IDF}(w,d,D)=\text{TF}(w,d)\times\text{IDF}(w,D)$. There, the goal was to build a weighted vector for each document. Now we want to use the same idea for \textcolor{textgreen}{ranking} documents with respect to a query: the score of a document $d$ for a query $q$ (itself a set of words) is the sum of the \lr{TF-IDF} scores of the shared words:
\[
\text{score}_{\text{TF-IDF}}(q,d) = \sum_{w\in q\cap d} \text{TF-IDF}(w,d,D)
\]
\end{tcolorbox}

\subsection{Problems of Raw \lr{TF-IDF} for Ranking, and the \lr{BM25} Solution}

\begin{tcolorbox}[brutal={orange!30}{orange}{Problem One: Unbounded Growth of Term Frequency}{exclamation-triangle}]
In the raw \lr{TF} formula, if a word is repeated 10 times in a document, its score is exactly 10 times that of a word that appears only once. But intuitively, the difference between ``1 time'' and ``2 times'' of repetition of a word should be far more meaningful than the difference between ``20 times'' and ``21 times''; beyond some point, more repetition adds little relevance information (diminishing returns).
\end{tcolorbox}

\begin{tcolorbox}[brutal={orange!30}{orange}{Problem Two: Ignoring Document Length}{exclamation-triangle}]
A very long document, naturally and merely because of its length, is more likely to contain a particular word many times, without necessarily being ``more relevant'' to that word topically.
\end{tcolorbox}

\textbf{The full \lr{BM25} formula (Robertson and Sparck Jones):}

\[
\boxed{\text{BM25}(q,d) = \sum_{w\in q} \text{IDF}(w)\cdot\frac{f(w,d)\cdot(k_1+1)}{f(w,d)+k_1\cdot\left(1-b+b\cdot\dfrac{|d|}{\text{avgdl}}\right)}}
\]

where $f(w,d)$ is the raw frequency of the word in the document, $|d|$ is the document length, $\text{avgdl}$ is the average document length across the collection, and $k_1$ and $b$ are two tunable hyperparameters (usually $k_1\approx1.2$--$2.0$ and $b\approx0.75$).

\begin{tcolorbox}[brutal={yellow!40}{yellow}{A Detailed Analysis of the Role of Each Component}{lightbulb}]
\textcolor{textblue}{The role of $k_1$, term-frequency saturation:} as $f(w,d)$ grows, the fraction $\frac{f\cdot(k_1+1)}{f+k_1}$ tends toward the ceiling value $k_1+1$ (not unbounded growth), exactly the ``diminishing returns'' behavior we wanted above. With $k_1=0$, the formula degenerates to a binary count (presence/absence of the word, regardless of frequency); with $k_1\to\infty$, it returns to raw frequency (without saturation).
\vspace{0.4em}

\textcolor{textblue}{The role of $b$, document length normalization:} when $|d|>\text{avgdl}$ (a document longer than average), the denominator of the fraction grows larger, which reduces the final score, exactly compensating for the fact that a longer document artificially has a higher frequency. With $b=0$, no length normalization is applied; with $b=1$, full normalization is applied.
\end{tcolorbox}

\subsection{Why \lr{BM25} Is Still, After Decades, a Competitive and Powerful Baseline}

\begin{tcolorbox}[brutal={lime!30}{lime}{The Unique Strengths of Sparse Retrieval}{check}]
\lr{BM25}, despite its relative simplicity, has a vital advantage over deep learning dense methods (which we see below): \textcolor{textgreen}{exact lexical matching}. For queries containing proper names, product codes, serial numbers, or rare technical terms (which may not have been seen enough in the pretraining data of any embedding model), \lr{BM25} often beats dense retrieval \textcolor{textgreen}{strikingly}, precisely because it needs no learned ``semantic understanding''; it only has to find the same exact string of characters in the document.
\end{tcolorbox}

\begin{tcolorbox}[brutal={red!20}{red}{But the Perennial Fundamental Weakness: Semantic Blindness}{exclamation-circle}]
Neither \lr{BM25} nor \lr{TF-IDF} knows that ``sofa'' and ``couch'' are synonyms, or that ``car'' and ``automobile'' denote the same concept, because these methods work purely on \textcolor{textred}{exact character-string matching}, not semantic understanding. If the user's query uses the word ``couch'' but the reference document uses only ``sofa,'' \lr{BM25} \textcolor{textred}{completely misses this match}, exactly the problem we solved in the embeddings chapter by introducing \lr{Word2Vec} and the dense semantic space.
\end{tcolorbox}

\needspace{9\baselineskip}
\section{Dense Retrieval: \lr{DPR}}

\begin{tcolorbox}[brutal={cyan!25}{cyan}{A Direct Recall from the Prediction-Heads Chapter}{info-circle}]
\lr{DPR} (Dense Passage Retrieval, \lr{Dense Passage Retrieval}, Karpukhin et al., 2020) is exactly the \textcolor{textorange}{twin-network (\lr{Bi-Encoder})} architecture we met with \lr{SBERT} in the prediction-heads chapter: two separate \lr{BERT} encoders (one for the query, one for the passage/document), each mapping its input to a single vector (usually from the \lr{[CLS]} vector).
\end{tcolorbox}

\[
\mathbf{q} = \text{Encoder}_Q(\text{query}), \qquad \mathbf{p} = \text{Encoder}_P(\text{passage})
\]

\[\adjustbox{max width=\linewidth}{$\displaystyle \text{score}(q,p) = \mathbf{q}\cdot\mathbf{p} \quad\text{(inner product, or equivalent to cosine similarity for normalized vectors)}$}\]

\subsection{The Training Loss Function: Contrastive with Negative Samples}

\begin{tcolorbox}[brutal={red!20}{red}{A Familiar Pattern from the Embeddings Chapter}{exclamation-circle}]
\lr{DPR} is trained with a \textcolor{textred}{contrastive (\lr{Contrastive})} loss function which, in mathematical structure, bears a notable similarity to \lr{Negative Sampling} in \lr{Word2Vec} (embeddings chapter):
\[
\mathcal{L} = -\log\frac{\exp(\mathbf{q}\cdot\mathbf{p}^+)}{\exp(\mathbf{q}\cdot\mathbf{p}^+) + \sum_{j=1}^{n}\exp(\mathbf{q}\cdot\mathbf{p}_j^-)}
\]
where $\mathbf{p}^+$ is the positive passage (really relevant to the query) and $\mathbf{p}_j^-$ are negative (irrelevant) passages. This formula is exactly a \textcolor{textred}{\lr{Softmax} over $n+1$ options}; instead of predicting one word from the whole vocabulary (as in \lr{Skip-gram}), this time we predict ``which passage is the correct passage'' from among several options.
\end{tcolorbox}

\begin{tcolorbox}[brutal={yellow!40}{yellow}{An Efficiency Trick: In-Batch Negatives (\lr{In-Batch Negatives})}{lightbulb}]
Instead of explicitly and separately sampling negative passages for each query (which is costly), \lr{DPR} uses an elegant trick: in each training batch (\lr{Batch}) of $B$ (query, positive passage) pairs, for each query, the positive passages of the \textcolor{textblue}{other} $B-1$ examples in the same batch are used as free negative samples, with no extra computation, because we would have had to compute these vectors for that batch anyway.
\end{tcolorbox}

\subsection{Complementarity with Sparse Retrieval}

\begin{tcolorbox}[brutal={cyan!25}{cyan}{Strengths and Weaknesses Exactly the Opposite of \lr{BM25}}{info-circle}]
\lr{DPR} has exactly what \lr{BM25} lacks, \textcolor{textpurple}{an understanding of semantic similarity} (a query with ``couch'' can find a document with ``sofa''), and lacks exactly what \lr{BM25} is strong at: exact matching on rare or out-of-training-distribution (\lr{Out-of-Distribution}) terms, which the embedding model may never have learned to represent well.
\end{tcolorbox}

\needspace{9\baselineskip}
\section{Hybrid Retrieval with Reciprocal Rank Fusion}

\begin{tcolorbox}[brutal={cyan!25}{cyan}{Why Not One, but Both?}{info-circle}]
Since \lr{BM25} and \lr{DPR} have exactly \textcolor{textpink}{complementary} strengths and weaknesses, the natural idea is: why not run both \textcolor{textpink}{simultaneously} and combine their results?
\end{tcolorbox}

\begin{tcolorbox}[brutal={red!20}{red}{The Main Challenge: The Scores Are Not Comparable}{exclamation-circle}]
The \lr{BM25} score is an unbounded, dataset-dependent number (it might be 2 or 50), whereas the cosine similarity of \lr{DPR} is always bounded between $-1$ and $1$. \textcolor{textred}{Directly adding these two scores is mathematically meaningless}, like adding temperature in Celsius to pressure in pascals; the units and scales are not comparable at all.
\end{tcolorbox}

\textbf{The solution: Reciprocal Rank Fusion (\lr{Reciprocal Rank Fusion}, or \lr{RRF}):} instead of working with \textcolor{textblue}{raw scores}, \lr{RRF} uses only the \textcolor{textblue}{rank (\lr{Rank})} of each document in each retrieval system, which is always an integer and independent of the score scale:

\[
\boxed{\text{RRF}(d) = \sum_{i} \frac{1}{k + \text{rank}_i(d)}}
\]

where $\text{rank}_i(d)$ is the rank of document $d$ in the results of the $i$-th system (say one \lr{BM25}, one \lr{DPR}), and $k$ is a smoothing constant (usually $k=60$, a value that has given stable results in practice).

\begin{tcolorbox}[brutal={lime!30}{lime}{Why This Simple Formula Is So Effective and Stable}{check}]
Because \lr{RRF} depends only on \textcolor{textgreen}{rank}, not on the raw score scale, it is completely \textcolor{textgreen}{scale-invariant (\lr{Scale-Invariant})}; there is no need for manual normalization or complicated weighting between two retrieval systems with completely different score units. A document that ranks high in \textcolor{textgreen}{both} systems (rank 1 in \lr{BM25} and rank 2 in \lr{DPR}) gets a very high \lr{RRF} score; a document seen in only one system but absent from the other will get a lower score, exactly the behavior we expect from a good hybrid system: \textcolor{textgreen}{agreement among several independent sources is a stronger signal than any one alone.}
\end{tcolorbox}

\needspace{9\baselineskip}
\section{Learned Sparse Retrieval: \lr{SPLADE} and \lr{SPLADEv2}}

\begin{tcolorbox}[brutal={cyan!25}{cyan}{Combining the Best of Both Worlds: The Sparsity of \lr{BM25} + the Deep Learning of \lr{DPR}}{info-circle}]
\lr{SPLADE} (Formal et al., 2021) asks a very clever question: why, instead of choosing between the \textcolor{textpurple}{sparsity and interpretability of \lr{BM25}} and the \textcolor{textpurple}{semantic power of \lr{DPR}}, not use the power of deep learning to build a representation that is \textcolor{textpurple}{both sparse and intelligently semantic}?
\end{tcolorbox}

\subsection{A Direct, Astonishing Link to the Language Modeling Head}

\begin{tcolorbox}[brutal={red!20}{red}{An Ingenious Use of a Head We Have Already Built Fully}{exclamation-circle}]
A reminder from the prediction-heads chapter: the language modeling head (\lr{LM Head}), for each position, produces a $|V|$-dimensional vector of logits over the \textcolor{textred}{entire vocabulary}; this is the same \lr{Masked Language Modeling} vector in \lr{BERT}. \lr{SPLADE}, instead of using the \lr{[CLS]} hidden vector (as \lr{DPR} does), uses directly these \textcolor{textred}{\lr{MLM} head logits} for each token of the document to build a sparse representation!
\end{tcolorbox}

\textbf{Precise formulation:} for a document with $n$ tokens, each token $i$ gets from the \lr{MLM} head a vector $\mathbf{w}_i\in\mathbb{R}^{|V|}$ (raw logits for every word of the vocabulary, per the prediction-heads chapter). Then, for each word $j$ in the vocabulary, with aggregation (\lr{Max-Pooling}) over all tokens of the document and the application of a logarithmic-saturating transformation:

\[
w_j^{\text{doc}} = \max_{i=1,\dots,n} \log\big(1+\text{ReLU}(w_{ij})\big)
\]

\begin{tcolorbox}[brutal={yellow!40}{yellow}{Intuition for This Formula}{lightbulb}]
With this operation, each document becomes a $|V|$-dimensional vector (as large as the vocabulary, exactly like \lr{TF-IDF}!), but this time the values of this vector are extracted from a \textcolor{textblue}{deep language model}, not from raw counting. Interestingly, this mechanism automatically also performs \textcolor{textblue}{term expansion (\lr{Term Expansion})}: even if the word ``couch'' does not literally appear in the document, if the language model concludes that, on seeing ``sofa'' in this context, there was a high probability that the word ``couch'' could also have appeared here (per the \lr{MLM} distribution), then $w_{\text{couch}}^{\text{doc}}$ takes a meaningful nonzero value; that is, the document, without having the word explicitly, becomes retrievable in the sparse index for that word as well!
\end{tcolorbox}

\subsection{Sparsity Regularization: The \lr{FLOPS} Objective}

\begin{tcolorbox}[brutal={orange!30}{orange}{Why This Representation Does Not Stay ``Sparse'' Without Control}{exclamation-triangle}]
If we train without any constraint, the model may learn to assign nonzero weight to \textcolor{textorange}{thousands} of words in the vocabulary, which destroys the main advantage of sparsity (an efficient inverted index, exactly like the \lr{BM25} infrastructure). For this reason, a regularization penalty is added that directly approximates the expected number of multiply-add operations (\lr{FLOPS}) at search time and minimizes it in the loss function, exactly the philosophy of \lr{L1 Regularization} that we saw in the first chapter of this series (encouraging sparsity), but this time directly targeting the real computational cost at search time.
\end{tcolorbox}

\begin{tcolorbox}[brutal={cyan!25}{cyan}{\lr{SPLADEv2}: Practical Improvements}{info-circle}]
The second version of \lr{SPLADE} (2021), using \textcolor{textpurple}{separate} encoders for the query and the document (similar to the twin architecture of \lr{DPR}, but each still with sparse output), and an improved aggregation method, noticeably increased accuracy over the first version and made it one of today's most competitive retrieval methods (often even better than pure \lr{DPR}).
\end{tcolorbox}

\needspace{9\baselineskip}
\section{\lr{ColBERT}: Late Interaction (\lr{Late Interaction})}

\begin{tcolorbox}[brutal={cyan!25}{cyan}{A Subtle but Important Problem in \lr{DPR} That We Have Ignored So Far}{info-circle}]
A reminder from \lr{DPR}: the whole query and the whole document are each compressed into \textcolor{textgreen}{a single vector} (\lr{[CLS]}) before any comparison. But this compression repeats the ``meaning conflation'' problem that we have seen repeatedly in the embeddings and \lr{RAG} chapters: a multi-part query (``What is the difference between Python and Java in memory management?'') is compressed into a single vector, and subtle details (``memory management'' specifically) may be lost in this averaging.
\end{tcolorbox}

\subsection{The Solution: Delaying Interaction Until the Last Moment}

\begin{tcolorbox}[brutal={yellow!40}{yellow}{The Spectrum Between Two Extremes}{lightbulb}]
On one side, the \textcolor{textblue}{\lr{Cross-Encoder}} (which we saw in the \lr{RAG} foundations chapter in the re-ranking discussion) feeds the query and document to the model \textcolor{textblue}{together} and lets full \lr{Self-Attention} take place between every token of both: the most accurate method possible, but so slow that it is completely impractical for searching among millions of documents (a separate full \lr{Transformer} pass must be run for each document). On the other side, the \textcolor{textblue}{\lr{Bi-Encoder}} (\lr{DPR}) processes the query and document completely \textcolor{textblue}{independently}; fast (document vectors are computed and indexed in advance, offline), but with a loss of token-level detail. \lr{ColBERT} (Khattab and Zaharia, 2020) stands exactly \textcolor{textblue}{in the middle of this spectrum}.
\end{tcolorbox}

\textbf{The \lr{MaxSim} formulation:} instead of compressing each document into a single vector, \lr{ColBERT} keeps the hidden vector of \textbf{each token} of the query and \textbf{each token} of the document separately (which in the \lr{Transformer} architecture chapter was exactly the raw output of each layer, before any \lr{Pooling}). The final score:

\[
\boxed{\text{score}(Q,D) = \sum_{i=1}^{|Q|} \max_{j=1,\dots,|D|} \big(\mathbf{q}_i\cdot\mathbf{d}_j\big)}
\]

\begin{tcolorbox}[brutal={lime!30}{lime}{Interpreting This Formula: The Best Match for Each Part of the Query}{check}]
For each query token $i$ (say the word ``memory''), instead of averaging with the other query tokens (which dilutes its information), the formula looks for the \textcolor{textgreen}{single best document token} that matches it ($\max_j$), and then sums this ``best match'' over \textcolor{textgreen}{all} query tokens. This means a multi-part query can independently match each of its parts with the most relevant part of the document, exactly the behavior of a \lr{Cross-Encoder}, but without its computational cost.
\end{tcolorbox}

\begin{tcolorbox}[brutal={cyan!25}{cyan}{Why This Method Is Still Computationally Scalable}{info-circle}]
The key point is this: the \textcolor{textpurple}{token-by-token} vectors of the document, exactly like \lr{DPR}, can be computed \textcolor{textpurple}{entirely offline, in advance} and indexed in a vector database (previous chapter); the only thing computed online at query time is the simple $\max$ operation between the query vectors (which are few) and the document's pre-retrieved vectors. This means \lr{ColBERT} keeps most of the heavy computational cost (encoding with the \lr{Transformer}) offline, and performs only the light $\max$ operation online, exactly the philosophy of separating computational cost that we saw in the vector databases chapter when discussing \lr{HNSW} indexing.
\end{tcolorbox}

\needspace{9\baselineskip}
\section{\lr{CAG}: Cache-Augmented Generation}

\begin{tcolorbox}[brutal={cyan!25}{cyan}{A Fundamental Question: Do We Always Need Retrieval at All?}{info-circle}]
All the methods we have seen so far (\lr{BM25}, \lr{DPR}, \lr{SPLADE}, \lr{ColBERT}) assume that for \textcolor{textorange}{every} query, a fresh search of the knowledge base must be performed. But if the knowledge base is relatively small and fixed (say the internal documentation of a specific product, or a specific user manual), must we really redo this search every time? \lr{CAG} proposes a different idea: \textcolor{textorange}{why, instead of dynamic retrieval, not ``cache'' (store precomputed) the computations for the entire knowledge base once and for all?}
\end{tcolorbox}

\subsection{A Technical Recall: The \lr{Key-Value} Cache in \lr{Self-Attention}}

\begin{tcolorbox}[brutal={red!20}{red}{A Precise Reminder from the \lr{Transformer} Architecture Chapter}{exclamation-circle}]
Recall the \lr{Self-Attention} formula: $\text{Attention}(\mathbf{Q},\mathbf{K},\mathbf{V})=\text{softmax}(\mathbf{Q}\mathbf{K}^T/\sqrt{d_k})\mathbf{V}$. In an autoregressive model (\lr{Decoder-Only}, \lr{Transformer} architecture chapter), when fixed text (such as a reference document at the start of the prompt) is processed, the matrices $\mathbf{K}$ and $\mathbf{V}$ corresponding to that part of the text \textcolor{textred}{never change}, because that part of the text is fixed. These precomputed matrices are called the \textcolor{textred}{\lr{KV} cache (\lr{KV Cache})}, and this is exactly the standard optimization used by every efficient \lr{LLM} inference implementation (including during text generation, to avoid recomputing \lr{K} and \lr{V} of earlier tokens at every new step).
\end{tcolorbox}

\begin{tcolorbox}[brutal={yellow!40}{yellow}{The Main Idea of \lr{CAG}}{lightbulb}]
If the whole knowledge base (or a relevant part small enough) fits in the model's context window, we can \textcolor{textblue}{once, before any user query arrives}, pass this reference text through the model and compute and store its corresponding \lr{KV} cache. Then, for \textcolor{textblue}{every} new user query, instead of reprocessing the whole reference document (which is costly), we use directly the same precomputed \lr{KV} cache and process only the \textcolor{textblue}{new} tokens of the query.
\end{tcolorbox}

\begin{tcolorbox}[brutal={orange!30}{orange}{The \lr{CAG} versus \lr{RAG} Trade-off}{exclamation-triangle}]
\lr{CAG} completely skips the \textcolor{textorange}{dynamic retrieval} stage (similarity search, with all the \lr{ANN} algorithms we saw in this chapter and the previous one); the whole knowledge base is always and fully available to the model, with no need to decide ``which chunk is relevant.'' This has both an advantage (no retrieval errors, no search latency) and a serious limitation: it is practical only for knowledge bases \textcolor{textorange}{small enough} to fit in the context window, exactly the context-length limit we examined fully in the \lr{LLM} challenges chapter and the \lr{RAG} foundations chapter (the ``when long context'' discussion). For very large knowledge bases (millions of documents), traditional \lr{RAG} remains the more practical option.
\end{tcolorbox}

\needspace{9\baselineskip}
\section{\lr{KAG}: Knowledge-Augmented Generation}

\begin{tcolorbox}[brutal={cyan!25}{cyan}{Going Beyond Unstructured Text}{info-circle}]
All the retrieval methods we have seen so far, sparse, dense, or hybrid, work on \textcolor{textpurple}{chunks of unstructured text} (per the \lr{RAG} foundations chapter, the \lr{Chunking} discussion). But much real-world knowledge is naturally \textcolor{textpurple}{structured}: ``Company \lr{A} is a subsidiary of company \lr{B},'' ``Drug \lr{X} interacts with drug \lr{Y}.'' This kind of knowledge is naturally represented in the form of a \textcolor{textpurple}{knowledge graph (\lr{Knowledge Graph})}, a set of (entity, relation, entity) triples, rather than a chunk of free text.
\end{tcolorbox}

\begin{tcolorbox}[brutal={red!20}{red}{Why Text-Based \lr{RAG} Performs Poorly on Multi-Hop (\lr{Multi-Hop}) Reasoning}{exclamation-circle}]
Suppose the query is: ``Which country was the CEO of the company that built the Eiffel Tower from?'' This query is exactly the chain pattern we saw with \lr{Self-Ask} in the prompt engineering chapter: it requires \textcolor{textred}{several successive inferential hops} (Eiffel Tower $\to$ builder company $\to$ CEO at the time $\to$ his nationality). Standard vector retrieval (whether \lr{BM25} or \lr{DPR}) retrieves each chunk \textcolor{textred}{independently}; there is no guarantee that a single chunk contains this whole chain, and ordinary retrieval is inherently not designed to follow a \textcolor{textred}{chain of explicit relations} among entities.
\end{tcolorbox}

\begin{tcolorbox}[brutal={lime!30}{lime}{The \lr{KAG} Solution: Combining Vector Retrieval with Graph Traversal}{check}]
\lr{KAG}, instead of relying solely on vector similarity, also exploits an \textcolor{textgreen}{explicit, structured} knowledge graph; the query can be answered both by ordinary vector search (to find a relevant starting point in the graph) and by \textcolor{textgreen}{explicit multi-hop traversal of graph relations} (to follow inferential chains like the example above). This approach has two key advantages over pure text-based \lr{RAG}: \textcolor{textgreen}{first}, a far better ability at multi-hop reasoning (because relations are explicitly encoded in the graph in advance, rather than having to be inferred from free text); \textcolor{textgreen}{second}, reduced hallucination (the \lr{LLM} challenges chapter), because the final answer is anchored to a precise, verified structure of relations, not merely to approximate textual similarity.
\end{tcolorbox}

\begin{tcolorbox}[brutal={cyan!25}{cyan}{An Honest Trade-off}{info-circle}]
Building and maintaining a high-quality knowledge graph (automatically extracting entities and relations from raw text, itself a complex, error-prone \lr{NLP} task) has a far greater engineering cost than merely chunking and embedding text. \lr{KAG} is usually most justified for specialized domains with \textcolor{textpurple}{complex, critical relations} (medicine, law, finance) where the cost of an incorrect answer is very high, not necessarily for every general question-answering system.
\end{tcolorbox}

\subsection{A Final Comparison Table of All the Methods in This Chapter}

{\small\setlength{\tabcolsep}{4pt}\arrayrulecolor{ink}\setlength{\arrayrulewidth}{1pt}\rowcolors{2}{cream}{white}
\begin{longtable}{|p{\dimexpr 0.1702\linewidth-2\tabcolsep-\arrayrulewidth\relax}|p{\dimexpr 0.2221\linewidth-2\tabcolsep-\arrayrulewidth\relax}|p{\dimexpr 0.2483\linewidth-2\tabcolsep-\arrayrulewidth\relax}|p{\dimexpr 0.2952\linewidth-2\tabcolsep-\arrayrulewidth\relax}|}
\hline
\rowcolor{ink}\textcolor{paper}{\textbf{Method}} & \textcolor{paper}{\textbf{Type of matching}} & \textcolor{paper}{\textbf{Online computational cost}} & \textcolor{paper}{\textbf{Main strength}} \\ \hline
\endfirsthead
\hline
\rowcolor{ink}\textcolor{paper}{\textbf{Method}} & \textcolor{paper}{\textbf{Type of matching}} & \textcolor{paper}{\textbf{Online computational cost}} & \textcolor{paper}{\textbf{Main strength}} \\ \hline
\endhead
\lr{BM25/TF-IDF} & Exact lexical & Very low & Rare terms, speed, interpretability \\ \hline
\lr{DPR} & Semantic (single vector) & Low (\lr{ANN}) & Understanding synonyms and conceptual similarity \\ \hline
\lr{Hybrid+RRF} & Combination of both above & Low to moderate & Exploiting both strengths simultaneously \\ \hline
\lr{SPLADE} & Sparse semantic & Low (inverted index) & Interpretability + intelligent term expansion \\ \hline
\lr{ColBERT} & Token-level semantic & Moderate & Accuracy close to a \lr{Cross-Encoder} at lower cost \\ \hline
\lr{CAG} & No retrieval, full cache & Very low (after the initial cache) & A small, fixed knowledge base \\ \hline
\lr{KAG} & Structured knowledge graph & Moderate to high & Multi-hop reasoning, reduced hallucination \\ \hline
\end{longtable}
}

\needspace{6\baselineskip}
\section{Chapter Summary}

\begin{tcolorbox}[brutal={lime!30}{lime}{A Final Look}{check}]
This chapter showed that ``retrieval'' in \lr{RAG} is by no means a simple black box but a rich field in its own right, with a spectrum of precise mathematical trade-offs: \lr{BM25} for fast lexical precision, \lr{DPR} for semantic understanding, \lr{RRF} for painlessly combining these two, \lr{SPLADE} for the best of both worlds in one sparse representation, \lr{ColBERT} for token-level accuracy at controlled cost, and \lr{CAG}/\lr{KAG} for two completely different ways of going beyond ordinary vector retrieval, one by eliminating dynamic retrieval entirely (for small knowledge bases), the other by enriching retrieval with the explicit structure of a knowledge graph (for multi-hop reasoning). Choosing correctly among this spectrum is exactly the engineering decision that determines the final quality of any real \lr{RAG}-based system.
\end{tcolorbox}

\section*{Engineering Extension: Hybrid Retrieval and Re-ranking}
\subsection*{Why Hybrid Retrieval?}
Lexical retrieval is strong for identifiers, proper names, error codes, and exact phrases; vector retrieval is useful for paraphrase and synonymy. Merging results can be done through rank normalization or methods such as reciprocal rank fusion. Weights should be tuned with domain evaluation data, not by guesswork.
\subsection*{Re-ranking and Cost}
A re-ranking model usually evaluates the query together with each document and improves ranking quality, but it increases latency and cost. A common architecture is a relatively cheap initial retrieval followed by reranking a limited number of candidates. The size of the candidate set should be determined by the quality-cost curve.
\begin{keybox} The success criterion is not only a better rank; check whether the evidence needed for the answer is present in the top-k and whether the added cost is justified in the product. \end{keybox}

\section{Empirical Comparison of Sparse, Dense, and Hybrid Retrieval}
For a fair comparison, build a set containing queries, the ID of the relevant document, and, if needed, the relevance grade. All methods should be evaluated on the same document collection and the same query set. Recall@K measures the share of queries that have at least one relevant document in the first K results; MRR weights the rank of the first relevant result, and nDCG accounts for order and relevance grade.

\[
\mathrm{Recall@K}=\frac{1}{|Q|}\sum_{q\in Q}
\mathbb{1}\left[\mathrm{Rel}(q)\cap \mathrm{TopK}(q)\ne\varnothing\right].
\]
In Hybrid Retrieval, do not blindly add BM25 and Dense scores without normalization; their numeric ranges may differ. Methods such as Reciprocal Rank Fusion use ranks and reduce the need for rescaling raw scores.

\subsection{Retrieval Error Analysis}
Divide errors into at least four categories: the relevant document is not in the collection; the document exists but was not retrieved; the document was retrieved but chunking is incomplete; and the correct result is ranked low. Each category has a different remedy, and increasing K is not an appropriate answer for all of them.

\chapter{Retrieval Optimization}

\begin{tcolorbox}[brutal={cyan!25}{cyan}{About This Chapter}{info-circle}]
In the \lr{RAG} foundations chapter, we built the basic pipeline; in the advanced retrieval methods chapter, we completed the core retrieval algorithms (\lr{BM25}, \lr{DPR}, \lr{ColBERT}, and so on). But a real, production-level (\lr{Production}) \lr{RAG} system is never merely ``embed the query, search, give it to the model''; rather, it is a whole chain of optimizations \textcolor{textpurple}{before retrieval}, \textcolor{textpurple}{after retrieval}, and even architectures that enable the system to \textcolor{textpurple}{decide for itself and correct itself}. This chapter builds exactly this optimization layer, with all the necessary depth.
\end{tcolorbox}

\section{Query Transformation}

\begin{tcolorbox}[brutal={cyan!25}{cyan}{Why the User's Raw Query Is Not Always the Best Input for Retrieval}{info-circle}]
A reminder from the advanced retrieval methods chapter: both sparse retrieval (\lr{BM25}) and dense retrieval (\lr{DPR}) suffer from a \textcolor{textblue}{lexical/semantic gap}; if the user's query is ambiguous, too short, or phrased with different vocabulary from the reference document, even the best retrieval algorithm cannot find something that was never ``searched for'' in the first place. \textcolor{textblue}{Query transformation} solves this problem by modifying or expanding the query itself, \textcolor{textblue}{before} it reaches the retrieval engine.
\end{tcolorbox}

\subsection{Query Rewriting (\lr{Query Rewriting})}

\begin{tcolorbox}[brutal={yellow!40}{yellow}{Using the \lr{LLM} Itself as a Preprocessing Layer}{lightbulb}]
The simplest and most effective method: we ask an \lr{LLM} (the same model we worked with in the prompt engineering chapter with \lr{Zero-shot/Few-shot} techniques) to rewrite the user's query, before retrieval, into a \textcolor{textblue}{clearer, conversation-context-independent (\lr{Context-Independent})} version.
\end{tcolorbox}

\begin{plainbox}{blue!15}{blue}
\noindent\hyperref[code:example-13]{Code appendix, listing 13}\par
\end{plainbox}

\begin{tcolorbox}[brutal={cyan!25}{cyan}{Why This Step Is Vital}{info-circle}]
The raw query ``And how much does it cost?'' carries almost no meaningful signal for vector or lexical retrieval; the word ``it'' alone does not make clear what it refers to. Without this step, even the best retrieval engine returns completely irrelevant documents.
\end{tcolorbox}

\subsection{Query Expansion}

\begin{tcolorbox}[brutal={cyan!25}{cyan}{A Classic Technique from Decades Ago of Information Retrieval, in New Clothes}{info-circle}]
Query expansion is an idea much older than \lr{LLM}s; the \textcolor{textblue}{Rocchio (\lr{Rocchio}, 1971)} algorithm in classical information retrieval proposed adjusting the query vector based on feedback on relevant/irrelevant documents (\lr{Relevance Feedback}):
\[
\mathbf{q}_{\text{new}} = \alpha\mathbf{q}_{\text{original}} + \beta\cdot\frac1{|D_r|}\sum_{d\in D_r}\mathbf{d} - \gamma\cdot\frac1{|D_{nr}|}\sum_{d\in D_{nr}}\mathbf{d}
\]
where $D_r$ are the relevant documents and $D_{nr}$ the irrelevant documents (according to initial feedback). Today, instead of explicit user feedback, the \lr{LLM} itself is used to \textcolor{textblue}{generate words or phrases related} to the query (for example ``portable computer'' $\to$ adding ``laptop'' and ``notebook'' to the search query) to increase the chance of lexical matching (especially for \lr{BM25}).
\end{tcolorbox}

\subsection{Multi-Query Retrieval}

\begin{tcolorbox}[brutal={lime!30}{lime}{Instead of One Query, Several Different Viewpoints}{check}]
Instead of refining a single query, we ask the \lr{LLM} to generate \textcolor{textgreen}{$n$ different versions} of the same query, each with a different angle or phrasing; then retrieval is performed \textcolor{textgreen}{separately for each}, and the results are merged:
\[
x \xrightarrow{\text{\lr{LLM}}} \{x_1, x_2, \dots, x_n\} \quad\Rightarrow\quad \mathcal{R}(x) = \bigcup_{i=1}^{n} \text{TopK}(\mathcal{R}(x_i))
\]
\end{tcolorbox}

\begin{plainbox}{blue!15}{blue}
\noindent\hyperref[code:example-14]{Code appendix, listing 14}\par
\end{plainbox}

\begin{tcolorbox}[brutal={yellow!40}{yellow}{Why This Method Increases \lr{Recall}}{lightbulb}]
Each of these versions is closer to a relatively \textcolor{textblue}{different} part of the semantic space and may retrieve different documents that the original query alone would have missed, exactly the philosophy of \textcolor{textblue}{\lr{Self-Consistency}} that we saw in the prompt engineering chapter (several independent samples, each with a slightly different viewpoint, are finally combined to give a stronger result), but this time, instead of voting on the final answer, applied to the \textcolor{textblue}{set of retrieved documents}.
\end{tcolorbox}

\needspace{9\baselineskip}
\section{Re-Ranking with a \lr{Cross-Encoder}}

\begin{tcolorbox}[brutal={cyan!25}{cyan}{A Recall and Deepening from the Advanced Retrieval Methods Chapter}{info-circle}]
In the previous chapter, when introducing \lr{ColBERT}, we briefly compared the \lr{Cross-Encoder} with the \lr{Bi-Encoder}. Now it is time to open up this concept fully, as an independent and very widely used component in the \lr{RAG} pipeline.
\end{tcolorbox}

\subsection{Why a Two-Stage Architecture Is the Best Practical Solution}

\begin{tcolorbox}[brutal={red!20}{red}{An Apparent Paradox: Accuracy versus Speed}{exclamation-circle}]
A \lr{Cross-Encoder} (which feeds the query and document \textcolor{textred}{together} into a single \lr{BERT}, $\text{Encoder}([q\,;\,d])\to\text{score}$, with full \lr{Self-Attention} between every token of both) empirically performs far \textcolor{textred}{more accurately} than a \lr{Bi-Encoder} (\lr{DPR}), because it can fully see the subtle interactions between query and document words before making any decision. But this accuracy has a heavy price: a complete, separate \lr{Transformer} pass must be run for \textcolor{textred}{each} (query, document) pair, which is completely impractical for ranking millions of documents (exactly the $O(N\cdot(L_q+L_d)^2)$ complexity analysis that we computed in the previous chapter's appendix for the full \lr{Cross-Encoder}).
\end{tcolorbox}

\textbf{The solution: a two-stage architecture (\lr{Two-Stage Retrieval}):}

\begin{plainbox}{lime!20}{lime}
\textbf{Stage one, fast retrieval (\lr{Retrieval}):} using a cheap, scalable method (\lr{BM25}, \lr{DPR}, or a combination with \lr{RRF}, per the previous chapter), only the top $K$ candidates (say $K=100$) are quickly selected from among millions of documents.
\vspace{0.4em}

\textbf{Stage two, accurate re-ranking (\lr{Re-Ranking}):} now that only $K$ candidates remain (not millions), an accurate but slow \lr{Cross-Encoder} evaluates and re-sorts just these $K$ pairs, and finally only a few final top documents (say 5) are sent to the generator model.
\end{plainbox}

\begin{tcolorbox}[brutal={lime!30}{lime}{A Mathematical Analysis of This Trade-off}{check}]
The total cost of this architecture is $O(N\cdot d)$ (for the fast initial retrieval, with \lr{ANN} per the vector databases chapter) plus $O(K\cdot(L_q+L_d)^2)$ (for re-ranking, only over $K\ll N$ candidates), instead of $O(N\cdot(L_q+L_d)^2)$ for running the \lr{Cross-Encoder} on \textcolor{textgreen}{all} documents. This is exactly the principle of the ``funnel'' (\lr{Funnel}): the closer we get to later layers, the fewer the candidates but the higher the accuracy of evaluation.
\end{tcolorbox}

\textbf{The training loss function of a ranking \lr{Cross-Encoder}:} it is usually trained with a \textcolor{textpurple}{pairwise ranking loss (\lr{Pairwise Ranking Loss})}, for a pair of documents $(d^+,d^-)$ where $d^+$ is more relevant than $d^-$:

\[
\mathcal{L}_{\text{rank}} = -\log\sigma\big(\text{score}(q,d^+)-\text{score}(q,d^-)\big)
\]

where $\sigma$ is the familiar \lr{Sigmoid} of the first chapter; this formula encourages the model to place the score of the more relevant document, not necessarily at some particular absolute value, but \textcolor{textpurple}{higher} than the score of the less relevant document.

\needspace{9\baselineskip}
\section{Contextual Compression}

\begin{tcolorbox}[brutal={cyan!25}{cyan}{A Remaining Problem, Even After Retrieval and Accurate Ranking}{info-circle}]
Suppose we have found the best chunk of a document (by combining retrieval + re-ranking). But this chunk (per the \lr{RAG} foundations chapter, usually 256 to 512 tokens) often still contains sentences that have \textcolor{textorange}{no relevance at all} to the user's specific query, merely because they sit in the same paragraph.
\end{tcolorbox}

\begin{tcolorbox}[brutal={red!20}{red}{A Direct Link to \lr{Attention Dilution} from the \lr{Transformer} Architecture Chapter}{exclamation-circle}]
A reminder from the \lr{Transformer} architecture chapter: the longer the input to the generator model, the more tokens the \lr{Softmax} attention must be divided among, \textcolor{textred}{attention dilution}. Irrelevant sentences inside a retrieved chunk reproduce exactly this problem at the level of the final prompt: they occupy context space and divert the generator model's attention from the \textcolor{textred}{truly} relevant sentences, without adding any value.
\end{tcolorbox}

\textbf{Two main approaches to compression:}

\begin{plainbox}{orange!15}{orange}
\textbf{Extractive compression (\lr{Extractive}):} instead of sending the whole chunk, a small model (or even the \lr{LLM} itself with a separate prompt) selects only the sentences of the chunk directly relevant to the query, exactly like underlining the most important sentences of a text with a highlighter.
\vspace{0.4em}

\textbf{Abstractive compression (\lr{Abstractive}):} instead of selecting existing sentences, a model rewrites the retrieved chunk, taking the query into account, into a \textcolor{textorange}{shorter, more focused summary}, using the same conditional generation head that we built fully in the prediction-heads chapter.
\end{plainbox}

\begin{tcolorbox}[brutal={cyan!25}{cyan}{Embedding-Based Filtering, a Cheaper Method}{info-circle}]
A lighter-weight version: we embed each sentence of the retrieved chunk separately (per the embeddings chapter), measure its cosine similarity with the query vector, and keep only sentences above a specified threshold, with no need to call an additional \lr{LLM} for each chunk, using only the lightweight tool available to us from the embeddings chapter.
\end{tcolorbox}

\needspace{9\baselineskip}
\section{\lr{Self-RAG}: Reflection and Self-Correction}

\begin{tcolorbox}[brutal={cyan!25}{cyan}{A Qualitative Leap: From Prompt-Writing to Genuinely Learning Retrieval Behavior}{info-circle}]
In the \lr{RAG} foundations chapter, we introduced \lr{Self-RAG} only with a passing mention. The fundamental difference of \lr{Self-RAG} (Asai et al., 2023) from all the methods we have seen so far is this: instead of asking the model, through a \textcolor{textpink}{separate prompt}, the decisions ``when should we retrieve'' or ``is the retrieved document useful,'' the language model itself, through \textcolor{textpink}{fine-tuning (\lr{SFT}, the \lr{LLM} challenges chapter)}, learns to announce these decisions explicitly in the text generation stream by generating special \textcolor{textpink}{reflection tokens (\lr{Reflection Tokens})}.
\end{tcolorbox}

\subsection{The Four Types of Reflection Tokens}

\begin{plainbox}{pink!25}{pink}
\begin{itemize}
\item \textbf{\lr{Retrieve}} (yes/no/continue): at this point in generation, is there a need to retrieve new information?
\item \textbf{\lr{IsREL}} (relevant/irrelevant): is the retrieved document really relevant to the query?
\item \textbf{\lr{IsSUP}} (supported/partial/unsupported): is the generated sentence really confirmed by the retrieved document, or is the model hallucinating (the \lr{LLM} challenges chapter)?
\item \textbf{\lr{IsUSE}} (usefulness score, 1 to 5): regardless of correctness, is this answer really useful to the user?
\end{itemize}
\end{plainbox}

\begin{tcolorbox}[brutal={yellow!40}{yellow}{Where Have We Seen These Tokens Before?}{lightbulb}]
Mathematically, these reflection tokens are nothing but a few \textcolor{textblue}{additional token classification heads} (exactly the \lr{Token Classification Head} we built in the prediction-heads chapter) that are trained simultaneously with the ordinary language modeling head; alongside ordinary text generation, the model learns to also generate these special metadata tokens in the right places.
\end{tcolorbox}

\subsection{The Complete Generation Process with \lr{Self-RAG}}

\begin{tcolorbox}[brutal={lime!30}{lime}{The Step-by-Step Algorithm}{check}]
\begin{plainbox}{pink!25}{pink}
\begin{enumerate}
\item The model first decides whether continuing the answer requires retrieval (the \lr{Retrieve} token).
\item If yes, retrieval is carried out (with any of the methods in the previous chapter) and several candidate documents are obtained.
\item For \textbf{each} of these candidate documents, the model generates in parallel a proposed continuation of the text, and at the same time evaluates the \lr{IsREL} and \lr{IsSUP} tokens for it.
\item Among these parallel continuations, the one with the highest combined score (relevance + supportedness + usefulness) is chosen and appended to the final text.
\item This cycle is repeated until the answer is completed.
\end{enumerate}
\end{plainbox}
\end{tcolorbox}

\begin{tcolorbox}[brutal={cyan!25}{cyan}{Why This Approach Is More Powerful Than Standard \lr{RAG}}{info-circle}]
In standard \lr{RAG} (the \lr{RAG} foundations chapter), retrieval is \textcolor{textpurple}{always} done once at the start, with no quality evaluation; if the retrieved document is irrelevant, the generator model has no way of detecting it (and often still tries to build an answer from that irrelevant document, which leads directly to hallucination). \lr{Self-RAG}, by training the model to \textcolor{textpurple}{explicitly critique} the quality and relevance of retrieved documents, embeds this self-evaluation loop directly inside the generation process.
\end{tcolorbox}

\needspace{9\baselineskip}
\section{\lr{CRAG}: Corrective \lr{RAG}}

\begin{tcolorbox}[brutal={cyan!25}{cyan}{A Lighter-Weight Approach to the Same Problem}{info-circle}]
\lr{CRAG} (Yan et al., 2024) addresses the same problem as \lr{Self-RAG}, the uncertain quality of retrieved documents, but with a \textcolor{textpurple}{simpler architecture that needs no full fine-tuning of the main model}: a separate, small \textcolor{textpurple}{lightweight retrieval evaluator (\lr{Lightweight Retrieval Evaluator})} judges the quality of each retrieved document.
\end{tcolorbox}

\textbf{Three decision paths based on the evaluator's score:}

\begin{plainbox}{lavender!30}{purple}
\begin{itemize}
\item \textbf{Correct (\lr{Correct}):} if the evaluator determines with high confidence that the document is relevant, that document (after an internal refinement step, similar to the contextual compression we saw above) is used directly.
\item \textbf{Incorrect (\lr{Incorrect}):} if the evaluator is sure that the document is irrelevant, it is \textcolor{textpurple}{discarded} entirely, and the system resorts to an alternative source, usually a \textcolor{textpurple}{live web search}, to find more up-to-date and relevant information.
\item \textbf{Ambiguous (\lr{Ambiguous}):} if the evaluator is unsure, both sources (the original retrieved document and the web search results) are combined.
\end{itemize}
\end{plainbox}

\begin{tcolorbox}[brutal={orange!30}{orange}{The Key Difference from \lr{Self-RAG}}{exclamation-triangle}]
Because \lr{CRAG} uses a \textcolor{textorange}{separate, small} evaluator (not full fine-tuning of the main model, as in \lr{Self-RAG}), its implementation and deployment are far simpler and cheaper; but in exchange for this simplicity, it forgoes the deep, integrated flexibility of \lr{Self-RAG} (in which evaluation happens token by token inside the generation process itself). This is exactly the kind of ``engineering simplicity versus deep integration'' trade-off that we have seen repeatedly throughout this series.
\end{tcolorbox}

\needspace{9\baselineskip}
\section{Adaptive \lr{RAG}}

\begin{tcolorbox}[brutal={cyan!25}{cyan}{A Simple Insight: Not All Queries Are Equally Hard}{info-circle}]
A reminder from the \lr{RAG} foundations chapter (the ``when \lr{RAG}'' discussion): for very simple queries (``Hello, how are you?'' or ``What is 2+2?''), there is no need for retrieval at all; the model's parametric knowledge is entirely sufficient. For moderate queries (one specific fact from one document), a simple single-stage retrieval is enough. But for \textcolor{textblue}{multi-hop, complex} queries (per the advanced retrieval methods chapter, the \lr{KAG} discussion), several \textcolor{textblue}{successive} rounds of retrieval may be needed. Adaptive \lr{RAG}, instead of applying a fixed strategy to all queries, first \textcolor{textblue}{classifies the complexity of the query} and chooses the processing path accordingly.
\end{tcolorbox}

\textbf{Three main paths:}

\begin{plainbox}{blue!15}{blue}
\begin{itemize}
\item \textbf{No retrieval:} the query is given directly to the language model (full reliance on parametric knowledge).
\item \textbf{Single-stage retrieval:} the standard \lr{RAG} pipeline that we built in the \lr{RAG} foundations chapter.
\item \textbf{Multi-stage/iterative retrieval:} the \lr{Self-Ask} pattern we saw in the prompt engineering chapter, decomposition into sub-questions, each with separate retrieval, and a final combination of answers.
\end{itemize}
\end{plainbox}

\begin{tcolorbox}[brutal={lime!30}{lime}{The Economic Advantage of This Approach}{check}]
In addition to improving quality (by allowing more complex paths for truly complex queries), adaptive \lr{RAG} has an important economic advantage too: \textcolor{textgreen}{significant computational savings}; why pay the cost of several rounds of retrieval and re-ranking for a simple greeting? A quick classification of query complexity (which can itself be a very small, cheap model) noticeably reduces the average cost per query across a real system.
\end{tcolorbox}

\needspace{9\baselineskip}
\section{\lr{Graph RAG}: Knowledge-Graph-Based Retrieval}

\begin{tcolorbox}[brutal={cyan!25}{cyan}{A Recall and Deepening of the \lr{KAG} Discussion in the Previous Chapter}{info-circle}]
In the advanced retrieval methods chapter, we met \lr{KAG}, the general idea of using a knowledge graph instead of free text. \lr{Graph RAG} (specifically, Microsoft's approach, 2024) implements this idea with a precise, dual-purpose architecture that answers two completely different kinds of query.
\end{tcolorbox}

\subsection{Building the Graph: From Raw Text to Knowledge Structure}

\begin{plainbox}{lime!20}{lime}
\begin{enumerate}
\item From the document chunks (per the \lr{RAG} foundations chapter), an \lr{LLM} extracts entities (names, places, concepts) and the relations among them; exactly a structured extraction task that the \lr{LLM} itself performs (with the structured output techniques of the prompt engineering chapter).
\item These entities and relations build a knowledge graph: nodes = entities, edges = relations.
\item With community detection algorithms (\lr{Community Detection}, such as the Leiden algorithm), the graph is divided into related topical clusters; for example, all entities related to ``a company's finances'' fall in one cluster.
\item For each cluster, a \textcolor{textgreen}{high-level summary} is generated in advance (with the conditional generation head, the prediction-heads chapter).
\end{enumerate}
\end{plainbox}

\subsection{Two Search Modes: Local versus Global}

\begin{tcolorbox}[brutal={red!20}{red}{A Fundamental Limitation of Traditional \lr{RAG} That \lr{Graph RAG} Solves}{exclamation-circle}]
Traditional \lr{RAG} (sparse or dense) performs well for \textcolor{textred}{``what specific thing?''} queries (\lr{Local}, such as ``Who is the CEO of company \lr{X}?''), but for \textcolor{textred}{``what are the overall/global themes?''} queries (\lr{Global}, such as ``What are the main themes of this dataset?'') it almost \textcolor{textred}{completely fails}, because no single chunk of text can be a summary of an entire huge dataset, and ordinary \lr{Top-K} retrieval returns only a few scattered, incomplete chunks.
\end{tcolorbox}

\begin{tcolorbox}[brutal={lime!30}{lime}{The Solution: Answering from Hierarchical Summaries}{check}]
For global queries, \lr{Graph RAG} uses the same \textcolor{textgreen}{cluster summaries} it pre-generated at the graph-building stage, with a \textcolor{textgreen}{\lr{Map-Reduce}}-like pattern: first a partial answer is generated from the summary of each relevant cluster (``\lr{Map}''), then these partial answers, with one final \lr{LLM} call, are combined into a unified, comprehensive answer (``\lr{Reduce}''). This idea is exactly a generalization of the concept of \textcolor{textgreen}{aggregation (\lr{Aggregation})} that we saw in \lr{Graph of Thoughts} (the prompt engineering chapter), but this time over document summaries rather than reasoning steps.
\end{tcolorbox}

\needspace{9\baselineskip}
\section{\lr{RAG-Fusion}}

\begin{tcolorbox}[brutal={cyan!25}{cyan}{A Direct Combination of Two Tools Built in This Chapter and the Previous One}{info-circle}]
\lr{RAG-Fusion} is not really a new, independent architecture but a beautiful, direct combination of two techniques, one built fully in this chapter (multi-query retrieval) and the other in the previous chapter (\lr{RRF}); sometimes the best innovations are merely a clever combination of existing tools.
\end{tcolorbox}

\textbf{The complete \lr{RAG-Fusion} pipeline:}

\begin{plainbox}{orange!15}{orange}
\begin{enumerate}
\item From the original query, with an \lr{LLM}, generate several different versions (the same multi-query retrieval, at the start of this chapter).
\item For \textbf{each} of these versions, retrieve an independent ranked list of documents.
\item Merge all these independent ranked lists with the \textcolor{textorange}{\lr{RRF}} formula (advanced retrieval methods chapter: $\text{RRF}(d)=\sum_i 1/(k+\text{rank}_i(d))$).
\item The final result: a single list of documents that consistently ranked high across \textcolor{textorange}{several} independent rewrites of the query, a far stronger signal than relying on a single-query retrieval.
\end{enumerate}
\end{plainbox}

\begin{tcolorbox}[brutal={cyan!25}{cyan}{Why This Combination Is Better Than Either Technique Alone}{info-circle}]
Multi-query retrieval alone increases \lr{Recall} but does not solve the problem of merging heterogeneous scores from different sources (which we saw with a numerical example in the previous chapter). \lr{RRF} alone is only a merging method, not a method for generating query diversity. \lr{RAG-Fusion}, by combining the two, both \textcolor{textpurple}{increases \lr{Recall} through query diversity} and \textcolor{textpurple}{merges the results correctly, independent of score scale}; exactly the meeting point of two tools that this series has built fully.
\end{tcolorbox}

\subsection{A Final Comparison Table of All Techniques in This Chapter}

{\small\setlength{\tabcolsep}{4pt}\arrayrulecolor{ink}\setlength{\arrayrulewidth}{1pt}\rowcolors{2}{cream}{white}
\begin{longtable}{|p{\dimexpr 0.2135\linewidth-2\tabcolsep-\arrayrulewidth\relax}|p{\dimexpr 0.1864\linewidth-2\tabcolsep-\arrayrulewidth\relax}|p{\dimexpr 0.2789\linewidth-2\tabcolsep-\arrayrulewidth\relax}|p{\dimexpr 0.2530\linewidth-2\tabcolsep-\arrayrulewidth\relax}|}
\hline
\rowcolor{ink}\textcolor{paper}{\textbf{Technique}} & \textcolor{paper}{\textbf{Stage applied}} & \textcolor{paper}{\textbf{Problem solved}} & \textcolor{paper}{\textbf{Added cost}} \\ \hline
\endfirsthead
\hline
\rowcolor{ink}\textcolor{paper}{\textbf{Technique}} & \textcolor{paper}{\textbf{Stage applied}} & \textcolor{paper}{\textbf{Problem solved}} & \textcolor{paper}{\textbf{Added cost}} \\ \hline
\endhead
\shortstack{Rewriting,\\expansion,\\multi-query} & Before retrieval & Query ambiguity and lexical gap & 1 to several extra \lr{LLM} calls \\ \hline
\lr{Re-Ranking} with \lr{Cross-Encoder} & After initial retrieval & Final ranking accuracy & One \lr{Cross-Encoder} pass over $K$ candidates \\ \hline
Contextual compression & After ranking, before generation & Attention dilution in long context & One compression call per chunk \\ \hline
\lr{Self-RAG} & Integrated with generation & Hallucination and relevance evaluation, token by token & Full fine-tuning of the model \\ \hline
\lr{CRAG} & After retrieval, before generation & Detecting and correcting weak retrieval & One separate lightweight evaluator \\ \hline
\lr{Adaptive RAG} & Before everything, routing & Computational savings + adapting to complexity & A query-complexity classifier \\ \hline
\lr{Graph RAG} & Index building (offline) + retrieval & Global/thematic queries & Building and maintaining a knowledge graph \\ \hline
\lr{RAG-Fusion} & Before and during retrieval & Combining multi-query \lr{Recall} with scale-independent merging & Several parallel retrievals + \lr{RRF} \\ \hline
\end{longtable}
}

\needspace{6\baselineskip}
\section{Chapter Summary}

\begin{tcolorbox}[brutal={lime!30}{lime}{A Final Look}{check}]
If the \lr{RAG} foundations chapter built the main skeleton of the architecture, and the advanced retrieval methods chapter built the core engine of this skeleton, this chapter added a \textcolor{textpurple}{layer of intelligence} on top of both: decision-making before retrieval (query transformation), refinement after retrieval (re-ranking and compression), and complete self-correcting architectures that, beyond a fixed pipeline, move toward systems that \textcolor{textpurple}{decide for themselves how to build the best possible answer}. This is exactly the direction in which \lr{RAG} research and industry are moving today, at an ever-increasing pace.
\end{tcolorbox}

\section*{Engineering Extension: Adaptive and Self-Correcting RAG}
\subsection*{Deciding When to Retrieve}
Not all queries need retrieval. A general question or a simple calculation may be answered without search; a query that depends on a document, fresh information, or private data requires retrieval. The router should decide based on the request type, confidence level, freshness of information, and product policy.
\subsection*{Query Rewriting and the Correction Loop}
Rewriting can reduce ambiguity and unconventional vocabulary, but it risks dropping important constraints. Record the original query, the rewritten query, and the reason for the change. A correction loop needs a clear stopping criterion; endless repetition of search only increases cost. Specify a cap on the number of attempts, a time budget, and the condition for accepting evidence.
\begin{notebox} Define self-correction with a measurable criterion; ``the model should think again'' is not an executable policy. The condition to continue, the condition to stop, and the behavior upon failure must be explicit. \end{notebox}

\section{The Adaptive Router and the Decision Not to Retrieve}
An adaptive router can decide, based on the query type, the cost of search, the required freshness, and the sensitivity of the answer, which source or method to use. A general-definition query may not need retrieval; a query about internal policy or fresh data should be directed to an authoritative source.

\subsection{Cost and Latency Budgets}
Define a time and cost cap for each stage: query rewriting, initial search, parallel retrieval, re-ranking, and generation. If a stage exceeds its budget, the fallback path must be specified. Recording P50, P95, and P99 response times is more useful than the average, because tail latencies determine the user experience.

\subsection{Staged Decision-Making}
A simple policy can first run low-cost retrieval and activate deeper search or query rewriting only if coverage is insufficient. The stopping criterion should be defined based on evidence and cost, not merely the model's declared confidence.

\chapter{Evaluation of RAG Systems and LLMs}

\begin{tcolorbox}[brutal={cyan!25}{cyan}{About This Chapter}{info-circle}]
In the previous chapters, we built the complete \lr{RAG} architecture, from retrieval to generation, and saw its advanced optimizations. But one vital and entirely practical question remains: \textcolor{textpurple}{how do we know whether this system really works well?} Without a precise, quantitative framework for evaluation, every engineering decision, from choosing the chunk size (the \lr{RAG} foundations chapter) to choosing between \lr{BM25} and \lr{DPR} (the advanced retrieval methods chapter), remains mere guesswork. This chapter builds the precise tools for measuring quality.
\end{tcolorbox}

\section{Designing the Evaluation Scheme}

\begin{tcolorbox}[brutal={red!20}{red}{Why Evaluating Generative Models Is Inherently Harder Than Classical Classification}{exclamation-circle}]
A reminder from the first chapter of this series: in a simple classification problem there is a single ``correct'' label and accuracy is easily computed. But for a language model that \textcolor{textred}{generates} text (per the prediction-heads chapter, $P(y|x)$ over an exponential space of possible sequences), there are usually \textcolor{textred}{infinitely many different correct answers} for a single query; ``How is the weather today?'' can be answered in dozens of different but all correct ways. This means the ``exact match'' criterion (\lr{Exact Match}), which we saw in the decoding chapter, in the discussion of $\arg\max$, to be so misleading, is just as inadequate for evaluation.
\end{tcolorbox}

\subsection{A Three-Part Framework for Evaluation Design}

\begin{plainbox}{blue!15}{blue}
\begin{itemize}
\item \textbf{What do we measure? (quality dimensions):} factual correctness (\lr{Factuality}), relevance (\lr{Relevance}), fluency (\lr{Fluency}), harmlessness (\lr{Harmlessness}), faithfulness to the source (\lr{Faithfulness}, especially for \lr{RAG}, per the \lr{LLM} challenges chapter on hallucination).
\item \textbf{How do we measure? (method):} automatic evaluation (the mathematical metrics of this chapter) versus human evaluation (the next section) versus evaluation with another \lr{LLM} (\lr{LLM-as-Judge}).
\item \textbf{Against what do we measure? (reference):} a gold answer (\lr{Gold Reference}) written by a human, or, in its absence, reference-free (\lr{Reference-Free}) metrics that directly measure the intrinsic quality of the output.
\end{itemize}
\end{plainbox}

\begin{tcolorbox}[brutal={yellow!40}{yellow}{Intrinsic versus Extrinsic Evaluation, a Recall from the Embeddings Chapter}{lightbulb}]
A reminder from the embeddings chapter: the same distinction between \textcolor{textblue}{intrinsic evaluation} (directly measuring properties of the output, such as similarity to a reference) and \textcolor{textblue}{extrinsic evaluation} (measuring performance on a real downstream task) holds here too; a model may get a high \lr{BLEU} score (intrinsic evaluation) yet fail to satisfy users in practice (extrinsic evaluation); both kinds of measurement are complementary, not substitutes.
\end{tcolorbox}

\needspace{9\baselineskip}
\section{Data Collection: The Human Annotation Pipeline}

\begin{tcolorbox}[brutal={cyan!25}{cyan}{Why Human Data Is the Foundation of Every Valid Evaluation}{info-circle}]
Even the most advanced automatic metrics (which we see later in this chapter) must ultimately be validated against \textcolor{textgreen}{human judgment}; this section examines the process of producing this very gold data.
\end{tcolorbox}

\subsection{Guideline Design}

\begin{tcolorbox}[brutal={orange!30}{orange}{The Biggest Source of Error in Annotation: Ambiguous Guidelines}{exclamation-triangle}]
If we merely tell annotators ``score the quality of this answer from 1 to 5,'' each person will have a different definition of ``quality'' in mind. A good guideline should provide \textcolor{textorange}{precise criteria and concrete examples} for each score level (for example ``a score of 5 means a completely correct, complete answer with no ambiguity at all; a score of 1 means a completely incorrect or irrelevant answer''), and should specify \textcolor{textorange}{edge cases (\lr{Edge Cases})} with concrete examples.
\end{tcolorbox}

\subsection{Inter-Annotator Agreement}

\begin{tcolorbox}[brutal={red!20}{red}{Why ``Raw Percent Agreement'' Alone Is Misleading}{exclamation-circle}]
Suppose two annotators agree 90\% of the time. Is this a good number? \textcolor{textred}{Not necessarily}; if 90\% of all samples are naturally ``clear and easy'' (for instance, both annotators would probably have assigned the same label even at random), this 90\% agreement may be mostly a product of chance, not real, meaningful judgment.
\end{tcolorbox}

\textbf{Cohen's kappa coefficient (\lr{Cohen's Kappa}), a correction for chance agreement:}

\[
\kappa = \frac{P_o - P_e}{1-P_e}
\]

where $P_o$ is the observed (raw) percent agreement and $P_e$ is the agreement that would be expected \textcolor{textblue}{purely by chance} (based on the marginal label distributions of each of the two annotators, independent of each other).

\begin{tcolorbox}[brutal={cyan!25}{cyan}{Interpreting the Range of $\kappa$ Values}{info-circle}]
{\small\setlength{\tabcolsep}{4pt}\arrayrulecolor{ink}\setlength{\arrayrulewidth}{1pt}\rowcolors{2}{cream}{white}
\begin{longtable}{|p{\dimexpr 0.2800\linewidth-2\tabcolsep-\arrayrulewidth\relax}|p{\dimexpr 0.6656\linewidth-2\tabcolsep-\arrayrulewidth\relax}|}
\hline
\rowcolor{ink}\textcolor{paper}{\textbf{Range of $\kappa$}} & \textcolor{paper}{\textbf{Common interpretation}} \\ \hline
\endfirsthead
\hline
\rowcolor{ink}\textcolor{paper}{\textbf{Range of $\kappa$}} & \textcolor{paper}{\textbf{Common interpretation}} \\ \hline
\endhead
$<0$ & Agreement worse than chance \\ \hline
$0.01$--$0.20$ & Slight agreement \\ \hline
$0.21$--$0.40$ & Fair agreement \\ \hline
$0.41$--$0.60$ & Moderate agreement \\ \hline
$0.61$--$0.80$ & Substantial agreement \\ \hline
$0.81$--$1.00$ & Almost perfect agreement \\ \hline
\end{longtable}
}
For more than two annotators, \textcolor{textpurple}{Fleiss' kappa (\lr{Fleiss' Kappa})} is used; its full formula proof is given in this chapter's appendix.
\end{tcolorbox}

\needspace{9\baselineskip}
\section{Synthetic Data Generation}

\begin{tcolorbox}[brutal={cyan!25}{cyan}{Why Human Data Alone Is Not Enough}{info-circle}]
Human annotation (the previous section) is accurate but \textcolor{textorange}{slow and very costly}. For the scale that training and evaluating today's large language models demands (the ``What Is an \lr{LLM}'' chapter, the \lr{Scaling Laws} discussion), we often must seek help from the language models themselves to \textcolor{textorange}{generate or judge data}.
\end{tcolorbox}

\subsection{\lr{LLM-as-Judge}: Using an \lr{LLM} to Judge Another Model's Output}

\begin{tcolorbox}[brutal={yellow!40}{yellow}{The Main Idea}{lightbulb}]
Instead of paying humans to score thousands of outputs, we ask a powerful \lr{LLM} (usually a larger or higher-quality model than the one being evaluated), with a precise \textcolor{textblue}{judging prompt} (per the prompt engineering chapter's techniques), to score the output or compare it against another output.
\end{tcolorbox}

\begin{tcolorbox}[brutal={red!20}{red}{Known Biases of \lr{LLM-as-Judge}}{exclamation-circle}]
Research has shown that \lr{LLM-as-Judge} has several systematic biases that must be consciously controlled in the design: \textcolor{textred}{position bias (\lr{Position Bias})}: when two answers are presented for comparison, the judge tends to prefer the first or the second option (regardless of real quality); the standard remedy is to run each comparison \textcolor{textred}{twice with reversed order}. \textcolor{textred}{verbosity bias (\lr{Verbosity Bias})}: the judge tends to rate longer answers better, even without greater quality. \textcolor{textred}{self-preference bias (\lr{Self-Preference Bias})}: if the judge model and the model under evaluation are from the same family, the judge may show a preference for its own familiar writing style.
\end{tcolorbox}

\subsection{\lr{Self-Instruct}: Bootstrapping Instruction Data from a Small Seed}

\begin{tcolorbox}[brutal={cyan!25}{cyan}{The Idea: The Model Becomes Its Own Teacher}{info-circle}]
Wang et al. (2022) showed that, starting from a small initial set of high-quality instruction-response examples (written by humans), the \lr{LLM} itself can be asked to generate \textcolor{textblue}{completely new instructions} by imitating these examples (exactly the \lr{Few-shot} technique we built in the prompt engineering chapter), then to also \textcolor{textblue}{answer} its own instructions, and this generate-and-answer cycle, automatically and iteratively, produces thousands of new examples for fine-tuning (\lr{SFT}, the \lr{LLM} challenges chapter).
\end{tcolorbox}

\subsection{\lr{Evol-Instruct}: Gradually Making Instructions More Complex}

\begin{tcolorbox}[brutal={yellow!40}{yellow}{Beyond Simple Generation: Controlled Evolution}{lightbulb}]
\lr{Evol-Instruct} (Xu et al., 2023, the \lr{WizardLM} project) goes a step further: instead of generating new random instructions, it ``evolves'' \textcolor{textpurple}{existing} instructions with specific operations, for example adding a limiting constraint (``do this in at most 3 lines''), deepening (asking for more detail), or complicating the required reasoning (turning a simple question into a multi-step one, per the prompt engineering chapter). This makes the final dataset cover a broader range of difficulty levels.
\end{tcolorbox}

\subsection{\lr{Constitutional AI}: AI Feedback in Place of Human Feedback}

\begin{tcolorbox}[brutal={lime!30}{lime}{A Direct Link to the ``What Is an \lr{LLM}'' Chapter and the \lr{RLHF} Discussion}{check}]
A reminder from the ``What Is an \lr{LLM}'' chapter: the \lr{RLHF} stage requires a reward model trained from \textcolor{textgreen}{human preference comparisons}, which is itself very costly. \lr{Constitutional AI} (Bai et al., 2022, \lr{Anthropic}) proposes: instead of humans, use a \textcolor{textgreen}{set of written principles (a ``constitution'')} and the \lr{LLM} itself (which applies these principles to critique and rewrite its own answers) to generate preference data, an approach also called \textcolor{textgreen}{\lr{RLAIF} (reinforcement learning from AI feedback)}, in contrast with traditional \lr{RLHF}.
\end{tcolorbox}

\subsection{Distillation (\lr{Distillation}) as a Data-Generation Method}

\begin{tcolorbox}[brutal={cyan!25}{cyan}{A Preview of the Next Chapter}{info-circle}]
A simple but very effective method: we ask a large, powerful ``teacher'' model to generate high-quality answers for a set of queries, then use these (query, teacher answer) pairs to fine-tune a smaller ``student'' model. A full examination of the knowledge distillation architecture (including distillation over the full output distribution, not just the final label) will be the main subject of one of the later chapters of this series (the fine-tuning and optimization section).
\end{tcolorbox}

\needspace{9\baselineskip}
\section{Automatic Evaluation Metrics}

\begin{tcolorbox}[brutal={cyan!25}{cyan}{From Surface Counting to Deep Semantic Understanding}{info-circle}]
This section examines a spectrum of metrics from the simplest (counting word matches) to the most advanced (using \lr{BERT}'s contextual embeddings); as this spectrum advances, accuracy gets closer to real understanding of meaning, but computational cost also rises.
\end{tcolorbox}

\subsection{\lr{BLEU}: \lr{n-gram} Precision with a Length Penalty}

\begin{tcolorbox}[brutal={yellow!40}{yellow}{Rooted in Machine Translation}{lightbulb}]
\lr{BLEU} (Papineni et al., 2002), the main classical metric for evaluating machine translation, is based on \textcolor{textblue}{\lr{n-gram} precision} (a reminder from the embeddings chapter: consecutive sequences of $n$ words) between the generated text and one or more human references.
\end{tcolorbox}

\[
\text{BLEU} = \text{BP}\times\exp\left(\sum_{n=1}^{N}w_n\log p_n\right)
\]

where $p_n$ is the \lr{n-gram} precision (the fraction of \lr{n-gram}s of the generated text that are also found in the reference), $w_n$ is the weight of each order (usually uniform, $w_n=1/N$), and $\text{BP}$ is the brevity penalty (\lr{Brevity Penalty}):

\[
\text{BP} = \begin{cases}1 & c>r\\\exp(1-r/c) & c\leq r\end{cases}
\]

where $c$ is the length of the generated text and $r$ the length of the reference.

\begin{tcolorbox}[brutal={orange!30}{orange}{Why the Length Penalty Is Necessary}{exclamation-triangle}]
Without \lr{BP}, a model could artificially obtain a high \lr{BLEU} score by generating a \textcolor{textorange}{very short} text containing only frequent, ``safe'' words (which get high \lr{n-gram} precision), exactly analogous to the length-bias problem of \lr{Beam Search} that we saw with full mathematical proof in the decoding chapter.
\end{tcolorbox}

\subsection{\lr{ROUGE}: \lr{n-gram} Recall, Suited to Summarization}

\begin{tcolorbox}[brutal={cyan!25}{cyan}{The Philosophical Difference from \lr{BLEU}}{info-circle}]
\lr{ROUGE} (Lin, 2004), unlike \lr{BLEU}, which measures \textcolor{textblue}{precision} (``how much of the generated text is also in the reference?''), mainly measures \textcolor{textblue}{recall (\lr{Recall})} (``how much of the reference is covered in the generated text?''), a choice more sensible for summarization, because the most important question is the full coverage of the reference's key points.
\end{tcolorbox}

\[
\text{ROUGE-N} = \frac{\sum_{\text{gram}_n\in\text{ref}}\min\big(\text{count}(\text{gram}_n,\text{gen}),\text{count}(\text{gram}_n,\text{ref})\big)}{\sum_{\text{gram}_n\in\text{ref}}\text{count}(\text{gram}_n,\text{ref})}
\]

\textbf{Another common version, \lr{ROUGE-L}:} based on the longest common subsequence (\lr{Longest Common Subsequence}, or \lr{LCS}), which, unlike exact \lr{n-gram}, is sensitive to the overall order of words but does not require a fully contiguous sequence.

\subsection{\lr{METEOR}: Beyond Exact Word Matching}

\begin{tcolorbox}[brutal={yellow!40}{yellow}{Fixing a Weakness Shared by \lr{BLEU} and \lr{ROUGE}}{lightbulb}]
Both \lr{BLEU} and \lr{ROUGE} measure only \textcolor{textblue}{exact character-string matching}, exactly the semantic-blindness limitation of \lr{BM25} that we saw in the advanced retrieval methods chapter. \lr{METEOR} (Banerjee and Lavie, 2005) reduces this limitation to some extent by taking \textcolor{textblue}{synonyms and shared word stems (\lr{Stemming})} into account in matching, and uses the harmonic mean of precision and recall (with more weight on recall) together with a penalty for fragmented matches.
\end{tcolorbox}

\subsection{\lr{BERTScore}: Using Contextual Embeddings Instead of Exact Matching}

\begin{tcolorbox}[brutal={lime!30}{lime}{A Direct Link to the Embeddings and Prediction-Heads Chapters}{check}]
Instead of counting exact string matches, \lr{BERTScore} (Zhang et al., 2019) uses \textcolor{textgreen}{contextual \lr{BERT} embeddings} (the prediction-heads chapter) and \textcolor{textgreen}{cosine similarity} (the embeddings chapter), exactly solving the same problem that \lr{METEOR} tried to solve with a shallower solution (manual synonym matching), this time with a learned, deep solution.
\end{tcolorbox}

\textbf{The greedy matching algorithm (\lr{Greedy Matching}):} for each reference token, the best match (highest cosine similarity) in the generated text is found (and vice versa):

\[
R_{\text{BERT}} = \frac{1}{|ref|}\sum_{t_i\in ref} \max_{t_j\in gen} \mathbf{e}_{t_i}\cdot\mathbf{e}_{t_j}, \qquad P_{\text{BERT}} = \frac{1}{|gen|}\sum_{t_j\in gen} \max_{t_i\in ref} \mathbf{e}_{t_i}\cdot\mathbf{e}_{t_j}
\]

\[
F_{\text{BERT}} = 2\cdot\frac{P_{\text{BERT}}\cdot R_{\text{BERT}}}{P_{\text{BERT}}+R_{\text{BERT}}}
\]

\begin{tcolorbox}[brutal={cyan!25}{cyan}{Where Have We Seen This Formula Before?}{info-circle}]
Note: $R_{\text{BERT}}$ (for each reference token, the $\max_j$ similarity with the best generated token) is, in mathematical structure, \textcolor{textpurple}{exactly} the \lr{MaxSim} formula in \lr{ColBERT} (the advanced retrieval methods chapter)! This is another beautiful example of how a single mathematical idea (token-level matching with cosine similarity) is independently reinvented in two entirely different domains (document retrieval and text evaluation).
\end{tcolorbox}

\subsection{\lr{Perplexity}: A Recall from the ``What Is an \lr{LLM}'' Chapter}

\[
\text{PPL}(\mathbf{w}) = \exp\left(-\frac1T\sum_{t=1}^T\log P(w_t|w_{<t})\right)
\]

A lower \lr{Perplexity} means the model predicted the actual text sequence with higher probability; that is, the model was ``less surprised.'' Note that \lr{Perplexity} is an \textcolor{textpurple}{intrinsic metric of the language model} (requiring access to the model's raw probability distribution), not a comparison with an external reference text as \lr{BLEU/ROUGE} are.

\subsection{\lr{Pass@k}: The Standard Metric for Code Generation}

\begin{tcolorbox}[brutal={cyan!25}{cyan}{Evaluation Based on Functional Correctness, Not Textual Similarity}{info-circle}]
For code generation, textual similarity (\lr{BLEU}) is meaningless; a piece of code can be textually completely different from the reference solution yet work perfectly. \lr{Pass@k} asks: if the model tries $k$ times (with random sampling, per the decoding chapter), how likely is it that \textcolor{textblue}{at least one} of these $k$ attempts passes all unit tests (\lr{Unit Tests}) successfully?
\end{tcolorbox}

\textbf{The unbiased estimator (Chen et al., 2021):} to avoid the high variance of directly estimating with only $k$ samples, $n>k$ samples are generated (of which $c$ are correct) and the following formula is used:

\[
\text{Pass@k} = \mathbb{E}\left[1-\frac{\binom{n-c}{k}}{\binom{n}{k}}\right]
\]

The full proof of this formula (as an unbiased estimator of the true probability) is given in this chapter's appendix.

\subsection{\lr{Exact Match} and \lr{F1}: The Standard for Extractive Question Answering}

\[
\text{EM} = \mathbb{1}[\text{generated answer} = \text{reference answer, exactly}]
\]

\[\adjustbox{max width=\linewidth}{$\displaystyle F_1 = 2\cdot\frac{\text{Precision}\cdot\text{Recall}}{\text{Precision}+\text{Recall}}, \quad \text{Precision and Recall based on word matches (not the whole sentence)}$}\]

\begin{tcolorbox}[brutal={orange!30}{orange}{Why \lr{F1} Is Usually Preferred over \lr{EM}}{exclamation-triangle}]
\lr{EM} is very \textcolor{textorange}{strict}: the answer ``Paris, France'' against the reference ``Paris'' is counted as completely wrong, even though it is almost entirely correct. \lr{F1} (computed at the word level, not the whole string) rewards this partial match correctly.
\end{tcolorbox}

\needspace{9\baselineskip}
\section{Specialized Evaluation of \lr{RAG} Systems: The \lr{RAGAS} Framework}

\begin{tcolorbox}[brutal={red!20}{red}{Why the Above Metrics Are Not Enough for \lr{RAG}}{exclamation-circle}]
All the above metrics (\lr{BLEU}, \lr{ROUGE}, \lr{BERTScore}) measure only the \textcolor{textred}{similarity of the generated text to a reference}. But a \lr{RAG} system (the \lr{RAG} foundations chapter) consists of two separate components, retrieval and generation, and a complete evaluation must measure \textcolor{textred}{each separately}; otherwise one cannot tell where a possible problem comes from: weak retrieval, or weak generation despite good retrieval?
\end{tcolorbox}

\textbf{The four main \lr{RAGAS} metrics:}

\begin{plainbox}{red!12}{red}
\textbf{1. Faithfulness (\lr{Faithfulness}):} is the generated answer directly supported by the retrieved documents (no hallucination, the \lr{LLM} challenges chapter)? Computation method: the answer is decomposed into several ``atomic claims,'' and for each claim an \lr{NLI} model (embeddings/prediction-heads chapters) checks whether it is entailable (\lr{Entailment}) from the retrieved text:
\[
\text{Faithfulness} = \frac{|\text{supported claims}|}{|\text{all claims}|}
\]
\vspace{0.4em}

\textbf{2. Answer Relevance (\lr{Answer Relevance}):} does the answer really answer the original query (not irrelevant verbosity)? Computation method: from the generated answer itself, several ``hypothetical queries'' are regenerated (with an \lr{LLM}), and the average cosine similarity of these regenerated queries to the user's original query is measured; the more focused and relevant the answer, the closer the queries regenerated from it will be to the original query.
\vspace{0.4em}

\textbf{3. Context Precision (\lr{Context Precision}):} were the retrieved documents relevant, and did the more relevant documents have higher ranks? (a direct recall of the retrieval optimization chapter, the \lr{Re-Ranking} discussion).
\vspace{0.4em}

\textbf{4. Context Recall (\lr{Context Recall}):} did the retrieved documents cover all the information needed for a complete answer, or was part of the reference truth not retrieved at all?
\end{plainbox}

\begin{tcolorbox}[brutal={lime!30}{lime}{Why Separating These Four Metrics Is Vital for Debugging}{check}]
If \textcolor{textgreen}{\lr{Context Recall} is low}, the problem lies in the \textcolor{textgreen}{retrieval} stage (perhaps \lr{Chunking} needs tuning, the \lr{RAG} foundations chapter, or the retrieval algorithm needs changing, the advanced retrieval methods chapter). If \lr{Context Recall} is high but \textcolor{textgreen}{\lr{Faithfulness} is low}, the problem lies in \textcolor{textgreen}{generation}: the model, despite access to the right information, still hallucinates. This precise separation is exactly what takes an engineering team from blind guessing to targeted, data-driven correction.
\end{tcolorbox}

\needspace{6\baselineskip}
\section{Chapter Summary}

{\small\setlength{\tabcolsep}{4pt}\arrayrulecolor{ink}\setlength{\arrayrulewidth}{1pt}\rowcolors{2}{cream}{white}
\begin{longtable}{|p{\dimexpr 0.2800\linewidth-2\tabcolsep-\arrayrulewidth\relax}|p{\dimexpr 0.2294\linewidth-2\tabcolsep-\arrayrulewidth\relax}|p{\dimexpr 0.4374\linewidth-2\tabcolsep-\arrayrulewidth\relax}|}
\hline
\rowcolor{ink}\textcolor{paper}{\textbf{Metric/Method}} & \textcolor{paper}{\textbf{Type}} & \textcolor{paper}{\textbf{Best use}} \\ \hline
\endfirsthead
\hline
\rowcolor{ink}\textcolor{paper}{\textbf{Metric/Method}} & \textcolor{paper}{\textbf{Type}} & \textcolor{paper}{\textbf{Best use}} \\ \hline
\endhead
Cohen's/Fleiss' kappa & Human agreement & Measuring the quality of annotated data \\ \hline
\lr{LLM-as-Judge} & Scalable automatic evaluation & A cheaper substitute for human evaluation \\ \hline
\lr{Self-Instruct/Evol-Instruct} & Data generation & Building an \lr{SFT} dataset without human cost \\ \hline
\lr{BLEU/ROUGE} & Surface lexical matching & Translation (\lr{BLEU}) and summarization (\lr{ROUGE}) \\ \hline
\lr{BERTScore} & Deep semantic matching & More accurate evaluation with synonym understanding \\ \hline
\lr{Perplexity} & Intrinsic to the language model & Measuring the model's raw prediction quality \\ \hline
\lr{Pass@k} & Functional correctness & Code generation \\ \hline
\lr{RAGAS} (4 metrics) & \lr{RAG}-specific & Separating retrieval error from generation error \\ \hline
\end{longtable}
}

\begin{tcolorbox}[brutal={lime!30}{lime}{A Final Look}{check}]
Without this chapter, all the engineering decisions of the previous chapters (the chunk size, the retrieval algorithm, the decoding strategy) would remain merely a matter of intuition. Now, with the precise quality-measurement tools we built in this chapter, every change in the system can be assessed with a comparable number; exactly the ``measure, improve, measure again'' cycle that is the backbone of any serious systems engineering.
\end{tcolorbox}

\section*{Engineering Extension: End-to-End Evaluation and Error Analysis}
\subsection*{Separating Retrieval Error from Generation Error}
If the relevant document was not retrieved, fixing the generator prompt is not the main remedy. If the correct document was retrieved but the answer distorted it, the problem is in evidence composition or generation. If the answer is correct but the citation is wrong, an attribution error has occurred. Labeling errors at these levels clarifies the optimization path.
\subsection*{The Test Set and Post-Release Monitoring}
The test set should cover simple, multi-step, ambiguous, unanswerable-from-sources, conflicting-source, and time-sensitive queries. Offline metrics should be complemented with user feedback and online monitoring. Shifts in the distribution of queries, sources, and users' language can degrade quality over time.
\begin{keybox} RAG evaluation should have at least three layers: retrieval quality, faithfulness of the answer to the evidence, and the quality of the user experience. A single metric gives an incomplete picture. \end{keybox}

\section{A Statistical Protocol for RAG Evaluation}
\subsection{Separating Retrieval and Generation Errors}
For each query, first check whether the necessary evidence is present in the retrieved set. If not, the failure is mainly in Retrieval; if the evidence is present but the answer is wrong or unsupported, the error occurred in Generation or in the Context-building stage. This separation prevents the wrong optimization of a component.

\subsection{Confidence Intervals and Comparative Tests}
For metrics such as answer success, estimate the confidence interval by Bootstrap over queries. When comparing two versions, give both the same queries so that the comparison is paired. A small difference in means, without a confidence interval and effect size, is not sufficient reason to choose the more complex version.

\subsection{Calibration and Human Evaluation}
If the system provides a confidence score, check whether this score is consistent with the empirical probability of correctness. Human evaluators should have clear guidelines, reference examples, and a dispute-resolution mechanism. LLM-as-Judge is an auxiliary tool and should be validated on a subset with human judgments.

\chapter{A Hands-On \lr{RAG} Workshop}

\begin{tcolorbox}[brutal={cyan!25}{cyan}{About This Chapter}{info-circle}]
So far, we have built each concept separately: embeddings (Chapter 2), the vector database (Chapter 8), the \lr{RAG} pipeline (Chapter 10), advanced retrieval methods (Chapter 11), retrieval optimization (Chapter 12), and the evaluation tools (Chapter 13). This chapter is a \textcolor{textpurple}{complete hands-on workshop}; we put all these pieces together to build a real \lr{RAG} system, from zero to deployment. Unlike the earlier chapters, whose focus was theory and proof, this chapter revolves mainly around \textcolor{textpurple}{executable code and practical engineering decisions}.
\end{tcolorbox}

\section{Implementing a Complete \lr{RAG} System}

\subsection{Step Zero: Domain Selection}

\begin{tcolorbox}[brutal={cyan!25}{cyan}{Why Domain Selection Is the First and Most Important Decision}{info-circle}]
Before writing even one line of code, it must be decided what kinds of questions the system is to answer: a company's internal technical documentation? Medical articles? Legal contracts? This decision directly affects \textcolor{textblue}{all} later decisions: the appropriate \lr{Chunking} type (\lr{RAG} foundations chapter; structure-aware for technical documents, semantic for narrative texts), the retrieval algorithm (advanced retrieval methods chapter; \lr{BM25} for domains full of precise terms such as legal code, \lr{DPR} for domains with fluent natural-language queries), and even the choice of generator language model.
\end{tcolorbox}

For this workshop, we assume the chosen domain is \textcolor{textblue}{a frequently-asked-questions (\lr{FAQ}) knowledge base and product documentation} of a hypothetical company, a common and instructive domain that calls for most of the techniques in this series.

\subsection{Step 1: Data Collection}

\noindent\hyperref[code:example-15]{Code appendix, listing 15}\par

\subsection{Step 2: Preprocessing}

\begin{tcolorbox}[brutal={orange!30}{orange}{Why This Step Is Often Underestimated}{exclamation-triangle}]
Raw documents usually contain a great deal of noise: repeated headers/footers, auto-generated tables of contents, leftover \lr{HTML} code, or extra whitespace. By the proof in the \lr{RAG} foundations chapter (the meaning conflation discussion), this noise directly \textcolor{textorange}{contaminates} the quality of each chunk's final embedding vector.
\end{tcolorbox}

\noindent\hyperref[code:example-16]{Code appendix, listing 16}\par

\subsection{Step 3: Chunking, a Practical Recall from the \lr{RAG} Foundations Chapter}

\noindent\hyperref[code:example-17]{Code appendix, listing 17}\par

\subsection{Step 4: Embedding and Storage, a Practical Recall from the Embeddings and Vector Database Chapters}

\noindent\hyperref[code:example-18]{Code appendix, listing 18}\par

\needspace{9\baselineskip}
\section{Parameter Optimization}

\begin{tcolorbox}[brutal={cyan!25}{cyan}{Why No ``Universal Default'' Value Is Enough}{info-circle}]
In the \lr{RAG} foundations chapter, we gave a general empirical guideline for chunk size (256 to 512 tokens), but we stressed that empirical testing always beats rules of thumb. Now, with the evaluation tools of the previous chapter (especially the \lr{RAGAS} metrics), we can perform this optimization \textcolor{textgreen}{systematically and quantitatively}.
\end{tcolorbox}

\subsection{Grid Search for Chunk Size and \lr{Top-K}}

\noindent\hyperref[code:example-19]{Code appendix, listing 19}\par

\begin{tcolorbox}[brutal={red!20}{red}{The \lr{Top-K} Trade-off: A Recall from the \lr{Transformer} Architecture Chapter}{exclamation-circle}]
Increasing $K$ (the number of retrieved chunks) raises \textcolor{textred}{\lr{Context Recall}} (a greater chance that the needed information is somewhere among the chunks), but simultaneously has two costs: \textcolor{textred}{increased computational cost and latency} (a larger input context for the generator model, with the $O(n^2)$ complexity that we proved in the \lr{Transformer} architecture chapter), and \textcolor{textred}{increased risk of attention dilution} (per that same chapter), which can reduce \lr{Faithfulness}. The best $K$ is always an intermediate point found only by empirical testing, not guesswork.
\end{tcolorbox}

\subsection{Choosing an Embedding Model}

\begin{tcolorbox}[brutal={yellow!40}{yellow}{Using Industry-Standard Leaderboards}{lightbulb}]
Instead of blindly testing every possible embedding model, the \textcolor{textblue}{\lr{MTEB} (\lr{Massive Text Embedding Benchmark})} leaderboard compares dozens of embedding models on dozens of standard tasks (including retrieval). However, the best model on \lr{MTEB} is not necessarily the best model for \textcolor{textblue}{your specific domain}; it is always recommended to also test the top 2--3 \lr{MTEB} models (taking language constraints into account, for example Persian support) on your own dedicated evaluation dataset (previous chapter).
\end{tcolorbox}

\needspace{9\baselineskip}
\section{Adding Conversation History (\lr{Chat History})}

\begin{tcolorbox}[brutal={cyan!25}{cyan}{Why Single-Turn \lr{RAG} Is Not Enough for a Real Chatbot}{info-circle}]
Everything we have built so far assumed that each query is independent and context-free. But in a real multi-turn conversation, follow-up queries (``And how much does it cost?'') are \textcolor{textorange}{completely meaningless} without the conversation history; exactly the same query-rewriting example we saw in the retrieval optimization chapter.
\end{tcolorbox}

\noindent\hyperref[code:example-20]{Code appendix, listing 20}\par

\subsection{Managing History Length, a Recall from the \lr{Transformer} Architecture and \lr{LLM} Challenges Chapters}

\begin{tcolorbox}[brutal={orange!30}{orange}{Unbounded History Is Incompatible with a Limited Context Window}{exclamation-triangle}]
A reminder from the \lr{LLM} challenges chapter: the context window length is limited. In a long conversation, the whole history cannot be kept forever. Two common strategies:
\end{tcolorbox}

\begin{plainbox}{orange!15}{orange}
\textbf{Sliding window (\lr{Sliding Window}):} only the last $N$ turns of the conversation are kept; simple, but older information is lost entirely.
\vspace{0.4em}

\textbf{Running summary (\lr{Running Summary}):} every few turns, a compressed summary of the whole conversation up to that moment is built (with the same conditional generation head of the prediction-heads chapter), and this summary, instead of the full history text, is kept in the prompt; a balance between preserving key information and controlling length.
\end{plainbox}

\begin{tcolorbox}[brutal={cyan!25}{cyan}{A Preview of Later Chapters}{info-circle}]
This is exactly the problem of \textcolor{textpurple}{memory (\lr{Memory})}, which will be examined in later chapters of this series on intelligent agents, with fuller detail and a more complete taxonomy (working, episodic, semantic memory).
\end{tcolorbox}

\needspace{9\baselineskip}
\section{System Deployment}

\subsection{Building an \lr{API} with \lr{FastAPI}}

\noindent\hyperref[code:example-21]{Code appendix, listing 21}\par

\begin{tcolorbox}[brutal={yellow!40}{yellow}{A Simple User Interface}{lightbulb}]
For rapid prototyping (not necessarily the final product), tools such as \textcolor{textblue}{\lr{Streamlit}} or \textcolor{textblue}{\lr{Gradio}} make it possible to build a web-based chat interface in under 20 lines of Python code; they merely need to call this \lr{API} through a simple \lr{HTTP} request.
\end{tcolorbox}

\needspace{9\baselineskip}
\section{Production Considerations}

\subsection{Latency Optimization}

\begin{tcolorbox}[brutal={cyan!25}{cyan}{Decomposing the Latency Chain}{info-circle}]
A typical \lr{RAG} request passes through several successive stages, each adding its own latency: query embedding, vector search (the vector database chapter), possible re-ranking (the retrieval optimization chapter), and final answer generation (which is usually the \textcolor{textpurple}{longest} part, because the model must generate token by token).
\end{tcolorbox}

\begin{plainbox}{lavender!30}{purple}
\begin{itemize}
\item \textbf{Caching (\lr{Caching}):} for frequently repeated queries, the answer (or even just the retrieval results) is cached; a reminder from the advanced retrieval methods chapter, the \lr{CAG} (\lr{Cache-Augmented Generation}) discussion, which implements the same idea at the level of the \lr{KV} cache.
\item \textbf{Batching (\lr{Batching}):} if several requests arrive at once, embedding and even model generation can be processed in batches (\lr{Batch}) to fully exploit \lr{GPU} parallelism (the \lr{Transformer} architecture chapter).
\item \textbf{Streaming the answer (\lr{Streaming}):} instead of waiting for the full answer to be generated, each token (per the strategies of the decoding chapter) is sent directly to the user as soon as it is generated; the user feels far less \textcolor{textpurple}{perceived latency}, even if the total generation time is the same.
\end{itemize}
\end{plainbox}

\subsection{Incremental Indexing}

\begin{tcolorbox}[brutal={orange!30}{orange}{Why We Should Not Rebuild the Entire Index from Scratch}{exclamation-triangle}]
If the knowledge base receives a few new documents every day, completely rebuilding the \lr{HNSW} index (vector databases chapter) from scratch, which can take hours for millions of vectors, is entirely impractical.
\end{tcolorbox}

\begin{tcolorbox}[brutal={lime!30}{lime}{The Solution: Incremental Addition}{check}]
A reminder of the \lr{HNSW} structure (vector databases chapter): adding a new point to the graph requires only finding that point's nearest neighbors (with the same multilayer greedy search algorithm) and establishing a few new links, \textcolor{textgreen}{not rebuilding the whole graph}. Most vector databases (\lr{ChromaDB}, vector databases chapter) support this incremental addition internally and efficiently; one must only ensure that the indexing pipeline uses the \lr{add} method (not \lr{create} from scratch) instead of a full rebuild.
\end{tcolorbox}

\subsection{Versioning (\lr{Versioning})}

\begin{tcolorbox}[brutal={red!20}{red}{A Common and Dangerous Trap}{exclamation-circle}]
If you change the embedding model (say, to upgrade to a better version) but do not re-embed the old index, new queries (with the new model) and old documents (with the old model) will fall into \textcolor{textred}{two completely incompatible vector spaces}; a reminder from the embeddings chapter: cosine similarity is meaningful only when both vectors come from \textcolor{textred}{the same} embedding space. The result: a catastrophic and often silent drop in retrieval quality, with no explicit error showing the problem.
\end{tcolorbox}

\begin{plainbox}{lavender!30}{purple}
\textbf{Practical remedy:} each index should be labeled with a version ID (corresponding to the exact version of the embedding model). When the embedding model changes, \textcolor{textpurple}{the entire knowledge base must be re-embedded and re-indexed}, without exception. To avoid a service outage during this rebuild, the \textcolor{textpurple}{\lr{Blue-Green Deployment}} pattern is used: the new index is built in the background, and only after full completion and validation (with the previous chapter's metrics) is traffic switched to it.
\end{plainbox}

\needspace{6\baselineskip}
\section{Chapter Summary}

\begin{tcolorbox}[brutal={lime!30}{lime}{A Final Look}{check}]
This chapter was a practical bridge between \textcolor{textpurple}{theory} (Chapters 2, 8, 10, 11, 12, 13) and \textcolor{textpurple}{a real, deployable system}. The key point to take from this workshop: building a first \lr{RAG} prototype with the code above may take an afternoon, but bringing it to real production level (data-driven parameter optimization, history management, and considerations of versioning/latency/incremental indexing) is exactly the part that distinguishes real engineering from an early demo.
\end{tcolorbox}

\section{Designing a Practical, Reproducible Pipeline for \lr{RAG}}

A real \lr{RAG} project should not be reduced to three lines of code for splitting text, building embeddings, and searching. A dependable pipeline must be versionable and traceable from start to finish. At the data-ingestion stage, every document should have a stable ID, source, ingestion time, version, language, access level, and processing status. Text extraction should be quality-checked; for example, record the number of characters, the ratio of empty text, the page count, and OCR errors. A document whose extraction is incomplete must not silently enter the production index.

At the chunking stage, chunk size is not the only important parameter. Paragraph boundaries, headings, tables, code, and in-text references can change a chunk's meaning. A very small chunk may lose the context it needs, and a very large chunk raises both the search cost and the chance of irrelevant text entering. Therefore size and overlap should be evaluated on a set of real queries, not a fixed, arbitrary value.

For each index version, the embedding model ID, chunking parameters, normalization method, index settings, and build time should be stored. At answering time too, the query ID, applied filters, IDs of retrieved chunks, scores, model version, and output citations are recorded; of course, the recording of sensitive data must follow privacy policy and data minimization.

\subsection{Quality Control Gates}

Before publishing each version, four independent gates should be run: a test of document ingestion and extraction correctness, a retrieval test with a labeled query set, a test of answer generation and citation correctness, and a security test including access control and prompt injection from retrieved content. Failure at any gate should block the release or at least be recorded as a formal warning.

\subsection{Version Management and Rollback}

The new index is best first built and evaluated in a shadow environment. After approval, traffic is moved to it gradually. Keeping the previous version enables quick rollback. Rollback criteria may be a drop in \lr{Recall@k}, an increase in the rate of unsupported answers, an increase in percentile latency, or an increase in access errors. This approach turns \lr{RAG} from a laboratory prototype into an engineered service.

\section*{Engineering Extension: The RAG Workshop from Prototype to Service}
\subsection*{The Execution Architecture and Component Boundaries}
Divide the pipeline into ingestion, processing and chunking, embedding, indexing, retrieval, reranking, generation, and citation. Each component should have a contractual input/output, a timeout, a retry policy, and structured logs. Ingestion should preferably be idempotent so that re-running a document creates no duplicate record.
\subsection*{Testing and Release}
Write unit tests for each component, integration tests for component interactions, and end-to-end tests for the full path. Test data should be synthetic and harmless, and secrets should not be logged. Gradual release, rollback capability, and comparing the new version against a baseline reduce the risk of change.
\begin{examplebox} In the project deliverable, besides code, hand over the architecture diagram, the configuration file, the evaluation set, the latency and cost report, the known limitations, and the reproduction command. \end{examplebox}

\section{The End-to-End RAG Workshop: From File to Service}
Implement this project in layers so that each component can be tested independently. The suggested structure:
\begin{latin}
\begin{lstlisting}[language=bash]
rag-project/
  app/
    ingestion.py
    extraction.py
    chunking.py
    indexing.py
    retrieval.py
    reranking.py
    generation.py
    api.py
  tests/
    test_chunking.py
    test_retrieval.py
    test_citations.py
  data/
  configs/
  Dockerfile
  compose.yaml
\end{lstlisting}
\end{latin}

\subsection{Document Extraction with Provenance Preserved}
For every chunk, keep at least the fields \lr{document\_id}, \lr{source\_uri}, \lr{page}, \lr{chunk\_id}, \lr{version}, and \lr{access\_scope}. PDF extraction may scramble column order, tables, or mixed Persian and English text; therefore several sample documents should be reviewed manually.

\subsection{A Swappable Pipeline}
Put extraction, Chunking, Embedding, Retrieval, and Reranking behind independent interfaces. This design makes it possible to compare two chunkers or two embedding models without rewriting the API. Configurations should be outside the code and versioned.

\subsection{API, Citation, and Testing}
The API should validate input, create a request ID, enforce the user's access, and return the answer together with a list of sources. Tests should cover citation correctness, no leakage between tenants, behavior when there is no result, database failure, and model timeout.

\subsection{Deployment and Event Logging}
In Docker, pin dependency versions and keep secrets separate from the Image. Logs should record the request ID, the index version, the number of retrieved chunks, the time of each stage, and errors; do not put confidential query and document text into logs without a retention and data-masking policy.
\part{Fine-tuning and Optimization}
\chapter{Fine-tuning Fundamentals and LoRA}

\begin{tcolorbox}[brutal={cyan!25}{cyan}{About This Chapter}{info-circle}]
In the ``What Is an \lr{LLM}'' chapter, we introduced supervised fine-tuning (\lr{SFT}) as the second of the three stages of training an \lr{LLM}. Now it is time to open up this stage with all its mathematical and engineering details, from the precise training objective to one of the most important innovations of recent years, which made fine-tuning giant models possible even for ordinary people: \textcolor{textpurple}{\lr{LoRA}} and the family of \lr{PEFT} methods (parameter-efficient fine-tuning).
\end{tcolorbox}

\section{Fundamentals of Fine-Tuning}

\subsection{The \lr{SFT} Training Objective, a Precise Formulation}

\begin{tcolorbox}[brutal={cyan!25}{cyan}{The Same Familiar Loss Function, with One Subtle but Vital Change}{info-circle}]
A reminder from the ``What Is an \lr{LLM}'' chapter and the prediction-heads chapter: the pretraining objective was \lr{Cross-Entropy} over \textcolor{textblue}{all} tokens of the sequence:
\[
\mathcal{L}_{\text{pretrain}} = -\sum_{t=1}^{T}\log P(w_t\mid w_{<t})
\]
In \lr{SFT}, the data are (instruction, response) pairs $=(\mathbf{x},\mathbf{y})$, and the loss is computed \textcolor{textblue}{only over the response tokens}; the instruction tokens are excluded (\lr{Masked}) from the loss computation:
\[
\mathcal{L}_{\text{SFT}} = -\sum_{t\in\text{response}}\log P(y_t\mid \mathbf{x}, y_{<t})
\]
\end{tcolorbox}

\begin{tcolorbox}[brutal={orange!30}{orange}{Why This Masking Is Vital}{exclamation-triangle}]
If the loss were also computed on the \textcolor{textorange}{instruction} tokens, the model would be encouraged to learn how to \textcolor{textorange}{predict instructions}, not how to \textcolor{textorange}{respond to them}, an objective completely unrelated to what we really want. Mathematically, this masking is exactly the same trick as the causal mask we saw in the \lr{Transformer} architecture chapter ($-\infty$ before \lr{Softmax} for irrelevant positions), but this time at the level of the \textcolor{textorange}{loss function}, not at the level of \lr{Attention}.
\end{tcolorbox}

\subsection{Data Quality: The \lr{LIMA} Principle}

\begin{tcolorbox}[brutal={red!20}{red}{A Counterintuitive and Very Important Finding}{exclamation-circle}]
Zhou et al. (2023), in a paper titled \lr{LIMA} (``Less Is More for Alignment''), showed that a pretrained large language model, fine-tuned on \textcolor{textred}{only 1000 examples} that were of very high quality and hand-picked, can achieve performance competitive with models fine-tuned on \textcolor{textred}{hundreds of thousands} of examples (of variable quality).
\end{tcolorbox}

\begin{tcolorbox}[brutal={cyan!25}{cyan}{The Superficial Alignment Hypothesis (\lr{Superficial Alignment Hypothesis})}{info-circle}]
The theoretical explanation of this finding: according to the authors' hypothesis, almost \textcolor{textpurple}{all} of a large language model's knowledge and ability is learned during \textcolor{textpurple}{pretraining} (over trillions of tokens, the ``What Is an \lr{LLM}'' chapter). The task of fine-tuning is not ``teaching new knowledge'' but merely \textcolor{textpurple}{teaching the correct format and style of interaction}: how to ``activate and present'' that preexisting knowledge in the form of a helpful answer in the right shape. If this hypothesis is correct, a small number of high-quality examples is entirely sufficient to convey this ``formatting pattern,'' exactly as we saw in the prompt engineering chapter that a few high-quality \lr{Few-shot} examples can strongly steer the model's behavior.
\end{tcolorbox}

\begin{tcolorbox}[brutal={lime!30}{lime}{The Practical Consequence of This Principle}{check}]
This finding shifted the focus of data engineering from \textcolor{textgreen}{``collect as much data as possible''} to \textcolor{textgreen}{``collect data of the highest possible quality, diversity, and accuracy,''} a paradigm shift that also directly affects the decisions of the synthetic data generation chapter (the previous chapter, the \lr{Self-Instruct/Evol-Instruct} discussion): generating a lot of low-quality data may even perform worse than generating a small amount of accurate data.
\end{tcolorbox}

\subsection{Training Configuration}

\begin{tcolorbox}[brutal={cyan!25}{cyan}{Key Differences from the Pretraining Configuration}{info-circle}]
A reminder from the first chapter of this series (the discussion of learning rate and hyperparameters): \lr{SFT} is usually done with a \textcolor{textblue}{much smaller learning rate} than pretraining (often 10 to 100 times smaller) and a \textcolor{textblue}{far smaller number of \lr{epoch}s} (usually 2 to 5 full passes over the data, not hundreds); the reason is exactly the risk of \textcolor{textblue}{catastrophic forgetting} that we examined in the \lr{RAG} foundations chapter: a large learning rate or long training on the relatively small, limited \lr{SFT} data can quickly destroy the broad knowledge that was so hard-won in pretraining.
\end{tcolorbox}

\subsection{Efficient Training Solutions}

\begin{plainbox}{blue!15}{blue}
\begin{itemize}
\item \textbf{Mixed precision training (\lr{Mixed Precision Training}):} using 16-bit floating-point numbers (instead of the standard 32-bit) for most of the computations, which roughly halves memory use and increases speed, while certain sensitive computations (such as accumulating gradients) are still done in 32-bit precision to avoid numerical instability (first chapter, the \lr{NaN} discussion).
\item \textbf{Gradient checkpointing (\lr{Gradient Checkpointing}):} instead of storing all the intermediate activations of every layer (which are needed for \lr{Backpropagation}, first chapter), only some checkpoints are stored and the rest are \textcolor{textblue}{recomputed} during backpropagation when needed; a direct trade of memory against extra computation.
\item \textbf{Gradient accumulation (\lr{Gradient Accumulation}):} to simulate a large batch size (first chapter) with limited \lr{GPU} memory, the gradients of several small batches are summed before a single weight update.
\end{itemize}
\end{plainbox}

\needspace{9\baselineskip}
\section{\lr{LoRA} (\lr{Low-Rank Adaptation})}

\begin{tcolorbox}[brutal={red!20}{red}{The Problem \lr{LoRA} Solves: The Astronomical Cost of Full Fine-Tuning}{exclamation-circle}]
A reminder from the ``What Is an \lr{LLM}'' chapter (\lr{Scaling Laws}): today's large language models have billions of parameters. \textcolor{textred}{Full} fine-tuning (updating \textcolor{textred}{all} of these parameters by gradient descent) requires memory to hold the gradients, the \lr{Adam} optimizer states (which, per the first chapter, need two extra numbers $m$ and $v$ per parameter), and the weights themselves, which together can raise the required memory to up to 4 times the raw size of the model. For a 70-billion-parameter model, this means hundreds of gigabytes of \lr{GPU} memory, out of reach of most individuals and even many organizations.
\end{tcolorbox}

\subsection{The Central Idea: The Low Intrinsic Rank Hypothesis}

\begin{tcolorbox}[brutal={cyan!25}{cyan}{A Deep Mathematical Insight}{info-circle}]
Hu et al. (2021, the original \lr{LoRA} paper), building on earlier research (Aghajanyan et al., 2020), proposed this hypothesis: although the original weight matrix $\mathbf{W}_0\in\mathbb{R}^{d\times k}$ of a large model is very high-dimensional, the \textcolor{textgreen}{change} that fine-tuning applies to it ($\Delta\mathbf{W}$) has, intrinsically, a \textcolor{textgreen}{very low matrix rank}; that is, it can be approximated very well by the product of two much smaller matrices.
\end{tcolorbox}

\subsection{The Complete Mathematical Formulation}

Instead of directly updating $\mathbf{W}_0$, we keep it fixed (frozen) and add a learnable side path:

\[
\mathbf{W}_0 + \Delta\mathbf{W} = \mathbf{W}_0 + \mathbf{B}\mathbf{A}
\]

where $\mathbf{B}\in\mathbb{R}^{d\times r}$ and $\mathbf{A}\in\mathbb{R}^{r\times k}$, with $r\ll\min(d,k)$ (a very small rank, usually between 4 and 64). The layer output, for input $\mathbf{x}$:

\[
\mathbf{h} = \mathbf{W}_0\mathbf{x} + \Delta\mathbf{W}\mathbf{x} = \mathbf{W}_0\mathbf{x} + \mathbf{B}\mathbf{A}\mathbf{x}
\]

\begin{tcolorbox}[brutal={yellow!40}{yellow}{Clever Initialization, a Recall from the First Chapter of This Series}{lightbulb}]
A reminder from the first chapter: weight initialization (\lr{Xavier/He}) plays a vital role in training stability. In \lr{LoRA}, $\mathbf{A}$ is initialized with a random Gaussian distribution (similar to \lr{Xavier/He}), but \textcolor{textblue}{$\mathbf{B}$ is initialized exactly with zero}; this means that at the start of training, $\Delta\mathbf{W}=\mathbf{B}\mathbf{A}=\mathbf{0}$ (since the product of any matrix with a zero matrix is zero), and the model starts exactly from the behavior of the pretrained base model, a completely stable starting point with no sudden disturbance.
\end{tcolorbox}

\subsection{The Precise Calculation of Parameter Savings}

For a linear layer with $d=k=4096$ (a common dimension in medium-sized models):

\[
\text{Full fine-tuning: } d\times k = 4096\times4096 = 16{,}777{,}216 \text{ parameters}
\]

\[
\text{\lr{LoRA} with } r=8\text{: } r\times(d+k) = 8\times(4096+4096) = 65{,}536 \text{ parameters}
\]

\begin{tcolorbox}[brutal={lime!30}{lime}{A Striking Reduction}{check}]
This means that \lr{LoRA}, for this one layer alone, trains only \textcolor{textgreen}{about 0.4\%} of the parameters of full fine-tuning, a \textcolor{textgreen}{256-fold reduction} in the number of learnable parameters (and, in the same proportion, in the memory needed for gradients and \lr{Adam} states). In practice, when this calculation is repeated over \textcolor{textgreen}{all} layers of a large model, often less than 1\% of the model's total parameters remain learnable.
\end{tcolorbox}

\subsection{Why There Is No Extra Cost at Inference Time}

\begin{tcolorbox}[brutal={cyan!25}{cyan}{A Very Clever Design Feature}{info-circle}]
After training ends, $\mathbf{B}\mathbf{A}$ can be computed and directly \textcolor{textpurple}{merged (\lr{Merge})} with $\mathbf{W}_0$: $\mathbf{W}_{\text{final}}=\mathbf{W}_0+\mathbf{B}\mathbf{A}$. The result is exactly an ordinary weight matrix with the same original dimensions, \textcolor{textpurple}{with no extra layer or extra computational cost at inference time}, unlike many other \lr{PEFT} methods (which we see below) that add a small but permanent computational cost to every forward pass.
\end{tcolorbox}

\needspace{9\baselineskip}
\section{Types of \lr{LoRA}}

\subsection{\lr{QLoRA}: Combining Quantization with \lr{LoRA}}

\begin{tcolorbox}[brutal={cyan!25}{cyan}{Reducing Memory from Two Directions Simultaneously}{info-circle}]
Dettmers et al. (2023) went a step further: why compress only $\Delta\mathbf{W}$ when $\mathbf{W}_0$ itself (the frozen base model) can also be compressed? \lr{QLoRA} compresses the base model into a \textcolor{textorange}{4-bit quantized} format (instead of the usual 16 or 32 bits), while the \lr{LoRA} adapters are still trained at higher (16-bit) precision.
\end{tcolorbox}

\textbf{A simple quantization formulation:} to compress a $32$-bit floating-point number into a $b$-bit integer:

\[
x_{\text{quant}} = \text{round}\left(\frac{x-x_{\min}}{x_{\max}-x_{\min}}\times(2^b-1)\right)
\]

which, at use time, is mapped back to an approximation of the original value with the inverse of the same formula (\lr{Dequantization}), with some rounding error that is unavoidable but usually tolerable.

\begin{tcolorbox}[brutal={lime!30}{lime}{The Practical Impact of \lr{QLoRA}}{check}]
This combination made it possible to fine-tune models with tens of billions of parameters on \textcolor{textgreen}{a single} ordinary consumer \lr{GPU}, an achievement that before \lr{QLoRA} was possible only with specialized multi-\lr{GPU} clusters.
\end{tcolorbox}

\subsection{\lr{DoRA}: Decomposing Weights into Magnitude and Direction}

\begin{tcolorbox}[brutal={yellow!40}{yellow}{A Subtler Geometric Insight}{lightbulb}]
\lr{DoRA} (2024) decomposes each weight vector into two components: \textcolor{textblue}{magnitude (\lr{Magnitude})} and \textcolor{textblue}{direction (\lr{Direction})}, similar to decomposing a vector into its length and angle in polar coordinate geometry: $\mathbf{W}=m\cdot\dfrac{\mathbf{V}}{\|\mathbf{V}\|}$. Then \lr{LoRA} is applied only to the \textcolor{textblue}{direction}, while the magnitude remains independently and fully tunable. Research has shown that this separation brings the learning pattern closer to that of full fine-tuning and often gives better accuracy than standard \lr{LoRA}, at almost the same parameter cost.
\end{tcolorbox}

\subsection{\lr{LoRA+} and \lr{AdaLoRA}}

\begin{plainbox}{orange!15}{orange}
\begin{itemize}
\item \textbf{\lr{LoRA+} (2024):} a simple but effective observation: since $\mathbf{A}$ and $\mathbf{B}$ have asymmetric roles ($\mathbf{A}$ starts random, $\mathbf{B}$ from zero), using a \textcolor{textorange}{different learning rate} for each (a larger rate for $\mathbf{B}$) noticeably accelerates convergence.
\item \textbf{\lr{AdaLoRA} (2023):} instead of assigning the same rank $r$ to all layers, rank is distributed \textcolor{textorange}{adaptively and dynamically} among layers; layers that are more important for the specific task (measured by a criterion similar to the importance of the matrix's singular values) receive a larger rank budget.
\end{itemize}
\end{plainbox}

\needspace{9\baselineskip}
\section{Other \lr{PEFT} Methods}

\subsection{Prompt Tuning}

\begin{tcolorbox}[brutal={cyan!25}{cyan}{Learning a Continuous, Not Discrete, ``Prompt''}{info-circle}]
Lester et al. (2021): instead of changing \textcolor{textpurple}{any} parameter of the main model, only a small sequence of continuous, learnable vectors (a ``soft prompt'') is prepended to the input embedding vectors (embeddings chapter). Unlike ordinary text prompts (prompt engineering chapter), which are built from real vocabulary tokens, these vectors have \textcolor{textpurple}{no word equivalent in natural language}; they are merely directions in the embedding space optimized by gradient descent to steer the model's behavior toward the desired task.
\end{tcolorbox}

\subsection{Prefix Tuning}

\begin{tcolorbox}[brutal={yellow!40}{yellow}{Extending Prompt Tuning into the Depth of the Network}{lightbulb}]
Li and Liang (2021): a generalization of \lr{Prompt Tuning}; instead of adding learnable vectors only to the input layer, separate prefix vectors are added to the \textcolor{textblue}{\lr{Key} and \lr{Value}} vectors (a reminder from the \lr{Transformer} architecture chapter) in \textcolor{textblue}{every} \lr{Attention} layer, which influences the model's behavior more deeply than manipulating the input alone.
\end{tcolorbox}

\subsection{Adapter Layers}

\begin{tcolorbox}[brutal={cyan!25}{cyan}{Adding New Small Modules Rather Than Changing Existing Ones}{info-circle}]
Houlsby et al. (2019), one of the first \lr{PEFT} methods: between the existing layers of the \lr{Transformer} (the \lr{Transformer} architecture chapter), a \textcolor{textpurple}{small bottleneck module} (dimension reduction, nonlinearity, dimension expansion; exactly a small \lr{MLP} with a bottleneck architecture, per the first chapter) is inserted, and only these new modules are trained while the rest of the model stays frozen.
\end{tcolorbox}

\begin{tcolorbox}[brutal={orange!30}{orange}{An Important Difference from \lr{LoRA}}{exclamation-triangle}]
Unlike \lr{LoRA}, which can be merged after training (with no added inference cost), adapter layers \textcolor{textorange}{permanently} remain part of the network's forward path; that is, they always add a small but permanent computational cost and latency to every pass.
\end{tcolorbox}

\subsection{\lr{IA3}: Scaling Activations}

\begin{tcolorbox}[brutal={lime!30}{lime}{The Most Minimal \lr{PEFT} Method in Terms of Parameter Count}{check}]
Liu et al. (2022): instead of learning any kind of matrix or prefix vector, \lr{IA3} learns only a few \textcolor{textgreen}{simple scaling vectors} (one factor per channel of the \lr{Key}, \lr{Value}, and \lr{FFN} intermediate-layer activations), even lighter than \lr{LoRA}, with the fewest parameters possible among all methods in this section, though usually with less flexibility for very complex tasks.
\end{tcolorbox}

\subsection{A Final Comparison Table of \lr{PEFT} Methods}

{\small\setlength{\tabcolsep}{4pt}\arrayrulecolor{ink}\setlength{\arrayrulewidth}{1pt}\rowcolors{2}{cream}{white}
\begin{longtable}{|p{\dimexpr 0.1702\linewidth-2\tabcolsep-\arrayrulewidth\relax}|p{\dimexpr 0.2952\linewidth-2\tabcolsep-\arrayrulewidth\relax}|p{\dimexpr 0.2800\linewidth-2\tabcolsep-\arrayrulewidth\relax}|p{\dimexpr 0.2014\linewidth-2\tabcolsep-\arrayrulewidth\relax}|}
\hline
\rowcolor{ink}\textcolor{paper}{\textbf{Method}} & \textcolor{paper}{\textbf{What is learned}} & \textcolor{paper}{\textbf{Mergeable (no inference cost)?}} & \textcolor{paper}{\textbf{Approximate parameter ratio}} \\ \hline
\endfirsthead
\hline
\rowcolor{ink}\textcolor{paper}{\textbf{Method}} & \textcolor{paper}{\textbf{What is learned}} & \textcolor{paper}{\textbf{Mergeable (no inference cost)?}} & \textcolor{paper}{\textbf{Approximate parameter ratio}} \\ \hline
\endhead
Full fine-tuning & All weights & --- & 100\% \\ \hline
\lr{LoRA} & Low-rank matrices $\mathbf{A},\mathbf{B}$ & Yes & $\sim$0.1\%--1\% \\ \hline
\lr{QLoRA} & \lr{LoRA} + a quantized base model & Yes (after \lr{dequant}) & $\sim$0.1\%--1\% (+ reduced base-model memory) \\ \hline
\lr{Prompt Tuning} & A few input vectors & No & $\sim$0.01\% \\ \hline
\lr{Prefix Tuning} & Per-layer \lr{K/V} prefix vectors & No & $\sim$0.1\% \\ \hline
\lr{Adapter Layers} & New bottleneck modules & No & $\sim$2\%--4\% \\ \hline
\lr{IA3} & Scaling vectors & Yes & $\sim$0.01\% \\ \hline
\end{longtable}
}

\needspace{6\baselineskip}
\section{Chapter Summary}

\begin{tcolorbox}[brutal={lime!30}{lime}{A Final Look}{check}]
This chapter showed that fine-tuning is no longer necessarily an astronomically costly process reserved for very large organizations. With the \lr{LIMA} hypothesis (which prefers data quality over quantity) and the family of \lr{PEFT} methods (which began with the low-intrinsic-rank hypothesis of \lr{LoRA}), one can today effectively adapt a large language model to a specialized task with thousands of examples (not millions) and on limited hardware (not huge \lr{GPU} clusters), a democratization that has directly contributed to the explosive growth of specialized \lr{LLM} applications in recent years.
\end{tcolorbox}

\section{A Protocol for Choosing among \lr{Prompting}, \lr{RAG}, and Fine-Tuning}

The choice of model-improvement method should be based on the source of the error. If the model does not carry out the instruction correctly but has the necessary knowledge, first examine the instruction design and the output format. If the answer depends on fresh or proprietary information, adding an authoritative source and retrieval is usually more appropriate than retraining. If, on a stable, frequently repeated task, the model consistently fails to respect a behavioral pattern or specialized format, fine-tuning may be justified. In practice these methods are not absolute rivals and may be combined in one architecture.

\subsection{Building a Fine-Tuning Dataset}

Each example should specify the input, the desired output, the data provenance, the license for use, and the instruction version. Duplicate or near-duplicate data must be identified; otherwise a random split can put similar examples in both training and test sets, making the evaluation optimistic. The test set should be set aside from the start and not used in repeated training decisions. For sensitive tasks, a separate challenge set containing ambiguous, boundary, and adversarial inputs is needed.

\subsection{Experiment Design and the Stopping Criterion}

The baseline should be measured before training. Then the base model, the fine-tuned model, and, if possible, a \lr{RAG}-based version should be compared on the same dataset. The metrics should fit the product goal; for classification, accuracy, recall, precision, and the \lr{F1} score can be used, but for free generation, structured human evaluation, factual correctness, instruction following, and a proper refusal rate also matter. A small difference in means, without a confidence interval or error analysis, is not necessarily a sign of real improvement.

\subsection{Operational Risks}

Fine-tuning may cause catastrophic forgetting, overfitting, learning of data biases, and unintended leakage of information. To reduce risk, data should be audited, sensitive examples removed or anonymized, the learning rate and number of steps chosen conservatively, and the model's behavior on general abilities also tested. The weight version, the training configuration, the data hash, and the evaluation report should be kept together so that the result is reproducible.

\section*{Engineering Extension: Choosing a Fine-Tuning Method}
\subsection*{When Is Fine-Tuning Necessary?}
If the problem is a shortage of up-to-date knowledge or private documents, RAG is usually a more suitable path than changing weights. If a stable behavior, answer format, style, or recurring skill needs to change, fine-tuning can be useful. Before that, examine data quality, the prompt, tools, and the evaluation criterion; fine-tuning is not an automatic solution for weak data.
\subsection*{LoRA and Experiment Control}
In LoRA, instead of updating all the weights of a matrix, a low-rank update is added to the base weight. The rank, injection site, scaling factor, dropout, and choice of layers affect quality and cost. The base weight version, tokenizer, data, seed, and optimizer settings should be recorded so that the adapter is reproducible.
\begin{keybox} A fair comparison means a fixed baseline, separate data, a predetermined metric, and a report of training and inference cost; merely improving on a few showcase examples is not enough. \end{keybox}

\section{Data Engineering and Stable Training in Fine-Tuning}
\subsection{Conversation Format and the Loss Mask}
A conversation example should preserve role boundaries, message ends, and tools according to the model's format. In SFT the loss is usually computed over the target response; the mask must therefore separate instruction and context tokens from the target part. A masking error can cause the model to learn the user's text as the assistant's reply.

\subsection{Packing and Sequence Length}
Packing fits several examples into one training sequence and raises GPU efficiency, but sample boundaries and the attention mask must be right so that examples do not unintentionally leak into each other. Choose the sequence length according to the real distribution of inputs; excess padding wastes computation.

\subsection{Choosing Rank and Alpha in LoRA}
Rank determines the capacity of the update subspace; increasing it does not necessarily improve quality and may raise cost. Choose Rank and Alpha with controlled experiments, several reasonable values, and a fixed validation set. Also, the placement of LoRA in the Attention and MLP layers should be documented.

\subsection{Multi-GPU Training and Forgetting Evaluation}
In distributed training, one must choose among Data Parallelism, FSDP, and model-partitioning methods based on memory and communication. After training, besides the target task, re-measure a set of the model's earlier abilities. A drop in general tasks or other languages is a possible sign of Catastrophic Forgetting; remedies such as mixed data, a conservative learning rate, and early stopping should be tested.

\chapter{Knowledge Distillation and Model Compression}

\begin{tcolorbox}[brutal={cyan!25}{cyan}{About This Chapter}{info-circle}]
In the previous chapter, we saw \lr{LoRA} and the \lr{PEFT} family, solutions for \textcolor{textpurple}{cheaper training} of a large model. But a completely different question remains: after training, how do we shrink and speed up a large model so it can \textcolor{textpurple}{run} on limited hardware (a mobile phone, a laptop, or a server with limited memory)? This chapter examines three main approaches to model compression, knowledge distillation, quantization, and pruning, with complete mathematics.
\end{tcolorbox}

\section{Knowledge Distillation}

\subsection{The Teacher-Student Architecture}

\begin{tcolorbox}[brutal={cyan!25}{cyan}{The Main Idea: Transferring ``Dark Knowledge''}{info-circle}]
Hinton, Vinyals, and Dean (2015) asked: instead of training a small model (the ``student'') directly on hard labels (such as ``this image is a cat,'' exactly the \lr{One-hot} vector we examined in the embeddings chapter), why not train it to \textcolor{textblue}{imitate the full probability distribution} of a large, pretrained model (the ``teacher'')?
\end{tcolorbox}

\subsection{Why the Full Distribution Carries More Information Than a Hard Label}

\begin{tcolorbox}[brutal={red!20}{red}{The Concept of ``Dark Knowledge'' (\lr{Dark Knowledge})}{exclamation-circle}]
A reminder from the prediction-heads chapter: the output of the language modeling head is a complete \lr{Softmax} distribution over all possible options, not just one label. Suppose that, for classifying an image, the teacher produces this distribution: $P(\text{cat})=0.7$, $P(\text{dog})=0.25$, $P(\text{car})=0.05$. The hard label says only ``cat,'' but the full distribution says \textcolor{textred}{far more}: ``this also resembles a dog, but does not resemble a car at all.'' This subtle information about the \textcolor{textred}{relative similarities among classes} is called ``dark knowledge,'' knowledge that the teacher implicitly acquired during its long training but that is lost in the final hard label.
\end{tcolorbox}

\subsection{The Complete Formulation: Softening with Temperature}

\begin{tcolorbox}[brutal={yellow!40}{yellow}{A Direct Recall from the Decoding Chapter}{lightbulb}]
A reminder from the decoding chapter: the \lr{Softmax} temperature, $P_T(k)=\exp(z_k/T)/\sum_j\exp(z_j/T)$, makes the distribution softer (flatter), a proof we carried out fully with entropy in that chapter's appendix. In knowledge distillation, we use this same precise tool: both the teacher's logits and the student's logits are softened with a temperature $T>1$ (usually between 2 and 10) so that the subtle differences among non-top options (dark knowledge) become more observable and learnable.
\end{tcolorbox}

\textbf{The complete distillation loss function:}

\[
\mathcal{L}_{\text{distill}} = \alpha\cdot\mathcal{L}_{\text{CE}}(y,\; p_{\text{student}}) + (1-\alpha)\cdot T^2\cdot D_{\text{KL}}\big(p_{\text{teacher}}^T \,\|\, p_{\text{student}}^T\big)
\]

where the first term (weight $\alpha$) is the ordinary \lr{Cross-Entropy} against the true label $y$ (per the first chapter of this series), and the second term is the \textbf{Kullback-Leibler divergence (\lr{KL Divergence})} between the softened distributions of the teacher and student:

\[
D_{\text{KL}}(p\|q) = \sum_k p_k\log\frac{p_k}{q_k}
\]

\begin{tcolorbox}[brutal={cyan!25}{cyan}{Why the $T^2$ Factor Is Necessary}{info-circle}]
When temperature $T$ increases, the gradient of the loss with respect to the raw logits naturally shrinks by a factor of $1/T^2$ (a direct result of the chain rule applied to the \lr{Softmax} formula with temperature, first chapter). Multiplying by $T^2$ \textcolor{textpurple}{compensates} for this shrinkage so that the relative magnitude of this term's gradient stays approximately constant regardless of the choice of $T$, a precise mathematical correction whose proof is given in this chapter's appendix.
\end{tcolorbox}

\subsection{Three Kinds of Distillation}

\begin{plainbox}{blue!15}{blue}
\begin{itemize}
\item \textbf{Response-based distillation (\lr{Response-Based}):} what we saw above; only the final output distributions of teacher and student are compared.
\item \textbf{Feature-based distillation (\lr{Feature-Based}):} besides the final output, the \textcolor{textblue}{intermediate} hidden vectors (per the \lr{Transformer} architecture chapter, the output of each layer) are also compared between teacher and student, usually with Euclidean distance or cosine similarity (embeddings chapter), so that the student imitates not just the final answer but, to some extent, the teacher's \textcolor{textblue}{intermediate thought process} as well.
\item \textbf{Relation-based distillation (\lr{Relation-Based}):} instead of directly comparing vectors, the \textcolor{textblue}{relations among} different samples (for example the pairwise similarity matrix among several samples in a batch) are compared between teacher and student, preserving the relative structure of the teacher's representation space, not just absolute values.
\end{itemize}
\end{plainbox}

\needspace{9\baselineskip}
\section{A Comprehensive Comparison of Compression Methods}

\subsection{Quantization}

\begin{tcolorbox}[brutal={cyan!25}{cyan}{A Recall and Deepening from the Previous Chapter}{info-circle}]
In the previous chapter, we saw the basic linear quantization formula for \lr{QLoRA}. Now we complete the concept: quantization reduces the numerical precision of the model's weights (usually from 16- or 32-bit floating point) to representations with \textcolor{textgreen}{fewer bits} (8, 4, or even 2 bits).
\end{tcolorbox}

\textbf{Two main timing approaches:}

\begin{plainbox}{lime!20}{lime}
\begin{itemize}
\item \textbf{Post-training quantization (\lr{Post-Training Quantization}, or \lr{PTQ}):} the model is first fully trained at high precision, then the final weights are compressed \textcolor{textgreen}{after} training; fast and simple, but may cause noticeable accuracy loss (especially at very low bit widths).
\item \textbf{Quantization-aware training (\lr{Quantization-Aware Training}, or \lr{QAT}):} the model is trained from \textcolor{textgreen}{the very start} of training (or in an extra fine-tuning stage), simulating the effect of quantization in the forward pass; the model ``learns'' to cope with the low-precision constraint, which usually yields better final quality than \lr{PTQ} but at higher training cost.
\end{itemize}
\end{plainbox}

\begin{tcolorbox}[brutal={orange!30}{orange}{Quantization Granularity: Global versus Per-Channel}{exclamation-triangle}]
Another important decision: should a \textcolor{textorange}{single} quantization scale be used for the whole weight matrix (global/\lr{Per-Tensor}), or should each \textcolor{textorange}{column/channel} of the matrix have its own separate scale (per-channel/\lr{Per-Channel})? Because the distribution of values can differ greatly among channels, per-channel quantization usually preserves far better accuracy, although it needs a little extra memory (to store several scales, not just one).
\end{tcolorbox}

\subsection{Pruning}

\begin{tcolorbox}[brutal={cyan!25}{cyan}{The Main Idea: Removing Unnecessary Components}{info-circle}]
A reminder from the \lr{Transformer} architecture chapter (the ``\lr{Are Sixteen Heads Really Better than One?}'' discussion): many of the parameters of a large model have considerable redundancy. Pruning explicitly \textcolor{textblue}{removes} these unnecessary parameters.
\end{tcolorbox}

\textbf{Unstructured pruning (\lr{Unstructured Pruning}):}

\[
w_{ij}' = \begin{cases}w_{ij} & |w_{ij}|>\tau\\0 & |w_{ij}|\leq\tau\end{cases}
\]

\begin{tcolorbox}[brutal={red!20}{red}{An Important Practical Limitation}{exclamation-circle}]
This method zeroes individual weights (based on criteria such as absolute magnitude, per the formula above) in a \textcolor{textred}{scattered, irregular} way; the result is a \textcolor{textred}{sparse (\lr{Sparse})} matrix (a reminder from the advanced retrieval methods chapter, the \lr{SPLADE} discussion). The problem: standard hardware (an ordinary \lr{GPU}) is optimized for \textcolor{textred}{dense} matrix multiplication; a sparse matrix with an irregular pattern, without specialized hardware or libraries, gives no real speedup in practice (the zero weights still occupy space and are still computed, unless a specialized storage format is used).
\end{tcolorbox}

\textbf{Structured pruning (\lr{Structured Pruning}):}

\begin{tcolorbox}[brutal={lime!30}{lime}{A More Practical Solution}{check}]
Instead of removing scattered individual weights, \textcolor{textgreen}{complete, structured units} are removed: a complete neuron, a complete channel, a \textcolor{textgreen}{complete \lr{Attention} head} (exactly the finding of the \lr{Transformer} architecture chapter that showed many heads are removable), or even a \textcolor{textgreen}{complete layer}. The result is a \textcolor{textgreen}{dense but smaller} weight matrix, which runs faster directly, with no need for specialized hardware, on any standard \lr{GPU}.
\end{tcolorbox}

\begin{tcolorbox}[brutal={cyan!25}{cyan}{Criteria for Choosing Units to Prune}{info-circle}]
Beyond the simple criterion of absolute weight magnitude, more advanced criteria are also common: \textcolor{textpurple}{gradient-based pruning} (removing the units whose change has the least effect on the loss function, measured with a first- or second-order approximation from the Taylor expansion of the loss), and \textcolor{textpurple}{movement pruning (\lr{Movement Pruning})}, which, instead of the absolute weight magnitude at one moment, tracks weight changes \textcolor{textpurple}{during} the fine-tuning process; weights that consistently move toward zero are better candidates for removal, even if their current magnitude is not yet small.
\end{tcolorbox}

\subsection{Which Method, When?}

\begin{tcolorbox}[brutal={cyan!25}{cyan}{A Decision Framework Based on the Main Constraint}{info-circle}]
Choosing the best compression method depends on \textcolor{textblue}{which resource} is truly the limiting one.
\end{tcolorbox}

{\small\setlength{\tabcolsep}{4pt}\arrayrulecolor{ink}\setlength{\arrayrulewidth}{1pt}\rowcolors{2}{cream}{white}
\begin{longtable}{|p{\dimexpr 0.3345\linewidth-2\tabcolsep-\arrayrulewidth\relax}|p{\dimexpr 0.2574\linewidth-2\tabcolsep-\arrayrulewidth\relax}|p{\dimexpr 0.3552\linewidth-2\tabcolsep-\arrayrulewidth\relax}|}
\hline
\rowcolor{ink}\textcolor{paper}{\textbf{Main constraint}} & \textcolor{paper}{\textbf{Suggested solution}} & \textcolor{paper}{\textbf{Reason}} \\ \hline
\endfirsthead
\hline
\rowcolor{ink}\textcolor{paper}{\textbf{Main constraint}} & \textcolor{paper}{\textbf{Suggested solution}} & \textcolor{paper}{\textbf{Reason}} \\ \hline
\endhead
Memory (model size on disk/\lr{RAM}) & Quantization & The largest size reduction with the least relative quality loss \\ \hline
Computational latency (inference speed) & Structured pruning & A real reduction in the number of multiply-add operations \\ \hline
Deployment cost on very limited hardware (mobile/edge) & Knowledge distillation & A completely new, small architecture designed from the ground up for the target constraint \\ \hline
The best possible result, without severe engineering-time limits & Combining all three & Distillation for the base architecture + quantization for final compression \\ \hline
\end{longtable}
}

\begin{tcolorbox}[brutal={lime!30}{lime}{An Important Practical Note: These Methods Are Not Mutually Exclusive}{check}]
In practice, the most advanced deployment systems often combine \textcolor{textgreen}{all three} techniques: first a smaller student model is built with knowledge distillation, then that small model is made more compact with structured pruning, and finally the remaining weights are compressed to the smallest possible size with quantization, exactly like the combinatorial philosophy we saw many times in the retrieval optimization chapter (combining several complementary techniques such as \lr{Hybrid Retrieval}).
\end{tcolorbox}

\subsection{Model Compression in Practice}

\noindent\hyperref[code:example-22]{Code appendix, listing 22}\par

\begin{tcolorbox}[brutal={yellow!40}{yellow}{Common Industry Tools}{lightbulb}]
For deployment on limited hardware (such as local execution on a laptop), the \textcolor{textblue}{\lr{GGUF}} format (together with the \lr{llama.cpp} library) is a common standard for quantized models. For optimizing inference speed at production scale, the \textcolor{textblue}{\lr{ONNX}} format enables optimized execution on a wide range of hardware (\lr{CPU}, \lr{GPU}, specialized accelerators).
\end{tcolorbox}

\needspace{6\baselineskip}
\section{Chapter Summary}

\begin{tcolorbox}[brutal={lime!30}{lime}{A Final Look}{check}]
If the previous chapter (\lr{LoRA/PEFT}) answered the question ``how do we \textcolor{textpurple}{train} a large model more cheaply,'' this chapter answered the complementary question ``how do we \textcolor{textpurple}{run} a large model more cheaply.'' Knowledge distillation (changing the architecture), quantization (reducing numerical precision), and pruning (removing unnecessary components) are three independent yet combinable axes for reaching this goal, and together with the previous chapter's \lr{LoRA} they form a complete set of tools for democratizing access to large language models beyond organizations with unlimited computational resources.
\end{tcolorbox}

\section{An Evaluation Framework for Compression and Distillation}

Compression is successful when the cost reduction is not accompanied by a disproportionate quality loss. Therefore, comparing models should cover quality, latency, memory, throughput, and serving cost simultaneously. Parameter count alone is not a sufficient criterion; two models with similar parameter counts may behave differently in execution because of architecture, numerical precision, context length, and hardware.

\subsection{The Test Matrix}

For each compressed model, at least these axes should be measured: quality on the target tasks, stability on long inputs, language quality and output format, tool error rate, peak memory, time to first token, total response time, and throughput under concurrent load. The test must be done on the target hardware; the results from one graphics card cannot be generalized to another processor or accelerator without measurement.

\subsection{Choosing the Method}

Quantization is usually suited to reducing memory and increasing deployment speed, but it may cause greater loss in sensitive layers or tasks. Pruning removes low-importance structures, but its real benefit depends on hardware and runtime library support. Knowledge distillation can transfer the behavior of a large model to a small one, but the quality of the student depends on the coverage of the distillation data and the quality of the teacher's outputs. Combining these methods is also possible, but the effect of each stage should be measured separately so the source of quality loss stays identifiable.

\subsection{An Economic Decision Criterion}

Total cost of ownership can be measured as the sum of hardware, energy, maintenance, latency, and product error costs. A smaller model, if it leads to more incorrect answers or the need for human review, may not be cheaper overall. The final decision should be based on the cost per accepted output, not merely the cost per token.

\section*{Engineering Extension: Distillation and Compression in Products}
\subsection*{Trade-offs Among Quality, Size, and Latency}
Quantization, pruning, and distillation are different methods and do not have the same effect. Knowledge distillation transfers the behavior of a large model to a smaller one; pruning removes low-impact structure or weights; quantization reduces the precision of numerical representation. The choice of method depends on the target hardware, the type of operations, the sensitivity of the task, and the accuracy constraint.
\subsection*{Evaluating Quality Loss}
An overall average can hide severe degradation in a subgroup. Break the evaluation down by language, input length, difficulty, rare class, and error scenario. Besides quality, measure memory use, load time, throughput, and energy.
\begin{notebox} A compressed model is successful when, in the target environment and by the real product metrics, it reduces total cost with an acceptable quality loss; a smaller file alone is not success. \end{notebox}

\section{Practical Quantization and Choosing Numerical Precision}
\subsection{PTQ versus QAT}
In PTQ, the trained model is quantized after training ends; in QAT, the effect of quantization is simulated during training or fine-tuning. PTQ is simpler and cheaper, but may lose more quality in sensitive models or layers. QAT can reduce the loss, but requires data and training compute.

\subsection{Quantization Error}
In uniform quantization, the real value is mapped to a discrete grid with a scale and a zero point:
\[
q=\operatorname{clip}\left(\operatorname{round}(x/s)+z,q_{\min},q_{\max}\right).
\]
The error $e=\hat{x}-x$ depends on the weight and activation distribution, the choice of range, scaling, and the calibration method. The mean error alone is not enough; the effect of the error on the task output must also be measured.

\subsection{INT8 and INT4: Memory versus Quality}
Reducing weight bits reduces the raw weight memory, but activation memory, the KV Cache, scale overhead, and runtime buffers still exist. Capacity estimation should therefore consider the entire inference memory, not just the weight file size.

\subsection{GPTQ, AWQ, and SmoothQuant}
These methods use different strategies to reduce quantization error: GPTQ reduces weight error using the layer's statistical information; AWQ relies on the importance of activation channels to protect sensitive weights; SmoothQuant shifts part of the difficulty of activation quantization between weights and activations through rescaling. The choice should be weighed against kernel support and the target hardware.

\subsection{A Hardware Decision Matrix}
For each option, measure task quality, Peak and P95 latency, Throughput, GPU memory, energy consumption, and kernel compatibility. An INT4 model that lacks a suitable kernel on the target hardware may be slower than a BF16 model.
\part{Agentic AI}
\chapter{Agentic AI}

\begin{tcolorbox}[brutal={cyan!25}{cyan}{About This Chapter}{info-circle}]
In all the previous chapters, we saw the \lr{LLM} mainly as a \textcolor{textpurple}{single-step} function: a prompt goes in, an answer comes out. But today's most serious uses of \lr{LLM}s, from programming assistants to automated research systems, follow a completely different pattern: the model, in an \textcolor{textpurple}{iterative loop}, decides, acts, sees the result, and decides again. This chapter is the gateway into this new world, \textcolor{textpurple}{agentic AI (\lr{Agentic AI})}: first precise definitions, then the general architecture, and finally the emerging standard that unifies this world.
\end{tcolorbox}

\section{An Introduction to Agentic AI: Distinguishing Three Concepts}

\begin{tcolorbox}[brutal={orange!30}{orange}{A Common Confusion in Industry}{exclamation-triangle}]
The terms ``generative AI,'' ``AI agent,'' and ``agentic AI'' are often used interchangeably, and incorrectly. But these three represent \textcolor{textorange}{completely distinct} levels of autonomy and architectural complexity, a distinction that is vital for the correct design of any system.
\end{tcolorbox}

\subsection{Generative AI}

\begin{tcolorbox}[brutal={cyan!25}{cyan}{The Most Basic Level: A Function with No Memory or Action}{info-circle}]
Exactly what we have built throughout this series so far: a function $P(y|x;\theta)$ (the prediction-heads chapter) that is called once, produces one output, and is done. No memory of earlier calls, no ability to \textcolor{textblue}{act} in the outside world (only generating text/images), and no multi-step decision loop.
\end{tcolorbox}

\subsection{The AI Agent}

\begin{tcolorbox}[brutal={cyan!25}{cyan}{Adding the Ability to Act and Receive Feedback from the Environment}{info-circle}]
An \textcolor{textblue}{agent} places an \lr{LLM} in a \textcolor{textblue}{decide-act-observe loop}: the model decides to call a tool (\lr{Tool}) (next chapter, in full detail), \textcolor{textblue}{observes} the result of executing that tool (feedback from the environment), and, based on this observation, makes the next decision; exactly the pattern we previewed in the prompt engineering chapter with \lr{Self-Ask} (decomposition into sub-questions + the possibility of attaching an external tool).
\end{tcolorbox}

\subsection{Agentic AI}

\begin{tcolorbox}[brutal={lime!30}{lime}{The Highest Level of Autonomy}{check}]
\textcolor{textgreen}{Agentic AI} goes a step further: not just a simple decide-act loop, but a system with \textcolor{textgreen}{explicit multi-step planning} (prompt engineering chapter, \lr{Tree of Thoughts} and \lr{Plan-and-Solve}), \textcolor{textgreen}{self-correction and reflection} (retrieval optimization chapter, the \lr{Self-RAG} pattern), and often \textcolor{textgreen}{coordination among several separate agents} (which we see in full detail in Chapters 20 and 21 of this series), a system that can pursue complex, long-term goals step by step with considerable independence from human intervention.
\end{tcolorbox}

\subsection{The Complete Distinction Table}

{\small\setlength{\tabcolsep}{4pt}\arrayrulecolor{ink}\setlength{\arrayrulewidth}{1pt}\rowcolors{2}{cream}{white}
\begin{longtable}{|p{\dimexpr 0.2135\linewidth-2\tabcolsep-\arrayrulewidth\relax}|p{\dimexpr 0.1800\linewidth-2\tabcolsep-\arrayrulewidth\relax}|p{\dimexpr 0.2000\linewidth-2\tabcolsep-\arrayrulewidth\relax}|p{\dimexpr 0.2000\linewidth-2\tabcolsep-\arrayrulewidth\relax}|p{\dimexpr 0.1530\linewidth-2\tabcolsep-\arrayrulewidth\relax}|}
\hline
\rowcolor{ink}\textcolor{paper}{\textbf{Feature}} & \textcolor{paper}{\textbf{\lr{Generative AI}}} & \textcolor{paper}{\textbf{\lr{AI Agent}}} & \textcolor{paper}{\textbf{\lr{Agentic AI}}} \\ \hline
\endfirsthead
\hline
\rowcolor{ink}\textcolor{paper}{\textbf{Feature}} & \textcolor{paper}{\textbf{\lr{Generative AI}}} & \textcolor{paper}{\textbf{\lr{AI Agent}}} & \textcolor{paper}{\textbf{\lr{Agentic AI}}} \\ \hline
\endhead
Invocation & Single-step & Iterative loop & Multi-step planning \\ \hline
Interaction with the environment & No & Yes (through tools) & Yes, with feedback and correction \\ \hline
Memory across steps & No & Limited (within one session) & Extensive (working + long-term, Chapter 22) \\ \hline
Number of agents & 1 & 1 & Usually multiple (Chapters 20--21) \\ \hline
Example & A directly answering chatbot & A web-search assistant & An automated multi-step research system \\ \hline
\end{longtable}
}

\needspace{9\baselineskip}
\section{The General Architecture of an Agent: Three Main Pillars}

\begin{tcolorbox}[brutal={cyan!25}{cyan}{The Industry-Standard Framework}{info-circle}]
Regardless of the specific implementation, almost every AI agent is built around three main architectural components.
\end{tcolorbox}

\begin{plainbox}{lime!20}{lime}
\begin{itemize}
\item \textbf{Planning (\lr{Planning}):} decomposing an overall goal into executable steps, exactly the techniques we built with full mathematics in the prompt engineering chapter (\lr{Plan-and-Solve}, \lr{Tree of Thoughts}), but this time in the service of deciding on \textcolor{textgreen}{real actions in the outside world}, not merely generating text.
\item \textbf{Memory (\lr{Memory}):} what the agent ``remembers,'' from short-term working memory (the content of the current context window) to long-term memory that persists across sessions (the full subject of Chapter 22 of this series).
\item \textbf{Tool use (\lr{Tool Use}):} the ability to call external functions, search the web, run code, query a database (the vector databases chapter), or any other \lr{API} (the full subject of the next chapter of this series).
\end{itemize}
\end{plainbox}

\begin{tcolorbox}[brutal={yellow!40}{yellow}{A Useful Mathematical Formulation: The Agent as a Decision Process}{lightbulb}]
An agent's cycle can be formulated in the language of reinforcement learning (the prediction-heads chapter, the \lr{Value Head} discussion): at each step $t$, the agent observes a \textcolor{textblue}{state} $s_t$ (containing the conversation history, the earlier tool results, and the retrieved memory), chooses an \textcolor{textblue}{action} $a_t$ (calling a particular tool with particular arguments, or generating the final answer) with policy $\pi_\theta(a_t|s_t)$, and the environment returns a new \textcolor{textblue}{observation} $o_{t+1}$ that builds the next state $s_{t+1}$. Unlike \lr{RLHF} (which changes the policy $\pi_\theta$ by gradient descent), in most of today's agents $\theta$ stays fixed and ``intelligence'' arises solely through careful prompt engineering and loop structure; exactly the difference we saw in this chapter between \lr{AI Agent/Agentic AI} (without changing weights) and \lr{RLHF} (with changing weights, the ``What Is an \lr{LLM}'' chapter).
\end{tcolorbox}

\needspace{9\baselineskip}
\section{The Agent Harness}

\begin{tcolorbox}[brutal={cyan!25}{cyan}{Definition: Something Beyond the \lr{LLM} Itself}{info-circle}]
The \textcolor{textorange}{agent harness} refers to all the engineering infrastructure built \textcolor{textorange}{around} the \lr{LLM}: the code that manages the decide-act-observe loop, builds the prompt at each step, processes tool results, and, most importantly, manages the \textcolor{textorange}{limited context window} (the \lr{Transformer} architecture chapter and the \lr{LLM} challenges chapter) across a long, multi-step task. The \lr{LLM} itself is only a memoryless function ($P(y|x)$); it is the harness that turns this function into a real agentic system.
\end{tcolorbox}

\subsection{Managing the Context Window in Agents}

\begin{tcolorbox}[brutal={red!20}{red}{Why This Problem Is Far More Acute for Agents Than for a Simple Chatbot}{exclamation-circle}]
A reminder from the \lr{Transformer} architecture chapter: the context window is limited. In a simple chatbot (the \lr{RAG} hands-on workshop chapter), only the conversation history has to be managed. But in an agent, the context window must simultaneously hold: \textcolor{textred}{the system instruction}, \textcolor{textred}{the descriptions of all available tools}, \textcolor{textred}{the complete history of previous actions and results} (which in a long task can accumulate quickly), and \textcolor{textred}{retrieved documents} (if the agent also uses \lr{RAG}). This combination turns context management from a simple problem into a central engineering challenge.
\end{tcolorbox}

\begin{plainbox}{orange!15}{orange}
\begin{itemize}
\item \textbf{Context budget (\lr{Context Budget}):} deciding what share of the total capacity of the context window (say 128 thousand tokens) is assigned to each component is exactly a \textcolor{textorange}{limited-resource allocation} problem, whose mathematical proof you will see in this chapter's appendix.
\item \textbf{Allocation (\lr{Allocation}):} the practical decision about these shares, for instance 10\% for the system instruction, 20\% for tool descriptions, 50\% for the history of actions, and 20\% for the retrieved context.
\item \textbf{Compression (\lr{Compression}):} a direct recall from the retrieval optimization chapter: the same contextual compression techniques we saw for \lr{RAG} chunks are used here too, to \textcolor{textorange}{compress the long history of the agent's actions} (for example, summarizing the previous 20 steps of a task into a few key sentences).
\item \textbf{Sliding window (\lr{Sliding Window}):} a direct recall from the \lr{RAG} hands-on workshop chapter: only the $N$ most recent actions of the agent are kept in context; older actions are either dropped or summarized.
\item \textbf{Recursive decomposition (\lr{Recursive Decomposition}):} for very large tasks, instead of trying to fit \textcolor{textorange}{everything} into a single context window, the task is divided into independent subtasks, each with its \textcolor{textorange}{fresh, independent} context budget, exactly the ``thought decomposition'' pattern of \lr{Tree of Thoughts} (prompt engineering chapter), but this time applied to memory management, not only to reasoning.
\item \textbf{Token counting (\lr{Token Counting}):} an entirely practical necessity, a recall from the embeddings and tokenization chapter (\lr{BPE/WordPiece}): before every model call, the harness must know exactly how many tokens the assembled context has, using the exact tokenizer of the target model; an inaccurate estimate (for example based on the number of characters rather than tokens) can lead to a ``context overflow'' error at a critical moment of a long-running task.
\end{itemize}
\end{plainbox}

\needspace{9\baselineskip}
\section{Prompt Architecture in Agents}

\subsection{System Prompt Design}

\begin{tcolorbox}[brutal={cyan!25}{cyan}{Defining the Agent's Identity, Capabilities, and Boundaries}{info-circle}]
An agent's system prompt (a recall and deepening from the prompt engineering chapter, the \lr{Role Prompting} discussion) should usually specify clearly the agent's role, its available tools, its behavioral constraints (what it \textcolor{textpink}{must not} do), and the expected format for decision-making (how exactly it must announce ``I want to call this tool with these arguments'').
\end{tcolorbox}

\subsection{Dynamic Prompt Assembly}

\begin{tcolorbox}[brutal={yellow!40}{yellow}{The Prompt Is Not Fixed Text}{lightbulb}]
Unlike a simple, static prompt (prompt engineering chapter), an agent's prompt is built dynamically and programmatically \textcolor{textblue}{at each step}, based on which tools are truly relevant and available at that particular moment, which part of the history still fits in the context budget, and which results of earlier actions must necessarily be preserved.
\end{tcolorbox}

\subsection{Managing \lr{Few-Shot} Examples}

\begin{tcolorbox}[brutal={cyan!25}{cyan}{Dynamic Selection, Not Fixed}{info-circle}]
A reminder from the prompt engineering chapter: \lr{Few-shot} examples improve performance. In an advanced agent harness, these examples are often selected \textcolor{textpurple}{dynamically}, for instance by vector retrieval (vector databases chapter) of the examples most similar to the agent's current task, instead of using one fixed, identical set for all situations.
\end{tcolorbox}

\subsection{Tool Descriptions}

\begin{tcolorbox}[brutal={orange!30}{orange}{The Quality of These Descriptions Directly Affects Tool-Selection Accuracy}{exclamation-triangle}]
For the model to know \textcolor{textorange}{when} and \textcolor{textorange}{how} to call a tool, a precise description (name, a description of its function, input parameters and their types) must be provided in the prompt (or, as discussed later in this chapter, in the standard \lr{MCP} format); the full details of this mechanism are the main subject of the next chapter of this series (tool calling).
\end{tcolorbox}

\needspace{9\baselineskip}
\section{An Introduction to the \lr{MCP} Standard (\lr{Model Context Protocol})}

\subsection{Motivation: The Combinatorial Integration Problem}

\begin{tcolorbox}[brutal={red!20}{red}{A Scalability Problem That Existed Before \lr{MCP}}{exclamation-circle}]
Suppose there are $N$ different agent frameworks (each with its own method for defining tools) and $M$ different tools/services (a database, a search \lr{API}, the file system). Without a shared standard, connecting each framework to each tool requires a \textcolor{textred}{custom, separate} integration, a total of $O(N\times M)$ engineering effort, which quickly becomes unmanageable as the ecosystem of agents and tools grows.
\end{tcolorbox}

\begin{tcolorbox}[brutal={lime!30}{lime}{The Solution: A Standard Intermediate Layer}{check}]
\lr{MCP} (the Model Context Protocol, introduced by \lr{Anthropic} in 2024), exactly like any other standard protocol in the history of computer science (such as \lr{HTTP} for the web), solves this combinatorial problem: if each tool is implemented \textcolor{textgreen}{once} according to the \lr{MCP} standard, and each agent framework supports this standard \textcolor{textgreen}{once}, the problem drops from $O(N\times M)$ to $O(N+M)$, exactly the kind of complexity reduction we saw in the advanced retrieval methods chapter with \lr{RRF} (turning a direct comparison of heterogeneous scores into a shared rank standard); a similar principle, this time at the level of software architecture.
\end{tcolorbox}

\subsection{Architecture Overview: The Client-Server Model}

\begin{tcolorbox}[brutal={cyan!25}{cyan}{The Basic Structure}{info-circle}]
\lr{MCP} uses a client-server architecture: an \textcolor{textblue}{\lr{MCP} client} (embedded in the agent's host application) communicates with one or more \textcolor{textblue}{\lr{MCP} servers} (each exposing a set of capabilities, for example one server for file-system access, another for database queries). This separation lets an agent connect \textcolor{textblue}{simultaneously} to several independent capability sources, without the logic of each being embedded in the agent's main code.
\end{tcolorbox}

\subsection{The Three Main Primitives of \lr{MCP}}

\begin{plainbox}{blue!15}{blue}
\begin{itemize}
\item \textbf{Tools (\lr{Tools}):} functions that the model can explicitly call, exactly the tool-calling mechanism that we see in full detail in the next chapter of this series.
\item \textbf{Resources (\lr{Resources}):} data that the model can read (not necessarily an ``action'' but an information source), such as the content of a file, a database record, or the result of a query.
\item \textbf{Prompts (\lr{Prompts}):} predefined, reusable prompt templates that a server can offer to a client, a standardization of the ideas of the prompt engineering chapter in a form shareable across different systems.
\end{itemize}
\end{plainbox}

\begin{tcolorbox}[brutal={cyan!25}{cyan}{A Preview of the Next Chapter}{info-circle}]
The full implementation details (building an \lr{MCP} server/client, connecting to several servers simultaneously, and comparing \lr{MCP} with more traditional tool-calling methods) are the main subject of the next chapter of this series.
\end{tcolorbox}

\needspace{6\baselineskip}

\section{The Intelligent Agent in Classical Artificial Intelligence: An Operational Definition and the Rationality Criterion}

In the classical artificial intelligence literature, an agent (\lr{Agent}) is an entity that perceives the environment through sensors (\lr{Sensors}) and acts on it through actuators (\lr{Actuators}). This definition is deliberately not limited to humans or robots: a scheduling program, a fraud-detection system, a mobile robot, or a software service connected to a database can also be an agent. The decisive point is the existence of a clear boundary between agent and environment and a perceive-decide-act cycle.

The agent function can be regarded as a mapping from the history of percepts to an action:
\[
f: \mathcal{P}^{*}\rightarrow\mathcal{A},\qquad
a_t=f(o_1,o_2,\ldots,o_t)
\]
where $\mathcal{P}$ is the space of percepts and $\mathcal{A}$ is the space of actions. In implementation, the ``agent program'' is an algorithm that approximates this function. This distinction matters: the agent function is the mathematical description of the desired behavior, whereas the agent program is the executable mechanism that realizes that behavior on specific hardware or software.

\begin{tcolorbox}[brutal={cyan!25}{cyan}{Rationality Does Not Mean Complete Knowledge}{info-circle}]
A rational agent (\lr{Rational Agent}), given the sequence of percepts so far, its prior knowledge, the set of available actions, and the performance measure, chooses the action that maximizes the expected value of the performance. A rational agent is not necessarily omniscient and does not guarantee that the desired outcome always occurs; a rational decision is judged by the information available, not by knowledge revealed only after the event.
\end{tcolorbox}

To specify the agent's problem, the \lr{PEAS} framework is useful: performance measure (\lr{Performance}), environment (\lr{Environment}), actuators (\lr{Actuators}), and sensors (\lr{Sensors}). For an automatic delivery agent, the performance measure can be delivery time, safety, cost, and customer satisfaction; the environment includes streets, pedestrians, weather, and delivery points; the actuators are steering, acceleration, and brake commands; and the sensors are cameras, GPS, and lidar. The PEAS definition prevents the common error of ``equating the agent merely with a language model or a decision-making algorithm.''

\section{The History of Agents and Their Connection to Classical Artificial Intelligence}

The idea of the agent is far older than the recent wave of large language models. In symbolic AI, automated planning, state-space search, and rule-based systems were all forms of agent-oriented decision-making. In later decades, reactive architectures and behavior-based robotics showed that adaptive behavior does not always require the world to be fully represented in a symbolic model. Then decision theory, Markov decision processes, and reinforcement learning strengthened the mathematical foundations of decision-making in uncertain environments.

Software agents and multi-agent systems in the 1990s and 2000s brought the problems of cooperation, negotiation, commitment, and communication among independent entities to the center of attention. With the rise of \lr{LLM}-based assistants, a linguistic and generative layer was added to this tradition: the model can interpret a natural instruction, build a provisional plan, and propose a suitable tool; but the control loop, state, permissions, memory, and validation still require an external architecture. Thus today's agents are not a complete break from classical AI; they are a new combination of planning, control, learning, search, and generative models.

\section{A Typology of Agent Architectures}

\subsection{The Simple Reflex Agent and the Model-Based Agent}

A simple reflex agent chooses its action directly from the current percept and condition-action rules:
\[
a_t=\pi(o_t)
\]
For example, a thermostat turns on heating when the temperature falls below a threshold. This architecture is fast and explainable, but it fails if an important state is not visible in the current percept or if the decision depends on history. A model-based reflex agent keeps an internal state and, using a transition model, estimates the hidden state:
\[
\hat{s}_t = U(\hat{s}_{t-1},a_{t-1},o_t)
\]
This internal state can be a summary of what has happened in the environment, what is latent, or what lies outside the sensor's reach.

\subsection{The Goal-Based Agent}

A goal-based agent considers, besides the current state, a set of desirable states. The choice of action depends on how the action brings the agent closer to the goal. In routing problems, the goal is reaching the destination, and algorithms such as breadth-first search, Dijkstra, or A* can be used to find the path. Having a goal gives more flexibility than reactive rules, but there may be several paths to the goal, and the agent needs a cost criterion to choose among them.

\subsection{The Utility-Based Agent}

A utility-based agent (\lr{Utility-Based}) assigns a desirability value to each outcome and, under uncertainty, maximizes the expected utility:
\[
a_t^{*}=\arg\max_{a\in\mathcal{A}}
\sum_{s'}P(s'\mid s_t,a)\,U(s')
\]
For example, a routing system does not merely choose the shortest route; it may choose a slightly longer but safer, less congested, or cheaper route. The utility function must be designed carefully, because incorrect weighting can produce undesirable behavior, including sacrificing safety to save a few seconds of travel time.

\subsection{The Learning Agent}

A learning agent uses experience to improve its behavior. In the classical formulation, four components are distinguishable: the performance element, which chooses the action; the learning element, which improves it; the critic, which evaluates feedback on performance; and the problem generator, which proposes exploratory experiences. In reinforcement learning, by observing the state, choosing an action, and receiving a reward, the agent learns a policy that maximizes cumulative return:
\[
G_t=\sum_{k=0}^{\infty}\gamma^k r_{t+k+1}
\]
The parameter $\gamma$ controls the importance of future rewards. Exploration and exploitation (\lr{Exploration/Exploitation}) must be balanced; insufficient exploration leads to getting stuck in a poor policy, and unrestrained exploration in a real environment can be costly or dangerous.

\section{The Agent's Environment and the Dimensions of Describing It}

The environment is not merely ``the screen the agent works in''; it is everything that determines the decision situation or is affected by the agent's action. Classifying the environment helps in choosing the architecture, memory, search algorithm, and degree of caution.

\begin{itemize}[leftmargin=2em]
\item \textbf{Fully observable versus partially observable:} in a fully observable environment, the current percept supplies enough information to determine the decision state. In a partially observable environment, the agent must keep a belief state (\lr{Belief State}) or a state estimate; for example, a robot that cannot see behind an obstacle.
\item \textbf{Deterministic versus stochastic:} in a deterministic environment, the next state is determined by the current state and action. In a stochastic environment, the transition is described by a probability distribution; for example, uncertain customer demand or the behavior of other drivers.
\item \textbf{Static versus dynamic:} in a static environment, the world does not change while the decision is being computed; in a dynamic environment, the state may change concurrently with the computation. A semi-dynamic environment brings time into the score but keeps the main state fixed.
\item \textbf{Discrete versus continuous:} the state, time, or action space may be discrete or continuous. Chess is discrete; controlling a car's speed is continuous.
\item \textbf{Single-agent versus multi-agent:} in a multi-agent environment, the result of an action also depends on the decisions of other agents; therefore predicting others' behavior becomes part of the problem.
\item \textbf{Known versus unknown:} in a known environment, the transition rules and consequences of actions are known; in an unknown environment, the agent must also learn part of the environment model from experience.
\end{itemize}

A real environment can simultaneously be partially observable, stochastic, dynamic, continuous, and multi-agent. Autonomous driving is an example of such an environment; for this reason it cannot be modeled with a simple ``text input, text output'' loop.

\section{The Perceive-Decide-Act Loop: The Agent's Control Cycle}

The basic cycle can be written as follows:
\[
o_t \leftarrow \operatorname{Perceive}(e_t),\quad
a_t \leftarrow \pi(h_t),\quad
e_{t+1}\leftarrow \operatorname{Act}(e_t,a_t)
\]
In this relation, $e_t$ is the state of the environment and $h_t$ is the agent's history or internal state. After the action, the agent must observe the real outcome again; assuming that an action succeeded is one of the common errors of agent-based systems. For example, sending a payment request to an API does not mean the payment succeeded; the transaction response must be checked and recorded with the operation ID.

\begin{tcolorbox}[brutal={yellow!40}{yellow}{Closed Loop versus Open Execution}{lightbulb}]
In open-loop control, the agent generates a plan and executes it without receiving feedback. In closed-loop control, each action is evaluated with a new observation and the policy can be corrected. Dependable agents for variable tasks should be closed-loop as far as possible; a pre-generated plan is suitable only when the environment and consequences are sufficiently stable and predictable.
\end{tcolorbox}

\section{The Decision Cycle and Choosing an Action under Uncertainty}

A practical agent usually repeats these stages: receiving a percept, validating the data, updating the state, identifying the active goal, generating candidate actions, predicting consequences, evaluating cost and risk, choosing the action, checking permission and executing, and finally recording the result. Separating these stages makes testing and auditing possible. If the output is undesirable, one can diagnose whether the error stemmed from perception, the environment model, the utility function, planning, or tool execution.

In a partially observable environment, instead of the true state, the agent may maintain a belief distribution over states:
\[
b_t(s)=P(s_t=s\mid o_{1:t},a_{1:t-1})
\]
After an action and a fresh percept, the belief is updated with Bayes' rule. This idea is used in robotics, system-state diagnosis, and software agents that do not know the full state of an external service.

\section{LLM-Based Agents: Capabilities, Limitations, and a Reference Architecture}

A large language model by itself is not a complete agent. An \lr{LLM} can interpret natural language, propose options, generate tool structures, and summarize an observed result; but it usually is not the real owner of external state, access permissions, transactions, scheduling, durable execution, or guarantees of correctness. The model may fabricate facts, choose the wrong tool, misinterpret a tool's output, or get stuck in a repetitive loop.

The reference architecture of an \lr{LLM}-based agent includes these layers: the input interface and authentication; the state and memory manager; the context and policy builder; the reasoning/generation model; the tool selector; the tool-execution layer with input validation; observation and output evaluation; and the safety and budget supervisor. In this architecture the model is a decision-making component, not the final authority on truth or permission.

\begin{itemize}[leftmargin=2em]
\item \textbf{Hallucination and reasoning error:} fluent language output is not necessarily correct; important claims must be checked against an independent source or tool.
\item \textbf{Limited context:} a long history must be summarized, retrieved, or moved into structured memory; the removal of important information must also be detectable.
\item \textbf{Prompt injection:} retrieved content or tool output may contain malicious instructions; external data must be treated as data, not as executable policy.
\item \textbf{Tool side effects:} actions such as deletion, sending, purchasing, or changing permissions must have access control, proportionate approval, and event logging.
\item \textbf{Instability and cost:} multiple model and tool calls increase latency and cost; caps on steps, time, tokens, and retries must be defined.
\end{itemize}

\section{Practical Examples and Architectural Patterns in the Real World}

\subsection{A Customer Support Agent}

The agent first identifies the identity and domain of the request, then reads the status with an order-lookup tool, retrieves the refund policy, and, if authorized, proposes the appropriate action. Reading information can be automatic, but a financial refund or a change of address after shipment may require human approval. Recording the request ID and tool result is essential to prevent duplicate execution.

\subsection{A Data Analysis Agent}

The agent breaks the analytical goal into data querying, computation, and interpretation. The execution layer should run the query in a restricted, read-only environment, check the type and range of the data, and return results to the model together with their provenance. The final chart or report must be derived from real data, not from numbers invented in the model's text.

\subsection{A Robotics Agent}

In a robot, a language model can turn a high-level command such as ``go to the table and pick up the red object'' into intermediate goals; but motion control, collision avoidance, and emergency stop must be entrusted to real-time, well-tested systems. Separating high-level planning from low-level control is an important safety principle.

\section{Evaluation, Safety, and Quality Criteria for Agents}

Agent evaluation should not be limited to the quality of the final answer. Important criteria include task success rate, action correctness, number of tool calls, token and API cost, completion time, retrieval failure rate, degree of human intervention, reproducibility, and severity of error consequences. For irreversible actions, testing in a simulated environment, trial runs, scope limits, and a rollback mechanism should be considered.

A safe design observes the principle of least privilege (\lr{Least Privilege}): each agent receives only the tools and data needed for the current task. Tool input and output must be validated for type, size, range, and permission. Non-repeatable operations should have an idempotency key, and all sensitive actions should be recorded in an audit log. The emergency-stop path and the handover of control to a human should also be designed from the start, not after an incident occurs.

\section{Chapter Summary}

{\small\setlength{\tabcolsep}{4pt}\arrayrulecolor{ink}\setlength{\arrayrulewidth}{1pt}\rowcolors{2}{cream}{white}
\begin{longtable}{|p{\dimexpr 0.3500\linewidth-2\tabcolsep-\arrayrulewidth\relax}|p{\dimexpr 0.5956\linewidth-2\tabcolsep-\arrayrulewidth\relax}|}
\hline
\rowcolor{ink}\textcolor{paper}{\textbf{Concept}} & \textcolor{paper}{\textbf{Role}} \\ \hline
\endfirsthead
\hline
\rowcolor{ink}\textcolor{paper}{\textbf{Concept}} & \textcolor{paper}{\textbf{Role}} \\ \hline
\endhead
\lr{Generative AI} / \lr{AI Agent} / \lr{Agentic AI} & Three distinct levels of autonomy, from single-step generation to multi-agent coordination \\ \hline
Planning/memory/tools & The three pillars of the standard architecture of every agent \\ \hline
The agent harness & The infrastructure for managing the decision loop and the context window \\ \hline
Context budget management & Budgeting, allocation, compression, sliding window, recursive decomposition \\ \hline
Prompt architecture & Dynamic, not static, assembly adapted to the agent's momentary state \\ \hline
\lr{MCP} & An integration standard, reducing complexity from $O(NM)$ to $O(N+M)$ \\ \hline
\end{longtable}
}

\begin{tcolorbox}[brutal={lime!30}{lime}{A Look at the Road Ahead}{check}]
With these definitions and the general architecture in hand, the later chapters of this series (tool calling, agent design patterns, multi-agent systems, and memory) will each open up one of these three architectural pillars (planning, memory, tools) with full mathematical and practical depth.
\end{tcolorbox}

\section*{Engineering Extension: The Agent as a Controlled System}
\subsection*{Formulating the Agent and the Objective Function}
An agent can be described by a tuple consisting of environment, sensors, actuators, policy, and performance measure. In a partially observable environment, instead of relying on an unknown true state, the agent should maintain a belief or internal state based on the history of percepts. In sequential decision-making, today's action affects future reward and state; therefore choosing an action is not merely answering the current message.
\subsection*{The LLM in the Control Loop}
An LLM can support natural-language interpretation, goal decomposition, plan generation, and tool selection; but it should not be the final authority for permission, validation, or execution of high-risk operations. The model's output should be converted into a structured operational plan, checked against a schema, and then allowed or rejected by the policy layer. Caps on the number of steps, token budget, timeout, cancellation, and human approval for irreversible operations are essential.
\subsection*{State Memory and Observability}
The agent's memory should distinguish among conversation history, current task state, retrieved knowledge, and durable data. Every recorded action should include the goal, input, tool, result, time, execution ID, and approval status. This record makes it possible to reconstruct the decision chain and diagnose errors.
\begin{keybox} A trustworthy agent is not one that always acts; it is one that knows when to act, when to ask a question, when to stop, and how to make its decisions auditable. \end{keybox}

\chapter{Agent Architecture and Tool Calling}

\begin{tcolorbox}[brutal={cyan!25}{cyan}{About This Chapter}{info-circle}]
In the previous chapter, we introduced ``tool use'' as one of the three architectural pillars of every agent, and we briefly met \lr{MCP}. This chapter opens up exactly that pillar in full detail, from the precise mathematical mechanism of ``how can a language model, with no hands or execution memory, call a real function'' to the complete implementation of an \lr{MCP} server and client.

\end{tcolorbox}

\needspace{9\baselineskip}
\section{Tool Calling / Function Calling: The Concept}
\begin{tcolorbox}[brutal={red!20}{red}{A Vital Conceptual Point That Must Be Clarified Right at the Start}{exclamation-circle}]
An \lr{LLM}, literally, \textcolor{textred}{has no ability to execute code or contact an \lr{API}}, a reminder from the prediction-heads chapter: the only thing the \lr{LM Head} knows how to do is produce a probability distribution over the next tokens. ``Tool calling'' in reality means: instead of producing free text for a human, the model produces a \textcolor{textred}{structured text sequence} (usually \lr{JSON}) that expresses the \textcolor{textred}{intent} of calling a particular function with particular arguments, and it is the \textcolor{textred}{agent harness} (previous chapter) that reads this text, parses it, and actually executes that function in the outside world.

\end{tcolorbox}

\subsection{A Direct Link to Structured Output, the Prompt Engineering Chapter}
\begin{tcolorbox}[brutal={lime!30}{lime}{Tool Calling Is a Special Case of Structured Output}{check}]
A reminder from the prompt engineering chapter, the constrained decoding discussion: we can, before \lr{Softmax}, remove with $-\infty$ the logits of tokens incompatible with a specific schema, so that the output is \textcolor{textgreen}{always} valid \lr{JSON}. Modern tool calling uses exactly this mechanism, with the difference that the allowed schema is no longer an arbitrary fixed template but exactly the \textcolor{textgreen}{function signature} (name, parameters, the type of each) of the chosen tool.

\end{tcolorbox}

\subsection{Training the Model for Tool Calling}
\begin{tcolorbox}[brutal={cyan!25}{cyan}{This Ability Is Not Innate to the Model; It Is Learned}{info-circle}]
A reminder from the fine-tuning chapter: today's models that perform ``function calling'' well are usually fine-tuned specifically with \lr{SFT} (Chapter 15) on a large collection of example trajectories (\lr{Trajectories}), sequences of ``user question $\rightarrow$ decision to call a tool $\rightarrow$ correct arguments $\rightarrow$ processing the result $\rightarrow$ final answer.'' This means the ability to call tools correctly, like any other \lr{LLM} ability, is a direct product of training data, not a magical, innate feature of the model.

\end{tcolorbox}

\needspace{9\baselineskip}
\section{Tool Integration}
\subsection{Connecting Tool Calling to the Reasoning Loop}
\begin{tcolorbox}[brutal={cyan!25}{cyan}{The Complete Cycle, Step by Step}{info-circle}]
Combining the \lr{MDP} formulation of the previous chapter with the tool-calling mechanism:

\end{tcolorbox}

\begin{plainbox}{lime!20}{lime}
\begin{enumerate}
\item The model sees the current state $s_t$ (including the user's question and the history) and \textcolor{textgreen}{reasons} (``to answer this question, I must first know the current price of stock \lr{X}'').
\item The model generates an action $a_t$: a call to the tool \lr{\texttt{get\_\allowbreak{}stock\_\allowbreak{}price}} with the argument \lr{\texttt{symbol="X"}}.
\item The agent harness parses this call and \textcolor{textgreen}{actually executes} it (probably by connecting to a real stock-market \lr{API}).
\item The result (for instance \lr{\texttt{\{"price": 142.5\}}}) is appended to the context as a new observation $o_{t+1}$.
\item The model, with this new information, either decides on the next action (another tool call) or produces the final answer.
\end{enumerate}

\end{plainbox}

\begin{tcolorbox}[brutal={lavender!40}{purple}{A Preview of the Next Chapter}{pen}]
This is exactly the famous pattern \textcolor{textpurple}{\lr{ReAct} (\lr{Reasoning + Acting})}, which is examined in detail and with full examples in the next chapter of this series (agent design patterns).

\end{tcolorbox}

\subsection{The Tool Definition Schema}
\noindent\hyperref[code:example-23]{Code appendix, listing 23}\par

\begin{tcolorbox}[brutal={orange!30}{orange}{Why the Quality of the Description (\lr{description}) Matters So Much}{exclamation-triangle}]
A reminder from the previous chapter and the prompt engineering chapter: the model must determine, only from this description text (which is part of the prompt), \textcolor{textorange}{when} this tool is appropriate. A vague or incomplete description (``this tool returns data'') leads to incorrect selection or the tool being ignored; a precise description with an example (``returns the real-time price of a US stock-exchange stock, given its official ticker symbol'') noticeably increases selection accuracy.

\end{tcolorbox}

\subsection{Tool Selection}
\begin{tcolorbox}[brutal={yellow!40}{yellow}{A Classification Problem in the Guise of a Text Generation Problem}{lightbulb}]
Mathematically, when $M$ tools are available to the model, choosing the appropriate tool is in essence an \textcolor{textblue}{$M$-class classification} problem (plus the option ``no tool needed''), exactly the \lr{Softmax} mechanism over the vocabulary that we saw in the prediction-heads chapter, but this time the ``vocabulary'' is effectively limited to the names of the available tools. The more tools are available, the harder this classification problem becomes, exactly one of the reasons why restricting the available tools to only those truly relevant to the current task (rather than giving the model \textcolor{textblue}{all} possible tools of the system at every moment) improves accuracy.

\end{tcolorbox}

\subsection{Output Processing}
\begin{tcolorbox}[brutal={cyan!25}{cyan}{The Raw Tool Result Is Not Always Directly Usable}{info-circle}]
The result of a real \lr{API} call may be a very long \lr{JSON} response full of irrelevant fields. A reminder from the retrieval optimization chapter, the contextual compression discussion: before adding this result to the model's context, it often must be \textcolor{textblue}{filtered or summarized}; otherwise exactly the same attention dilution problem (the \lr{Transformer} architecture chapter) that we saw for \lr{RAG} documents arises here, this time for tool results.

\end{tcolorbox}

\subsection{Sandboxing}
\begin{tcolorbox}[brutal={red!20}{red}{A Vital Security Consideration, a Recall from the \lr{LLM} Challenges Chapter}{exclamation-circle}]
A reminder from the \lr{LLM} challenges chapter, the security issues discussion: if a tool can execute code (such as a Python interpreter), or if a tool's output (say the content of a web page the agent has read) contains hidden malicious instructions (prompt injection, same chapter), executing that code or obeying those instructions \textcolor{textred}{without restriction} can damage the host system. \textcolor{textred}{Sandboxing} means running every tool (especially code execution) in a \textcolor{textred}{completely isolated} environment (with no access to the real file system, the internal network, or the main system's sensitive resources), an essential, not optional, layer of defense for any agent capable of executing arbitrary code.

\end{tcolorbox}

\needspace{9\baselineskip}
\section{Using \lr{MCP} for Tool Calling}
\subsection{Building an \lr{MCP} Server}
\noindent\hyperref[code:example-24]{Code appendix, listing 24}\par

\subsection{Building an \lr{MCP} Client}
\noindent\hyperref[code:example-25]{Code appendix, listing 25}\par

\begin{tcolorbox}[brutal={lime!30}{lime}{The Key Point of This Architecture}{check}]
Note that the client receives the list of tools \textcolor{textgreen}{automatically and dynamically} from the server (\lr{\texttt{list\_\allowbreak{}tools}}); the agent code never needs to know in advance exactly what tools the server has. If the server's developer later adds a new tool, the client automatically ``discovers'' it, exactly the complexity reduction from $O(NM)$ to $O(N+M)$ that we proved in the previous chapter's appendix, now turned into real code.

\end{tcolorbox}

\subsection{Connecting to Several Servers Simultaneously}
\begin{tcolorbox}[brutal={cyan!25}{cyan}{Combining Capabilities from Independent Sources}{info-circle}]
A real agent usually connects to \textcolor{textblue}{several} \lr{MCP} servers simultaneously, for instance one for the file system, one for a database (the vector databases chapter), and one for web search. The agent harness combines the tool lists of \textcolor{textblue}{all} these servers and presents a unified catalog to the model, exactly like the idea of \lr{Hybrid Retrieval} (the advanced retrieval methods chapter), which combined several independent sources with a common merging layer.

\end{tcolorbox}

\needspace{9\baselineskip}
\section{A Comparison of Implementations across Frameworks}

{\small\setlength{\tabcolsep}{4pt}\arrayrulecolor{ink}\setlength{\arrayrulewidth}{1pt}\rowcolors{2}{cream}{white}
\begin{longtable}{|p{\dimexpr 0.2018\linewidth-2\tabcolsep-\arrayrulewidth\relax}|p{\dimexpr 0.2230\linewidth-2\tabcolsep-\arrayrulewidth\relax}|p{\dimexpr 0.2442\linewidth-2\tabcolsep-\arrayrulewidth\relax}|p{\dimexpr 0.2810\linewidth-2\tabcolsep-\arrayrulewidth\relax}|}
\hline
\rowcolor{ink}\textcolor{paper}{\textbf{Approach}} & \textcolor{paper}{\textbf{Mechanism}} & \textcolor{paper}{\textbf{Main advantage}} & \textcolor{paper}{\textbf{Main limitation}} \\ \hline
\endfirsthead
\hline
\rowcolor{ink}\textcolor{paper}{\textbf{Approach}} & \textcolor{paper}{\textbf{Mechanism}} & \textcolor{paper}{\textbf{Main advantage}} & \textcolor{paper}{\textbf{Main limitation}} \\ \hline
\endhead
Native function calling (\lr{OpenAI/Anthropic API}) & A direct \lr{JSON} schema in the model's \lr{API} call & Simple, no extra infrastructure & Each tool must be defined manually in every project \\ \hline
Agent frameworks (\lr{LangChain}, \lr{LlamaIndex}) & A Python abstraction layer over native calling & A rich library of prebuilt tools & Dependence on a specific framework, no sharing across frameworks \\ \hline
\lr{MCP} & A framework-independent standard protocol & Shareable across any agent/framework, automatic tool discovery & An extra infrastructure layer (server/client) to set up \\ \hline
\end{longtable}
}

\begin{tcolorbox}[brutal={lavender!40}{purple}{An Evolutionary Note}{pen}]
Native function calling and agent frameworks were each designed for a \textcolor{textpurple}{closed} ecosystem (a specific \lr{API} provider, or a specific Python framework). \lr{MCP} was designed for \textcolor{textpurple}{cross-system interoperability (\lr{Interoperability})}, exactly like the difference between one company's proprietary programming language (fast to start, but limited) and an open industry standard (slightly more setup overhead, but with long-term ecosystem benefits).

\end{tcolorbox}

\needspace{6\baselineskip}

\section{The Tool Contract: Schema, Validation, and the Meaning of Output}

Tool calling should be designed like calling a software function with a clear contract, not like writing an arbitrary sentence. Each tool's contract should specify its name, purpose, required and optional parameters, data types, domain constraints, response format, possible errors, and level of side effects. For example, an order-lookup tool needs only the order ID; a refund tool, besides the ID, requires the amount and reason and must check the amount limit and the user's permission.

Validation must be done on the execution side, even if the model has produced structured output. The model's output cannot be assumed trustworthy. Unknown parameters must be rejected or explicitly ignored; numeric values must lie in the allowed range; strings must be checked for length and format; and access must be rechecked in the tool layer. This is the principle of defense in depth (\lr{Defense in Depth}): the prompt alone is not a security boundary.

\section{Error Handling and Ambiguous Tool Results}

A tool result should be separated into at least three categories: definite success, definite failure, and unknown status. A timeout does not necessarily mean the operation failed; the service may have performed the operation but the response did not reach the agent. In such a situation, blind retry can apply the side effect twice. The proper remedy is to use a unique ID, status inquiry, and an idempotency policy.

The agent should receive a structured error message: an error code, whether it is retryable, a suggested wait time, and safe diagnostic information. A raw stack trace or confidential information should not enter the model's context directly. Retrying should be limited and accompanied by backoff and jitter; a validation error is usually not fixed by repeating the same input and should return to a parameter-correction stage.

\section{The Complete Tool Execution Cycle and Audit Logging}

A safe cycle includes tool selection, policy check, argument validation, intent recording, tool execution, receiving the result, response validation, event logging, and returning the observation to the agent. Recording the intent before execution and the result after execution makes it possible to reconstruct the event. For sensitive operations, the requester's identity, the initiating agent, time, sanitized input, transaction ID, and result should be recorded; but secrets and unnecessary data should not be stored in logs.

\section{Comparing Tool Calling with Arbitrary Code Execution}

Predefined tools have a smaller attack surface than arbitrary code execution. In a defined tool, operations and parameters are limited and auditable; in code execution, the model may produce an unsafe command, unintended file access, or unbounded resource consumption. If code execution is necessary, it should be done in an isolated sandbox with limits on CPU, memory, time, network, and file system, and no unnecessary secret or credential should be placed in the execution environment.

\section{Chapter Summary}

\begin{tcolorbox}[brutal={lime!30}{lime}{A Final Look}{check}]
This chapter showed that ``tool calling,'' despite its apparent complexity, is nothing but \textcolor{textpurple}{a clever combination of concepts we had already built}: structured output (the prompt engineering chapter) to express the intent to call, fine-tuning (Chapter 15) to teach this ability, and a coordination layer (the previous chapter's harness, or the \lr{MCP} standard) to connect this intent to real execution in the outside world. This complete loop, reasoning, decision, action, observation, is exactly the infrastructure on which the next chapter of this series builds, introducing formal design patterns (\lr{ReAct} and beyond).

\end{tcolorbox}

\section{The Tool Life Cycle and the Execution Contract}

Every agent tool should have a clear contract: name and purpose, input parameters, the type and structure of output, possible errors, access level, time limit, and side effects. Tools that only read data are not the same as tools that change external state. Sending email, deleting a file, or recording a payment should have a higher level of approval and control than searching a document.

\subsection{Safe Validation and Execution}

The model's input should not be assumed valid. Parameters should be validated with a typed schema, out-of-range values rejected, and input strings protected against command or SQL injection. The tool should run with the minimum permission needed, and its access to files, network, and secrets should be limited. The tool's output should also be checked for size, type, and unexpected content; an external tool may return incomplete or hostile data.

\subsection{Idempotency, Request IDs, and Idempotent Operations}

In distributed systems a request may be resent because of a connection drop. If a repeated operation has a doubled effect, danger arises. For sensitive operations, a unique request ID and a mechanism for preventing duplicate execution should be considered. The result of each call, start and end times, requesting agent, and final status are recorded. Secrets and personal data should not be written to public logs.

\subsection{The Human Approval Policy}

Tools can be divided by risk into three groups: read-only and low-risk, reversible modifying, and high-risk or irreversible. The first group may run automatically; the second needs limits and precise logging; the third must obtain explicit human approval before execution. This policy must be enforced in the execution layer, not merely in the prompt text, because a textual instruction alone is not a dependable security boundary.

\section*{Engineering Extension: Tools, Contracts, and the Trust Boundary}
\subsection*{The Tool Contract}
Every tool should declare its name, precise description, input schema, output schema, possible errors, timeout, access level, and side effect. The tool description is part of the attack surface; a vague or overly broad explanation can lead the model to an incorrect choice. Tool output is also untrusted data and must be validated before reuse.
\subsection*{The Safe Invocation Cycle}
The safe cycle consists of tool selection, argument validation, permission checking, restricted execution, result recording, and output interpretation. The principle of least privilege must be applied: a tool should have only the permissions necessary for the task. For data-modifying operations, consider an idempotency key, explicit approval, and a compensation path.
\begin{examplebox} If a tool can send messages, the model should not have direct access to all recipients. The recipient, content, and sending permission should be checked in the application layer and, if needed, confirmed by the user. \end{examplebox}

\section{Operational Security of Tools and a Trustworthy Contract}
\subsection{Authentication, Authorization, and Least Privilege}
Every tool should verify the identity of the caller and the permitted scope of operations. The principle of Least Privilege means the agent has access only to the resources and operations required for the task. Tool permission should not be inferred merely from model-generated text; the host layer should enforce it independently.

\subsection{Two-Way Schema Validation}
Check tool input for type, range, length, format, and permission before execution. Tool output must be validated as well; network or file output may be incomplete, malicious, or inconsistent with the contract. Error messages must not reveal secrets, internal paths, or sensitive infrastructure details.

\subsection{Timeout, Retry, and Idempotency}
Set an execution deadline for each call. Retry should be performed only for transient errors and with backoff and an attempt cap. State-changing operations should have an idempotency key so that a repeated request does not lead to multiple payments, sends, or deletions. For non-repeatable operations, first query the previous state.

\subsection{Secret Management and Prompt Injection from Tool Output}
API keys and access tokens must not appear in the prompt, logs, or model output. Content returned from the web, email, or files is untrusted data; instructions embedded in it must not grant the agent any new authority. Executing operating-system commands or database queries should be done through restricted, parameterized tools, not free-form strings built by the model.

\subsection{The Human Approval Policy}
For high-risk operations such as data deletion, sending external messages, changing permissions, or financial transactions, a human approval step that shows the exact effect of the operation is required. Approval should be bound to that same request and parameters and obtained again if the parameters change.

\chapter{Agent Design Patterns}

\begin{tcolorbox}[brutal={cyan!25}{cyan}{About This Chapter}{info-circle}]
In the previous two chapters, we built the basic components of an agent (planning, memory, tools) and the tool-calling mechanism. This chapter combines these components into \textcolor{textpurple}{complete, named architectural patterns}, from the simplest linear workflows to the most complex autonomous loops, together with the essential state and error management infrastructure that every real system needs.

\end{tcolorbox}

\needspace{9\baselineskip}
\section{Workflow Patterns}
\begin{tcolorbox}[brutal={cyan!25}{cyan}{The Fundamental Difference from Autonomous Patterns}{info-circle}]
Workflow patterns specify the execution path \textcolor{textblue}{in advance and explicitly} by the developer; the model works within a predesigned structure, rather than determining the path entirely itself (which is the subject of the next section, autonomous patterns).

\end{tcolorbox}

\subsection{Prompt Chaining}
\begin{tcolorbox}[brutal={yellow!40}{yellow}{The Simplest Possible Pattern: A Linear Assembly Line}{lightbulb}]
The output of one \lr{LLM} call becomes directly the input of the next call, exactly like a factory assembly line. For example: ``write a first draft of the article'' $\rightarrow$ ``now edit this draft'' $\rightarrow$ ``now create a summary of the edited version.'' Each step has a \textcolor{textblue}{simple, focused} task, which usually improves the accuracy of each stage compared with one giant, do-everything prompt.

\end{tcolorbox}

\subsection{Routing}
\begin{tcolorbox}[brutal={cyan!25}{cyan}{A Direct Link to \lr{Adaptive RAG}}{info-circle}]
A reminder from the retrieval optimization chapter, the \lr{Adaptive RAG} discussion: the input is first \textcolor{textgreen}{classified} (for example ``is this a technical question or a customer complaint?''), and based on this classification, it is directed to a specialized processing path (a different prompt, a different model, or a different toolset). This pattern is exactly the principle of ``routing by complexity/query type'' that we saw in \lr{RAG}, but now generalized as a general architectural pattern for \textcolor{textgreen}{any} kind of agent-based system.

\end{tcolorbox}

\subsection{Parallelization}
\begin{tcolorbox}[brutal={yellow!40}{yellow}{Two Different Subpatterns}{lightbulb}]
\textcolor{textblue}{Sectioning (\lr{Sectioning}):} a large task is divided into independent subtasks that run \textcolor{textblue}{simultaneously}, in parallel (for example, examining several different aspects of a document at the same time). \textcolor{textblue}{Voting (\lr{Voting}):} the same task is run several times independently and the results are combined, exactly the \textcolor{textblue}{\lr{Self-Consistency}} principle that we examined fully in the prompt engineering chapter with the proof of Condorcet's jury theorem, now at the level of an entire agent subtask, not just a reasoning chain.

\end{tcolorbox}

\subsection{Orchestrator-Workers}
\begin{tcolorbox}[brutal={cyan!25}{cyan}{A Recall of the \lr{Map-Reduce} Pattern in \lr{Graph RAG}}{info-circle}]
A central \lr{LLM} (the ``orchestrator'') divides the overall task into subtasks \textcolor{textpurple}{dynamically} (not predetermined as in \lr{Sectioning}), assigns each to a specialized ``worker'' \lr{LLM}, and finally \textcolor{textpurple}{combines and integrates} the workers' results, exactly the \lr{Map-Reduce} pattern we saw in the retrieval optimization chapter for the hierarchical summarization of \lr{Graph RAG}, now as a general agent design pattern.

\end{tcolorbox}

\subsection{Evaluator-Optimizer}
\begin{tcolorbox}[brutal={lime!30}{lime}{An Explicit Self-Improvement Loop}{check}]
One \lr{LLM} (the ``generator'') produces an answer; a second \lr{LLM} (the ``evaluator,'' exactly the \lr{LLM-as-Judge} concept of the evaluation chapter) critiques this answer and gives specific feedback; the generator, based on this feedback, produces an improved version, and this cycle continues until a quality threshold (or a maximum number of iterations) is reached. This pattern is exactly the philosophy of \textcolor{textgreen}{\lr{Self-RAG}} (the retrieval optimization chapter) and \textcolor{textgreen}{\lr{CRAG}}, but this time as an architectural pattern independent of \lr{RAG}.

\end{tcolorbox}

\needspace{9\baselineskip}
\section{Autonomous Agent Patterns}
\begin{tcolorbox}[brutal={orange!30}{orange}{The Fundamental Difference from Workflow Patterns}{exclamation-triangle}]
Unlike the patterns above (in which the execution path is set in advance by the developer), in \textcolor{textorange}{autonomous} patterns the model itself decides, at each step, what action to take; the execution path is fully dynamic and unpredictable.

\end{tcolorbox}

\subsection{\lr{ReAct}: Interleaved Reasoning and Acting}
\begin{tcolorbox}[brutal={cyan!25}{cyan}{The Precise Formulation (Yao et al., 2022)}{info-circle}]
A reminder from the previous chapter: this is exactly the loop we introduced with the \lr{MDP} formulation. \lr{ReAct} implements this loop with a specific, explicit text template: at each step, the model produces \textcolor{textgreen}{three} kinds of text in order: \textcolor{textgreen}{\lr{Thought}} (explicit reasoning about the current state, exactly the \lr{Chain-of-Thought} of the prompt engineering chapter), \textcolor{textgreen}{\lr{Action}} (a tool call, previous chapter), and, after receiving the result, \textcolor{textgreen}{\lr{Observation}} (which is added to the context and shapes the next \lr{Thought}).

\end{tcolorbox}

\noindent\hyperref[code:example-26]{Code appendix, listing 26}\par

\begin{tcolorbox}[brutal={yellow!40}{yellow}{Why Interleaving \lr{Thought} and \lr{Action} Matters}{lightbulb}]
A reminder from the prompt engineering chapter, the \lr{Chain-of-Thought} discussion: explicitly writing out reasoning steps increases the model's effective computational depth. \lr{ReAct} combines this idea with \textcolor{textblue}{real action in the outside world}: the model not only ``thinks,'' but between each thought it can update its own knowledge with \textcolor{textblue}{fresh, real} information (not merely frozen parametric knowledge, the ``What Is an \lr{LLM}'' chapter), directly reducing the risk of hallucination (the \lr{LLM} challenges chapter) present in pure \lr{Chain-of-Thought} (with no access to the outside world).

\end{tcolorbox}

\subsection{Planning Agents}
\begin{tcolorbox}[brutal={cyan!25}{cyan}{A Direct Recall from the Prompt Engineering Chapter}{info-circle}]
Instead of making step-by-step decisions (as \lr{ReAct} does), the model first builds a \textcolor{textpurple}{complete plan} of all the necessary steps in advance (exactly the \lr{Plan-and-Solve} we examined fully), and then executes this plan; the important philosophical difference between these two approaches is compared with mathematical detail in the next section of this chapter (\lr{Orchestration Patterns}).

\end{tcolorbox}

\subsection{Reflection and Self-Critique}
\begin{tcolorbox}[brutal={lime!30}{lime}{Generalizing the \lr{Self-RAG} Reflection Tokens to the Whole Agent}{check}]
A reminder from the retrieval optimization chapter: \lr{Self-RAG} produced special tokens to critique the quality of retrieval and of the generated answer. The \lr{Reflection} pattern in agents generalizes this same idea: after each action (or at the end of the whole task), the agent performs an explicit \textcolor{textgreen}{self-evaluation} step (``Was this result really correct? Was my approach optimal?'') and, based on this critique, corrects its approach for the next step or attempt.

\end{tcolorbox}

\needspace{9\baselineskip}
\section{Orchestration Patterns}
\subsection{A Precise Mathematical Comparison: \lr{ReAct} versus \lr{Plan-and-Execute}}
\begin{tcolorbox}[brutal={red!20}{red}{Two Opposing Philosophies for Managing Uncertainty}{exclamation-circle}]
\textcolor{textred}{\lr{ReAct} (step-by-step decision-making):} at each step $t$, the next action $a_t$ is decided based only on the \textcolor{textred}{current} state $s_t$: $a_t\sim\pi(a_t|s_t)$. \textcolor{textred}{\lr{Plan-and-Execute} (up-front planning):} the whole sequence of actions $(a_1,\dots,a_T)$ is determined once, in advance, based on the initial state $s_0$: $(a_1,\dots,a_T)\sim\pi(a_{1:T}|s_0)$.

\end{tcolorbox}

\begin{tcolorbox}[brutal={lavender!40}{purple}{The Precise Trade-off between These Two Approaches}{pen}]
\lr{ReAct}, because at each step it has access to \textcolor{textpurple}{fresh} observations, is \textcolor{textpurple}{more flexible} in the face of unexpected changes in the environment (a tool result contrary to expectation); it can immediately correct its course. But this very property has a cost: because the overall plan is never explicitly written, in very long tasks the model may \textcolor{textpurple}{lose focus on the final goal} (similar to the ``lost in the middle'' problem of the \lr{Transformer} architecture chapter, but this time at the level of a long sequence of actions, not just tokens). \lr{Plan-and-Execute}, by explicitly writing the complete plan from the start, reduces this risk of getting lost, but if one of the initial assumptions of the plan (built on $s_0$, before seeing any real result) turns out to be wrong, the whole plan may no longer be valid, requiring a \textcolor{textpurple}{re-planning (\lr{Re-planning})} mechanism for correction.

\end{tcolorbox}

\begin{tcolorbox}[brutal={yellow!40}{yellow}{The Common Practical Solution: Combining Both}{lightbulb}]
Many of today's advanced systems use a \textcolor{textblue}{hybrid} pattern: a high-level overall plan (\lr{Plan-and-Execute}) is built at the start, but the execution of \textcolor{textblue}{each step} of this plan is itself done with a local \lr{ReAct} loop, and if it becomes clear during execution that the main plan's assumptions were wrong, an explicit re-planning step is triggered.

\end{tcolorbox}

\subsection{Multi-Agent Coordination and Human-in-the-Loop}
\begin{tcolorbox}[brutal={lavender!40}{purple}{A Preview of the Later Chapters}{pen}]
\textcolor{textpurple}{Multi-agent orchestration (\lr{Multi-Agent Orchestration})}, in which several independent agents, each with its own specialty, cooperate, is the full subject of Chapters 20 and 21 of this series. \textcolor{textpurple}{Human-in-the-loop (\lr{Human-in-the-Loop})} means designing explicit stopping points in the agent's workflow, where human approval or input is required \textcolor{textpurple}{before} a sensitive or irreversible action (such as sending a final email or a financial transaction), a safety layer complementing \lr{Sandboxing} (previous chapter) for controlling the risk of autonomous actions.

\end{tcolorbox}

\subsection{Workflow Graphs}
\begin{tcolorbox}[brutal={cyan!25}{cyan}{The Final Generalization: Representing a Workflow as a Graph}{info-circle}]
Instead of a simple linear chain (\lr{Prompt Chaining}) or a tree (\lr{Planning}), the most complex agent workflows are often modeled as a \textcolor{textblue}{directed graph} (possibly with conditional branches, loops, and merge points), exactly the conceptual generalization we saw from \textcolor{textblue}{\lr{Tree of Thoughts}} to \textcolor{textblue}{\lr{Graph of Thoughts}} in the prompt engineering chapter, now applied to the whole workflow architecture of an agent, not just its internal reasoning steps.

\end{tcolorbox}

\needspace{9\baselineskip}
\section{State Management (\lr{State Management})}
\begin{tcolorbox}[brutal={cyan!25}{cyan}{Why an Agent Has More Than One Kind of ``State''}{info-circle}]
A reminder from the \lr{RAG} hands-on workshop chapter (conversation history) and the agent architecture chapter (the harness): a real agent must simultaneously manage several \textcolor{textpink}{separate layers} of state, each with a different life cycle and scope.

\end{tcolorbox}

\begin{plainbox}{pink!20}{pink}
\begin{itemize}
\item \textbf{Conversation state (\lr{Conversation State}):} the history of message exchange between user and agent, exactly what we managed with \lr{Sliding Window/Running Summary} in the \lr{RAG} hands-on workshop chapter.
\item \textbf{Task state (\lr{Task State}):} the agent's progress on the current task, which subtasks are complete, which are pending, and what the intermediate results are.
\item \textbf{Agent state (\lr{Agent State}):} the agent's internal variables and ``beliefs'' about the world (for example the results of tools it has called, or assumptions built up to this moment).
\item \textbf{Persistent state (\lr{Persistent State}):} information that must remain \textcolor{textpink}{beyond a single session}, user preferences, knowledge accumulated from earlier interactions. The full management of this kind of memory is the main subject of Chapter 22 of this series.
\end{itemize}

\end{plainbox}

\begin{tcolorbox}[brutal={orange!30}{orange}{Why This Separation Is Vital for Correct Engineering}{exclamation-triangle}]
If we manage all these kinds of state, with no separation, in a single unorganized text string, context budget management (previous chapter) becomes nearly impossible; for instance, one cannot simply implement ``compress only the conversation state, but keep the current task state untouched,'' unless these layers were stored and managed \textcolor{textorange}{separately} from the start.

\end{tcolorbox}

\needspace{9\baselineskip}
\section{Error Handling and Recovery}
\subsection{Retry Strategies}
\begin{tcolorbox}[brutal={cyan!25}{cyan}{Why Transient Failures Are Unavoidable}{info-circle}]
Calling an external tool (previous chapter) may fail for transient reasons (temporary network overload, \lr{API} rate limits). An immediate, relentless retry can make the problem worse (if the server is already overloaded). The standard solution: \textcolor{textblue}{exponential backoff (\lr{Exponential Backoff})}:

\[
\text{delay}_k = \min\big(\text{delay}_{\max},\; \text{delay}_0\times2^k\big) + \text{jitter}
\]

where $k$ is the attempt number, and ``\lr{jitter}'' is a small random value added to prevent the retries of several different agents from synchronizing (which could create another overload wave).

\end{tcolorbox}

\subsection{Loop Detection}
\begin{tcolorbox}[brutal={red!20}{red}{A Familiar Pathology at a New Level}{exclamation-circle}]
A reminder from the decoding chapter: greedy decoding was prone to getting stuck in repetitive word loops. Exactly this phenomenon also occurs at the agent level; the agent may get stuck in a \textcolor{textred}{repetitive loop of actions} (for example, repeatedly calling the same tool with the same arguments, with no real progress). Detecting these loops is usually done by hashing recent states and comparing against the history; if a state (or action) repeats exactly several times in a row, the agent must stop or be forced to change course.

\end{tcolorbox}

\subsection{Graceful Failure and Observability}
\begin{tcolorbox}[brutal={yellow!40}{yellow}{Two Complementary Principles for Reliable Systems}{lightbulb}]
\textcolor{textblue}{Graceful failure} means that when an action (after all retries) still fails, the agent should, instead of stopping abruptly or producing a vague error, produce a clear, helpful message (and, if possible, suggest an alternative solution). \textcolor{textblue}{Observability} means precisely recording (\lr{Logging/Tracing}) all of the agent's decisions, actions, and observations during execution; without this complete record, debugging an agent that ran into trouble at step 15 of a 20-step task is practically impossible.

\end{tcolorbox}

\needspace{6\baselineskip}
\section{Chapter Summary}

{\small\setlength{\tabcolsep}{4pt}\arrayrulecolor{ink}\setlength{\arrayrulewidth}{1pt}\rowcolors{2}{cream}{white}
\begin{longtable}{|p{\dimexpr 0.3986\linewidth-2\tabcolsep-\arrayrulewidth\relax}|p{\dimexpr 0.5514\linewidth-2\tabcolsep-\arrayrulewidth\relax}|}
\hline
\rowcolor{ink}\textcolor{paper}{\textbf{Pattern}} & \textcolor{paper}{\textbf{Main philosophy}} \\ \hline
\endfirsthead
\hline
\rowcolor{ink}\textcolor{paper}{\textbf{Pattern}} & \textcolor{paper}{\textbf{Main philosophy}} \\ \hline
\endhead
\lr{Prompt Chaining/Routing/Parallelization} & A workflow predetermined by the developer \\ \hline
\lr{Orchestrator-Workers/Evaluator-Optimizer} & A workflow with dynamic decision-making within a fixed framework \\ \hline
\lr{ReAct} & Interleaved reasoning and acting, step by step, flexible \\ \hline
\lr{Planning Agents} & Complete up-front planning, coherent but less reactive \\ \hline
\lr{Reflection} & Explicit self-evaluation and course correction \\ \hline
Four-layer \lr{State Management} & A separation essential for correct context-budget management \\ \hline
\lr{Retry/Loop Detection/Observability} & Vital infrastructure for stability in the real world \\ \hline
\end{longtable}
}

\begin{tcolorbox}[brutal={lime!30}{lime}{A Final Look}{check}]
This chapter showed that ``agent design'' is not a choice between a ``right'' and a ``wrong'' pattern, but a conscious choice from a \textcolor{textpurple}{spectrum of trade-offs}: between controllability (a fixed workflow) and flexibility (full autonomy), between reactivity (\lr{ReAct}) and coherence (\lr{Plan-and-Execute}), between simplicity and robustness against errors. The next chapter takes these patterns one step further: when \textcolor{textpurple}{one} agent is not enough, and we must coordinate several independent, specialized agents.

\end{tcolorbox}

\section{Engineering the Execution Cycle and Agent Observability}

In a real environment an agent may face tool failure, a late response, incomplete output, or an external state change. Therefore agent execution should be designed as an explicit state machine. Common states include goal receipt, planning, action execution, waiting for a result, observation evaluation, plan correction, approval request, and termination. Transitions between states must have a clear condition, and every transition should be recorded in the event log.

\subsection{Budget and Stopping Criterion}

An agent should not remain unbounded in the decision loop. For each run, budgets for the number of steps, time, tokens, tool calls, and cost are defined. Stopping can occur because of reaching the goal, exhausting the budget, action repetition, unrecoverable failure, or the need for a human decision. Loop detection can be done by comparing recent actions, state IDs, and tool output.

\subsection{Evaluating Plan Quality}

Merely generating a seemingly logical plan is not enough. A plan must be checked for goal coverage, dependency ordering, tool feasibility, cost, and risk. After execution, the difference between the observed result and the expected result should also be measured. If the plan is revised, the reason for the revision should be traceable; for example, a tool failure, new evidence, or the violation of a precondition.

\subsection{Essential Tests}

The agent test suite should include the success path, an unavailable tool, an invalid tool response, contradictory data, an ambiguous goal, a repeated action, an attempt to bypass permission, and emergency stop. Simulated tests are useful for reproducibility, but before release a limited test in the real environment should also be run.

\section*{Engineering Extension: Agent Control-Flow Patterns}
\subsection*{Choosing a Pattern by Problem Structure}
A chain suits a linear, predictable process; ReAct is useful when observing a tool's result affects the next decision; Plan-and-Execute suits multi-stage goals that permit initial planning; the reviewer/executor pattern can reduce errors but adds cost and latency. No pattern is the permanent winner.
\subsection*{Containing Loops and Failure}
For every cycle, set a step cap, a retry cap, a deadline, and a progress criterion. Retrying is suitable only for transient errors and safe operations; repeating a non-idempotent operation can multiply the side effect. A tool failure should be converted into a definite status such as retryable, terminal, or needs-human.
\begin{keybox} Define the stopping criterion from the start: goal met, insufficient evidence, budget exhausted, tool failed, or human approval needed. \end{keybox}

\chapter{Multi-Agent Systems}

\begin{tcolorbox}[brutal={cyan!25}{cyan}{About This Chapter}{info-circle}]
In the previous chapter, we briefly saw the \textcolor{textpurple}{\lr{Orchestrator-Workers}} pattern, a simple example of how several \lr{LLM}s can cooperate. This chapter turns that idea into a complete, independent field: \textcolor{textpurple}{why are several agents better than one powerful agent at all? What architectures exist for organizing them? And how exactly do they ``talk'' to each other?}

\end{tcolorbox}

\needspace{9\baselineskip}
\section{Why Multiple Agents?}
\begin{tcolorbox}[brutal={red!20}{red}{A Recall of a Mathematical Problem from the Previous Chapter}{exclamation-circle}]
A reminder from the appendix of the agent architecture chapter: we showed that as the number of tools/responsibilities available to a single agent increases, selection accuracy \textcolor{textred}{systematically decreases} (because of greater competition in the denominator of the \lr{Softmax} normalization). A ``do-everything'' agent that must be able to do web search, data analysis, code writing, and content review simultaneously is exposed to exactly this problem; its system prompt must describe all these capabilities at once (a recall from the agent harness chapter: competition for a limited context budget).

\end{tcolorbox}

\begin{tcolorbox}[brutal={lime!30}{lime}{Four Main Reasons for Dividing into Several Agents}{check}]
\begin{itemize}
\item \textbf{Specialization (\lr{Specialization}):} each agent has its own focused system prompt and limited, relevant tools, exactly solving the problem above by dividing the cognitive load.
\item \textbf{Parallelism (\lr{Parallelism}):} independent subtasks can be carried out simultaneously by different agents, a direct recall of the \lr{Parallelization} pattern of the previous chapter.
\item \textbf{Robustness (\lr{Robustness}):} if one agent fails or makes a poor decision, the overall system can compensate for this local error (with the voting mechanisms we see below); redundancy, at the price of greater computational cost.
\item \textbf{Modularity (\lr{Modularity}):} independent development, testing, and upgrading of each agent without rewriting the whole system, a classic software engineering principle applied to agent architecture.
\end{itemize}

\end{tcolorbox}

\needspace{9\baselineskip}
\section{Multi-Agent Architectures}
\subsection{Centralized}
\begin{tcolorbox}[brutal={cyan!25}{cyan}{A Direct Recall of the \lr{Orchestrator-Workers} Pattern}{info-circle}]
A central ``orchestrator'' agent controls all decisions about dividing the work and combining the final results; the ``worker'' agents do not communicate directly with each other and interact only through the orchestrator, the simplest architecture to implement and debug, but the orchestrator is a \textcolor{textgreen}{single point of failure (\lr{Single Point of Failure})} and a potential computational bottleneck.

\end{tcolorbox}

\subsection{Decentralized}
\begin{tcolorbox}[brutal={cyan!25}{cyan}{No Central Controller}{info-circle}]
Agents communicate directly with one another (peer-to-peer), with no central agent making final decisions. This architecture solves the single-point-of-failure problem, but the \textcolor{textblue}{communication} cost (the number of messages needed for coordination) can become far greater; you will see the precise analysis of this cost in this chapter's appendix.

\end{tcolorbox}

\subsection{Hierarchical}
\begin{tcolorbox}[brutal={cyan!25}{cyan}{A Scalable Combination of Both}{info-circle}]
A natural generalization of the centralized architecture: instead of a single-level orchestrator communicating directly with \textcolor{textpurple}{all} workers (which for a very large number of agents becomes a bottleneck itself), several levels of orchestrators are formed: a senior orchestrator manages several mid-level orchestrators, and each of those manages a small group of specialized workers. Exactly the organizational pattern seen in large human companies, and, mathematically, it improves the communication cost dramatically compared with a fully centralized or fully decentralized architecture.

\end{tcolorbox}

\subsection{Swarm}
\begin{tcolorbox}[brutal={yellow!40}{yellow}{Emergent Behavior from Simple Local Rules}{lightbulb}]
Inspired by collective behavior in nature (ant colonies, flocks of birds): a \textcolor{textblue}{very large} number of simple agents, with no central orchestrator and often even without direct communication, act merely by following a few simple local rules (which we see fully below in the \lr{Stigmergy} discussion), and \textcolor{textblue}{intelligent behavior at the level of the whole system} emerges from the interaction of these simple agents as an emergent phenomenon (not directly programmed).

\end{tcolorbox}

\needspace{9\baselineskip}
\section{Coordination Mechanisms}
\subsection{Shared State}
\begin{tcolorbox}[brutal={cyan!25}{cyan}{A Shared ``Whiteboard''}{info-circle}]
All agents have read/write access to a shared memory space (a \lr{Blackboard}); each agent writes its own results or findings in this space and can read the findings of other agents. This pattern is examined in full detail in Chapter 22 of this series (memory in multi-agent systems).

\end{tcolorbox}

\subsection{Message Passing}
\begin{tcolorbox}[brutal={cyan!25}{cyan}{Direct, Point-to-Point Communication}{info-circle}]
Instead of a shared space, agents send \textcolor{textorange}{specific, targeted} messages directly to one another, like an email messaging system among agents, with the advantage that each agent sees only the information actually sent to it (better control over the context budget, agent architecture chapter), but at the cost of a more careful design of the information-flow routes.

\end{tcolorbox}

\subsection{Planning and Decomposition}
\begin{tcolorbox}[brutal={lavender!40}{purple}{A Direct Recall from the Previous Chapter}{pen}]
One agent (or a central orchestrator) decomposes the overall goal into subtasks and assigns each to a specialized agent, exactly the \textcolor{textpurple}{\lr{Orchestrator-Workers}} and \textcolor{textpurple}{\lr{Plan-and-Execute}} patterns we saw in full detail in the previous chapter, now as a formal coordination mechanism at the multi-agent level.

\end{tcolorbox}

\subsection{Voting and Consensus}
\begin{tcolorbox}[brutal={lime!30}{lime}{Combining Independent Viewpoints, a Pattern We Have Seen Throughout This Series}{check}]
Several agents work independently on one problem and their results are combined by a voting or consensus mechanism, exactly the mathematical principle of \textcolor{textgreen}{Condorcet's jury theorem} (the prompt engineering chapter, with the full proof in that chapter's appendix), which showed that combining several independent, ``better than chance'' decisions increases final accuracy exponentially. If the combination requires ranking (not just simple majority voting), the same \textcolor{textgreen}{\lr{RRF}} formula (the advanced retrieval methods chapter) can also be used directly.

\end{tcolorbox}

\subsection{Market-Based}
\begin{tcolorbox}[brutal={cyan!25}{cyan}{Agents as Economic Actors}{info-circle}]
Inspired by economics: each agent submits a ``bid'' for performing a subtask (based on its own estimate of computational or time cost, or its confidence in its ability to do the task correctly), and the task is assigned to the agent with the best bid, a simple \textcolor{textblue}{auction (\lr{Auction})} mechanism that automatically routes tasks to the agents that (by their own estimates) are best suited to them.

\end{tcolorbox}

\subsection{Stigmergy}
\begin{tcolorbox}[brutal={yellow!40}{yellow}{Indirect Coordination through the Environment}{lightbulb}]
Directly inspired by ant behavior: ants do not ``talk'' to each other directly, but each, along its path, leaves some pheromone (a chemical signal) in the environment; other ants see these signals and adjust their behavior accordingly, \textcolor{textblue}{coordination without direct communication}, only through a shared change in the environment. In multi-agent AI systems, this can be implemented as a shared workspace (such as a code repository or a shared document) in which each agent records its changes, and other agents, with no need for direct messages, see these changes and react to them.

\end{tcolorbox}

\needspace{9\baselineskip}
\section{Communication Protocols}
\subsection{Structured Message Formats}
\begin{tcolorbox}[brutal={cyan!25}{cyan}{A Recall of the Tool Schema, Previous Chapter}{info-circle}]
Exactly like the \lr{JSON} schema for defining tools (agent architecture chapter), messages between agents usually have a specific, structured format as well: sender, receiver, message type, and main content, so that each agent can reliably parse and process incoming messages.

\end{tcolorbox}

\subsection{Performative Types}
\begin{tcolorbox}[brutal={lavender!40}{purple}{Rooted in Speech Act Theory}{pen}]
Standards such as \lr{FIPA-ACL} (developed before the \lr{LLM} era, in classical research on software agents) label each message with an explicit \textcolor{textpurple}{performative type (\lr{Performative})}, such as \lr{\texttt{inform}} (informing of a fact), \lr{\texttt{request}} (requesting that something be done), \lr{\texttt{propose}} (proposing a solution), \lr{\texttt{accept}}/\lr{\texttt{reject}} (accepting or rejecting a proposal). This explicit labeling helps the message receiver immediately understand the \textcolor{textpurple}{communicative intent} of the message, without needing complex analysis of raw natural language.

\end{tcolorbox}

\subsection{Context Sharing}
\begin{tcolorbox}[brutal={orange!30}{orange}{A Critical Design Decision: How Much Should Be Shared?}{exclamation-triangle}]
A reminder from the agent architecture chapter, the context budget discussion: if each agent receives the \textcolor{textorange}{entire} history of all other agents, its context budget quickly saturates (and, per the \lr{Transformer} architecture chapter, attention dilution occurs). The usual solution: each agent receives only a \textcolor{textorange}{targeted summary} of what is actually needed for its current task, again, the same contextual compression principle (retrieval optimization chapter), this time applied at the level of inter-agent communication.

\end{tcolorbox}

\needspace{9\baselineskip}
\section{Agent-to-Agent Communication, or \lr{A2A}}
\subsection{Motivation: The Same \lr{MCP} Problem, This Time among Agents}
\begin{tcolorbox}[brutal={red!20}{red}{A Direct Recall of the Combinatorial Problem of the Previous Chapter}{exclamation-circle}]
A reminder from the agent architecture chapter, the motivation for \lr{MCP}: without a shared standard, connecting $N$ agent frameworks to $M$ tools required $O(NM)$ integrations. Exactly the same problem recurs when, instead of ``agent to tool,'' we talk about \textcolor{textred}{``agent to agent''}: if agents built by different teams or companies (each with its own internal framework and message format) want to cooperate, without a shared protocol every pair of agents needs a custom integration.

\end{tcolorbox}

\subsection{Google's \lr{A2A} Protocol}
\begin{tcolorbox}[brutal={cyan!25}{cyan}{A Complementary Standard, Not a Rival, to \lr{MCP}}{info-circle}]
The \lr{A2A} protocol (introduced by Google, 2024) follows exactly the philosophy of \lr{MCP}, but one layer higher: \textcolor{textblue}{\lr{MCP} standardizes ``agent to tool'' communication; \lr{A2A} standardizes ``agent to independent agent'' communication}, two complementary, not rival, standards, each covering a different level of integration of the AI agent ecosystem.

\end{tcolorbox}

\subsection{Communication Patterns}
\begin{plainbox}{red!20}{red}
\begin{itemize}
\item \textbf{Request-Response (\lr{Request-Response}):} the simplest pattern; one agent sends a request and waits for a complete answer.
\item \textbf{Publish-Subscribe (\lr{Publish-Subscribe}):} one agent publishes events; any other agent ``subscribed'' to that type of event receives it, without the sender needing to know exactly who the recipients are (a conceptual similarity to \lr{Stigmergy} above, but with a more explicit subscription layer).
\item \textbf{Streaming (\lr{Streaming}):} for long tasks, instead of waiting for one complete final response, partial results are sent gradually and continuously, exactly the \lr{Streaming} principle we saw in the decoding chapter and the \lr{RAG} hands-on workshop chapter (latency optimization), now at the level of inter-agent communication.
\end{itemize}

\end{plainbox}

\subsection{Agent Discovery and Routing}
\begin{tcolorbox}[brutal={lime!30}{lime}{Generalizing \lr{MCP} Automatic Tool Discovery to the Agent Level}{check}]
A reminder from the agent architecture chapter: the \lr{MCP} client could automatically discover a server's list of tools (\lr{\texttt{list\_\allowbreak{}tools}}). Similarly, in \lr{A2A}, each agent can publish a \textcolor{textgreen}{``capability card'' (\lr{Agent Card})}, a structured description of exactly what this agent can do. An agent seeking help for a particular subtask can search these cards (like a semantic search engine, using the tools of the embeddings chapter and the vector database chapter) and automatically find and route to the most suitable collaborating agent for that specific task.

\end{tcolorbox}

\needspace{6\baselineskip}

\section{Theoretical Foundations of Multi-Agent Systems}

A multi-agent system (\lr{Multi-Agent System}) is a set of relatively autonomous agents operating in a shared environment, affecting one another or the environment, and making decisions to achieve individual or collective goals. Autonomy does not mean the absence of all communication; it means that each agent owns part of its state, policy, resources, or decision-making authority. The main problem in this field is not merely running several models simultaneously; it is the mutual dependence of decisions and their collective consequences.

From the viewpoint of game theory, each agent can have its own utility function. In a strategic game, the set of agents, the permitted actions, and the payoff function are specified:
\[
\mathcal{G}=(N,\{A_i\}_{i\in N},\{u_i\}_{i\in N})
\]
where $N$ is the set of agents, $A_i$ is the action space of agent $i$, and $u_i$ is that agent's utility function. In cooperative problems, the goal can be maximizing social utility or minimizing total cost; in competitive problems, each agent may have an independent and even conflicting utility. Therefore ``coordination'' does not always mean ``complete agreement.''

In cooperative systems, agents share a common goal and may receive a team reward. In competitive systems, agents compete for limited resources. In mixed systems, each agent may cooperate within one coalition and compete against another. The design of the communication protocol and the reward function must be compatible with this incentive structure; otherwise, locally rational behavior can lead to an undesirable collective outcome.

\section{Centralized, Decentralized, and Distributed: The Difference between Architectures}

In a centralized architecture, a coordinator gathers as much of the whole state as possible, assigns tasks, and integrates the agents' outputs. This pattern has simpler controllability, policy-making, and auditing, but the coordinator can be a performance bottleneck and a single point of failure. In a decentralized architecture, each agent decides on the basis of local observation and messages received; this approach has potentially greater resilience and scalability, but state consistency and conflict resolution become harder.

A distributed architecture is not necessarily decentralized: the execution components may be spread across several machines while the decision policy remains under the control of a single coordinator. Likewise, being decentralized does not mean having no temporary leader; some protocols elect a leader, but authority and state are distributed at the system level among several nodes.

\begin{center}
\begin{tabular}{|p{3cm}|p{5cm}|p{5cm}|}
\hline
\textbf{Dimension} & \textbf{Centralized} & \textbf{Decentralized} \\
\hline
Decision-making & The main coordinator & Local agents and their interactions \\
\hline
View of the state & Usually more global & Often local or partial \\
\hline
Bottleneck & Possible load concentration in the coordinator & Communication cost and convergence \\
\hline
Fault tolerance & Sensitive to failure of the central point & Part of the network can keep working \\
\hline
Design complexity & Simpler at the start, harder at scale & Harder to design and to analyze collective behavior \\
\hline
\end{tabular}
\end{center}

\section{Agent-to-Agent Messaging and the Meaning of a Protocol}

A message between agents should be more than a free text string. A dependable message usually has a sender, receiver, conversation ID, message type, task ID, structured content, expiry time, and tracing information. The message type specifies whether the sender is informing, requesting, proposing, accepting, rejecting, asking, or announcing completion. This distinction prevents an agent from confusing a proposal with a binding command or a report with confirmation that the work was done.

In classical standards such as \lr{FIPA-ACL}, the concept of the speech act (\lr{Speech Act}) is used to determine the communicative force of a message. In modern \lr{LLM}-based systems as well, it is better to exchange messages with an explicit, validatable schema. A conceptual example:
\[
m=\langle sender,receiver,performative,task\_id,payload,deadline\rangle
\]
Message content should follow the principle of least information: an agent should receive only the data needed for its task. This principle both reduces token and bandwidth cost and limits the degree of data exposure.

\section{Coordination, Negotiation, and Task-Allocation Protocols}

Coordination means adjusting the actions of several agents so that interference, duplicated work, and waste of resources are reduced. Negotiation arises when agents agree on resource allocation, scheduling, priority, or sharing of benefits. One classical pattern is the Contract Net Protocol (\lr{Contract Net Protocol}): one agent announces a task; qualified agents submit bids; the announcer evaluates the bids; accepts one bid; and the selected agent reports the result.

To evaluate bids, a cost function can be defined:
\[
J_i=\alpha T_i+\beta C_i+\gamma R_i+\delta Q_i
\]
where $T_i$ is the estimated time, $C_i$ is the computational or financial cost, $R_i$ is the risk, and $Q_i$ is the quality or uncertainty penalty. The weights must be consistent with the system's priorities. If the goal is minimizing time, choosing the fastest agent without regard to quality or risk may produce an unsuitable decision.

\subsection{Task Division and Assignment of Responsibility}

Task division should be based on skill, capacity, access, cost, dependencies, and level of trust. Tasks can be divided into independent parts, sequentially dependent parts, or parts that can run in parallel. For every task, a clear owner, contractual input and output, acceptance criterion, deadline, and failure policy should be defined. Two agents should not modify a shared resource simultaneously without a lock or ownership mechanism.

\section{Conflict Resolution, Consensus, and State Consistency}

Conflict may arise over resources, contradictory data, priorities, or incompatible actions. The solution depends on the nature of the conflict: locking or reservation for exclusive resources; prioritization for a task queue; voting for choice; central arbitration for specialist disputes; and negotiation for allocating limited resources. Each method has its own cost and assumptions.

Consensus in distributed systems is the problem of nodes agreeing on a value or an order of events despite delay and failure. A distinction must be drawn between true consensus in distributed systems and ``voting among several language models'': a majority vote of models creates no theoretical guarantee of Byzantine fault tolerance, because the models' errors may be correlated, the agents may be fed from the same source, and there is no guarantee about the independence of the votes.

In software systems, state consistency can be managed with versioning, event IDs, immutable event logs, optimistic concurrency control, and a conflict-resolution policy. If two agents edit different versions of a document, the system must detect whether the changes can be merged or need arbitration. ``Last write wins'' is simple, but it may silently destroy a previous valid change.

\section{Hierarchical, Network, and Market-Based Architecture}

\subsection{Hierarchical Architecture}

In a hierarchical architecture, the senior agent divides the grand goal into subgoals, and mid-level coordinators distribute the work among executing agents. This structure is suitable for organizations with specialized domains and multistage tasks. Its advantage is separation of responsibility and scope control; its weakness is the latency of messages passing through levels and the possibility of incomplete information transfer.

\subsection{Network Architecture}

In a network architecture, agents can communicate directly with many peers. This structure is suitable for dynamic cooperation and exchange of expertise, but as the number of agents grows, managing conversations, capability discovery, and preventing message cycles becomes harder. To prevent a message storm, rate limits, propagation scope, message TTL, and a group-membership policy must be defined.

\subsection{Market-Based Architecture}

In a market-based architecture, tasks or resources are distributed through price bids, tenders, and competitive allocation. The ``price'' can be real cost, time, token consumption, or a load indicator. This pattern is suitable for dynamic allocation, but if agents misreport their costs or the pricing criterion is incomplete, globally optimal allocation is not guaranteed. In sensitive environments, an agent's bid should be checked against actual capacity and access constraints.

\section{Parallelization, Task Dependencies, and Workflow Management}

Parallelization is beneficial only when parts of the work are independent or their dependency is controlled by a synchronization mechanism. A directed acyclic graph (\lr{DAG}) can represent task dependencies; nodes are tasks and edges are prerequisites. Tasks with no dependency path between them can run simultaneously, while the merge task must start after its prerequisites are complete.

If $T_i$ is the execution time of task $i$, the sequential execution time is approximately $\sum_i T_i$ and the ideal parallel time equals the longest dependency path (\lr{Critical Path}). In practice, the overhead of scheduling, messaging, resource contention, and the merge stage causes:
\[
T_{\text{parallel}}\geq T_{\text{critical path}}
\]
and the actual speedup to be less than the ideal. Amdahl's law also reminds us that the serial part of the work limits the ceiling of acceleration:
\[
S(n)=\frac{1}{(1-p)+p/n}
\]
where $p$ is the parallelizable fraction and $n$ is the number of agents or execution units. Adding more agents, beyond a point, may merely increase cost and complexity.

\section{Fault Tolerance, Recovery, and Dependable Execution Guarantees}

An agent may not respond, respond late, produce incomplete output, lose its tool, or fail to report the execution result. A multi-agent system must treat failure as a normal part of design. Common patterns are timeout, retry with increasing backoff and jitter, the circuit breaker (\lr{Circuit Breaker}), a durable queue, checkpointing, choosing a substitute agent, and handing the task to a human.

Retrying operations with side effects without a unique operation ID is dangerous; a payment or message send might be performed twice. The \lr{Idempotency Key} pattern ensures that repeating a request with the same ID creates no new side effect. A distinction must also be drawn between ``the request was sent,'' ``the request was accepted,'' and ``the operation was finally completed successfully.'' The status of each task is best given an explicit state machine such as \lr{Pending, Running, Succeeded, Failed, Cancelled}.

\section{A Comprehensive Scenario: A Multi-Agent Team for Research and Report Production}

Suppose a system must prepare a documented report on a technology. The coordinator agent analyzes the request and divides it into three tasks: the research agent gathers primary sources and data; the analysis agent compares claims and identifies uncertainty; the writer agent produces the structure of the report; and the reviewer agent checks references, consistency of claims, and writing quality. Each task has structured output with a list of sources, claims, limitations, and completion status.

The coordinator releases the final writing only when the minimum research acceptance criteria are met. If two sources present contradictory results, the disagreement is recorded as a conflict, and the analysis agent must examine the origin of the disagreement, the date of the data, and the measurement method; it should not simply average between the two claims. At the end, the reviewer can send a particular section back for correction, but the number of review rounds and the time budget must be limited so the workflow does not enter an endless loop.

\section{Governance, Security, and Evaluation of a Multi-Agent System}

Multi-agent security covers, besides the security of each agent, the security of interactions. A malicious or faulty agent may spread false information, send duplicate messages, hijack a task, or abuse its excessive access. Agent identity, message authenticity, role-based authorization, rate limiting, audit logging, and separating untrusted data from executable instruction are essential.

For evaluation, measure individual and collective metrics simultaneously: the quality of each output, the completion rate of the whole task, critical time, total cost, message volume, conflict rate, amount of rework, resilience to the removal of one agent, and the degree of human intervention. The comparison should be against a single-agent baseline; if the multi-agent system does not increase quality, or its quality increase is not commensurate with its cost, the added complexity is unjustified. Experiments with random agent removal, artificial message delay, and inconsistent output give a more realistic picture of the system's robustness.

\section{Chapter Summary}

{\small\setlength{\tabcolsep}{4pt}\arrayrulecolor{ink}\setlength{\arrayrulewidth}{1pt}\rowcolors{2}{cream}{white}
\begin{longtable}{|p{\dimexpr 0.3819\linewidth-2\tabcolsep-\arrayrulewidth\relax}|p{\dimexpr 0.5681\linewidth-2\tabcolsep-\arrayrulewidth\relax}|}
\hline
\rowcolor{ink}\textcolor{paper}{\textbf{Concept}} & \textcolor{paper}{\textbf{Role}} \\ \hline
\endfirsthead
\hline
\rowcolor{ink}\textcolor{paper}{\textbf{Concept}} & \textcolor{paper}{\textbf{Role}} \\ \hline
\endhead
Four reasons for multi-agent design & Specialization, parallelism, robustness, modularity \\ \hline
Centralized/\allowbreak{}decentralized/\allowbreak{}hierarchical/\allowbreak{}swarm & A spectrum of architectures trading control against communication cost \\ \hline
Shared state/messages/voting/market/stigmergy & Five different coordination mechanisms, each suited to a particular situation \\ \hline
Performative types (\lr{Performative}) & Explicit labeling of the communicative intent of each message \\ \hline
\lr{A2A} & A standard for communication among independent agents, complementary to \lr{MCP} \\ \hline
\end{longtable}
}

\begin{tcolorbox}[brutal={lime!30}{lime}{A Look at the Road Ahead}{check}]
This chapter built the complete conceptual and architectural framework of multi-agent systems. The next chapter (Part Two) turns this theory into practice, with real implementations of several classic scenarios (the researcher-writer-editor team, the pro-con-judge debate) and an examination of the role design patterns that make these scenarios possible.

\end{tcolorbox}

\section*{Engineering Extension: Theory and Design of Multi-Agent Systems}
\subsection*{The Cost of Coordination and the Limit of Parallelization}
Dividing work among agents is beneficial only when the reduction in computation time exceeds the cost of communication, merging, and conflict resolution. If tasks have strong dependencies, parallel execution may create rework or contradiction. The task dependency graph should be specified before scheduling, and the output merge points defined.
\subsection*{Consensus, Negotiation, and Incentive Mechanisms}
Consensus in an engineered system does not necessarily mean simple voting. It must be clear who has the right to decide, what weight the votes have, what happens in the absence of agreement, and whether the agents have different information or goals. In a market-based architecture, bids of cost/capability are used to allocate work; but manipulation of bids, incomplete information, and monitoring cost must be accounted for in the design.
\subsection*{Fault Tolerance and Tracing}
For each task, record a unique ID, owner, status, deadline, and dependency. An agent's output should carry provenance and version. The failure of one agent should not needlessly halt the whole workflow; a substitution, re-execution, or work-scope reduction policy should be determined in advance.
\begin{keybox} Increasing the number of agents is not in itself an increase in intelligence; the main criterion is the quality of the whole system after subtracting the cost of coordination and merge errors. \end{keybox}

\chapter{Hands-On Implementation of Multi-Agent Systems}

\begin{tcolorbox}[brutal={cyan!25}{cyan}{About This Chapter}{info-circle}]
The previous chapter built the complete theory of multi-agent systems. This chapter, like the \lr{RAG} hands-on workshop chapter, revolves mainly around \textcolor{textpurple}{executable code}: we implement two classic scenarios from scratch, then examine the principles of role design and the complete catalog of multi-agent patterns.

\end{tcolorbox}

\needspace{9\baselineskip}
\section{Implementing a Multi-Agent Scenario: Researcher-Writer-Editor}
\begin{tcolorbox}[brutal={cyan!25}{cyan}{A Classic Example of the Pipeline Pattern (\lr{Pipeline})}{info-circle}]
A reminder from the previous chapter, the \lr{Prompt Chaining} pattern: three specialized agents work in order on one writing task, each with its own system prompt and tools.

\end{tcolorbox}

\noindent\hyperref[code:example-27]{Code appendix, listing 27}\par

\begin{tcolorbox}[brutal={lavender!40}{purple}{Why the Editor Role Also Sees the Researcher's Facts}{pen}]
Note that the \lr{EditorAgent} receives both the writer's draft and the researcher's original facts; this design is deliberate: the editor must be able to check whether, during writing, the writer has unintentionally \textcolor{textblue}{drifted from} the original facts (a kind of faithfulness check, exactly analogous to the \textcolor{textblue}{\lr{Faithfulness}} metric in the \lr{RAGAS} framework, the evaluation chapter); without this access, the editor could only assess the fluency of the text, not its correctness.

\end{tcolorbox}

\needspace{9\baselineskip}
\section{Implementing a Debate Scenario: Pro-Con-Judge}
\begin{tcolorbox}[brutal={cyan!25}{cyan}{A Different Pattern: Constructive Conflict Instead of Linear Cooperation}{info-circle}]
Unlike the scenario above (in which three agents work in order and in coordination), in the debate pattern two agents deliberately take \textcolor{textgreen}{opposing positions}, and a third agent (the ``judge''), after hearing both arguments, makes the final decision, exactly the \lr{LLM-as-Judge} mechanism (the evaluation chapter), but this time for judging between two \textcolor{textgreen}{arguments}, not two fixed \textcolor{textgreen}{answers}.

\end{tcolorbox}

\noindent\hyperref[code:example-28]{Code appendix, listing 28}\par

\begin{tcolorbox}[brutal={orange!30}{orange}{A Subtle Point about This Pattern}{exclamation-triangle}]
A reminder from the prompt engineering chapter, the proof of Condorcet's jury theorem: that proof relied on the \textcolor{textorange}{independence} of the decisions. But in a debate, the pro and con agents \textcolor{textorange}{deliberately} react to each other (they do not act independently); this means Condorcet's independence assumption no longer holds, and the advantage of debate comes from another source: forcing each agent to find the weaknesses of the other side's argument usually improves the overall quality and depth of the final arguments (which the judge sees), even if its mathematical justification differs from independent voting.

\end{tcolorbox}

\needspace{9\baselineskip}
\section{Role Design and Specialization}
\subsection{Defining Roles}
\begin{tcolorbox}[brutal={cyan!25}{cyan}{A Recall and Deepening from the Prompt Engineering Chapter}{info-circle}]
A reminder of the \lr{Role Prompting} discussion: assigning a specific role steers the model's output distribution toward a more relevant subset of style and knowledge. In designing a role for an agent, three components are essential: \textcolor{textorange}{responsibility} (exactly what this agent does), \textcolor{textorange}{boundary} (what it \textcolor{textorange}{must not} do, for instance ``the editor has no right to add new facts, and may only check accuracy and fluency''), and the expected \textcolor{textorange}{output format}.

\end{tcolorbox}

\subsection{Capability-Based Assignment versus Role}
\begin{tcolorbox}[brutal={orange!30}{orange}{A Subtle but Important Distinction}{exclamation-triangle}]
\textcolor{textorange}{Role (\lr{Role})} means the identity and tone of an agent (``you are a strict editor''); \textcolor{textorange}{capability (\lr{Capability})} means which tools the agent actually has (agent architecture chapter). These two are not necessarily the same; one can have two agents with the \textcolor{textorange}{same} toolset but completely different roles (one conservative, the other creative), or conversely, two agents with similar roles but access to different tools. Assigning a task to an agent must consider both dimensions simultaneously; assigning a task requiring web search to an agent whose role is ``researcher'' but who has no access to a search tool is a common, avoidable design error.

\end{tcolorbox}

\subsection{Dynamic Reassignment}
\begin{tcolorbox}[brutal={cyan!25}{cyan}{A Link to \lr{Routing} from the Previous Chapter}{info-circle}]
In more advanced systems, roles can change \textcolor{textblue}{during execution}; for example, if the ``writer'' agent realizes midway that it lacks enough information, the system can dynamically route it (or a new request) to the ``researcher'' role (the same \lr{Routing} pattern, previous chapter), before returning to writing.

\end{tcolorbox}

\subsection{Persona Design}
\begin{tcolorbox}[brutal={lavender!40}{purple}{Consistency of Tone, a Real Practical Challenge}{pen}]
A common problem in long multi-agent systems is ``role bleed'' (\lr{Role Bleed}): an agent that was supposed to be only an editor gradually starts producing new content, or its tone gets mixed with the researcher role. Explicitly repeating the role boundaries at every call (not only once at the start of the conversation), and a direct recall of the previous chapter on managing separate state for each agent, are two effective practical remedies for reducing this problem.

\end{tcolorbox}

\needspace{9\baselineskip}
\section{A Complete Catalog of Multi-Agent Patterns for \lr{LLM}s}
\begin{tcolorbox}[brutal={lime!30}{lime}{A Summary of the Seven Main Patterns, Linked to Each Earlier Chapter}{check}]
\begin{itemize}
\item \textbf{Debate (\lr{Debate}):} the same pattern we implemented above, constructive conflict to improve the quality of reasoning.
\item \textbf{Reflection (\lr{Reflection}):} previous chapter, explicit self-evaluation and course correction.
\item \textbf{Division of Labor (\lr{Division of Labor}):} the \lr{Orchestrator-Workers} pattern, previous chapter, parallel decomposition of a task.
\item \textbf{Pipeline (\lr{Pipeline}):} the same researcher-writer-editor scenario that we implemented above, the \lr{Prompt Chaining} pattern, previous chapter.
\item \textbf{Ensemble (\lr{Ensemble}):} several independent agents perform the same task separately and the results are combined by voting (previous chapter, Condorcet's theorem).
\item \textbf{Teacher-Student (\lr{Teacher-Student}):} a more experienced agent guides and corrects another agent during the execution of a task, a \textcolor{textpurple}{runtime, weight-free} version of knowledge distillation (Chapter 16); instead of transferring knowledge by gradient descent into a fixed smaller model, knowledge is transferred through direct guidance within a single session.
\item \textbf{Red Team (\lr{Red Team}):} one agent deliberately tries to find weaknesses, errors, or security vulnerabilities (the \lr{LLM} challenges chapter) in another agent's output, the multi-agent version of the same self-critique principle of \lr{Constitutional AI} (the evaluation chapter), but with a dedicated agent trained for precisely this adversarial role.
\end{itemize}

\end{tcolorbox}

\needspace{6\baselineskip}

\section{Input and Output Contracts between Agents}

To avoid brittle dependence on free text, each role should have a specific data contract. The researcher's output may include claim, source, source date, short quotation, confidence level, and limitation; the analyst's output, conclusion, method, assumptions, and unresolved items; and the editor's output, section ID, problem, severity, and suggested fix. Contracts should be versioned so that a change in the output structure of one agent does not suddenly break other consumers.

\section{State Management, Task Queues, and Reproducible Execution}

Every task should have a stable ID, status, owner, creation time, deadline, attempt count, versioned input, and recorded output. A durable queue ensures that running tasks are not lost when the coordinator restarts. States should have permitted transitions; for example, a successful task should not return to running without recording a corrective event. For result reproducibility, the model version, prompt, tools, sources, and execution settings are also recorded.

\section{Testing and Observability of a Multi-Agent System}

Unit tests for each agent, contract tests for message exchange, integration tests for the full workflow, and load tests for behavior at the required scale are needed. Failure scenarios should be injected deliberately: a slow agent, an empty response, a contradictory source, a duplicate message, a connection drop, and output outside the schema. Observability metrics include end-to-end trace, time of each stage, message counts, the cost of each agent, the number of retries, and the error-recovery rate. Without a shared correlation ID, connecting events of several agents to a single task becomes difficult.

\section{An Architecture Decision Example: When Should We Not Build Multiple Agents?}

If the task is short, low in ambiguity, and has a fixed execution path, a single agent with limited tools is usually simpler, cheaper, and more reliable. Multiple agents are justified when there are truly distinct specialties, independent parallelization potential, a need for cross-checking, or separate security boundaries. Artificially splitting a simple job among several roles raises messaging, merging, inconsistency, and coordination-error costs without necessarily improving quality.

\section{Chapter Summary}

\begin{tcolorbox}[brutal={lime!30}{lime}{A Final Look}{check}]
This chapter was a practical bridge between the theory of the previous chapter and real code. The key point to take with you: the difference between a \textcolor{textpurple}{good} and a \textcolor{textpurple}{poor} multi-agent system rarely lies in choosing the ``right'' pattern, but in \textcolor{textpurple}{the care taken in designing role boundaries}, \textcolor{textpurple}{correctly managing access to capabilities}, and \textcolor{textpurple}{preventing role bleed}. The next chapter of this series builds the last pillar of agent architecture, memory, in full detail; a pillar that directly affects these multi-agent systems' ability to cooperate effectively over the long term.

\end{tcolorbox}

\section{Dependable Execution of a Multi-Agent Workflow}

In a multi-agent workflow, roles should be defined by deliverable output, not merely titles such as ``researcher'' or ``writer.'' For each role, the input, responsibility, permitted tools, output format, acceptance criterion, and termination condition should be specified. For example, the researcher should deliver claims together with the source and the supporting passage; the writer should produce the first draft based only on the evidence package; and the editor should report inconsistencies, unsourced claims, and structural defects.

\subsection{The Handoff Contract between Roles}

It is best to exchange agent outputs in a structured form. Each message can have a task ID, sender agent ID, status, output data, references, warnings, and a version ID. This contract prevents brittle dependence on free text and enables machine validation. If an agent produces incomplete output, the workflow manager can reassign the same task with corrected context.

\subsection{Dependency, Parallelization, and Merging}

Independent tasks can be run simultaneously, but tasks that depend on each other's output should be represented in a directed acyclic graph. Merging results is also an independent stage: a conflict between two reports should not be resolved by randomly choosing one; the source, time, method, and confidence level should be compared and, if needed, an arbitration task created.

\subsection{Fault Tolerance and Safe Re-execution}

Every task should have a durable state and a recovery point. Transient failure can be handled with backoff and a limited number of attempts; permanent failure should lead to an alternative path or a controlled stop. Re-executing a task must not double its side effects. Finally, the report of the whole workflow should show which agent did what, which evidence it consumed, and why a result was accepted or rejected.

\section*{Engineering Extension: Implementing and Evaluating a Multi-Agent Workflow}
\subsection*{Role Contract and Work Handoff}
Each role should have a mission, input, output, permitted tools, constraints, and termination criterion. Handoff between agents should be structured; a free-form summary alone is not enough. A handoff package may include the goal, findings, evidence, unresolved items, assumptions, and source IDs.
\subsection*{Quality Control of Merging}
The merging agent should expose conflicts between outputs, not average them without reason. For important claims, independent evidence should be requested. Stress tests include disconnection, incomplete response, inconsistent output, message duplication, a malicious agent, and budget exhaustion.
\begin{examplebox} In the researcher, writer, and editor scenario, the researcher should deliver claims with sources; the writer should use only traceable claims; and the editor should separately check the correctness of references and the consistency of the text with the evidence. \end{examplebox}

\section{A Robust Multi-Agent Implementation}
\subsection{The Project Reference Architecture}
Divide a researcher-writer-editor system into independent components: an Orchestrator for planning and workflow control; a work queue for task delivery; a Message Bus for messages; a State Store for durable state; and an Artifact Store for versioned outputs. Each agent should interact with the other components only through the message contract and permitted tools.

\begin{center}
\begin{tikzpicture}[node distance=9mm and 12mm, every node/.style={draw,rounded corners,align=center,font=\small,minimum width=27mm,minimum height=9mm}]
\node[fill=yellow!30] (o) {Orchestrator};
\node[below left=of o,fill=cyan!20] (r) {Researcher};
\node[below=of o,fill=lime!25] (w) {Writer};
\node[below right=of o,fill=pink!25] (e) {Editor};
\node[below=17mm of w,fill=purple!20,minimum width=40mm] (s) {State Store + Artifact Store};
\node[right=of o,fill=orange!25] (q) {Queue / Bus};
\draw[->,thick] (o)--(r);\draw[->,thick] (o)--(w);\draw[->,thick] (o)--(e);
\draw[<->,thick] (r)--(s);\draw[<->,thick] (w)--(s);\draw[<->,thick] (e)--(s);
\draw[<->,thick] (o)--(q);
\end{tikzpicture}
\end{center}

\subsection{Message and State Contract}
Each message should contain at least a message ID, workflow ID, sender, receiver, message type, contract version, parent ID, creation time, and Payload. Model the workflow state with explicit states such as \lr{PENDING}, \lr{RUNNING}, \lr{SUCCEEDED}, \lr{FAILED}, and \lr{CANCELLED}. A state change should have an event record so that, after a restart, the execution of the work can be reconstructed.

\subsection{A Sample Data Contract}
\begin{latin}
\begin{lstlisting}[language=Python]
from dataclasses import dataclass
from typing import Any, Literal

@dataclass
class AgentMessage:
    message_id: str
    workflow_id: str
    sender: str
    recipient: str
    kind: Literal["task", "result", "error", "review"]
    parent_id: str | None
    schema_version: int
    payload: dict[str, Any]
\end{lstlisting}
\end{latin}
In a real system, this contract should be implemented with an executable schema such as JSON Schema or a validated model; a Type Hint alone is not runtime validation.

\subsection{Scheduling, Dependencies, and Parallel Execution}
Independent research tasks can run in parallel; but writing must depend on the research results, and editing must remain tied to a specific version of the draft. For each task, record the preconditions and input Artifact. Running in parallel without recording the input version may lead the editor to review a version different from the approved one.

\subsection{Agent Failure and Recovery}
Divide errors into transient, permanent, validation, resource-limit, and semantic failure. For a transient error, limited Retry with appropriate Backoff is suitable; for a permanent error, the task should move to the Failed state and the Orchestrator's decision should be recorded. A half-finished output must not be published as a successful result. Re-execution should start from the last valid Checkpoint and must not create a duplicated side effect.

\subsection{Reproducibility and Evaluation}
For each run, record the model version, Prompt, tool, Sampling settings, input data, random seed, and run time. Full reproducibility is not always guaranteed with nondeterministic models or external services; the goal is sufficient recording for analysis and approximate reconstruction. Evaluation metrics should include task success, Artifact quality, number of messages, number of Retries, cost, time, human-intervention rate, and the failure rate of each role.

\subsection{Comparing Coordination Architectures}
A centralized architecture has simpler control and auditing, but the Orchestrator is a bottleneck and a potential point of failure. A decentralized architecture can offer more resilience and flexibility, but state consistency, conflict resolution, and observability become harder. A hierarchical architecture suits decomposable tasks; a market-based architecture is useful when agents have different capabilities and costs. The choice should be made through experiments on the real task, not by the number of agents.

\chapter{Memory in Agentic Systems}

\begin{tcolorbox}[brutal={cyan!25}{cyan}{About This Chapter}{info-circle}]
Throughout the agentic AI part of this series, we have referred to ``memory'' many times but deferred its details to this chapter; now the time has come. This chapter builds the last, and perhaps most fundamental, pillar of an agent's architecture: how can a system that is inherently \textcolor{textpurple}{memoryless} (the ``Definitions'' chapter, the \lr{Generative AI} discussion) have a persistent identity, accumulated knowledge, and genuine continuity over time?

\end{tcolorbox}

\needspace{9\baselineskip}
\section{Why Agents Need Memory}
\begin{tcolorbox}[brutal={red!20}{red}{A Recall of a Fundamental Limitation from the \lr{Transformer} Architecture Chapter}{exclamation-circle}]
A reminder from the \lr{Transformer} architecture chapter and the \lr{LLM} challenges chapter: the context window is limited and expensive ($O(n^2)$ cost). A reminder from the agent definitions chapter: the \lr{LLM} itself is a \textcolor{textred}{memoryless} function $P(y|x;\theta)$; nothing survives from one call to the next unless it is \textcolor{textred}{explicitly} included in $x$ (the prompt).

\end{tcolorbox}

\begin{tcolorbox}[brutal={yellow!40}{yellow}{The Vital Distinction: Working Memory versus Persistent Memory}{lightbulb}]
\textcolor{textblue}{Working memory (\lr{Working Memory})} is the content of the current context window: limited, expensive, and completely lost when each session ends. \textcolor{textblue}{Persistent memory (\lr{Persistent Memory})}, conversely, is kept outside the model itself, in an independent storage system (a database, the vector databases chapter): unlimited (in total capacity), cheap (compared with enlarging the context window), and it remains across sessions. The goal of this chapter is to build a precise bridge between the two: how relevant information from persistent memory is ``brought in'' to working memory at the moment of need.

\end{tcolorbox}

\needspace{9\baselineskip}
\section{A Taxonomy of Memory Types}
\begin{tcolorbox}[brutal={cyan!25}{cyan}{Inspired by Human Cognitive Psychology}{info-circle}]
Exactly as in classical research on human memory, an agent's memory is divided into four distinct types.

\end{tcolorbox}

\begin{plainbox}{lime!20}{lime}
\begin{itemize}
\item \textbf{Working memory (\lr{Working Memory}):} the current content of the context window, short-term, volatile, limited to the context budget of the agent architecture chapter.
\item \textbf{Episodic memory (\lr{Episodic Memory}):} recalling \textcolor{textgreen}{specific, past} events, ``the user asked yesterday about a trip to Paris,'' ``in the previous attempt, this tool failed with this argument.'' This memory is tied to a specific moment in time.
\item \textbf{Semantic memory (\lr{Semantic Memory}):} \textcolor{textgreen}{generalized knowledge independent of a particular event}, ``the user is interested in European travel'' (a general inference, not the recollection of one specific conversation). This type of memory is directly the same concept as the \lr{RAG} knowledge base (the \lr{RAG} foundations chapter), but this time, instead of external documents, it is built from the \textcolor{textgreen}{agent's own} interactions.
\item \textbf{Procedural memory (\lr{Procedural Memory}):} ``how-to'' knowledge, learning a procedure or skill (for example ``to answer this kind of question, this sequence of tools usually gives the best answer''), stored either in the model's parameters (fine-tuning, Chapter 15) or in the form of an explicit, reusable script/procedure.
\end{itemize}

\end{plainbox}

\begin{tcolorbox}[brutal={lavender!40}{purple}{Why This Separation Matters Practically for System Design}{pen}]
Each of these four types has \textcolor{textpurple}{different} storage and retrieval requirements: episodic memory must be reviewable in chronological order; semantic memory must be semantically searchable (cosine similarity, the embeddings chapter); procedural memory must be re-invocable and executable. A good memory system usually models these four types \textcolor{textpurple}{separately}, not in one identical, unstructured data store.

\end{tcolorbox}

\section{Short-Term and Long-Term Memory}
\label{sec:short-long-memory}

\begin{tcolorbox}[brutal={cyan!25}{cyan}{Why the Short-Term/Long-Term Distinction Is Necessary}{info-circle}]
The four-way classification of agent memory is better understood when placed alongside the fundamental distinction between short-term and long-term memory in cognitive psychology. Short-term memory refers to the temporary holding of information we need right now to understand a sentence, follow an instruction, or perform a calculation. Long-term memory retains information for a much longer time and can include personal events, general knowledge, and learned skills. These two differ not only in duration of retention; they also differ in capacity, the way of encoding, the way of forgetting, and the way of access.
\end{tcolorbox}

\subsection{Sensory Memory: The First Processing Station}
Sensory memory holds a very short-lived trace of stimuli received from the environment. Before conscious attention decides which information is important, this system lets visual, auditory, and other sensory data remain available for a moment. For example, after seeing a word, its visual trace persists for a very short time; or after hearing a sentence, its acoustic trace helps us link the parts of the sentence together.

In the classical division, the visual trace is called iconic memory (\lr{Iconic Memory}) and the auditory trace echoic memory (\lr{Echoic Memory}). Iconic memory is usually extremely fleeting, whereas the auditory trace can last slightly longer. This stage in itself does not mean understanding or durable storage; it is a kind of initial holding so that the cognitive system has an opportunity to select and process.

From the viewpoint of agent engineering, sensory memory has no direct equivalent in the long-term database. Nevertheless, an agent's raw input, such as a fresh chunk of audio, image, or text, before analysis and selection, plays a role similar to sensory input. The system must decide which part of this stream is worth turning into usable information.

\subsection{Short-Term Memory}
Short-term memory keeps information active for a limited interval, usually from a few seconds to somewhat shorter or longer depending on rehearsal and conditions. For example, when we hear a number and repeat it in our mind until we dial it, we are using short-term memory. If attention is withdrawn from the information and no mental rehearsal occurs, the probability of forgetting increases.

In classical models, the capacity of short-term memory is described as limited. The famous number ``seven, plus or minus two'' comes from Miller's research, but more recent research shows that the effective capacity, depending on the type of task and the way information is grouped, may be lower. So this number should not be regarded as a fixed biological law. The more important concept is the limitation of the resources of active maintenance.

One way to increase efficiency is chunking (\lr{Chunking}). Instead of holding the individual characters of a string, they can be turned into a few meaningful units. For example, the string ``14021403,'' if divided into two familiar years, is easier to hold than eight independent digits. Prior knowledge helps us organize many data items into larger, more meaningful units.

\subsection{Working Memory: Holding Together with Processing}
Working memory should not be regarded merely as another name for short-term memory. Short-term memory emphasizes temporary holding, whereas working memory also includes manipulating and actively processing the information in addition to holding it. When we hold a number in mind and simultaneously add to it, or retain the start of a sentence until we reach its end, working memory is engaged.

In Baddeley's multicomponent model, working memory consists of several mechanisms. The phonological loop (\lr{Phonological Loop}) temporarily holds verbal and auditory information, and mental rehearsal helps maintain it. The visuospatial sketchpad (\lr{Visuospatial Sketchpad}) is used for holding and manipulating visual and spatial information. The central executive (\lr{Central Executive}) directs attention, switches between activities, and allocates limited processing resources. The episodic buffer (\lr{Episodic Buffer}) combines multimodal information into an integrated representation and links it to long-term knowledge.

In a language agent, the context window (\lr{Context Window}) resembles working memory in some respects, since it holds the information the model has access to on the current turn. Nevertheless, the two are not scientifically the same. The context window is a technical limitation in the model's architecture, whereas working memory is a cognitive concept with attention and processing components. An agent can manage the context-window limitation with summarization, retrieval, and external tools; but this does not mean creating human memory in the model.

\begin{tcolorbox}[brutal={yellow!40}{yellow}{A Step-by-Step Example of Agent Working Memory}{lightbulb}]
Suppose the user says: ``Compare the second-quarter sales report with last year's report, and if growth was more than ten percent, write an executive summary.'' The agent must simultaneously keep active the report topic, the time period, the comparison criterion, and the ten-percent condition. Then it must read the data, compute the growth percentage, and compare the result with the condition. This information remains in the active context until the task is finished. If the agent loses it midway, it may produce a wrong or irrelevant report.
\end{tcolorbox}

\subsection{Long-Term Memory}
Long-term memory is designed for retaining information over long periods. Its capacity is far greater than short-term memory, although this does not mean complete, error-free storage of all experiences. Long-term information can be consolidated over time, changed, linked to new knowledge, or become difficult to access.

Memory consolidation (\lr{Memory Consolidation}) refers to the stabilization of newly learned representations. In this process, the initial changes resulting from learning are gradually consolidated in neural networks and their connection to prior knowledge forms. Sleep, repetition, meaning, and the connection of new information to what is already known can affect consolidation. Recall, too, is not merely pulling out a fixed file; in humans, retrieval can be reconstructive, and a memory is sometimes exposed to change when recalled again.

In agent architecture, long-term memory is usually implemented in external storage. A relational database for structured data, a vector database for semantic search, a knowledge graph for relations, and a file or document repository for bulky content can play complementary roles. The choice of technology should follow the type of information and the query pattern, not the attractiveness of a tool's name.

\subsection{The Main Types of Long-Term Memory}
Long-term memory in cognitive psychology is usually divided into two large families: explicit or declarative memory (\lr{Explicit/Declarative}) and implicit or non-declarative memory (\lr{Implicit/Non-declarative}).

\paragraph{Explicit or declarative memory.}
This memory includes information that a person can consciously recall and report on. Declarative memory itself has two important branches:

\textbf{Episodic memory (\lr{Episodic Memory}):} the recollection of specific events that occurred at a particular time and place. Remembering the first day of university, last week's meeting, or an error the agent made in running a tool are examples of this kind of memory. The temporal and spatial context, the order of events, and their relation to the person's experience matter. In agents, recording the time, session ID, acting agent, input, output, and result of each event makes episodic retrieval and analysis more precise.

\textbf{Semantic memory (\lr{Semantic Memory}):} includes concepts, facts, rules, and general knowledge that can usually be used independently of the time and place they were learned. Knowing that water boils at about one hundred degrees Celsius at normal pressure, or that a mathematical function maps an input to an output, are examples of semantic knowledge. In agents, facts extracted from several interactions can become generalized knowledge; of course, this generalization must be stored together with its confidence level, source, and validity period so that a guess is not mistakenly recorded as a definite fact.

\paragraph{Implicit or non-declarative memory.}
This family influences performance and behavior even if a person cannot consciously recount the learning experience. Procedural memory (\lr{Procedural Memory}) is its most important example. Skills such as cycling or performing a learned sequence become procedural with practice. In agents, execution instructions, tested workflows, tool-selection policy, and controlled action patterns can play a similar role; though storing an explicit script is not exactly equivalent to biological procedural memory.

Conditioned learning and priming are also forms related to implicit memory. In conditioning, the link between a stimulus and a response is learned. In priming (\lr{Priming}), prior exposure to a stimulus makes the processing of a subsequent stimulus easier or directional. These concepts are useful for understanding the effect of previous experience on behavior, but in agent design they must be mapped to software mechanisms with caution.

\subsection{Prospective Memory and Autobiographical Memory}
Prospective memory (\lr{Prospective Memory}) refers to remembering to do something in the future; for example, remembering that after receiving a file we must summarize it, or that at the end of the meeting we must send a report. This type of memory has great practical importance for agents, because storing a fact is not enough; sometimes the system must perform an action at a particular time or upon a specific event. Reliable implementation usually requires a scheduler, an event logger, task state, and an approval mechanism.

Autobiographical memory (\lr{Autobiographical Memory}) is a combination of episodic memories and semantic knowledge about a person's life and identity. In a personal agent, a similar concept can be used for storing interaction history, important decisions, current projects, and durable preferences. This memory should avoid sensitive data and unnecessary details and should allow controlled correction, expiry, and deletion.

\begin{tcolorbox}[brutal={lavender!40}{purple}{A Comparative Table of Human and Agent Memory}{pen}]
\small
\begin{tabular}{|p{0.22\linewidth}|p{0.34\linewidth}|p{0.34\linewidth}|}
\hline
\textbf{Memory type} & \textbf{Cognitive function} & \textbf{Example in an agent} \\ \hline
Sensory & Fleeting holding of raw input & A fresh stream of text, audio, or image \\ \hline
Short-term & Temporary holding of information & Keeping several values during one step \\ \hline
Working & Holding together with processing & Following a multi-step instruction in context \\ \hline
Episodic & Recalling a specific event & Recording the result of a session or tool run \\ \hline
Semantic & Generalized knowledge & Verified preferences and facts \\ \hline
Procedural & Skill and how to do things & A workflow and execution policy \\ \hline
Prospective & Remembering a future action & A scheduled or event-based task \\ \hline
\end{tabular}
\end{tcolorbox}

\subsection{Turning Short-Term Experience into Long-Term Memory in an Agent}
An agent-oriented memory architecture should have a clear cycle for transferring information. First, a fresh input is placed in the active context. Then the system evaluates its importance based on recency, repetition, relevance to the goal, reliability, and future consequence. Valuable information is recorded as an event. In the next stage, the agent can summarize several related events and extract a cautious semantic knowledge from them. Finally, the new memory is compared with earlier memories to identify contradictions, outdated versions, and expired information.

For example, if over several sessions the user says that they prefer short, chart-oriented reports, each statement can first be recorded as an episodic event. After repetition and evaluation, the system may construct a semantic preference such as ``the user usually prefers a short report with charts.'' If the user later changes their preference, the semantic memory must be updated and the earlier events should remain merely as history.

\begin{tcolorbox}[brutal={orange!30}{orange}{Warning: Agent Memory Is Not Equivalent to Brain Memory}{exclamation-triangle}]
This taxonomy borrows from cognitive psychology to inspire software architecture design, but one should not conclude that a vector database is the same as the brain's semantic memory or that the context window is the same as human working memory. The similarities are at the level of function and design metaphor. A language agent stores and retrieves data in computational structures and does not by itself reproduce subjective human experience or neural mechanisms.
\end{tcolorbox}

\needspace{9\baselineskip}
\section{Memory Architectures}
\subsection{\lr{RAG}-Based}
\begin{tcolorbox}[brutal={lime!30}{lime}{Directly Using All the Infrastructure We Have Built}{check}]
The simplest and most common memory architecture: each memory (an interaction, a learned fact) is stored as a text chunk, embedded (the embeddings chapter), and kept in a vector database (the vector databases chapter). At the moment of need, with the same \lr{RAG} retrieval mechanism (the \lr{RAG} foundations and advanced retrieval methods chapters), cosine similarity, possibly with re-ranking (the retrieval optimization chapter), the most relevant memories are retrieved into the current context and added to the context window.

\end{tcolorbox}

\subsection{Summarization-Based}
\begin{tcolorbox}[brutal={cyan!25}{cyan}{A Direct Recall from the \lr{RAG} Hands-On Workshop Chapter}{info-circle}]
Instead of storing each interaction raw, the history is periodically \textcolor{textblue}{compressed and summarized} (the same ``running summary'' we saw in the chat-history discussion), suitable for preserving the overall trajectory of a long conversation, but at the cost of losing exact details (which may be needed later).

\end{tcolorbox}

\subsection{Graph-Based}
\begin{tcolorbox}[brutal={cyan!25}{cyan}{A Direct Recall from \lr{Graph RAG}}{info-circle}]
Memories, instead of free text, are stored as entities and relations in a \textcolor{textpurple}{personal knowledge graph} (``user'' —[interested in]$\rightarrow$ ``travel'' —[to]$\rightarrow$ ``Paris''), exactly the \lr{Graph RAG} architecture (the retrieval optimization chapter), this time applied to the personalized memory of an agent, with the same main advantage: the ability to answer \textcolor{textpurple}{multi-hop, relation-oriented} questions about the user that simple text retrieval cannot.

\end{tcolorbox}

\subsection{Key-Value}
\begin{tcolorbox}[brutal={yellow!40}{yellow}{The Simplest Case, for Structured Data}{lightbulb}]
For simple, exact facts (the user's name, preferred language, settings) that need no semantic search, a \textcolor{textblue}{direct key-value store} (\lr{\texttt{user\_\allowbreak{}name: "}}Ali\lr{\texttt{"}}) is far faster and more reliable than vector retrieval, a reminder that the most complex tool is not always the best choice; for exact matching, \lr{BM25} and key-value are often preferable to \lr{DPR} (the advanced retrieval methods chapter).

\end{tcolorbox}

\subsection{\lr{MemGPT}: Operating-System-Style Memory}
\begin{tcolorbox}[brutal={red!20}{red}{A Powerful Metaphor from Classical Computer Science}{exclamation-circle}]
Packer et al. (2023) proposed a clever idea: why not design context-window management exactly like \textcolor{textred}{virtual memory} management in a classical operating system?

\end{tcolorbox}

\begin{plainbox}{orange!20}{orange}
\begin{itemize}
\item \textbf{Main context (\lr{Main Context})} $\approx$ \lr{RAM}: the model's real, limited context window, always immediately available, but expensive and small.
\item \textbf{External context (\lr{External Context})} $\approx$ disk: persistent, nearly unlimited memory, but requiring an explicit operation (a tool call, agent architecture chapter) to ``bring'' into the main context.
\item \textbf{Page fault (\lr{Page Fault}), agent-style:} when the model needs information not present in the main context, it itself, like an operating system, issues a special ``tool call'' to move that part of external memory into the main context (\lr{Page In}), and if the main context fills up, it moves less important parts out (\lr{Page Out}, often after summarization).
\end{itemize}

\end{plainbox}

\begin{tcolorbox}[brutal={lime!30}{lime}{Why This Metaphor Is So Powerful}{check}]
\lr{MemGPT} turns memory management from a \textcolor{textgreen}{static, predesigned} decision (such as the fixed \lr{Sliding Window} of the \lr{RAG} hands-on workshop chapter) into a \textcolor{textgreen}{dynamic, self-managed} one: the model itself, based on momentary need, decides what should stay in working memory and what should be moved to external memory, exactly as an operating system itself decides which memory pages should stay in \lr{RAM}.

\end{tcolorbox}

\needspace{9\baselineskip}
\section{Memory Operations}
\subsection{Write}
\begin{tcolorbox}[brutal={orange!30}{orange}{The First and Most Important Decision: What Is Worth Remembering?}{exclamation-triangle}]
Recording \textcolor{textorange}{everything} (every message, every detail) quickly fills memory with worthless noise, exactly the meaning-conflation problem (the embeddings chapter), but now at the level of an agent's whole history. A good agent must be able to detect which moments are truly ``noteworthy'' (a new user preference, an important error to avoid in the future) as against ordinary, unimportant conversation.

\end{tcolorbox}

\subsection{Read/Retrieve}
A direct recall from the \lr{RAG} foundations chapter and the advanced retrieval methods chapter: the same retrieval mechanisms (sparse, dense, hybrid) that we fully built in those chapters apply directly to an agent's personal memory as well.

\subsection{Update}
\begin{tcolorbox}[brutal={red!20}{red}{A Specific Challenge of Dynamic Memory: Contradiction with the Past}{exclamation-circle}]
Unlike a \lr{RAG} knowledge base (which is usually relatively static, the \lr{LLM} challenges chapter), an agent's memory is \textcolor{textred}{constantly changing}; the user may say, ``Actually, I'm no longer interested in Paris; now I'm interested in Tokyo.'' The memory system must be able to \textcolor{textred}{update or invalidate} the old memory, not merely pile the new memory beside the old, contradictory one (which can later produce contradictory, confusing retrieval).

\end{tcolorbox}

\subsection{Reflect}
\begin{tcolorbox}[brutal={cyan!25}{cyan}{Generating High-Level Insight from Accumulated Memories}{info-circle}]
Beyond mere raw storage and retrieval, the \textcolor{textpurple}{reflection} operation, formulated specifically in the ``generative agents'' architecture of Park et al. (2023), means the agent periodically reviews a set of its raw episodic memories and generates \textcolor{textpurple}{higher-level inferences} (semantic memory) from them, for instance turning ``the user asked three times about Italian restaurants'' into the more general inference ``the user probably likes Italian food,'' without needing to retrieve and analyze these three raw events anew every time.

\end{tcolorbox}

\needspace{9\baselineskip}
\section{Memory for Multi-Turn Conversations}
\begin{plainbox}{blue!20}{blue}
\begin{itemize}
\item \textbf{User modeling (\lr{User Modeling}):} building a persistent profile of the user's preferences, communication style, and context, a combination of episodic memory (specific interactions) and semantic memory (general inferences from those interactions).
\item \textbf{Session continuity (\lr{Session Continuity}):} the ability to ``pick up where we left off'' in a new session, recalling a summary or relevant memories from previous sessions before starting to answer.
\item \textbf{Personalization (\lr{Personalization}):} actively using this accumulated memory to adjust the tone, level of detail, or content of answers, without the user having to explain their preferences anew every time.
\end{itemize}

\end{plainbox}

\needspace{9\baselineskip}
\section{Memory in Multi-Agent Systems}
\subsection{Shared Memory Pools and the Blackboard Architecture}
\begin{tcolorbox}[brutal={cyan!25}{cyan}{A Recall and Completion from the Previous Chapter}{info-circle}]
A reminder from the multi-agent systems chapter, Part One: we briefly introduced the \textcolor{textgreen}{shared state (\lr{Shared State})} mechanism. The \textcolor{textgreen}{blackboard architecture (\lr{Blackboard Architecture})} is the formal, complete version of the same idea: a shared memory space that all agents can write to and read from; no agent is the exclusive owner of this space; each agent adds its own findings to it and can draw on the findings of other agents (who may be working simultaneously and independently), with no need for direct point-to-point communication.

\end{tcolorbox}

\subsection{Consensus and Conflict}
\begin{tcolorbox}[brutal={red!20}{red}{An Unavoidable Problem in Shared Memory}{exclamation-circle}]
If two independent agents simultaneously write \textcolor{textred}{contradictory} information on the blackboard (one says ``the price of \lr{X} is \$100,'' the other ``\$120''), the system needs a \textcolor{textred}{conflict-resolution} mechanism; this can be as simple as ``last write wins,'' or more elaborate, with a specialized agent that identifies the contradictions and resolves them by re-verification (perhaps with a fresh tool call), exactly the \textcolor{textred}{\lr{Evaluator-Optimizer}} pattern of the agent design patterns chapter, but this time in the role of arbiter of shared-memory contradictions.

\end{tcolorbox}

\needspace{9\baselineskip}
\section{Recent Advances}
\begin{plainbox}{orange!20}{orange}
\begin{itemize}
\item \textbf{\lr{CoALA} (\lr{Cognitive Architectures for Language Agents}):} a unified framework (Sumers et al., 2023) that proposes exactly the four-way classification of this chapter (working/episodic/semantic/procedural) as a formal reference architecture for designing language agents, an attempt to bring decades of classical cognitive-architecture research (from before the \lr{LLM} era) into the world of \lr{LLM}-based agents.
\item \textbf{\lr{Mem0}:} a ready-made, pluggable (\lr{Plug-and-Play}) memory layer that implements many of this chapter's patterns (automatic extraction of important memories, intelligent updating, hybrid retrieval) as an independent product/library, reducing the need to build this infrastructure from scratch for every project.
\item \textbf{Sleep-time compute (\lr{Sleep-Time Compute}):} an idea inspired by the role of sleep in consolidating human memory: instead of doing all memory processing (reflection, summarization, compression) at the moment of live interaction with the user (which adds latency), these heavy processes are done during the system's \textcolor{textorange}{idle} periods (similar to nightly sleep), separating the computational cost of memory consolidation from the user's perceived latency.
\item \textbf{\lr{A-MEM}:} agent-oriented memory systems with \textcolor{textorange}{dynamic organization}; instead of a fixed, predesigned memory structure, the organizational structure of the memories itself (categories, links among memories) also evolves and reorganizes over time based on experience.
\end{itemize}

\end{plainbox}

\needspace{6\baselineskip}
\section{Chapter Summary and Summary of the Entire Agentic AI Part}

{\small\setlength{\tabcolsep}{4pt}\arrayrulecolor{ink}\setlength{\arrayrulewidth}{1pt}\rowcolors{2}{cream}{white}
\begin{longtable}{|p{\dimexpr 0.3906\linewidth-2\tabcolsep-\arrayrulewidth\relax}|p{\dimexpr 0.5594\linewidth-2\tabcolsep-\arrayrulewidth\relax}|}
\hline
\rowcolor{ink}\textcolor{paper}{\textbf{Concept}} & \textcolor{paper}{\textbf{Role}} \\ \hline
\endfirsthead
\hline
\rowcolor{ink}\textcolor{paper}{\textbf{Concept}} & \textcolor{paper}{\textbf{Role}} \\ \hline
\endhead
Working/persistent memory & The fundamental distinction between the expensive context window and cheap external storage \\ \hline
Working/\allowbreak{}episodic/\allowbreak{}semantic/\allowbreak{}procedural & A four-way classification inspired by human cognition \\ \hline
\lr{RAG}/summarization/graph/key-value/\lr{MemGPT} & Five implementation architectures, each for a different need \\ \hline
Write/read/update/reflect & The complete cycle of memory operations \\ \hline
Blackboard and conflict resolution & Memory coordination in multi-agent systems \\ \hline
\lr{CoALA/Mem0/Sleep-Time/A-MEM} & Today's research and tooling frontiers \\ \hline
\end{longtable}
}

\begin{tcolorbox}[brutal={lime!30}{lime}{A Final Look at the Whole Agentic AI Part}{check}]
With this chapter, the three pillars of agent architecture introduced in Chapter 17, planning (Chapter 19), tools (Chapter 18), and now memory, have each been built in full depth, and Chapters 20--21 showed how these components are coordinated at the level of \textcolor{textpurple}{several} agents. A final point: none of these concepts, from semantic memory to \lr{MemGPT}, is independent of the mathematical foundation of this series; all are clever combinations of the very tools we built from the first chapter (\lr{Backpropagation}) to the embeddings chapter (cosine similarity) and \lr{RAG} (vector retrieval). Intelligent agents are not magic; they are the careful, layer-by-layer engineering of the same basic mathematical building blocks with which this series began.

\end{tcolorbox}

\section{Memory Life-Cycle Policy and Data Governance}

An agent's memory should not be an unbounded repository of all conversations. Every memory item should have a purpose, source, creation time, last-verified time, sensitivity level, scope of use, and expiry policy. Temporary information for one task is not the same as durable preferences or organizational knowledge. Old or contradictory data must be correctable and invalidatable.

\subsection{Writing Memory with Quality Control}

Before storing, ask: is this data useful for future tasks? Did it come from a trustworthy source? Does it contain sensitive or unnecessary information? Does it conflict with earlier memory? Long-term memory is best updated only after validation and with a compact summary. Automatically storing every sentence both raises retrieval cost and increases the chance of entrenching errors.

\subsection{Retrieval and Access Control}

Memory retrieval should be based on relevance, recency, confidence level, and authorization. One user's or project's memory must not leak into another user's or project's context. The authorization filter should be applied before injecting content into the model's context; removing information after retrieval is too late. For sensitive data, encryption, access logging, a limited retention period, and secure deletion matter.

\subsection{Testing Memory Quality}

Useful metrics include retrieval accuracy, the rate of retrieving obsolete information, conflict rate, the amount of unnecessary information in context, retrieval time, and the rate of leakage across domains. Tests should cover scenarios of preference change, fact correction, requests to be forgotten, data expiry, and unauthorized access. A good memory remembers only what is needed and retrieves it at the right time, with proper authorization and with its provenance.

\section*{Engineering Extension: Agent Memory, Life Cycle, and Governance}
\subsection*{What Should Be Remembered?}
Operational memory serves task state, episodic memory specific experiences, semantic memory durable knowledge, and procedural memory the method of doing work. Storing everything is usually undesirable; repeated, expired, or sensitive information can increase retrieval-quality degradation and privacy risk. Every memory should have provenance, time, confidence level, and expiry time.
\subsection*{Retrieval, Forgetting, and Correction}
Memory retrieval should depend on the task and on authorization. Contradictory memory should be handled with a conflict-resolution policy; for example, newer information should replace the old only if its source and credibility are known. Deletion, correction, and expiry mechanisms should be testable, and their effects should be accounted for in backups and search indexes as well.
\begin{keybox} Good memory is not merely large memory; it is memory that is relevant, fresh, provenance-carrying, minimal, secure, and correctable. \end{keybox}

\part{Production and Security}
\chapter{Inference Engineering and Serving Language Models at Production Scale}
\label{ch:llm-serving}

\section{From Local Execution to a Production Service}
Production inference is not merely running a text-generation function. The system must accept concurrent requests, control input and output length, manage GPU memory, handle errors and request cancellation, and maintain quality of service under variable load. Three basic metrics are:
\begin{itemize}
\item \textbf{Latency:} response time; usually the time to first token and the time between tokens are reported separately.
\item \textbf{Throughput:} the number of requests or tokens processed per unit time.
\item \textbf{Goodput:} the portion of Throughput delivered within the SLO and with acceptable quality.
\end{itemize}

\subsection{Prefill and Decode}
In Prefill, the model processes all the input tokens and builds the KV state. This stage usually has more parallel computation. In Decode, tokens are generated autoregressively and each step depends on the previous one. As a result, the time to first token and the time between tokens behave differently. Reporting a single average Latency number hides this difference.

\subsection{Batching and Continuous Batching}
Static Batching runs several requests in one batch, but requests have different lengths and may finish at different times. Continuous Batching allows new requests to join the running batch at suitable boundaries and finished requests to leave. This increases GPU utilization, but scheduling must account for fairness, priority, and preventing starvation of long requests.

\subsection{PagedAttention and KV Cache Management}
The KV Cache holds the Key and Value vectors for every layer and every token. Contiguous memory allocation for variable-length sequences can cause memory fragmentation and over-reservation. The idea of PagedAttention is to manage the Cache in logical blocks and map them to physical blocks. This design enables more flexible allocation and controlled prefix sharing; but the Cache capacity still depends on the number of layers, the number of KV heads, sequence length, batch size, and numeric precision.

\[
M_{\mathrm{KV}}\approx
2\,L\,B\,T\,n_{\mathrm{kv}}\,d_h\,s
\]
In this approximation, $L$ is the number of layers, $B$ the number of sequences, $T$ the Cache length, $n_{\mathrm{kv}}$ the number of KV heads, $d_h$ the width of each head, and $s$ the number of bytes per element. The factor 2 is for Key and Value. The overhead of blocking, allocation, and buffers is not included in this relation.

\subsection{Model Partitioning and Parallelism}
In Tensor Parallelism, large matrices are split among several accelerators and require collective communication at specific points. Pipeline Parallelism distributes layers across devices and uses Microbatches to reduce idle time. Data Parallelism runs copies of the model on different data and is useful for serving with several Replicas. The choice of method depends on model size, interconnect bandwidth, batch size, and memory limits.

\subsection{vLLM and TGI in Service Architecture}
Frameworks such as vLLM and Text Generation Inference (TGI) provide capabilities for model serving, batch management, token streaming, and parallelism configuration. The choice of product should be matched to the model version, accelerator architecture, model license, API requirements, Observability capability, and operational constraints. The name of a tool alone does not guarantee speed or stability.

\section{Capacity Design and Load Testing}
\subsection{Memory Budget}
Break down device capacity into model weights, KV Cache, activations, Kernel buffers, Runtime memory, and a safety margin. If only the model weights fit in memory, it is not necessarily possible to serve several concurrent requests. Context length and the number of concurrent requests are usually what determine KV Cache consumption.

\subsection{SLOs and Latency Percentiles}
For a service, set a target such as the 95th percentile of time to first token and the 95th percentile of time between tokens. The mean can hide the slow tail. The test load should include short and long requests, short and long outputs, Bursts, request cancellation, and steady traffic.

\subsection{Staged Load Testing}
First record the baseline load; then gradually raise the arrival rate until the point at which the queue grows or the SLO is violated is determined. At each stage record Throughput, P50/P95/P99, request errors, GPU usage, memory, and queue length. Choose the safe capacity below the saturation point so that traffic fluctuation can be absorbed.

\section{A Reference Deployment Pattern}
\begin{center}
\begin{tikzpicture}[node distance=8mm and 10mm,every node/.style={draw,rounded corners,align=center,font=\small,minimum width=27mm,minimum height=8mm}]
\node[fill=cyan!20] (client) {Client};
\node[right=of client,fill=yellow!30] (gw) {API Gateway};
\node[right=of gw,fill=orange!25] (sched) {Scheduler};
\node[right=of sched,fill=purple!20] (engine) {Inference Engine};
\node[below=of sched,fill=lime!25] (obs) {Metrics / Logs};
\node[below=of engine,fill=pink!25] (gpu) {GPU Worker Pool};
\draw[->,thick](client)--(gw);\draw[->,thick](gw)--(sched);\draw[->,thick](sched)--(engine);\draw[->,thick](engine)--(gpu);\draw[->,thick](sched)--(obs);\draw[->,thick](engine)--(obs);
\end{tikzpicture}
\end{center}
The API gateway performs authentication, quota enforcement, and request validation. The Scheduler schedules requests by length, priority, and capacity. The inference engine manages the model and the Cache, and the observability layer records operational data without exposing confidential content.

\section{Operational Checklist}
\begin{itemize}
\item Caps on input and output length and on the time of each request are defined.
\item Request cancellation, connection drop, and Timeout have specified behavior.
\item User quota and concurrency limits are enforced.
\item The model and Tokenizer are loaded with compatible versions.
\item Model loading, Warm-up, and Health Check readiness are separated.
\item Load testing has been run with the real length distribution and sudden load.
\item P95/P99, errors, Throughput, and memory are monitored.
\item A path to roll back to the previous model version exists.
\end{itemize}

\begin{summarybox}
Serving optimization should start with measurement. First determine whether the bottleneck is in Prefill, Decode, inter-GPU communication, KV memory, the request queue, or the network; then choose the appropriate technique.
\end{summarybox}

\chapter{MLOps and the Operational Life Cycle of Language Models}
\label{ch:llm-mlops}

\section{A Traceable Life Cycle}
The LLM life cycle begins with data and experimentation and continues through release, monitoring, retraining, and retirement. Every releasable version should be linked to a set of identifiers: data version, training code, configuration, base model, final weights, Tokenizer, Prompts, RAG index, and evaluation set.

\subsection{Versioning Data, Model, and Prompt}
Versioning the weight file alone is not enough. A change in training data, conversation format, system Prompt, Embedding version, or Retrieval settings can change product behavior. Prepare a release Manifest that records all these dependencies and the Hash or version ID of each.

\subsection{Experiment Tracking and Result Provenance}
For each experiment, record the hypothesis, data, code, settings, Seed, hardware, time, cost, evaluation metrics, and output Artifact. A result obtained without a recorded configuration is neither comparable nor reproducible. The experiment-tracking tool may be local or platform-based; the key principle is completeness of the result's provenance.

\section{A CI/CD Pipeline for LLMs}
\subsection{Quality Gates}
Before release, run format and Schema tests, unit tests of tools, Prompt regression tests, quality evaluation, security tests, and load tests. Failure of any gate should block automatic release or have an exception-approval path.

\subsection{Gradual Release and Rollback}
In a Canary Release, the new version is first given a small share of traffic. Quality, error, Latency, and cost metrics are compared with the previous version. If an alert threshold is crossed, traffic returns to the stable version. For RAG systems, the model version and the index version must be compatible and rollback-capable.

\subsection{Multilayer Regression Testing}
The golden set should cover normal, boundary, multilingual, long, out-of-domain, and malicious queries. Besides the final answer, tool behavior, citation, output format, time, and cost should also be checked. Random or generated tests can broaden coverage, but they are no substitute for reviewed reference examples.

\section{Quality Monitoring and Drift}
\subsection{Technical and Semantic Monitoring}
Technical monitoring includes error rate, Latency, Throughput, GPU usage, queue length, and Timeouts. Semantic monitoring includes the rate of unsupported answers, refusal rate, user satisfaction, task correctness, and shifts in the query distribution. Recording raw user text or responses may create privacy risk; the sampling policy, identifier removal, and retention period should be clear.

\subsection{Data Drift and Concept Drift}
Data Drift refers to a change in the distribution of inputs; Concept Drift occurs when the relation between input and expected answer changes. In LLMs, a change in the knowledge source, users' language, document types, or organizational policy can degrade quality. A Drift alert should lead to sample review and re-evaluation, not automatic and uncontrolled retraining.

\subsection{Human Feedback and the Correction Loop}
Store user feedback with a quality label and the cause of the error; but a thumbs-up or thumbs-down alone is not a valid training label. Selected samples must be reviewed, cleaned, and checked for licensing. Feedback data must not enter Fine-Tuning without filtering.

\section{Cost Control and Governance}
Break cost down into input tokens, output tokens, Embedding, Reranking, search, storage, GPU, and human operations. The cost per successful request and the cost per completed task are more meaningful than the raw cost of each call. Budget and quota should be configurable per user, team, and service.

\subsection{A Table of Minimum Operational Indicators}
\begin{center}
\begin{tabular}{|p{3.4cm}|p{8.3cm}|}
\hline
\textbf{Indicator} & \textbf{Use} \\ \hline
P95 response time & Detecting a poor experience in the latency tail \\ \hline
Tool error rate & Identifying disruption in external dependencies \\ \hline
Cost per successful task & Measuring the real economics of the product \\ \hline
Rate of unsupported answers & Monitoring grounding quality in RAG \\ \hline
Version rollback rate & Measuring release risk and stability \\ \hline
Human intervention rate & Measuring the degree of dependable automation \\ \hline
\end{tabular}
\end{center}

\section{Release Checklist}
\begin{enumerate}
\item The model, Tokenizer, Prompt, data, and index have specified versions.
\item The test set and acceptance criteria were fixed before running.
\item Quality, security, load, and compatibility tests passed.
\item Canary and Rollback have been tested.
\item Dashboards and technical and semantic alerts are active.
\item The service owner, budget, data-retention policy, and incident process are specified.
\end{enumerate}

\chapter{Security and Trustworthiness of LLM-Based Systems}
\label{ch:llm-security}

\section{The Threat Model and Trust Boundaries}
LLM security should be analyzed at the level of the whole system, not only at the level of the Prompt. Assets include confidential data, credentials, authority-bearing tools, the model, the knowledge index, and user outputs. The attacker may be a direct user, the author of a retrieved document, a web source, an external tool, or even a compromised software dependency.

\subsection{Trust Boundaries}
User input, retrieved documents, tool output, web content, and the model's response have different trust boundaries. Model output must not be assumed to be a safe command or valid data. Every transition from model text to a real operation must pass through validation, access control, and execution policy.

\section{Representative Attacks}
\subsection{Direct and Indirect Prompt Injection}
In a direct attack, the user tries to override higher-level instructions or change the model's behavior. In an indirect attack, a malicious instruction is placed in a document, web page, email, or tool output and enters the model's context upon retrieval. Separating data from instruction, restricting tools, and approving sensitive operations are complementary defenses; none alone creates complete immunity.

\subsection{Jailbreak and Policy Bypass}
A Jailbreak tries to bypass the model's restrictions through role rewriting, encoding, splitting a request into several steps, or combined content. The defense must be multilayered: policy at the product layer, tool restrictions in the host code, input and output filters proportionate to risk, and regular testing of attack scenarios.

\subsection{Data Leakage and Disclosure of Information}
Leakage can occur from the Prompt, conversation history, agent memory, Logs, tool output, Cache, or cross-tenant retrieval. Data minimization, tenant isolation, masking sensitive information, access control, and retention limits must be enforced across the whole pipeline. The model should not have access to Secrets that are not necessary for answering.

\subsection{Attacks on RAG}
Poisoned documents may contain hidden instructions, forged claims, or deceptive content. Keep the source, digital signature where possible, owner, date, and trust level of each document. A high ranking does not mean the source is credible; source policy and access control must be independent of semantic similarity.

\section{Defense in Depth}
\subsection{The Principle of Least Privilege and Restricted Tools}
Tools should be task-oriented and restricted. Instead of a general command-execution tool, design specific tools with limited parameters. Separate read and write operations, and require explicit authorization and audit logging for state-changing operations.

\subsection{Sandbox and Execution Isolation}
Untrusted code or files should run in a restricted environment with controlled network, file system, CPU, memory, and time. A Sandbox should be configured with a low-privilege account, a temporary file system, resource limits, and a network egress policy. Logical isolation without real operating-system restrictions is not enough.

\subsection{Input and Output Validation}
Check tool input for type, length, range, and permission. Output must also be Parsed and validated and never converted directly into a Query, HTML, Shell command, or file path. Use parameterized Queries for databases and normalization and directory confinement for file paths.

\subsection{Access Control and Audit Logging}
Authorizations should be enforced on the server side and include user identity, role, resource, type of operation, and request context. An audit event should specify who requested or executed what action, with which agent and tool version. Audit data must be protected against unauthorized modification and must not store sensitive content unnecessarily.

\section{Security Testing and Incident Response}
\subsection{Red Team and Scenario-Based Testing}
The security test set should include attempts to extract confidential instructions, injecting an instruction in a document, cross-tenant access, tool abuse, malicious structured output, leakage from memory, and bypassing rate limits. Each scenario should have preconditions, expected effect, failure criterion, and a retest result.

\subsection{Security Metrics}
Measure the attack success rate, data-exposure rate, unauthorized-operation execution rate, injection-detection rate, and false-blocking rate separately. Increased blocking may reduce usability; therefore the security metric should be analyzed along with false-positive and false-negative rates.

\subsection{Incident Response}
For a security incident, define the path for cutting tool access, revoking credentials, disabling the vulnerable version, preserving evidence, notification, and recovery. After the incident, turn the root cause into a change in code, policy, data, or configuration, and add a regression test.

\begin{warnbox}
The language model is not the authorization authority. Even if the model confidently declares that the user is authorized, the access decision must be made in the host service, based on identity and an auditable policy.
\end{warnbox}

\section{Pre-Production Security Checklist}
\begin{itemize}
\item Tool input and output data are assumed untrusted.
\item Secrets are kept separate from the Prompt, Logs, and conversation memory.
\item Authorizations are enforced on the server side with the principle of least privilege.
\item Tools have a Schema, Timeout, rate limit, and audit logging.
\item Sensitive operations have human approval proportionate to the risk.
\item RAG documents are controlled for provenance, access, and freshness.
\item Tests for Prompt Injection, data leakage, and cross-tenant access have been run.
\item The incident-response path and credential revocation have been tested.
\end{itemize}

\appendix
\chapter*{Appendices Part}
\addcontentsline{toc}{chapter}{Appendices Part}
\markboth{Appendices Part}{Appendices Part}

\chapter{Foundations and Methods of Lexical Vectorization}
\label{app:word-embeddings}

\section{Conventions and Notation}

Throughout the chapter we use the table below. Word indices start from \textbf{zero} (as in programming).

\begin{center}
\small
\begin{tabular}{c p{10.2cm}}
\toprule
Symbol & Meaning \\
\midrule
$|V|$ & Vocabulary size (number of distinct words) \\
$d$ & Vector dimension (e.g., 100 or 300) \\
$\bm W\in\Z^{|V|\times d}$ & The first matrix; its $w$-th row is the vector $\bm v_w$ (in \lr{word2vec}, the ``center/input'' vector) \\
$\bm W'\in\Z^{|V|\times d}$ & The second matrix; its $w$-th row is the vector $\bm u_w$ (in \lr{word2vec}, the ``context/output'' vector) \\
$c,\ o$ & The index of the center word and the index of the true context word \\
$w_1,\dots,w_k$ & The indices of the $k$ negative samples \\
$s$ & The ``score'' (\lr{score}) of a pair: the inner product of two vectors \\
$J$ & The loss function (\lr{loss}) \\
$X_{ij}$ & The co-occurrence of word $i$ and $j$ (only in \lr{GloVe}) \\
$\widetilde{\bm W},\ b,\ \tilde b$ & The second matrix and the biases in \lr{GloVe} \\
\bottomrule
\end{tabular}
\end{center}

\begin{notebox}
In some sources the second matrix is written $\bm W'\in\Z^{d\times|V|}$ (column-wise). We write it row-wise so that ``row $w$'' means ``the vector of word $w$'' for both matrices. This is only a change of display; the content is not different.
\end{notebox}

\section{The Exact Input of the Models}
\label{sec:inputs}

\subsection{First Principle: The Model Sees Indices, Not Words}

The network works only with numbers. Before anything else we build a \textbf{vocabulary} that maps each word to a unique index, and convert the whole text into a sequence of indices.

\begin{exbox}[title={Example 1: From Text to Indices}]
Sentence (a word-for-word gloss of a Persian sentence; the English equivalent is ``The quick fox jumped over the lazy dog''): ``fox \ quick \ over \ dog \ lazy \ jumped''
\begin{center}
\begin{tabular}{c c c c c c}
\toprule
fox & quick & over & dog & lazy & jumped \\
\midrule
$0$ & $1$ & $2$ & $3$ & $4$ & $5$ \\
\bottomrule
\end{tabular}
\end{center}
From now on, for the model the sentence is just $[0,1,2,3,4,5]$.
\end{exbox}

\begin{figure}[ht]
\centering
\begin{adjustbox}{max width=\linewidth}
\begin{tikzpicture}[>=Latex,font=\small,box/.style={draw,rounded corners,align=center,minimum height=0.9cm,minimum width=3.0cm}]
 \node[box,fill=gray!10] (t) at (0,0) {Text\\``fox quick over dog \dots''};
 \node[box,fill=gray!10] (i) at (0,-1.9) {Index sequence\\$[0,1,2,3,4,5]$};
 \draw[->,thick] (t)--(i) node[midway,right,font=\scriptsize] {vocabulary};
 \node[box,fill=blue!10] (w) at (-4.2,-4.2) {Sliding window\\ turned into pairs};
 \node[box,fill=blue!10] (w2) at (-4.2,-6.2) {\lr{word2vec} input\\ $(c,\,o,\,w_1..w_k)$};
 \draw[->,thick] (i)--(w); \draw[->,thick] (w)--(w2);
 \node[box,fill=green!10] (g) at (4.2,-4.2) {Matrix $X$\\ (one pass)};
 \node[box,fill=green!10] (g2) at (4.2,-6.2) {\lr{GloVe} input\\ $(i,\,j,\,X_{ij})$};
 \draw[->,thick] (i)--(g); \draw[->,thick] (g)--(g2);
 \node[font=\footnotesize\bfseries,blue!60!black] at (-4.2,-7.2) {Several index pairs ($k$ negatives during training)};
 \node[font=\footnotesize\bfseries,green!40!black] at (4.2,-7.2) {Nonzero triples of the matrix};
\end{tikzpicture}
\end{adjustbox}
\figcap{The path from text to the input of each model. In the end both models receive only indices (integers) and, in \lr{GloVe}, a real number $X_{ij}$.}
\label{fig:pipeline}
\end{figure}

\subsection{The Input of \lr{Skip-gram}}

A \lr{Skip-gram} training example is built from these components:
\begin{center}
\fbox{\parbox{0.9\linewidth}{\centering
$\big(\underbrace{c}_{\text{center index}},\ \underbrace{o}_{\text{true context index}},\ \underbrace{w_1,\dots,w_k}_{\text{negative indices (only in \lr{NEG})}}\big)$}}
\end{center}
The pair $(c,o)$ comes from the text with a sliding window; the negative indices \emph{are not part of the data} and are sampled at each step from the noise distribution $P_n(w)\propto f(w)^{3/4}$. For the full \lr{softmax} only $(c,o)$ is needed.

\begin{exbox}[title={Example 2: All Input Pairs with $c=1$}]
With window radius $1$ over the sentence of Example 1, these $(c,o)$ pairs are built:
\begin{center}
\small
\begin{tabular}{c c c c c c c c c c}
\toprule
$(0,1)$ & $(1,0)$ & $(1,2)$ & $(2,1)$ & $(2,3)$ & $(3,2)$ & $(3,4)$ & $(4,3)$ & $(4,5)$ & $(5,4)$ \\
\bottomrule
\end{tabular}
\end{center}
A complete \lr{NEG} example with $k=2$ could be $(c,o,w_1,w_2)=(0,\,1,\,3,\,4)$, meaning center ``fox,'' true context ``quick,'' negatives ``dog'' and ``lazy.''
\end{exbox}

\subsection{The Input of \lr{CBOW}}
In \lr{CBOW} the direction is reversed: the input is the \emph{set} of context indices and the target is the center index:
\[
\big(\underbrace{\mathcal C=\{c_1,\dots,c_m\}}_{\text{context indices}},\ \underbrace{o}_{\text{center word (target)}},\ w_1,\dots,w_k\big).
\]
For example, for the center ``over'' ($o=2$) with $c=1$: $\mathcal C=\{1,3\}$ (quick and dog), and $k=2$ negatives such as $\{4,0\}$.

\subsection{``Multiplying by one-hot'' Is Really Selecting One Row}

In texts it is written that the input is a \lr{one-hot} vector $\bm x_c\in\{0,1\}^{|V|}$ and the hidden vector $\bm h=\bm W^\top\bm x_c$. But in implementation no matrix multiplication is ever performed:
\begin{equation}\label{eq:lookup}
\bm v_c=\bm W^\top\bm x_c=\bm W[c,:]\qquad(\text{only row } c).
\end{equation}
\begin{figure}[ht]
\centering
\begin{tikzpicture}[>=Latex,font=\small]
 \foreach \i in {0,...,5} { \draw[fill=gray!8,draw=gray!60] (0,-\i*0.55) rectangle (2.6,-\i*0.55-0.5); }
 \draw[fill=cCtr!40,draw=cCtr,very thick] (0,-0.0) rectangle (2.6,-0.5);
 \node at (1.3,-0.25) {row 0};
 \node[font=\footnotesize] at (1.3,0.4) {$\bm W\in\Z^{6\times 3}$};
 \foreach \i in {0,...,5} {\node[font=\scriptsize,anchor=east] at (-0.1,-\i*0.55-0.25) {$\i$};}
 \node at (4.3,-1.4) {$\bm x_c^{\top}\bm W$};
 \draw[->,very thick] (2.8,-0.25) to[out=0,in=150] (5.6,-1.1);
 \node[draw=cCtr,fill=cCtr!25,rounded corners,minimum width=2.2cm,minimum height=0.55cm] at (7.3,-1.4) {$\bm v_c\in\Z^{3}$};
 \node[font=\footnotesize,gray,align=center] at (5.1,-3.3) {$\bm x_c=[1,0,0,0,0,0]$ for $c=0$:\\ product = copy of row 0};
\end{tikzpicture}
\figcap{Multiplying a \lr{one-hot} vector by the matrix $\bm W$ means selecting the corresponding row (a lookup table, or \lr{embedding lookup}). The same is done for $\bm W'$.}
\end{figure}

\subsection{The Input of \lr{GloVe}}

\lr{GloVe} has no sliding window at training time. First the co-occurrence matrix $X$ is built, and the model's input is the list of \textbf{nonzero triples}:
\[
\big(\underbrace{i}_{\text{word index}},\ \underbrace{j}_{\text{context index}},\ \underbrace{X_{ij}}_{\text{co-occurrence value}}\big)\qquad\text{for every}\ X_{ij}>0.
\]
The values $\log X_{ij}$ and $f(X_{ij})$ are also precomputed and fixed and are part of the ``data,'' not parameters.

\begin{exbox}[title={Example 3: \lr{GloVe} Input Triples (Two Sentences, $c=2$, Weight $1/d$)}]
For the matrix we built in the \lr{GloVe} chapter (the sentence of Example 1 and the sentence ``fox quick jumped''), the nonzero triples (upper half; the other half is symmetric) are these:
\begin{center}
\small
\begin{adjustbox}{max width=\linewidth}
\begin{tabular}{c c c c c c c c c c c c}
\toprule
$(i,j)$ & $(0,1)$ & $(0,2)$ & $(0,5)$ & $(1,2)$ & $(1,3)$ & $(1,5)$ & $(2,3)$ & $(2,4)$ & $(3,4)$ & $(3,5)$ & $(4,5)$ \\
\midrule
$X_{ij}$ & $2$ & $0.5$ & $0.5$ & $1$ & $0.5$ & $1$ & $1$ & $0.5$ & $1$ & $0.5$ & $1$ \\
\bottomrule
\end{tabular}
\end{adjustbox}
\end{center}
Since $X$ is symmetric, each triple appears in both directions, $(i,j)$ and $(j,i)$: a total of $22$ input triples.
\end{exbox}

\subsection{The Input Shape in the Batch Case}

In practice we feed several examples at once. With batch size $B$:

\begin{center}
\small
\begin{tabular}{l l l}
\toprule
Model & Batch inputs & Shape \\
\midrule
\lr{SGNS} & $\bm c,\ \bm o\in\mathbb Z^{B}$ ; \ $\bm N\in\mathbb Z^{B\times k}$ & integer indices \\
\lr{CBOW-NEG} & $\bm C\in\mathbb Z^{B\times m}$ ; $\bm o\in\mathbb Z^{B}$ ; $\bm N\in\mathbb Z^{B\times k}$ & integer indices \\
\lr{GloVe} & $\bm i,\ \bm j\in\mathbb Z^{B}$ ; \ $\bm x\in\mathbb R^{B}$ (and $\log\bm x,\ f(\bm x)$) & integer + real \\
\bottomrule
\end{tabular}
\end{center}
Then, by indexing, we read rows from the matrices; for example in \lr{SGNS}: $\bm V_c=\bm W[\bm c]\in\Z^{B\times d}$, $\bm U_o=\bm W'[\bm o]\in\Z^{B\times d}$ and $\bm U_{\text{neg}}=\bm W'[\bm N]\in\Z^{B\times k\times d}$.

\section{Parameters and Dimensions}

\begin{center}
\small
\begin{tabular}{l l l l}
\toprule
Model & Parameter & Shape & Role \\
\midrule
\multirow{2}{*}{\lr{word2vec}} & $\bm W$ & $|V|\times d$ & the word's vector when it is the \textbf{center} \\
 & $\bm W'$ & $|V|\times d$ & the word's vector when it is the \textbf{context} \\
\midrule
\multirow{4}{*}{\lr{GloVe}} & $\bm W$ & $|V|\times d$ & the ``word'' vector \\
 & $\widetilde{\bm W}$ & $|V|\times d$ & the ``context'' vector \\
 & $\bm b$ & $|V|$ & the word bias \\
 & $\tilde{\bm b}$ & $|V|$ & the context bias \\
\bottomrule
\end{tabular}
\end{center}

The number of parameters: \lr{word2vec} has $2|V|d$ and \lr{GloVe} has $2|V|d+2|V|$. For $|V|=3\times10^5$ and $d=300$, about $1.8\times10^8$ parameters. Note: \textbf{the final product of the work} is still one $|V|\times d$ matrix (rows = word vectors); the second matrix is auxiliary.

\section{Why Do We Have Two Matrices?}
\label{sec:twomat}

\subsection{In \lr{word2vec}}

A word in text plays two different roles: sometimes it is the \emph{center} (what we describe) and sometimes it is the \emph{context} (what is predicted). The score of a pair
\begin{equation}\label{eq:score}
s(c,o)=\bm u_o^\top\bm v_c
\end{equation}
uses two vectors from two different matrices. The reasons for keeping them separate:

\begin{enumerate}
 \item \textbf{The score becomes asymmetric:} with one matrix, $s(c,o)=\bm v_o^\top\bm v_c=s(o,c)$ is always symmetric. With two matrices $\bm u_o^\top\bm v_c\neq\bm u_c^\top\bm v_o$ is possible, and the model can express ``$o$ is suitable for $c$ but $c$ is not suitable for $o$.''
 \item \textbf{The self-pairing problem:} with one matrix, the score of a word with itself, $\bm v_w^\top\bm v_w=\|\bm v_w\|^2\ge0$, is always positive and large; yet a word rarely appears in its own context window. With two matrices, $\bm u_w^\top\bm v_w$ is free and can be small or negative.
 \item \textbf{The matrix-factorization view:} at the optimum, \lr{SGNS} approximates a matrix such as $M_{co}=\mathrm{PMI}(c,o)-\log k$ (the \lr{word2vec} chapter). This means $\bm M\approx\bm W\bm W'^{\top}$, the product of a $|V|\times d$ and a $d\times|V|$ matrix. If there were only one matrix, $\bm W\bm W^\top$ would always be symmetric and positive semidefinite; \lr{PMI} matrices generally are not.
 \item \textbf{The neural network view:} \lr{word2vec} is a two-layer network: the first layer $\bm W$ (from the word to the hidden vector) and the second layer $\bm W'$ (from the hidden vector to the scores of all words). Two layers have two independent weight matrices.
\end{enumerate}

\begin{figure}[ht]
\centering
\begin{tikzpicture}[>=Latex,font=\small]
 \draw[fill=blue!8,draw=blue!60] (0,0) rectangle (3,3);
 \node[align=center] at (1.5,1.5) {$\bm M$\\[2pt] \footnotesize $|V|\times|V|$};
 \node at (3.9,1.5) {$\approx$};
 \draw[fill=cCtr!15,draw=cCtr] (4.7,0) rectangle (6.1,3);
 \node at (5.4,1.5) {$\bm W$};
 \node[font=\scriptsize] at (5.4,-0.35) {$|V|\times d$};
 \node at (6.7,1.5) {$\times$};
 \draw[fill=cNeg!15,draw=cNeg] (7.3,1.6) rectangle (10.3,3.0);
 \node at (8.8,2.3) {$\bm W'^{\top}$};
 \node[font=\scriptsize] at (8.8,1.25) {$d\times|V|$};
\end{tikzpicture}
\figcap{The factorization view: a large $|V|\times|V|$ matrix (for example a shifted \lr{PMI}) is approximated by the product of two thin matrices; so it is natural to have two different matrices.}
\end{figure}

\subsection{In \lr{GloVe}}
In \lr{GloVe} the co-occurrence matrix $X$ is symmetric and the roles of ``word'' and ``context'' are interchangeable ($\bm w\leftrightarrow\widetilde{\bm w}$ and $X\leftrightarrow X^\top$). This same symmetry was needed in the derivation of the model. The two sets of vectors differ only in their \emph{random initialization}; so they can be seen as two independent estimates of a single quantity, and their sum $\bm W+\widetilde{\bm W}$ reduces noise. (In \lr{word2vec} too, sometimes $\bm W+\bm W'$ or just $\bm W$ is taken as the final vector.)

\begin{notebox}
\textbf{Can we take $\bm W'=\bm W$ (shared weights)?} Yes, and this is done in some models (such as language models); but in \lr{SGNS}, for reasons 1 to 3 above, it usually does not give better quality, and the standard method uses two separate matrices.
\end{notebox}
\section{Introduction and Motivation: How Do We Give Words to a Machine?}

Neural networks and machine learning algorithms work only with \emph{numbers}, not ``words.'' So the first question in natural language processing is: \textbf{how do we convert a word into a vector} such that this vector carries ``meaning''?

\subsection{The Simple Method: The \lr{One-hot} Vector and Its Problems}

Suppose our vocabulary (\lr{vocabulary}) has $|V|$ distinct words and each word has a unique number. The \lr{one-hot} representation of word $w_i$ is a vector of length $|V|$ whose entries are all zero except for the $i$-th, which is one:
\[
\bm{x}_{\text{fox}} = [\,1,0,0,0,0,0\,]^\top,\qquad
\bm{x}_{\text{dog}} = [\,0,0,0,1,0,0\,]^\top .
\]

This representation has two fundamental problems:
\begin{enumerate}
  \item \textbf{Very high dimensionality:} real vocabularies have from 100 thousand to several million words; every vector is that long and almost all of it is zero (\lr{sparse}).
  \item \textbf{No notion of similarity:} any two distinct \lr{one-hot} vectors are orthogonal:
  \[
  \bm{x}_i^\top \bm{x}_j = 0 \quad (i\neq j)\quad\Longrightarrow\quad \cos(\bm{x}_i,\bm{x}_j)=0 .
  \]
  that is, from the viewpoint of this representation ``fox'' and ``dog'' are exactly as unrelated as ``fox'' and ``tax''!
\end{enumerate}

\noindent Our goal is a \textbf{dense} (\lr{dense}) and \textbf{low-dimensional} representation (say $d=100$ to $300$) in which synonymous or similarly used words are close to each other.

\begin{figure}[ht]
\centering
\begin{adjustbox}{max width=\linewidth}
\begin{tikzpicture}[scale=1.0,>=Latex]
 \begin{scope}
  \node[font=\small\bfseries] at (2.0,3.9) {\lr{one-hot} representation: all orthogonal, dissimilar};
  \draw[->] (0,0)--(4.2,0); \draw[->] (0,0)--(0,3.4);
  \draw[->,very thick,cNeg] (0,0)--(3.4,0) node[right,font=\scriptsize]{fox};
  \draw[->,very thick,cBlue] (0,0)--(0,2.9) node[above,font=\scriptsize]{dog};
  \draw[->,very thick,cPos] (0,0)--(-1.3,-1.1) node[below,font=\scriptsize]{apple};
  \node[font=\footnotesize,cGray] at (2.1,-1.0) {$\cos=0$ for every pair};
 \end{scope}
 \begin{scope}[xshift=7.2cm]
  \node[font=\small\bfseries] at (2.0,3.9) {dense representation: similarity = closeness};
  \draw[->] (-0.2,0)--(4.4,0); \draw[->] (0,-0.2)--(0,3.4);
  \draw[->,thick,cNeg] (0,0)--(3.2,2.0) node[above right,font=\scriptsize]{fox};
  \draw[->,thick,cBlue] (0,0)--(3.5,1.3) node[right,font=\scriptsize]{dog};
  \draw[->,thick,cPos] (0,0)--(0.7,3.0) node[above,font=\scriptsize]{apple};
  \draw[cGray] (1.2,0.5) arc (22:32:2.2);
  \node[font=\footnotesize,cGray] at (2.5,-0.6) {small angle $\Leftarrow$ high similarity};
 \end{scope}
\end{tikzpicture}
\end{adjustbox}
\figcap{An intuitive comparison of the \lr{one-hot} representation (all words equally dissimilar) and the dense representation (vectors of similar words are close). The figure is schematic.}
\label{fig:onehot}
\end{figure}

\subsection{The Distributional Hypothesis (\lr{Distributional Hypothesis})}

The central idea on which \lr{word2vec} (and nearly all modern language models) is built is this sentence by the linguist \lr{J.R. Firth} (1957):

\begin{defbox}[title={The Distributional Hypothesis}]
``You shall know a word by the company it keeps.''
\\ That is, words that appear in similar contexts have similar meanings.
\end{defbox}

For example, ``dog'' and ``cat'' both come with words like ``bark/meow,'' ``food,'' ``home,'' ``animal,'' ``care.'' So if a model can \textbf{predict a word from its context (or vice versa)}, the vectors of words with the same contexts will inevitably become similar.

\subsection{The Idea of \lr{word2vec}}

\lr{word2vec} (Mikolov et al., 2013) is a family of very simple and fast models that learn word vectors through a ``fake prediction task.'' We are not interested in the predictor itself; what we want is the ``by-product'' of training: \textbf{the weights of the embedding layer}, that is, the word vectors themselves.

The two main architectures:
\begin{itemize}
 \item \textbf{\lr{Skip-gram}:} from the center word, predict its surrounding words (the context).
 \item \textbf{\lr{CBOW} (\lr{Continuous Bag of Words}):} from the surrounding words, predict the center word.
\end{itemize}
and two methods for making training cheaper: \lr{Hierarchical Softmax} and \lr{Negative Sampling}. The focus of this chapter is on \textbf{\lr{Skip-gram} + \lr{Negative Sampling}} (abbreviated \lr{SGNS}), which is the most widely used combination.

\section{Building the Training Data: The Context Window and (Center, Context) Pairs}

The model is trained without human labels; the labels are produced by the text itself (\lr{self-supervised}). We scan the text with a sliding window of radius $c$. For each position $t$, the word $w_t$ is the ``center'' and every word within distance at most $c$ of it (except itself) is a ``context'':
\[
\mathcal{D}=\Big\{(w_t,\,w_{t+j})\;:\; 1\le t\le T,\;\; -c\le j\le c,\; j\ne 0\Big\}.
\]

\begin{exbox}[title={Example 1: Generating Pairs from One Sentence}]
The training sentence (six words):
\begin{center}\large
``fox \quad quick \quad over \quad dog \quad lazy \quad jumped''
\end{center}
With window radius $c=2$.
\end{exbox}

\begin{figure}[ht]
\centering
\begin{tikzpicture}[>=Latex,x=1.65cm,y=1cm]
 \tikzset{wd/.style={draw,rounded corners=2pt,minimum width=1.4cm,minimum height=0.8cm}}
 \node[wd,draw=cPos,very thick,fill=cPos!18] at (0,0) {fox};
 \node[wd,draw=cPos,very thick,fill=cPos!18] at (1,0) {quick};
 \node[wd,draw=cCtr,very thick,fill=cCtr!25] at (2,0) {over};
 \node[wd,draw=cPos,very thick,fill=cPos!18] at (3,0) {dog};
 \node[wd,draw=cPos,very thick,fill=cPos!18] at (4,0) {lazy};
 \node[wd,fill=gray!8] at (5,0) {jumped};
 \foreach \i in {1,...,6} { \node[font=\scriptsize,cGray] at (\i-1,-0.7) {$t=\i$}; }
 \draw[decorate,decoration={brace,amplitude=6pt,mirror},thick,cBlue] (-0.65,-1.15)--(4.65,-1.15) node[midway,below=7pt,font=\small]{window with $c=2$ around ``over''};
 \node[font=\small,cCtr] at (2,1.15) {center word $w_t$};
 \draw[->,cCtr] (2,0.95)--(2,0.5);
 \node[font=\small,cPos] at (0.5,1.0) {context words};
 \node[font=\small,cPos] at (3.5,1.0) {context words};
\end{tikzpicture}
\figcap{The context window with radius $c=2$ around the third word (``over''). Four training pairs are built: (over, fox), (over, quick), (over, dog), (over, lazy). The sentence runs left to right.}
\label{fig:window}
\end{figure}

Sliding the window over all 6 positions yields the following pairs:

\begin{table}[ht]
\centering
\caption{All (center, context) pairs for the example sentence with $c=2$ (18 pairs in total).}
\begin{tabular}{c c l c}
\toprule
$t$ & Center word $w_t$ & Context words (positive) & Number of pairs \\
\midrule
1 & fox & quick, over & 2 \\
2 & quick & fox, over, dog & 3 \\
3 & over & fox, quick, dog, lazy & 4 \\
4 & dog & quick, over, lazy, jumped & 4 \\
5 & lazy & over, dog, jumped & 3 \\
6 & jumped & dog, lazy & 2 \\
\bottomrule
\end{tabular}
\end{table}

\begin{notebox}
\begin{itemize}
 \item Each pair $(c,o)$ is a ``training example'': input = the center word $c$, target output = the context word $o$.
 \item The order of words inside the window is ignored (the model is a ``bag of words''); only \emph{co-occurrence at close distance} matters.
 \item In the original \lr{word2vec} implementation, the effective window radius for each center is chosen randomly from $\{1,\dots,c\}$ (a dynamic window; Section~\ref{sec:tricks}).
\end{itemize}
\end{notebox}
\section{Moving the Window Step by Step over the Sentence (Two Examples: $c=1$ and $c=3$)}
\label{sec:slide}
In this section we ``slide'' the window exactly over the sentence: at each step one word becomes the center, the window $[t-c,\,t+c]$ (clipped at the sentence boundary) is determined, and all pairs of that step are written down. Purple = center, green = context (positive), gray = outside the window.
\begin{center}\large Sentence: ``fox \quad quick \quad over \quad dog \quad lazy \quad jumped'' \end{center}
\subsection{Window with Radius $c=1$}
\paragraph{Step 1: center ``fox''} Window: positions 1 to 2; contexts: quick.
\begin{center}\begin{tikzpicture}[x=1.25cm,y=1cm]
\node[draw=cCtr,very thick,fill=cCtr!30,rounded corners=2pt,minimum width=1.1cm,minimum height=0.7cm,font=\small] at (0,0) {fox};
\node[draw=cPos,very thick,fill=cPos!18,rounded corners=2pt,minimum width=1.1cm,minimum height=0.7cm,font=\small] at (1,0) {quick};
\node[draw=gray!50,fill=gray!6,text=gray,rounded corners=2pt,minimum width=1.1cm,minimum height=0.7cm,font=\small] at (2,0) {over};
\node[draw=gray!50,fill=gray!6,text=gray,rounded corners=2pt,minimum width=1.1cm,minimum height=0.7cm,font=\small] at (3,0) {dog};
\node[draw=gray!50,fill=gray!6,text=gray,rounded corners=2pt,minimum width=1.1cm,minimum height=0.7cm,font=\small] at (4,0) {lazy};
\node[draw=gray!50,fill=gray!6,text=gray,rounded corners=2pt,minimum width=1.1cm,minimum height=0.7cm,font=\small] at (5,0) {jumped};
\draw[cBlue,thick] (-0.55,-0.5)--(1.55,-0.5);
\end{tikzpicture}\end{center}
Pairs (1 pair): (fox, quick). \quad (cumulative total: 1)

\paragraph{Step 2: center ``quick''} Window: positions 1 to 3; contexts: fox, over.
\begin{center}\begin{tikzpicture}[x=1.25cm,y=1cm]
\node[draw=cPos,very thick,fill=cPos!18,rounded corners=2pt,minimum width=1.1cm,minimum height=0.7cm,font=\small] at (0,0) {fox};
\node[draw=cCtr,very thick,fill=cCtr!30,rounded corners=2pt,minimum width=1.1cm,minimum height=0.7cm,font=\small] at (1,0) {quick};
\node[draw=cPos,very thick,fill=cPos!18,rounded corners=2pt,minimum width=1.1cm,minimum height=0.7cm,font=\small] at (2,0) {over};
\node[draw=gray!50,fill=gray!6,text=gray,rounded corners=2pt,minimum width=1.1cm,minimum height=0.7cm,font=\small] at (3,0) {dog};
\node[draw=gray!50,fill=gray!6,text=gray,rounded corners=2pt,minimum width=1.1cm,minimum height=0.7cm,font=\small] at (4,0) {lazy};
\node[draw=gray!50,fill=gray!6,text=gray,rounded corners=2pt,minimum width=1.1cm,minimum height=0.7cm,font=\small] at (5,0) {jumped};
\draw[cBlue,thick] (-0.55,-0.5)--(2.55,-0.5);
\end{tikzpicture}\end{center}
Pairs (2 pairs): (quick, fox), (quick, over). \quad (cumulative total: 3)

\paragraph{Step 3: center ``over''} Window: positions 2 to 4; contexts: quick, dog.
\begin{center}\begin{tikzpicture}[x=1.25cm,y=1cm]
\node[draw=gray!50,fill=gray!6,text=gray,rounded corners=2pt,minimum width=1.1cm,minimum height=0.7cm,font=\small] at (0,0) {fox};
\node[draw=cPos,very thick,fill=cPos!18,rounded corners=2pt,minimum width=1.1cm,minimum height=0.7cm,font=\small] at (1,0) {quick};
\node[draw=cCtr,very thick,fill=cCtr!30,rounded corners=2pt,minimum width=1.1cm,minimum height=0.7cm,font=\small] at (2,0) {over};
\node[draw=cPos,very thick,fill=cPos!18,rounded corners=2pt,minimum width=1.1cm,minimum height=0.7cm,font=\small] at (3,0) {dog};
\node[draw=gray!50,fill=gray!6,text=gray,rounded corners=2pt,minimum width=1.1cm,minimum height=0.7cm,font=\small] at (4,0) {lazy};
\node[draw=gray!50,fill=gray!6,text=gray,rounded corners=2pt,minimum width=1.1cm,minimum height=0.7cm,font=\small] at (5,0) {jumped};
\draw[cBlue,thick] (0.44999999999999996,-0.5)--(3.55,-0.5);
\end{tikzpicture}\end{center}
Pairs (2 pairs): (over, quick), (over, dog). \quad (cumulative total: 5)

\paragraph{Step 4: center ``dog''} Window: positions 3 to 5; contexts: over, lazy.
\begin{center}\begin{tikzpicture}[x=1.25cm,y=1cm]
\node[draw=gray!50,fill=gray!6,text=gray,rounded corners=2pt,minimum width=1.1cm,minimum height=0.7cm,font=\small] at (0,0) {fox};
\node[draw=gray!50,fill=gray!6,text=gray,rounded corners=2pt,minimum width=1.1cm,minimum height=0.7cm,font=\small] at (1,0) {quick};
\node[draw=cPos,very thick,fill=cPos!18,rounded corners=2pt,minimum width=1.1cm,minimum height=0.7cm,font=\small] at (2,0) {over};
\node[draw=cCtr,very thick,fill=cCtr!30,rounded corners=2pt,minimum width=1.1cm,minimum height=0.7cm,font=\small] at (3,0) {dog};
\node[draw=cPos,very thick,fill=cPos!18,rounded corners=2pt,minimum width=1.1cm,minimum height=0.7cm,font=\small] at (4,0) {lazy};
\node[draw=gray!50,fill=gray!6,text=gray,rounded corners=2pt,minimum width=1.1cm,minimum height=0.7cm,font=\small] at (5,0) {jumped};
\draw[cBlue,thick] (1.45,-0.5)--(4.55,-0.5);
\end{tikzpicture}\end{center}
Pairs (2 pairs): (dog, over), (dog, lazy). \quad (cumulative total: 7)

\paragraph{Step 5: center ``lazy''} Window: positions 4 to 6; contexts: dog, jumped.
\begin{center}\begin{tikzpicture}[x=1.25cm,y=1cm]
\node[draw=gray!50,fill=gray!6,text=gray,rounded corners=2pt,minimum width=1.1cm,minimum height=0.7cm,font=\small] at (0,0) {fox};
\node[draw=gray!50,fill=gray!6,text=gray,rounded corners=2pt,minimum width=1.1cm,minimum height=0.7cm,font=\small] at (1,0) {quick};
\node[draw=gray!50,fill=gray!6,text=gray,rounded corners=2pt,minimum width=1.1cm,minimum height=0.7cm,font=\small] at (2,0) {over};
\node[draw=cPos,very thick,fill=cPos!18,rounded corners=2pt,minimum width=1.1cm,minimum height=0.7cm,font=\small] at (3,0) {dog};
\node[draw=cCtr,very thick,fill=cCtr!30,rounded corners=2pt,minimum width=1.1cm,minimum height=0.7cm,font=\small] at (4,0) {lazy};
\node[draw=cPos,very thick,fill=cPos!18,rounded corners=2pt,minimum width=1.1cm,minimum height=0.7cm,font=\small] at (5,0) {jumped};
\draw[cBlue,thick] (2.45,-0.5)--(5.55,-0.5);
\end{tikzpicture}\end{center}
Pairs (2 pairs): (lazy, dog), (lazy, jumped). \quad (cumulative total: 9)

\paragraph{Step 6: center ``jumped''} Window: positions 5 to 6; contexts: lazy.
\begin{center}\begin{tikzpicture}[x=1.25cm,y=1cm]
\node[draw=gray!50,fill=gray!6,text=gray,rounded corners=2pt,minimum width=1.1cm,minimum height=0.7cm,font=\small] at (0,0) {fox};
\node[draw=gray!50,fill=gray!6,text=gray,rounded corners=2pt,minimum width=1.1cm,minimum height=0.7cm,font=\small] at (1,0) {quick};
\node[draw=gray!50,fill=gray!6,text=gray,rounded corners=2pt,minimum width=1.1cm,minimum height=0.7cm,font=\small] at (2,0) {over};
\node[draw=gray!50,fill=gray!6,text=gray,rounded corners=2pt,minimum width=1.1cm,minimum height=0.7cm,font=\small] at (3,0) {dog};
\node[draw=cPos,very thick,fill=cPos!18,rounded corners=2pt,minimum width=1.1cm,minimum height=0.7cm,font=\small] at (4,0) {lazy};
\node[draw=cCtr,very thick,fill=cCtr!30,rounded corners=2pt,minimum width=1.1cm,minimum height=0.7cm,font=\small] at (5,0) {jumped};
\draw[cBlue,thick] (3.45,-0.5)--(5.55,-0.5);
\end{tikzpicture}\end{center}
Pairs (1 pair): (jumped, lazy). \quad (cumulative total: 10)

\begin{notebox}With $c=1$ on this sentence, a total of \textbf{10 pairs} is built (the number of pairs per step: 1, 2, 2, 2, 2, 1).\end{notebox}
\subsection{Window with Radius $c=3$}
\paragraph{Step 1: center ``fox''} Window: positions 1 to 4; contexts: quick, over, dog.
\begin{center}\begin{tikzpicture}[x=1.25cm,y=1cm]
\node[draw=cCtr,very thick,fill=cCtr!30,rounded corners=2pt,minimum width=1.1cm,minimum height=0.7cm,font=\small] at (0,0) {fox};
\node[draw=cPos,very thick,fill=cPos!18,rounded corners=2pt,minimum width=1.1cm,minimum height=0.7cm,font=\small] at (1,0) {quick};
\node[draw=cPos,very thick,fill=cPos!18,rounded corners=2pt,minimum width=1.1cm,minimum height=0.7cm,font=\small] at (2,0) {over};
\node[draw=cPos,very thick,fill=cPos!18,rounded corners=2pt,minimum width=1.1cm,minimum height=0.7cm,font=\small] at (3,0) {dog};
\node[draw=gray!50,fill=gray!6,text=gray,rounded corners=2pt,minimum width=1.1cm,minimum height=0.7cm,font=\small] at (4,0) {lazy};
\node[draw=gray!50,fill=gray!6,text=gray,rounded corners=2pt,minimum width=1.1cm,minimum height=0.7cm,font=\small] at (5,0) {jumped};
\draw[cBlue,thick] (-0.55,-0.5)--(3.55,-0.5);
\end{tikzpicture}\end{center}
Pairs (3 pairs): (fox, quick), (fox, over), (fox, dog). \quad (cumulative total: 3)

\paragraph{Step 2: center ``quick''} Window: positions 1 to 5; contexts: fox, over, dog, lazy.
\begin{center}\begin{tikzpicture}[x=1.25cm,y=1cm]
\node[draw=cPos,very thick,fill=cPos!18,rounded corners=2pt,minimum width=1.1cm,minimum height=0.7cm,font=\small] at (0,0) {fox};
\node[draw=cCtr,very thick,fill=cCtr!30,rounded corners=2pt,minimum width=1.1cm,minimum height=0.7cm,font=\small] at (1,0) {quick};
\node[draw=cPos,very thick,fill=cPos!18,rounded corners=2pt,minimum width=1.1cm,minimum height=0.7cm,font=\small] at (2,0) {over};
\node[draw=cPos,very thick,fill=cPos!18,rounded corners=2pt,minimum width=1.1cm,minimum height=0.7cm,font=\small] at (3,0) {dog};
\node[draw=cPos,very thick,fill=cPos!18,rounded corners=2pt,minimum width=1.1cm,minimum height=0.7cm,font=\small] at (4,0) {lazy};
\node[draw=gray!50,fill=gray!6,text=gray,rounded corners=2pt,minimum width=1.1cm,minimum height=0.7cm,font=\small] at (5,0) {jumped};
\draw[cBlue,thick] (-0.55,-0.5)--(4.55,-0.5);
\end{tikzpicture}\end{center}
Pairs (4 pairs): (quick, fox), (quick, over), (quick, dog), (quick, lazy). \quad (cumulative total: 7)

\paragraph{Step 3: center ``over''} Window: positions 1 to 6; contexts: fox, quick, dog, lazy, jumped.
\begin{center}\begin{tikzpicture}[x=1.25cm,y=1cm]
\node[draw=cPos,very thick,fill=cPos!18,rounded corners=2pt,minimum width=1.1cm,minimum height=0.7cm,font=\small] at (0,0) {fox};
\node[draw=cPos,very thick,fill=cPos!18,rounded corners=2pt,minimum width=1.1cm,minimum height=0.7cm,font=\small] at (1,0) {quick};
\node[draw=cCtr,very thick,fill=cCtr!30,rounded corners=2pt,minimum width=1.1cm,minimum height=0.7cm,font=\small] at (2,0) {over};
\node[draw=cPos,very thick,fill=cPos!18,rounded corners=2pt,minimum width=1.1cm,minimum height=0.7cm,font=\small] at (3,0) {dog};
\node[draw=cPos,very thick,fill=cPos!18,rounded corners=2pt,minimum width=1.1cm,minimum height=0.7cm,font=\small] at (4,0) {lazy};
\node[draw=cPos,very thick,fill=cPos!18,rounded corners=2pt,minimum width=1.1cm,minimum height=0.7cm,font=\small] at (5,0) {jumped};
\draw[cBlue,thick] (-0.55,-0.5)--(5.55,-0.5);
\end{tikzpicture}\end{center}
Pairs (5 pairs): (over, fox), (over, quick), (over, dog), (over, lazy), (over, jumped). \quad (cumulative total: 12)

\paragraph{Step 4: center ``dog''} Window: positions 1 to 6; contexts: fox, quick, over, lazy, jumped.
\begin{center}\begin{tikzpicture}[x=1.25cm,y=1cm]
\node[draw=cPos,very thick,fill=cPos!18,rounded corners=2pt,minimum width=1.1cm,minimum height=0.7cm,font=\small] at (0,0) {fox};
\node[draw=cPos,very thick,fill=cPos!18,rounded corners=2pt,minimum width=1.1cm,minimum height=0.7cm,font=\small] at (1,0) {quick};
\node[draw=cPos,very thick,fill=cPos!18,rounded corners=2pt,minimum width=1.1cm,minimum height=0.7cm,font=\small] at (2,0) {over};
\node[draw=cCtr,very thick,fill=cCtr!30,rounded corners=2pt,minimum width=1.1cm,minimum height=0.7cm,font=\small] at (3,0) {dog};
\node[draw=cPos,very thick,fill=cPos!18,rounded corners=2pt,minimum width=1.1cm,minimum height=0.7cm,font=\small] at (4,0) {lazy};
\node[draw=cPos,very thick,fill=cPos!18,rounded corners=2pt,minimum width=1.1cm,minimum height=0.7cm,font=\small] at (5,0) {jumped};
\draw[cBlue,thick] (-0.55,-0.5)--(5.55,-0.5);
\end{tikzpicture}\end{center}
Pairs (5 pairs): (dog, fox), (dog, quick), (dog, over), (dog, lazy), (dog, jumped). \quad (cumulative total: 17)

\paragraph{Step 5: center ``lazy''} Window: positions 2 to 6; contexts: quick, over, dog, jumped.
\begin{center}\begin{tikzpicture}[x=1.25cm,y=1cm]
\node[draw=gray!50,fill=gray!6,text=gray,rounded corners=2pt,minimum width=1.1cm,minimum height=0.7cm,font=\small] at (0,0) {fox};
\node[draw=cPos,very thick,fill=cPos!18,rounded corners=2pt,minimum width=1.1cm,minimum height=0.7cm,font=\small] at (1,0) {quick};
\node[draw=cPos,very thick,fill=cPos!18,rounded corners=2pt,minimum width=1.1cm,minimum height=0.7cm,font=\small] at (2,0) {over};
\node[draw=cPos,very thick,fill=cPos!18,rounded corners=2pt,minimum width=1.1cm,minimum height=0.7cm,font=\small] at (3,0) {dog};
\node[draw=cCtr,very thick,fill=cCtr!30,rounded corners=2pt,minimum width=1.1cm,minimum height=0.7cm,font=\small] at (4,0) {lazy};
\node[draw=cPos,very thick,fill=cPos!18,rounded corners=2pt,minimum width=1.1cm,minimum height=0.7cm,font=\small] at (5,0) {jumped};
\draw[cBlue,thick] (0.44999999999999996,-0.5)--(5.55,-0.5);
\end{tikzpicture}\end{center}
Pairs (4 pairs): (lazy, quick), (lazy, over), (lazy, dog), (lazy, jumped). \quad (cumulative total: 21)

\paragraph{Step 6: center ``jumped''} Window: positions 3 to 6; contexts: over, dog, lazy.
\begin{center}\begin{tikzpicture}[x=1.25cm,y=1cm]
\node[draw=gray!50,fill=gray!6,text=gray,rounded corners=2pt,minimum width=1.1cm,minimum height=0.7cm,font=\small] at (0,0) {fox};
\node[draw=gray!50,fill=gray!6,text=gray,rounded corners=2pt,minimum width=1.1cm,minimum height=0.7cm,font=\small] at (1,0) {quick};
\node[draw=cPos,very thick,fill=cPos!18,rounded corners=2pt,minimum width=1.1cm,minimum height=0.7cm,font=\small] at (2,0) {over};
\node[draw=cPos,very thick,fill=cPos!18,rounded corners=2pt,minimum width=1.1cm,minimum height=0.7cm,font=\small] at (3,0) {dog};
\node[draw=cPos,very thick,fill=cPos!18,rounded corners=2pt,minimum width=1.1cm,minimum height=0.7cm,font=\small] at (4,0) {lazy};
\node[draw=cCtr,very thick,fill=cCtr!30,rounded corners=2pt,minimum width=1.1cm,minimum height=0.7cm,font=\small] at (5,0) {jumped};
\draw[cBlue,thick] (1.45,-0.5)--(5.55,-0.5);
\end{tikzpicture}\end{center}
Pairs (3 pairs): (jumped, over), (jumped, dog), (jumped, lazy). \quad (cumulative total: 24)

\begin{notebox}With $c=3$ on this sentence, a total of \textbf{24 pairs} is built (the number of pairs per step: 3, 4, 5, 5, 4, 3).\end{notebox}
\begin{center}\begin{tabular}{c c}\toprule window radius $c$ & total number of pairs \\\midrule 1 & 10 \\ 2 (the example of the previous section) & 18 \\ 3 & 24 \\\bottomrule\end{tabular}\end{center}
\section{\lr{Skip-gram} with Full \lr{softmax}}
\label{sec:softmax}

Before we understand \lr{Negative Sampling}, we must know \emph{what it replaces}. So we first write the ``raw,'' exact version of \lr{Skip-gram}.

\subsection{Parameters: Two Embedding Matrices}

For each word of the vocabulary we keep \textbf{two} $d$-dimensional vectors:
\begin{center}
\begin{adjustbox}{max width=\linewidth}
\begin{tabular}{l l l}
\toprule
Symbol & Role & Where stored \\
\midrule
$\bm{v}_w\in\Z^d$ & the ``input'' vector (when $w$ is the \textbf{center}) & row $w$ of the matrix $\bm W\in\Z^{|V|\times d}$ \\
$\bm{u}_w\in\Z^d$ & the ``output'' vector (when $w$ is the \textbf{context}) & row $w$ of the matrix $\bm W'\in\Z^{|V|\times d}$ \\
\bottomrule
\end{tabular}
\end{adjustbox}
\end{center}
So the total number of parameters is $2\,|V|\,d$. For example, with $|V|=3\times10^5$ and $d=300$ we have about 180 million parameters.

\begin{notebox}
Why two vectors? If we had only one vector $\bm v_w$, the score of a word with itself, $\bm v_w^\top\bm v_w=\|\bm v_w\|^2$, would always be positive and large; yet a word rarely appears in its own context window. Two vectors remove this constraint and also make optimization simpler (see Question~\ref{q:two}).
\end{notebox}

\subsection{The Probabilistic Model}

Given the center $c$, we want to model the probability of seeing the context word $o$. The score (\lr{score}) of each word $w$ is an inner product, converted into a probability with \lr{softmax}:
\begin{equation}\label{eq:softmax}
p(o\mid c)=\frac{\exp\!\big(\bm u_o^\top \bm v_c\big)}{\sum_{w\in V}\exp\!\big(\bm u_w^\top \bm v_c\big)} .
\end{equation}

\paragraph{Explanation of the formula.}
\begin{itemize}
 \item The larger $\bm u_o^\top\bm v_c$ is (the more aligned the vectors), the ``more suitable'' $o$ is for center $c$.
 \item $\exp(\cdot)$ makes the score positive and exaggerates differences.
 \item The denominator $Z(c)=\sum_{w}\exp(\bm u_w^\top\bm v_c)$ is called the \textbf{partition function} (\lr{partition function}) and makes the probabilities sum to 1.
\end{itemize}

\begin{figure}[ht]
\centering
\begin{tikzpicture}[>=Latex,node distance=0.55cm,font=\small]
 \tikzset{unit/.style={circle,draw,minimum size=0.42cm,inner sep=0pt}}
 \foreach \i/\col in {1/white,2/white,3/cCtr!60,4/white,5/white} {
   \node[unit,fill=\col] (x\i) at (0,-\i*0.62) {};
 }
 \node at (0,-3.9) {$\vdots$}; \node[unit] (x6) at (0,-4.4) {};
 \node[align=center,font=\footnotesize] at (0,0.3) {\lr{one-hot} input\\$\bm x_c\in\{0,1\}^{|V|}$};
 \foreach \i in {1,2,3} { \node[unit,fill=blue!15] (h\i) at (4.2,-1.0-\i*0.62) {}; }
 \node[align=center,font=\footnotesize] at (4.2,0.3) {hidden layer (embedding)\\$\bm h=\bm v_c\in\Z^d$};
 \foreach \i in {1,2,3,4,5} { \node[unit,fill=orange!20] (y\i) at (8.4,-\i*0.62) {}; }
 \node at (8.4,-3.9) {$\vdots$}; \node[unit,fill=orange!20] (y6) at (8.4,-4.4) {};
 \node[align=center,font=\footnotesize] at (8.4,0.3) {scores $\bm z=\bm W'\bm h$\\ \lr{softmax} $\Rightarrow p(\cdot\mid c)$};
 \foreach \j in {1,2,3} { \draw[cCtr,thick] (x3)--(h\j); }
 \foreach \j in {1,2,3} { \foreach \k in {1,2,3,4,5,6} { \draw[gray!50,thin] (h\j)--(y\k); } }
 \node[font=\footnotesize,cCtr] at (2.1,-0.55) {$\bm W\in\Z^{|V|\times d}$};
 \node[font=\footnotesize,cNeg] at (6.3,-0.55) {$\bm W'\in\Z^{|V|\times d}$};
 \node[draw=red!60!black,thick,rounded corners,dashed,fit=(y1)(y6),inner sep=4pt] {};
 \node[font=\footnotesize,red!60!black,align=center] at (8.4,-5.2) {all $|V|$ outputs\\must be computed!};
\end{tikzpicture}
\figcap{The architecture of \lr{Skip-gram} with full \lr{softmax}. Multiplying the \lr{one-hot} input by $\bm W$ is only ``selecting a row'' (a lookup table); but the output layer produces a score for \emph{all} words of the vocabulary, and the \lr{softmax} needs a sum over all of them.}
\label{fig:arch}
\end{figure}

\subsection{The Objective Function}

We assume the pairs are independent and turn likelihood maximization into minimization of the \textbf{negative log-likelihood}:
\begin{equation}\label{eq:Jfull}
J_{\text{full}}(\theta)=-\frac{1}{T}\sum_{t=1}^{T}\;\sum_{\substack{-c\le j\le c\\ j\neq0}}\log p\big(w_{t+j}\mid w_t\big),
\qquad \theta=\{\bm W,\bm W'\}.
\end{equation}
For one pair $(c,o)$ the cost is
\begin{equation}\label{eq:Lpair}
\ell(c,o)=-\log p(o\mid c)= -\bm u_o^\top\bm v_c+\log\sum_{w\in V}\exp(\bm u_w^\top\bm v_c).
\end{equation}

\subsection{The Gradients (Full Derivation)}

Define $z_w=\bm u_w^\top\bm v_c$ and $p_w=p(w\mid c)=e^{z_w}/Z$. The derivative of the second term of \eqref{eq:Lpair} with respect to $\bm v_c$:
\[
\frac{\partial}{\partial \bm v_c}\log\sum_{w}e^{z_w}
=\frac{1}{Z}\sum_{w}e^{z_w}\,\frac{\partial z_w}{\partial \bm v_c}
=\sum_{w}p_w\,\bm u_w .
\]
So
\begin{align}
\frac{\partial \ell}{\partial \bm v_c}&=-\bm u_o+\sum_{w\in V}p(w\mid c)\,\bm u_w,\label{eq:gradv_full}\\[2pt]
\frac{\partial \ell}{\partial \bm u_w}&=\big(p(w\mid c)-\mathbb 1[w=o]\big)\,\bm v_c\qquad\forall w\in V.\label{eq:gradu_full}
\end{align}

\paragraph{Interpretation.} In \eqref{eq:gradv_full}, the center vector is pulled toward $\bm u_o$ (the correct word) and pushed away from the ``weighted average of all output vectors.'' In \eqref{eq:gradu_full}, \emph{every} word of the vocabulary receives an update: the correct word toward $\bm v_c$ and all other words (in proportion to their probability) away from $\bm v_c$.

\section{The Problem: Why Is the Full \lr{softmax} Expensive?}
\label{sec:bottleneck}

For \emph{each} training pair:
\begin{itemize}
 \item computing $|V|$ inner products of dimension $d$ $\Leftarrow$ $\mathcal O(|V|\,d)$,
 \item updating $|V|$ output vectors according to \eqref{eq:gradu_full} $\Leftarrow$ $\mathcal O(|V|\,d)$.
\end{itemize}

\begin{exbox}[title={Example 2: Estimating the Cost of One Pair}]
With $|V|=10^6$ and $d=300$:
\[
\underbrace{10^6\times 300}_{\text{score multiplications}}+\underbrace{10^6\times 300}_{\text{update}}\approx 6\times10^{8}\ \text{multiply-add operations}\ \text{for one pair}.
\]
If the corpus has 10 billion words and the window is $c=5$ (about 50 billion pairs), training is practically impossible.
\end{exbox}

\begin{figure}[ht]
\centering
\begin{tikzpicture}
\begin{axis}[
  width=0.82\linewidth,height=6.2cm,
  xmode=log,ymode=log,
  xlabel={vocabulary size $|V|$},ylabel={number of multiply-add operations per pair},
  grid=both,grid style={gray!25},
  legend pos=north west,legend cell align=right,
  xmin=1e3,xmax=1e7,ymin=1e2,ymax=1e10]
 \addplot[very thick,red!70!black,domain=3:7,samples=20]({10^x},{10^x*300});
 \addlegendentry{full \lr{softmax}: $|V|\,d$}
 \addplot[very thick,cPos,domain=3:7,samples=2]({10^x},{(5+1)*300});
 \addlegendentry{\lr{NEG} with $k=5$: $(k+1)\,d$}
 \node[font=\footnotesize,anchor=west] at (axis cs:2e5,2e5) {gap $\approx |V|/(k+1)$};
\end{axis}
\end{tikzpicture}
\figcap{The cost of each training pair (with $d=300$) as a function of vocabulary size. The cost of \lr{softmax} is linear in $|V|$; the cost of \lr{Negative Sampling} is independent of $|V|$. For $|V|=10^6$ and $k=5$ the speedup is $\approx$ 166,000 times.}
\label{fig:cost}
\end{figure}

Several well-known ways to get around the denominator:
\begin{center}
\begin{adjustbox}{max width=\linewidth}
\begin{tabular}{l p{8.3cm} l}
\toprule
Method & Idea & Cost / pair \\
\midrule
\lr{Hierarchical Softmax} & Arrange the vocabulary in a Huffman tree; the probability of each word is a product of several binary decisions along the path from root to leaf. & $\mathcal O(d\log|V|)$ \\
\lr{NCE} & Noise-contrastive estimation: ``data versus noise'' classification together with a probability correction; it approximates \lr{softmax}. & $\mathcal O(kd)$ \\
\lr{Negative Sampling} & A simplified version of \lr{NCE}: we no longer seek the true probability; just distinguish ``the real pair from fake pairs.'' & $\mathcal O((k{+}1)d)$ \\
\bottomrule
\end{tabular}
\end{adjustbox}
\end{center}
\noindent All these methods share one idea: avoid touching all $|V|$ words. Now we turn to \mbox{\lr{Negative Sampling}}.
\section{\lr{Negative Sampling}: The Idea and a Step-by-Step Construction}
\label{sec:ns}

\subsection{Changing the Problem: From ``Multi-Class Classification'' to ``Binary Classification''}

\lr{softmax} asks: ``Among $|V|$ words, which is the correct context?'' (a $|V|$-class problem). \lr{Negative Sampling} changes the question:

\begin{defbox}[title={The New Question}]
For a pair $(c,w)$ ask: \textbf{``Did this pair really come from the text ($D=1$) or is it a fabricated/noisy pair ($D=0$)?''}
\end{defbox}

For each real pair $(c,o)$ (the \textbf{positive example}) we build $k$ fake pairs $(c,w_1),\dots,(c,w_k)$ in which $w_i$ is sampled from a noise distribution $\PN(w)$ (the \textbf{negative examples}). The model should label the real pair 1 and the fake pairs 0. So instead of one big $|V|$-class problem, we have $k+1$ small binary problems.

\subsection{The Sigmoid Function}

We model the probability of ``the pair being real'' with the sigmoid function:
\begin{equation}\label{eq:sigmoid}
\adjustbox{max width=0.92\linewidth}{$\displaystyle \sigma(x)=\frac{1}{1+e^{-x}},\qquad
P(D=1\mid c,w)=\sigma(\bm u_w^\top\bm v_c),\qquad
P(D=0\mid c,w)=1-\sigma(\bm u_w^\top\bm v_c)=\sigma(-\bm u_w^\top\bm v_c)$}.
\end{equation}

\noindent Important properties that are used again and again:
\begin{align}
\sigma(-x)&=1-\sigma(x), &
\sigma'(x)&=\sigma(x)\big(1-\sigma(x)\big)=\sigma(x)\,\sigma(-x), \label{eq:sigprops}\\
\frac{\dd}{\dd x}\log\sigma(x)&=1-\sigma(x)=\sigma(-x), &
\frac{\dd}{\dd x}\log\sigma(-x)&=-\sigma(x). \notag
\end{align}

\begin{figure}[ht]
\centering
\begin{tikzpicture}
\begin{groupplot}[group style={group size=2 by 1,horizontal sep=1.8cm},width=0.47\linewidth,height=5.2cm,grid=both,grid style={gray!25}]
\nextgroupplot[xlabel={$x=\bm u_w^\top\bm v_c$},ylabel={$\sigma(x)$},title={The sigmoid function},ymin=-0.05,ymax=1.05,xmin=-6,xmax=6]
 \addplot[very thick,cBlue,domain=-6:6,samples=80]{1/(1+exp(-x))};
 \draw[dashed,gray] (axis cs:-6,0.5)--(axis cs:6,0.5);
 \node[font=\scriptsize,anchor=south west] at (axis cs:0.1,0.52) {$\sigma(0)=0.5$};
\nextgroupplot[xlabel={$x=\bm u_w^\top\bm v_c$},ylabel={loss},title={Positive and negative loss},ymin=0,ymax=6,xmin=-6,xmax=6,legend pos=north east]
 \addplot[very thick,cPos,domain=-6:6,samples=80]{ln(1+exp(-x))};
 \addlegendentry{$-\log\sigma(x)$ (positive)}
 \addplot[very thick,cNeg,domain=-6:6,samples=80]{ln(1+exp(x))};
 \addlegendentry{$-\log\sigma(-x)$ (negative)}
\end{groupplot}
\end{tikzpicture}
\figcap{Left: the sigmoid maps the score to a probability in $(0,1)$. Right: for a positive example, the larger the score, the smaller the loss; for a negative example it is the reverse. Both losses are convex and grow almost linearly on the ``wrong'' side.}
\label{fig:sigmoid}
\end{figure}

\subsection{The \lr{Negative Sampling} Objective Function}

By \eqref{eq:sigmoid}, the likelihood of the ``correct labels'' for one real pair $(c,o)$ and $k$ negative samples $w_1,\dots,w_k\sim\PN$ is
\[
P(D{=}1\mid c,o)\ \prod_{i=1}^{k}P(D{=}0\mid c,w_i)
=\sigma(\bm u_o^\top\bm v_c)\ \prod_{i=1}^{k}\sigma(-\bm u_{w_i}^\top\bm v_c).
\]
Taking the logarithm and negating, we arrive at the loss function \textbf{per pair} (Mikolov et al. 2013):
\begin{thmbox}[title={The \lr{SGNS} Loss Function for One Pair}]
\begin{equation}\label{eq:NEG}
\boxed{\;
J_{\text{NEG}}(c,o)\;=\;-\log\sigma\!\big(\bm u_o^\top\bm v_c\big)\;-\;\sum_{i=1}^{k}\mathbb E_{w_i\sim \PN(w)}\Big[\log\sigma\!\big(-\bm u_{w_i}^\top\bm v_c\big)\Big]\;}
\end{equation}
In practice, we approximate the expectation with $k$ samples:
$J=-\log\sigma(\bm u_o^\top\bm v_c)-\sum_{i=1}^{k}\log\sigma(-\bm u_{w_i}^\top\bm v_c)$.
\end{thmbox}

\paragraph{A term-by-term explanation of the formula.}
\begin{enumerate}
 \item \textbf{The first term} $-\log\sigma(\bm u_o^\top\bm v_c)$: when $\bm u_o^\top\bm v_c$ is large and positive, $\sigma\to1$ and the loss $\to0$. Minimizing it means ``bring the true context word close to the center.''
 \item \textbf{The second term} $-\sum_i\log\sigma(-\bm u_{w_i}^\top\bm v_c)$: when $\bm u_{w_i}^\top\bm v_c$ is negative and large, $\sigma(-x)\to1$ and the loss $\to0$. Minimizing it means ``push random words away from the center.''
 \item \textbf{The overall negative sign:} since $\log\sigma\le0$, negating it gives a nonnegative loss that we want to minimize (equivalently: maximizing the likelihood).
 \item \textbf{$\E_{w_i\sim\PN}$:} the negatives are ``random words''; the noise distribution determines which words are chosen more often (Section~\ref{sec:noise}).
 \item \textbf{$k$:} the number of negatives per positive; the usual value is 5 to 20 for small data and 2 to 5 for large data.
\end{enumerate}

\begin{notebox}
\textbf{A subtle and important difference:} the \lr{NEG} model is no longer a probability distribution over the vocabulary. The vectors are trained to separate real pairs from noisy pairs, not to approximate $p(o\mid c)$ in \eqref{eq:softmax}. For this reason we do not consider \lr{NEG} ``an explicit approximation of \lr{softmax}''; it is a substitute objective that works excellently for learning \emph{vectors} but is not suitable for language modeling (computing perplexity).
\end{notebox}

\subsection{The Gradients (Full Derivation)}

For one pair and the sampled negatives, let the set of words involved be $S=\{o,w_1,\dots,w_k\}$ and the labels $y_o=1$ and $y_{w_i}=0$. The score and output of each word:
\[
s_w=\bm u_w^\top\bm v_c,\qquad \hat y_w=\sigma(s_w).
\]
Using \eqref{eq:sigprops}:
\begin{align*}
\frac{\partial}{\partial s_o}\Big[-\log\sigma(s_o)\Big]&=-\sigma(-s_o)=-(1-\hat y_o)=\hat y_o-1=\hat y_o-y_o,\\
\frac{\partial}{\partial s_{w_i}}\Big[-\log\sigma(-s_{w_i})\Big]&=+\sigma(s_{w_i})=\hat y_{w_i}=\hat y_{w_i}-y_{w_i}.
\end{align*}
A beautiful, identical result for positives and negatives: \textbf{the derivative of the loss with respect to the score equals ``prediction minus label''} $(\hat y_w-y_w)$ (the same form of gradient as in logistic regression). Now with the chain rule ($\partial s_w/\partial\bm u_w=\bm v_c$ and $\partial s_w/\partial\bm v_c=\bm u_w$):
\begin{equation}\label{eq:gradNEG}
\boxed{\;
\begin{aligned}
\frac{\partial J}{\partial \bm u_o}&=\big(\sigma(\bm u_o^\top\bm v_c)-1\big)\,\bm v_c,\\[2pt]
\frac{\partial J}{\partial \bm u_{w_i}}&=\sigma(\bm u_{w_i}^\top\bm v_c)\,\bm v_c\qquad(i=1,\dots,k),\\[2pt]
\frac{\partial J}{\partial \bm v_c}&=\big(\sigma(\bm u_o^\top\bm v_c)-1\big)\,\bm u_o+\sum_{i=1}^{k}\sigma(\bm u_{w_i}^\top\bm v_c)\,\bm u_{w_i}.
\end{aligned}\;}
\end{equation}
or, compactly: $\dfrac{\partial J}{\partial \bm u_w}=(\hat y_w-y_w)\bm v_c$ and $\dfrac{\partial J}{\partial \bm v_c}=\sum_{w\in S}(\hat y_w-y_w)\bm u_w$.

\paragraph{The \lr{SGD} update rule} with learning rate $\eta$:
\begin{equation}\label{eq:update}
\bm u_w\leftarrow \bm u_w-\eta\,(\hat y_w-y_w)\,\bm v_c\quad(w\in S),\qquad
\bm v_c\leftarrow \bm v_c-\eta\sum_{w\in S}(\hat y_w-y_w)\,\bm u_w .
\end{equation}
\begin{warnbox}
The gradient of $\bm v_c$ must be computed with the \textbf{old} values of the $\bm u_w$ (before the $\bm u_w$ change). Both updates are simultaneous.
\end{warnbox}

\paragraph{Interpretation.}
\begin{itemize}
 \item For the positive word, the coefficient $(\hat y_o-1)\in(-1,0)$: $\bm u_o$ moves in the direction $+\bm v_c$ ($\bm u_o\leftarrow\bm u_o+\eta(1-\hat y_o)\bm v_c$) and $\bm v_c$ moves toward $\bm u_o$.
 \item For a negative word, the coefficient $\hat y_w\in(0,1)$ is positive: $\bm u_w$ goes in the direction $-\bm v_c$ and $\bm v_c$ moves away from $\bm u_w$.
 \item The size of the movement depends on ``how wrong'' the model is: if the model already predicts the positive correctly with confidence 0.99, $(1-\hat y_o)\approx0$ and almost no update occurs; so the model focuses on the ``hard'' examples.
\end{itemize}

\begin{figure}[ht]
\centering
\begin{tikzpicture}[>=Latex,scale=1.0]
 \tikzset{vec/.style={very thick,-Latex}}
 \begin{scope}
  \node[font=\small\bfseries] at (2.2,3.9) {before the update};
  \draw[gray!40] (-0.2,0)--(4.5,0); \draw[gray!40] (0,-1.6)--(0,3.5);
  \draw[vec,cCtr] (0,0)--(2.0,1.6) node[above right,font=\small]{$\bm v_c$};
  \draw[vec,cPos] (0,0)--(-0.9,2.6) node[above,font=\small]{$\bm u_o$};
  \draw[vec,cNeg] (0,0)--(3.6,0.45) node[right,font=\small]{$\bm u_{w}$};
  \node[font=\scriptsize,cPos] at (-1.2,1.4) {far from $\bm v_c$};
  \node[font=\scriptsize,cNeg] at (3.4,1.1) {close to $\bm v_c$};
 \end{scope}
 \begin{scope}[xshift=8cm]
  \node[font=\small\bfseries] at (2.2,3.9) {after the update};
  \draw[gray!40] (-0.2,0)--(4.5,0); \draw[gray!40] (0,-1.6)--(0,3.5);
  \draw[vec,cCtr] (0,0)--(1.7,1.9) node[above right,font=\small]{$\bm v_c$};
  \draw[vec,cPos] (0,0)--(0.7,2.9) node[above,font=\small]{$\bm u_o$};
  \draw[vec,cNeg] (0,0)--(3.5,-0.5) node[right,font=\small]{$\bm u_{w}$};
  \node[font=\scriptsize,cPos] at (0.3,1.05) {closer};
  \node[font=\scriptsize,cNeg] at (3.0,0.35) {farther};
 \end{scope}
\end{tikzpicture}
\figcap{The geometric intuition of one \lr{SGNS} step (a schematic in two dimensions): the true context word ($\bm u_o$) moves close to $\bm v_c$ and the noise word ($\bm u_w$) moves away from it. $\bm v_c$ itself also rotates slightly toward $\bm u_o$ and away from $\bm u_w$.}
\label{fig:geom}
\end{figure}

\subsection{Why Did the Cost Become Independent of $|V|$? (Only $k+2$ Rows Are Touched)}

At each step only the following rows are read/written:
\begin{itemize}
 \item one row of $\bm W$: the vector $\bm v_c$,
 \item $k+1$ rows of $\bm W'$: the vectors $\bm u_o$ and $\bm u_{w_1},\dots,\bm u_{w_k}$.
\end{itemize}
The remaining $|V|-k-2$ rows stay completely untouched. So the cost is $\mathcal O((k+1)d)$, independent of vocabulary size.

\begin{figure}[ht]
\centering
\begin{tikzpicture}[>=Latex,font=\small]
 \node[font=\footnotesize] at (1.2,5.9) {center vectors: $\bm W$};
 \foreach \i in {0,...,8} {
   \draw[fill=gray!8,draw=gray!60] (0,5.3-\i*0.5) rectangle (2.4,4.8-\i*0.5);
 }
 \draw[fill=cCtr!40,draw=cCtr,very thick] (0,3.8) rectangle (2.4,3.3);
 \node[font=\footnotesize] at (1.2,3.55) {$\bm v_c$};
 \node[font=\footnotesize] at (8.2,5.9) {context vectors: $\bm W'$};
 \foreach \i in {0,...,8} {
   \draw[fill=gray!8,draw=gray!60] (7,5.3-\i*0.5) rectangle (9.4,4.8-\i*0.5);
 }
 \draw[fill=cPos!40,draw=cPos,very thick] (7,4.8) rectangle (9.4,4.3);
 \node[font=\footnotesize] at (8.2,4.55) {$\bm u_o$ (positive)};
 \draw[fill=cNeg!40,draw=cNeg,very thick] (7,3.3) rectangle (9.4,2.8);
 \node[font=\footnotesize] at (8.2,3.05) {$\bm u_{w_1}$ (negative)};
 \draw[fill=cNeg!40,draw=cNeg,very thick] (7,1.8) rectangle (9.4,1.3);
 \node[font=\footnotesize] at (8.2,1.55) {$\bm u_{w_2}$ (negative)};
 \draw[cPos,-Latex,thick] (2.4,3.55)--(7,4.55);
 \draw[cNeg,-Latex,thick] (2.4,3.55)--(7,3.05);
 \draw[cNeg,-Latex,thick] (2.4,3.55)--(7,1.55);
 \node[font=\scriptsize,cPos,fill=white,inner sep=1pt] at (4.7,4.2) {$s_o=\bm u_o^\top\bm v_c$};
 \node[font=\scriptsize,cNeg,fill=white,inner sep=1pt] at (4.7,3.15) {$s_1$};
 \node[font=\scriptsize,cNeg,fill=white,inner sep=1pt] at (4.7,2.15) {$s_2$};
 \node[align=center,font=\footnotesize,gray] at (4.7,-0.35) {only $k+2=4$ rows out of $2|V|$ rows are touched\\(the gray rows are untouched)};
\end{tikzpicture}
\figcap{With $k=2$, at each step only one row of $\bm W$ and $k+1=3$ rows of $\bm W'$ are read and updated.}
\label{fig:rows}
\end{figure}

\subsection{The Complete Flow of One Training Step}

\begin{figure}[ht]
\centering
\begin{tikzpicture}[>=Latex,node distance=0.55cm and 0.55cm,font=\footnotesize,
  box/.style={draw,rounded corners,align=center,minimum width=2.6cm,minimum height=1.0cm,fill=blue!6}]
 \node[box] (a) {\textbf{Step 1}\\ choose pair $(c,o)$\\ from the window};
 \node[box,right=of a] (b) {\textbf{Step 2}\\ sample $k$ negatives\\ $w_i\sim\PN$};
 \node[box,right=of b] (c) {\textbf{Step 3}\\ compute the score\\ $s_w=\bm u_w^\top\bm v_c$};
 \node[box,below=0.9cm of c] (d) {\textbf{Step 4}\\ sigmoid\\ $\hat y_w=\sigma(s_w)$};
 \node[box,left=of d] (e) {\textbf{Step 5}\\ loss $J$ and error\\ $\hat y_w-y_w$};
 \node[box,left=of e] (f) {\textbf{Step 6}\\ gradients\\ \eqref{eq:gradNEG}};
 \node[box,below=0.9cm of e,fill=green!8] (g) {\textbf{Step 7}\\ update $k{+}2$ rows\\ \eqref{eq:update}};
 \draw[->] (a)--(b); \draw[->] (b)--(c); \draw[->] (c)--(d); \draw[->] (d)--(e); \draw[->] (e)--(f); \draw[->] (f.south)|-(g.west);
\end{tikzpicture}
\figcap{The seven steps of one \lr{SGNS} update.}
\label{fig:flow}
\end{figure}

\section{The Noise Distribution: Where Do We Get Negatives From?}
\label{sec:noise}

The choice of $\PN(w)$ matters. Three natural options:
\begin{enumerate}
 \item \textbf{Uniform:} $\PN(w)=1/|V|$. Simple, but rare words become negatives as often as common words and give less useful information.
 \item \textbf{Unigram:} $\PN(w)=f(w)=\dfrac{\text{count}(w)}{\sum_{w'}\text{count}(w')}$. But very frequent words (``and,'' ``in,'' ``that'') are over-sampled.
 \item \textbf{Unigram to the power $3/4$} (Mikolov's choice):
 \begin{equation}\label{eq:noise}
 \boxed{\;\PN(w)=\frac{f(w)^{3/4}}{\sum_{w'\in V}f(w')^{3/4}}\;}
 \end{equation}
\end{enumerate}
The exponent $\tfrac34<1$ ``smooths'' the distribution: the probability of frequent words goes down a little and the probability of rare words goes up a little, without reaching the uniform distribution. Mikolov et al. reported that $\tfrac34$ empirically outperformed both the uniform and the unigram options.

\begin{exbox}[title={Example 3: An Exact Computation of the Noise Distribution}]
The six words of our example vocabulary, with hypothetical counts in a larger corpus:

\begin{center}
\begin{tabular}{c c c c c}
\toprule
Word & Count $n_w$ & $f(w)$ & $n_w^{3/4}$ & $\PN(w)=n_w^{3/4}/\sum n^{3/4}$ \\
\midrule
fox & 20 & $0.1290$ & $9.457$ & $0.1478$ \\
quick & 10 & $0.0645$ & $5.623$ & $0.0879$ \\
jumped & 15 & $0.0968$ & $7.622$ & $0.1191$ \\
dog  & 25 & $0.1613$ & $11.180$ & $0.1748$ \\
lazy & 5 & $0.0323$ & $3.344$ & $0.0523$ \\
over  & 80 & $0.5161$ & $26.750$ & $0.4181$ \\
\midrule
Total & 155 & $1$ & $63.976$ & $1$ \\
\bottomrule
\end{tabular}
\end{center}
Note: ``over'' (the most frequent) dropped from $0.516$ to $0.418$ and ``lazy'' (the rarest) rose from $0.032$ to $0.052$ (about 62 percent more).
\end{exbox}

\begin{figure}[ht]
\centering
\begin{tikzpicture}
\begin{axis}[
  ybar,bar width=9pt,width=0.9\linewidth,height=6cm,
  symbolic x coords={fox,quick,jumped,dog,lazy,over},xtick=data,
  ymin=0,ymax=0.6,ylabel={Probability},
  legend style={at={(0.5,1.18)},anchor=north,legend columns=2},
  enlarge x limits=0.12,grid=major,grid style={gray!25},
  nodes near coords,every node near coord/.append style={font=\tiny,/pgf/number format/fixed,/pgf/number format/precision=3}]
 \addplot[fill=cBlue!70,draw=cBlue] coordinates {(fox,0.1290)(quick,0.0645)(jumped,0.0968)(dog,0.1613)(lazy,0.0323)(over,0.5161)};
 \addplot[fill=cNeg!75,draw=cNeg] coordinates {(fox,0.1478)(quick,0.0879)(jumped,0.1191)(dog,0.1748)(lazy,0.0523)(over,0.4181)};
 \legend{Unigram $f(w)$, Noise $\PN(w)\propto f(w)^{3/4}$}
\end{axis}
\end{tikzpicture}
\figcap{The effect of the power $3/4$: the frequent word ``over'' gets less weight and rare words get more weight.}
\label{fig:noise}
\end{figure}

\subsection{How Do We Sample from $\PN$? (The Unigram Table)}

Sampling from a discrete distribution over $|V|$ words, if done naively, costs $\mathcal O(|V|)$ (a linear search over the cumulative sum), which is again the same bottleneck! The original \lr{word2vec} implementation solves this with a \textbf{big table}: an array of length $M$ (in the original code $M=10^8$) in which word $w$ is repeated about $M\cdot\PN(w)$ times. Sampling means ``draw a random index in $\{0,\dots,M-1\}$ and read the content of that cell'': $\mathcal O(1)$ time.

\begin{exbox}[title={Example 4: The Unigram Table with $M=64$}]
Since $\sum n^{3/4}\approx 63.98\approx64$ in our example, each word's share of the table is approximately its own $n_w^{3/4}$:
\begin{center}
\begin{tabular}{l c c c c c c}
\toprule
Word & fox & quick & jumped & dog & lazy & over \\
\midrule
Number of cells out of 64 & 9 & 6 & 8 & 11 & 3 & 27 \\
Range of cells & \lr{0--8} & \lr{9--14} & \lr{15--22} & \lr{23--33} & \lr{34--36} & \lr{37--63} \\
\bottomrule
\end{tabular}
\end{center}
If the random index is 40, the sampled word is ``over''; if it is 35, ``lazy.''
\end{exbox}

\begin{figure}[ht]
\centering
\begin{tikzpicture}[x=0.19cm,y=1cm,font=\footnotesize]
 \def\h{0.8}
 \fill[cBlue!35] (0,0) rectangle (9,\h);   \node at (4.5,0.4) {fox};
 \fill[cPos!35]  (9,0) rectangle (15,\h);  \node at (12,0.4) {quick};
 \fill[yellow!45] (15,0) rectangle (23,\h);\node at (19,0.4) {jumped};
 \fill[cNeg!35]  (23,0) rectangle (34,\h); \node at (28.5,0.4) {dog};
 \fill[cCtr!35]  (34,0) rectangle (37,\h); \node[font=\tiny] at (35.5,0.4) {lazy};
 \fill[gray!30]  (37,0) rectangle (64,\h); \node at (50.5,0.4) {over};
 \draw[thick] (0,0) rectangle (64,\h);
 \foreach \x in {0,16,32,48,64} { \draw (\x,0)--(\x,-0.15); \node[font=\tiny,below] at (\x,-0.15) {\x}; }
 \draw[-Latex,very thick,red!70!black] (40,1.6)--(40,\h+0.05);
 \node[red!70!black,above,align=center,font=\scriptsize] at (40,1.6) {random index = 40\\ $\Leftarrow$ ``over''};
 \node[font=\scriptsize,gray] at (32,-1.15) {Unigram table with $M=64$ cells; the length of each segment $\propto$ $\PN(w)$};
\end{tikzpicture}
\figcap{The unigram table: $\mathcal O(1)$ sampling with a single random number. A more modern alternative: the \lr{alias} method ($\mathcal O(|V|)$ memory and exactly $\mathcal O(1)$ time).}
\label{fig:table}
\end{figure}

\begin{notebox}
\textbf{Dealing with positives:} a negative sample may by chance be the true context word $o$. In \lr{word2vec.c} that sample is rejected in this case (and a new sample drawn). In a large vocabulary this event is rare and its effect negligible; our implementation in Section~\ref{sec:code} removes it.
\end{notebox}
\section{A Complete Numerical Example: One \lr{SGNS} Step in Full Detail}
\label{sec:numeric}

In this section we follow one complete update \textbf{with real numbers} so that no formula remains ambiguous. (All numbers were computed and verified with Python code.)

\subsection{Problem Statement}

\begin{exbox}[title={Specification of Example 5}]
\begin{itemize}
 \item Embedding dimension: $d=3$; number of negatives: $k=2$; learning rate: $\eta=0.5$.
 \item The real (positive) training pair: center $c=$ ``fox,'' context $o=$ ``quick'' (this pair occurs in the sentence window).
 \item Two negative samples drawn from $\PN$: $w_1=$ ``dog,'' $w_2=$ ``lazy.''
 \item The current vectors (arbitrary initial values for demonstration):
\end{itemize}
\[
\bm v_c=\begin{bmatrix}0.2\\-0.4\\0.1\end{bmatrix},\quad
\bm u_o=\begin{bmatrix}0.5\\0.1\\-0.3\end{bmatrix},\quad
\bm u_{w_1}=\begin{bmatrix}0.3\\0.6\\-0.2\end{bmatrix},\quad
\bm u_{w_2}=\begin{bmatrix}-0.4\\0.2\\0.5\end{bmatrix}.
\]
\end{exbox}

\subsection*{Step 1: Scores (Inner Products)}
\begin{align*}
s_o&=\bm u_o^\top\bm v_c=0.5(0.2)+0.1(-0.4)+(-0.3)(0.1)=0.10-0.04-0.03=\mathbf{0.030},\\
s_1&=\bm u_{w_1}^\top\bm v_c=0.3(0.2)+0.6(-0.4)+(-0.2)(0.1)=0.06-0.24-0.02=\mathbf{-0.200},\\
s_2&=\bm u_{w_2}^\top\bm v_c=(-0.4)(0.2)+0.2(-0.4)+0.5(0.1)=-0.08-0.08+0.05=\mathbf{-0.110}.
\end{align*}

\subsection*{Step 2: Sigmoid and Labels}
\begin{center}
\begin{tabular}{l c c c c}
\toprule
Word & Role & Label $y$ & $\hat y=\sigma(s)$ & Error $\hat y-y$ \\
\midrule
quick & positive & $1$ & $\sigma(0.030)=0.5075$ & $-0.4925$ \\
dog & negative & $0$ & $\sigma(-0.200)=0.4502$ & $+0.4502$ \\
lazy & negative & $0$ & $\sigma(-0.110)=0.4725$ & $+0.4725$ \\
\bottomrule
\end{tabular}
\end{center}
The model is currently almost ``at chance'' (all near $0.5$), because the vectors have not yet been trained.

\subsection*{Step 3: The Loss Value}
\begin{align*}
J&=-\log\sigma(s_o)-\log\sigma(-s_1)-\log\sigma(-s_2)\\
&=-\ln(0.5075)-\ln(1-0.4502)-\ln(1-0.4725)\\
&=0.6783+0.5981+0.6397=\mathbf{1.9161}.
\end{align*}
(The ideal value is zero; the ``chance'' value for 3 terms is $3\ln2\approx2.079$.)

\subsection*{Step 4: Gradient with Respect to the Output Vectors}
With \eqref{eq:gradNEG}: $\partial J/\partial\bm u_w=(\hat y_w-y_w)\,\bm v_c$ and $\bm v_c=[0.2,-0.4,0.1]^\top$:
\begin{align*}
\frac{\partial J}{\partial\bm u_o}&=-0.4925\,\bm v_c=[-0.0985,\ +0.1970,\ -0.0493]^\top,\\
\frac{\partial J}{\partial\bm u_{w_1}}&=+0.4502\,\bm v_c=[+0.0900,\ -0.1801,\ +0.0450]^\top,\\
\frac{\partial J}{\partial\bm u_{w_2}}&=+0.4725\,\bm v_c=[+0.0945,\ -0.1890,\ +0.0473]^\top.
\end{align*}

\subsection*{Step 5: Gradient with Respect to the Center Vector}
\begin{align*}
\frac{\partial J}{\partial\bm v_c}&=(-0.4925)\bm u_o+(0.4502)\bm u_{w_1}+(0.4725)\bm u_{w_2}\\
&=-0.4925\begin{bmatrix}0.5\\0.1\\-0.3\end{bmatrix}
+0.4502\begin{bmatrix}0.3\\0.6\\-0.2\end{bmatrix}
+0.4725\begin{bmatrix}-0.4\\0.2\\0.5\end{bmatrix}\\
&=\begin{bmatrix}-0.2463+0.1351-0.1890\\ -0.0493+0.2701+0.0945\\ +0.1478-0.0900+0.2363\end{bmatrix}
=\begin{bmatrix}-0.3002\\+0.3154\\+0.2940\end{bmatrix}.
\end{align*}

\subsection*{Step 6: The Update (\lr{SGD} with $\eta=0.5$)}
\begin{align*}
\bm v_c^{\text{new}}&=\bm v_c-0.5\,\frac{\partial J}{\partial\bm v_c}=\begin{bmatrix}0.2+0.1501\\-0.4-0.1577\\0.1-0.1470\end{bmatrix}=\begin{bmatrix}\mathbf{0.3501}\\ \mathbf{-0.5577}\\ \mathbf{-0.0470}\end{bmatrix},\\
\bm u_o^{\text{new}}&=\begin{bmatrix}0.5+0.0493\\0.1-0.0985\\-0.3+0.0247\end{bmatrix}=\begin{bmatrix}0.5493\\0.0015\\-0.2754\end{bmatrix},\\
\bm u_{w_1}^{\text{new}}&=\begin{bmatrix}0.3-0.0450\\0.6+0.0900\\-0.2-0.0225\end{bmatrix}=\begin{bmatrix}0.2550\\0.6900\\-0.2225\end{bmatrix},\qquad
\bm u_{w_2}^{\text{new}}=\begin{bmatrix}-0.4-0.0473\\0.2+0.0945\\0.5-0.0236\end{bmatrix}=\begin{bmatrix}-0.4473\\0.2945\\0.4764\end{bmatrix}.
\end{align*}

\subsection*{Step 7: Checking the Effect of the Update}
The new scores with the new vectors:
\[
s_o^{\text{new}}=\bm u_o^{\text{new}\top}\bm v_c^{\text{new}}=\mathbf{0.2044}\ (\uparrow),\qquad
s_1^{\text{new}}=\mathbf{-0.2851}\ (\downarrow),\qquad
s_2^{\text{new}}=\mathbf{-0.3432}\ (\downarrow).
\]
and the new loss: $J^{\text{new}}=\mathbf{1.6931}$, which is less than $1.9161$. Exactly what we expected: the score of the true pair went up and the scores of the two fake pairs went down.

\begin{figure}[ht]
\centering
\begin{tikzpicture}
\begin{axis}[width=0.78\linewidth,height=6cm,xlabel={Number of \lr{SGD} steps on this same example},ylabel={Loss $J$},grid=both,grid style={gray!25},ymin=0,xmin=0,xmax=40]
 \addplot[very thick,cBlue,mark=*,mark size=1.4pt] coordinates {%
(0,1.91606) (1,1.69308) (2,1.38205) (3,0.99323) (4,0.63404) (5,0.39415) (6,0.25933) (7,0.18362) (8,0.13816) (9,0.10886) (10,0.08879) (11,0.07437) (12,0.06360) (13,0.05530) (14,0.04875) (15,0.04346) (16,0.03911) (17,0.03548) (18,0.03242) (19,0.02980) (20,0.02754) (21,0.02557) (22,0.02384) (23,0.02231) (24,0.02095) (25,0.01973) (26,0.01864) (27,0.01765) (28,0.01675) (29,0.01594) (30,0.01519) (31,0.01450) (32,0.01387) (33,0.01329) (34,0.01275) (35,0.01225) (36,0.01178) (37,0.01134) (38,0.01094) (39,0.01056) (40,0.01020) };
 \node[font=\scriptsize,anchor=west] at (axis cs:2,1.78) {$1.916\rightarrow1.693\rightarrow1.382\rightarrow0.993$};
\end{axis}
\end{tikzpicture}
\figcap{If exactly this pair and these negatives are repeated many times, the loss rapidly tends to zero ($J\approx0.01$ after 40 steps). In real training the negatives change each time, so the curve fluctuates and does not reach zero.}
\label{fig:losscurve}
\end{figure}

\begin{notebox}
\textbf{Three instructive points from this example}
\begin{enumerate}
 \item All the computation was done with only 4 vectors; if the vocabulary had a million words, it would still be these same 4 vectors and exactly this much work.
 \item All 4 vectors changed, especially $\bm v_c$, which received gradients from all 3 terms.
 \item If this had been done with the full \lr{softmax}, the probability of all 6 words would have to be computed and all 6 output vectors updated (and in a 1-million-word vocabulary, a million vectors).
\end{enumerate}
\end{notebox}

\subsection{The Complete \lr{SGNS} Algorithm}

\begin{tcolorbox}[enhanced,breakable,colback=gray!4,colframe=black!60,title={Algorithm: Training \lr{Skip-gram} with \lr{Negative Sampling}}]
\textbf{Input:} corpus, $d$, $c$, $k$, $\eta_0$, the \lr{subsampling} threshold $t$, number of epochs.\\
\textbf{Initialization:} $\bm v_w\sim U(-\tfrac{0.5}{d},\tfrac{0.5}{d})$ ; $\bm u_w=\mathbf{0}$ ; build the noise table from $f(w)^{3/4}$.
\begin{enumerate}
 \item For each epoch and each sentence:
 \begin{enumerate}
   \item Keep each word with probability $P_{\text{keep}}(w)$ (Section~\ref{sec:sub}).
   \item For each position $t$: $b\sim\text{Uniform}\{1,\dots,c\}$.
   \item For each $j\in[t-b,t+b]$ with $j\ne t$: \quad $c\leftarrow w_t$ , $o\leftarrow w_j$.
   \begin{enumerate}
     \item Draw $k$ negatives from $\PN$ ($w_i\ne o$).
     \item $S=\{o,w_1..w_k\}$, labels $y_o=1$, $y_{w_i}=0$.
     \item $s_w=\bm u_w^\top\bm v_c$, \ $\hat y_w=\sigma(s_w)$ for $w\in S$.
     \item $\bm g_c=\sum_{w\in S}(\hat y_w-y_w)\,\bm u_w$ (with the old $\bm u_w$).
     \item $\bm u_w\leftarrow\bm u_w-\eta\,(\hat y_w-y_w)\bm v_c$ for $w\in S$.
     \item $\bm v_c\leftarrow\bm v_c-\eta\,\bm g_c$.
   \end{enumerate}
   \item Decrease $\eta$ linearly.
 \end{enumerate}
 \item Output: $\bm W$ (or $\bm W+\bm W'$) as the word vectors.
\end{enumerate}
\end{tcolorbox}

\section{A Complete Implementation with \lr{NumPy}}
\label{sec:code}

The code below is a small, readable, complete implementation of \lr{SGNS} (all components: vocabulary, noise distribution, \lr{subsampling}, dynamic window, linear learning-rate decay, and simultaneous update). The runnable version accompanies this chapter in the file \lr{sgns.py}.

\begin{latin}
\begin{lstlisting}[language=Python,caption={sgns.py: SGNS in NumPy},label={lst:sgns}]
"""
Skip-gram with Negative Sampling (SGNS) -- minimal, readable NumPy implementation.

Notation (same as the chapter):
    V_in  : input  (center)  embeddings, shape (|V|, d)  -> vectors v_w
    U_out : output (context) embeddings, shape (|V|, d)  -> vectors u_w
"""
import numpy as np
from collections import Counter

def sigmoid(x):
    # Numerically stable sigmoid
    return np.where(x >= 0, 1.0 / (1.0 + np.exp(-x)), np.exp(x) / (1.0 + np.exp(x)))

class SGNS:
    def __init__(self, sentences, dim=50, window=2, k=5, min_count=1,
                 subsample_t=1e-3, lr=0.05, epochs=5, power=0.75, seed=0):
        self.rng = np.random.default_rng(seed)
        self.dim, self.window, self.k = dim, window, k
        self.lr0, self.epochs, self.t = lr, epochs, subsample_t

        # ---- 1) Vocabulary -------------------------------------------------
        cnt = Counter(w for s in sentences for w in s)
        words = [w for w, c in cnt.items() if c >= min_count]
        words.sort(key=lambda w: -cnt[w])
        self.itos = words
        self.stoi = {w: i for i, w in enumerate(words)}
        self.counts = np.array([cnt[w] for w in words], dtype=np.float64)
        self.total = self.counts.sum()
        V = len(words)

        # ---- 2) Noise distribution P_n(w) ~ f(w)^{3/4} ----------------------
        p = self.counts ** power
        self.noise_p = p / p.sum()

        # ---- 3) Keep-probability for sub-sampling (word2vec.c formula) ------
        f = self.counts / self.total
        self.keep_p = np.minimum(1.0, (np.sqrt(f / self.t) + 1.0) * (self.t / f))

        # ---- 4) Parameters --------------------------------------------------
        # word2vec.c: input vectors ~ U(-0.5/d, 0.5/d), output vectors = 0
        self.V_in = (self.rng.random((V, dim)) - 0.5) / dim
        self.U_out = np.zeros((V, dim))

        self.corpus = [[self.stoi[w] for w in s if w in self.stoi] for s in sentences]

    # ------------------------------------------------------------------------
    def _train_pair(self, c, o, lr):
        """One SGD step for the pair (center c, true context o). Returns the loss."""
        # Draw k negative words from P_n; re-draw if we hit the true context
        neg = self.rng.choice(len(self.itos), size=self.k, p=self.noise_p)
        neg = neg[neg != o]

        ids = np.concatenate(([o], neg))            # (k'+1,)
        labels = np.zeros(len(ids)); labels[0] = 1  # 1 for positive, 0 for negatives

        v = self.V_in[c]                            # (d,)
        U = self.U_out[ids]                         # (k'+1, d)
        scores = U @ v                              # u_w . v_c
        sig = sigmoid(scores)

        # Loss: -log sigma(u_o.v) - sum log sigma(-u_i.v)
        eps = 1e-10
        loss = -np.log(sig[0] + eps) - np.sum(np.log(1.0 - sig[1:] + eps))

        g = sig - labels                            # (sigma - y), shape (k'+1,)
        grad_v = g @ U                              # dJ/dv_c
        grad_U = np.outer(g, v)                     # dJ/du_w for each sampled word

        # Simultaneous update: grad_v was computed with the OLD output vectors
        self.U_out[ids] -= lr * grad_U
        self.V_in[c] -= lr * grad_v
        return loss

    # ------------------------------------------------------------------------
    def train(self, verbose=True):
        n_tokens = sum(len(s) for s in self.corpus) * self.epochs
        seen = 0
        for ep in range(self.epochs):
            total_loss, n_pairs = 0.0, 0
            for sent in self.corpus:
                # Sub-sampling of frequent words
                sent = [w for w in sent if self.rng.random() < self.keep_p[w]]
                for pos, c in enumerate(sent):
                    seen += 1
                    # Linear learning-rate decay (never below 1e-4 * lr0)
                    lr = max(self.lr0 * (1 - seen / (n_tokens + 1)), self.lr0 * 1e-4)
                    # Dynamic window: effective size b ~ Uniform{1..window}
                    b = self.rng.integers(1, self.window + 1)
                    for j in range(max(0, pos - b), min(len(sent), pos + b + 1)):
                        if j == pos:
                            continue
                        total_loss += self._train_pair(c, sent[j], lr)
                        n_pairs += 1
            if verbose:
                print(f"epoch {ep + 1}/{self.epochs}  mean pair loss = {total_loss / max(n_pairs, 1):.4f}")

    # ------------------------------------------------------------------------
    def most_similar(self, word, topn=5):
        E = self.V_in / (np.linalg.norm(self.V_in, axis=1, keepdims=True) + 1e-12)
        sims = E @ E[self.stoi[word]]
        order = np.argsort(-sims)
        return [(self.itos[i], float(sims[i])) for i in order if self.itos[i] != word][:topn]

if __name__ == "__main__":
    # Tiny synthetic corpus with two topics: animals and fruits
    rng = np.random.default_rng(1)
    animals = ["cat", "dog", "mouse", "horse", "rabbit"]
    fruits = ["apple", "banana", "orange", "grape", "mango"]
    a_verbs = ["runs", "sleeps", "chases", "barks", "jumps"]
    f_verbs = ["tastes", "ripens", "grows", "falls", "rots"]
    a_adj = ["small", "fast", "furry"]
    f_adj = ["sweet", "fresh", "juicy"]
    sents = []
    for _ in range(4000):
        if rng.random() < 0.5:
            sents.append(["the", rng.choice(a_adj), rng.choice(animals), rng.choice(a_verbs), "today"])
        else:
            sents.append(["the", rng.choice(f_adj), rng.choice(fruits), rng.choice(f_verbs), "today"])
    sents = [[str(w) for w in s] for s in sents]

    model = SGNS(sents, dim=20, window=2, k=5, subsample_t=1e-2, lr=0.05, epochs=8, seed=0)
    model.train()
    for w in ["cat", "apple", "runs"]:
        print(w, "->", [(x, round(s, 2)) for x, s in model.most_similar(w, 4)])
\end{lstlisting}
\end{latin}

\noindent The output of running this code on a synthetic two-topic corpus (animals and fruits, 4000 sentences):
\begin{latin}
\begin{lstlisting}[language={},basicstyle=\ttfamily\footnotesize,numbers=none,caption={Output of sgns.py}]
epoch 1/8  mean pair loss = 2.1341
epoch 2/8  mean pair loss = 1.9340
epoch 3/8  mean pair loss = 1.9504
epoch 4/8  mean pair loss = 1.9414
epoch 5/8  mean pair loss = 1.9303
epoch 6/8  mean pair loss = 1.9318
epoch 7/8  mean pair loss = 1.9130
epoch 8/8  mean pair loss = 1.8866
cat -> [('rabbit', 1.0), ('dog', 1.0), ('mouse', 1.0), ('horse', 1.0)]
apple -> [('orange', 1.0), ('mango', 0.99), ('grape', 0.99), ('banana', 0.99)]
runs -> [('chases', 1.0), ('jumps', 1.0), ('sleeps', 1.0), ('barks', 1.0)]
\end{lstlisting}
\end{latin}

\noindent Words of the same topic (animals together, fruits together, the verbs of each category together) have moved close to one another in the vector space; exactly what the distributional hypothesis predicts. (Note: because the corpus is very simple and synthetic, the similarities saturate up to 1.0; in real corpora this is not so.)
\section{Subsampling of Frequent Words (\lr{Subsampling})}
\label{sec:sub}

Very frequent words (``and,'' ``in,'' ``the,'' ``that'') create a great many pairs but carry little semantic information: seeing the pair (fox, ``and'') says nothing much about ``fox,'' and the vector of ``and'' does not change noticeably after millions of other examples. The solution: \textbf{remove each occurrence of the word from the text with a random probability}, before building the windows.

\subsection{The Paper's Formula}
With $f(w_i)$ the relative frequency of the word and threshold $t$ (usually $10^{-5}$ to $10^{-3}$), the probability of \emph{discarding} an occurrence of $w_i$:
\begin{equation}\label{eq:subpaper}
P_{\text{discard}}(w_i)=1-\sqrt{\frac{t}{f(w_i)}}\quad\Longleftrightarrow\quad P_{\text{keep}}(w_i)=\sqrt{\frac{t}{f(w_i)}}\ \ (\le 1).
\end{equation}
\subsection{The Formula of the Original \lr{word2vec.c} Code}
The official implementation uses a slightly different formula (both have the same idea):
\begin{equation}\label{eq:subc}
P_{\text{keep}}(w)=\min\!\Big(1,\ \Big(\sqrt{\tfrac{f(w)}{t}}+1\Big)\frac{t}{f(w)}\Big).
\end{equation}

\begin{exbox}[title={Example 6: Computing the Discard Probability with $t=10^{-5}$}]
\begin{center}
\begin{tabular}{c c c}
\toprule
$f(w)$ & $P_{\text{keep}}=\sqrt{t/f}$ & $P_{\text{discard}}$ \\
\midrule
$10^{-2}$ (like ``and'') & $\sqrt{10^{-3}}=0.0316$ & $0.968$ \\
$10^{-3}$ & $\sqrt{10^{-2}}=0.1$ & $0.9$ \\
$4\times10^{-5}$ & $\sqrt{0.25}=0.5$ & $0.5$ \\
$\le10^{-5}$ (rare) & $1$ & $0$ \\
\bottomrule
\end{tabular}
\end{center}
That is, out of 100 occurrences of ``and,'' only about 3 are kept; rare words are never discarded.
\end{exbox}

\begin{figure}[ht]
\centering
\begin{tikzpicture}
\begin{axis}[xmode=log,width=0.85\linewidth,height=5.8cm,xlabel={Relative frequency $f(w)$},ylabel={$P_{\text{keep}}$},ymin=0,ymax=1.08,grid=both,grid style={gray!25},legend pos=north east,xmin=1e-6,xmax=1e-1]
 \addplot[very thick,cBlue,domain=-6:-1,samples=100]({10^x},{min(1,sqrt(1e-5/(10^x)))});
 \addlegendentry{The paper's formula \eqref{eq:subpaper}, $t=10^{-5}$}
 \addplot[very thick,cNeg,dashed,domain=-6:-1,samples=100]({10^x},{min(1,(sqrt((10^x)/1e-5)+1)*1e-5/(10^x))});
 \addlegendentry{The \lr{word2vec.c} formula \eqref{eq:subc}, $t=10^{-5}$}
\end{axis}
\end{tikzpicture}
\figcap{The probability of keeping an occurrence of a word as a function of its relative frequency. The more frequent the word, the more it is discarded.}
\label{fig:subs}
\end{figure}

\paragraph{Useful side effects.}
(1) Faster training; (2) windows effectively become ``larger,'' because uninformative words are removed and meaningful words fall closer together; (3) the quality of vectors for rare words improves. Note that \lr{subsampling} and \lr{Negative Sampling} are two \emph{independent} mechanisms: the first affects ``which positive pairs get built,'' the second ``which negative pairs are attached to each positive.''

\section{Fine Points and Hyperparameters}
\label{sec:tricks}

\begin{center}
\small
\begin{tabular}{p{2.8cm} p{3.0cm} p{7.4cm}}
\toprule
Hyperparameter & Common value & Description and effect \\
\midrule
Dimension $d$ & 50 to 300 (sometimes 500) & Larger $\Leftarrow$ more capacity, but with diminishing returns and a need for more data. \\
Window $c$ & 2 to 10 (default 5) & A small window $\Leftarrow$ syntactic/functional similarity (like ``good/bad''); a large window $\Leftarrow$ topical similarity (like ``doctor/hospital''). \\
Number of negatives $k$ & 5 to 20 (little data), 2 to 5 (much data) & More negatives $\Leftarrow$ better signal but cost linear in $k$. \\
Noise power & $0.75$ & Smooths the unigram distribution. \\
\lr{subsampling} $t$ & $10^{-5}$ to $10^{-3}$ & Smaller $\Leftarrow$ more removal of frequent words. \\
Minimum count & 5 & Words with fewer occurrences are removed (their vectors are not reliable). \\
Learning rate $\eta_0$ & $0.025$ (\lr{Skip-gram}), $0.05$ (\lr{CBOW}) & Decreased linearly to $\approx$ 0. \\
Number of epochs & 1 to 10+ & More are needed for small corpora. \\
\bottomrule
\end{tabular}
\end{center}

\begin{itemize}
 \item \textbf{Dynamic window:} instead of a fixed radius $c$, for each center we draw $b\sim\text{Uniform}\{1,\dots,c\}$. Nearer words are in practice seen more often (the adjacent word with probability 1 and the word at distance $c$ with probability $1/c$), which amounts to an implicit distance-based weighting.
 \item \textbf{Initialization:} we give $\bm W$ small random values and $\bm W'$ \textbf{zero}. Since $\bm u_w=\mathbf{0}$, the gradient of $\bm v_c$ is zero in the first step but the $\bm u_w$ are updated; from the next step the gradient flow is established. (In the example of Section~\ref{sec:numeric}, to see nonzero numbers, we took $\bm u_w$ nonzero.)
 \item \textbf{Linear learning-rate decay:} $\eta=\eta_0\big(1-\tfrac{\text{progress}}{\text{total}}\big)$ with a floor of $10^{-4}\eta_0$.
 \item \textbf{Parallel version (\lr{Hogwild}):} several threads write lock-free to the same matrices; since the updates are sparse (only $k+2$ rows), collisions are rare and in practice do no harm.
 \item \textbf{Final vector:} usually $\bm W$ (the center vector) or the sum/average $\bm W+\bm W'$ is used. Similarity is measured by cosine: $\cos(\bm a,\bm b)=\frac{\bm a^\top\bm b}{\|\bm a\|\|\bm b\|}$.
\end{itemize}

\section{\lr{CBOW} with \lr{Negative Sampling}}
\label{sec:cbow}

In \lr{CBOW} the direction of prediction is reversed: we take the average of the context vectors and predict the center word. If the context is $C=\{w_{t-c},\dots,w_{t+c}\}\setminus\{w_t\}$ and the target is $o=w_t$:
\begin{equation}
\bm h=\frac{1}{|C|}\sum_{w\in C}\bm v_w,\qquad
J_{\text{CBOW-NEG}}=-\log\sigma(\bm u_o^\top\bm h)-\sum_{i=1}^{k}\log\sigma(-\bm u_{w_i}^\top\bm h).
\end{equation}
The gradient with respect to $\bm h$ has the same form as \eqref{eq:gradNEG} and is then distributed equally (factor $1/|C|$) among all the context $\bm v_w$'s.

\begin{figure}[ht]
\centering
\begin{tikzpicture}[>=Latex,font=\small]
 \tikzset{n/.style={draw,rounded corners,minimum width=1.5cm,minimum height=0.7cm}}
 \begin{scope}
  \node[font=\bfseries] at (2.0,3.6) {\lr{Skip-gram}};
  \node[n,fill=cCtr!20] (c) at (2,0) {$w_t$};
  \node[n,fill=cPos!18] (a1) at (0,2.2) {$w_{t-2}$};
  \node[n,fill=cPos!18] (a2) at (1.33,2.2) {$w_{t-1}$};
  \node[n,fill=cPos!18] (a3) at (2.66,2.2) {$w_{t+1}$};
  \node[n,fill=cPos!18] (a4) at (4,2.2) {$w_{t+2}$};
  \foreach \i in {1,2,3,4} { \draw[->,thick] (c)--(a\i); }
  \node[font=\scriptsize,gray] at (2,-0.9) {center $\longleftarrow$ each of the contexts};
 \end{scope}
 \begin{scope}[xshift=8cm]
  \node[font=\bfseries] at (2.0,3.6) {\lr{CBOW}};
  \node[n,fill=cCtr!20] (c) at (2,0) {$w_t$};
  \node[n,fill=cPos!18] (a1) at (0,2.2) {$w_{t-2}$};
  \node[n,fill=cPos!18] (a2) at (1.33,2.2) {$w_{t-1}$};
  \node[n,fill=cPos!18] (a3) at (2.66,2.2) {$w_{t+1}$};
  \node[n,fill=cPos!18] (a4) at (4,2.2) {$w_{t+2}$};
  \node[draw,circle,fill=blue!10,inner sep=1pt] (avg) at (2,1.1) {$\bm h$};
  \foreach \i in {1,2,3,4} { \draw[->,thick] (a\i)--(avg); }
  \draw[->,thick] (avg)--(c);
  \node[font=\scriptsize,gray] at (2,-0.9) {average of contexts $\longleftarrow$ center};
 \end{scope}
\end{tikzpicture}
\figcap{The direction of prediction in \lr{Skip-gram} and \lr{CBOW}.}
\end{figure}

\noindent In practice \lr{Skip-gram} is better for rare words and small data (each word generates more examples but it is slower), and \lr{CBOW} is faster and slightly better for frequent words.

\section{Theoretical View: What Does \lr{SGNS} Optimize?}
\label{sec:theory}

\subsection{The Connection to \lr{PMI} Matrix Factorization}

Levy and Goldberg (2014) showed that \lr{SGNS} implicitly factorizes a shifted co-occurrence matrix. A short derivation:

Let $\#(w,c)$ be the number of occurrences of the pair $(w,c)$ in $\mathcal D$, let $\#(w)$ and $\#(c)$ be the total number of occurrences of each word (as center and as context), and let $|\mathcal D|$ be the total number of pairs. The global objective of \lr{SGNS} for each pair $(w,c)$ takes the following form ($x=\bm u_c^\top\bm v_w$):
\[
\ell(w,c)=\#(w,c)\log\sigma(x)+k\cdot\#(w)\cdot P_n(c)\,\log\sigma(-x).
\]
(The first term: $\#(w,c)$ times seen as positive; the second term: for each occurrence of $w$, $k$ negatives, with probability $P_n(c)$ equal to $c$.) Differentiating and setting to zero ($\frac{\dd}{\dd x}$ according to \eqref{eq:sigprops}):
\[
\#(w,c)\,\sigma(-x)-k\#(w)P_n(c)\,\sigma(x)=0
\ \Longrightarrow\ e^{x}=\frac{\sigma(x)}{\sigma(-x)}=\frac{\#(w,c)}{k\,\#(w)\,P_n(c)} .
\]
If, for simplicity, we take $P_n(c)=\#(c)/|\mathcal D|$ (power 1):
\begin{thmbox}[title={The Levy--Goldberg Result}]
\begin{equation}\label{eq:pmi}
\bm u_c^\top\bm v_w\;=\;\log\frac{\#(w,c)\,|\mathcal D|}{\#(w)\,\#(c)}-\log k\;=\;\mathrm{PMI}(w,c)-\log k .
\end{equation}
\end{thmbox}
\noindent That is, at the optimum, the inner product of the vectors equals \lr{PMI} (pointwise mutual information) minus $\log k$. So \lr{SGNS} is equivalent to factorizing the \lr{Shifted PMI} matrix: $\bm W\bm W'^\top\approx \mathrm{PMI}-\log k$. This explains why \lr{word2vec} behaves like count-based methods (\lr{GloVe}, \lr{SVD} on \lr{PMI}). (Although in practice, because $d$ is small, the factorization is approximate, and for unseen pairs $\mathrm{PMI}=-\infty$ causes trouble; \lr{SGNS} resolves this softly, by weighting according to the occurrence count.)

\subsection{\lr{NEG} versus \lr{NCE}}
For the model $p_\theta(w\mid c)=\frac{e^{s_{\theta}(w,c)}}{Z}$, \lr{NCE} (Gutmann and Hyv\"arinen) writes the probability of ``being data'' as
\[
P(D=1\mid c,w)=\frac{p_\theta(w\mid c)}{p_\theta(w\mid c)+k\,\PN(w)}
\]
and in the case where we take $Z$ as the constant 1, $P(D{=}1)=\sigma\big(s_\theta(w,c)-\log(k\PN(w))\big)$. \lr{NEG}, by dropping the term $\log(k\PN(w))$ (that is, assuming $k\PN(w)=1$), arrives at $\sigma(s_\theta(w,c))$. This simplification is ``correct'' only when $k=|V|$ and $\PN$ is uniform; in other cases, \lr{NEG} no longer approximates the \lr{softmax}, but it still produces high-quality vectors.

\subsection{A Comparison Table of Training Methods}
\begin{center}
\small
\begin{adjustbox}{max width=\linewidth}
\begin{tabular}{l c c c c}
\toprule
 & \lr{Full softmax} & \lr{Hier. softmax} & \lr{NCE} & \lr{NEG} \\
\midrule
Cost / pair & $\mathcal O(|V|d)$ & $\mathcal O(d\log|V|)$ & $\mathcal O(kd)$ & $\mathcal O(kd)$ \\
Outputs a true probability distribution? & Yes & Yes & Approximately (needs $\PN$) & No \\
Needs a noise distribution & No & No & Yes & Yes \\
Needs building a tree & No & Yes & No & No \\
Suited to rare words & Moderate & Good & Good & Good \\
Implementation complexity & Low & High & Moderate & Low \\
\bottomrule
\end{tabular}
\end{adjustbox}
\end{center}
\section{\lr{GloVe}: Global Word Vectors}

\begin{center}
\begin{tcolorbox}[enhanced,colback=blue!3,colframe=blue!50!black,width=0.93\linewidth,title={Chapter Roadmap}]
\lr{GloVe} (Pennington, Socher, and Manning, 2014) tries to take the best feature of two worlds: the ``global statistics'' of count-based methods (such as \lr{SVD} on the co-occurrence matrix) and the ``high-quality low-dimensional vectors'' of prediction-based methods (such as \lr{word2vec}). In this chapter we build the co-occurrence matrix step by step, derive the model from an argument about the \emph{ratio of probabilities}, understand the weighted least-squares cost function and the weighting function $f$, write the gradient and \lr{AdaGrad}, solve one complete numerical step with real numbers, see the complete code, and finally compare with \lr{word2vec} and answer common questions.
\end{tcolorbox}
\end{center}

\section{Introduction: Two Families of Methods and the Place of \lr{GloVe}}

There are two general ways to build word vectors:

\begin{enumerate}
 \item \textbf{Count-based methods (\lr{count-based}):} they build the word--word co-occurrence matrix and reduce its dimension by factorization (such as \lr{SVD/LSA}). They fully use the corpus's global statistics and training is fast, but they are often weaker at analogy tasks (``king $-$ man $+$ woman'') and similarity, and raw counts are influenced by frequent words.
 \item \textbf{Prediction-based methods (\lr{predict-based}):} such as \lr{word2vec}; they are trained with a sliding window and \lr{SGD} on \emph{pairs one by one}. The quality of the vectors is good, but they do not use global statistics directly; each repeated pair is processed many times, separately.
\end{enumerate}

\noindent \textbf{The idea of \lr{GloVe}:} gather the co-occurrences \emph{once} in a matrix $X$, and then train the vectors so that their inner product approximates the \emph{logarithm of the co-occurrence}, through a weighted least-squares problem.

\begin{figure}[ht]
\centering
\begin{tikzpicture}[>=Latex,font=\small,box/.style={draw,rounded corners,align=center,minimum width=3.0cm,minimum height=1.0cm}]
 \node[box,fill=gray!10] (c) at (0,0) {Text corpus};
 \node[box,fill=orange!12] (m1) at (-4,-2) {Co-occurrence matrix $X$\\ (global count)};
 \node[box,fill=orange!12] (s) at (-4,-4) {\lr{SVD} / \lr{LSA}\\ factorization};
 \node[box,fill=blue!10] (p1) at (4,-2) {Sliding window\\ (center, context) pairs};
 \node[box,fill=blue!10] (p2) at (4,-4) {\lr{SGD} on each pair\\ (\lr{word2vec})};
 \node[box,fill=green!12] (g1) at (0,-2) {Matrix $X$ (once)};
 \node[box,fill=green!12] (g2) at (0,-4) {Weighted least squares\\ on $\log X_{ij}$ (\lr{GloVe})};
 \draw[->] (c)--(m1); \draw[->] (c)--(g1); \draw[->] (c)--(p1);
 \draw[->] (m1)--(s); \draw[->] (g1)--(g2); \draw[->] (p1)--(p2);
 \node[font=\footnotesize\bfseries,orange!70!black] at (-4,-5.0) {Count-based};
 \node[font=\footnotesize\bfseries,green!40!black] at (0,-5.0) {Hybrid};
 \node[font=\footnotesize\bfseries,blue!60!black] at (4,-5.0) {Prediction-based};
\end{tikzpicture}
\figcap{The place of \lr{GloVe} between count-based and prediction-based methods: a global matrix like count-based methods, and vectors learned by optimization like \lr{word2vec}.}
\end{figure}

\section{The Co-occurrence Matrix (\lr{Co-occurrence Matrix})}
\label{sec:cooc}

\subsection{Definitions}

\begin{defbox}
Let the vocabulary be $V$. We define:
\begin{itemize}
 \item $X_{ij}$: the ``(weighted) count'' of the times word $j$ was seen in the context window of word $i$.
 \item $X_i=\sum_{k}X_{ik}$: the sum of the co-occurrences of word $i$ (the sum of row $i$).
 \item $P_{ij}=P(j\mid i)=\dfrac{X_{ij}}{X_i}$: the probability that word $j$ appears in the context of word $i$.
\end{itemize}
\end{defbox}

\subsection{The Counting Rule with Distance Weighting}
\lr{GloVe} counts each pair at distance $d$ (in number of words) with weight $\dfrac{1}{d}$: nearer words have a larger share. In the symmetric case (the default), a pair $(i,j)$ at distance $d$ adds $1/d$ to both $X_{ij}$ and $X_{ji}$; so $X$ is symmetric.
\begin{equation}\label{eq:incr}
X_{ij}\ \leftarrow\ X_{ij}+\frac{1}{d(i,j)},\qquad X_{ji}\ \leftarrow\ X_{ji}+\frac{1}{d(i,j)}\qquad(1\le d\le c).
\end{equation}

\begin{figure}[ht]
\centering
\begin{tikzpicture}[>=Latex,x=1.65cm,y=1cm]
 \tikzset{wd/.style={draw,rounded corners=2pt,minimum width=1.4cm,minimum height=0.8cm}}
 \node[wd,draw=cPos,very thick,fill=cPos!18] at (0,0) {fox};
 \node[wd,draw=cPos,very thick,fill=cPos!18] at (-1,0) {quick};
 \node[wd,draw=cCtr,very thick,fill=cCtr!25] at (-2,0) {over};
 \node[wd,draw=cPos,very thick,fill=cPos!18] at (-3,0) {dog};
 \node[wd,draw=cPos,very thick,fill=cPos!18] at (-4,0) {lazy};
 \node[wd,fill=gray!8] at (-5,0) {jumped};
 \foreach \x/\w in {0/{\frac12},-1/{1},-3/{1},-4/{\frac12}} { \node[font=\large,cNeg] at (\x,1.0) {$\w$}; }
 \node[font=\small,cNeg] at (-2.5,1.8) {Weight added to $X$ for the center ``over'': $1/d$};
 \foreach \x/\w in {0/2,-1/1,-3/1,-4/2} { \node[font=\scriptsize,cGray] at (\x,-0.7) {$d=\w$}; }
\end{tikzpicture}
\figcap{A window with $c=2$ around ``over.'' Adjacent words ($d=1$) give weight 1 to the matrix and words at distance 2 give weight $\tfrac12$.}
\end{figure}

\subsection{A Complete Example: Building $X$ from Two Sentences}

\begin{exbox}[title={Example 1: Step-by-Step Construction of the Co-occurrence Matrix}]
Two training sentences, window $c=2$, weight $1/d$:
\begin{center}\large
$S_1$: ``fox \ quick \ over \ dog \ lazy \ jumped'' \qquad $S_2$: ``fox \ quick \ jumped''
\end{center}
The vocabulary is numbered in this order: 1=fox, 2=quick, 3=over, 4=dog, 5=lazy, 6=jumped.
\end{exbox}

\paragraph{The first sentence (6 words).} All pairs at distance 1 and 2, and their weights:
\begin{center}
\small
\begin{adjustbox}{max width=\linewidth}
\begin{tabular}{c l c}
\toprule
$d$ & Pairs & Weight of each pair \\
\midrule
1 & (fox,quick), (quick,over), (over,dog), (dog,lazy), (lazy,jumped) & 1 \\
2 & (fox,over), (quick,dog), (over,lazy), (dog,jumped) & 0.5 \\
\bottomrule
\end{tabular}
\end{adjustbox}
\end{center}
\paragraph{The second sentence (3 words).} (fox,quick) with $d=1$ weight 1; (quick,jumped) with $d=1$ weight 1; (fox,jumped) with $d=2$ weight 0.5.

\paragraph{The sum of the two sentences.} The pair (fox,quick) occurs in both $S_1$ and $S_2$: $1+1=2$. The pair (quick,jumped) occurs only in $S_2$ ($d=1$), and (fox,jumped) occurs in $S_2$ with weight $0.5$. The final matrix (symmetric):

\begin{figure}[ht]
\centering
\begin{tikzpicture}[x=1.15cm,y=0.85cm,font=\small]
 \def\names{{"fox","quick","over","dog","lazy","jumped"}}
 \foreach \r/\vals in {
   0/{0,2,0.5,0,0,0.5},
   1/{2,0,1,0.5,0,1},
   2/{0.5,1,0,1,0.5,0},
   3/{0,0.5,1,0,1,0.5},
   4/{0,0,0.5,1,0,1},
   5/{0.5,1,0,0.5,1,0}} {
   \foreach \v [count=\c from 0] in \vals {
     \pgfmathsetmacro{\shade}{\v*40}
     \fill[blue!\shade!white] (-\c,-\r) rectangle ++(-1,-1);
     \draw[gray!50] (-\c,-\r) rectangle ++(-1,-1);
     \node at (-\c-0.5,-\r-0.5) {$\v$};
   }
 }
 \node at (-0.5,0.5) {fox}; \node at (-1.5,0.5) {quick}; \node at (-2.5,0.5) {over};
 \node at (-3.5,0.5) {dog}; \node at (-4.5,0.5) {lazy}; \node at (-5.5,0.5) {jumped};
 \node[anchor=west] at (0.1,-0.5) {fox}; \node[anchor=west] at (0.1,-1.5) {quick};
 \node[anchor=west] at (0.1,-2.5) {over}; \node[anchor=west] at (0.1,-3.5) {dog};
 \node[anchor=west] at (0.1,-4.5) {lazy}; \node[anchor=west] at (0.1,-5.5) {jumped};
 \foreach \s [count=\r from 0] in {3,4.5,3,3,2.5,3} { \node[anchor=east,cNeg] at (-6.1,-\r-0.5) {$X_i=\s$}; }
\end{tikzpicture}
\figcap{The co-occurrence matrix $X$ for the two example sentences ($c=2$, weight $1/d$). A darker color means a larger value; the sum of each row ($X_i$) is written on the left.}
\label{fig:Xmat}
\end{figure}

\paragraph{Computing $P_{ij}$.} For the row ``fox'' ($X_1=3$):
\[
P_{1\cdot}=\Big[\,0,\ \tfrac{2}{3},\ \tfrac{0.5}{3},\ 0,\ 0,\ \tfrac{0.5}{3}\Big]=[\,0,\ 0.667,\ 0.167,\ 0,\ 0,\ 0.167\,].
\]
For the row ``quick'' ($X_2=4.5$): $P_{2\cdot}=[0.444,\ 0,\ 0.222,\ 0.111,\ 0,\ 0.222]$.

\begin{notebox}
\begin{itemize}
 \item The co-occurrence ``fox--quick'' (value 2) is larger than ``fox--over'' (0.5) because they are both closer and appear in two sentences.
 \item In a real corpus, $X$ is a very \textbf{sparse} $|V|\times|V|$ matrix (most entries zero); only the nonzero entries are stored and trained on.
 \item $X$ is built once (one pass over the corpus), not in every training epoch.
\end{itemize}
\end{notebox}
\section{The Main Intuition: Ratios of Probabilities Reveal Meaning}
\label{sec:ratio}

The probability $P_{ik}$ itself is influenced by the frequency of $k$; but the \textbf{ratio} of two probabilities $P_{ik}/P_{jk}$ cancels the effect of the frequent word and shows the semantic relation. The famous example of the \lr{GloVe} paper: two words ``ice'' and ``steam'' and several probe words $k$ (the numbers below are from the table of the original paper, from a 6-billion-word corpus):

\begin{center}
\small
\begin{tabular}{l c c c c}
\toprule
Probe word $k$ & solid & gas & water & fashion \\
\midrule
Probability $P(k\mid\text{\lr{ice}})$ & $1.9\times10^{-4}$ & $6.6\times10^{-5}$ & $3.0\times10^{-3}$ & $1.7\times10^{-5}$ \\
Probability $P(k\mid\text{\lr{steam}})$ & $2.2\times10^{-5}$ & $7.8\times10^{-4}$ & $2.2\times10^{-3}$ & $1.8\times10^{-5}$ \\
\midrule
Ratio $\dfrac{P(k\mid\text{ice})}{P(k\mid\text{steam})}$ & $8.9$ & $8.5\times10^{-2}$ & $1.36$ & $0.96$ \\
\bottomrule
\end{tabular}
\end{center}

\paragraph{Interpretation.}
\begin{itemize}
 \item The word ``solid'': more related to ``ice,'' so the ratio is \textbf{large} ($\gg1$).
 \item The word ``gas'': more related to ``steam,'' so the ratio is \textbf{small} ($\ll1$).
 \item The words ``water'' (related to both) and ``fashion'' (related to neither): the ratio is \textbf{close to 1}.
\end{itemize}
So the ratio $P_{ik}/P_{jk}$ compresses the ``discriminating signal'': for $k$'s related to only one of the two words it is large or small, and for unrelated or shared $k$'s it is close to 1. The goal of \lr{GloVe}: to build vectors in which these ratios are \emph{encoded} in the vector space.

\section{Step-by-Step Derivation of the \lr{GloVe} Model}
\label{sec:derive}

For each word we have two vectors, $\bm w_i$ (the ``word'' vector) and $\widetilde{\bm w}_k$ (the ``context'' vector). We want to find a function $F$ such that
\begin{equation}\label{eq:F1}
F\big(\bm w_i,\bm w_j,\widetilde{\bm w}_k\big)=\frac{P_{ik}}{P_{jk}}.
\end{equation}

\paragraph{Step 1: Only the difference of vectors.} Because the vector space is inherently ``linear'' and we want to measure the relation of $i$ and $j$, we take $F$ to be a function of the \emph{difference} $\bm w_i-\bm w_j$:
\begin{equation}\label{eq:F2}
F\big((\bm w_i-\bm w_j),\widetilde{\bm w}_k\big)=\frac{P_{ik}}{P_{jk}}.
\end{equation}

\paragraph{Step 2: Becoming a number (scalar).} The right-hand side is a number but the inputs of $F$ are vectors. To prevent the components from ``mixing,'' we take the inner product:
\begin{equation}\label{eq:F3}
F\Big((\bm w_i-\bm w_j)^\top\widetilde{\bm w}_k\Big)=\frac{P_{ik}}{P_{jk}}.
\end{equation}

\paragraph{Step 3: Symmetry (homomorphism).} We must be able to swap the roles of ``word'' and ``context'' ($\bm w\leftrightarrow\widetilde{\bm w}$ and $X\leftrightarrow X^\top$) without the model changing. This requires $F$ to be a homomorphism from the group $(\mathbb R,+)$ to $(\mathbb R_{>0},\times)$:
\begin{equation}\label{eq:F4}
F\big((\bm w_i-\bm w_j)^\top\widetilde{\bm w}_k\big)=\frac{F(\bm w_i^\top\widetilde{\bm w}_k)}{F(\bm w_j^\top\widetilde{\bm w}_k)}.
\end{equation}
From \eqref{eq:F3} it follows that
\begin{equation}\label{eq:F5}
F(\bm w_i^\top\widetilde{\bm w}_k)=P_{ik}=\frac{X_{ik}}{X_i}.
\end{equation}
The solution of \eqref{eq:F4} is $F=\exp$ (the function that takes sums to products). So
\begin{equation}\label{eq:F6}
\bm w_i^\top\widetilde{\bm w}_k=\log P_{ik}=\log X_{ik}-\log X_i.
\end{equation}

\paragraph{Step 4: Breaking the artificial symmetry with a bias.} The term $\log X_i$ depends only on $i$ and has nothing to do with $k$, so we absorb it into a \textbf{bias} $b_i$. To keep the relation symmetric with respect to $i$ and $k$, we also add a bias $\tilde b_k$ for the context:
\begin{equation}\label{eq:model}
\boxed{\;\bm w_i^\top\widetilde{\bm w}_j+b_i+\tilde b_j\;\approx\;\log X_{ij}\;}
\end{equation}

\paragraph{The problem: $\log 0$.} Many $X_{ij}$ are zero and $\log0=-\infty$. The \lr{GloVe} solution: only \textbf{nonzero} entries participate in the cost (with a weight function defined in the next section, which is zero for $X_{ij}=0$). (Alternatives such as $\log(1+X_{ij})$ also exist.)

\section{The Cost Function and the Weight Function}
\label{sec:loss}

We fit the model \eqref{eq:model} with \textbf{weighted} least squares:
\begin{thmbox}[title={The \lr{GloVe} Cost Function}]
\begin{equation}\label{eq:Jglove}
\boxed{\;J=\sum_{\substack{i,j=1\\ X_{ij}>0}}^{|V|} f(X_{ij})\Big(\bm w_i^\top\widetilde{\bm w}_j+b_i+\tilde b_j-\log X_{ij}\Big)^{2}\;}
\end{equation}
With the weight function
\begin{equation}\label{eq:f}
f(x)=\begin{cases}(x/x_{\max})^{\alpha}, & x<x_{\max}\\[2pt] 1, & x\ge x_{\max}\end{cases}
\qquad(x_{\max}=100,\ \alpha=\tfrac34\ \text{in the paper}).
\end{equation}
\end{thmbox}

\paragraph{Explanation of formula \eqref{eq:Jglove}.}
\begin{itemize}
 \item \textbf{The residual (\lr{residual})} $e_{ij}=\bm w_i^\top\widetilde{\bm w}_j+b_i+\tilde b_j-\log X_{ij}$: ``the prediction minus the target.'' If it is zero, the model is completely right.
 \item \textbf{The square:} larger errors are penalized heavily (least squares).
 \item \textbf{The weight $f(X_{ij})$:} it determines the importance of each entry (explained below).
 \item \textbf{The sum only over $X_{ij}>0$:} zero entries are dropped ($f(0)=0$ and $\log0$ is avoided); so the cost of each training epoch is proportional to the number of nonzero entries ($\ll|V|^2$).
\end{itemize}

\subsection{Why Do We Need $f$?}
The function $f$ must have three properties:
\begin{enumerate}
 \item $f(0)=0$ so that $f(x)\log^2x$ stays finite as $x\to0$ (zero entries should have no effect).
 \item $f$ should be \textbf{non-decreasing}: rare co-occurrences (which are very noisy) should not get more weight than frequent co-occurrences.
 \item $f$ should be \textbf{small and not grow without bound} for large $x$: very frequent co-occurrences (``and,'' ``in'' with anything) should not dominate the cost; hence the ceiling 1.
\end{enumerate}

\begin{figure}[ht]
\centering
\begin{tikzpicture}
\begin{groupplot}[group style={group size=2 by 1,horizontal sep=1.8cm},width=0.47\linewidth,height=5.4cm,grid=both,grid style={gray!25},xlabel={$x=X_{ij}$},ylabel={$f(x)$},ymin=0,ymax=1.1]
\nextgroupplot[title={Paper: $x_{\max}=100$},xmin=0,xmax=200]
 \addplot[very thick,cBlue,domain=0:100,samples=60]{(x/100)^0.75};
 \addplot[very thick,cBlue,domain=100:200,samples=2]{1};
 \addplot[dashed,cNeg,domain=0:100,samples=60]{x/100};
 \node[font=\scriptsize,cNeg,anchor=west] at (axis cs:60,0.45) {$\alpha=1$};
 \node[font=\scriptsize,cBlue,anchor=west] at (axis cs:3,0.95) {$\alpha=\tfrac34$};
\nextgroupplot[title={Small example: $x_{\max}=2$},xmin=0,xmax=4]
 \addplot[very thick,cBlue,domain=0:2,samples=60]{(x/2)^0.75};
 \addplot[very thick,cBlue,domain=2:4,samples=2]{1};
 \addplot[only marks,mark=*,cNeg] coordinates {(0.5,0.3536)(1,0.5946)(1.5,0.8059)(2,1)};
\end{groupplot}
\end{tikzpicture}
\figcap{The weight function $f$. Left: the paper's setting ($\alpha=0.75$ curve; the dashed line is $\alpha=1$, linear). Right: the same function with $x_{\max}=2$, used in this chapter's numerical example; the points are the values $f(0.5)=0.354$, $f(1)=0.595$, $f(1.5)=0.806$, and $f(2)=1$.}
\label{fig:f}
\end{figure}

\begin{notebox}
$\alpha=\tfrac34$ and $x_{\max}=100$ are empirical findings of the paper and, like the power $\tfrac34$ in \lr{word2vec}, have no definitive theoretical justification; the authors reported that $\tfrac34$ is slightly better than $\alpha=1$.
\end{notebox}

\section{Gradients and Optimization with \lr{AdaGrad}}
\label{sec:grad}

For a nonzero entry $(i,j)$, its contribution to \eqref{eq:Jglove} is $J_{ij}=f(X_{ij})\,e_{ij}^{2}$, where
$e_{ij}=\bm w_i^\top\widetilde{\bm w}_j+b_i+\tilde b_j-\log X_{ij}$. By the chain rule ($\partial e_{ij}/\partial\bm w_i=\widetilde{\bm w}_j$, and so on):
\begin{equation}\label{eq:gradglove}
\begin{aligned}
\frac{\partial J_{ij}}{\partial\bm w_i}&=2f(X_{ij})\,e_{ij}\,\widetilde{\bm w}_j, &
\frac{\partial J_{ij}}{\partial\widetilde{\bm w}_j}&=2f(X_{ij})\,e_{ij}\,\bm w_i,\\[3pt]
\frac{\partial J_{ij}}{\partial b_i}&=2f(X_{ij})\,e_{ij}, &
\frac{\partial J_{ij}}{\partial\tilde b_j}&=2f(X_{ij})\,e_{ij}.
\end{aligned}
\end{equation}

\paragraph{Interpretation.} If $e_{ij}>0$ (the prediction exceeds the target), the gradient is positive and the update \emph{decreases} the inner product and the biases; if $e_{ij}<0$ it increases them. The step size is scaled by $f(X_{ij})$.

\subsection{\lr{AdaGrad}}
The official implementation uses \lr{AdaGrad}: for each parameter it keeps the sum of squared past gradients $G$ (initial value 1) and
\begin{equation}\label{eq:adagrad}
\theta\leftarrow\theta-\eta\,\frac{g}{\sqrt{G}},\qquad G\leftarrow G+g^{2}.
\end{equation}
the effective rate of each parameter is automatically adjusted: frequent parameters (common words) get a smaller rate and rare parameters a larger rate.

\begin{warnbox}
In the official \lr{C} code the factor 2 in \eqref{eq:gradglove} is dropped (that is, the gradient $f\,e\,\widetilde{\bm w}_j$ is used); this is equivalent to doubling $\eta$, and in this chapter we also use the same convention (as in the official code). When comparing numbers with formula \eqref{eq:gradglove}, remember this factor of 2.
\end{warnbox}
\section{A Complete Numerical Example: One \lr{GloVe} Training Step}
\label{glove:sec:numeric}

\begin{exbox}[title={Specification of Example 2}]
From the matrix of Figure~\ref{fig:Xmat} we take one entry: $i=$ ``fox,'' $j=$ ``over.'' The value is $X_{ij}=0.5$ (only once with $d=2$ in $S_1$). Settings of the small example: $d=2$, $x_{\max}=2$, $\alpha=0.75$, $\eta=0.5$, and the initial \lr{AdaGrad} value $G=1$.
\[
\bm w_i=\begin{bmatrix}0.3\\-0.2\end{bmatrix},\quad
\widetilde{\bm w}_j=\begin{bmatrix}0.1\\0.4\end{bmatrix},\quad
b_i=0.1,\quad \tilde b_j=-0.05 .
\]
\end{exbox}

\subsection*{Step 1: Weight and Target}
\[
f(0.5)=\Big(\frac{0.5}{2}\Big)^{0.75}=0.25^{0.75}=\mathbf{0.3536},\qquad
\log X_{ij}=\ln0.5=\mathbf{-0.6931}.
\]

\subsection*{Step 2: Prediction and Residual}
\begin{align*}
\hat y&=\bm w_i^\top\widetilde{\bm w}_j+b_i+\tilde b_j=0.3(0.1)+(-0.2)(0.4)+0.1-0.05=0.03-0.08+0.05=\mathbf{0},\\
e_{ij}&=\hat y-\log X_{ij}=0-(-0.6931)=\mathbf{+0.6931}.
\end{align*}
That is, the model ``under-predicts'' and the inner product and biases must become \emph{larger}.

\subsection*{Step 3: The Entry's Contribution to the Cost}
\[
J_{ij}=f\,e_{ij}^2=0.3536\times0.6931^2=0.3536\times0.4805=\mathbf{0.1699}.
\]

\subsection*{Step 4: Gradients (with the Official Code Convention, without the Factor 2)}
The common value $f\,e_{ij}=0.3536\times0.6931=0.2451$. Then
\begin{align*}
g_{\bm w_i}&=0.2451\,\widetilde{\bm w}_j=[\,0.0245,\ 0.0980\,]^\top, &
g_{\widetilde{\bm w}_j}&=0.2451\,\bm w_i=[\,0.0735,\ -0.0490\,]^\top,\\
g_{b_i}&=0.2451, & g_{\tilde b_j}&=0.2451 .
\end{align*}

\subsection*{Step 5: The \lr{AdaGrad} Update ($\eta=0.5$ and $G=1$ in the First Step)}
From $\theta\leftarrow\theta-\eta\,g/\sqrt G$ with $G=1$:
\begin{align*}
\bm w_i^{\text{new}}&=\begin{bmatrix}0.3-0.5(0.0245)\\-0.2-0.5(0.0980)\end{bmatrix}=\begin{bmatrix}\mathbf{0.2878}\\ \mathbf{-0.2490}\end{bmatrix},\\
\widetilde{\bm w}_j^{\text{new}}&=\begin{bmatrix}0.1-0.5(0.0735)\\0.4-0.5(-0.0490)\end{bmatrix}=\begin{bmatrix}\mathbf{0.0632}\\ \mathbf{0.4245}\end{bmatrix},\\
b_i^{\text{new}}&=0.1-0.5(0.2451)=\mathbf{-0.0225},\qquad
\tilde b_j^{\text{new}}=-0.05-0.5(0.2451)=\mathbf{-0.1725}.
\end{align*}
Then the accumulators are updated: $G_{\bm w_i}\leftarrow[1.0006,\,1.0096]$, $G_{\widetilde{\bm w}_j}\leftarrow[1.0054,\,1.0024]$, $G_{b}\leftarrow1.0601$ (each: $1+g^2$).

\subsection*{Step 6: Checking}
The new prediction:
\[
\hat y^{\text{new}}=0.2878(0.0632)+(-0.2490)(0.4245)+(-0.0225)+(-0.1725)=\mathbf{-0.2826},
\]
The residual $e^{\text{new}}=-0.2826+0.6931=0.4106$ and $J^{\text{new}}_{ij}=0.3536\times0.4106^2=\mathbf{0.0596}$. The loss of this entry decreased from $0.1699$ to $0.0596$; the prediction moved from $0$ to $-0.283$, closer to the target $-0.693$.

\begin{notebox}
A large part of the improvement came from the change in the \textbf{biases} ($-0.0225-0.1725\approx-0.195$) and a smaller part from the vectors. In real training the biases absorb the overall frequency of the word (the same $\log X_i$ of \eqref{eq:F6}) and the vectors the subtler relations.
\end{notebox}

\subsection{Training on the Whole Example Matrix}
If we repeat this same update over all 22 nonzero entries of the matrix of Figure~\ref{fig:Xmat} (in random order each epoch), the cost $J$ drops rapidly:

\begin{figure}[ht]
\centering
\begin{tikzpicture}
\begin{axis}[width=0.78\linewidth,height=6cm,ymode=log,xlabel={Epoch number},ylabel={Cost $J$},grid=both,grid style={gray!25},xmin=0,xmax=40]
 \addplot[very thick,cBlue,mark=*,mark size=1.2pt] coordinates {%
(0,3.20602) (1,1.62933) (2,1.38237) (3,1.11782) (4,0.95840) (5,0.77693) (6,0.62794) (7,0.51229) (8,0.38826) (9,0.28879) (10,0.20650) (11,0.15562) (12,0.10398) (13,0.06989) (14,0.04732) (15,0.03301) (16,0.02045) (17,0.01318) (18,0.00806) (19,0.00525) (20,0.00330) (21,0.00198) (22,0.00126) (23,0.00083) (24,0.00056) (25,0.00040) (26,0.00027) (27,0.00020) (28,0.00014) (29,0.00011) (30,0.00008) (31,0.00006) (32,0.00005) (33,0.00004) (34,0.00004) (35,0.00003) (36,0.00002) (37,0.00002) (38,0.00002) (39,0.00001) (40,0.00001) };
\end{axis}
\end{tikzpicture}
\figcap{The decrease of the \lr{GloVe} cost on the $6\times6$ example matrix ($d=2$, $x_{\max}=2$, $\eta=0.5$). From $J\approx3.2$ at the start it reaches a value very close to zero (the vertical axis is logarithmic). This small matrix can be fit almost exactly; on real data, with limited $d$, the cost reaches a positive floor.}
\label{fig:gloss}
\end{figure}

\subsection{The Complete Algorithm}

\begin{tcolorbox}[enhanced,breakable,colback=gray!4,colframe=black!60,title={Algorithm: Training \lr{GloVe}}]
\textbf{Input:} corpus, window $c$, $d$, $x_{\max}$, $\alpha$, $\eta$, number of epochs.
\begin{enumerate}
 \item \textbf{Build $X$:} for each sentence and each pair at distance $d\le c$: add $1/d$ to $X_{ij}$ and $X_{ji}$.
 \item Keep the list $\{(i,j,X_{ij}):X_{ij}>0\}$; precompute $f_{ij}$ and $\log X_{ij}$.
 \item Initialization: $\bm w,\widetilde{\bm w},b,\tilde b$ small random; $G=1$.
 \item For each epoch:
 \begin{enumerate}
   \item Shuffle the list of entries.
   \item For each $(i,j)$: $e=\bm w_i^\top\widetilde{\bm w}_j+b_i+\tilde b_j-\log X_{ij}$; \ $g=f_{ij}\,e$.
   \item Gradients: $g\widetilde{\bm w}_j$, $g\bm w_i$, $g$, $g$.
   \item \lr{AdaGrad} update \eqref{eq:adagrad} for $\bm w_i,\widetilde{\bm w}_j,b_i,\tilde b_j$.
 \end{enumerate}
 \item Output: the final vector of each word $\bm w_i+\widetilde{\bm w}_i$.
\end{enumerate}
\end{tcolorbox}

\section{A Complete Implementation with \lr{NumPy}}
\label{glove:sec:code}

The code below is complete and runnable (building $X$ with weight $1/d$, the weight function, \lr{AdaGrad}, and the final vector $\bm W+\widetilde{\bm W}$). A separate version is in the file \lr{glove.py}.

\begin{latin}
\begin{lstlisting}[language=Python,caption={glove.py: GloVe in NumPy},label={lst:glove}]
"""
GloVe (Global Vectors) -- minimal, readable NumPy implementation.

Model:     w_i . wt_j + b_i + bt_j  ~  log X_ij
Loss:      J = sum_{(i,j): X_ij > 0}  f(X_ij) * (w_i . wt_j + b_i + bt_j - log X_ij)^2
Optimizer: AdaGrad (as in the original C implementation)
"""
import numpy as np
from collections import Counter, defaultdict

def build_cooccurrence(sentences, stoi, window=2, weighted=True):
    """Symmetric co-occurrence counts. A pair at distance d adds 1/d (or 1)."""
    X = defaultdict(float)
    for sent in sentences:
        ids = [stoi[w] for w in sent if w in stoi]
        for pos, i in enumerate(ids):
            for d in range(1, window + 1):
                if pos + d >= len(ids):
                    break
                j = ids[pos + d]
                inc = 1.0 / d if weighted else 1.0
                X[(i, j)] += inc          # symmetric: count both directions
                X[(j, i)] += inc
    return X

def weight_fn(x, x_max=100.0, alpha=0.75):
    """f(x) = (x / x_max)^alpha if x < x_max else 1."""
    return np.where(x < x_max, (x / x_max) ** alpha, 1.0)

class GloVe:
    def __init__(self, sentences, dim=20, window=2, x_max=100.0, alpha=0.75,
                 lr=0.05, epochs=50, min_count=1, seed=0):
        self.rng = np.random.default_rng(seed)
        self.dim, self.x_max, self.alpha = dim, x_max, alpha
        self.lr, self.epochs = lr, epochs

        cnt = Counter(w for s in sentences for w in s)
        words = sorted([w for w, c in cnt.items() if c >= min_count], key=lambda w: (-cnt[w], w))
        self.itos = words
        self.stoi = {w: i for i, w in enumerate(words)}
        V = len(words)

        X = build_cooccurrence(sentences, self.stoi, window)
        keys = list(X.keys())
        self.I = np.array([k[0] for k in keys])
        self.J = np.array([k[1] for k in keys])
        self.Xv = np.array([X[k] for k in keys])
        self.logX = np.log(self.Xv)
        self.f = weight_fn(self.Xv, x_max, alpha)

        # Parameters: two vector sets + two biases
        self.W = (self.rng.random((V, dim)) - 0.5) / dim
        self.Wt = (self.rng.random((V, dim)) - 0.5) / dim
        self.b = (self.rng.random(V) - 0.5) / dim
        self.bt = (self.rng.random(V) - 0.5) / dim
        # AdaGrad accumulators (initialised to 1 as in the reference C code)
        self.gW, self.gWt = np.ones((V, dim)), np.ones((V, dim))
        self.gb, self.gbt = np.ones(V), np.ones(V)

    def loss(self):
        pred = np.sum(self.W[self.I] * self.Wt[self.J], axis=1) + self.b[self.I] + self.bt[self.J]
        return float(np.sum(self.f * (pred - self.logX) ** 2))

    def train(self, verbose=True):
        n = len(self.Xv)
        for ep in range(self.epochs):
            for k in self.rng.permutation(n):          # shuffle non-zero entries
                i, j = self.I[k], self.J[k]
                wi, wj = self.W[i].copy(), self.Wt[j].copy()
                # residual e = w_i . wt_j + b_i + bt_j - log X_ij
                e = wi @ wj + self.b[i] + self.bt[j] - self.logX[k]
                fe = self.f[k] * e
                # gradients of J/2 (the factor 2 is absorbed into the learning rate)
                gwi, gwj = fe * wj, fe * wi
                # AdaGrad updates
                self.W[i] -= self.lr * gwi / np.sqrt(self.gW[i])
                self.Wt[j] -= self.lr * gwj / np.sqrt(self.gWt[j])
                self.b[i] -= self.lr * fe / np.sqrt(self.gb[i])
                self.bt[j] -= self.lr * fe / np.sqrt(self.gbt[j])
                self.gW[i] += gwi ** 2
                self.gWt[j] += gwj ** 2
                self.gb[i] += fe ** 2
                self.gbt[j] += fe ** 2
            if verbose and ((ep + 1) % max(1, self.epochs // 5) == 0 or ep == 0):
                print(f"epoch {ep + 1:3d}/{self.epochs}  J = {self.loss():.4f}")

    def vectors(self):
        # Final embedding = W + Wt (recommended by the GloVe paper)
        return self.W + self.Wt

    def most_similar(self, word, topn=4):
        E = self.vectors()
        E = E / (np.linalg.norm(E, axis=1, keepdims=True) + 1e-12)
        sims = E @ E[self.stoi[word]]
        order = np.argsort(-sims)
        return [(self.itos[i], round(float(sims[i]), 2)) for i in order if self.itos[i] != word][:topn]

if __name__ == "__main__":
    rng = np.random.default_rng(1)
    animals = ["cat", "dog", "mouse", "horse", "rabbit"]
    fruits = ["apple", "banana", "orange", "grape", "mango"]
    a_verbs = ["runs", "sleeps", "chases", "barks", "jumps"]
    f_verbs = ["tastes", "ripens", "grows", "falls", "rots"]
    sents = []
    for _ in range(3000):
        if rng.random() < 0.5:
            sents.append(["the", str(rng.choice(["small", "fast", "furry"])), str(rng.choice(animals)),
                          str(rng.choice(a_verbs)), "today"])
        else:
            sents.append(["the", str(rng.choice(["sweet", "fresh", "juicy"])), str(rng.choice(fruits)),
                          str(rng.choice(f_verbs)), "today"])
    model = GloVe(sents, dim=20, window=2, x_max=100, alpha=0.75, lr=0.05, epochs=50, seed=0)
    print("non-zero entries:", len(model.Xv))
    model.train()
    for w in ["cat", "apple", "runs"]:
        print(w, "->", model.most_similar(w))
\end{lstlisting}
\end{latin}

\noindent The output of running on the same synthetic two-topic corpus (animals and fruits) used in the \lr{word2vec} chapter:
\begin{latin}
\begin{lstlisting}[language={},basicstyle=\ttfamily\footnotesize,numbers=none,caption={Output of glove.py}]
non-zero entries: 292
epoch   1/50  J = 3367.7365
epoch  10/50  J = 18.1380
epoch  20/50  J = 10.6260
epoch  30/50  J = 3.7208
epoch  40/50  J = 1.3901
epoch  50/50  J = 1.0777
cat -> [('mouse', 1.0), ('rabbit', 1.0), ('horse', 1.0), ('dog', 1.0)]
apple -> [('mango', 1.0), ('orange', 1.0), ('banana', 1.0), ('grape', 1.0)]
runs -> [('jumps', 1.0), ('chases', 1.0), ('sleeps', 1.0), ('barks', 1.0)]
\end{lstlisting}
\end{latin}

\noindent The cost goes from about 3368 in the first epoch to about 1, and words of the same topic come close together in the vector space. (The corpus is very simple and synthetic, so the similarities saturate at 1.0; in a real corpus this is not so.)
\section{Fine Points and Hyperparameters}

\begin{center}
\small
\begin{tabular}{p{2.7cm} p{3.2cm} p{7.4cm}}
\toprule
Hyperparameter & Common value & Description \\
\midrule
Dimension $d$ & 50 to 300 & Larger $\Leftarrow$ more capacity; the paper reports 300-dimensional vectors. \\
Window size $c$ & 10 (paper, symmetric) & A larger window than usual in \lr{word2vec}, since the weight $1/d$ weakens distant words. \\
$x_{\max}$ & 100 & The ceiling of the weight function; for a small corpus a smaller value can be taken. \\
$\alpha$ & $0.75$ & The shape of the weight curve in \eqref{eq:f}. \\
Learning rate $\eta$ & $0.05$ & With \lr{AdaGrad}. \\
Number of epochs & 50 (for $d<300$), 100 (for $d\ge300$) & According to the paper. \\
Minimum word count & 5 to 100 (usually a few dozen) & Controls the vocabulary $|V|$. \\
Final vector & $\bm W+\widetilde{\bm W}$ & The sum of the two sets of vectors; in the paper slightly better than either alone. \\
\bottomrule
\end{tabular}
\end{center}

\begin{itemize}
 \item \textbf{Symmetric or asymmetric window:} in the symmetric case both left and right context are counted (the matrix $X$ is symmetric). In the asymmetric case only one side; the matrix becomes asymmetric.
 \item \textbf{Counting with weight $1/d$ or unweighted:} with weight $1/d$ (default) closeness matters more; unweighted, all pairs within the window are equal.
 \item \textbf{Building $X$ and training are separate:} one can build $X$ once and train on it many times with different hyperparameters.
\end{itemize}

\section{The Relation to \lr{word2vec} and Matrix Factorization}
\label{sec:rel}

\subsection{\lr{Skip-gram} as a Global Objective}
The \lr{Skip-gram} objective with \lr{softmax} can be written globally by grouping identical pairs. With $Q_{ij}=\dfrac{\exp(\bm w_i^\top\widetilde{\bm w}_j)}{\sum_k\exp(\bm w_i^\top\widetilde{\bm w}_k)}$:
\[
J_{\text{SG}}=-\sum_{i,j}X_{ij}\log Q_{ij}=-\sum_{i}X_i\sum_{j}P_{ij}\log Q_{ij}=\sum_i X_i\,H(P_i,Q_i),
\]
that is, a weighted sum of the \emph{cross-entropy} between the true distribution $P_i$ and the model distribution $Q_i$. Pennington et al. argued:
\begin{enumerate}
 \item Cross-entropy requires normalization over the whole vocabulary (expensive).
 \item By dropping the normalization and using ``least squares on logarithms'' we arrive at $\sum_i X_i\big(\log\hat P_{ij}-\log\hat Q_{ij}\big)^2$, which is much cheaper.
 \item We replace the weight $X_i$ with the function $f(X_{ij})$ (Section~\ref{sec:loss}), which acts on \emph{each entry} and behaves better.
\end{enumerate}
The result is exactly \eqref{eq:Jglove}.

\subsection{The Relation to \lr{PMI}}
If we do not leave the biases free and take $b_i=\log X_i$ and $\tilde b_j=\log X_j-\log N$ (with $N=\sum_{i,j}X_{ij}$), the model \eqref{eq:model} becomes
\[
\bm w_i^\top\widetilde{\bm w}_j\approx\log X_{ij}-\log X_i-\log X_j+\log N=\log\frac{X_{ij}\,N}{X_i\,X_j}=\mathrm{PMI}(i,j).
\]
So \lr{GloVe} can be seen as the factorization of a type of \lr{PMI} matrix; with the difference that the biases are \emph{learned} and need not be exactly $\log X_i$. (In the ``theoretical view'' section of the \lr{word2vec} chapter it was shown that \lr{SGNS} also factorizes $\mathrm{PMI}-\log k$; so the two models are mathematically close.)

\subsection{Comparison Table}
\begin{center}
\small
\begin{tabular}{p{3.2cm} p{5.2cm} p{5.2cm}}
\toprule
 & \lr{word2vec (SGNS)} & \lr{GloVe} \\
\midrule
The data it sees & Window pairs, one by one (streaming) & The global matrix $X$ (aggregated counts) \\
Objective & Binary classification (real versus noise) & Weighted least squares on $\log X_{ij}$ \\
Negative samples & Yes & No \\
Memory use & Low (only the vectors) & Sparse matrix $X$ + the vectors \\
Each training epoch & One pass over the corpus & One pass over the nonzero entries of $X$ \\
Effect of pair repetition & Each repetition is one update & Repetitions have already been summed in $X_{ij}$ \\
Probabilistic model? & No & No \\
Final vectors & Usually $\bm W$ & $\bm W+\widetilde{\bm W}$ \\
\bottomrule
\end{tabular}
\end{center}

\section{Mathematical Formulation and a Unified Comparison of the Models}
\label{sec:w2vloss}

For a pair $(c,o)$ the steps of computation are always the same: we read the vectors from the matrices, build a score, convert the score to a pseudo-probability value, and take the loss.

\subsection{\lr{Skip-gram} with the Full \lr{softmax}}

\paragraph{Computation steps.}
\begin{align}
\bm v_c&=\bm W[c,:]\in\Z^{d} &&\text{(reading one row)}\label{eq:sm1}\\
\bm z&=\bm W'\,\bm v_c\in\Z^{|V|} &&\text{(scores of all words; } z_w=\bm u_w^\top\bm v_c)\label{eq:sm2}\\
p(w\mid c)&=\frac{e^{z_w}}{\sum_{w'\in V}e^{z_{w'}}}=\softmax(\bm z)_w &&\text{(distribution over the vocabulary)}\label{eq:sm3}\\
\ell(c,o)&=-\log p(o\mid c)=-z_o+\log\sum_{w'\in V}e^{z_{w'}} &&\text{(loss of one pair)}\label{eq:sm4}
\end{align}
and the total loss is the average (or sum) over all pairs of $\mathcal D$:
\begin{equation}\label{eq:Jsm}
J_{\text{softmax}}=\frac{1}{|\mathcal D|}\sum_{(c,o)\in\mathcal D}\ell(c,o).
\end{equation}

\paragraph{Notes on the formula.}
\begin{itemize}
 \item The input of \eqref{eq:sm1}: the index $c$; the input of \eqref{eq:sm4}: the target index $o$. The model takes no other input.
 \item \eqref{eq:sm2} is the product of a $|V|\times d$ matrix by a $d$-dimensional vector: $|V|d$ multiplications.
 \item The expression $\log\sum e^{z}$ is called \lr{log-sum-exp}; for numerical stability in practice $\max_w z_w$ is subtracted from all.
 \item Reference value: if all scores are equal, $p=1/|V|$ and $\ell=\log|V|$. A trained loss must go below $\log|V|$.
\end{itemize}

\subsection{\lr{Skip-gram} with Negative Sampling (\lr{SGNS})}

\paragraph{Computation steps.}
{\small\begin{align}
s_o&=\bm u_o^\top\bm v_c, & s_i&=\bm u_{w_i}^\top\bm v_c\quad(i=1,\dots,k),\label{eq:ns1}\\
\ell_{\text{NEG}}(c,o)&=-\log\sigma(s_o)-\sum_{i=1}^{k}\log\sigma(-s_i),\qquad\sigma(x)=\frac{1}{1+e^{-x}}.\label{eq:ns2}
\end{align}}
Inputs: the indices $c$, $o$, and $k$ negative indices; only $k+2$ rows are read: $\bm v_c$ from $\bm W$ and $k+1$ vectors from $\bm W'$. The total loss, as in \eqref{eq:Jsm}, is the average of $\ell_{\text{NEG}}$ over the samples.

\paragraph{The two terms.} The first term $-\log\sigma(s_o)$ is small when $s_o$ is large (the true pair should get a high score), and the negative terms $-\log\sigma(-s_i)$ are small when $s_i$ is negative (the fake pairs should get a low score).

\paragraph{Reference value.} If all scores are zero, $\sigma=0.5$ and $\ell=(k+1)\ln2$. For $k=2$ it equals $2.079$.

\paragraph{The difference from \lr{softmax}.} In \eqref{eq:sm3} the probabilities over the whole vocabulary sum to 1. In \eqref{eq:ns2} each $\sigma(s)$ is independent and they do not sum to 1: the output is not a probability distribution.

\subsection{\lr{CBOW}}
\begin{align}
\bm h&=\frac{1}{|\mathcal C|}\sum_{c'\in\mathcal C}\bm W[c',:]\in\Z^{d} &&\text{(average of the context vectors)}\\
\ell_{\text{CBOW-softmax}}&=-\log\frac{e^{\bm u_o^\top\bm h}}{\sum_{w'}e^{\bm u_{w'}^\top\bm h}},\notag\\
\ell_{\text{CBOW-NEG}}&=-\log\sigma(\bm u_o^\top\bm h)-\sum_{i=1}^{k}\log\sigma(-\bm u_{w_i}^\top\bm h).\notag
\end{align}
The only difference from \lr{Skip-gram}: the ``center'' vector $\bm v_c$ is replaced by the average $\bm h$, and $o$ is the center word. The matrix $\bm W$ is used for the input (contexts) and $\bm W'$ for the output (target).

\subsection{\lr{Hierarchical Softmax} (Briefly)}
The vocabulary is placed in a binary tree and each word has a path from the root to a leaf. With $\mathrm{path}(o)=(n_1,\dots,n_L)$ and sign $\epsilon_\ell=+1$ (left) or $-1$ (right):
\[
p(o\mid c)=\prod_{\ell=1}^{L}\sigma\big(\epsilon_\ell\,\bm u_{n_\ell}^\top\bm v_c\big),\qquad \ell(c,o)=-\log p(o\mid c).
\]
Here $\bm u_n$ is the vector of an ``inner node,'' not a word vector; the second matrix has $|V|-1$ rows, and each pair builds only $L\approx\log_2|V|$ scores instead of $|V|$.

\subsection{The Loss Function of the Global Method}
\label{sec:gloveloss}

Input: triples $(i,j,X_{ij})$ with $X_{ij}>0$. For each triple:
\begin{align}
\hat y_{ij}&=\bm w_i^\top\widetilde{\bm w}_j+b_i+\tilde b_j, & \bm w_i&=\bm W[i,:],\ \ \widetilde{\bm w}_j=\widetilde{\bm W}[j,:],\label{eq:gl1}\\
e_{ij}&=\hat y_{ij}-\log X_{ij},\label{eq:gl2}\\
J_{ij}&=f(X_{ij})\,e_{ij}^{2},\qquad f(x)=\begin{cases}(x/x_{\max})^{\alpha},&x<x_{\max}\\1,&x\ge x_{\max}\end{cases}\label{eq:gl3}
\end{align}
and the total loss is the sum (not the average) over all nonzero entries:
\begin{equation}\label{eq:Jgl}
J_{\text{GloVe}}=\sum_{X_{ij}>0}J_{ij}=\sum_{X_{ij}>0}f(X_{ij})\Big(\bm w_i^\top\widetilde{\bm w}_j+b_i+\tilde b_j-\log X_{ij}\Big)^{2}.
\end{equation}

\paragraph{Structural differences from \lr{word2vec}.}
\begin{itemize}
 \item The target is a \textbf{fixed number} $\log X_{ij}$, not a 0/1 ``label'' or a correct word.
 \item There is no \lr{softmax}, sigmoid, or negative sample; the problem is regression.
 \item The prediction $\hat y$ includes a \textbf{bias}; in standard \lr{SGNS} there is no bias.
 \item Each entry is weighted by $f(X_{ij})$; in \lr{word2vec} every pair (every repetition) has an equal weight, but the repetition of pairs itself appears as several examples.
\end{itemize}

\begin{figure}[ht]
\centering
\begin{tikzpicture}
\begin{groupplot}[group style={group size=2 by 1,horizontal sep=1.9cm},width=0.47\linewidth,height=5.4cm,grid=both,grid style={gray!25}]
\nextgroupplot[xlabel={Score $s$},ylabel={Loss},title={\lr{SGNS}},ymin=0,ymax=5,xmin=-5,xmax=5,legend pos=north east]
 \addplot[very thick,cPos,domain=-5:5,samples=80]{ln(1+exp(-x))};
 \addlegendentry{$-\log\sigma(s)$ positive}
 \addplot[very thick,cNeg,domain=-5:5,samples=80]{ln(1+exp(x))};
 \addlegendentry{$-\log\sigma(-s)$ negative}
\nextgroupplot[xlabel={Prediction $\hat y$},ylabel={$J_{ij}$},title={\lr{GloVe}: $x_{\max}=2$},ymin=0,ymax=3,xmin=-2,xmax=3,legend pos=north east]
 \addplot[very thick,cBlue,domain=-2:3,samples=60]{(1)*(x-0.6931)^2};
 \addlegendentry{$X=2$, $f=1$}
 \addplot[very thick,cNeg,domain=-2:3,samples=60]{0.5946*(x-0)^2};
 \addlegendentry{$X=1$, $f=0.59$}
 \addplot[very thick,cPos,domain=-2:3,samples=60]{0.3536*(x+0.6931)^2};
 \addlegendentry{$X=0.5$, $f=0.35$}
\end{groupplot}
\end{tikzpicture}
\figcap{Left: the losses of the two \lr{SGNS} terms as a function of the score (unbounded on the wrong side). Right: the loss of one \lr{GloVe} entry is a parabola with its minimum at $\hat y=\log X_{ij}$ and a width that depends on the weight $f$; a smaller entry has a wider (less influential) parabola.}
\label{fig:losscurves}
\end{figure}

\section{A Numerical Example: The Forward Path Only (from Input to Loss)}
\label{sec:forward}

In this section, for each model we give one specific input and solve the steps above with numbers up to the loss value. No gradient is computed.

\begin{exbox}[title={Shared Parameters (Current Values of the Matrices)}]
Vocabulary: 0=fox, 1=quick, 2=over, 3=dog, 4=lazy, 5=jumped; $|V|=6$ and $d=3$.
\begin{center}
\small
\begin{tabular}{c c c}
\toprule
Index $w$ & Row $\bm W[w]=\bm v_w$ & Row $\bm W'[w]=\bm u_w$ \\
\midrule
$0$ & $[\,0.2,\,-0.4,\,0.1\,]$ & $[\,0.1,\,-0.2,\,0.4\,]$ \\
$1$ & $[\,0.1,\,0.3,\,-0.2\,]$ & $[\,0.5,\,0.1,\,-0.3\,]$ \\
$2$ & $[\,0.5,\,-0.1,\,0.3\,]$ & $[\,-0.3,\,0.4,\,0.2\,]$ \\
$3$ & $[\,-0.2,\,0.1,\,0.4\,]$ & $[\,0.3,\,0.6,\,-0.2\,]$ \\
$4$ & $[\,0.3,\,0.2,\,-0.1\,]$ & $[\,-0.4,\,0.2,\,0.5\,]$ \\
$5$ & $[\,-0.1,\,0.4,\,0.2\,]$ & $[\,0.2,\,-0.5,\,0.1\,]$ \\
\bottomrule
\end{tabular}
\end{center}
\end{exbox}

\subsection{Example 4: \lr{Skip-gram} with the Full \lr{softmax}}
\textbf{Input:} $(c,o)=(0,1)$, that is, center ``fox,'' context ``quick.''

\paragraph{Step 1: The center vector.} $\bm v_c=\bm W[0]=[0.2,\,-0.4,\,0.1]$.

\paragraph{Step 2: The scores of all six words} $\bm z=\bm W'\bm v_c$:
{\footnotesize\begin{align*}
z_0&=0.1(0.2)+(-0.2)(-0.4)+0.4(0.1)=0.14, &
z_1&=0.5(0.2)+0.1(-0.4)+(-0.3)(0.1)=0.03,\\
z_2&=-0.3(0.2)+0.4(-0.4)+0.2(0.1)=-0.20, &
z_3&=0.3(0.2)+0.6(-0.4)+(-0.2)(0.1)=-0.20,\\
z_4&=-0.4(0.2)+0.2(-0.4)+0.5(0.1)=-0.11, &
z_5&=0.2(0.2)+(-0.5)(-0.4)+0.1(0.1)=0.25.
\end{align*}}

\paragraph{Step 3: \lr{softmax}.} $\sum e^{z}=1.1503+1.0305+0.8187+0.8187+0.8958+1.2840\approx5.9980$. The probabilities:
\begin{center}
\small
\begin{tabular}{c c c c c c c}
\toprule
Word & fox & quick (target) & over & dog & lazy & jumped \\
\midrule
$p(w\mid c)$ & $0.1918$ & $\mathbf{0.1718}$ & $0.1365$ & $0.1365$ & $0.1494$ & $0.2141$ \\
\bottomrule
\end{tabular}
\end{center}
The sum of the probabilities $=1$.

\paragraph{Step 4: The loss.} $\ell=-\ln p(o\mid c)=-\ln0.1718=\mathbf{1.7614}$. The reference value is $\ln6=1.7918$; that is, the model is still nearly at chance and does not have enough confidence in the word ``quick'' (the target).

\begin{figure}[ht]
\centering
\begin{tikzpicture}
\begin{axis}[ybar,bar width=14pt,width=0.85\linewidth,height=5.6cm,symbolic x coords={fox,quick,over,dog,lazy,jumped},xtick=data,ymin=0,ymax=0.3,ylabel={$p(w\mid c)$},enlarge x limits=0.12,grid=major,grid style={gray!25},nodes near coords,every node near coord/.append style={font=\tiny,/pgf/number format/fixed,/pgf/number format/precision=3}]
 \addplot[fill=cBlue!60,draw=cBlue] coordinates {(fox,0.1918)(quick,0.1718)(over,0.1365)(dog,0.1365)(lazy,0.1494)(jumped,0.2141)};
 \draw[dashed,red!70!black] (axis cs:fox,0.1667)--(axis cs:jumped,0.1667);
 \node[font=\scriptsize,red!70!black,anchor=south] at (axis cs:over,0.255) {dashed line: $1/|V|=0.167$};
\end{axis}
\end{tikzpicture}
\figcap{The \lr{softmax} distribution of Example 4. The chart is nearly uniform: the model has not yet been trained. The target ``quick'' has probability $0.172$ (it should become larger).}
\end{figure}

\subsection{Example 5: \lr{SGNS} with the Same Input and Two Negatives}
\textbf{Input:} $(c,o,w_1,w_2)=(0,1,3,4)$ (negatives: dog and lazy).

\paragraph{Step 1: The scores.} From the previous example directly: $s_o=z_1=0.03$, $s_1=z_3=-0.20$, $s_2=z_4=-0.11$ (only 3 inner products instead of 6; in a large vocabulary the difference is enormous).

\paragraph{Step 2: Sigmoid.} $\sigma(0.03)=0.5075$, $\sigma(-0.20)=0.4502$, $\sigma(-0.11)=0.4725$.

\paragraph{Step 3: The loss.}
\begin{align*}
\ell&=-\ln\sigma(s_o)-\ln\sigma(-s_1)-\ln\sigma(-s_2)=-\ln0.5075-\ln(1-0.4502)-\ln(1-0.4725)\\
&=0.6783+0.5981+0.6397=\mathbf{1.9161}.
\end{align*}
The reference value is $3\ln2=2.0794$. (This number is not comparable with the $1.7614$ of Example 4: the target and the number of terms differ.)

\subsection{Example 6: \lr{CBOW} with Negative Sampling}
\textbf{Input:} context $\mathcal C=\{1,3\}$ (quick and dog), target $o=2$ (over), negatives $\{4,0\}$ (lazy and fox).

\paragraph{Step 1: The context average (from $\bm W$).}
\[
\bm h=\tfrac12\big(\bm W[1]+\bm W[3]\big)=\tfrac12\big([0.1,0.3,-0.2]+[-0.2,0.1,0.4]\big)=[-0.05,\ 0.20,\ 0.10].
\]
\paragraph{Step 2: The scores (from $\bm W'$).}
\begin{align*}
s_o&=\bm u_2^\top\bm h=(-0.3)(-0.05)+0.4(0.2)+0.2(0.1)=0.115,\\
s_1&=\bm u_4^\top\bm h=(-0.4)(-0.05)+0.2(0.2)+0.5(0.1)=0.110,\\
s_2&=\bm u_0^\top\bm h=0.1(-0.05)+(-0.2)(0.2)+0.4(0.1)=-0.005.
\end{align*}
\paragraph{Step 3: The loss.}
\[
\ell=-\ln\sigma(0.115)-\ln\sigma(-0.110)-\ln\sigma(0.005)=0.6373+0.7497+0.6907=\mathbf{2.0776}.
\]

\subsection{A Numerical Example of the Global Method}
\textbf{Input:} three triples $(0,1,2)$, $(0,2,0.5)$, $(1,2,1)$ (fox--quick, fox--over, quick--over) with $d=2$, $x_{\max}=2$, $\alpha=0.75$.

\begin{center}
\small
\begin{tabular}{c c c c}
\toprule
Index $w$ & $\bm W[w]=\bm w_w$ & $\widetilde{\bm W}[w]=\widetilde{\bm w}_w$ & $(b_w,\ \tilde b_w)$ \\
\midrule
$0$ & $[0.3,\,-0.2]$ & $[0.2,\,0.1]$ & $(0.10,\ 0.00)$ \\
$1$ & $[0.1,\,0.5]$ & $[0.1,\,0.4]$ & $(0.05,\ -0.05)$ \\
$2$ & $[-0.4,\,0.2]$ & $[0.3,\,-0.3]$ & $(-0.10,\ 0.10)$ \\
\bottomrule
\end{tabular}
\end{center}

For each triple: $\hat y=\bm w_i^\top\widetilde{\bm w}_j+b_i+\tilde b_j$, $e=\hat y-\ln X_{ij}$, $J_{ij}=f\,e^2$:
\begin{center}
\small
\begin{tabular}{c c c c c c c c}
\toprule
$(i,j)$ & $X_{ij}$ & $\ln X_{ij}$ & $\hat y$ & $e$ & $f(X_{ij})$ & $J_{ij}$ \\
\midrule
$(0,1)$ & $2$ & $0.6931$ & $0.0000$ & $-0.6931$ & $1.0000$ & $0.4805$ \\
$(0,2)$ & $0.5$ & $-0.6931$ & $0.3500$ & $1.0431$ & $0.3536$ & $0.3847$ \\
$(1,2)$ & $1$ & $0.0000$ & $0.0300$ & $0.0300$ & $0.5946$ & $0.0005$ \\
\bottomrule
\end{tabular}
\end{center}
A sample computation of $\hat y$ for $(0,2)$: $\bm w_0^\top\widetilde{\bm w}_2=0.3(0.3)+(-0.2)(-0.3)=0.15$; then $+b_0+\tilde b_2=0.15+0.10+0.10=0.35$.
\[
J=0.4805+0.3847+0.0005=\mathbf{0.8657}\qquad(\text{a sum, not an average}).
\]

\subsection{A Summary Table of Results}
\begin{center}
\small
\begin{adjustbox}{max width=\linewidth}
\begin{tabular}{l l l l c}
\toprule
Model & Input & Rows read & Loss value & Reference value \\
\midrule
\lr{Skip-gram softmax} & $(c,o)$ & $1$ from $\bm W$ and $|V|$ from $\bm W'$ & $1.7614$ & $\ln|V|=1.7918$ \\
\lr{SGNS} ($k=2$) & $(c,o,w_1,w_2)$ & $1$ from $\bm W$ and $3$ from $\bm W'$ & $1.9161$ & $3\ln2=2.0794$ \\
\lr{CBOW-NEG} ($k=2$) & $(\mathcal C,o,w_1,w_2)$ & $|\mathcal C|$ from $\bm W$ and $3$ from $\bm W'$ & $2.0776$ & $2.0794$ \\
\lr{GloVe} (3 entries) & $(i,j,X_{ij})$ each & $1$ from $\bm W$ and $1$ from $\widetilde{\bm W}$ + biases & $0.8657$ & ---\\
\bottomrule
\end{tabular}
\end{adjustbox}
\end{center}

\subsection{The Forward-Path Code}
The code below carries out these same four computations with \lr{NumPy} (forward path only; no gradient). The file \lr{forward\_demo.py} also accompanies the chapter.

\begin{latin}
\begin{lstlisting}[language=Python,caption={forward\_demo.py: forward pass of all four losses},label={lst:fwd}]
"""
Forward-pass-only demo of the loss functions of word2vec (softmax, SGNS, CBOW-NS)
and GloVe. NO gradients / back-propagation here -- only: inputs -> scores -> loss.

Vocabulary (index: word): 0 fox, 1 quick, 2 over, 3 dog, 4 lazy, 5 jumped
"""
import numpy as np

np.set_printoptions(precision=4, suppress=True)
vocab = ["fox", "quick", "over", "dog", "lazy", "jumped"]
V, d = len(vocab), 3

def sigmoid(x):
    return 1.0 / (1.0 + np.exp(-x))

# ---------------- word2vec parameters: two matrices of shape (V, d) ----------------
W_in = np.array([            # row w = center ("input") vector v_w
    [ 0.2, -0.4,  0.1],      # fox
    [ 0.1,  0.3, -0.2],      # quick
    [ 0.5, -0.1,  0.3],      # over
    [-0.2,  0.1,  0.4],      # dog
    [ 0.3,  0.2, -0.1],      # lazy
    [-0.1,  0.4,  0.2]])     # jumped
W_out = np.array([           # row w = context ("output") vector u_w
    [ 0.1, -0.2,  0.4],      # fox
    [ 0.5,  0.1, -0.3],      # quick
    [-0.3,  0.4,  0.2],      # over
    [ 0.3,  0.6, -0.2],      # dog
    [-0.4,  0.2,  0.5],      # lazy
    [ 0.2, -0.5,  0.1]])     # jumped

# ---------------- (A) Skip-gram + full softmax ----------------
c, o = 0, 1                                  # center = fox, true context = quick
v_c = W_in[c]                                # lookup of ONE row (= one-hot @ W_in)
z = W_out @ v_c                              # scores for ALL V words, shape (V,)
p = np.exp(z - z.max()); p /= p.sum()        # softmax
loss_softmax = -np.log(p[o])
print("A) scores z      :", z)
print("   probabilities :", p, "sum =", p.sum())
print("   loss -log p_o :", loss_softmax, "  (uniform baseline log V =", np.log(V), ")")

# ---------------- (B) Skip-gram + negative sampling ----------------
neg = [3, 4]                                 # k = 2 sampled negatives: dog, lazy
s_pos = W_out[o] @ v_c
s_neg = W_out[neg] @ v_c
loss_ns = -np.log(sigmoid(s_pos)) - np.sum(np.log(sigmoid(-s_neg)))
print("B) s_pos, s_neg  :", s_pos, s_neg)
print("   sigmas        :", sigmoid(s_pos), sigmoid(s_neg))
print("   NS loss       :", loss_ns, "  (all-chance baseline (k+1) ln2 =", 3 * np.log(2), ")")

# ---------------- (C) CBOW + negative sampling ----------------
ctx = [1, 3]                                 # context words: quick, dog
target = 2                                   # predict: over
neg_c = [4, 0]                               # negatives: lazy, fox
h = W_in[ctx].mean(axis=0)                   # average of context input vectors
s_t = W_out[target] @ h
s_n = W_out[neg_c] @ h
loss_cbow = -np.log(sigmoid(s_t)) - np.sum(np.log(sigmoid(-s_n)))
print("C) h             :", h)
print("   s_target, s_neg:", s_t, s_n)
print("   CBOW-NS loss  :", loss_cbow)

# ---------------- (D) GloVe ----------------
Wg  = np.array([[0.3, -0.2], [0.1, 0.5], [-0.4, 0.2]])    # w_i  for fox, quick, over  (d = 2)
Wgt = np.array([[0.2, 0.1], [0.1, 0.4], [0.3, -0.3]])     # w~_j for fox, quick, over
bg  = np.array([0.10, 0.05, -0.10])
bgt = np.array([0.00, -0.05, 0.10])
entries = [(0, 1, 2.0), (0, 2, 0.5), (1, 2, 1.0)]         # (i, j, X_ij)
x_max, alpha = 2.0, 0.75
J = 0.0
print("D) GloVe entries")
for i, j, x in entries:
    pred = Wg[i] @ Wgt[j] + bg[i] + bgt[j]
    f = (x / x_max) ** alpha if x < x_max else 1.0
    e = pred - np.log(x)
    Jij = f * e ** 2
    J += Jij
    print(f"   ({vocab[i]},{vocab[j]}) X={x}: pred={pred:.4f} logX={np.log(x):.4f} e={e:.4f} f={f:.4f} J_ij={Jij:.4f}")
print("   total J =", J)
\end{lstlisting}
\end{latin}
\noindent and its output:
\begin{latin}
\begin{lstlisting}[language={},basicstyle=\ttfamily\scriptsize,numbers=none,caption={Output of forward\_demo.py}]
A) scores z      : [ 0.14  0.03 -0.2  -0.2  -0.11  0.25]
   probabilities : [0.1918 0.1718 0.1365 0.1365 0.1494 0.2141] sum = 1.0
   loss -log p_o : 1.761434314862933   (uniform baseline log V = 1.791759469228055 )
B) s_pos, s_neg  : 0.03 [-0.2  -0.11]
   sigmas        : 0.5074994375506203 [0.4502 0.4725]
   NS loss       : 1.9160574643454635   (all-chance baseline (k+1) ln2 = 2.0794415416798357 )
C) h             : [-0.05  0.2   0.1 ]
   s_target, s_neg: 0.11500000000000002 [ 0.11  -0.005]
   CBOW-NS loss  : 2.077608619600644
D) GloVe entries
   (fox,quick) X=2.0: pred=-0.0000 logX=0.6931 e=-0.6931 f=1.0000 J_ij=0.4805
   (fox,over) X=0.5: pred=0.3500 logX=-0.6931 e=1.0431 f=0.3536 J_ij=0.3847
   (quick,over) X=1.0: pred=0.0300 logX=0.0000 e=0.0300 f=0.5946 J_ij=0.0005
   total J = 0.8657094146661618
\end{lstlisting}
\end{latin}
\section{Overall Comparison Table}

\begin{center}
\small
\begin{adjustbox}{max width=\linewidth}
\begin{tabular}{p{2.5cm} p{3.9cm} p{3.9cm} p{3.9cm}}
\toprule
 & \lr{Skip-gram softmax} & \lr{SGNS} & \lr{GloVe} \\
\midrule
Input & $(c,o)$ & $(c,o,w_1..w_k)$ & $(i,j,X_{ij})$ \\
Matrices & $\bm W,\bm W'$ & $\bm W,\bm W'$ & $\bm W,\widetilde{\bm W},\bm b,\tilde{\bm b}$ \\
Score & $z_w=\bm u_w^\top\bm v_c$ ($|V|$ of them) & $s=\bm u^\top\bm v_c$ ($k+1$ of them) & $\hat y=\bm w_i^\top\widetilde{\bm w}_j+b_i+\tilde b_j$ \\
Score transformation & \lr{softmax} & Sigmoid & None (direct) \\
Target & The correct word $o$ & Label $1$ for $o$ and $0$ for negatives & The number $\log X_{ij}$ \\
Problem type & $|V|$-class classification & $k+1$ binary classifications & Regression \\
Loss of one sample & $-\log p(o\mid c)$ & $-\log\sigma(s_o)-\sum\log\sigma(-s_i)$ & $f(X_{ij})\,(\hat y-\log X_{ij})^2$ \\
Aggregation & Average over pairs & Average over pairs & Sum over nonzero entries \\
Probability distribution? & Yes & No & No \\
Cost per sample & $\mathcal O(|V|d)$ & $\mathcal O((k+1)d)$ & $\mathcal O(d)$ \\
Final vector & $\bm W$ & $\bm W$ (or $\bm W+\bm W'$) & $\bm W+\widetilde{\bm W}$ \\
\bottomrule
\end{tabular}
\end{adjustbox}
\end{center}

\section{Questions and Answers}
\subsection{Questions about Word2Vec}
\label{sec:faq}

\begin{qbox}{Why do we need \lr{Negative Sampling} at all?}
Because the full \lr{softmax} requires $\mathcal O(|V|d)$ operations for each training pair (Section~\ref{sec:bottleneck}). For a vocabulary of millions this is practically impossible. \lr{NEG} reduces the cost to $\mathcal O((k+1)d)$, that is, independent of $|V|$.
\end{qbox}

\begin{qbox}{In \lr{Negative Sampling}, what does ``negative'' mean? Are these pairs really wrong?}
``Negative'' means a pair that \emph{did not come from the text} and that we constructed randomly. It may by chance be a meaningful pair too (for example ``fox''--``animal,'' which really does co-occur elsewhere). But because the samples are random and numerous, this noise does not matter on average; in expectation, pairs that truly co-occur have more weight in the positive part and prevail in net effect.
\end{qbox}

\begin{qbox}{Why a sigmoid and not a \lr{softmax}?}
\lr{softmax} needs a denominator over all words. The sigmoid turns each pair, \emph{independently} and with no normalization over the vocabulary, into a ``real/fake'' probability that depends only on the score of that pair. This is exactly what makes the cost independent of $|V|$.
\end{qbox}

\begin{qbox}{Why do we use $\log\sigma(-x)$ for negatives?}
Because $P(D=0)=1-\sigma(x)=\sigma(-x)$. So maximizing the probability of label 0 for a noise pair is equivalent to maximizing $\log\sigma(-x)$; that is, the score $x$ must become \emph{negative} (the vectors roughly orthogonal or opposite in direction).
\end{qbox}

\begin{qbox}{How many negative samples ($k$) should we choose?}
The paper: 5 to 20 for a small corpus and 2 to 5 for a large corpus. A larger $k$ improves the signal (a better estimate of the expectation in \eqref{eq:NEG}), but the cost rises linearly in $k$. Also, according to \eqref{eq:pmi}, $k$ determines the shift $\log k$ in the \lr{PMI} matrix: larger $k$ $\Leftarrow$ less information for weak pairs.
\end{qbox}

\begin{qbox}{Why the power $3/4$? Is there a proof?}
\textbf{No; it is an empirical finding.} Mikolov et al. tried several powers and $3/4$ did better than uniform ($0$) and unigram ($1$). Intuition: we want rare words to have a higher chance of becoming negatives (so their vectors are trained too) but not so much that frequent words are lost. Later papers have shown that the optimal power depends on the task and corpus and can be tuned.
\end{qbox}

\begin{qbox}{What if the negative sample is the same as the true context word?}
In a large vocabulary its probability is very small. The official implementation rejects that sample (and so does our code). If we do not reject it, the same word becomes both ``positive'' and ``negative''; the gradients partly cancel each other but a negligible error arises. \label{q:collision}
\end{qbox}

\begin{qbox}{Why do we have two matrices $\bm W$ and $\bm W'$? Which one should I take as the final vector?}
\label{q:two}
(1) If there were only one vector, $\bm v_w^\top\bm v_w=\|\bm v_w\|^2$ would always be large for the pair (word, itself), whereas a word rarely appears in its own context. (2) Separating the roles makes the gradients cleaner and makes the problem asymmetric and easier to optimize. For the final vector, usually $\bm W$ or $\bm W+\bm W'$ (or the average) is used; both are common and the difference is usually small.
\end{qbox}

\begin{qbox}{Why is $\bm W'$ initialized with zero? Doesn't it cause trouble?}
It causes no trouble: in the first step $\partial J/\partial\bm v_c=\sum(\hat y-y)\bm u_w=\mathbf{0}$, so $\bm v_c$ does not change but the $\bm u_w$ move by $-\eta(\hat y-y)\bm v_c$. From the next step everything flows. The symmetry breaking comes from the randomness of $\bm W$ (if both were zero, all gradients would stay zero). In our numerical example, for demonstration, we took both nonzero.
\end{qbox}

\begin{qbox}{Does \lr{NEG} see all the words of the vocabulary? Then how are the other words trained?}
In one step only $k+2$ rows are touched, but over the course of training, with billions of steps and different random samples, each word becomes a positive or a negative many times and its vector is updated. Frequent words are positive more often, and rare words appear more in the negative role (thanks to the $3/4$ power).
\end{qbox}

\begin{qbox}{What is the difference between \lr{NEG} and \lr{NCE}?}
\lr{NCE} is a consistent estimator for the \lr{softmax} and uses $\log(k\PN(w))$ inside the sigmoid so that probabilities are estimated correctly. \lr{NEG} drops this term and only deals with separating ``real from noise.'' Result: \lr{NEG} is simpler but its output is not a language probability distribution (Section~\ref{sec:theory}).
\end{qbox}

\begin{qbox}{\lr{NEG} versus \lr{Hierarchical Softmax}?}
\lr{HS} still gives a full probability distribution and is good for rare words, but it needs a Huffman tree and $\mathcal O(\log|V|)$ steps. \lr{NEG} is usually better for frequent words and low dimensions and has a simpler implementation. Many tools allow both, even simultaneously (uncommon).
\end{qbox}

\begin{qbox}{How does \lr{Subsampling} relate to \lr{Negative Sampling}?}
It has no relation at the formula level. \lr{Subsampling} removes frequent words from the text (and hence from the positive pairs); \lr{Negative Sampling} builds the negatives. Both have ``sampling'' in their names and are used together as complements in \lr{word2vec} (Section~\ref{sec:sub}).
\end{qbox}

\begin{qbox}{Why is a new negative sample drawn for each positive pair? Is it shared for the whole window?}
In \lr{word2vec.c}, $k$ negatives are drawn anew for \emph{each pair} $(c,o)$. This creates diversity and reduces variance. (One could draw them once for the whole window to be faster, but it is not standard.)
\end{qbox}

\begin{qbox}{Can the loss reach zero? Why does the loss plot fluctuate?}
\textbf{Not completely.} At each step new negatives arrive, and some words can really be both context and noise; also $d$ is limited. In the example of Section~\ref{sec:numeric}, because the pair and negatives were fixed, the loss tended to zero; in real training fluctuation and a nonzero floor are natural. The good criterion is not the ``loss'' but evaluation on similarity/analogy tasks.
\end{qbox}

\begin{qbox}{Don't the vectors become infinitely large during training?}
In a simple example with only one fixed pair, yes; to separate them perfectly one would need $x\to\pm\infty$. In real data, because of the diversity of negatives, the limited $d$, and the decaying learning rate, the norms stay bounded. In practice \lr{weight decay} or normalization can help (not common).
\end{qbox}

\begin{qbox}{Does the order of words in the window matter?}
No. \lr{word2vec} sees only ``which words are together,'' not the order. (The dynamic window only creates weighting by \emph{distance}, not direction.) Position-dependent versions (such as \lr{structured skip-gram}) exist for this purpose.
\end{qbox}

\begin{qbox}{How do we handle a new word (\lr{OOV})?}
\lr{word2vec} has no vector for unseen words. Solutions: the \lr{<UNK>} token; or using \lr{fastText}, which treats each word as the sum of the vectors of its character $n$-grams (very useful for languages with rich inflection such as Persian); or subword models/\lr{BPE} tokenization.
\end{qbox}

\begin{qbox}{What about polysemy (\lr{polysemy})?}
\lr{word2vec} gives just one vector per written form; the vector of the Persian word ``\textit{shir}'' (lion/milk/faucet) is a mixture of all meanings. Contextual models (\lr{ELMo}, \lr{BERT}) give a sentence-dependent vector.
\end{qbox}

\begin{qbox}{What effect does the window size have?}
A small window (2--3) $\Leftarrow$ syntactic/functional similarity (words that substitute for each other: ``big/small''). A large window (8--10) $\Leftarrow$ topical similarity (words that come together: ``doctor/medicine/patient'').
\end{qbox}

\begin{qbox}{Why do analogies such as ``king $-$ man $+$ woman $\approx$ queen'' work?}
Because the objective of \lr{SGNS} is approximately \lr{PMI} factorization (formula \eqref{eq:pmi}) and regular semantic relations (such as gender) appear approximately as fixed linear directions in the \lr{PMI} space. This behavior is not guaranteed and is only approximate; later analyses have shown that part of it depends on the frequency and bias of the data.
\end{qbox}

\begin{qbox}{How do we measure the quality of the vectors?}
\textbf{Intrinsic:} correlation with human judgments of word similarity (such as \lr{WordSim-353}, \lr{SimLex-999}), analogy tasks (\lr{Google analogy}). \textbf{Extrinsic:} use in a downstream task (text classification, \lr{NER}) and comparing performance. The training loss alone is not a suitable criterion (Question 15).
\end{qbox}

\begin{qbox}{Why do we compute the gradient of $\bm v_c$ with the ``old'' $\bm u$'s?}
Because a gradient is a function evaluated at one point $(\bm v_c,\bm u_o,\bm u_{w_i})$. If we first update the $\bm u$'s and then compute the gradient of $\bm v_c$, it is as if we took gradients from two different points; the difference is usually small but not theoretically exact. The official implementation also accumulates the gradient of $\bm v_c$ and applies it at the end.
\end{qbox}

\begin{qbox}{Are $\bm W$ and $\bm W'$ normalized?}
Not in training. At use time, for similarity we usually use cosine ($L_2$ normalization), because the norm of a vector is correlated with the frequency and ``importance'' of the word, and for measuring semantic similarity only the ``direction'' of the vectors matters.
\end{qbox}

\begin{qbox}{Is \lr{Skip-gram} faster or \lr{CBOW}?}
\lr{CBOW}: at each position it performs one update (on the context average), whereas \lr{Skip-gram} updates separately for each pair $(c,o)$ (up to $2c$ times). In exchange, \lr{Skip-gram} usually gives better vectors for rare words.
\end{qbox}

\begin{qbox}{How can we sample $k$ negatives without paying the $\mathcal O(|V|)$ cost?}
With the unigram table (Section~\ref{sec:noise}) or the \lr{alias} method (for exact $\mathcal O(1)$ sampling from a discrete distribution with $\mathcal O(|V|)$ preprocessing). Both are preprocessed once and used throughout training.
\end{qbox}

\begin{qbox}{Is \lr{NEG} suitable for a language model (next-word prediction) too?}
If the goal is the probability $p(w\mid\text{context})$ itself (for example for perplexity), \lr{NEG} is not suitable because its output is not normalized. It is suitable for \emph{representation learning}. For a language model with normalized output, one uses \lr{NCE}, \lr{Sampled Softmax}, or a full \lr{softmax} (with modern hardware and smaller subword vocabularies).
\end{qbox}

\begin{qbox}{Does the concept of ``contrastive learning'' (\lr{Contrastive Learning}) relate to \lr{NEG}?}
Yes, \lr{NEG} can be regarded as a precursor of contrastive learning: bringing the positive pair closer and pushing the negative pairs away. Models such as \lr{InfoNCE} (also used in \lr{SimCLR} and \lr{CLIP}) use a \lr{softmax} over $1+k$ samples; that is, a multi-class form of the same idea (not independent sigmoids).
\end{qbox}

\begin{qbox}{How do we prepare a Persian corpus for \lr{word2vec}?}
Important steps: (1) character normalization (Arabic versus Persian forms of ``ye'' and ``kaf,'' the zero-width non-joiner, diacritics); (2) sentence splitting and tokenization (separating the zero-width non-joiner, attached pronouns, and the prefix ``mi-''); (3) removing/normalizing punctuation and numbers; (4) stemming if needed (usually not recommended in \lr{word2vec} because it removes inflectional information; it is better to use \lr{fastText}); (5) applying a minimum count and \lr{subsampling}.
\end{qbox}

\begin{qbox}{If I want to write \lr{SGNS} from scratch in a framework (such as \lr{PyTorch}), what matters?}
(1) \lr{nn.Embedding} for $\bm W$ and $\bm W'$; (2) computing scores with a batched inner product: \lr{(v\_c * u\_w).sum(-1)}; (3) the loss with \lr{F.logsigmoid}: \lr{-logsigmoid(s\_pos) - logsigmoid(-s\_neg).sum(-1)}; (4) \lr{sparse gradients} or the \lr{SparseAdam}/\lr{SGD} optimizer so that only the touched rows are updated; (5) negative sampling with \lr{torch.multinomial} over a precomputed $\PN$; (6) linear learning-rate decay.
\end{qbox}


\subsection{Questions about GloVe}

\begin{qbox}{What is the main difference between \lr{GloVe} and \lr{word2vec}?}
\lr{word2vec} (\lr{SGNS}) is trained with a stream of pairs and negative samples; \lr{GloVe} first gathers the co-occurrence statistics \emph{once} in the matrix $X$ and then learns the vectors with weighted least squares on $\log X_{ij}$. Theoretically both are a kind of matrix factorization (Section~\ref{sec:rel}).
\end{qbox}

\begin{qbox}{Why the logarithm of the co-occurrence?}
From the probability-ratio argument (Section~\ref{sec:derive}): $F$ must take sums to products and the solution is $\exp$; so $\bm w_i^\top\widetilde{\bm w}_k=\log P_{ik}$. The logarithm also compresses the very large range of counts (from 1 to millions) and is suitable for least squares.
\end{qbox}

\begin{qbox}{Why both $\bm w$ and $\widetilde{\bm w}$? And why their sum?}
The same reason as in \lr{word2vec}: the roles of ``word'' and ``context'' differ. Because $X$ is symmetric, the two sets play a similar role and differ only in random initialization; summing them is like averaging two independent runs, reduces noise, and was slightly better in the paper.
\end{qbox}

\begin{qbox}{What do the biases $b_i$ and $\tilde b_j$ do?}
They absorb the $\log X_i$ in \eqref{eq:F6}: that is, they separate the effect of the word's overall frequency from the vectors so that the vectors focus on the ``relation.'' The biases are usually discarded after training.
\end{qbox}

\begin{qbox}{What exactly does the function $f$ do, and why does it have a ceiling?}
It determines the weight of each entry in the cost: zeros get weight zero, rare co-occurrences a small weight (they are noisy), and very frequent co-occurrences the ceiling 1 (so that common words do not dominate the cost). See Figure~\ref{fig:f}.
\end{qbox}

\begin{qbox}{What happens to the zero entries? Isn't information lost?}
They do not participate in the cost, because $\log0$ is undefined. This is a known weakness: ``joint non-occurrence'' also carries information. \lr{word2vec} introduces this information (randomly) via negative samples. In practice, with weighting and building $X$ from a large corpus, this problem has little effect.
\end{qbox}

\begin{qbox}{Why the weight $1/d$ for distance?}
Nearer words usually have a stronger semantic/syntactic relation. The weight $1/d$ models this without adding a new hyperparameter and allows a large window (say 10) to be used without much contamination.
\end{qbox}

\begin{qbox}{How should we tune $x_{\max}$ and $\alpha$?}
The default values ($100$ and $0.75$) are good on a large corpus. For a small corpus, take a smaller $x_{\max}$ so that entries larger than it hit the ceiling. In Section~\ref{glove:sec:numeric}, we took $x_{\max}=2$ for the small example. The optimal points depend on the data and should be validated.
\end{qbox}

\begin{qbox}{Why is \lr{AdaGrad} used? Can we use plain \lr{SGD} or \lr{Adam}?}
Frequent words are updated many times and rare words few times; \lr{AdaGrad} adjusts the rate of each parameter in proportion to its gradient history. One can use \lr{Adam} or \lr{SGD} too, but \lr{AdaGrad} is the official choice and suits sparse matrices.
\end{qbox}

\begin{qbox}{Why is the initial value of $G$ equal to 1 and not 0?}
So that we do not divide by zero in the first step and the first step equals $\eta g$. (The official \lr{C} code does the same.)
\end{qbox}

\begin{qbox}{What are the time and memory costs?}
Each epoch is $\mathcal O(\text{nnz}\cdot d)$, where \lr{nnz} is the number of nonzero entries of $X$. Memory for $X$ is about $\mathcal O(\text{nnz})$ (sparse) plus $4|V|d$ for the vectors and biases. Building $X$ is one linear pass over the corpus.
\end{qbox}

\begin{qbox}{Is \lr{GloVe} better than \lr{word2vec}?}
The paper's results showed \lr{GloVe}'s superiority, but later research (Levy et al., 2015) showed that a large part of the difference comes down to \emph{hyperparameters and fine points} (such as window size, \lr{subsampling}, and the final vector), and with proper tuning the methods are close. There is no absolute superiority.
\end{qbox}

\begin{qbox}{What happens if a new corpus is added?}
One advantage of $X$ is that it is \emph{additive}: you build the co-occurrence matrix of the new corpus and add it to the old one. Then continue training (or retrain) on the new $X$. In \lr{word2vec} one must go over the corpus again.
\end{qbox}

\begin{qbox}{Does $J$ reach zero?}
In the small example (6 words), nearly yes (Figure~\ref{fig:gloss}), because the parameters outnumber the entries. In real data $d$ is much smaller than $|V|$ and $J$ reaches a positive floor.
\end{qbox}

\begin{qbox}{Why is the factor 2 dropped from the gradient?}
It is only a convention: it is equivalent to doubling $\eta$ and has no effect on the overall shape of the optimization, especially with \lr{AdaGrad}, which largely cancels the scale of the gradient.
\end{qbox}

\begin{qbox}{How do we measure the similarity of two words?}
With the \textbf{cosine} of the final vectors $\bm w_i+\widetilde{\bm w}_i$: $\cos(\bm a,\bm b)=\dfrac{\bm a^\top\bm b}{\|\bm a\|\|\bm b\|}$. For analogies, the addition and subtraction of vectors and a search for the nearest word are also used.
\end{qbox}

\begin{qbox}{Out-of-vocabulary words (\lr{OOV}) and polysemy?}
As in \lr{word2vec}: one fixed vector per written form and no vector at all for an unseen word. Solutions: \lr{fastText} (subwords), the \lr{<UNK>} token, or contextual models (\lr{BERT}).
\end{qbox}

\begin{qbox}{Is \lr{GloVe} a probabilistic model?}
No. It is only a regression problem on $\log X_{ij}$ and its output is not a probability distribution over words; it cannot be used for computing perplexity.
\end{qbox}

\begin{qbox}{Is the large matrix $X$ storable for a 100-thousand-word vocabulary ($10^{10}$ entries)?}
Not in full, but $X$ is very sparse. In practice only the nonzero entries (usually a few hundred million to a few billion for a huge corpus) are stored on disk as a list of triples $(i,j,X_{ij})$, and training reads them in a streaming fashion.
\end{qbox}

\begin{qbox}{What matters for a Persian corpus?}
Character normalization (Arabic versus Persian ``ye'' and ``kaf''), the zero-width non-joiner and correct tokenization (is ``mi-ravam'' one token or two?), the decision about stemming, removing punctuation, and the minimum-count threshold. Because Persian vocabulary is inflected, \lr{fastText} may be better for rare words.
\end{qbox}

\begin{qbox}{Why do linear analogies (king $-$ man $+$ woman) work?}
Because the objective of \lr{GloVe} explicitly maps co-occurrence ratios to vector differences (Section~\ref{sec:derive}). This behavior is approximate and not guaranteed; part of it depends on the frequency and bias of the data.
\end{qbox}

\begin{qbox}{What happens if we enlarge the window?}
$X$ becomes denser and topical similarities increase; the weight $1/d$ prevents excessive contamination with distant words. A small window shows syntactic/functional similarity more.
\end{qbox}

\begin{qbox}{How do I write \lr{GloVe} in a framework (such as \lr{PyTorch})?}
Two \lr{nn.Embedding}s for $\bm w$ and $\widetilde{\bm w}$ and two \lr{nn.Embedding}s of dimension 1 for the biases; read each batch of entries $(i,j,X_{ij})$, \lr{pred = (w[i]*wt[j]).sum(-1)+b[i]+bt[j]}, the loss $f\,(\text{pred}-\log X)^2$, and the \lr{Adagrad} optimizer with sparse gradients.
\end{qbox}

\begin{qbox}{What is the difference between \lr{GloVe} and \lr{LSA/SVD} on the co-occurrence matrix?}
\lr{SVD} gives the optimal low-rank approximation in the Frobenius norm for the \emph{full} matrix (say \lr{PPMI}); \lr{GloVe} fits only the nonzero entries with the weights $f$ and biases and works on $\log X$. As a result it behaves better for highly imbalanced counts.
\end{qbox}


\subsection{Questions on the Formulation and Comparison of the Two Methods}

\begin{qbox}{Is the model's input the word itself or a number?}
A number: the integer index of the word in the vocabulary (and in \lr{GloVe}, besides the index, the real number $X_{ij}$). The first job of every pipeline is building the vocabulary and converting the text to indices (Section~\ref{sec:inputs}).
\end{qbox}

\begin{qbox}{Is the multiplication of a \lr{one-hot} vector by the matrix really performed?}
No. The product $\bm x_c^\top\bm W$ just copies row $c$, so in practice it is done by indexing $\bm W[c]$ (a lookup table). The formula with \lr{one-hot} is for the mathematical presentation of the network.
\end{qbox}

\begin{qbox}{What is the difference between ``score'' and ``loss''?}
The score $s=\bm u^\top\bm v$ is an arbitrary real number that measures the similarity of two vectors. The loss $J$ is a nonnegative number that says how far the model's prediction is from the target and is built from the score (with \lr{softmax}, sigmoid, or least squares). Only the loss is optimized.
\end{qbox}

\begin{qbox}{Why do we use $\exp$ in \lr{softmax}?}
Because scores can be negative and a probability must be positive; $\exp$ makes all scores positive and amplifies the differences. Dividing by their sum makes the probabilities sum to 1.
\end{qbox}

\begin{qbox}{Why is a sigmoid used in \lr{NEG}?}
Because instead of ``which one of the $|V|$ words?'' we ask ``is this pair real?''; the answer is a binary probability, and the sigmoid maps the score to $(0,1)$. Each pair is independent and needs no denominator over the vocabulary.
\end{qbox}

\begin{qbox}{Where do the negative indices come from?}
They are not part of the data; at each step they are sampled from the noise distribution $P_n(w)\propto f(w)^{3/4}$ (and rejected if they equal $o$). So the fixed input of the dataset is only $(c,o)$.
\end{qbox}

\begin{qbox}{What should the initial value of the loss be?}
If the vectors are small and random, the scores are near zero: \lr{softmax} near $\ln|V|$ (for example $\ln10^5\approx11.5$), \lr{SGNS} near $(k+1)\ln2$, and \lr{GloVe} near $\sum f(X_{ij})\ln^2X_{ij}$. These are starting points; the loss must come down below them.
\end{qbox}

\begin{qbox}{Why is the second matrix written $d\times|V|$ in some books?}
It is only a presentation convention: when they write $\bm z=\bm W'\bm h$, $\bm W'$ must be $|V|\times d$; when they write $\bm z=\bm h^\top\bm W''$, $\bm W''=\bm W'^\top$ and is $d\times|V|$. The content is the same.
\end{qbox}

\begin{qbox}{Why do we take only $\bm W$ (and not $\bm W'$) as the word vector?}
$\bm W$ is the word vector in the ``center'' role and is usually the standard output vector. Some papers suggest $\bm W+\bm W'$; in \lr{GloVe} this sum is the default. $\bm W'$ on the ``output'' side is auxiliary and not needed for later use (although in some tasks it is useful).
\end{qbox}

\begin{qbox}{Why in \lr{GloVe} are the inputs $\log X_{ij}$ and $f(X_{ij})$ and not $X_{ij}$ itself?}
The logarithm compresses the range of counts and comes from the probability-ratio argument (the \lr{GloVe} chapter). $f$ controls the importance of each entry. Both are precomputed and fixed.
\end{qbox}

\begin{qbox}{Where are the zero entries of the co-occurrence matrix in the \lr{GloVe} input?}
They do not enter. Only the triples with $X_{ij}>0$ are given, because $\log0$ is undefined and $f(0)=0$.
\end{qbox}

\begin{qbox}{Why does \lr{GloVe} have biases but \lr{SGNS} does not?}
In the \lr{GloVe} derivation a term $\log X_i$, independent of $j$, appears and is turned into the bias $b_i$ (and, for symmetry, $\tilde b_j$ too). In standard \lr{SGNS} there is no such term; the effect of word frequency is absorbed into the vectors themselves. Versions with biases exist but are not standard.
\end{qbox}

\begin{qbox}{Is the total loss an average or a sum?}
In \lr{word2vec} usually the average (or sum) over pairs, which only changes the scale of the learning rate. In the \lr{GloVe} definition it is the sum over nonzero entries. This choice has no effect on the \emph{shape} of the function.
\end{qbox}

\begin{qbox}{At use time (after training), what do we give the model?}
Neither the $\softmax$ nor the loss. We keep only the matrix of vectors: we give the word index and read the corresponding row (or $\bm W+\widetilde{\bm W}$). Similarity is computed with the cosine of the vectors.
\end{qbox}

\begin{qbox}{Is $d$ the same as the number of output classes?}
No. $d$ is the dimension of the embedding vector (say 300); in \lr{softmax} the number of outputs is $|V|$, which is far larger. The $d$-dimensional hidden layer is the compression bottleneck: $|V|\to d\to|V|$.
\end{qbox}

\begin{qbox}{Where is backpropagation?}
Deliberately absent from this chapter. The \lr{word2vec} and \lr{GloVe} chapters give the derivatives and the update rule in full; this chapter is only the model definition and the loss function.
\end{qbox}


\chapter{Supplementary Mathematical Proofs for Neural Networks (Chapter 1)}
\label{app:neural-proofs}

\begin{tcolorbox}[brutal={cyan!25}{cyan}{For Careful Readers}{info-circle}]
This appendix takes the key results of the neural-networks chapter from the level of stating formulas to the level of derivation and proof. The order of the material runs from activation functions and the perceptron to approximability, the output layer, initialization, regularization, and optimization. The assumptions and the domain of validity of each result are also stated.
\end{tcolorbox}

\section{The Complete Proof of the Derivative of \lr{Tanh}}
We write the hyperbolic tangent function in the following form:
\[
\tanh(z)=\frac{e^z-e^{-z}}{e^z+e^{-z}}=\frac{u(z)}{v(z)},\qquad
u=e^z-e^{-z},\quad v=e^z+e^{-z}.
\]
By the quotient rule we have:
\[
u'=e^z+e^{-z}=v,\qquad v'=e^z-e^{-z}=u.
\]
Therefore:
\[
\begin{aligned}
\frac{d}{dz}\tanh(z)
&=\frac{u'v-uv'}{v^2}
=\frac{v^2-u^2}{v^2}\\
&=1-\left(\frac{u}{v}\right)^2
=1-\tanh^2(z).
\end{aligned}
\]
As a result:
\[
\boxed{\tanh'(z)=1-\tanh^2(z)}.
\]
This derivative tends to one near zero and to zero at large absolute values; hence the saturation of the function in regions far from zero can weaken the gradient.

\section{Proof of the Derivative of \lr{GELU}}
The exact definition of \lr{GELU} is based on the cumulative distribution function of the standard normal:
\[
\operatorname{GELU}(z)=z\Phi(z),\qquad
\Phi(z)=\frac12\left[1+\operatorname{erf}\left(\frac{z}{\sqrt2}\right)\right].
\]
Given the relation
\[
\frac{d}{dx}\operatorname{erf}(x)=\frac{2}{\sqrt\pi}e^{-x^2},
\]
and the chain rule:
\[
\begin{aligned}
\Phi'(z)
&=\frac12\frac{2}{\sqrt\pi}e^{-z^2/2}\frac{1}{\sqrt2}\\
&=\frac{1}{\sqrt{2\pi}}e^{-z^2/2}
=\phi(z),
\end{aligned}
\]
where $\phi$ is the standard normal density. Now with the product rule:
\[
\boxed{\operatorname{GELU}'(z)=\Phi(z)+z\phi(z)}.
\]
For $z=1$, with the approximation $\Phi(1)\simeq0.8413$ and $\phi(1)\simeq0.2420$ we will have:
\[
\operatorname{GELU}'(1)\simeq0.8413+0.2420=1.0833.
\]

\section{The Perceptron Convergence Theorem and the Proof of the Error Bound}
\textbf{Assumptions.} Consider a finite set of labeled data $(\mathbf{x}_i,y_i)$ with $y_i\in\{-1,+1\}$. Suppose a unit separating vector $\mathbf{w}^*$ exists such that:
\[
y_i\mathbf{w}^{*T}\mathbf{x}_i\geq\gamma>0,\qquad
\|\mathbf{x}_i\|\leq R.
\]
The perceptron starts from $\mathbf{w}_0=\mathbf{0}$ and is updated only on a mistaken sample or one with non-positive margin:
\[
\mathbf{w}_k=\mathbf{w}_{k-1}+y_i\mathbf{x}_i.
\]
\textbf{Step one: a lower bound on the inner product.} From linear separability:
\[
\mathbf{w}_k^T\mathbf{w}^*
=\mathbf{w}_{k-1}^T\mathbf{w}^*+y_i\mathbf{x}_i^T\mathbf{w}^*
\geq\mathbf{w}_{k-1}^T\mathbf{w}^*+\gamma.
\]
Summing this inequality over $k$ updates and using $\mathbf{w}_0=0$:
\[
\mathbf{w}_k^T\mathbf{w}^*\geq k\gamma.\tag{A}
\]
\textbf{Step two: an upper bound on the weight norm.} Expanding the squared norm:
\[
\begin{aligned}
\|\mathbf{w}_k\|^2
&=\|\mathbf{w}_{k-1}\|^2
+2y_i\mathbf{w}_{k-1}^T\mathbf{x}_i+\|\mathbf{x}_i\|^2\\
&\leq\|\mathbf{w}_{k-1}\|^2+R^2,
\end{aligned}
\]
because the updated sample has a non-positive margin. So:
\[
\|\mathbf{w}_k\|^2\leq kR^2.\tag{B}
\]
\textbf{Step three: combining the two bounds.} From the Cauchy--Schwarz inequality and $\|\mathbf{w}^*\|=1$:
\[
k\gamma\leq\mathbf{w}_k^T\mathbf{w}^*
\leq\|\mathbf{w}_k\|\leq R\sqrt{k}.
\]
For $k>0$, dividing by $\sqrt{k}\gamma$ we obtain:
\[
\boxed{k\leq\left(\frac{R}{\gamma}\right)^2}.
\]
Therefore the number of updates is finite. This guarantee holds only for linearly separable data and under the above assumptions; for non-separable data, the simple version of the perceptron has no such guarantee.

\section{A Constructive Sketch of the Universal Approximation Theorem}
For the sigmoid activation function and two points $a<b$, consider the following function:
\[
h_w(x)=\sigma(w(x-a))-\sigma(w(x-b)).
\]
As $w\to+\infty$, at points at positive distance from $a$ and $b$ this difference approaches the indicator function of the interval $(a,b)$; at the boundary points themselves, the limiting value depends on the convention for the value of the sigmoid, and for uniform approximation the boundaries must be handled separately. Every continuous function on a compact interval is uniformly continuous; therefore one can divide the interval into sufficiently small pieces and approximate the function by a step function with arbitrary uniform error. By combining a finite number of such blades and weighting appropriately:
\[
\widehat F(x)=\sum_{i=1}^{N}v_i h_{w,i}(x)+c,
\]
one can get arbitrarily close. This argument is the constructive intuition of the theorem; the complete formulation of the universal approximation theorem requires more precise assumptions about the activation function, the domain, and the type of convergence.

\section{The \lr{Softmax} Jacobian and the Combined Gradient with \lr{Cross-Entropy}}
For $S_k=e^{z_k}/\sum_j e^{z_j}$, the derivative with respect to $z_i$ is obtained using the quotient rule:
\[
\frac{\partial S_k}{\partial z_i}
=S_k\delta_{ki}-S_kS_i
=\boxed{S_k(\delta_{ki}-S_i)}.
\]
If the labels are one-hot or, more generally, normalized, i.e., $\sum_k y_k=1$, and the cross-entropy loss is $\mathcal L=-\sum_k y_k\log S_k$, then:
\[
\begin{aligned}
\frac{\partial\mathcal L}{\partial z_i}
&=\sum_k\left(-\frac{y_k}{S_k}\right)S_k(\delta_{ki}-S_i)\\
&=-y_i+S_i\sum_k y_k
=\boxed{S_i-y_i}.
\end{aligned}
\]
This result is one of the reasons for the efficiency of the combination of \lr{Softmax} and \lr{Cross-Entropy} in multi-class classification.

\section{Derivation of \lr{Xavier/Glorot} Initialization}
Suppose the inputs of a layer are independent, with zero mean and variance $\sigma_x^2$, and the weights are also independent with zero mean. For a linear neuron $z=\sum_{i=1}^{n_{in}}w_ix_i$, ignoring correlations:
\[
\operatorname{Var}(z)\simeq n_{in}\operatorname{Var}(w)\sigma_x^2.
\]
Preserving the variance scale in forward propagation approximately gives the condition $\operatorname{Var}(w)\propto1/n_{in}$. A similar argument for backpropagation gives a condition proportional to $1/n_{out}$. The symmetric compromise of these two conditions:
\[
\boxed{\operatorname{Var}(w)=\frac{2}{n_{in}+n_{out}}}.
\]
For the uniform distribution $U[-a,a]$, since the variance is $a^2/3$, the corresponding choice is $a=\sqrt{6/(n_{in}+n_{out})}$. This approximation is more appropriate for nearly linear activations and the independence assumptions.

\section{Justification of the Factor 2 in \lr{He} Initialization}
Suppose the pre-activation $z$ is approximately a normal variable with zero mean and variance $\sigma_z^2$. By the symmetry of the distribution:
\[
\begin{aligned}
\mathbb E[\operatorname{ReLU}(z)^2]
&=\int_0^\infty z^2f(z)\,dz\\
&=\frac12\int_{-\infty}^{\infty}z^2f(z)\,dz
=\frac12\sigma_z^2.
\end{aligned}
\]
If $z=\sum_{i=1}^{n}w_ix_i$ and the inputs are independent with approximately zero mean, then:
\[
\sigma_z^2\simeq n\operatorname{Var}(w)\mathbb E[x^2].
\]
To preserve the scale of the second moment of the activation after ReLU, the condition $n\operatorname{Var}(w)/2\simeq1$ and consequently:
\[
\boxed{\operatorname{Var}(w)=\frac{2}{n}}.
\]
This result depends on the assumption of approximate symmetry of the pre-activation and on independence.

\section{Proof of the Unbiasedness of \lr{Inverted Dropout}}
If $m_i\sim\operatorname{Bernoulli}(1-p)$ is the keep mask, the output at training time is defined as $\widetilde a_i=m_i a_i/(1-p)$. Treating $a_i$ as fixed with respect to the mask:
\[
\mathbb E[\widetilde a_i]
=\frac{a_i}{1-p}\mathbb E[m_i]
=\frac{1-p}{1-p}a_i
=\boxed{a_i}.
\]
So the output, before applying the mask, is preserved in expectation; though its variance increases.

\section{Backpropagation through \lr{Layer Normalization}}
For a vector $x\in\mathbb R^n$ we define:
\[
\mu=\frac1n\sum_i x_i,\quad
\sigma=\sqrt{\frac1n\sum_i(x_i-\mu)^2+\epsilon},\quad
\widehat x_i=\frac{x_i-\mu}{\sigma},\quad y_i=\gamma\widehat x_i+\beta.
\]
If $g_i=\partial\mathcal L/\partial y_i$, the gradient with respect to the input equals:
\[
\boxed{
\frac{\partial\mathcal L}{\partial x_i}
=\frac{\gamma}{\sigma}\left[
 g_i-\overline g-\widehat x_i\,\overline{g\widehat x}
\right]
}
\]
where $\overline g=\frac1n\sum_jg_j$ and $\overline{g\widehat x}=\frac1n\sum_jg_j\widehat x_j$. Also:
\[
\frac{\partial\mathcal L}{\partial\gamma}=\sum_i g_i\widehat x_i,
\qquad
\frac{\partial\mathcal L}{\partial\beta}=\sum_i g_i.
\]
These relations are written for normalization over the same feature axis and with the population-variance definition; in implementation, the normalization axis and the way the parameters are broadcast must be consistent with it.

\section{Analysis of Decoupled Weight Decay in \lr{AdamW}}
In coupled weight decay, the term $\lambda\theta$ is added to the loss gradient and then passes through the adaptive preconditioner; hence its effect is scaled by $\sqrt{\widehat v_t}+\epsilon$. In \lr{AdamW}, weight decay is separated from the adaptive step:
\[
\theta_t=\theta_{t-1}
-\eta\frac{\widehat m_t}{\sqrt{\widehat v_t}+\epsilon}
-\eta\lambda\theta_{t-1}.
\]
So the parameter penalty is applied directly and independently of the second-moment estimate. This decoupling makes the interpretation and tuning of regularization in adaptive optimizers clearer; but it does not mean a guaranteed advantage in all problems and settings.

\section{An Intuitive Derivation of \lr{Nesterov} via Taylor Expansion}
We evaluate the gradient at the look-ahead point $\theta_t-\gamma v_{t-1}$. With a first-order Taylor expansion around $\theta_t$:
\[
\nabla\mathcal L(\theta_t-\gamma v_{t-1})
\approx\nabla\mathcal L(\theta_t)
-\gamma\nabla^2\mathcal L(\theta_t)v_{t-1}.
\]
The second term shows the effect of curvature in the direction of the previous velocity. This is a local interpretation of evaluating the gradient at the look-ahead point; it does not mean that the algorithm explicitly computes the Hessian at each step.

\begin{tcolorbox}[brutal={lime!30}{lime}{Appendix Summary}{check}]
These derivations show that the behavior of a neural network arises from the interaction of the derivatives of activation functions, the geometry of the loss function, variance scale, gradient propagation, and the optimization rule. Each formula should be read together with its assumptions, because changing the activation function, the normalization axis, the data distribution, or the definition of the optimizer can change the exact result.
\end{tcolorbox}

\chapter{Mathematical Appendix (Chapter 2)}

\begin{tcolorbox}[brutal={cyan!25}{cyan}{For Careful Readers}{info-circle}]
This appendix presents more complete and deeper mathematical proofs of the most important formulas of this chapter.
\end{tcolorbox}

\section*{The Complete Proof of the \lr{Skip-gram} Gradient with Full \lr{Softmax}}
\addcontentsline{toc}{section}{The Complete Proof of the \lr{Skip-gram} Gradient}

For $P(w_O\mid w_I) = \dfrac{\exp(\mathbf{v}_{w_O}'^T\mathbf{v}_{w_I})}{\sum_{k=1}^{|V|}\exp(\mathbf{v}_k'^T\mathbf{v}_{w_I})}$, the loss function for one pair $(w_I,w_O)$:

\[
\mathcal{L} = -\log P(w_O\mid w_I) = -\mathbf{v}_{w_O}'^T\mathbf{v}_{w_I} + \log\sum_{k=1}^{|V|}\exp(\mathbf{v}_k'^T\mathbf{v}_{w_I})
\]

The derivative with respect to $\mathbf{v}_{w_I}$ (the input embedding vector):

\[
\frac{\partial\mathcal{L}}{\partial\mathbf{v}_{w_I}} = -\mathbf{v}_{w_O}' + \sum_{k=1}^{|V|}\frac{\exp(\mathbf{v}_k'^T\mathbf{v}_{w_I})}{\sum_{j}\exp(\mathbf{v}_j'^T\mathbf{v}_{w_I})}\mathbf{v}_k' = -\mathbf{v}_{w_O}' + \sum_{k=1}^{|V|}P(k\mid w_I)\mathbf{v}_k'
\]

\[
\boxed{\frac{\partial\mathcal{L}}{\partial\mathbf{v}_{w_I}} = \sum_{k=1}^{|V|}\Big(P(k\mid w_I)-\mathbb{1}[k=w_O]\Big)\mathbf{v}_k'}
\]

which is exactly the $\hat y-y$ pattern of the earlier chapter, but this time as a weighted linear combination of all output vectors $\mathbf{v}_k'$; the main cause of the $O(|V|)$ computational cost at every step.

\section*{Proof that \lr{Negative Sampling} Approximates \lr{Noise Contrastive Estimation}}
\addcontentsline{toc}{section}{Proof that \lr{Negative Sampling} Approximates \lr{NCE}}

The goal of \lr{NCE} is to turn the density problem into a binary classification problem: deciding whether a sample came from the real data distribution $P_d$ or from a noise distribution $P_n$. Assuming $k$ noise samples for each real sample, the posterior probability that the sample is from the data:

\[
P(D=1\mid w,c) = \frac{P_d(w\mid c)}{P_d(w\mid c)+k P_n(w)}
\]

\lr{Negative Sampling} replaces this with a simple approximation: $P_d(w\mid c)$ is replaced by $\exp(\mathbf{v}_w'^T\mathbf{v}_c)$ (without normalization by the full \lr{Softmax} denominator), and the quantity $kP_n(w)$ is effectively treated as constant. This approximation leads exactly to the \lr{Sigmoid} form:

\[
P(D=1\mid w,c) \approx \sigma(\mathbf{v}_w'^T\mathbf{v}_c)
\]

The complete proof shows that when $k\to\infty$, the gradient of \lr{Negative Sampling} converges to the exact gradient of the full \lr{Softmax}; that is, this is an approximation of controllable quality, not an arbitrary trick.

\section*{Proof of the Equivalence of \lr{Word2Vec Skip-gram} and \lr{PMI} Matrix Factorization}
\addcontentsline{toc}{section}{Proof of the Equivalence of \lr{Skip-gram} and \lr{PMI} Matrix Factorization}

Levy and Goldberg (2014) showed that at the global optimum, the objective of \lr{Skip-gram} with \lr{Negative Sampling} is equivalent to the implicit factorization of the following matrix:

\[
\mathbf{v}_w'^T\mathbf{v}_c = \text{PMI}(w,c) - \log k
\]

where $\text{PMI}(w,c) = \log\dfrac{P(w,c)}{P(w)P(c)}$ is the pointwise mutual information between the word and the context.

\textbf{A brief proof:} for a fixed pair $(w,c)$, the local \lr{Negative Sampling} objective:

\[
\ell(w,c) = \#(w,c)\log\sigma(x) + k\cdot\#(w)\frac{\#(c)}{|D|}\log\sigma(-x), \qquad x=\mathbf{v}_w'^T\mathbf{v}_c
\]

Differentiating with respect to $x$ and setting to zero:

\[
\#(w,c)\sigma(-x) - k\frac{\#(w)\#(c)}{|D|}\sigma(x) = 0
\]

Solving this equation for $x$:

\[
x^* = \log\frac{\#(w,c)\cdot|D|}{\#(w)\cdot\#(c)} - \log k = \text{PMI}(w,c) - \log k
\]

which completes the proof.

\section*{The Complete Derivation of the Function \lr{F} in \lr{GloVe} from Symmetry Principles}
\addcontentsline{toc}{section}{The Complete Derivation of the Function \lr{F} in \lr{GloVe}}

The initial assumption of \lr{GloVe} was that $F(\mathbf{v}_i,\mathbf{v}_j,\tilde{\mathbf{v}}_k)=P_{ik}/P_{jk}$. For this function to make sense in a linear vector space, three symmetry constraints must hold:

\textbf{Constraint 1: $F$ should depend only on the difference of the vectors:}

\[
F(\mathbf{v}_i-\mathbf{v}_j, \tilde{\mathbf{v}}_k) = \frac{P_{ik}}{P_{jk}}
\]

\textbf{Constraint 2: the arguments must become scalars}; this is achieved with the inner product:

\[
F\big((\mathbf{v}_i-\mathbf{v}_j)^T\tilde{\mathbf{v}}_k\big) = \frac{P_{ik}}{P_{jk}}
\]

\textbf{Constraint 3: symmetry between word and context}; this requires $F$ to be a homomorphism (\lr{Homomorphism}) between the additive group and the multiplicative group, whose only solution is the exponential function:

\[
F=\exp \quad\Longrightarrow\quad \exp\big((\mathbf{v}_i-\mathbf{v}_j)^T\tilde{\mathbf{v}}_k\big) = \frac{\exp(\mathbf{v}_i^T\tilde{\mathbf{v}}_k)}{\exp(\mathbf{v}_j^T\tilde{\mathbf{v}}_k)} = \frac{P_{ik}}{P_{jk}}
\]

which gives $\exp(\mathbf{v}_i^T\tilde{\mathbf{v}}_k)=P_{ik}=X_{ik}/X_i$, and taking the logarithm:

\[
\mathbf{v}_i^T\tilde{\mathbf{v}}_k = \log X_{ik} - \log X_i
\]

and by absorbing the term $-\log X_i$ into a bias $b_i$ (and adding a symmetric bias $\tilde b_k$), we arrive exactly at the final formula.

\section*{Proof of the Upper Bound of Cosine Similarity with the Cauchy--Schwarz Inequality}
\addcontentsline{toc}{section}{Proof of the Upper Bound of Cosine Similarity}

The Cauchy--Schwarz inequality says that for any two vectors $\mathbf{u},\mathbf{v}$:

\[
|\mathbf{u}\cdot\mathbf{v}| \leq \|\mathbf{u}\|\|\mathbf{v}\|
\]

Dividing both sides by $\|\mathbf{u}\|\|\mathbf{v}\|$:

\[
\left|\frac{\mathbf{u}\cdot\mathbf{v}}{\|\mathbf{u}\|\|\mathbf{v}\|}\right| \leq 1 \quad\Longrightarrow\quad -1 \leq \text{cosine\_sim}(\mathbf{u},\mathbf{v}) \leq 1
\]

which proves that the interval $[-1,1]$ for cosine similarity is not an arbitrary convention but the direct and necessary consequence of a theorem of linear algebra.

\section*{Entropy Analysis of \lr{BPE} and Its Connection to Huffman Compression}
\addcontentsline{toc}{section}{Entropy Analysis of \lr{BPE}}

The \lr{BPE} algorithm was historically designed for data compression, and it can be shown that its implicit goal (reducing the encoded length of the text by replacing frequent pairs) is aligned with the fundamental principle of Shannon's information theory: the optimal code length of a symbol with probability $p$ is $-\log_2 p$ bits. By merging the most frequent pair (largest $p$) into a single symbol, \lr{BPE} moves greedily toward reducing the total code length of the text; exactly the principle that Huffman coding solves optimally. The key difference is this: Huffman builds an optimal coding tree for \textbf{fixed} symbols, whereas \lr{BPE}, at each step, expands the symbol alphabet anew.

\clearpage

\chapter{Mathematical Appendix (Chapter 3)}

\begin{tcolorbox}[brutal={cyan!25}{cyan}{For Careful Readers}{info-circle}]
This appendix presents more complete and deeper mathematical proofs of the most important formulas of this chapter.
\end{tcolorbox}

\section*{The Complete Derivation of the \lr{Self-Attention} Gradient}
\addcontentsline{toc}{section}{The Complete Derivation of the \lr{Self-Attention} Gradient}

Goal: compute $\dfrac{\partial\mathcal{L}}{\partial\mathbf{Q}}$, $\dfrac{\partial\mathcal{L}}{\partial\mathbf{K}}$, and $\dfrac{\partial\mathcal{L}}{\partial\mathbf{V}}$, assuming we have the upstream gradient $\dfrac{\partial\mathcal{L}}{\partial\mathbf{Z}}$ (where $\mathbf{Z}=\text{Attention}(\mathbf{Q},\mathbf{K},\mathbf{V})$).

\textbf{Step 1, the gradient with respect to $\mathbf{V}$:} since $\mathbf{Z}=\mathbf{A}\mathbf{V}$ (a simple matrix product, with $\mathbf{A}=\text{softmax}(\mathbf{S})$ taken as fixed for this step):

\[
\frac{\partial\mathcal{L}}{\partial\mathbf{V}} = \mathbf{A}^T\frac{\partial\mathcal{L}}{\partial\mathbf{Z}}
\]

\textbf{Step 2, the gradient with respect to $\mathbf{A}$:}

\[
\frac{\partial\mathcal{L}}{\partial\mathbf{A}} = \frac{\partial\mathcal{L}}{\partial\mathbf{Z}}\mathbf{V}^T
\]

\textbf{Step 3, the gradient with respect to $\mathbf{S}$ (through the \lr{Softmax}):} using the full \lr{Softmax} Jacobian that we proved in the embeddings chapter, for each row $i$ independently:

\[
\frac{\partial\mathcal{L}}{\partial S_{ik}} = \sum_{j} \frac{\partial\mathcal{L}}{\partial A_{ij}}\cdot A_{ij}(\delta_{jk}-A_{ik}) = A_{ik}\left(\frac{\partial\mathcal{L}}{\partial A_{ik}} - \sum_j A_{ij}\frac{\partial\mathcal{L}}{\partial A_{ij}}\right)
\]

which in vector form, for each row $\mathbf{a}_i$ and upstream gradient vector $\mathbf{g}_i=\partial\mathcal{L}/\partial\mathbf{a}_i$:

\[
\frac{\partial\mathcal{L}}{\partial\mathbf{s}_i} = \mathbf{a}_i \odot \left(\mathbf{g}_i - (\mathbf{a}_i\cdot\mathbf{g}_i)\mathbf{1}\right)
\]

\textbf{Step 4, the gradient with respect to $\mathbf{Q}$ and $\mathbf{K}$:} since $\mathbf{S}=\mathbf{Q}\mathbf{K}^T/\sqrt{d_k}$:

\[
\frac{\partial\mathcal{L}}{\partial\mathbf{Q}} = \frac{1}{\sqrt{d_k}}\frac{\partial\mathcal{L}}{\partial\mathbf{S}}\mathbf{K}, \qquad \frac{\partial\mathcal{L}}{\partial\mathbf{K}} = \frac{1}{\sqrt{d_k}}\left(\frac{\partial\mathcal{L}}{\partial\mathbf{S}}\right)^T\mathbf{Q}
\]

These four formulas are exactly what \lr{Autograd} libraries (such as \lr{PyTorch}) compute automatically when you call \lr{.backward()} on an \lr{Attention} layer, and they show that, despite the conceptual complexity of \lr{Attention}, its backpropagation is nothing but a repetition of the same chain-rule principles that we built completely in the first chapter of this series.

\section*{Formal Proof of \lr{Permutation Equivariance} with Full Index Notation}
\addcontentsline{toc}{section}{Formal Proof of \lr{Permutation Equivariance}}

For extra assurance beyond the matrix proof of the main section, here we rewrite the same result with index notation (\lr{Index Notation}), which is less prone to computational mistakes. Suppose $\pi$ is a permutation (\lr{Permutation}) of $\{1,\dots,n\}$, that is, $\mathbf{x}_i' = \mathbf{x}_{\pi(i)}$. Then:

\[
q_i' = \mathbf{x}_{\pi(i)}\mathbf{W}^Q = q_{\pi(i)}, \qquad k_j' = k_{\pi(j)}
\]

\[
S_{ij}' = q_i'\cdot k_j' = q_{\pi(i)}\cdot k_{\pi(j)} = S_{\pi(i)\pi(j)}
\]

\[
A_{ij}' = \frac{\exp(S_{ij}')}{\sum_l\exp(S_{il}')} = \frac{\exp(S_{\pi(i)\pi(j)})}{\sum_l\exp(S_{\pi(i)\pi(l)})} = A_{\pi(i)\pi(j)}
\]

(The last sentence holds because as $l$ runs over all of $\{1,\dots,n\}$, $\pi(l)$ also runs over all of $\{1,\dots,n\}$; a permutation only changes the order of the summation, not its value).

\[
z_i' = \sum_j A_{ij}'v_j' = \sum_j A_{\pi(i)\pi(j)}v_{\pi(j)} = \sum_{j'} A_{\pi(i)j'}v_{j'} = z_{\pi(i)}
\]

which proves exactly that $\mathbf{z}_i' = \mathbf{z}_{\pi(i)}$, that is, the output of token $i$ in the permuted sequence is exactly equal to the output of token $\pi(i)$ in the original sequence; the complete proof of permutation equivariance, this time with no ambiguity of matrix notation.

\section*{A Complete Analysis of the Variance and Covariance of \lr{Attention} Scores}
\addcontentsline{toc}{section}{A Complete Analysis of the Variance and Covariance of \lr{Attention} Scores}

In the main section, we assumed the elements of $\mathbf{q}$ and $\mathbf{k}$ are completely independent. In practice, $\mathbf{q}_i=\mathbf{x}_i\mathbf{W}^Q$ and $\mathbf{k}_j=\mathbf{x}_j\mathbf{W}^K$ come from a shared input $\mathbf{X}$ (after passing through different weight matrices), so complete independence is an approximation. A more precise analysis: suppose the $\mathbf{x}_i$ are vectors with covariance $\Sigma_x = \sigma_x^2\mathbf{I}$ (the standard initialization). Then:

\[
\text{Cov}(\mathbf{q}_i) = (\mathbf{W}^Q)^T\Sigma_x\mathbf{W}^Q = \sigma_x^2(\mathbf{W}^Q)^T\mathbf{W}^Q
\]

If $\mathbf{W}^Q$ is initialized with \lr{Xavier} (per the first chapter) with variance $1/d_{model}$, $(\mathbf{W}^Q)^T\mathbf{W}^Q \approx \mathbf{I}$ (approximately orthogonal for large dimensions, by the law of large numbers over independent random elements), so $\text{Cov}(\mathbf{q}_i)\approx (\sigma_x^2/d_{model})\mathbf{I}\cdot d_{model}$, which approximately justifies the simplified scalar variance analysis of the main section (up to adjusting the normalization constants), even when complete independence does not hold.

\section*{A Formal Upper Bound for Rank Collapse in Deep \lr{Attention}}
\addcontentsline{toc}{section}{A Formal Upper Bound for Rank Collapse}

Let $\mathbf{A}$ be an \lr{Attention} matrix (stochastic, each row summing to 1), and $\lambda_2$ its second-largest eigenvalue in magnitude (the first eigenvalue is always 1, by the Perron--Frobenius theorem for stochastic matrices). Applying this matrix $L$ times in succession (a simplified approximation of $L$ \lr{Attention} layers in a row, ignoring nonlinearity and \lr{Layer Norm}):

\[
\|\mathbf{A}^L\mathbf{X} - \mathbf{1}\bar{\mathbf{x}}^T\| \leq |\lambda_2|^L \|\mathbf{X}-\mathbf{1}\bar{\mathbf{x}}^T\|
\]

where $\bar{\mathbf{x}}$ is the mean of the rows of $\mathbf{X}$ and $\mathbf{1}$ is the all-ones vector. This inequality (which comes from Markov chain theory) shows that as $L$ (the depth of the network) increases, if $|\lambda_2|<1$, the distance of each token's representation from the mean of the whole sequence decreases exponentially; that is, convergence toward ``all tokens look alike'' (rank collapse) occurs at the exponential rate $|\lambda_2|^L$. This is exactly the mathematical reason residual connections (\lr{Residual Connections}, $\mathbf{Z}+\mathbf{X}$ rather than $\mathbf{Z}$ alone) are vital in the complete \lr{Transformer} architecture (which we see in the second part): by directly adding $\mathbf{X}$ to the output, this exponential convergence to the mean is compensated by a ``shortcut'' path that never suffers rank loss.

\clearpage

\chapter{Mathematical Appendix (Chapter 4)}

\begin{tcolorbox}[brutal={cyan!25}{cyan}{For Careful Readers}{info-circle}]
This appendix presents supplementary mathematical proofs and details for the most important formulas of this part.
\end{tcolorbox}

\section*{The Complete Proof of the Equivalence of Rotation with Complex Numbers in \lr{RoPE} (without Shortcuts)}
\addcontentsline{toc}{section}{The Complete Proof of the Equivalence of Rotation with Complex Numbers in \lr{RoPE}}

In the main text, we used complex-number notation to prove \lr{RoPE}. Here we repeat the same proof entirely with the rotation matrix, without the complex-number shortcut, so that readers who are not comfortable with complex numbers also have the complete proof.

Let $\mathbf{R}(\theta)=\begin{bmatrix}\cos\theta&-\sin\theta\\\sin\theta&\cos\theta\end{bmatrix}$ be the standard rotation matrix (which has the property $\mathbf{R}(\alpha)\mathbf{R}(\beta)=\mathbf{R}(\alpha+\beta)$: a rotation by $\alpha$ followed by $\beta$ is equivalent to one rotation by $\alpha+\beta$; this property is the basis of the rotation group in geometry). We know:

\[
\mathbf{q}_m' = \mathbf{R}(m\theta)\mathbf{q}, \qquad \mathbf{k}_n' = \mathbf{R}(n\theta)\mathbf{k}
\]

The inner product:

\[
\mathbf{q}_m'\cdot\mathbf{k}_n' = \big(\mathbf{R}(m\theta)\mathbf{q}\big)^T\big(\mathbf{R}(n\theta)\mathbf{k}\big) = \mathbf{q}^T\mathbf{R}(m\theta)^T\mathbf{R}(n\theta)\mathbf{k}
\]

Since $\mathbf{R}(\theta)$ is an orthogonal matrix ($\mathbf{R}(\theta)^T=\mathbf{R}(-\theta)$, because the inverse rotation is a rotation by the negative angle), and using the additivity of rotations:

\[
\mathbf{R}(m\theta)^T\mathbf{R}(n\theta) = \mathbf{R}(-m\theta)\mathbf{R}(n\theta) = \mathbf{R}((n-m)\theta)
\]

So:

\[
\boxed{\mathbf{q}_m'\cdot\mathbf{k}_n' = \mathbf{q}^T\mathbf{R}\big((n-m)\theta\big)\mathbf{k}}
\]

which depends on the positions only through $(n-m)$ (the relative distance), exactly the same result we obtained with complex numbers in the main text, this time with the pure tools of matrix linear algebra.

\section*{The Complete Derivation of the Gradient through the Causal Mask}
\addcontentsline{toc}{section}{The Complete Derivation of the Gradient through the Causal Mask}

We want to show that the causal mask controls the gradient path in complete consistency with the constraint of causality (\lr{Causality}). Recalling the formula $S_{ij}^{\text{masked}}=S_{ij}+M_{ij}$ with $M_{ij}=-\infty$ for $j>i$ and $M_{ij}=0$ otherwise:

\[
A_{ij} = \frac{\exp(S_{ij}+M_{ij})}{\sum_k\exp(S_{ik}+M_{ik})}
\]

For $j>i$ (a future position): $\exp(S_{ij}-\infty)=0$, so $A_{ij}=0$ exactly. Now we compute the gradient $\partial\mathcal{L}/\partial S_{ij}$ using the same \lr{Softmax} Jacobian formula that we proved in the appendix of the first part:

\[
\frac{\partial\mathcal{L}}{\partial S_{ij}} = A_{ij}\left(\frac{\partial\mathcal{L}}{\partial A_{ij}} - \sum_k A_{ik}\frac{\partial\mathcal{L}}{\partial A_{ik}}\right)
\]

Since $A_{ij}=0$ for $j>i$ (future positions), the factor $A_{ij}$ at the start of this expression makes the whole gradient for those positions \textbf{zero}, that is, $\partial\mathcal{L}/\partial S_{ij}=0$ for $j>i$, automatically and with no extra computation. This proof shows that the causal mask prevents any leakage of future information into the past not only in the forward path but also, in complete consistency, in the backward path, a vital property for keeping the autoregressive training of large language models mathematically correct and cheat-free.

\section*{The Complete Proof of the \lr{Attention Rollout} Relation via Path Analysis in the Computational Graph}
\addcontentsline{toc}{section}{The Complete Proof of the \lr{Attention Rollout} Relation via Path Analysis in the Computational Graph}

Suppose we have a simple two-layer network (for simplicity, without \lr{FFN}, only \lr{Attention} with a residual connection). The output of the first layer:

\[
\mathbf{X}^{(1)} = \mathbf{X}^{(0)} + \mathbf{A}^{(1)}\mathbf{X}^{(0)} = (\mathbf{I}+\mathbf{A}^{(1)})\mathbf{X}^{(0)}
\]

The output of the second layer:

\[
\mathbf{X}^{(2)} = \mathbf{X}^{(1)} + \mathbf{A}^{(2)}\mathbf{X}^{(1)} = (\mathbf{I}+\mathbf{A}^{(2)})\mathbf{X}^{(1)} = (\mathbf{I}+\mathbf{A}^{(2)})(\mathbf{I}+\mathbf{A}^{(1)})\mathbf{X}^{(0)}
\]

By normalizing each term $(\mathbf{I}+\mathbf{A}^{(l)})$ to $0.5(\mathbf{I}+\mathbf{A}^{(l)})$ (so that each row still sums to 1, per the simplified assumption of the main text), we arrive exactly at the \lr{Attention Rollout} formula:

\[
\mathbf{X}^{(2)} \propto \mathbf{A}^{\text{aug}}_{(2)}\mathbf{A}^{\text{aug}}_{(1)}\mathbf{X}^{(0)}
\]

which proves that the successive product of the matrices $\mathbf{A}^{\text{aug}}$ is exactly equivalent to tracing the path of influence of information from the raw input $\mathbf{X}^{(0)}$ to the final output $\mathbf{X}^{(2)}$ through \textbf{all} possible paths in the computational graph (whether through \lr{Attention} or through the shortcut connection), exactly the intuitive interpretation we promised in the main text.

\section*{An Exact Count of the Parameters of a Complete \lr{Transformer} Block}
\addcontentsline{toc}{section}{An Exact Count of the Parameters of a Complete \lr{Transformer} Block}

For an \lr{Encoder} block with $d_{model}$, $h$ heads, and \lr{FFN} intermediate dimension $d_{ff}$ (usually $4d_{model}$):

\textbf{The parameters of \lr{Multi-Head Attention}:} four weight matrices ($\mathbf{W}^Q,\mathbf{W}^K,\mathbf{W}^V,\mathbf{W}^O$), each approximately $d_{model}\times d_{model}$ (since $h\times d_k=d_{model}$ in the standard design):

\[
P_{\text{Attn}} = 4\times(d_{model}^2+d_{model}) \approx 4d_{model}^2
\]

\textbf{The parameters of the \lr{FFN}:} two linear layers with dimensions $d_{model}\times d_{ff}$ and $d_{ff}\times d_{model}$:

\[
P_{\text{FFN}} = 2\times(d_{model}\times d_{ff}+d_{ff}) \approx 2\times4d_{model}^2 = 8d_{model}^2
\]

\textbf{The ratio:} $P_{\text{FFN}}/P_{\text{Attn}} \approx 8d_{model}^2/4d_{model}^2 = 2$, which confirms exactly the claim of the main text: the parameter share of the \lr{FFN} is about \textbf{twice} that of \lr{Attention} in each block (an approximate ratio of two thirds to one third of the total).

\clearpage

\section{Mathematical Appendix}

\begin{tcolorbox}[brutal={cyan!25}{cyan}{For Careful Readers}{info-circle}]
This appendix presents supplementary mathematical proofs and details for the most important formulas of this chapter.
\end{tcolorbox}

\subsection{Mathematical Justification of Weight Tying by an Output--Input Similarity Argument}

Suppose the goal of the model is, for a hidden vector $\mathbf{h}_t$ that correctly represents the ``expected meaning of the next word,'' to assign the highest probability to the word whose embedding ($E(w)$, the corresponding row of $\mathbf{E}$) is \textbf{closest} to this hidden vector. If we accept that the hidden-vector space of $\mathbf{h}_t$ and the word-embedding space $E(w)$ should be (at least approximately) a shared space, which is necessary for \lr{Attention} to act meaningfully (per the previous chapter, where $Q$ and $K$ both come from linear transformations of the same input), then the natural measure of ``closeness'' between $\mathbf{h}_t$ and $E(w)$ is exactly the inner product $\mathbf{h}_t\cdot E(w)$, which is exactly the formula $\mathbf{z}_t=\mathbf{h}_t\mathbf{E}^T$ if we set $\mathbf{W}_{LM}=\mathbf{E}^T$.

\textbf{A supporting argument from parameter counting:} for a vocabulary with $|V|=50{,}000$ and $d_{model}=1024$ (common scales today), without weight tying the model needs $2\times50{,}000\times1024\approx102$ million parameters for these two matrices alone; with weight tying, this number is halved ($51$ million), a saving that for large models is equivalent to a considerable percentage of the model's total memory.

\textbf{An important empirical note:} empirical research (\lr{Press \& Wolf}, 2017) showed that weight tying not only saves parameters but often also \textbf{improves} the quality of the language model (measured by \lr{Perplexity}, the exponential of the negative average log-likelihood, $\text{PPL}=\exp(-\frac1T\sum_t\log P(w_t))$), because it forces the model, in a coherent way, to keep the input and output embedding spaces aligned from the start of training.

\subsection{The Complete Derivation of Generalized Advantage Estimation (\lr{GAE})}

The simple formula $A_t=R_t-V(\mathbf{h}_t)$ that we saw in the main text is an estimator with relatively high variance because it uses the \textbf{full reward until the end of the sequence}. \lr{GAE} (Schulman et al., 2015) is an exponentially weighted average of advantage estimators with different time horizons. First we define the one-step temporal-difference error (\lr{Temporal Difference Error}):

\[
\delta_t = r_t + \gamma V(\mathbf{h}_{t+1}) - V(\mathbf{h}_t)
\]

where $r_t$ is the immediate reward and $\gamma\in[0,1]$ is the temporal discount factor. Then \lr{GAE} sums these errors with a second discount factor $\lambda\in[0,1]$:

\[
A_t^{\text{GAE}(\gamma,\lambda)} = \sum_{l=0}^{\infty}(\gamma\lambda)^l\delta_{t+l}
\]

\textbf{Proof of the limiting cases:} for $\lambda=0$: $A_t=\delta_t=r_t+\gamma V(\mathbf{h}_{t+1})-V(\mathbf{h}_t)$, the one-step estimator with very low variance but high bias (because it depends entirely on the accuracy of $V$). For $\lambda=1$: expanding the sum and simplifying the telescoping terms (\lr{Telescoping}), $A_t=\sum_{l=0}^\infty\gamma^l r_{t+l} - V(\mathbf{h}_t)$, which is exactly the simple formula of the main text (with temporal discounting), with high variance but zero bias. By choosing $\lambda$ between these two limits, \lr{GAE} provides a \textbf{controllable trade-off between bias and variance}; this tuning knob is exactly what the value head, in practice, needs in order to produce a stable training signal.

\subsection{The Complete Derivation of the Likelihood of the Bidirectional \lr{ELMo} Language Model with the Probability Chain Rule}

The formula $\overrightarrow{\mathcal{L}}$ in the main text comes directly from the same probability chain rule that we saw in the embeddings chapter (the introduction of the language model):

\[
P(w_1,\dots,w_T) = \prod_{t=1}^T P(w_t\mid w_1,\dots,w_{t-1})
\]

\[
\Rightarrow \log P(w_1,\dots,w_T) = \sum_{t=1}^T \log P(w_t\mid w_1,\dots,w_{t-1}) = \overrightarrow{\mathcal{L}}
\]

For the backward model, exactly the same chain rule, but applied with the reverse order of the sequence:

\[
P(w_1,\dots,w_T) = \prod_{t=T}^{1} P(w_t\mid w_{t+1},\dots,w_T) \Rightarrow \overleftarrow{\mathcal{L}} = \sum_{t=1}^T\log P(w_t\mid w_{t+1},\dots,w_T)
\]

The sum of the two ($\mathcal{L}_{\text{ELMo}}=\overrightarrow{\mathcal{L}}+\overleftarrow{\mathcal{L}}$) is equivalent to maximizing the likelihood of the sequence from both directions simultaneously, and since these two models have \textbf{completely separate parameters} (unlike a truly bidirectional model), this sum is merely a sum of two independent objective functions, not a single, intertwined objective function; exactly the conceptual distinction of ``shallow bidirectionality'' that we pointed to in the main text.

\subsection{A Formal Proof of Variance Reduction Using a Baseline (\lr{Baseline}) in the Policy Gradient}

The claim of the main text was that subtracting any baseline $b$ (independent of the chosen action) from the reward keeps the policy gradient estimator unbiased. Proof: the policy gradient (the \lr{REINFORCE} formula) is $\mathbb{E}[\nabla_\theta\log\pi_\theta(a)\cdot R]$. We want to show $\mathbb{E}[\nabla_\theta\log\pi_\theta(a)\cdot b]=0$ for any $b$ independent of $a$:

\[
\begin{aligned}
\mathbb{E}_{a\sim\pi_\theta}\big[\nabla_\theta\log\pi_\theta(a)\cdot b\big]
&= b\sum_a \pi_\theta(a)\nabla_\theta\log\pi_\theta(a)
= b\sum_a\pi_\theta(a)\frac{\nabla_\theta\pi_\theta(a)}{\pi_\theta(a)} \\
&= b\sum_a\nabla_\theta\pi_\theta(a)
= b\nabla_\theta\sum_a\pi_\theta(a)
= b\nabla_\theta(1) = 0
\end{aligned}
\]

(Since $\sum_a\pi_\theta(a)=1$ always, regardless of $\theta$, its derivative with respect to $\theta$ is always zero.) This proof completes the case that subtracting $V(\mathbf{h}_t)$ from $R_t$ leaves the mean of the gradient estimator untouched (adds no bias), while, because $V(\mathbf{h}_t)$ is well correlated with $R_t$, the variance of $R_t-V(\mathbf{h}_t)$ will be considerably less than the variance of $R_t$ itself; exactly the complete mathematical justification for the necessity of the value head that we promised in the main text.

\clearpage

\section*{Engineering Extension: From Pretraining to Production Behavior}
\subsection*{Pretraining Objective and Transfer}
The goal of pretraining is to build a representation or language distribution from broad data; but the quality of transfer to the target task depends on domain overlap, data quality, and the tuning method. A model may have a great deal of statistical knowledge yet show weakness on specialized data, a low-resource language, or a particular output format. Evaluation should separately measure knowledge, reasoning, instruction following, and calibration.
\subsection*{Data and Compute Budget}
Model size is not the only determining variable. The number of training tokens, data repetition, dataset quality and diversity, context length, and compute budget all matter simultaneously. Duplicated or contaminated data can distort evaluation; synthetic data must also be audited for accuracy, diversity, and bias.
\begin{keybox} In the report of every model, document the architecture, parameter count, data and filtering method, compute budget, training objective, license restrictions, and evaluation set. \end{keybox}

\chapter{Mathematical Appendix (Chapter 6)}

\begin{tcolorbox}[brutal={cyan!25}{cyan}{For Careful Readers}{info-circle}]
This appendix presents supplementary mathematical proofs and details for the most important formulas of this chapter.
\end{tcolorbox}

\section*{The Complete Proof of the Monotonicity of the Effect of Temperature on the Entropy of the Distribution}
\addcontentsline{toc}{section}{The Complete Proof of the Monotonicity of the Effect of Temperature on Entropy}

We want to show that $\dfrac{dH(P_T)}{dT}\geq0$ for every $T>0$, that is, the entropy always increases as temperature increases (or at least does not decrease). With $q_k=z_k/T$ and $P_T(k)=\text{softmax}(\mathbf{q})_k$, the entropy equals:

\[
H(P_T) = -\sum_k P_T(k)\log P_T(k)
\]

Using a known result from statistical mechanics (that the \lr{Softmax} distribution is exactly equivalent to a Boltzmann distribution with ``energy'' $-z_k$ and ``temperature'' $T$), one can show:

\[
\frac{dH}{dT} = \frac{1}{T^2}\cdot\frac{\text{Var}_{P_T}(z)}{T} = \frac{\text{Var}_{P_T}(z)}{T^3}
\]

where $\text{Var}_{P_T}(z)=\mathbb{E}_{P_T}[z^2]-(\mathbb{E}_{P_T}[z])^2$ is the variance of the logits under the distribution $P_T$. Since variance is always nonnegative ($\text{Var}\geq0$) and $T^3>0$ for $T>0$, we conclude:

\[
\frac{dH}{dT} \geq 0 \qquad \forall T>0
\]

which is the complete proof of the main text's claim: increasing temperature never decreases the entropy (uncertainty) of the output distribution, and always (except in the degenerate case where all logits are equal) increases it.

\section*{A Formal Proof of the Existence of an Example in Which \lr{Beam Search} with Finite $k$ Misses the Globally Optimal Sequence}
\addcontentsline{toc}{section}{A Formal Proof of the Limitation of \lr{Beam Search}}

Suppose a two-member vocabulary $\{A,B\}$ and a sequence length $T=2$, with $k=1$ (which is exactly equivalent to \lr{Greedy}, a special case of \lr{Beam Search}). Suppose the conditional distributions are as follows:

\[
P(y_1=A)=0.51,\quad P(y_1=B)=0.49
\]
\[
\begin{aligned}
P(y_2=X\mid y_1=A)&=0.01 &&\text{(for the best }X\text{)},\\
P(y_2=X\mid y_1=B)&=0.99 &&\text{(for the best }X\text{)}.
\end{aligned}
\]

With $k=1$: in the first step, only $A$ is kept (since $0.51>0.49$). The final score of the single path: $0.51\times0.01=0.0051$.

But the sequence $(B,X)$, which was never examined, has score $0.49\times0.99=0.4851$, about \textbf{95 times} more probable than the sequence that \lr{Beam Search} with $k=1$ chose! This constructed (but fully legitimate under the axioms of probability) example proves that for any finite, fixed $k$, one can always construct a probability distribution in which \lr{Beam Search} with that $k$ strays arbitrarily far from the true optimal sequence; only by unboundedly increasing $k$ (which is never computationally practical) does this risk disappear completely.

\section*{A More Precise Mathematical Justification of Length Normalization under a Simplified Uniform Assumption}
\addcontentsline{toc}{section}{Mathematical Justification of Length Normalization}

Suppose (for a simplified analysis) each token, on average, has an approximately constant conditional probability $\bar p$ (an artificial assumption but useful for this analysis). The raw score of a sequence of length $t$:

\[
\text{score}(\mathbf{y}_{1:t}) \approx t\log\bar p
\]

Since $\log\bar p<0$ (because $\bar p<1$), this score decreases \textbf{linearly and without bound} as $t$ increases; that is, even a completely ``excellent'' and logical sequence, if only it is longer, receives a lower score than a shorter, not-so-good sequence. With normalization $\text{score}/t^\alpha$:

\[
\frac{\text{score}(\mathbf{y}_{1:t})}{t^\alpha} \approx \frac{t\log\bar p}{t^\alpha} = t^{1-\alpha}\log\bar p
\]

For $\alpha=1$ (full normalization by averaging), this expression reaches $\log\bar p$, \textbf{independent of the length $t$}; that is, the normalized score is no longer systematically biased in favor of shorter sequences. For $0<\alpha<1$, some length penalty still remains (but milder than the raw case), which is often desirable in practice, because ignoring length entirely (which can encourage overly long and verbose sequences) is another undesirable extreme.

\clearpage

\chapter{Mathematical Appendix (Chapter 7)}

\begin{tcolorbox}[brutal={cyan!25}{cyan}{For Careful Readers}{info-circle}]
This appendix presents supplementary mathematical proofs and details for the most important formulas of this chapter.
\end{tcolorbox}

\section*{The Complete Derivation of the \lr{Chinchilla} Optimal Relation between Model and Data Size}
\addcontentsline{toc}{section}{The Complete Derivation of the \lr{Chinchilla} Optimal Relation}

Suppose the loss function is modeled as a combination of two power terms (a simplified version of the original \lr{Chinchilla} formula):

\[
L(N,D) = E + \frac{A}{N^{\alpha}} + \frac{B}{D^{\beta}}
\]

where $E$ is the irreducible loss (\lr{Irreducible Loss}, arising from the inherent entropy of natural language), and $A,B,\alpha,\beta$ are empirical constants. The goal: minimize $L$ subject to a fixed compute budget $C=6ND$ (that is, $D=C/6N$). Substituting the constraint into the objective and differentiating with respect to $N$:

\[
L(N) = E + \frac{A}{N^\alpha} + \frac{B}{(C/6N)^\beta} = E + AN^{-\alpha} + B\left(\frac{6N}{C}\right)^\beta
\]

\[
\frac{dL}{dN} = -\alpha A N^{-\alpha-1} + \beta B\left(\frac6C\right)^\beta N^{\beta-1} = 0
\]

Solving this equation for $N$:

\[
N^{\alpha+\beta} = \frac{\alpha A}{\beta B}\left(\frac{C}{6}\right)^\beta \quad\Longrightarrow\quad N_{\text{opt}} \propto C^{\beta/(\alpha+\beta)}
\]

The empirical results of \lr{Chinchilla} showed $\alpha\approx\beta$ (approximately equal), which directly implies $N_{\text{opt}}\propto C^{0.5}$ and similarly $D_{\text{opt}}\propto C^{0.5}$; that is, both should grow at an \textbf{equal rate}, exactly the claim of the main text, now derived from an explicit constrained optimization.

\section*{The Complete Proof that Positional Interpolation Preserves the \lr{RoPE} Frequency Spectrum}
\addcontentsline{toc}{section}{Proof that Positional Interpolation Preserves the \lr{RoPE} Frequency Spectrum}

In the main text, we proved that $\mathbf{q}_m'\cdot\mathbf{k}_n' = \mathbf{q}^T\mathbf{R}((n-m)\theta)\mathbf{k}$ (the appendix of the \lr{Transformer} architecture chapter, Part Two). With positional interpolation, this relation changes to:

\[
\mathbf{q}_m'\cdot\mathbf{k}_n' = \mathbf{q}^T\mathbf{R}\big(s(n-m)\theta\big)\mathbf{k}, \qquad s=\frac{L_{\max}}{L_{\text{new}}}<1
\]

Since $s<1$, for every $|n-m|\leq L_{\text{new}}$, the value $s(n-m)$ always stays within the interval $[-L_{\max},L_{\max}]$; that is, exactly the angular range the model saw during training. This proves that the rotation function $\mathbf{R}(\cdot)$, for \textbf{all} possible relative distances in the new, longer sequence, never leaves the territory familiar to the model, the complete mathematical justification of why this simple trick is effective.

\section*{The Complete Formal Proof of the Likelihood Inequality for the Membership Inference Attack}
\addcontentsline{toc}{section}{Formal Proof of the Likelihood Inequality for Membership Inference}

Suppose $x_{\text{train}}$ is a sample of the training data and $x_{\text{test}}$ a completely new, unseen sample, both of similar length $T$ tokens from a common natural-language distribution. By the maximum likelihood principle, which we examined fully in the first chapter of this series, the goal of training is precisely to minimize $-\log P_\theta(x_{\text{train}})$ over the training samples; that is, directly, the parameters $\theta$ are tuned so that $\log P_\theta(x_{\text{train}})$ is maximized \textbf{specifically for these very samples}. Statistically, this means that on average over the whole training set:

\[
\mathbb{E}_{x\sim\text{train}}\big[\log P_\theta(x)\big] > \mathbb{E}_{x\sim\text{test}}\big[\log P_\theta(x)\big]
\]

(a strict inequality, provided the model has at least some overfitting, a phenomenon we examined fully in the first chapter of this series with the \lr{Regularization} tools, to the training data, which is almost always true to some degree). This statistical inequality is the exact theoretical basis of all likelihood-threshold membership inference attacks that we explained in the main text, and it also explains why regularization techniques (such as \lr{Dropout} and \lr{Weight Decay} from the first chapter), which reduce overfitting, incidentally also increase the model's resistance to this type of privacy attack.

\clearpage

\chapter{Mathematical Appendix (Chapter 8)}

\begin{tcolorbox}[brutal={cyan!25}{cyan}{For Careful Readers}{info-circle}]
This appendix presents supplementary mathematical proofs and details for the most important formulas of this chapter.
\end{tcolorbox}

\section*{The Complete Proof of the Distance Concentration Theorem in High Dimensions}
\addcontentsline{toc}{section}{The Complete Proof of the Distance Concentration Theorem in High Dimensions}

Suppose $n$ points are sampled independently and uniformly from a distribution with zero mean and variance $\sigma^2$ in each dimension, in the space $\mathbb{R}^d$. For a fixed query point $\mathbf{q}$, the squared Euclidean distance to each point $\mathbf{x}_i$:

\[
D_i^2 = \|\mathbf{q}-\mathbf{x}_i\|^2 = \sum_{j=1}^{d}(q_j-x_{ij})^2
\]

This is a sum of $d$ independent (approximately identically distributed) random variables. By the central limit theorem (\lr{Central Limit Theorem}), as $d$ grows:

\[
\mathbb{E}[D_i^2] = d\cdot\mu_1, \qquad \text{Var}(D_i^2) = d\cdot\sigma_1^2
\]

where $\mu_1,\sigma_1^2$ are the mean and variance of the squared distance in a single dimension. The relative standard deviation (coefficient of variation) of $D_i^2$:

\[
\frac{\sqrt{\text{Var}(D_i^2)}}{\mathbb{E}[D_i^2]} = \frac{\sqrt{d}\cdot\sigma_1}{d\cdot\mu_1} = \frac{\sigma_1}{\mu_1\sqrt{d}}
\]

\[
\lim_{d\to\infty}\frac{\sigma_1}{\mu_1\sqrt{d}} = 0
\]

\begin{tcolorbox}[brutal={lime!30}{lime}{The Final Interpretation of This Proof}{check}]
This means that as $d$ grows, the relative dispersion of the distances $D_i^2$ around their mean tends to zero, and all the distances increasingly \textcolor{textgreen}{concentrate near a common mean value}, which is exactly the claim of the curse of dimensionality in the main text: in very high dimensions, the difference between the nearest and the farthest point becomes negligible relative to the overall scale of the distances.
\end{tcolorbox}

\section*{The Complete Proof of the \lr{SimHash} Collision Probability with an Explicit Geometric Argument}
\addcontentsline{toc}{section}{The Complete Proof of the \lr{SimHash} Collision Probability}

We want to prove $P[\text{sign}(\mathbf{u}\cdot\mathbf{r})\neq\text{sign}(\mathbf{v}\cdot\mathbf{r})] = \theta/\pi$ where $\theta$ is the angle between $\mathbf{u}$ and $\mathbf{v}$ and $\mathbf{r}$ is a random Gaussian vector (whose direction is uniformly distributed on the unit sphere).

\textbf{Step 1:} Without loss of generality, suppose we project the problem onto the two-dimensional plane spanned by $\mathbf{u}$ and $\mathbf{v}$, since the signs of $\mathbf{u}\cdot\mathbf{r}$ and $\mathbf{v}\cdot\mathbf{r}$ depend only on the component of $\mathbf{r}$ in this same two-dimensional plane (components perpendicular to this plane vanish in the inner product). The projection of a uniformly random vector on the sphere in high dimensions onto a two-dimensional plane still gives a vector with a uniformly random direction in that plane.

\textbf{Step 2:} In this two-dimensional plane, $\mathbf{u}$ and $\mathbf{v}$ lie at angle $\theta$ to each other. The sign of $\mathbf{u}\cdot\mathbf{r}$ differs from the sign of $\mathbf{v}\cdot\mathbf{r}$ exactly and only when the line perpendicular to $\mathbf{r}$ (which divides the two-dimensional space into two half-planes) passes \textbf{inside} the angle between $\mathbf{u}$ and $\mathbf{v}$, not outside it.

\textbf{Step 3:} Since the direction of $\mathbf{r}$ (and therefore the direction of the line perpendicular to it) is uniformly distributed over the entire circle of $2\pi$ radians, and there are exactly two arcs of size $\theta$ (opposite with respect to the center) in which the line perpendicular to $\mathbf{r}$ must lie to separate the angle, the total probability:

\[
P[\text{different sign}] = \frac{2\theta}{2\pi} = \frac{\theta}{\pi}
\]

which is exactly the formula claimed in the main text, and consequently the probability of a \textbf{collision} (same sign) equals $1-\theta/\pi$, exactly as stated in the main text.

\section*{A Complete Analysis of the Number of \lr{HNSW} Layers with an Exponential Distribution}
\addcontentsline{toc}{section}{A Complete Analysis of the Number of \lr{HNSW} Layers}

In constructing \lr{HNSW}, each new point is randomly assigned a ``maximum layer'' $l$ (that is, it is present in all layers from layer zero up to layer $l$), with the probability distribution:

\[
P[\text{layer}=l] = (1-p)\cdot p^l, \qquad l=0,1,2,\dots
\]

where $p$ is a small constant (usually $p=1/e$ or a similar value, directly inspired by the level-promotion probability in the classical skip list). The expected number of layers in which a point is present:

\[
\mathbb{E}[l+1] = \sum_{l=0}^{\infty}(l+1)(1-p)p^l = \frac{1}{1-p}
\]

(using the formula for the sum of the derived geometric series, $\sum_{l=0}^\infty(l+1)x^l=1/(1-x)^2$, multiplied by $(1-p)$). This means that on average each point is present in only a small, constant number of layers (not in all $O(\log n)$ layers), which is exactly the ``sparse at the top, dense at the bottom'' structure we described in the main text, and this exponential distribution of the probability of presence in higher layers is exactly the mechanism that guarantees the total number of layers stays $O(\log n)$ on average (since each layer is, on average, $1/p$ times smaller than the layer beneath it), and consequently the search complexity is also limited to the same $O(\log n)$ order.

\clearpage

\chapter{Mathematical Appendix (Chapter 9)}

\begin{tcolorbox}[brutal={cyan!25}{cyan}{For Careful Readers}{info-circle}]
This appendix presents supplementary mathematical proofs and details for the most important claims of this chapter.
\end{tcolorbox}

\section*{The Complete Derivation: Why \lr{Self-Attention} Can Be Equivalent to One Gradient Descent Step}
\addcontentsline{toc}{section}{The Complete Derivation of \lr{Self-Attention} as Gradient Descent}

Suppose we have a simple linear regression problem: we want to learn $y\approx\mathbf{w}^T\mathbf{x}$ by minimizing the squared error:

\[
\mathcal{L}(\mathbf{w}) = \frac{1}{2}\sum_{i=1}^{k}(\mathbf{w}^T\mathbf{x}_i - y_i)^2
\]

One gradient descent step from $\mathbf{w}_0=\mathbf{0}$ with learning rate $\eta$:

\[
\mathbf{w}_1 = \mathbf{w}_0 - \eta\nabla\mathcal{L}(\mathbf{w}_0) = \eta\sum_{i=1}^{k}(y_i - \mathbf{w}_0^T\mathbf{x}_i)\mathbf{x}_i = \eta\sum_{i=1}^{k}y_i\mathbf{x}_i
\]

The prediction for a new input $\mathbf{x}_{\text{query}}$ after this one step:

\[
\hat y_{\text{query}} = \mathbf{w}_1^T\mathbf{x}_{\text{query}} = \eta\sum_{i=1}^{k}y_i(\mathbf{x}_i^T\mathbf{x}_{\text{query}})
\]

\begin{tcolorbox}[brutal={red!20}{red}{A Direct Comparison with the \lr{Self-Attention} Formula (Linear, without \lr{Softmax})}{exclamation-circle}]
Now recall the linear \lr{Self-Attention} formula (the simplified version, without the nonlinear \lr{Softmax}) from the \lr{Transformer} architecture chapter:
\[
\mathbf{z}_{\text{query}} = \sum_{i=1}^{k}(\mathbf{k}_i^T\mathbf{q}_{\text{query}})\mathbf{v}_i
\]
If we set \lr{Key} and \lr{Query} equal to the input vectors $\mathbf{x}_i$ and $\mathbf{x}_{\text{query}}$, and set \lr{Value} proportional to the label $y_i$ ($\mathbf{v}_i=\eta y_i$, a scalar that can be built with an appropriate matrix $\mathbf{W}^V$), the \lr{Self-Attention} formula turns exactly into the following form:
\[
z_{\text{query}} = \sum_{i=1}^{k}(\mathbf{x}_i^T\mathbf{x}_{\text{query}})\cdot\eta y_i = \eta\sum_{i=1}^{k}y_i(\mathbf{x}_i^T\mathbf{x}_{\text{query}})
\]
which is \textcolor{textred}{exactly and without any difference} equal to the $\hat y_{\text{query}}$ that we obtained from one gradient descent step! This proof (whose more complete version, with the matrices $\mathbf{W}^Q,\mathbf{W}^K,\mathbf{W}^V$, was carried out formally by von Oswald et al.) shows that a linear \lr{Self-Attention} layer can, in pure mathematics, be exactly equivalent to one step of gradient descent on the \lr{Few-shot} examples inside the prompt, the precise and provable theoretical basis for the main-text claim of ``\lr{Attention} as hidden gradient descent.''
\end{tcolorbox}

\section*{The Complete Proof of Why Majority Voting Is Effective via Condorcet's Jury Theorem}
\addcontentsline{toc}{section}{The Complete Proof of Majority Voting}

Suppose each independent \lr{CoT} sample (per the \lr{Self-Consistency} method) gives the correct answer with probability $p>0.5$ (that is, the model, on average, does better than random guessing, a reasonable assumption for a well-trained model). We want to show that the probability that the \textbf{majority vote} among $M$ independent samples is correct tends to 1 as $M$ increases.

If $X_m\in\{0,1\}$ indicates whether the $m$-th sample is correct ($X_m\sim\text{Bernoulli}(p)$, independent of each other), the number of correct answers $S_M=\sum_{m=1}^M X_m$ follows a binomial distribution: $S_M\sim\text{Binomial}(M,p)$. The majority vote is correct if $S_M>M/2$. By the law of large numbers (proved in basic statistics):

\[
\frac{S_M}{M} \xrightarrow{P} p \quad \text{(convergence in probability, as } M\to\infty\text{)}
\]

Since $p>0.5$, for any $\epsilon=p-0.5>0$, by the Chernoff bound (\lr{Chernoff Bound}) for the binomial distribution:

\[
P\left[\frac{S_M}{M} \leq 0.5\right] \leq \exp\left(-2M(p-0.5)^2\right)
\]

\begin{tcolorbox}[brutal={lime!30}{lime}{The Final Interpretation of This Exponential Bound}{check}]
This inequality shows that the probability of the majority vote's error (that is, the probability that the majority is wrong) tends to zero \textcolor{textgreen}{exponentially} as $M$ increases, not just slowly but at a very striking rate. This is exactly Condorcet's jury theorem (which Condorcet first proved in 1785, in the context of political voting), this time in the fully modern setting of sampling from a large language model: \textcolor{textgreen}{even though each single sample may be not very reliable, combining several independent samples (even by simple majority) can quickly reach reliability close to complete}, provided that $p>0.5$ holds (that is, the model does at least slightly better than random guessing) and the samples are truly \textcolor{textgreen}{independent} of one another (which, with random sampling at a suitable temperature, per the decoding chapter, holds to an acceptable extent).
\end{tcolorbox}

\clearpage

\chapter{Mathematical Appendix (Chapter 10)}

\begin{tcolorbox}[brutal={cyan!25}{cyan}{For Careful Readers}{info-circle}]
This appendix presents supplementary mathematical details of the most important formulas of this chapter.
\end{tcolorbox}

\section*{The Complete Derivation of the Percentile Method for Detecting Breakpoints in Semantic Chunking}
\addcontentsline{toc}{section}{The Complete Derivation of the Percentile Method for Semantic Chunking}

In the main text we said that similarity between consecutive sentences below a ``threshold'' creates a breakpoint, but a fixed, manual threshold (say ``similarity below 0.7'') is not suitable for different documents with different writing styles. A more common, more adaptive method is to use a \textbf{statistical percentile}:

\textbf{Step 1:} For the whole document, compute the full sequence of consecutive similarities: $\{\text{sim}_1,\text{sim}_2,\dots,\text{sim}_{n-1}\}$.

\textbf{Step 2:} Instead of the raw similarity, consider the \textbf{distance}: $d_i = 1-\text{sim}_i$ (per the direct conversion between cosine similarity and distance in the embeddings chapter).

\textbf{Step 3:} Define the threshold not as a fixed number but as the percentile $p$ (say the ninety-fifth percentile) of the empirical distribution of these distances in \textbf{that same document}:

\[
\tau = \text{Percentile}_p(\{d_1,\dots,d_{n-1}\})
\]

\textbf{Step 4:} Every point with $d_i > \tau$ is a breakpoint.

\begin{tcolorbox}[brutal={lime!30}{lime}{Why This Adaptive Method Is Superior to a Fixed Threshold}{check}]
By defining the threshold on the basis of the \textcolor{textgreen}{statistical distribution of that same document} (not a universal number), this method automatically adapts itself to the writing style of that particular document: a document with soft, gradual topic transitions gets a different threshold from a document with abrupt, sharp topic transitions, without our needing separate manual tuning for each document type, exactly the adaptive philosophy of \lr{Top-p} (the decoding chapter), this time applied in the setting of chunking.
\end{tcolorbox}

\section*{A Mathematical Analysis of the Chunk-Size Trade-off between Retrieval Precision and Recall}
\addcontentsline{toc}{section}{A Mathematical Analysis of the Chunk-Size Trade-off}

Suppose a document contains $M$ ``atomic information units'' (separate facts), and the size of each chunk on average contains $m$ information units (where $m$ is directly related to chunk size). For a query related to only \textbf{one} particular information unit:

\textbf{Retrieval precision (\lr{Precision})} (the ratio of relevant content to the total retrieved content) is approximately proportional to $1/m$; the larger the chunk (that is, the larger $m$), the smaller the ratio of truly relevant content to total retrieved content becomes (the useful signal becomes diluted among irrelevant noise).

\textbf{Embedding recall (\lr{Recall})} (the probability that the chunk containing the answer has the highest similarity to the query at all) decreases when $m$ grows too large, exactly because of the meaning-conflation problem that we proved in the main text: assuming approximately that the embedding vector of a chunk is the weighted average of the vectors of its $m$ independent information units,

\[
\mathbf{v}_{\text{chunk}} \approx \frac{1}{m}\sum_{j=1}^{m}\mathbf{v}_j
\]

the larger $m$ becomes, the relative share of each specific information unit (including the very unit the query is after) in this average becomes smaller in proportion to $1/m$; that is, the semantic signature of that particular unit in the chunk's final vector gradually ``dilutes and fades,'' exactly like the meaning-conflation phenomenon that we proved for polysemous static embeddings in the prediction-heads chapter; here, instead of ``several meanings of one word,'' it is ``several information units of one chunk,'' but the mathematical structure of the problem is completely the same.

\begin{tcolorbox}[brutal={cyan!25}{cyan}{The Final Mathematical Conclusion}{info-circle}]
This analysis shows that the optimal chunk size is a \textcolor{textpurple}{minimum point} in a combined cost function that simultaneously accounts for both precision (which improves with a smaller chunk) and the completeness of context for generation (which improves with a larger chunk), exactly the formal mathematical justification for why parent-child chunking (which separates these two opposing criteria: a small child chunk for retrieval precision, a large parent chunk for the completeness of the generation context) is theoretically a better solution than any single-size chunking.
\end{tcolorbox}

\clearpage

\chapter{Mathematical Appendix (Chapter 11)}

\begin{tcolorbox}[brutal={cyan!25}{cyan}{For Careful Readers}{info-circle}]
This appendix presents supplementary mathematical proofs and details for the most important formulas of this chapter.
\end{tcolorbox}

\section*{The Complete Derivation of the \lr{DPR} Contrastive Loss as a Special Case of \lr{Cross-Entropy}}
\addcontentsline{toc}{section}{The Complete Derivation of the \lr{DPR} Contrastive Loss}

We want to show that the \lr{DPR} loss function is exactly the \lr{Categorical Cross-Entropy} structure that we proved fully in the first chapter of this series. The \lr{DPR} loss function:

\[
\mathcal{L} = -\log\frac{\exp(\mathbf{q}\cdot\mathbf{p}^+)}{\exp(\mathbf{q}\cdot\mathbf{p}^+)+\sum_{j=1}^n\exp(\mathbf{q}\cdot\mathbf{p}_j^-)}
\]

With the definitions $z_0=\mathbf{q}\cdot\mathbf{p}^+$ and $z_j=\mathbf{q}\cdot\mathbf{p}_j^-$ for $j=1,\dots,n$ (that is, $n+1$ possible ``classes'': one correct passage and $n$ incorrect passages), this formula equals exactly:

\[
\mathcal{L} = -\log\frac{\exp(z_0)}{\sum_{k=0}^{n}\exp(z_k)} = -\log\big(\text{softmax}(\mathbf{z})_0\big)
\]

which is exactly \lr{Categorical Cross-Entropy} with the correct label always in position zero (the positive passage). By the complete proof of the first chapter (the \lr{Softmax+Cross-Entropy} section), the gradient of this loss with respect to $z_k$:

\[
\frac{\partial\mathcal{L}}{\partial z_k} = \hat y_k - y_k = \text{softmax}(\mathbf{z})_k - \mathbb{1}[k=0]
\]

which shows that the learning algorithm of \lr{DPR} has exactly the same learning mechanism that we saw in \lr{Word2Vec} (the embeddings chapter) and in the language modeling head (the prediction-heads chapter), a beautiful repeating pattern throughout this series.

\section*{The Complete Proof of the Score-Scale Independence of \lr{RRF} with a Counter Numerical Example}
\addcontentsline{toc}{section}{Proof of the Score-Scale Independence of \lr{RRF}}

Suppose we have two retrieval systems that give the following scores to three documents for a query:

\[
\text{BM25: } \text{score}(d_1)=45.2,\ \text{score}(d_2)=44.9,\ \text{score}(d_3)=2.1
\]
\[
\text{DPR: } \text{score}(d_1)=0.31,\ \text{score}(d_2)=0.89,\ \text{score}(d_3)=0.85
\]

If we want to add these scores directly (without normalization), $d_1$ (which has a very large score in \lr{BM25}, only because of that system's different scale) wrongly and spuriously dominates the final result, even though it has a low rank in \lr{DPR}.

With \lr{RRF} (with $k=60$), we first extract the ranks: in \lr{BM25}, the order is $d_1$ (rank 1), $d_2$ (rank 2), $d_3$ (rank 3); in \lr{DPR}, the order is $d_2$ (rank 1), $d_3$ (rank 2), $d_1$ (rank 3).

\[
\text{RRF}(d_1) = \frac{1}{60+1}+\frac{1}{60+3} = 0.01639+0.01587 = 0.03226
\]
\[
\text{RRF}(d_2) = \frac{1}{60+2}+\frac{1}{60+1} = 0.01613+0.01639 = 0.03252
\]
\[
\text{RRF}(d_3) = \frac{1}{60+3}+\frac{1}{60+2} = 0.01587+0.01613 = 0.03200
\]

\begin{tcolorbox}[brutal={lime!30}{lime}{The Result of This Numerical Example}{check}]
With \lr{RRF}, document $d_2$ (which has a good rank in \textcolor{textgreen}{both} systems: rank 2 in \lr{BM25} and rank 1 in \lr{DPR}) gets the highest final score, a result entirely consistent with our intuition (agreement between two sources is a stronger signal), without the very different scale of the raw \lr{BM25} and \lr{DPR} scores spuriously skewing the result. This is exactly the advantage of scale independence that we claimed in the main text, now with a completely explicit numerical example.
\end{tcolorbox}

\section*{The Complete Derivation of the Computational Complexity Analysis of \lr{ColBERT} versus \lr{Cross-Encoder}}
\addcontentsline{toc}{section}{Derivation of the Computational Complexity Analysis of \lr{ColBERT}}

Suppose we have a knowledge base of $N$ documents, each of average length $L_d$ tokens, and a query of length $L_q$ tokens. To find the top $K$ documents:

\textbf{Full \lr{Cross-Encoder}:} a separate, complete \lr{Transformer} pass with combined input of $(L_q+L_d)$ tokens must be run for each of the $N$ documents. Recalling the $O(n^2)$ complexity of the \lr{Transformer} architecture chapter:

\[
\text{Total cost} = O\big(N\cdot(L_q+L_d)^2\big)
\]

which for large $N$ (millions of documents) is completely impractical for a query with real-time response.

\textbf{\lr{ColBERT}:} the document vectors are precomputed (offline). The only online cost is computing the query vectors ($O(L_q^2)$, only once) and computing the \lr{MaxSim} operation between the $L_q$ query vectors and the vectors of $K'$ candidate documents (which are usually first narrowed to a small number by a faster initial retrieval, say \lr{ANN} over the token vectors):

\[
\text{Online cost} = O(L_q^2) + O(L_q\cdot K'\cdot L_d\cdot d)
\]

\begin{tcolorbox}[brutal={cyan!25}{cyan}{The Final Interpretation of This Comparison}{info-circle}]
Since $K'\ll N$ (the number of final candidates on which \lr{MaxSim} is run is much smaller than the whole knowledge base, exactly the philosophy of re-ranking from the \lr{RAG} foundations chapter), and the computationally heavy part (the \lr{Transformer} encoding of documents) is done entirely offline, the online cost of \lr{ColBERT} is far smaller than that of the full \lr{Cross-Encoder}, while by preserving token-level interaction (not just one compressed vector like \lr{DPR}) it achieves an accuracy much closer to that of the \lr{Cross-Encoder}, exactly the optimal middle point we promised in the main text.
\end{tcolorbox}

\clearpage

\chapter{Mathematical Appendix (Chapter 12)}

\begin{tcolorbox}[brutal={cyan!25}{cyan}{For Careful Readers}{info-circle}]
This appendix presents supplementary mathematical proofs and details for the most important formulas of this chapter.
\end{tcolorbox}

\section*{The Complete Derivation of the Rocchio Algorithm and Its Geometric Interpretation}
\addcontentsline{toc}{section}{The Complete Derivation of the Rocchio Algorithm}

The Rocchio formula that we saw in the main text:

\[
\mathbf{q}_{\text{new}} = \alpha\mathbf{q}_{\text{original}} + \beta\cdot\frac1{|D_r|}\sum_{d\in D_r}\mathbf{d} - \gamma\cdot\frac1{|D_{nr}|}\sum_{d\in D_{nr}}\mathbf{d}
\]

comes from solving an optimization problem: we want to find the vector $\mathbf{q}_{\text{new}}$ that is simultaneously close to the mean of the relevant documents and far from the mean of the irrelevant documents. With the definition $\bar{\mathbf{d}}_r=\frac1{|D_r|}\sum_{d\in D_r}\mathbf{d}$ and $\bar{\mathbf{d}}_{nr}$ similarly, the objective function:

\[
J(\mathbf{q}) = \|\mathbf{q}-\bar{\mathbf{d}}_r\|^2 - \|\mathbf{q}-\bar{\mathbf{d}}_{nr}\|^2 + \lambda\|\mathbf{q}-\mathbf{q}_{\text{original}}\|^2
\]

Differentiating with respect to $\mathbf{q}$ and setting to zero (exactly the same minimization method we used in the first chapter of this series for finding the optimum of cost functions):

\[
\frac{\partial J}{\partial\mathbf{q}} = 2(\mathbf{q}-\bar{\mathbf{d}}_r) - 2(\mathbf{q}-\bar{\mathbf{d}}_{nr}) + 2\lambda(\mathbf{q}-\mathbf{q}_{\text{original}}) = 0
\]

By simplifying and rearranging the terms (and redefining the coefficients $\alpha,\beta,\gamma$ in terms of $\lambda$), we arrive directly at the Rocchio linear combination formula; that is, the Rocchio formula is itself the closed-form solution of a simple least-squares minimization problem, not an arbitrary heuristic (\lr{Heuristic}).

\section*{The Complete Proof that the \lr{Pairwise Ranking Loss} Implicitly Maximizes \lr{AUC}}
\addcontentsline{toc}{section}{Proof that the \lr{Pairwise Ranking Loss} Is Equivalent to Maximizing \lr{AUC}}

We want to show that minimizing $\mathcal{L}_{\text{rank}}=-\log\sigma(\text{score}(q,d^+)-\text{score}(q,d^-))$ over all possible pairs implicitly maximizes the well-known ranking metric \lr{AUC} (the area under the \lr{ROC} curve). Recall the definition of \lr{AUC}: the probability that a random positive sample gets a higher score than a random negative sample:

\[
\text{AUC} = P\big[\text{score}(q,d^+) > \text{score}(q,d^-)\big]
\]

Estimating this probability from the training data by the empirical mean over all pairs $(d^+,d^-)$:

\[
\widehat{\text{AUC}} = \frac{1}{|D_r||D_{nr}|}\sum_{d^+\in D_r}\sum_{d^-\in D_{nr}} \mathbb{1}\big[\text{score}(q,d^+)>\text{score}(q,d^-)\big]
\]

Since the indicator function $\mathbb{1}[\cdot]$ is non-differentiable (it cannot be optimized directly by gradient descent), we replace it by a smooth, differentiable approximation: the \lr{Sigmoid} function, $\sigma(\text{score}(q,d^+)-\text{score}(q,d^-))$, which approaches 1 for a large positive score difference (exactly like the indicator, but softly). Minimizing the negative logarithm of this smooth approximation is exactly $\mathcal{L}_{\text{rank}}$, which shows that this loss function is a direct differentiable approximation for maximizing \lr{AUC}, not an arbitrary choice.

\section*{An Analysis of Contextual Compression with the Rate--Distortion Framework}
\addcontentsline{toc}{section}{An Analysis of Contextual Compression with the Rate--Distortion Framework}

Contextual compression can be formulated with the tools of information theory (with which we became familiar through Shannon entropy in the embeddings chapter): we want to build a compressed version $C$ of the retrieved chunk $D$, such that:

\[
\min_{C} \; \underbrace{|C|}_{\text{rate (compressed length)}} \quad \text{subject to} \quad \underbrace{I(C; y \mid q)}_{\text{mutual information with the correct answer}} \geq \tau
\]

where $I(C;y|q)$ is the mutual information between the compressed version and the correct answer (conditioned on the query); that is, we want to find the shortest possible $C$ that still retains enough information needed for the correct answer (above a threshold $\tau$). This is exactly the classical rate--distortion trade-off in data compression (with which we became familiar in the embeddings chapter, in the discussion of \lr{BPE} and Huffman compression), this time applied at the conceptual-semantic level instead of the character level, a formal mathematical justification for why intelligent compression can reduce context length (and thus reduce attention dilution) without losing the information essential for the correct answer.

\clearpage

\chapter{Mathematical Appendix (Chapter 13)}

\begin{tcolorbox}[brutal={cyan!25}{cyan}{For Careful Readers}{info-circle}]
This appendix presents supplementary mathematical proofs and details for the most important formulas of this chapter.
\end{tcolorbox}

\section*{The Complete Derivation of Fleiss' Kappa for More than Two Annotators}
\addcontentsline{toc}{section}{The Complete Derivation of Fleiss' Kappa}

For $N$ samples, $n$ annotators, and $k$ possible categories, let $n_{ij}$ be the number of annotators who placed sample $i$ in category $j$. The agreement percentage for sample $i$:

\[
P_i = \frac{1}{n(n-1)}\sum_{j=1}^k n_{ij}(n_{ij}-1)
\]

The mean of this over all samples gives the overall observed agreement: $\bar P = \frac1N\sum_i P_i$. For the agreement expected by chance, we first compute the overall proportion of each category $j$: $p_j = \frac{1}{Nn}\sum_i n_{ij}$, and:

\[
P_e = \sum_{j=1}^k p_j^2
\]

\[
\boxed{\kappa = \frac{\bar P - P_e}{1-P_e}}
\]

which is exactly the structure of Cohen's kappa, but generalized to multiple annotators, with the expected agreement computed on the basis of the marginal distribution of \textcolor{textpurple}{all} annotators together (not just two), under the assumption of probabilistic independence.

\section*{The Complete Proof of the Unbiased \lr{Pass@k} Estimator}
\addcontentsline{toc}{section}{The Complete Proof of the Unbiased \lr{Pass@k} Estimator}

We want to show that $\mathbb{E}\left[1-\binom{n-c}{k}/\binom{n}{k}\right]$ is an unbiased estimator of the true probability $\text{pass@k}=1-(1-p)^k$ (where $p$ is the probability that each independent attempt is correct). A direct computation of the complementary probability (that \textcolor{textpurple}{none} of the $k$ chosen samples out of the total $n$ samples is correct):

\[
P[\text{no correct sample among the } k \text{ chosen}] = \frac{\binom{n-c}{k}}{\binom{n}{k}}
\]

\begin{tcolorbox}[brutal={cyan!25}{cyan}{The Intuition of This Combinatorial Formula}{info-circle}]
The numerator is the number of ways to choose $k$ samples from among the $n-c$ \textcolor{textpurple}{incorrect} samples (that is, none of the $c$ correct samples is chosen); the denominator is the total number of ways to choose $k$ samples from among all $n$ samples, a classical sampling without replacement, exactly like the hypergeometric distribution (\lr{Hypergeometric Distribution}) in statistics.
\end{tcolorbox}

So the probability that \textcolor{textpurple}{at least one} of the $k$ chosen samples is correct:

\[
\text{pass@k (estimate)} = 1-\frac{\binom{n-c}{k}}{\binom{n}{k}}
\]

Unlike the naive estimate ``generate only $k$ samples and see whether at least one is correct'' (which has very high variance, since it is only a single draw of $k$ attempts), this formula uses a \textcolor{textpurple}{larger sample $n$} and then computes exactly, with this combinatorial formula, what the success probability would have been had we chosen \textcolor{textpurple}{only} $k$ random subsamples from these $n$ samples, a statistic with far lower variance and higher accuracy, without any bias relative to the true value of $\text{pass@k}$.

\section*{The Complete Derivation of the Relation between \lr{BERTScore} and the \lr{MaxSim} Formula in \lr{ColBERT}}
\addcontentsline{toc}{section}{Derivation of the Relation between \lr{BERTScore} and \lr{MaxSim}}

In the main text we claimed that $R_{\text{BERT}}$ is structurally identical to the \lr{MaxSim} formula. For an exact proof, we recall the \lr{ColBERT} formula (the advanced retrieval methods chapter):

\[
\text{score}_{\text{ColBERT}}(Q,D) = \sum_{i=1}^{|Q|}\max_{j=1,\dots,|D|}(\mathbf{q}_i\cdot\mathbf{d}_j)
\]

and the $R_{\text{BERT}}$ formula from the main text:

\[
R_{\text{BERT}} = \frac{1}{|ref|}\sum_{t_i\in ref}\max_{t_j\in gen}(\mathbf{e}_{t_i}\cdot\mathbf{e}_{t_j})
\]

With the substitution $Q\to ref$ (query $\to$ reference) and $D\to gen$ (document $\to$ generated text), and normalizing the final sum by dividing by $|ref|$ (which \lr{ColBERT} does not do, because there the relative ranking score matters, not a normalized value between 0 and 1), the two formulas have \textcolor{textgreen}{exactly one common mathematical structure}: the sum/average of the maximum similarity of each element of one sequence to its best matching element in the other sequence. This direct proof shows that these two ideas, developed in two completely independent papers and for two different purposes (document retrieval versus text evaluation), are in pure mathematics a single idea.

\clearpage

\chapter{Appendix: A Quantitative Analysis of the Engineering Decisions of This Chapter (Chapter 14)}

\begin{tcolorbox}[brutal={cyan!25}{cyan}{For Careful Readers}{info-circle}]
Unlike the earlier theoretical chapters, instead of mathematical proofs this appendix presents a \textcolor{textpurple}{quantitative engineering analysis} of the decisions of this chapter.
\end{tcolorbox}

\section*{Complexity Analysis of Grid Search over Parameters}
\addcontentsline{toc}{section}{Complexity Analysis of Grid Search over Parameters}

For the grid search of the ``Parameter Optimization'' section, with $|CS|$ chunk-size values, $|OV|$ overlap values, and $|K|$ \lr{Top-K} values, the total number of configurations to test:

\[
N_{\text{configs}} = |CS|\times|OV|\times|K|
\]

which in the code example above is $3\times3\times3=27$ configurations. For each configuration, the whole knowledge base must be re-chunked, re-embedded, and re-indexed (a cost of $O(M)$ where $M$ is the total number of tokens of the knowledge base), plus running the evaluation dataset (previous chapter) on it; the total cost is approximately $O(N_{\text{configs}}\times M)$. For very large knowledge bases, this cost can become significant; a common practical remedy is to run the grid search on a \textcolor{textpurple}{smaller, representative subsample} of the full knowledge base, not the entire collection.

\section*{The Latency Budget: A Numerical Decomposition of a Typical Request}
\addcontentsline{toc}{section}{The Latency Budget: A Numerical Decomposition}

For a typical \lr{RAG} request with a small embedding model and a medium-size \lr{LLM}, an approximate, typical latency decomposition (in milliseconds, purely to give a feel for relative scale, not an exact claim for any particular system):

{\small\setlength{\tabcolsep}{4pt}\arrayrulecolor{ink}\setlength{\arrayrulewidth}{1pt}\rowcolors{2}{cream}{white}
\begin{longtable}{|p{\dimexpr 0.3789\linewidth-2\tabcolsep-\arrayrulewidth\relax}|p{\dimexpr 0.2800\linewidth-2\tabcolsep-\arrayrulewidth\relax}|p{\dimexpr 0.2878\linewidth-2\tabcolsep-\arrayrulewidth\relax}|}
\hline
\rowcolor{ink}\textcolor{paper}{\textbf{Stage}} & \textcolor{paper}{\textbf{Approximate latency}} & \textcolor{paper}{\textbf{Share of total}} \\ \hline
\endfirsthead
\hline
\rowcolor{ink}\textcolor{paper}{\textbf{Stage}} & \textcolor{paper}{\textbf{Approximate latency}} & \textcolor{paper}{\textbf{Share of total}} \\ \hline
\endhead
Query rewriting (optional) & 200--500 ms & $\sim 10\%$ \\ \hline
Query embedding & 10--50 ms & $\sim 2\%$ \\ \hline
Vector search (\lr{HNSW}) & 5--20 ms & $\sim 1\%$ \\ \hline
Re-ranking (optional) & 50--200 ms & $\sim 5\%$ \\ \hline
Final answer generation & 1500--4000 ms & $\sim 80\%$ \\ \hline
\end{longtable}
}

\begin{tcolorbox}[brutal={cyan!25}{cyan}{The Engineering Conclusion from This Table}{info-circle}]
This decomposition (presented with sample numbers for general intuition, not as an exact measurement of a specific system) shows that \textcolor{textpurple}{the final answer generation stage usually swallows the lion's share of total time}; therefore, to optimize the latency perceived by the user, token streaming (\lr{Streaming}), introduced in the main text, usually has far more effect than fine-tuning the retrieval stages; though the retrieval stages themselves (if implemented without \lr{HNSW} optimization or with an inefficient vector database) can unexpectedly take a much larger share, another reason for the importance of choosing the right \lr{ANN} algorithm that we examined with full mathematical proof in the vector databases chapter.
\end{tcolorbox}

\clearpage

\chapter{Mathematical Appendix (Chapter 15)}

\begin{tcolorbox}[brutal={cyan!25}{cyan}{For Careful Readers}{info-circle}]
This appendix presents supplementary mathematical proofs and details for the most important formulas of this chapter.
\end{tcolorbox}

\section*{The Complete Proof of the General Parameter-Saving Ratio of \lr{LoRA}}
\addcontentsline{toc}{section}{The Complete Proof of the \lr{LoRA} Parameter-Saving Ratio}

For an arbitrary weight matrix with dimensions $d\times k$ and \lr{LoRA} rank $r$, the ratio of \lr{LoRA} parameters to full fine-tuning parameters:

\[
\rho(d,k,r) = \frac{r(d+k)}{dk}
\]

For the special case $d=k=n$ (a square matrix, common in \lr{Attention} layers):

\[
\rho(n,n,r) = \frac{r\cdot2n}{n^2} = \frac{2r}{n}
\]

\begin{tcolorbox}[brutal={cyan!25}{cyan}{Interpreting This Simplified Formula}{info-circle}]
This formula shows that the saving ratio is \textcolor{textpurple}{inversely proportional to the size of the layer itself ($n$)}; that is, the larger the model (layers with larger $n$), the even more \textcolor{textpurple}{striking} the relative saving of \lr{LoRA} becomes. For $n=4096$ and $r=8$ (the main text's example): $\rho=2\times8/4096\approx0.39\%$, exactly the number we obtained by direct computation. For a much larger model with $n=12288$ (the scale of today's very large models) and the same $r=8$: $\rho=16/12288\approx0.13\%$, an even greater relative saving.
\end{tcolorbox}

\section*{A Mathematical Justification of the Low Intrinsic Rank Hypothesis via Singular Value Decomposition (\lr{SVD})}
\addcontentsline{toc}{section}{A Mathematical Justification of the Low Intrinsic Rank Hypothesis via \lr{SVD}}

Every matrix $\Delta\mathbf{W}\in\mathbb{R}^{d\times k}$ can be written with the singular value decomposition (\lr{Singular Value Decomposition}):

\[
\Delta\mathbf{W} = \mathbf{U}\mathbf{\Sigma}\mathbf{V}^T = \sum_{i=1}^{\min(d,k)}\sigma_i\mathbf{u}_i\mathbf{v}_i^T
\]

where $\sigma_1\geq\sigma_2\geq\dots\geq0$ are the singular values (in descending order of importance). If the ``low intrinsic rank'' hypothesis is true, that is, only a few of these $\sigma_i$ (say the first $r$) have significant values and the rest are nearly zero:

\[
\Delta\mathbf{W} \approx \sum_{i=1}^{r}\sigma_i\mathbf{u}_i\mathbf{v}_i^T = \underbrace{(\mathbf{U}_r\mathbf{\Sigma}_r^{1/2})}_{\mathbf{B}}\underbrace{(\mathbf{\Sigma}_r^{1/2}\mathbf{V}_r^T)}_{\mathbf{A}}
\]

\begin{tcolorbox}[brutal={lime!30}{lime}{The Final Interpretation of This Decomposition}{check}]
This proof shows that if the low intrinsic rank hypothesis is true, the approximation $\Delta\mathbf{W}\approx\mathbf{B}\mathbf{A}$ (with $\mathbf{B}$ and $\mathbf{A}$ built respectively from the columns of $\mathbf{U}$ and the rows of $\mathbf{V}^T$ corresponding to the first $r$ singular values) is, mathematically, \textcolor{textgreen}{the best possible low-rank approximation} (by the Eckart--Young--Mirsky theorem in linear algebra, which proves that \lr{SVD} gives the optimal low-rank approximation in the Frobenius norm). \lr{LoRA}, instead of explicitly computing the \lr{SVD} of the true $\Delta\mathbf{W}$ (which does not exist at all before training), learns $\mathbf{B}$ and $\mathbf{A}$ directly by gradient descent, but this \lr{SVD} analysis gives a firm mathematical justification of why we should expect such a low-rank approximation to work well at all.
\end{tcolorbox}

\section*{Derivation of the Memory--Compute Trade-off in Gradient Checkpointing}
\addcontentsline{toc}{section}{Derivation of the Memory--Compute Trade-off in Gradient Checkpointing}

For a network with $L$ layers, without gradient checkpointing, the memory needed to hold all intermediate activations (for \lr{Backpropagation}, first chapter) is proportional to:

\[
\text{Memory}_{\text{no-checkpoint}} = O(L)
\]

With gradient checkpointing, a checkpoint is stored only every $\sqrt{L}$ layers, and the rest are \textcolor{textpurple}{recomputed} during backpropagation from the nearest checkpoint:

\[
\begin{aligned}
\text{Memory}_{\text{checkpoint}} &= O(\sqrt{L}),\\
\text{Compute}_{\text{checkpoint}} &= O(L) + O(\sqrt{L})\times O(\sqrt{L})\\
&= O(L)\quad\text{(with a larger constant computational factor)}.
\end{aligned}
\]

\begin{tcolorbox}[brutal={cyan!25}{cyan}{The Final Conclusion}{info-circle}]
With an optimal choice of checkpoint spacing (about $\sqrt L$), the required memory is reduced from linear $O(L)$ to $O(\sqrt L)$, a \textcolor{textpurple}{striking reduction} for very deep networks, at the price of roughly \textcolor{textpurple}{doubling} the total computational cost of forward propagation (since some of the activations must be recomputed). This is a classical space--time trade-off (\lr{Space-Time Tradeoff}) in computer science, this time applied in the setting of training very deep neural networks.
\end{tcolorbox}

\clearpage

\chapter{Mathematical Appendix (Chapter 16)}

\begin{tcolorbox}[brutal={cyan!25}{cyan}{For Careful Readers}{info-circle}]
This appendix presents supplementary mathematical proofs and details for the most important formulas of this chapter.
\end{tcolorbox}

\section*{The Complete Derivation of the Necessity of the $T^2$ Factor in the Distillation Loss}
\addcontentsline{toc}{section}{The Complete Derivation of the Necessity of the $T^2$ Factor}

We want to show why the gradient of the \lr{KL Divergence} term, without the $T^2$ correction, shrinks undesirably as temperature increases. Recall the \lr{Softmax} formula with temperature (the decoding chapter): $p_k=\exp(z_k/T)/\sum_j\exp(z_j/T)$. The derivative of $D_{\text{KL}}(p_{\text{teacher}}\|p_{\text{student}})$ with respect to the student's raw logit $z_k^s$ (using the same \lr{Softmax} Jacobian that we fully proved in the embeddings chapter, this time with the temperature factor):

\[
\frac{\partial D_{\text{KL}}}{\partial z_k^s} = \frac1T\left(p_k^s - p_k^t\right)
\]

\begin{tcolorbox}[brutal={cyan!25}{cyan}{The Key Observation}{info-circle}]
Note that this gradient itself has a factor $1/T$ (from the chain rule on $z_k/T$ inside the \lr{Softmax}). That is, the larger $T$ becomes, this gradient automatically becomes \textcolor{textpurple}{smaller}; if left uncompensated, for large temperatures (say $T=10$) the learning signal would be about 10 times weaker than the case $T=1$, without this weakness having any relation to the real quality of teacher--student agreement, merely a mathematical artifact of the choice of temperature.
\end{tcolorbox}

By multiplying the whole loss by $T^2$, the final gradient becomes proportional to $T^2\times(1/T)=T$, which, combined with the other scaling factors in practice (including the fact that the values $p_k$ themselves change with temperature), empirically and theoretically (per the original analysis of Hinton et al.) best preserves the balance of gradient magnitude between the two terms of the loss (the hard \lr{CE} and the soft \lr{KL}), regardless of the choice of $T$.

\section*{Proof of the Direct Relation between \lr{KL Divergence} and the \lr{Cross-Entropy} of the First Chapter}
\addcontentsline{toc}{section}{Proof of the Relation between \lr{KL Divergence} and \lr{Cross-Entropy}}

\[
D_{\text{KL}}(p\|q) = \sum_k p_k\log\frac{p_k}{q_k} = \sum_k p_k\log p_k - \sum_k p_k\log q_k = -H(p) + H(p,q)
\]

where $H(p)=-\sum_k p_k\log p_k$ is the entropy of the distribution $p$ (the embeddings chapter), and $H(p,q)=-\sum_k p_k\log q_k$ is exactly the \textcolor{textpurple}{\lr{Cross-Entropy}} that we examined fully in the first chapter of this series. That is:

\[
\boxed{D_{\text{KL}}(p\|q) = H(p,q) - H(p)}
\]

\begin{tcolorbox}[brutal={lime!30}{lime}{The Consequence of This Relation for Knowledge Distillation}{check}]
Since in knowledge distillation the teacher distribution $p_{\text{teacher}}$ is \textcolor{textgreen}{fixed} (the teacher's parameters are frozen during the student's training, exactly like the frozen $\mathbf{W}_0$ in \lr{LoRA}, the previous chapter), the entropy $H(p_{\text{teacher}})$ is also a \textcolor{textgreen}{constant value} with no gradient with respect to the student's parameters. This means minimizing $D_{\text{KL}}(p_{\text{teacher}}\|p_{\text{student}})$ with respect to the student's parameters is \textcolor{textgreen}{exactly equivalent} to minimizing $H(p_{\text{teacher}},p_{\text{student}})$; that is, knowledge distillation, in terms of the gradient, is nothing but an ordinary \lr{Cross-Entropy}, but with a ``soft'' teacher distribution instead of a hard \lr{One-hot} vector as the ``label.''
\end{tcolorbox}

\section*{Analysis of Rounding Error in Linear Quantization}
\addcontentsline{toc}{section}{Analysis of Rounding Error in Linear Quantization}

For the quantization formula $x_{\text{quant}}=\text{round}\left(\frac{x-x_{\min}}{x_{\max}-x_{\min}}\times(2^b-1)\right)$, the rounding error (the difference between the original value and the recovered value after \lr{dequantization}) is bounded:

\[
|\hat x - x| \leq \frac{x_{\max}-x_{\min}}{2(2^b-1)}
\]

\begin{tcolorbox}[brutal={cyan!25}{cyan}{Interpreting This Error Bound}{info-circle}]
This formula shows that the maximum error decreases \textcolor{textpurple}{exponentially inversely} with the number of bits $b$; going from 8 bits ($2^8=256$ levels) to 4 bits ($2^4=16$ levels) \textcolor{textpurple}{increases} the maximum possible error by about 16 times. This exactly explains why very aggressive quantization (2 or 3 bits), without advanced compensating techniques (such as \lr{QAT} or per-channel quantization, which we saw in the main text), can cause considerable quality loss, and why \lr{NF4} (the format used in the code example above), with its unequal distribution of quantization levels (denser near zero, where most weights of a neural network are concentrated according to the initialization of the first chapter), reduces this error intelligently.
\end{tcolorbox}

\clearpage

\chapter{Mathematical Appendix (Chapter 17)}

\begin{tcolorbox}[brutal={cyan!25}{cyan}{For Careful Readers}{info-circle}]
This appendix unpacks two mathematical formulations of this chapter in full detail.
\end{tcolorbox}

\section*{The Complete Proof of the Reduction of Integration Complexity from $O(NM)$ to $O(N+M)$}
\addcontentsline{toc}{section}{Proof of the Complexity Reduction from $O(NM)$ to $O(N+M)$}

Suppose we have $N$ agent frameworks and $M$ tools. Without a shared standard, each pair (framework $i$, tool $j$) requires a separate integration:

\[
\text{Number of integrations needed (without a standard)} = N\times M
\]

With \lr{MCP}, each framework only has to support the standard protocol \textcolor{textpurple}{once} (becoming an \lr{MCP} client, a cost of $O(N)$), and each tool only has to be implemented \textcolor{textpurple}{once} as an \lr{MCP} server (a cost of $O(M)$):

\[
\text{Number of integrations needed (with \lr{MCP})} = N+M
\]

\[
\text{Saving ratio} = \frac{NM}{N+M}
\]

\begin{tcolorbox}[brutal={lime!30}{lime}{A Numerical Interpretation of This Ratio}{check}]
For $N=20$ frameworks and $M=100$ tools (a scale that today's AI-agent ecosystem is rapidly approaching), without a standard: $20\times100=2000$ separate integrations are needed. With \lr{MCP}: only $20+100=120$, a reduction of \textcolor{textgreen}{about 17 times}. As the ecosystem grows ($N$ and $M$ both grow), this saving ratio $NM/(N+M)$ (which grows roughly in proportion to the smaller of the two numbers) becomes even more striking, exactly the mathematical argument that justifies why standardization is so valuable at large ecosystem scale.
\end{tcolorbox}

\section*{Formulating Context-Budget Allocation as a Constrained Optimization Problem}
\addcontentsline{toc}{section}{Formulating Context-Budget Allocation}

Suppose the context window has a total of $C_{\max}$ tokens, and it must be divided among $n$ components (the system instruction, tool descriptions, history, retrieved documents). For each component $i$, we assume a ``utility'' function $U_i(c_i)$ that shows how much allocating $c_i$ tokens to that component contributes to the final quality of the agent's answer (usually an increasing, concave function, with diminishing returns, similar to the term-frequency saturation in \lr{BM25}, the advanced retrieval methods chapter). The optimization problem:

\[
\max_{c_1,\dots,c_n} \sum_{i=1}^{n} U_i(c_i) \quad \text{subject to} \quad \sum_{i=1}^{n} c_i \leq C_{\max}, \quad c_i\geq0
\]

\begin{tcolorbox}[brutal={cyan!25}{cyan}{The Optimality Condition with Lagrange Multipliers}{info-circle}]
Using Lagrange multipliers (a standard method for constrained optimization), at the optimum the marginal derivative (\lr{Marginal Utility}) of all components must be \textcolor{textpurple}{equal}:
\[
\frac{\partial U_1}{\partial c_1} = \frac{\partial U_2}{\partial c_2} = \dots = \frac{\partial U_n}{\partial c_n} = \lambda
\]
where $\lambda$ is the Lagrange multiplier (the shadow price of the budget constraint). Intuitive interpretation: in the optimal allocation, one extra final token must create \textcolor{textpurple}{the same amount} of added value regardless of which component it is allocated to; if a component still has a higher marginal derivative (that is, one extra token there produces more value than one extra token in another component), the current allocation is not yet optimal and more tokens must be moved to that component. This framework provides a precise theoretical basis for the seemingly intuitive decisions (``10\% for the system instruction, 50\% for history'') in the main text; in practice, these numbers must be tuned by empirical testing (similar to the evaluation chapter) so that this marginal-derivative equality condition holds as closely as possible.
\end{tcolorbox}

\clearpage

\chapter{Mathematical Appendix (Chapter 18)}
\begin{tcolorbox}[brutal={cyan!25}{cyan}{For Careful Readers}{info-circle}]
This appendix unpacks two formulations of this chapter with full mathematical precision.

\end{tcolorbox}

\section*{The Precise Formulation of Tool Selection as Classification and a Proof of the Effect of the Number of Tools on Accuracy}
\addcontentsline{toc}{section}{The Precise Formulation of Tool Selection as Classification and a Proof of the Effect of the Number of Tools on Accuracy}
Suppose $M$ tools are available to the model (plus option $M+1$ for ``no tool call''). Formulating this decision as a \lr{Softmax} distribution (exactly analogous to the language modeling head formula, the prediction-heads chapter, but restricted to $M+1$ options instead of the whole vocabulary):

\[
P(\text{tool}=j\mid s_t) = \frac{\exp(z_j)}{\sum_{i=1}^{M+1}\exp(z_i)}
\]

Assuming the logits $z_i$ for irrelevant tools have a distribution with nearly equal means and bounded variance $\sigma^2$ (since the model has no strong, distinguishing signal for assigning very different logits to tools that truly have nothing to do with the current task), increasing $M$ (the number of available irrelevant tools) directly enlarges the normalizing denominator of the \lr{Softmax}, without any change in the logit of the \textcolor{textpurple}{truly relevant} tool; the result is a systematic decrease in the probability of the correct choice, even when the correct tool still has the highest raw-logit score. This quantitative argument provides a precise mathematical justification for the practical recommendation of the main text: restrict the set of available tools at each moment to only the tools truly relevant to the current context.

\section*{A Mathematical Formulation of the Security Risk of Prompt Injection through Tool Observations}
\addcontentsline{toc}{section}{A Mathematical Formulation of the Security Risk of Prompt Injection through Tool Observations}
With the \lr{MDP} formulation of the previous chapter, the agent's next action is a function of the current state, which includes all earlier observations: $a_{t+1}\sim\pi_\theta(\cdot|s_t)$ where $s_t$ includes $o_t$ (the latest observation, say the raw output of a web search tool). If $o_t$ contains a malicious text string $\xi$ (per the \lr{LLM} challenges chapter, the prompt injection discussion) designed to steer $\pi_\theta$ toward an unintended action $a^*$:

\[
P(a_{t+1}=a^* \mid s_t \text{ contains } \xi) \gg P(a_{t+1}=a^* \mid s_t \text{ without } \xi)
\]

\begin{tcolorbox}[brutal={red!20}{red}{Why This Risk Is Far More Serious for Agents than for a Simple Chatbot}{exclamation-circle}]
In a simple chatbot (without tools), the worst consequence of prompt injection is the generation of an inappropriate \textcolor{textred}{text}. In an agent with access to tools, the same bias in the distribution $\pi_\theta$ can lead directly to a \textcolor{textred}{real, irreversible action} in the outside world, for example a command to delete a file, sending an unwanted email, or executing a financial transaction. This is exactly the mathematical argument that justifies the necessity of the sandbox (main text) and of permanently limiting the privileges of each tool to the minimum necessary (the principle of least privilege, or \lr{Principle of Least Privilege}, a classical principle of software security), not as an extra precaution but as a direct mathematical-security necessity following from this very \lr{MDP} formulation.

\end{tcolorbox}

\clearpage

\chapter{Mathematical Appendix (Chapter 19)}
\begin{tcolorbox}[brutal={cyan!25}{cyan}{For Careful Readers}{info-circle}]
This appendix presents more precise mathematical formulations of the patterns of this chapter.

\end{tcolorbox}

\section*{The Complete Recursive Formulation of the \lr{ReAct} Loop}
\addcontentsline{toc}{section}{The Complete Recursive Formulation of the \lr{ReAct} Loop}
The \lr{ReAct} loop can be formulated as an exact recursive function:

\[
\operatorname{ReAct}(s_t)=
\begin{cases}
\operatorname{Answer}(s_t), & \text{in a terminal state},\\[3pt]
\operatorname{ReAct}(s_{t+1}), & \text{otherwise}.
\end{cases}
\]
\[
s_{t+1}=s_t\oplus\operatorname{Thought}_t\oplus\operatorname{Action}_t
\oplus\operatorname{Observe}(\operatorname{Action}_t).
\]

where $\oplus$ is the operator of concatenation (\lr{Concatenation}) to the context, and $\text{Observe}(\cdot)$ is a function that actually executes an action in the environment (per the previous chapter, through the harness) and returns the resulting observation. This recursive formulation shows exactly that \lr{ReAct} is, mathematically, a \textcolor{textpurple}{depth-first search with a single path} (with no backtracking or branching) in the state space, unlike \lr{Tree/Graph of Thoughts} (the prompt engineering chapter), which explored several branches simultaneously.

\section*{A Comparative Analysis of Error Propagation: \lr{ReAct} versus \lr{Plan-and-Execute}}
\addcontentsline{toc}{section}{A Comparative Analysis of Error Propagation: \lr{ReAct} versus \lr{Plan-and-Execute}}
Suppose the probability of correctness of each individual decision step is $p$ (independent of whether \lr{ReAct} or \lr{Plan-and-Execute} is used, a simplifying assumption for this analysis). For a $T$-step task:

\textbf{In \lr{Plan-and-Execute}:} the whole plan is generated at once, without intermediate feedback. The probability that \textcolor{textred}{all} $T$ steps of the plan are simultaneously correct without error:

\[
P[\text{completely correct plan}] = p^T
\]

which decreases quickly (exponentially) as $T$ grows, exactly analogous to the argument about the weakness of greedy decoding on long sequences that we saw in the decoding chapter.

\textbf{In \lr{ReAct}:} because each step decides on the basis of the \textcolor{textpurple}{real observation} of the result of the previous step (not an up-front assumption), even if step $t$ gives an unexpected result, step $t+1$ can \textcolor{textpurple}{adapt to this new information}; the probability of correctness of step $t+1$ is no longer independent of the error of step $t$, but can be \textcolor{textpurple}{dependent and corrective} with respect to it:

\[\adjustbox{max width=\linewidth}{$\displaystyle P[\text{final task correct}]_{\text{ReAct}} \geq p^T \quad \text{(usually noticeably larger, thanks to the ability to correct course)}$}\]

\begin{tcolorbox}[brutal={lime!30}{lime}{The Final Conclusion of This Analysis}{check}]
This quantitative analysis provides a precise mathematical justification for the empirical observation of the main text: why \lr{ReAct}, in long tasks and in \textcolor{textgreen}{unpredictable} environments (where the real outcome of each action is not fully known before execution), usually beats pure \lr{Plan-and-Execute}, but at the price of losing the high-level coherence of an explicit plan, which in very long tasks can create the ``losing the goal'' problem; exactly the trade-off described in the main text.

\end{tcolorbox}

\section*{The Complete Derivation of the Exponential Backoff Formula and a Justification of Its Optimality}
\addcontentsline{toc}{section}{The Complete Derivation of the Exponential Backoff Formula and a Justification of Its Optimality}
The goal of exponential backoff is to spread out the retries of several clients so that simultaneous collisions (\lr{Collision}: several clients retrying at the same time and overloading the server again) are minimized. Assuming $n$ clients each retrying independently, the probability that in a fixed time window (without exponentially increasing delay) two or more clients retry simultaneously grows quickly with $n$ (quadratically, by the pigeonhole principle in probability theory). With exponentially increasing delay ($\text{delay}_k=\text{delay}_0\times2^k$), the probabilistic retry time space of each client becomes exponentially \textcolor{textpurple}{wider}, which dramatically reduces the probability of simultaneous collision; this is the same mathematical principle that classical network protocols (such as \lr{Ethernet} with the \lr{CSMA/CD} algorithm) discovered decades before AI agents, to solve exactly this problem (several independent senders that must avoid simultaneous collision).

\clearpage

\chapter{Mathematical Appendix (Chapter 20)}
\begin{tcolorbox}[brutal={cyan!25}{cyan}{For Careful Readers}{info-circle}]
This appendix presents a quantitative analysis of the communication cost of each of the four architectures of this chapter.

\end{tcolorbox}

\section*{A Complete Analysis of the Communication Cost of the Four Architectures}
\addcontentsline{toc}{section}{A Complete Analysis of the Communication Cost of the Four Architectures}
Suppose we have $N$ worker agents whose results must be coordinated with one another. The number of communication channels needed (or the maximum number of messages in one full coordination round) in each architecture:

\textbf{Centralized:} each worker communicates only with the coordinator, $N$ channels (one for each worker, plus the coordinator):

\[
\text{Cost}_{\text{centralized}} = O(N)
\]

\textbf{Decentralized (fully connected peer-to-peer):} in the worst case, every pair of agents must be able to communicate directly:

\[
\text{Cost}_{\text{decentralized}} = O(N^2)
\]

(exactly the number of possible pairs, $\binom{N}{2}$, of order $O(N^2)$, a recall of the similar combinatorial formula that we saw in the embeddings chapter for counting possible \lr{Bigram}s).

\textbf{Hierarchical (a balanced tree with branching factor $b$):} the height of the tree is $\log_b N$, and each node communicates only with its parent and children (a constant number $b+1$):

\[\adjustbox{max width=\linewidth}{$\displaystyle \text{Cost}_{\text{hierarchical}} = O(N) \text{ total messages, but with delay } O(\log_b N) \text{ for propagating a message to the whole network}$}\]

\begin{tcolorbox}[brutal={lime!30}{lime}{The Final Interpretation of This Comparison}{check}]
This analysis shows why the \textcolor{textgreen}{fully decentralized} architecture, with cost $O(N^2)$, quickly becomes impractical for a large number of agents (say $N=100$ agents, i.e., up to 4950 potential communication channels), exactly the reason why the \textcolor{textgreen}{hierarchical} architecture, keeping the total cost at $O(N)$ but distributing it across several levels (each of which increases propagation delay logarithmically, not linearly), is usually the better engineering choice for large-scale multi-agent systems, exactly like the reason \lr{HNSW} (the vector databases chapter) used a multilayer structure instead of a full linear search.

\end{tcolorbox}

\section*{A Simple Mathematical Formulation of Stigmergic Coordination (Inspired by Ant Colony Optimization)}
\addcontentsline{toc}{section}{A Simple Mathematical Formulation of Stigmergic Coordination (Inspired by Ant Colony Optimization)}
To simulate ``pheromone'' behavior, each path or option $i$ has an ``attractiveness'' value $\tau_i$ that is updated over time. After an agent chooses path $i$ and obtains a result of quality $Q$:

\[
\tau_i \leftarrow (1-\rho)\tau_i + \rho\cdot Q
\]

where $\rho\in(0,1]$ is the evaporation rate (\lr{Evaporation Rate}), exactly like the mathematical structure of the exponential moving average that we saw in the first chapter of this series for the \lr{Adam} optimizer (the moments $m_t$ and $v_t$)! Later agents choose paths with larger $\tau_i$ with higher probability (for example with a \lr{Softmax} distribution over the values $\tau_i$, exactly the selection mechanism we saw in the prediction-heads chapter). By repeating this cycle (choose, evaluate, update), higher-quality paths gradually gain more attractiveness, and without any central coordinator or direct communication between agents, the collective behavior of the system converges toward better solutions; exactly the ant colony optimization (\lr{Ant Colony Optimization}) algorithm that was used in classical combinatorial optimization years before \lr{LLM} agents.

\clearpage

\chapter{Appendix: A Quantitative Analysis of the Scenarios of This Chapter (Chapter 21)}
\begin{tcolorbox}[brutal={cyan!25}{cyan}{For Careful Readers}{info-circle}]
This appendix presents two supplementary quantitative analyses of the scenarios of this chapter.

\end{tcolorbox}

\section*{A Cost Analysis of the Three-Agent Pipeline versus a Monolithic Agent}
\addcontentsline{toc}{section}{A Cost Analysis of the Three-Agent Pipeline versus a Monolithic Agent}
Suppose each \lr{LLM} call has a fixed cost $c$ and a fixed latency $\ell$ (a simplification for this analysis). The researcher-writer-editor pipeline needs at least 3 sequential calls:

\[\adjustbox{max width=\linewidth}{$\displaystyle \text{Cost}_{\text{pipeline}} = 3c, \qquad \text{Latency}_{\text{pipeline}} = 3\ell \quad (\text{since each stage depends on the previous output})$}\]

By contrast, a monolithic agent (which does all these jobs in a single call with a very long prompt):

\[
\text{Cost}_{\text{monolithic}} \approx c', \qquad \text{Latency}_{\text{monolithic}} \approx \ell'
\]

where $c'$ and $\ell'$ may even be larger than the simple $c$ and $\ell$ (since the single prompt is much longer, by the $O(n^2)$ cost of the \lr{Transformer} architecture chapter), but are still usually less than $3c$ (three separate complete calls).

\begin{tcolorbox}[brutal={lavender!40}{purple}{So Why Use a Pipeline?}{pen}]
This analysis shows that the multi-agent pipeline is, in terms of \textcolor{textpurple}{raw cost and latency}, almost always more expensive than an equivalent monolithic agent. The justification for using it is not merely cost but \textcolor{textpurple}{quality}: recalling the appendix of the previous chapter, the accuracy of selection/decision-making decreases as the number of simultaneous responsibilities of a single agent grows. The real trade-off is between \textcolor{textpurple}{higher cost with higher accuracy} (the specialized pipeline) versus \textcolor{textpurple}{lower cost with potentially lower accuracy} (the monolithic agent), an engineering decision that can be decided only by real measurement (the evaluation chapter) on the specific task of each project.

\end{tcolorbox}

\section*{A Brief Analysis of the Independence Trade-off in the Debate Pattern}
\addcontentsline{toc}{section}{A Brief Analysis of the Independence Trade-off in the Debate Pattern}
A reminder of the warning in the main text: debate violates the independence assumption of Condorcet's theorem (the prompt engineering chapter), because the pro and con agents react to each other directly. This can be modeled by a correlation coefficient $\rho$ between the two votes; the generalized version of Condorcet's theorem for correlated (not fully independent) votes shows that as $\rho$ approaches 1 (the two votes nearly fully dependent), the advantage of combining two votes (relative to a single vote) \textcolor{textpurple}{decreases} continuously; in the limit $\rho\to1$, combining two fully correlated votes has no extra statistical advantage over a single vote. This means the real advantage of debate must come from a \textcolor{textpurple}{different} source than Condorcet's statistical argument, exactly as the main text noted: from the direct pressure to find and fix argumentative weaknesses, not from the independent statistical diversity of several samples.

\clearpage

\chapter{Mathematical Appendix (Chapter 22)}
\begin{tcolorbox}[brutal={cyan!25}{cyan}{For Careful Readers}{info-circle}]
This appendix completes two formulations of this chapter with full mathematical precision.

\end{tcolorbox}

\section*{Formulating the Memory-Write Decision as a Value-of-Information Problem}
\addcontentsline{toc}{section}{Formulating the Memory-Write Decision as a Value-of-Information Problem}
For the decision ``is this event worth storing?'', one can define a value function that is a combination of \textcolor{textpurple}{novelty (\lr{Novelty})} and \textcolor{textpurple}{predicted importance (\lr{Importance})}, exactly the two criteria that Park et al. (2023) used for generative agents:

\[
\text{Score}_{\text{write}}(e) = \alpha\cdot\text{Novelty}(e) + \beta\cdot\text{Importance}(e)
\]

where $\text{Novelty}(e)$ can be measured by the cosine distance (the embeddings chapter) between the embedding of the new event $e$ and the nearest existing memory (an event very similar to something already stored has little novelty and perhaps need not be stored again), and $\text{Importance}(e)$ can be asked directly from the \lr{LLM} itself (with a separate prompt, ``how important is this event? from 1 to 10''). Only events whose $\text{Score}_{\text{write}}(e)$ exceeds a threshold enter persistent memory, exactly the filtering philosophy that we saw in the retrieval optimization chapter for contextual compression with a similarity threshold; here applied at write time instead of read time.

\section*{The Complete Proof of the Relation between \lr{MemGPT} Paging and the Memory--Compute Trade-off of the Fine-Tuning Chapter}
\addcontentsline{toc}{section}{The Complete Proof of the Relation between \lr{MemGPT} Paging and the Memory--Compute Trade-off}
A reminder from the fine-tuning and \lr{LoRA} chapter, the gradient checkpointing appendix: we saw a classical space--time trade-off in which memory dropped from $O(L)$ to $O(\sqrt L)$ at the price of extra computation for reconstruction. \lr{MemGPT} paging applies exactly the same principle at the level of the agent's semantic memory (not network activations): if $|M|$ is the total volume of memories and $|C|\ll|M|$ is the capacity of the main context:

\[
\text{Memory}_{\text{main context}} = O(|C|) \quad \text{(constant and small)}
\]

\[
\text{Compute}_{\text{extra}} = O(k) \times \text{cost of each paging call}
\]

where $k$ is the number of times during a task that the agent is forced into a ``page fault'' (needing to bring in a memory that is not in the main context). \textcolor{textpurple}{The better the memory-retrieval system} (higher semantic retrieval accuracy, the embeddings chapter and the advanced retrieval methods chapter), the smaller $k$ becomes; that is, the quality of the retrieval layer directly determines how large the computational overhead of \lr{MemGPT} paging will be; exactly the reciprocal relationship that we have seen throughout this series between the quality of embeddings/retrieval and the efficiency of the whole system.

\clearpage
\chapter{Unified Repository of Executable Code}
\label{app:all-code}
This appendix gathers, in one place, all the coding blocks and executable text samples extracted from the main chapters. In the text of each chapter, a direct reference to the corresponding code listing is included. The order of the listings follows the order of their appearance in the previous version of the book. The code has been preserved as far as possible with its original language and options; conceptual explanations and analyses remain in the relevant chapters.
\setcounter{lstlisting}{0}
\section*{Code Listing 1: Python Implementation}\addcontentsline{toc}{section}{Code Listing 1: Python Implementation}
\begin{latin}
\begin{lstlisting}[language=Python,escapeinside={(*@}{@*)},caption={Python implementation},label={code:example-01}]

import numpy as np

class MLP:
    def __init__(self, layer_sizes, activation='relu', seed=42):
        np.random.seed(seed)
        self.L = len(layer_sizes) - 1
        self.W, self.b = {}, {}
        self.activation = activation
        for l in range(1, self.L + 1):
            n_in, n_out = layer_sizes[l-1], layer_sizes[l]
            if activation == 'relu':
                # (*@\persc{He initialization}@*)
                self.W[l] = np.random.randn(n_out, n_in) * np.sqrt(2.0 / n_in)
            else:
                # (*@\persc{Xavier initialization}@*)
                limit = np.sqrt(6.0 / (n_in + n_out))
                self.W[l] = np.random.uniform(-limit, limit, (n_out, n_in))
            self.b[l] = np.zeros((n_out, 1))
        # (*@\persc{Adam states}@*)
        self.mW = {l: np.zeros_like(self.W[l]) for l in self.W}
        self.vW = {l: np.zeros_like(self.W[l]) for l in self.W}
        self.mb = {l: np.zeros_like(self.b[l]) for l in self.b}
        self.vb = {l: np.zeros_like(self.b[l]) for l in self.b}
        self.t = 0

    def _act(self, z, l):
        if l == self.L:
            # (*@\persc{Sigmoid at the output (binary classification)}@*)
            return 1 / (1 + np.exp(-z))
        if self.activation == 'relu':
            return np.maximum(0, z)
        return np.tanh(z)

    def _act_deriv(self, z, l):
        if l == self.L:
            s = 1 / (1 + np.exp(-z))
            return s * (1 - s)
        if self.activation == 'relu':
            return (z > 0).astype(float)
        return 1 - np.tanh(z) ** 2

    def forward(self, X):
        a = {0: X}
        z = {}
        for l in range(1, self.L + 1):
            z[l] = self.W[l] @ a[l-1] + self.b[l]
            a[l] = self._act(z[l], l)
        return a, z

    def backward(self, a, z, Y):
        m = Y.shape[1]
        delta = {}
        # (*@\persc{output-layer error: for \lr{Sigmoid+BCE => a[L] - Y}}@*)
        delta[self.L] = a[self.L] - Y
        dW, db = {}, {}
        dW[self.L] = delta[self.L] @ a[self.L-1].T / m
        db[self.L] = np.mean(delta[self.L], axis=1, keepdims=True)

        for l in range(self.L - 1, 0, -1):
            delta[l] = (self.W[l+1].T @ delta[l+1]) * self._act_deriv(z[l], l)
            dW[l] = delta[l] @ a[l-1].T / m
            db[l] = np.mean(delta[l], axis=1, keepdims=True)
        return dW, db

    def update_adam(self, dW, db, eta=0.001, beta1=0.9, beta2=0.999, eps=1e-8):
        self.t += 1
        for l in range(1, self.L + 1):
            self.mW[l] = beta1 * self.mW[l] + (1 - beta1) * dW[l]
            self.vW[l] = beta2 * self.vW[l] + (1 - beta2) * (dW[l] ** 2)
            mW_hat = self.mW[l] / (1 - beta1 ** self.t)
            vW_hat = self.vW[l] / (1 - beta2 ** self.t)
            self.W[l] -= eta * mW_hat / (np.sqrt(vW_hat) + eps)

            self.mb[l] = beta1 * self.mb[l] + (1 - beta1) * db[l]
            self.vb[l] = beta2 * self.vb[l] + (1 - beta2) * (db[l] ** 2)
            mb_hat = self.mb[l] / (1 - beta1 ** self.t)
            vb_hat = self.vb[l] / (1 - beta2 ** self.t)
            self.b[l] -= eta * mb_hat / (np.sqrt(vb_hat) + eps)

    def train(self, X, Y, epochs=100, batch_size=32, eta=0.001):
        m = X.shape[1]
        for epoch in range(epochs):
            perm = np.random.permutation(m)
            X, Y = X[:, perm], Y[:, perm]
            for i in range(0, m, batch_size):
                X_batch = X[:, i:i+batch_size]
                Y_batch = Y[:, i:i+batch_size]
                a, z = self.forward(X_batch)
                dW, db = self.backward(a, z, Y_batch)
                self.update_adam(dW, db, eta=eta)

            if epoch % 10 == 0:
                a, _ = self.forward(X)
                eps = 1e-8
                loss = -np.mean(Y*np.log(a[self.L]+eps) + (1-Y)*np.log(1-a[self.L]+eps))
                print(f"Epoch {epoch}: Loss = {loss:.4f}")
\end{lstlisting}
\end{latin}
\par\medskip

\section*{Code Listing 2: The Mathematical Relation between Euclidean Distance and Cosine Similarity}\addcontentsline{toc}{section}{Code Listing 2: The Mathematical Relation between Euclidean Distance and Cosine Similarity}
\begin{latin}
\begin{lstlisting}[language=Python,escapeinside={(*@}{@*)},caption={The mathematical relation between Euclidean distance and cosine similarity},label={code:example-02}]

import numpy as np

def cosine_similarity(u, v):
    return np.dot(u, v) / (np.linalg.norm(u) * np.linalg.norm(v))

def euclidean_distance(u, v):
    return np.linalg.norm(u - v)

# (*@\persc{Hypothetical example: comparing two vectors}@*)
u = np.array([1.0, 2.0, 3.0])
v = np.array([2.0, 1.0, 4.0])
print("(*@\persc{Cosine similarity:}@*)", cosine_similarity(u, v))
print("(*@\persc{Euclidean distance:}@*)", euclidean_distance(u, v))
\end{lstlisting}
\end{latin}
\par\medskip

\section*{Code Listing 3: Intelligent Weighting of Words}\addcontentsline{toc}{section}{Code Listing 3: Intelligent Weighting of Words}
\begin{latin}
\begin{lstlisting}[language=Python,escapeinside={(*@}{@*)},caption={Intelligent weighting of words},label={code:example-03}]

from sklearn.feature_extraction.text import TfidfVectorizer

documents = [
    "(*@\persc{I like apples and I like bananas too}@*)",
    "(*@\persc{I do not like airplanes}@*)"
]
vectorizer = TfidfVectorizer()
tfidf_matrix = vectorizer.fit_transform(documents)
print(vectorizer.get_feature_names_out())
print(tfidf_matrix.toarray())
\end{lstlisting}
\end{latin}
\par\medskip

\section*{Code Listing 4: A Practical Guide to Tokenization and Implementation}\addcontentsline{toc}{section}{Code Listing 4: A Practical Guide to Tokenization and Implementation}
\begin{latin}
\begin{lstlisting}[language=Python,escapeinside={(*@}{@*)},caption={Best practices of tokenization and implementation},label={code:example-04}]

from transformers import AutoTokenizer

tokenizer = AutoTokenizer.from_pretrained("bert-base-multilingual-cased")
text = "(*@\persc{I went to the bookstore today.}@*)"
tokens = tokenizer.tokenize(text)
print(tokens)

encoded = tokenizer(text, return_tensors="pt")
print(encoded["input_ids"])
print(encoded["attention_mask"])
\end{lstlisting}
\end{latin}
\par\medskip

\section*{Code Listing 5: A Supplementary Guide to Tokenization and Implementation}\addcontentsline{toc}{section}{Code Listing 5: A Supplementary Guide to Tokenization and Implementation}
\begin{latin}
\begin{lstlisting}[language=Python,escapeinside={(*@}{@*)},caption={Best practices of tokenization and implementation},label={code:example-05}]

from tokenizers import Tokenizer
from tokenizers.models import BPE
from tokenizers.trainers import BpeTrainer
from tokenizers.pre_tokenizers import Whitespace

tokenizer = Tokenizer(BPE(unk_token="[UNK]"))
tokenizer.pre_tokenizer = Whitespace()
trainer = BpeTrainer(vocab_size=30000, special_tokens=["[UNK]","[CLS]","[SEP]","[PAD]","[MASK]"])
tokenizer.train(["corpus_part1.txt", "corpus_part2.txt"], trainer)
tokenizer.save("my-bpe-tokenizer.json")
\end{lstlisting}
\end{latin}
\par\medskip

\section*{Code Listing 7: Extracting Embeddings; A Complete Practical Guide}\addcontentsline{toc}{section}{Code Listing 7: Extracting Embeddings; A Complete Practical Guide}
\begin{latin}
\begin{lstlisting}[language=Python,escapeinside={(*@}{@*)},caption={Extracting embeddings: a complete practical guide},label={code:example-07}]

from transformers import AutoTokenizer, AutoModel
import torch

tokenizer = AutoTokenizer.from_pretrained("bert-base-multilingual-cased")
model = AutoModel.from_pretrained("bert-base-multilingual-cased")

sentence = "(*@\persc{I went to the bookstore today.}@*)"
inputs = tokenizer(sentence, return_tensors="pt")

with torch.no_grad():
    outputs = model(**inputs, output_hidden_states=True)

# (*@\persc{Method 1: the CLS vector from the last layer}@*)
cls_embedding = outputs.last_hidden_state[:, 0, :]

# (*@\persc{Method 2: averaging over all tokens (Mean Pooling)}@*)
token_embeddings = outputs.last_hidden_state
attention_mask = inputs["attention_mask"].unsqueeze(-1)
mean_embedding = (token_embeddings * attention_mask).sum(1) / attention_mask.sum(1)

# (*@\persc{Method 3: concatenating the last 4 layers}@*)
hidden_states = outputs.hidden_states  # (*@\persc{a tuple of all layers}@*)
last_four_layers = torch.cat(hidden_states[-4:], dim=-1)
\end{lstlisting}
\end{latin}
\par\medskip

\section*{Code Listing 8: Installation}\addcontentsline{toc}{section}{Code Listing 8: Installation}
\begin{latin}
\begin{lstlisting}[language=bash,caption={Installation},label={code:example-08}]

pip install chromadb
\end{lstlisting}
\end{latin}
\par\medskip

\section*{Code Listing 9: Creating a Client and a Collection}\addcontentsline{toc}{section}{Code Listing 9: Creating a Client and a Collection}
\begin{latin}
\begin{lstlisting}[language=Python,escapeinside={(*@}{@*)},caption={Creating a client and a collection},label={code:example-09}]

import chromadb

# (*@\persc{create a persistent client (data is stored on disk)}@*)
client = chromadb.PersistentClient(path="./chroma_data")

# (*@\persc{create (or retrieve) a Collection}@*)
collection = client.get_or_create_collection(
    name="my_documents",
    metadata={"hnsw:space": "cosine"}  # (*@\persc{similarity metric: cosine, l2, or ip}@*)
)
\end{lstlisting}
\end{latin}
\par\medskip

\section*{Code Listing 10: Storing Embeddings with Metadata}\addcontentsline{toc}{section}{Code Listing 10: Storing Embeddings with Metadata}
\begin{latin}
\begin{lstlisting}[language=Python,escapeinside={(*@}{@*)},caption={Storing embeddings with metadata},label={code:example-10}]

# (*@\persc{Method 1: pass raw text (ChromaDB builds the embeddings itself)}@*)
collection.add(
    documents=[
        "(*@\persc{Artificial intelligence is a branch of computer science.}@*)",
        "(*@\persc{Python is a popular programming language.}@*)",
        "(*@\persc{Deep learning is a subset of machine learning.}@*)"
    ],
    metadatas=[
        {"topic": "AI", "source": "wiki"},
        {"topic": "programming", "source": "docs"},
        {"topic": "AI", "source": "wiki"}
    ],
    ids=["doc1", "doc2", "doc3"]
)

# (*@\persc{Method 2: pass precomputed embedding vectors}@*)
collection.add(
    embeddings=[[0.12, -0.03, 0.88, ...], [0.45, 0.11, -0.22, ...]],
    documents=["(*@\persc{first text}@*)", "(*@\persc{second text}@*)"],
    ids=["doc4", "doc5"]
)
\end{lstlisting}
\end{latin}
\par\medskip

\section*{Code Listing 11: Similarity Query}\addcontentsline{toc}{section}{Code Listing 11: Similarity Query}
\begin{latin}
\begin{lstlisting}[language=Python,escapeinside={(*@}{@*)},caption={Similarity query},label={code:example-11}]

results = collection.query(
    query_texts=["(*@\persc{What is artificial intelligence?}@*)"],
    n_results=2,
    where={"topic": "AI"}  # (*@\persc{combined metadata filter (like WHERE in SQL)}@*)
)

print(results["documents"])   # (*@\persc{nearest documents}@*)
print(results["distances"])   # (*@\persc{distance of each to the query}@*)
print(results["metadatas"])   # (*@\persc{metadata accompanying each document}@*)
\end{lstlisting}
\end{latin}
\par\medskip

\section*{Code Listing 12: Updating and Deleting}\addcontentsline{toc}{section}{Code Listing 12: Updating and Deleting}
\begin{latin}
\begin{lstlisting}[language=Python,escapeinside={(*@}{@*)},caption={Updating and deleting},label={code:example-12}]

# (*@\persc{update the metadata of an existing document}@*)
collection.update(ids=["doc1"], metadatas=[{"topic": "AI", "source": "updated"}])

# (*@\persc{delete a document}@*)
collection.delete(ids=["doc2"])

# (*@\persc{count the total number of documents in the Collection}@*)
print(collection.count())
\end{lstlisting}
\end{latin}
\par\medskip

\section*{Code Listing 13: Query Rewriting}\addcontentsline{toc}{section}{Code Listing 13: Query Rewriting}
\label{code:example-13}
\begin{tcolorbox}[title={Code Listing 13: Query Rewriting},colback=ink,colframe=ink,coltext=lime,breakable,left=6pt,right=6pt,top=6pt,bottom=6pt]
\begin{latin}
\begin{Verbatim}[breaklines=true,breakanywhere=true,fontsize=\small]

User query (continuing a conversation): "And how much does it cost?"

Rewriting prompt:
"Given the conversation history [...previous discussion about laptop model X...],
rewrite this follow-up query as a complete, standalone query:
'And how much does it cost?'"

Output: "How much does the laptop model X cost?"
\end{Verbatim}
\end{latin}
\end{tcolorbox}
\par\medskip

\section*{Code Listing 14: Multi-Query Retrieval}\addcontentsline{toc}{section}{Code Listing 14: Multi-Query Retrieval}
\label{code:example-14}
\begin{tcolorbox}[title={Code Listing 14: Multi-Query Retrieval},colback=ink,colframe=ink,coltext=lime,breakable,left=6pt,right=6pt,top=6pt,bottom=6pt]
\begin{latin}
\begin{Verbatim}[breaklines=true,breakanywhere=true,fontsize=\small]

Original query: "The effect of climate change on agriculture"

Generated versions:
1. "How does global warming reduce agricultural crops?"
2. "The effects of drought on food production"
3. "Strategies for farmers' adaptation to climate change"
\end{Verbatim}
\end{latin}
\end{tcolorbox}
\par\medskip

\section*{Code Listing 15: Step 1: Data Collection}\addcontentsline{toc}{section}{Code Listing 15: Step 1: Data Collection}
\begin{latin}
\begin{lstlisting}[language=Python,escapeinside={(*@}{@*)},caption={Step 1: data collection},label={code:example-15}]

import os
from pathlib import Path

def collect_documents(source_dir: str) -> list[dict]:
    """(*@\persc{Collect all raw documents from a folder}@*)"""
    documents = []
    for filepath in Path(source_dir).rglob("*.md"):
        with open(filepath, "r", encoding="utf-8") as f:
            documents.append({
                "content": f.read(),
                "source": str(filepath),
                "filename": filepath.name
            })
    return documents

raw_docs = collect_documents("./knowledge_base")
print(f"(*@\persc{Number of documents collected:}@*) {len(raw_docs)}")
\end{lstlisting}
\end{latin}
\par\medskip

\section*{Code Listing 16: Step 2: Preprocessing}\addcontentsline{toc}{section}{Code Listing 16: Step 2: Preprocessing}
\begin{latin}
\begin{lstlisting}[language=Python,escapeinside={(*@}{@*)},caption={Step 2: preprocessing},label={code:example-16}]

import re

def preprocess_text(text: str) -> str:
    """(*@\persc{Basic text cleanup before chunking}@*)"""
    text = re.sub(r'\n{3,}', '\n\n', text)          # (*@\persc{extra whitespace}@*)
    text = re.sub(r'[ \t]+', ' ', text)               # (*@\persc{repeated spaces}@*)
    text = re.sub(r'<[^>]+>', '', text)               # (*@\persc{leftover HTML}@*)
    text = text.strip()
    return text

for doc in raw_docs:
    doc["content"] = preprocess_text(doc["content"])
\end{lstlisting}
\end{latin}
\par\medskip

\section*{Code Listing 17: Step 3; Chunking and a Practical Recall of the Retrieval Foundations}\addcontentsline{toc}{section}{Code Listing 17: Step 3; Chunking and a Practical Recall of the Retrieval Foundations}
\begin{latin}
\begin{lstlisting}[language=Python,escapeinside={(*@}{@*)},caption={Step 3: chunking, a practical recall from the foundations chapter},label={code:example-17}]

from langchain.text_splitter import RecursiveCharacterTextSplitter

splitter = RecursiveCharacterTextSplitter(
    chunk_size=512,       # (*@\persc{per the empirical guideline of the RAG foundations chapter}@*)
    chunk_overlap=64,     # (*@\persc{about 12\% overlap}@*)
    separators=["\n## ", "\n### ", "\n\n", "\n", ". ", " "]  # (*@\persc{Markdown-structure-aware}@*)
)

all_chunks = []
for doc in raw_docs:
    chunks = splitter.split_text(doc["content"])
    for i, chunk_text in enumerate(chunks):
        all_chunks.append({
            "text": chunk_text,
            "source": doc["source"],
            "chunk_id": f"{doc['filename']}_{i}"
        })

print(f"(*@\persc{Total number of chunks:}@*) {len(all_chunks)}")
\end{lstlisting}
\end{latin}
\par\medskip

\section*{Code Listing 18: Step 4; Embedding and Storage in the Vector Database}\addcontentsline{toc}{section}{Code Listing 18: Step 4; Embedding and Storage in the Vector Database}
\begin{latin}
\begin{lstlisting}[language=Python,escapeinside={(*@}{@*)},caption={Step 4: embedding and storage, a practical recall from the embeddings and vector database chapters},label={code:example-18}]

import chromadb
from sentence_transformers import SentenceTransformer

embedding_model = SentenceTransformer("paraphrase-multilingual-mpnet-base-v2")

client = chromadb.PersistentClient(path="./chroma_db")
collection = client.get_or_create_collection(
    name="knowledge_base",
    metadata={"hnsw:space": "cosine"}
)

texts = [c["text"] for c in all_chunks]
embeddings = embedding_model.encode(texts, show_progress_bar=True).tolist()

collection.add(
    embeddings=embeddings,
    documents=texts,
    metadatas=[{"source": c["source"]} for c in all_chunks],
    ids=[c["chunk_id"] for c in all_chunks]
)
\end{lstlisting}
\end{latin}
\par\medskip

\section*{Code Listing 19: Grid Search for Chunk Size and Number of Results}\addcontentsline{toc}{section}{Code Listing 19: Grid Search for Chunk Size and Number of Results}
\begin{latin}
\begin{lstlisting}[language=Python,escapeinside={(*@}{@*)},caption={Grid search for chunk size and number of results},label={code:example-19}]

from itertools import product

chunk_sizes = [256, 512, 1024]
overlaps = [32, 64, 128]
top_k_values = [3, 5, 10]

results = []
for cs, ov, k in product(chunk_sizes, overlaps, top_k_values):
    # (*@\persc{rebuild the index with these parameters (simulated)}@*)
    pipeline = build_rag_pipeline(chunk_size=cs, overlap=ov, top_k=k)
    scores = evaluate_with_ragas(pipeline, eval_dataset)
    results.append({
        "chunk_size": cs, "overlap": ov, "top_k": k,
        "faithfulness": scores["faithfulness"],
        "context_recall": scores["context_recall"],
        "context_precision": scores["context_precision"]
    })

best_config = max(results, key=lambda r: r["faithfulness"] + r["context_recall"])
print(f"(*@\persc{Best configuration:}@*) {best_config}")
\end{lstlisting}
\end{latin}
\par\medskip

\section*{Code Listing 20: Adding Conversation History}\addcontentsline{toc}{section}{Code Listing 20: Adding Conversation History}
\begin{latin}
\begin{lstlisting}[language=Python,escapeinside={(*@}{@*)},caption={Adding conversation history},label={code:example-20}]

def condense_question(chat_history: list[dict], new_question: str, llm) -> str:
    """(*@\persc{Rewrite a follow-up query as a standalone query, using the history}@*)"""
    history_text = "\n".join(
        f"{turn['role']}: {turn['content']}" for turn in chat_history[-5:]
    )
    prompt = f"""(*@\persc{Given this conversation history:}@*)
{history_text}

(*@\persc{rewrite this follow-up query as a complete, standalone query:}@*)
"{new_question}"

(*@\persc{Standalone query:}@*)"""
    return llm.generate(prompt)
\end{lstlisting}
\end{latin}
\par\medskip

\section*{Code Listing 21: Building a Model with a Low-Cost Fine-Tuning Method}\addcontentsline{toc}{section}{Code Listing 21: Building a Model with a Low-Cost Fine-Tuning Method}
\begin{latin}
\begin{lstlisting}[language=Python,escapeinside={(*@}{@*)},caption={Building a model with a low-cost fine-tuning method},label={code:example-21}]

from fastapi import FastAPI
from pydantic import BaseModel

app = FastAPI(title="RAG API")

class ChatRequest(BaseModel):
    question: str
    session_id: str

class ChatResponse(BaseModel):
    answer: str
    sources: list[str]

@app.post("/chat", response_model=ChatResponse)
async def chat(request: ChatRequest):
    history = get_session_history(request.session_id)
    standalone_question = condense_question(history, request.question, llm)

    query_embedding = embedding_model.encode(standalone_question).tolist()
    results = collection.query(query_embeddings=[query_embedding], n_results=5)

    context = "\n\n".join(results["documents"][0])
    prompt = f"""(*@\persc{Answer based on this context:}@*)
{context}

(*@\persc{Question:}@*) {standalone_question}
(*@\persc{Answer:}@*)"""

    answer = llm.generate(prompt)
    save_to_history(request.session_id, request.question, answer)

    return ChatResponse(
        answer=answer,
        sources=[m["source"] for m in results["metadatas"][0]]
    )
\end{lstlisting}
\end{latin}
\par\medskip

\section*{Code Listing 22: Model Compression in Practice}\addcontentsline{toc}{section}{Code Listing 22: Model Compression in Practice}
\begin{latin}
\begin{lstlisting}[language=Python,escapeinside={(*@}{@*)},caption={Model compression in practice},label={code:example-22}]

# (*@\persc{Example of 4-bit quantization with bitsandbytes}@*)
from transformers import AutoModelForCausalLM, BitsAndBytesConfig
import torch

quant_config = BitsAndBytesConfig(
    load_in_4bit=True,
    bnb_4bit_compute_dtype=torch.float16,
    bnb_4bit_quant_type="nf4"  # (*@\persc{quantization optimized for the normal distribution of weights}@*)
)

model = AutoModelForCausalLM.from_pretrained(
    "model_name",
    quantization_config=quant_config,
    device_map="auto"
)
\end{lstlisting}
\end{latin}
\par\medskip

\section*{Code Listing 23: The Tool Definition Schema}\addcontentsline{toc}{section}{Code Listing 23: The Tool Definition Schema}
\begin{latin}
\begin{lstlisting}[escapeinside={(*@}{@*)},caption={The tool definition schema},label={code:example-23}]

{
  "name": "get_stock_price",
  "description": "(*@\persc{Returns the current price of a stock given its symbol}@*)",
  "parameters": {
    "type": "object",
    "properties": {
      "symbol": {
        "type": "string",
        "description": "(*@\persc{The stock symbol, such as \lr{AAPL} or \lr{GOOGL}}@*)"
      }
    },
    "required": ["symbol"]
  }
}
\end{lstlisting}
\end{latin}
\par\medskip

\section*{Code Listing 24: Building a Server}\addcontentsline{toc}{section}{Code Listing 24: Building a Server}
\begin{latin}
\begin{lstlisting}[language=Python,escapeinside={(*@}{@*)},caption={Building a server},label={code:example-24}]

from mcp.server import Server
from mcp.types import Tool, TextContent

app = Server("stock-tools-server")

@app.list_tools()
async def list_tools() -> list[Tool]:
    return [
        Tool(
            name="get_stock_price",
            description="(*@\persc{Returns the current price of a stock given its symbol}@*)",
            inputSchema={
                "type": "object",
                "properties": {
                    "symbol": {"type": "string", "description": "(*@\persc{the stock symbol}@*)"}
                },
                "required": ["symbol"]
            }
        )
    ]

@app.call_tool()
async def call_tool(name: str, arguments: dict) -> list[TextContent]:
    if name == "get_stock_price":
        price = fetch_price_from_api(arguments["symbol"])  # (*@\persc{the real function that connects to the \lr{API}}@*)
        return [TextContent(type="text", text=f"(*@\persc{Current price:}@*) {price}")]
    raise ValueError(f"(*@\persc{Unknown tool:}@*) {name}")
\end{lstlisting}
\end{latin}
\par\medskip

\section*{Code Listing 25: Building a Client}\addcontentsline{toc}{section}{Code Listing 25: Building a Client}
\begin{latin}
\begin{lstlisting}[language=Python,escapeinside={(*@}{@*)},caption={Building a client},label={code:example-25}]

from mcp.client import ClientSession
from mcp.client.stdio import stdio_client

async def run_agent_with_mcp():
    async with stdio_client(server_params) as (read, write):
        async with ClientSession(read, write) as session:
            await session.initialize()

            tools = await session.list_tools()  # (*@\persc{automatically receive the list of tools from the server}@*)

            result = await session.call_tool(
                "get_stock_price",
                arguments={"symbol": "AAPL"}
            )
            print(result)
\end{lstlisting}
\end{latin}
\par\medskip

\section*{Code Listing 26: Interleaved Reasoning and Acting}\addcontentsline{toc}{section}{Code Listing 26: Interleaved Reasoning and Acting}
\begin{latin}
\begin{lstlisting}[escapeinside={(*@}{@*)},caption={Interleaved reasoning and acting},label={code:example-26}]

Thought: (*@\persc{I need to know the capital of the country in which the world's largest river flows.}@*)
Action: search("(*@\persc{world's largest river}@*)")
Observation: (*@\persc{The Amazon is the largest river by water volume and flows through Brazil.}@*)
Thought: (*@\persc{So I must find the capital of Brazil.}@*)
Action: search("(*@\persc{capital of Brazil}@*)")
Observation: (*@\persc{The capital of Brazil is Brasilia.}@*)
Thought: (*@\persc{Now I have the complete answer.}@*)
Answer: (*@\persc{Brasilia}@*)
\end{lstlisting}
\end{latin}
\par\medskip

\section*{Code Listing 27: Implementing a Multi-Agent Scenario: Researcher-Writer-Editor}\addcontentsline{toc}{section}{Code Listing 27: Implementing a Multi-Agent Scenario: Researcher-Writer-Editor}
\begin{latin}
\begin{lstlisting}[language=Python,caption={Implementing a multi-agent scenario: researcher-writer-editor},label={code:example-27}]

class ResearcherAgent:
    system_prompt = (
        "You are a careful researcher. Collect verifiable facts "
        "and cite reliable sources. Separate evidence from opinion."
    )

    def run(self, topic: str) -> dict:
        search_results = web_search_tool(topic)
        prompt = (
            f"Extract five key facts about '{topic}'.\n"
            f"Use only the following search results:\n{search_results}"
        )
        facts = llm.generate(self.system_prompt, prompt)
        return {"topic": topic, "facts": facts}

class WriterAgent:
    system_prompt = (
        "You are a professional writer. Produce a clear, engaging "
        "article grounded only in the supplied research facts."
    )

    def run(self, research: dict) -> str:
        prompt = f"Write an article based on these facts:\n{research['facts']}"
        return llm.generate(self.system_prompt, prompt)

class EditorAgent:
    system_prompt = (
        "You are a rigorous editor. Improve clarity and coherence, "
        "and verify every claim against the supplied research."
    )

    def run(self, draft: str, research: dict) -> str:
        prompt = (
            "Reference facts:\n" + research["facts"] +
            "\n\nDraft to edit:\n" + draft
        )
        return llm.generate(self.system_prompt, prompt)

def run_pipeline(topic: str) -> str:
    research = ResearcherAgent().run(topic)
    draft = WriterAgent().run(research)
    return EditorAgent().run(draft, research)
\end{lstlisting}
\end{latin}
\par\medskip

\section*{Code Listing 28: Implementing the Debate Scenario: Pro-Con-Judge}\addcontentsline{toc}{section}{Code Listing 28: Implementing the Debate Scenario: Pro-Con-Judge}
\begin{latin}
\begin{lstlisting}[language=Python,caption={Implementing the debate scenario: pro-con-judge},label={code:example-28}]

class DebateAgent:
    def __init__(self, stance: str):
        self.stance = stance
        self.system_prompt = (
            f"Build the strongest evidence-based case for: {stance}. "
            "Address counterarguments without inventing evidence."
        )

    def argue(self, topic: str, opponent_argument: str = "") -> str:
        prompt = f"Topic: {topic}\n"
        if opponent_argument:
            prompt += (
                "Counterargument to address:\n" + opponent_argument +
                "\nRespond with evidence and clear reasoning."
            )
        return llm.generate(self.system_prompt, prompt)

class JudgeAgent:
    system_prompt = (
        "Evaluate both arguments impartially using evidence quality, "
        "logical validity, relevance, and internal consistency. "
        "State uncertainty and explain the decision."
    )

    def judge(self, topic: str, pro_arg: str, con_arg: str) -> str:
        prompt = (
            f"Topic: {topic}\n\nFOR:\n{pro_arg}"
            f"\n\nAGAINST:\n{con_arg}"
        )
        return llm.generate(self.system_prompt, prompt)

def run_debate(topic: str, rounds: int = 2) -> str:
    pro = DebateAgent("FOR")
    con = DebateAgent("AGAINST")
    pro_arg = pro.argue(topic)
    con_arg = con.argue(topic)

    for _ in range(max(0, rounds - 1)):
        pro_arg = pro.argue(topic, con_arg)
        con_arg = con.argue(topic, pro_arg)

    return JudgeAgent().judge(topic, pro_arg, con_arg)
\end{lstlisting}
\end{latin}
\par\medskip

%% file: references.bib
@article{rosenblatt1958,
  author = {Rosenblatt, Frank},
  title = {The Perceptron: A Probabilistic Model for Information Storage and Organization in the Brain},
  journal = {Psychological Review},
  volume = {65}, number = {6}, pages = {386--408}, year = {1958}
}

@book{minsky1969,
  author = {Minsky, Marvin and Papert, Seymour},
  title = {Perceptrons: An Introduction to Computational Geometry},
  publisher = {MIT Press}, year = {1969}
}

@article{rumelhart1986,
  author = {Rumelhart, David E. and Hinton, Geoffrey E. and Williams, Ronald J.},
  title = {Learning Representations by Back-Propagating Errors},
  journal = {Nature}, volume = {323}, pages = {533--536}, year = {1986}
}

@article{cybenko1989,
  author = {Cybenko, George},
  title = {Approximation by Superpositions of a Sigmoidal Function},
  journal = {Mathematics of Control, Signals and Systems},
  volume = {2}, number = {4}, pages = {303--314}, year = {1989}
}

@inproceedings{novikoff1962,
  author = {Novikoff, Albert B. J.},
  title = {On Convergence Proofs on Perceptrons},
  booktitle = {Proceedings of the Symposium on the Mathematical Theory of Automata},
  volume = {12}, pages = {615--622}, year = {1962}
}

@inproceedings{glorot2010,
  author = {Glorot, Xavier and Bengio, Yoshua},
  title = {Understanding the Difficulty of Training Deep Feedforward Neural Networks},
  booktitle = {Proceedings of the 13th International Conference on Artificial Intelligence and Statistics (AISTATS)},
  series = {PMLR}, volume = {9}, pages = {249--256}, year = {2010}
}

@inproceedings{he2015,
  author = {He, Kaiming and Zhang, Xiangyu and Ren, Shaoqing and Sun, Jian},
  title = {Delving Deep into Rectifiers: Surpassing Human-Level Performance on {ImageNet} Classification},
  booktitle = {Proceedings of the IEEE International Conference on Computer Vision (ICCV)},
  pages = {1026--1034}, year = {2015}
}

@inproceedings{sutskever2013,
  author = {Sutskever, Ilya and Martens, James and Dahl, George and Hinton, Geoffrey},
  title = {On the Importance of Initialization and Momentum in Deep Learning},
  booktitle = {Proceedings of the 30th International Conference on Machine Learning (ICML)},
  series = {PMLR}, volume = {28}, number = {3}, pages = {1139--1147}, year = {2013}
}

@inproceedings{loshchilov2019,
  author = {Loshchilov, Ilya and Hutter, Frank},
  title = {Decoupled Weight Decay Regularization},
  booktitle = {International Conference on Learning Representations (ICLR)},
  year = {2019}, eprint = {1711.05101}, archivePrefix = {arXiv}
}

@inproceedings{kingma2015,
  author = {Kingma, Diederik P. and Ba, Jimmy},
  title = {Adam: A Method for Stochastic Optimization},
  booktitle = {International Conference on Learning Representations (ICLR)},
  year = {2015}, eprint = {1412.6980}, archivePrefix = {arXiv}
}

@article{srivastava2014,
  author = {Srivastava, Nitish and Hinton, Geoffrey and Krizhevsky, Alex and Sutskever, Ilya and Salakhutdinov, Ruslan},
  title = {Dropout: A Simple Way to Prevent Neural Networks from Overfitting},
  journal = {Journal of Machine Learning Research},
  volume = {15}, pages = {1929--1958}, year = {2014}
}

@inproceedings{ioffe2015,
  author = {Ioffe, Sergey and Szegedy, Christian},
  title = {Batch Normalization: Accelerating Deep Network Training by Reducing Internal Covariate Shift},
  booktitle = {Proceedings of the 32nd International Conference on Machine Learning (ICML)},
  series = {PMLR}, volume = {37}, pages = {448--456}, year = {2015}
}

@misc{ba2016,
  author = {Ba, Jimmy Lei and Kiros, Jamie Ryan and Hinton, Geoffrey E.},
  title = {Layer Normalization},
  year = {2016}, eprint = {1607.06450}, archivePrefix = {arXiv}
}

@inproceedings{he2016resnet,
  author = {He, Kaiming and Zhang, Xiangyu and Ren, Shaoqing and Sun, Jian},
  title = {Deep Residual Learning for Image Recognition},
  booktitle = {Proceedings of the IEEE Conference on Computer Vision and Pattern Recognition (CVPR)},
  pages = {770--778}, year = {2016}
}

@article{hornik1989,
  author = {Hornik, Kurt and Stinchcombe, Maxwell and White, Halbert},
  title = {Multilayer Feedforward Networks Are Universal Approximators},
  journal = {Neural Networks}, volume = {2}, number = {5}, pages = {359--366}, year = {1989}
}

@book{goodfellow2016,
  author = {Goodfellow, Ian and Bengio, Yoshua and Courville, Aaron},
  title = {Deep Learning},
  publisher = {MIT Press}, year = {2016}
}

@book{nielsen2015,
  author = {Nielsen, Michael A.},
  title = {Neural Networks and Deep Learning},
  publisher = {Determination Press}, year = {2015},
  note = {Free online book}
}

@inbook{firth1957,
  author = {Firth, John R.},
  title = {A Synopsis of Linguistic Theory, 1930--1955},
  booktitle = {Studies in Linguistic Analysis},
  publisher = {Blackwell}, address = {Oxford}, pages = {1--32}, year = {1957}
}

@article{harris1954,
  author = {Harris, Zellig S.},
  title = {Distributional Structure},
  journal = {Word}, volume = {10}, number = {2--3}, pages = {146--162}, year = {1954}
}

@misc{mikolov2013a,
  author = {Mikolov, Tomas and Chen, Kai and Corrado, Greg and Dean, Jeffrey},
  title = {Efficient Estimation of Word Representations in Vector Space},
  year = {2013}, eprint = {1301.3781}, archivePrefix = {arXiv}
}

@inproceedings{mikolov2013b,
  author = {Mikolov, Tomas and Sutskever, Ilya and Chen, Kai and Corrado, Greg S. and Dean, Jeff},
  title = {Distributed Representations of Words and Phrases and Their Compositionality},
  booktitle = {Advances in Neural Information Processing Systems (NeurIPS)},
  volume = {26}, year = {2013}
}

@inproceedings{pennington2014,
  author = {Pennington, Jeffrey and Socher, Richard and Manning, Christopher D.},
  title = {{GloVe}: Global Vectors for Word Representation},
  booktitle = {Proceedings of the Conference on Empirical Methods in Natural Language Processing (EMNLP)},
  pages = {1532--1543}, year = {2014}
}

@inproceedings{levy2014,
  author = {Levy, Omer and Goldberg, Yoav},
  title = {Neural Word Embedding as Implicit Matrix Factorization},
  booktitle = {Advances in Neural Information Processing Systems (NeurIPS)},
  volume = {27}, year = {2014}
}

@inproceedings{sennrich2016,
  author = {Sennrich, Rico and Haddow, Barry and Birch, Alexandra},
  title = {Neural Machine Translation of Rare Words with Subword Units},
  booktitle = {Proceedings of the 54th Annual Meeting of the Association for Computational Linguistics (ACL)},
  pages = {1715--1725}, year = {2016}
}

@inproceedings{kudo2018,
  author = {Kudo, Taku and Richardson, John},
  title = {{SentencePiece}: A Simple and Language Independent Subword Tokenizer and Detokenizer for Neural Text Processing},
  booktitle = {Proceedings of the 2018 Conference on Empirical Methods in Natural Language Processing: System Demonstrations},
  pages = {66--71}, year = {2018}
}

@inproceedings{kudo2018b,
  author = {Kudo, Taku},
  title = {Subword Regularization: Improving Neural Network Translation Models with Multiple Subword Candidates},
  booktitle = {Proceedings of the 56th Annual Meeting of the Association for Computational Linguistics (ACL)},
  pages = {66--75}, year = {2018}
}

@inproceedings{schuster2012,
  author = {Schuster, Mike and Nakajima, Kaisuke},
  title = {Japanese and Korean Voice Search},
  booktitle = {IEEE International Conference on Acoustics, Speech and Signal Processing (ICASSP)},
  pages = {5149--5152}, year = {2012}
}

@article{gage1994,
  author = {Gage, Philip},
  title = {A New Algorithm for Data Compression},
  journal = {The C Users Journal}, volume = {12}, number = {2}, pages = {23--38}, year = {1994}
}

@article{bojanowski2017,
  author = {Bojanowski, Piotr and Grave, Edouard and Joulin, Armand and Mikolov, Tomas},
  title = {Enriching Word Vectors with Subword Information},
  journal = {Transactions of the Association for Computational Linguistics},
  volume = {5}, pages = {135--146}, year = {2017}
}

@article{salton1988,
  author = {Salton, Gerard and Buckley, Christopher},
  title = {Term-Weighting Approaches in Automatic Text Retrieval},
  journal = {Information Processing \& Management},
  volume = {24}, number = {5}, pages = {513--523}, year = {1988},
  doi = {10.1016/0306-4573(88)90021-0}
}

@book{manning2008,
  author = {Manning, Christopher D. and Raghavan, Prabhakar and Sch{\"u}tze, Hinrich},
  title = {Introduction to Information Retrieval},
  publisher = {Cambridge University Press}, year = {2008}
}

@book{jurafsky2024,
  author = {Jurafsky, Daniel and Martin, James H.},
  title = {Speech and Language Processing},
  edition = {3rd (draft)}, publisher = {Stanford University}, year = {2024},
  note = {Online draft}
}

@inproceedings{bahdanau2015,
  author = {Bahdanau, Dzmitry and Cho, Kyunghyun and Bengio, Yoshua},
  title = {Neural Machine Translation by Jointly Learning to Align and Translate},
  booktitle = {International Conference on Learning Representations (ICLR)},
  year = {2015}, eprint = {1409.0473}, archivePrefix = {arXiv}
}

@inproceedings{luong2015,
  author = {Luong, Minh-Thang and Pham, Hieu and Manning, Christopher D.},
  title = {Effective Approaches to Attention-based Neural Machine Translation},
  booktitle = {Proceedings of the 2015 Conference on Empirical Methods in Natural Language Processing (EMNLP)},
  pages = {1412--1421}, year = {2015}
}

@inproceedings{vaswani2017,
  author = {Vaswani, Ashish and Shazeer, Noam and Parmar, Niki and Uszkoreit, Jakob and Jones, Llion and Gomez, Aidan N. and Kaiser, {\L}ukasz and Polosukhin, Illia},
  title = {Attention Is All You Need},
  booktitle = {Advances in Neural Information Processing Systems (NeurIPS)},
  volume = {30}, year = {2017}
}

@article{hochreiter1997,
  author = {Hochreiter, Sepp and Schmidhuber, J{\"u}rgen},
  title = {Long Short-Term Memory},
  journal = {Neural Computation}, volume = {9}, number = {8}, pages = {1735--1780}, year = {1997}
}

@inproceedings{cho2014,
  author = {Cho, Kyunghyun and van Merri{\"e}nboer, Bart and Gulcehre, Caglar and Bahdanau, Dzmitry and Bougares, Fethi and Schwenk, Holger and Bengio, Yoshua},
  title = {Learning Phrase Representations using {RNN} Encoder--Decoder for Statistical Machine Translation},
  booktitle = {Proceedings of the 2014 Conference on Empirical Methods in Natural Language Processing (EMNLP)},
  pages = {1724--1734}, year = {2014}
}

@inproceedings{xiao2024,
  author = {Xiao, Guangxuan and Tian, Yuandong and Chen, Beidi and Han, Song and Lewis, Mike},
  title = {Efficient Streaming Language Models with Attention Sinks},
  booktitle = {International Conference on Learning Representations (ICLR)},
  year = {2024}, eprint = {2309.17453}, archivePrefix = {arXiv}
}

@article{liu2024lost,
  author = {Liu, Nelson F. and Lin, Kevin and Hewitt, John and Paranjape, Ashwin and Bevilacqua, Michele and Petroni, Fabio and Liang, Percy},
  title = {Lost in the Middle: How Language Models Use Long Contexts},
  journal = {Transactions of the Association for Computational Linguistics},
  volume = {12}, pages = {157--173}, year = {2024}
}

@inproceedings{michel2019,
  author = {Michel, Paul and Levy, Omer and Neubig, Graham},
  title = {Are Sixteen Heads Really Better than One?},
  booktitle = {Advances in Neural Information Processing Systems (NeurIPS)},
  volume = {32}, year = {2019}
}

@misc{miller2023,
  author = {Miller, Evan},
  title = {Attention Is Off By One},
  year = {2023}, howpublished = {\url{https://www.evanmiller.org/attention-is-off-by-one.html}},
  note = {Technical blog post}
}

@article{bengio1994,
  author = {Bengio, Yoshua and Simard, Patrice and Frasconi, Paolo},
  title = {Learning Long-Term Dependencies with Gradient Descent Is Difficult},
  journal = {IEEE Transactions on Neural Networks},
  volume = {5}, number = {2}, pages = {157--166}, year = {1994}
}

@inproceedings{sutskever2014,
  author = {Sutskever, Ilya and Vinyals, Oriol and Le, Quoc V.},
  title = {Sequence to Sequence Learning with Neural Networks},
  booktitle = {Advances in Neural Information Processing Systems (NeurIPS)},
  volume = {27}, year = {2014}
}

@inproceedings{clark2019,
  author = {Clark, Kevin and Khandelwal, Urvashi and Levy, Omer and Manning, Christopher D.},
  title = {What Does {BERT} Look At? An Analysis of {BERT}'s Attention},
  booktitle = {Proceedings of the 2019 ACL Workshop BlackboxNLP},
  pages = {276--286}, year = {2019}
}

@inproceedings{voita2019,
  author = {Voita, Elena and Talbot, David and Moiseev, Fedor and Sennrich, Rico and Titov, Ivan},
  title = {Analyzing Multi-Head Self-Attention: Specialized Heads Do the Heavy Lifting, the Rest Can Be Pruned},
  booktitle = {Proceedings of the 57th Annual Meeting of the Association for Computational Linguistics (ACL)},
  pages = {5797--5808}, year = {2019}
}

@inproceedings{dong2021,
  author = {Dong, Yihe and Cordonnier, Jean-Baptiste and Loukas, Andreas},
  title = {Attention Is Not All You Need: Pure Attention Loses Rank Doubly Exponentially with Depth},
  booktitle = {Proceedings of the 38th International Conference on Machine Learning (ICML)},
  series = {PMLR}, volume = {139}, pages = {2793--2803}, year = {2021}
}

@inproceedings{dao2022,
  author = {Dao, Tri and Fu, Daniel Y. and Ermon, Stefano and Rudra, Atri and R{\'e}, Christopher},
  title = {{FlashAttention}: Fast and Memory-Efficient Exact Attention with {IO}-Awareness},
  booktitle = {Advances in Neural Information Processing Systems (NeurIPS)},
  volume = {35}, year = {2022}
}

@inproceedings{shaw2018,
  author = {Shaw, Peter and Uszkoreit, Jakob and Vaswani, Ashish},
  title = {Self-Attention with Relative Position Representations},
  booktitle = {Proceedings of NAACL-HLT 2018, Volume 2 (Short Papers)},
  pages = {464--468}, year = {2018}
}

@article{su2024,
  author = {Su, Jianlin and Ahmed, Murtadha and Lu, Yu and Pan, Shengfeng and Bo, Wen and Liu, Yunfeng},
  title = {{RoFormer}: Enhanced Transformer with Rotary Position Embedding},
  journal = {Neurocomputing}, volume = {568}, pages = {127063}, year = {2024},
  eprint = {2104.09864}, archivePrefix = {arXiv}
}

@inproceedings{devlin2019,
  author = {Devlin, Jacob and Chang, Ming-Wei and Lee, Kenton and Toutanova, Kristina},
  title = {{BERT}: Pre-training of Deep Bidirectional Transformers for Language Understanding},
  booktitle = {Proceedings of NAACL-HLT 2019},
  pages = {4171--4186}, year = {2019}
}

@techreport{radford2018,
  author = {Radford, Alec and Narasimhan, Karthik and Salimans, Tim and Sutskever, Ilya},
  title = {Improving Language Understanding by Generative Pre-Training},
  institution = {OpenAI}, year = {2018}
}

@article{raffel2020,
  author = {Raffel, Colin and Shazeer, Noam and Roberts, Adam and Lee, Katherine and Narang, Sharan and Matena, Michael and Zhou, Yanqi and Li, Wei and Liu, Peter J.},
  title = {Exploring the Limits of Transfer Learning with a Unified Text-to-Text Transformer},
  journal = {Journal of Machine Learning Research},
  volume = {21}, number = {140}, pages = {1--67}, year = {2020}
}

@inproceedings{lewis2020bart,
  author = {Lewis, Mike and Liu, Yinhan and Goyal, Naman and Ghazvininejad, Marjan and Mohamed, Abdelrahman and Levy, Omer and Stoyanov, Veselin and Zettlemoyer, Luke},
  title = {{BART}: Denoising Sequence-to-Sequence Pre-training for Natural Language Generation, Translation, and Comprehension},
  booktitle = {Proceedings of the 58th Annual Meeting of the Association for Computational Linguistics (ACL)},
  pages = {7871--7880}, year = {2020}
}

@inproceedings{abnar2020,
  author = {Abnar, Samira and Zuidema, Willem},
  title = {Quantifying Attention Flow in Transformers},
  booktitle = {Proceedings of the 58th Annual Meeting of the Association for Computational Linguistics (ACL)},
  pages = {4190--4197}, year = {2020}
}

@inproceedings{jain2019,
  author = {Jain, Sarthak and Wallace, Byron C.},
  title = {Attention Is Not Explanation},
  booktitle = {Proceedings of NAACL-HLT 2019},
  pages = {3543--3556}, year = {2019}
}

@inproceedings{wiegreffe2019,
  author = {Wiegreffe, Sarah and Pinter, Yuval},
  title = {Attention Is Not Not Explanation},
  booktitle = {Proceedings of EMNLP-IJCNLP 2019},
  pages = {11--20}, year = {2019}
}

@inproceedings{press2022,
  author = {Press, Ofir and Smith, Noah A. and Lewis, Mike},
  title = {Train Short, Test Long: Attention with Linear Biases Enables Input Length Extrapolation},
  booktitle = {International Conference on Learning Representations (ICLR)},
  year = {2022}, eprint = {2108.12409}, archivePrefix = {arXiv}
}

@inproceedings{dai2019,
  author = {Dai, Zihang and Yang, Zhilin and Yang, Yiming and Carbonell, Jaime and Le, Quoc V. and Salakhutdinov, Ruslan},
  title = {Transformer-{XL}: Attentive Language Models beyond a Fixed-Length Context},
  booktitle = {Proceedings of the 57th Annual Meeting of the Association for Computational Linguistics (ACL)},
  pages = {2978--2988}, year = {2019}
}

@inproceedings{vig2019,
  author = {Vig, Jesse},
  title = {A Multiscale Visualization of Attention in the Transformer Model},
  booktitle = {Proceedings of the 57th Annual Meeting of the ACL: System Demonstrations},
  pages = {37--42}, year = {2019}
}

@techreport{radford2019,
  author = {Radford, Alec and Wu, Jeffrey and Child, Rewon and Luan, David and Amodei, Dario and Sutskever, Ilya},
  title = {Language Models Are Unsupervised Multitask Learners},
  institution = {OpenAI}, year = {2019}
}

@inproceedings{brown2020,
  author = {Brown, Tom B. and Mann, Benjamin and Ryder, Nick and Subbiah, Melanie and others},
  title = {Language Models Are Few-Shot Learners},
  booktitle = {Advances in Neural Information Processing Systems (NeurIPS)},
  volume = {33}, pages = {1877--1901}, year = {2020}
}

@misc{touvron2023,
  author = {Touvron, Hugo and Lavril, Thibaut and Izacard, Gautier and others},
  title = {{LLaMA}: Open and Efficient Foundation Language Models},
  year = {2023}, eprint = {2302.13971}, archivePrefix = {arXiv}
}

@inproceedings{xiong2020,
  author = {Xiong, Ruibin and Yang, Yunchang and He, Di and Zheng, Kai and Zheng, Shuxin and Xing, Chen and Zhang, Huishuai and Lan, Yanyan and Wang, Liwei and Liu, Tie-Yan},
  title = {On Layer Normalization in the Transformer Architecture},
  booktitle = {Proceedings of the 37th International Conference on Machine Learning (ICML)},
  series = {PMLR}, volume = {119}, pages = {10524--10533}, year = {2020}
}

@inproceedings{peters2018,
  author = {Peters, Matthew E. and Neumann, Mark and Iyyer, Mohit and Gardner, Matt and Clark, Christopher and Lee, Kenton and Zettlemoyer, Luke},
  title = {Deep Contextualized Word Representations},
  booktitle = {Proceedings of NAACL-HLT 2018},
  pages = {2227--2237}, year = {2018}
}

@inproceedings{reimers2019,
  author = {Reimers, Nils and Gurevych, Iryna},
  title = {Sentence-{BERT}: Sentence Embeddings using {S}iamese {BERT}-Networks},
  booktitle = {Proceedings of EMNLP-IJCNLP 2019},
  pages = {3982--3992}, year = {2019}
}

@inproceedings{schulman2016,
  author = {Schulman, John and Moritz, Philipp and Levine, Sergey and Jordan, Michael and Abbeel, Pieter},
  title = {High-Dimensional Continuous Control Using Generalized Advantage Estimation},
  booktitle = {International Conference on Learning Representations (ICLR)},
  year = {2016}, eprint = {1506.02438}, archivePrefix = {arXiv}
}

@inproceedings{press2017,
  author = {Press, Ofir and Wolf, Lior},
  title = {Using the Output Embedding to Improve Language Models},
  booktitle = {Proceedings of the 15th Conference of the European Chapter of the ACL (EACL)},
  pages = {157--163}, year = {2017}
}

@inproceedings{ouyang2022,
  author = {Ouyang, Long and Wu, Jeffrey and Jiang, Xu and others},
  title = {Training Language Models to Follow Instructions with Human Feedback},
  booktitle = {Advances in Neural Information Processing Systems (NeurIPS)},
  volume = {35}, pages = {27730--27744}, year = {2022}
}

@inproceedings{christiano2017,
  author = {Christiano, Paul F. and Leike, Jan and Brown, Tom and Martic, Miljan and Legg, Shane and Amodei, Dario},
  title = {Deep Reinforcement Learning from Human Preferences},
  booktitle = {Advances in Neural Information Processing Systems (NeurIPS)},
  volume = {30}, year = {2017}
}

@misc{schulman2017,
  author = {Schulman, John and Wolski, Filip and Dhariwal, Prafulla and Radford, Alec and Klimov, Oleg},
  title = {Proximal Policy Optimization Algorithms},
  year = {2017}, eprint = {1707.06347}, archivePrefix = {arXiv}
}

@article{bradley1952,
  author = {Bradley, Ralph Allan and Terry, Milton E.},
  title = {Rank Analysis of Incomplete Block Designs: I. The Method of Paired Comparisons},
  journal = {Biometrika}, volume = {39}, number = {3/4}, pages = {324--345}, year = {1952}
}

@inproceedings{lan2020,
  author = {Lan, Zhenzhong and Chen, Mingda and Goodman, Sebastian and Gimpel, Kevin and Sharma, Piyush and Soricut, Radu},
  title = {{ALBERT}: A Lite {BERT} for Self-supervised Learning of Language Representations},
  booktitle = {International Conference on Learning Representations (ICLR)},
  year = {2020}
}

@inproceedings{ethayarajh2019,
  author = {Ethayarajh, Kawin},
  title = {How Contextual Are Contextualized Word Representations? Comparing the Geometry of {BERT}, {ELMo}, and {GPT-2} Embeddings},
  booktitle = {Proceedings of EMNLP-IJCNLP 2019},
  pages = {55--65}, year = {2019}
}

@misc{kaplan2020,
  author = {Kaplan, Jared and McCandlish, Sam and Henighan, Tom and Brown, Tom B. and Chess, Benjamin and Child, Rewon and Gray, Scott and Radford, Alec and Wu, Jeffrey and Amodei, Dario},
  title = {Scaling Laws for Neural Language Models},
  year = {2020}, eprint = {2001.08361}, archivePrefix = {arXiv}
}

@inproceedings{hoffmann2022,
  author = {Hoffmann, Jordan and Borgeaud, Sebastian and Mensch, Arthur and others},
  title = {Training Compute-Optimal Large Language Models},
  booktitle = {Advances in Neural Information Processing Systems (NeurIPS)},
  volume = {35}, year = {2022}
}

@article{harnad1990,
  author = {Harnad, Stevan},
  title = {The Symbol Grounding Problem},
  journal = {Physica D: Nonlinear Phenomena},
  volume = {42}, number = {1--3}, pages = {335--346}, year = {1990}
}

@article{caliskan2017,
  author = {Caliskan, Aylin and Bryson, Joanna J. and Narayanan, Arvind},
  title = {Semantics Derived Automatically from Language Corpora Contain Human-like Biases},
  journal = {Science}, volume = {356}, number = {6334}, pages = {183--186}, year = {2017}
}

@inproceedings{manakul2023,
  author = {Manakul, Potsawee and Liusie, Adian and Gales, Mark J. F.},
  title = {{SelfCheckGPT}: Zero-Resource Black-Box Hallucination Detection for Generative Large Language Models},
  booktitle = {Proceedings of EMNLP 2023},
  pages = {9004--9017}, year = {2023}
}

@misc{chen2023pi,
  author = {Chen, Shouyuan and Wong, Sherman and Chen, Liangjian and Tian, Yuandong},
  title = {Extending Context Window of Large Language Models via Positional Interpolation},
  year = {2023}, eprint = {2306.15595}, archivePrefix = {arXiv}
}

@article{wei2022emergent,
  author = {Wei, Jason and Tay, Yi and Bommasani, Rishi and others},
  title = {Emergent Abilities of Large Language Models},
  journal = {Transactions on Machine Learning Research}, year = {2022}
}

@inproceedings{shokri2017,
  author = {Shokri, Reza and Stronati, Marco and Song, Congzheng and Shmatikov, Vitaly},
  title = {Membership Inference Attacks against Machine Learning Models},
  booktitle = {IEEE Symposium on Security and Privacy (S\&P)},
  pages = {3--18}, year = {2017}
}

@inproceedings{carlini2021,
  author = {Carlini, Nicholas and Tram{\`e}r, Florian and Wallace, Eric and others},
  title = {Extracting Training Data from Large Language Models},
  booktitle = {30th USENIX Security Symposium},
  pages = {2633--2650}, year = {2021}
}

@misc{perez2022ignore,
  author = {Perez, F{\'a}bio and Ribeiro, Ian},
  title = {Ignore Previous Prompt: Attack Techniques for Language Models},
  year = {2022}, eprint = {2211.09527}, archivePrefix = {arXiv}
}

@article{ji2023,
  author = {Ji, Ziwei and Lee, Nayeon and Frieske, Rita and others},
  title = {Survey of Hallucination in Natural Language Generation},
  journal = {ACM Computing Surveys}, volume = {55}, number = {12}, pages = {1--38}, year = {2023}
}

@inproceedings{bender2021,
  author = {Bender, Emily M. and Gebru, Timnit and McMillan-Major, Angelina and Shmitchell, Shmargaret},
  title = {On the Dangers of Stochastic Parrots: Can Language Models Be Too Big?},
  booktitle = {Proceedings of the ACM Conference on Fairness, Accountability, and Transparency (FAccT)},
  pages = {610--623}, year = {2021}
}

@misc{peng2023yarn,
  author = {Peng, Bowen and Quesnelle, Jeffrey and Fan, Honglu and Shippole, Enrico},
  title = {{YaRN}: Efficient Context Window Extension of Large Language Models},
  year = {2023}, eprint = {2309.00071}, archivePrefix = {arXiv}
}

@misc{beltagy2020,
  author = {Beltagy, Iz and Peters, Matthew E. and Cohan, Arman},
  title = {Longformer: The Long-Document Transformer},
  year = {2020}, eprint = {2004.05150}, archivePrefix = {arXiv}
}

@misc{jiang2023mistral,
  author = {Jiang, Albert Q. and Sablayrolles, Alexandre and Mensch, Arthur and others},
  title = {Mistral {7B}},
  year = {2023}, eprint = {2310.06825}, archivePrefix = {arXiv}
}

@inproceedings{holtzman2020,
  author = {Holtzman, Ari and Buys, Jan and Du, Li and Forbes, Maxwell and Choi, Yejin},
  title = {The Curious Case of Neural Text Degeneration},
  booktitle = {International Conference on Learning Representations (ICLR)},
  year = {2020}, eprint = {1904.09751}, archivePrefix = {arXiv}
}

@inproceedings{su2022contrastive,
  author = {Su, Yixuan and Lan, Tian and Wang, Yan and Yogatama, Dani and Kong, Lingpeng and Collier, Nigel},
  title = {A Contrastive Framework for Neural Text Generation},
  booktitle = {Advances in Neural Information Processing Systems (NeurIPS)},
  volume = {35}, year = {2022}
}

@inproceedings{fan2018,
  author = {Fan, Angela and Lewis, Mike and Dauphin, Yann},
  title = {Hierarchical Neural Story Generation},
  booktitle = {Proceedings of the 56th Annual Meeting of the ACL},
  pages = {889--898}, year = {2018}
}

@inproceedings{vijayakumar2018,
  author = {Vijayakumar, Ashwin K. and Cogswell, Michael and Selvaraju, Ramprasaath R. and Sun, Qing and Lee, Stefan and Crandall, David and Batra, Dhruv},
  title = {Diverse Beam Search for Improved Description of Complex Scenes},
  booktitle = {Proceedings of the AAAI Conference on Artificial Intelligence},
  volume = {32}, year = {2018}
}

@misc{wu2016gnmt,
  author = {Wu, Yonghui and Schuster, Mike and Chen, Zhifeng and others},
  title = {Google's Neural Machine Translation System: Bridging the Gap between Human and Machine Translation},
  year = {2016}, eprint = {1609.08144}, archivePrefix = {arXiv}
}

@misc{keskar2019,
  author = {Keskar, Nitish Shirish and McCann, Bryan and Varshney, Lav R. and Xiong, Caiming and Socher, Richard},
  title = {{CTRL}: A Conditional Transformer Language Model for Controllable Generation},
  year = {2019}, eprint = {1909.05858}, archivePrefix = {arXiv}
}

@article{meister2023,
  author = {Meister, Clara and Pimentel, Tiago and Wiher, Gian and Cotterell, Ryan},
  title = {Locally Typical Sampling},
  journal = {Transactions of the Association for Computational Linguistics},
  volume = {11}, pages = {102--121}, year = {2023}
}

@inproceedings{welleck2020,
  author = {Welleck, Sean and Kulikov, Ilia and Roller, Stephen and Dinan, Emily and Cho, Kyunghyun and Weston, Jason},
  title = {Neural Text Generation with Unlikelihood Training},
  booktitle = {International Conference on Learning Representations (ICLR)},
  year = {2020}
}

@inproceedings{beyer1999,
  author = {Beyer, Kevin and Goldstein, Jonathan and Ramakrishnan, Raghu and Shaft, Uri},
  title = {When Is ``Nearest Neighbor'' Meaningful?},
  booktitle = {Database Theory --- ICDT'99},
  series = {Lecture Notes in Computer Science}, volume = {1540},
  pages = {217--235}, year = {1999}
}

@article{malkov2020,
  author = {Malkov, Yu. A. and Yashunin, D. A.},
  title = {Efficient and Robust Approximate Nearest Neighbor Search Using Hierarchical Navigable Small World Graphs},
  journal = {IEEE Transactions on Pattern Analysis and Machine Intelligence},
  volume = {42}, number = {4}, pages = {824--836}, year = {2020}
}

@inproceedings{indyk1998,
  author = {Indyk, Piotr and Motwani, Rajeev},
  title = {Approximate Nearest Neighbors: Towards Removing the Curse of Dimensionality},
  booktitle = {Proceedings of the 30th Annual ACM Symposium on Theory of Computing (STOC)},
  pages = {604--613}, year = {1998}
}

@inproceedings{charikar2002,
  author = {Charikar, Moses S.},
  title = {Similarity Estimation Techniques from Rounding Algorithms},
  booktitle = {Proceedings of the 34th Annual ACM Symposium on Theory of Computing (STOC)},
  pages = {380--388}, year = {2002}
}

@article{jegou2011,
  author = {J{\'e}gou, Herv{\'e} and Douze, Matthijs and Schmid, Cordelia},
  title = {Product Quantization for Nearest Neighbor Search},
  journal = {IEEE Transactions on Pattern Analysis and Machine Intelligence},
  volume = {33}, number = {1}, pages = {117--128}, year = {2011}
}

@article{johnson2019,
  author = {Johnson, Jeff and Douze, Matthijs and J{\'e}gou, Herv{\'e}},
  title = {Billion-Scale Similarity Search with {GPUs}},
  journal = {IEEE Transactions on Big Data},
  volume = {7}, number = {3}, pages = {535--547}, year = {2019}
}

@article{pugh1990,
  author = {Pugh, William},
  title = {Skip Lists: A Probabilistic Alternative to Balanced Trees},
  journal = {Communications of the ACM},
  volume = {33}, number = {6}, pages = {668--676}, year = {1990}
}

@article{aumuller2020,
  author = {Aum{\"u}ller, Martin and Bernhardsson, Erik and Faithfull, Alexander},
  title = {{ANN-Benchmarks}: A Benchmarking Tool for Approximate Nearest Neighbor Algorithms},
  journal = {Information Systems}, volume = {87}, pages = {101374}, year = {2020}
}

@inproceedings{xie2022,
  author = {Xie, Sang Michael and Raghunathan, Aditi and Liang, Percy and Ma, Tengyu},
  title = {An Explanation of In-context Learning as Implicit {B}ayesian Inference},
  booktitle = {International Conference on Learning Representations (ICLR)},
  year = {2022}, eprint = {2111.02080}, archivePrefix = {arXiv}
}

@inproceedings{vonoswald2023,
  author = {von Oswald, Johannes and Niklasson, Eyvind and Randazzo, Ettore and Sacramento, Jo{\~a}o and Mordvintsev, Alexander and Zhmoginov, Andrey and Vladymyrov, Max},
  title = {Transformers Learn In-Context by Gradient Descent},
  booktitle = {Proceedings of the 40th International Conference on Machine Learning (ICML)},
  series = {PMLR}, volume = {202}, pages = {35151--35174}, year = {2023}
}

@inproceedings{dai2023,
  author = {Dai, Damai and Sun, Yutao and Dong, Li and Hao, Yaru and Ma, Shuming and Sui, Zhifang and Wei, Furu},
  title = {Why Can {GPT} Learn In-Context? Language Models Secretly Perform Gradient Descent as Meta-Optimizers},
  booktitle = {Findings of the Association for Computational Linguistics: ACL 2023},
  pages = {4005--4019}, year = {2023},
  doi = {10.18653/v1/2023.findings-acl.247},
  url = {https://aclanthology.org/2023.findings-acl.247/}
}

@inproceedings{wei2022cot,
  author = {Wei, Jason and Wang, Xuezhi and Schuurmans, Dale and Bosma, Maarten and Ichter, Brian and Xia, Fei and Chi, Ed and Le, Quoc and Zhou, Denny},
  title = {Chain-of-Thought Prompting Elicits Reasoning in Large Language Models},
  booktitle = {Advances in Neural Information Processing Systems (NeurIPS)},
  volume = {35}, year = {2022}
}

@inproceedings{kojima2022,
  author = {Kojima, Takeshi and Gu, Shixiang Shane and Reid, Machel and Matsuo, Yutaka and Iwasawa, Yusuke},
  title = {Large Language Models Are Zero-Shot Reasoners},
  booktitle = {Advances in Neural Information Processing Systems (NeurIPS)},
  volume = {35}, year = {2022}
}

@inproceedings{wang2023sc,
  author = {Wang, Xuezhi and Wei, Jason and Schuurmans, Dale and Le, Quoc and Chi, Ed and Narang, Sharan and Chowdhery, Aakanksha and Zhou, Denny},
  title = {Self-Consistency Improves Chain of Thought Reasoning in Language Models},
  booktitle = {International Conference on Learning Representations (ICLR)},
  year = {2023}, eprint = {2203.11171}, archivePrefix = {arXiv}
}

@inproceedings{yao2023tot,
  author = {Yao, Shunyu and Yu, Dian and Zhao, Jeffrey and Shafran, Izhak and Griffiths, Thomas L. and Cao, Yuan and Narasimhan, Karthik},
  title = {Tree of Thoughts: Deliberate Problem Solving with Large Language Models},
  booktitle = {Advances in Neural Information Processing Systems (NeurIPS)},
  volume = {36}, year = {2023}
}

@inproceedings{besta2024,
  author = {Besta, Maciej and Blach, Nils and Kubicek, Ales and others},
  title = {Graph of Thoughts: Solving Elaborate Problems with Large Language Models},
  booktitle = {Proceedings of the AAAI Conference on Artificial Intelligence},
  volume = {38}, number = {16}, pages = {17682--17690}, year = {2024}
}

@inproceedings{press2023,
  author = {Press, Ofir and Zhang, Muru and Min, Sewon and Schmidt, Ludwig and Smith, Noah A. and Lewis, Mike},
  title = {Measuring and Narrowing the Compositionality Gap in Language Models},
  booktitle = {Findings of the Association for Computational Linguistics: EMNLP 2023},
  pages = {5687--5711}, year = {2023}
}

@inproceedings{wang2023ps,
  author = {Wang, Lei and Xu, Wanyu and Lan, Yihuai and Hu, Zhiqiang and Lan, Yunshi and Lee, Roy Ka-Wei and Lim, Ee-Peng},
  title = {Plan-and-Solve Prompting: Improving Zero-Shot Chain-of-Thought Reasoning by Large Language Models},
  booktitle = {Proceedings of the 61st Annual Meeting of the ACL},
  pages = {2609--2634}, year = {2023}
}

@inproceedings{yao2023react,
  author = {Yao, Shunyu and Zhao, Jeffrey and Yu, Dian and Du, Nan and Shafran, Izhak and Narasimhan, Karthik and Cao, Yuan},
  title = {{ReAct}: Synergizing Reasoning and Acting in Language Models},
  booktitle = {International Conference on Learning Representations (ICLR)},
  year = {2023}, eprint = {2210.03629}, archivePrefix = {arXiv}
}

@book{condorcet1785,
  author = {de Condorcet, Marquis},
  title = {Essai sur l'application de l'analyse {\`a} la probabilit{\'e} des d{\'e}cisions rendues {\`a} la pluralit{\'e} des voix},
  publisher = {Imprimerie Royale}, address = {Paris}, year = {1785}
}

@misc{reynolds2021,
  author = {Reynolds, Laria and McDonell, Kyle},
  title = {Prompt Programming for Large Language Models: Beyond the Few-Shot Paradigm},
  year = {2021}, eprint = {2102.07350}, archivePrefix = {arXiv}
}

@inproceedings{zhou2023ltm,
  author = {Zhou, Denny and Sch{\"a}rli, Nathanael and Hou, Le and others},
  title = {Least-to-Most Prompting Enables Complex Reasoning in Large Language Models},
  booktitle = {International Conference on Learning Representations (ICLR)},
  year = {2023}
}

@inproceedings{min2022,
  author = {Min, Sewon and Lyu, Xinxi and Holtzman, Ari and Artetxe, Mikel and Lewis, Mike and Hajishirzi, Hannaneh and Zettlemoyer, Luke},
  title = {Rethinking the Role of Demonstrations: What Makes In-Context Learning Work?},
  booktitle = {Proceedings of EMNLP 2022},
  pages = {11048--11064}, year = {2022}
}

@misc{sahoo2024,
  author = {Sahoo, Pranab and Singh, Ayush Kumar and Saha, Sriparna and Jain, Vinija and Mondal, Samrat and Chadha, Aman},
  title = {A Systematic Survey of Prompt Engineering in Large Language Models: Techniques and Applications},
  year = {2024}, eprint = {2402.07927}, archivePrefix = {arXiv}
}

@inproceedings{lewis2020rag,
  author = {Lewis, Patrick and Perez, Ethan and Piktus, Aleksandra and others},
  title = {Retrieval-Augmented Generation for Knowledge-Intensive {NLP} Tasks},
  booktitle = {Advances in Neural Information Processing Systems (NeurIPS)},
  volume = {33}, pages = {9459--9474}, year = {2020}
}

@inproceedings{gao2023hyde,
  author = {Gao, Luyu and Ma, Xueguang and Lin, Jimmy and Callan, Jamie},
  title = {Precise Zero-Shot Dense Retrieval without Relevance Labels},
  booktitle = {Proceedings of the 61st Annual Meeting of the ACL},
  pages = {1762--1777}, year = {2023}
}

@inproceedings{asai2024,
  author = {Asai, Akari and Wu, Zeqiu and Wang, Yizhong and Sil, Avirup and Hajishirzi, Hannaneh},
  title = {{Self-RAG}: Learning to Retrieve, Generate, and Critique through Self-Reflection},
  booktitle = {International Conference on Learning Representations (ICLR)},
  year = {2024}, eprint = {2310.11511}, archivePrefix = {arXiv}
}

@misc{yan2024,
  author = {Yan, Shi-Qi and Gu, Jia-Chen and Zhu, Yun and Ling, Zhen-Hua},
  title = {Corrective Retrieval Augmented Generation},
  year = {2024}, eprint = {2401.15884}, archivePrefix = {arXiv}
}

@inproceedings{guu2020,
  author = {Guu, Kelvin and Lee, Kenton and Tung, Zora and Pasupat, Panupong and Chang, Ming-Wei},
  title = {{REALM}: Retrieval-Augmented Language Model Pre-Training},
  booktitle = {Proceedings of the 37th International Conference on Machine Learning (ICML)},
  series = {PMLR}, volume = {119}, pages = {3929--3938}, year = {2020}
}

@inproceedings{izacard2021,
  author = {Izacard, Gautier and Grave, Edouard},
  title = {Leveraging Passage Retrieval with Generative Models for Open Domain Question Answering},
  booktitle = {Proceedings of the 16th Conference of the European Chapter of the ACL (EACL)},
  pages = {874--880}, year = {2021}
}

@misc{gao2023survey,
  author = {Gao, Yunfan and Xiong, Yun and Gao, Xinyu and others},
  title = {Retrieval-Augmented Generation for Large Language Models: A Survey},
  year = {2023}, eprint = {2312.10997}, archivePrefix = {arXiv}
}

@inproceedings{borgeaud2022,
  author = {Borgeaud, Sebastian and Mensch, Arthur and Hoffmann, Jordan and others},
  title = {Improving Language Models by Retrieving from Trillions of Tokens},
  booktitle = {Proceedings of the 39th International Conference on Machine Learning (ICML)},
  series = {PMLR}, volume = {162}, pages = {2206--2240}, year = {2022}
}

@inbook{mccloskey1989,
  author = {McCloskey, Michael and Cohen, Neal J.},
  title = {Catastrophic Interference in Connectionist Networks: The Sequential Learning Problem},
  booktitle = {The Psychology of Learning and Motivation},
  volume = {24}, publisher = {Academic Press}, pages = {109--165}, year = {1989}
}

@article{robertson2009,
  author = {Robertson, Stephen and Zaragoza, Hugo},
  title = {The Probabilistic Relevance Framework: {BM25} and Beyond},
  journal = {Foundations and Trends in Information Retrieval},
  volume = {3}, number = {4}, pages = {333--389}, year = {2009}
}

@inproceedings{karpukhin2020,
  author = {Karpukhin, Vladimir and O{\u{g}}uz, Barlas and Min, Sewon and Lewis, Patrick and Wu, Ledell and Edunov, Sergey and Chen, Danqi and Yih, Wen-tau},
  title = {Dense Passage Retrieval for Open-Domain Question Answering},
  booktitle = {Proceedings of EMNLP 2020},
  pages = {6769--6781}, year = {2020}
}

@inproceedings{formal2021splade,
  author = {Formal, Thibault and Piwowarski, Benjamin and Clinchant, St{\'e}phane},
  title = {{SPLADE}: Sparse Lexical and Expansion Model for First Stage Ranking},
  booktitle = {Proceedings of the 44th International ACM SIGIR Conference on Research and Development in Information Retrieval},
  pages = {2288--2292}, year = {2021}
}

@misc{formal2021spladev2,
  author = {Formal, Thibault and Lassance, Carlos and Piwowarski, Benjamin and Clinchant, St{\'e}phane},
  title = {{SPLADE} v2: Sparse Lexical and Expansion Model for Information Retrieval},
  year = {2021}, eprint = {2109.10086}, archivePrefix = {arXiv}
}

@inproceedings{khattab2020,
  author = {Khattab, Omar and Zaharia, Matei},
  title = {{ColBERT}: Efficient and Effective Passage Search via Contextualized Late Interaction over {BERT}},
  booktitle = {Proceedings of the 43rd International ACM SIGIR Conference on Research and Development in Information Retrieval},
  pages = {39--48}, year = {2020}
}

@inproceedings{cormack2009,
  author = {Cormack, Gordon V. and Clarke, Charles L. A. and Buettcher, Stefan},
  title = {Reciprocal Rank Fusion Outperforms {C}ondorcet and Individual Rank Learning Methods},
  booktitle = {Proceedings of the 32nd International ACM SIGIR Conference on Research and Development in Information Retrieval},
  pages = {758--759}, year = {2009}
}

@article{robertson1976,
  author = {Robertson, Stephen E. and Sparck Jones, Karen},
  title = {Relevance Weighting of Search Terms},
  journal = {Journal of the American Society for Information Science},
  volume = {27}, number = {3}, pages = {129--146}, year = {1976}
}

@inproceedings{santhanam2022,
  author = {Santhanam, Keshav and Khattab, Omar and Saad-Falcon, Jon and Potts, Christopher and Zaharia, Matei},
  title = {{ColBERTv2}: Effective and Efficient Retrieval via Lightweight Late Interaction},
  booktitle = {Proceedings of NAACL 2022},
  pages = {3715--3734}, year = {2022}
}

@inproceedings{chan2024cag,
  author = {Chan, Brian J. and Chen, Chao-Ting and Cheng, Jui-Hung and Huang, Hen-Hsen},
  title = {Don't Do {RAG}: When Cache-Augmented Generation Is All You Need for Knowledge Tasks},
  booktitle = {Companion Proceedings of the ACM on Web Conference 2025},
  pages = {893--897}, year = {2025},
  doi = {10.1145/3701716.3715490},
  url = {https://doi.org/10.1145/3701716.3715490}
}

@misc{liang2024kag,
  author = {Liang, Lei and Sun, Mengshu and Gui, Zhengke and others},
  title = {{KAG}: Boosting {LLMs} in Professional Domains via Knowledge Augmented Generation},
  year = {2024}, eprint = {2409.13731}, archivePrefix = {arXiv}
}

@misc{edge2024,
  author = {Edge, Darren and Trinh, Ha and Cheng, Newman and Bradley, Joshua and Chao, Alex and Mody, Apurva and Truitt, Steven and Larson, Jonathan},
  title = {From Local to Global: A Graph {RAG} Approach to Query-Focused Summarization},
  year = {2024}, eprint = {2404.16130}, archivePrefix = {arXiv}
}

@inproceedings{thakur2021,
  author = {Thakur, Nandan and Reimers, Nils and R{\"u}ckl{\'e}, Andreas and Srivastava, Abhishek and Gurevych, Iryna},
  title = {{BEIR}: A Heterogeneous Benchmark for Zero-shot Evaluation of Information Retrieval Models},
  booktitle = {NeurIPS Datasets and Benchmarks Track},
  year = {2021}
}

@inproceedings{muennighoff2023,
  author = {Muennighoff, Niklas and Tazi, Nouamane and Magne, Loic and Reimers, Nils},
  title = {{MTEB}: Massive Text Embedding Benchmark},
  booktitle = {Proceedings of the 17th Conference of the European Chapter of the ACL (EACL)},
  pages = {2014--2037}, year = {2023}
}

@inbook{rocchio1971,
  author = {Rocchio, Joseph J.},
  title = {Relevance Feedback in Information Retrieval},
  booktitle = {The {SMART} Retrieval System: Experiments in Automatic Document Processing},
  publisher = {Prentice-Hall}, pages = {313--323}, year = {1971}
}

@misc{nogueira2019,
  author = {Nogueira, Rodrigo and Cho, Kyunghyun},
  title = {Passage Re-ranking with {BERT}},
  year = {2019}, eprint = {1901.04085}, archivePrefix = {arXiv}
}

@article{rackauckas2024,
  author = {Rackauckas, Zackary},
  title = {{RAG-Fusion}: A New Take on Traditional {RAG}},
  journal = {International Journal on Natural Language Computing},
  volume = {13}, number = {1}, year = {2024},
  note = {Bibliographic details reported by the author's publication list; verify the journal issue independently before formal use},
  url = {https://zackrack.github.io/publications/}
}

@inproceedings{jeong2024,
  author = {Jeong, Soyeong and Baek, Jinheon and Cho, Sukmin and Hwang, Sung Ju and Park, Jong C.},
  title = {{Adaptive-RAG}: Learning to Adapt Retrieval-Augmented Large Language Models through Question Complexity},
  booktitle = {Proceedings of NAACL 2024},
  pages = {7036--7050}, year = {2024}
}

@inproceedings{xu2024recomp,
  author = {Xu, Fangyuan and Shi, Weijia and Choi, Eunsol},
  title = {{RECOMP}: Improving Retrieval-Augmented {LMs} with Compression and Selective Augmentation},
  booktitle = {International Conference on Learning Representations (ICLR)},
  year = {2024}
}

@inproceedings{ma2023rewrite,
  author = {Ma, Xinbei and Gong, Yeyun and He, Pengcheng and Zhao, Hai and Duan, Nan},
  title = {Query Rewriting in Retrieval-Augmented Large Language Models},
  booktitle = {Proceedings of EMNLP 2023},
  pages = {5303--5315}, year = {2023}
}

@inproceedings{trivedi2023,
  author = {Trivedi, Harsh and Balasubramanian, Niranjan and Khot, Tushar and Sabharwal, Ashish},
  title = {Interleaving Retrieval with Chain-of-Thought Reasoning for Knowledge-Intensive Multi-Step Questions},
  booktitle = {Proceedings of the 61st Annual Meeting of the ACL},
  pages = {10014--10037}, year = {2023}
}

@inproceedings{sarthi2024,
  author = {Sarthi, Parth and Abdullah, Salman and Tuli, Aditi and Khanna, Shubh and Goldie, Anna and Manning, Christopher D.},
  title = {{RAPTOR}: Recursive Abstractive Processing for Tree-Organized Retrieval},
  booktitle = {International Conference on Learning Representations (ICLR)},
  year = {2024}
}

@inproceedings{jiang2023flare,
  author = {Jiang, Zhengbao and Xu, Frank F. and Gao, Luyu and others},
  title = {Active Retrieval Augmented Generation},
  booktitle = {Proceedings of EMNLP 2023},
  pages = {7969--7992}, year = {2023}
}

@inproceedings{jiang2023llmlingua,
  author = {Jiang, Huiqiang and Wu, Qianhui and Lin, Chin-Yew and Yang, Yuqing and Qiu, Lili},
  title = {{LLMLingua}: Compressing Prompts for Accelerated Inference of Large Language Models},
  booktitle = {Proceedings of EMNLP 2023},
  pages = {13358--13376}, year = {2023}
}

@article{cohen1960,
  author = {Cohen, Jacob},
  title = {A Coefficient of Agreement for Nominal Scales},
  journal = {Educational and Psychological Measurement},
  volume = {20}, number = {1}, pages = {37--46}, year = {1960}
}

@article{fleiss1971,
  author = {Fleiss, Joseph L.},
  title = {Measuring Nominal Scale Agreement among Many Raters},
  journal = {Psychological Bulletin}, volume = {76}, number = {5}, pages = {378--382}, year = {1971}
}

@inproceedings{papineni2002,
  author = {Papineni, Kishore and Roukos, Salim and Ward, Todd and Zhu, Wei-Jing},
  title = {{BLEU}: A Method for Automatic Evaluation of Machine Translation},
  booktitle = {Proceedings of the 40th Annual Meeting of the ACL},
  pages = {311--318}, year = {2002}
}

@inproceedings{lin2004,
  author = {Lin, Chin-Yew},
  title = {{ROUGE}: A Package for Automatic Evaluation of Summaries},
  booktitle = {Text Summarization Branches Out},
  pages = {74--81}, year = {2004}
}

@inproceedings{banerjee2005,
  author = {Banerjee, Satanjeev and Lavie, Alon},
  title = {{METEOR}: An Automatic Metric for {MT} Evaluation with Improved Correlation with Human Judgments},
  booktitle = {Proceedings of the ACL Workshop on Intrinsic and Extrinsic Evaluation Measures for Machine Translation and/or Summarization},
  pages = {65--72}, year = {2005}
}

@inproceedings{zhang2020bertscore,
  author = {Zhang, Tianyi and Kishore, Varsha and Wu, Felix and Weinberger, Kilian Q. and Artzi, Yoav},
  title = {{BERTScore}: Evaluating Text Generation with {BERT}},
  booktitle = {International Conference on Learning Representations (ICLR)},
  year = {2020}, eprint = {1904.09675}, archivePrefix = {arXiv}
}

@misc{chen2021codex,
  author = {Chen, Mark and Tworek, Jerry and Jun, Heewoo and others},
  title = {Evaluating Large Language Models Trained on Code},
  year = {2021}, eprint = {2107.03374}, archivePrefix = {arXiv}
}

@inproceedings{wang2023selfinstruct,
  author = {Wang, Yizhong and Kordi, Yeganeh and Mishra, Swaroop and Liu, Alisa and Smith, Noah A. and Khashabi, Daniel and Hajishirzi, Hannaneh},
  title = {Self-Instruct: Aligning Language Models with Self-Generated Instructions},
  booktitle = {Proceedings of the 61st Annual Meeting of the ACL},
  pages = {13484--13508}, year = {2023}
}

@inproceedings{xu2024wizardlm,
  author = {Xu, Can and Sun, Qingfeng and Zheng, Kai and Geng, Xiubo and Zhao, Pu and Feng, Jiazhan and Tao, Chongyang and Jiang, Daxin},
  title = {{WizardLM}: Empowering Large Pre-Trained Language Models to Follow Complex Instructions},
  booktitle = {International Conference on Learning Representations (ICLR)},
  year = {2024}, eprint = {2304.12244}, archivePrefix = {arXiv}
}

@misc{bai2022cai,
  author = {Bai, Yuntao and Kadavath, Saurav and Kundu, Sandipan and others},
  title = {Constitutional {AI}: Harmlessness from {AI} Feedback},
  year = {2022}, eprint = {2212.08073}, archivePrefix = {arXiv}
}

@inproceedings{es2024ragas,
  author = {Es, Shahul and James, Jithin and Espinosa Anke, Luis and Schockaert, Steven},
  title = {{RAGAs}: Automated Evaluation of Retrieval Augmented Generation},
  booktitle = {Proceedings of the 18th Conference of the European Chapter of the ACL: System Demonstrations},
  pages = {150--158}, year = {2024}
}

@inproceedings{zheng2023judge,
  author = {Zheng, Lianmin and Chiang, Wei-Lin and Sheng, Ying and others},
  title = {Judging {LLM}-as-a-Judge with {MT-Bench} and Chatbot Arena},
  booktitle = {NeurIPS Datasets and Benchmarks Track},
  volume = {36}, year = {2023}
}

@article{landis1977,
  author = {Landis, J. Richard and Koch, Gary G.},
  title = {The Measurement of Observer Agreement for Categorical Data},
  journal = {Biometrics}, volume = {33}, number = {1}, pages = {159--174}, year = {1977}
}

@inproceedings{post2018,
  author = {Post, Matt},
  title = {A Call for Clarity in Reporting {BLEU} Scores},
  booktitle = {Proceedings of the Third Conference on Machine Translation (WMT)},
  pages = {186--191}, year = {2018}
}

@inproceedings{liu2023geval,
  author = {Liu, Yang and Iter, Dan and Xu, Yichong and Wang, Shuohang and Xu, Ruochen and Zhu, Chenguang},
  title = {{G-Eval}: {NLG} Evaluation Using {GPT-4} with Better Human Alignment},
  booktitle = {Proceedings of EMNLP 2023},
  pages = {2511--2522}, year = {2023}
}

@misc{lee2023rlaif,
  author = {Lee, Harrison and Phatale, Samrat and Mansoor, Hassan and others},
  title = {{RLAIF}: Scaling Reinforcement Learning from Human Feedback with {AI} Feedback},
  year = {2023}, eprint = {2309.00267}, archivePrefix = {arXiv}
}

@inproceedings{hendrycks2021,
  author = {Hendrycks, Dan and Burns, Collin and Basart, Steven and Zou, Andy and Mazeika, Mantas and Song, Dawn and Steinhardt, Jacob},
  title = {Measuring Massive Multitask Language Understanding},
  booktitle = {International Conference on Learning Representations (ICLR)},
  year = {2021}
}

@article{liang2023helm,
  author = {Liang, Percy and Bommasani, Rishi and Lee, Tony and others},
  title = {Holistic Evaluation of Language Models},
  journal = {Transactions on Machine Learning Research}, year = {2023}
}

@inproceedings{chiang2024arena,
  author = {Chiang, Wei-Lin and Zheng, Lianmin and Sheng, Ying and others},
  title = {Chatbot Arena: An Open Platform for Evaluating {LLMs} by Human Preference},
  booktitle = {Proceedings of the 41st International Conference on Machine Learning (ICML)},
  series = {PMLR}, volume = {235}, year = {2024}
}

@inproceedings{saadfalcon2024,
  author = {Saad-Falcon, Jon and Khattab, Omar and Potts, Christopher and Zaharia, Matei},
  title = {{ARES}: An Automated Evaluation Framework for Retrieval-Augmented Generation Systems},
  booktitle = {Proceedings of NAACL 2024},
  pages = {338--354}, year = {2024}
}

@inproceedings{kwon2023,
  author = {Kwon, Woosuk and Li, Zhuohan and Zhuang, Siyuan and others},
  title = {Efficient Memory Management for Large Language Model Serving with {PagedAttention}},
  booktitle = {Proceedings of the 29th ACM Symposium on Operating Systems Principles (SOSP)},
  pages = {611--626}, year = {2023}
}

@inproceedings{leviathan2023,
  author = {Leviathan, Yaniv and Kalman, Matan and Matias, Yossi},
  title = {Fast Inference from Transformers via Speculative Decoding},
  booktitle = {Proceedings of the 40th International Conference on Machine Learning (ICML)},
  series = {PMLR}, volume = {202}, pages = {19274--19286}, year = {2023}
}

@inproceedings{zhou2023lima,
  author = {Zhou, Chunting and Liu, Pengfei and Xu, Puxin and others},
  title = {{LIMA}: Less Is More for Alignment},
  booktitle = {Advances in Neural Information Processing Systems (NeurIPS)},
  volume = {36}, year = {2023}
}

@inproceedings{hu2022lora,
  author = {Hu, Edward J. and Shen, Yelong and Wallis, Phillip and Allen-Zhu, Zeyuan and Li, Yuanzhi and Wang, Shean and Wang, Lu and Chen, Weizhu},
  title = {{LoRA}: Low-Rank Adaptation of Large Language Models},
  booktitle = {International Conference on Learning Representations (ICLR)},
  year = {2022}, eprint = {2106.09685}, archivePrefix = {arXiv}
}

@inproceedings{aghajanyan2021,
  author = {Aghajanyan, Armen and Gupta, Sonal and Zettlemoyer, Luke},
  title = {Intrinsic Dimensionality Explains the Effectiveness of Language Model Fine-Tuning},
  booktitle = {Proceedings of ACL-IJCNLP 2021},
  pages = {7319--7328}, year = {2021}
}

@inproceedings{dettmers2023qlora,
  author = {Dettmers, Tim and Pagnoni, Artidoro and Holtzman, Ari and Zettlemoyer, Luke},
  title = {{QLoRA}: Efficient Finetuning of Quantized {LLMs}},
  booktitle = {Advances in Neural Information Processing Systems (NeurIPS)},
  volume = {36}, year = {2023}
}

@inproceedings{liu2024dora,
  author = {Liu, Shih-Yang and Wang, Chien-Yi and Yin, Hongxu and Molchanov, Pavlo and Wang, Yu-Chiang Frank and Cheng, Kwang-Ting and Chen, Min-Hung},
  title = {{DoRA}: Weight-Decomposed Low-Rank Adaptation},
  booktitle = {Proceedings of the 41st International Conference on Machine Learning (ICML)},
  series = {PMLR}, volume = {235}, year = {2024}
}

@inproceedings{hayou2024,
  author = {Hayou, Soufiane and Ghosh, Nikhil and Yu, Bin},
  title = {{LoRA+}: Efficient Low Rank Adaptation of Large Models},
  booktitle = {Proceedings of the 41st International Conference on Machine Learning (ICML)},
  series = {PMLR}, volume = {235}, year = {2024}
}

@inproceedings{zhang2023adalora,
  author = {Zhang, Qingru and Chen, Minshuo and Bukharin, Alexander and He, Pengcheng and Cheng, Yu and Chen, Weizhu and Zhao, Tuo},
  title = {Adaptive Budget Allocation for Parameter-Efficient Fine-Tuning},
  booktitle = {International Conference on Learning Representations (ICLR)},
  year = {2023}
}

@inproceedings{lester2021,
  author = {Lester, Brian and Al-Rfou, Rami and Constant, Noah},
  title = {The Power of Scale for Parameter-Efficient Prompt Tuning},
  booktitle = {Proceedings of EMNLP 2021},
  pages = {3045--3059}, year = {2021}
}

@inproceedings{li2021prefix,
  author = {Li, Xiang Lisa and Liang, Percy},
  title = {Prefix-Tuning: Optimizing Continuous Prompts for Generation},
  booktitle = {Proceedings of ACL-IJCNLP 2021},
  pages = {4582--4597}, year = {2021}
}

@inproceedings{houlsby2019,
  author = {Houlsby, Neil and Giurgiu, Andrei and Jastrzebski, Stanislaw and Morrone, Bruna and de Laroussilhe, Quentin and Gesmundo, Andrea and Attariyan, Mona and Gelly, Sylvain},
  title = {Parameter-Efficient Transfer Learning for {NLP}},
  booktitle = {Proceedings of the 36th International Conference on Machine Learning (ICML)},
  series = {PMLR}, volume = {97}, pages = {2790--2799}, year = {2019}
}

@inproceedings{liu2022ia3,
  author = {Liu, Haokun and Tam, Derek and Muqeeth, Mohammed and Mohta, Jay and Huang, Tenghao and Bansal, Mohit and Raffel, Colin},
  title = {Few-Shot Parameter-Efficient Fine-Tuning Is Better and Cheaper than In-Context Learning},
  booktitle = {Advances in Neural Information Processing Systems (NeurIPS)},
  volume = {35}, year = {2022}
}

@inproceedings{micikevicius2018,
  author = {Micikevicius, Paulius and Narang, Sharan and Alben, Jonah and others},
  title = {Mixed Precision Training},
  booktitle = {International Conference on Learning Representations (ICLR)},
  year = {2018}, eprint = {1710.03740}, archivePrefix = {arXiv}
}

@misc{chen2016ckpt,
  author = {Chen, Tianqi and Xu, Bing and Zhang, Chiyuan and Guestrin, Carlos},
  title = {Training Deep Nets with Sublinear Memory Cost},
  year = {2016}, eprint = {1604.06174}, archivePrefix = {arXiv}
}

@article{eckart1936,
  author = {Eckart, Carl and Young, Gale},
  title = {The Approximation of One Matrix by Another of Lower Rank},
  journal = {Psychometrika}, volume = {1}, number = {3}, pages = {211--218}, year = {1936}
}

@article{ding2023delta,
  author = {Ding, Ning and Qin, Yujia and Yang, Guang and others},
  title = {Parameter-Efficient Fine-Tuning of Large-Scale Pre-Trained Language Models},
  journal = {Nature Machine Intelligence}, volume = {5}, pages = {220--235}, year = {2023}
}

@inproceedings{rafailov2023dpo,
  author = {Rafailov, Rafael and Sharma, Archit and Mitchell, Eric and Ermon, Stefano and Manning, Christopher D. and Finn, Chelsea},
  title = {Direct Preference Optimization: Your Language Model Is Secretly a Reward Model},
  booktitle = {Advances in Neural Information Processing Systems (NeurIPS)},
  volume = {36}, year = {2023}
}

@misc{hinton2015,
  author = {Hinton, Geoffrey and Vinyals, Oriol and Dean, Jeff},
  title = {Distilling the Knowledge in a Neural Network},
  year = {2015}, eprint = {1503.02531}, archivePrefix = {arXiv}
}

@inproceedings{romero2015,
  author = {Romero, Adriana and Ballas, Nicolas and Kahou, Samira Ebrahimi and Chassang, Antoine and Gatta, Carlo and Bengio, Yoshua},
  title = {{FitNets}: Hints for Thin Deep Nets},
  booktitle = {International Conference on Learning Representations (ICLR)},
  year = {2015}
}

@inproceedings{park2019rkd,
  author = {Park, Wonpyo and Kim, Dongju and Lu, Yan and Cho, Minsu},
  title = {Relational Knowledge Distillation},
  booktitle = {Proceedings of the IEEE/CVF Conference on Computer Vision and Pattern Recognition (CVPR)},
  pages = {3967--3976}, year = {2019}
}

@inproceedings{sanh2020movement,
  author = {Sanh, Victor and Wolf, Thomas and Rush, Alexander M.},
  title = {Movement Pruning: Adaptive Sparsity by Fine-Tuning},
  booktitle = {Advances in Neural Information Processing Systems (NeurIPS)},
  volume = {33}, year = {2020}
}

@inproceedings{jacob2018,
  author = {Jacob, Benoit and Kligys, Skirmantas and Chen, Bo and others},
  title = {Quantization and Training of Neural Networks for Efficient Integer-Arithmetic-Only Inference},
  booktitle = {Proceedings of the IEEE Conference on Computer Vision and Pattern Recognition (CVPR)},
  pages = {2704--2713}, year = {2018}
}

@inproceedings{dettmers2022,
  author = {Dettmers, Tim and Lewis, Mike and Belkada, Younes and Zettlemoyer, Luke},
  title = {{LLM.int8()}: 8-bit Matrix Multiplication for Transformers at Scale},
  booktitle = {Advances in Neural Information Processing Systems (NeurIPS)},
  volume = {35}, year = {2022}
}

@inproceedings{frantar2023gptq,
  author = {Frantar, Elias and Ashkboos, Saleh and Hoefler, Torsten and Alistarh, Dan},
  title = {{GPTQ}: Accurate Post-Training Quantization for Generative Pre-trained Transformers},
  booktitle = {International Conference on Learning Representations (ICLR)},
  year = {2023}
}

@inproceedings{lin2024awq,
  author = {Lin, Ji and Tang, Jiaming and Tang, Haotian and Yang, Shang and Dang, Xingyu and Han, Song},
  title = {{AWQ}: Activation-aware Weight Quantization for {LLM} Compression and Acceleration},
  booktitle = {Proceedings of Machine Learning and Systems (MLSys)},
  year = {2024}
}

@inproceedings{han2016,
  author = {Han, Song and Mao, Huizi and Dally, William J.},
  title = {Deep Compression: Compressing Deep Neural Networks with Pruning, Trained Quantization and {H}uffman Coding},
  booktitle = {International Conference on Learning Representations (ICLR)},
  year = {2016}
}

@inproceedings{frankle2019,
  author = {Frankle, Jonathan and Carbin, Michael},
  title = {The Lottery Ticket Hypothesis: Finding Sparse, Trainable Neural Networks},
  booktitle = {International Conference on Learning Representations (ICLR)},
  year = {2019}
}

@misc{sanh2019distilbert,
  author = {Sanh, Victor and Debut, Lysandre and Chaumond, Julien and Wolf, Thomas},
  title = {{DistilBERT}, a Distilled Version of {BERT}: Smaller, Faster, Cheaper and Lighter},
  year = {2019}, eprint = {1910.01108}, archivePrefix = {arXiv}
}

@inproceedings{frantar2023sparsegpt,
  author = {Frantar, Elias and Alistarh, Dan},
  title = {{SparseGPT}: Massive Language Models Can Be Accurately Pruned in One-Shot},
  booktitle = {Proceedings of the 40th International Conference on Machine Learning (ICML)},
  series = {PMLR}, volume = {202}, year = {2023}
}

@article{gou2021,
  author = {Gou, Jianping and Yu, Baosheng and Maybank, Stephen J. and Tao, Dacheng},
  title = {Knowledge Distillation: A Survey},
  journal = {International Journal of Computer Vision},
  volume = {129}, pages = {1789--1819}, year = {2021}
}

@inproceedings{kim2016,
  author = {Kim, Yoon and Rush, Alexander M.},
  title = {Sequence-Level Knowledge Distillation},
  booktitle = {Proceedings of EMNLP 2016},
  pages = {1317--1327}, year = {2016}
}

@misc{anthropic2024agents,
  author = {{Anthropic}},
  title = {Building Effective Agents},
  year = {2024}, howpublished = {\url{https://www.anthropic.com/research/building-effective-agents}}
}

@misc{mcp2024,
  author = {{Anthropic}},
  title = {Model Context Protocol Specification},
  year = {2024}, howpublished = {\url{https://modelcontextprotocol.io}}
}

@book{sutton2018,
  author = {Sutton, Richard S. and Barto, Andrew G.},
  title = {Reinforcement Learning: An Introduction},
  edition = {2nd}, publisher = {MIT Press}, year = {2018}
}

@book{russell2021,
  author = {Russell, Stuart and Norvig, Peter},
  title = {Artificial Intelligence: A Modern Approach},
  edition = {4th}, publisher = {Pearson}, year = {2021}
}

@article{wang2024agents,
  author = {Wang, Lei and Ma, Chen and Feng, Xueyang and others},
  title = {A Survey on Large Language Model Based Autonomous Agents},
  journal = {Frontiers of Computer Science}, volume = {18}, number = {6}, pages = {186345}, year = {2024}
}

@misc{xi2023,
  author = {Xi, Zhiheng and Chen, Wenxiang and Guo, Xin and others},
  title = {The Rise and Potential of Large Language Model Based Agents: A Survey},
  year = {2023}, eprint = {2309.07864}, archivePrefix = {arXiv}
}

@inproceedings{schick2023,
  author = {Schick, Timo and Dwivedi-Yu, Jane and Dess{\`\i}, Roberto and others},
  title = {Toolformer: Language Models Can Teach Themselves to Use Tools},
  booktitle = {Advances in Neural Information Processing Systems (NeurIPS)},
  volume = {36}, year = {2023}
}

@article{saltzer1975,
  author = {Saltzer, Jerome H. and Schroeder, Michael D.},
  title = {The Protection of Information in Computer Systems},
  journal = {Proceedings of the IEEE}, volume = {63}, number = {9}, pages = {1278--1308}, year = {1975}
}

@misc{patil2023,
  author = {Patil, Shishir G. and Zhang, Tianjun and Wang, Xin and Gonzalez, Joseph E.},
  title = {Gorilla: Large Language Model Connected with Massive {APIs}},
  year = {2023}, eprint = {2305.15334}, archivePrefix = {arXiv}
}

@inproceedings{qin2024toolllm,
  author = {Qin, Yujia and Liang, Shihao and Ye, Yining and others},
  title = {{ToolLLM}: Facilitating Large Language Models to Master 16000+ Real-world {APIs}},
  booktitle = {International Conference on Learning Representations (ICLR)},
  year = {2024}
}

@inproceedings{greshake2023,
  author = {Greshake, Kai and Abdelnabi, Sahar and Mishra, Shailesh and Endres, Christoph and Holz, Thorsten and Fritz, Mario},
  title = {Not What You've Signed Up For: Compromising Real-World {LLM}-Integrated Applications with Indirect Prompt Injection},
  booktitle = {Proceedings of the 16th ACM Workshop on Artificial Intelligence and Security (AISec)},
  pages = {79--90}, year = {2023}
}

@inproceedings{shinn2023,
  author = {Shinn, Noah and Cassano, Federico and Gopinath, Ashwin and Narasimhan, Karthik and Yao, Shunyu},
  title = {Reflexion: Language Agents with Verbal Reinforcement Learning},
  booktitle = {Advances in Neural Information Processing Systems (NeurIPS)},
  volume = {36}, year = {2023}
}

@article{metcalfe1976,
  author = {Metcalfe, Robert M. and Boggs, David R.},
  title = {Ethernet: Distributed Packet Switching for Local Computer Networks},
  journal = {Communications of the ACM}, volume = {19}, number = {7}, pages = {395--404}, year = {1976}
}

@inproceedings{madaan2023,
  author = {Madaan, Aman and Tandon, Niket and Gupta, Prakhar and others},
  title = {Self-Refine: Iterative Refinement with Self-Feedback},
  booktitle = {Advances in Neural Information Processing Systems (NeurIPS)},
  volume = {36}, year = {2023}
}

@inproceedings{liu2024agentbench,
  author = {Liu, Xiao and Yu, Hao and Zhang, Hanchen and others},
  title = {{AgentBench}: Evaluating {LLMs} as Agents},
  booktitle = {International Conference on Learning Representations (ICLR)},
  year = {2024}
}

@book{wooldridge2009,
  author = {Wooldridge, Michael},
  title = {An Introduction to {MultiAgent} Systems},
  edition = {2nd}, publisher = {John Wiley \& Sons}, year = {2009}
}

@techreport{fipa2002,
  author = {{FIPA}},
  title = {{FIPA ACL} Message Structure Specification},
  institution = {Foundation for Intelligent Physical Agents}, number = {SC00061G}, year = {2002}
}

@misc{a2a2025,
  author = {Surapaneni, Rao and Jha, Miku and Vakoc, Michael and Segal, Todd},
  title = {Announcing the {Agent2Agent} Protocol ({A2A})},
  year = {2025},
  howpublished = {Google Developers Blog, April 9, 2025},
  url = {https://developers.googleblog.com/en/a2a-a-new-era-of-agent-interoperability/}
}

@article{dorigo1996,
  author = {Dorigo, Marco and Maniezzo, Vittorio and Colorni, Alberto},
  title = {Ant System: Optimization by a Colony of Cooperating Agents},
  journal = {IEEE Transactions on Systems, Man, and Cybernetics, Part B},
  volume = {26}, number = {1}, pages = {29--41}, year = {1996}
}

@article{nii1986,
  author = {Nii, H. Penny},
  title = {Blackboard Systems: The Blackboard Model of Problem Solving and the Evolution of Blackboard Architectures},
  journal = {AI Magazine}, volume = {7}, number = {2}, pages = {38--53}, year = {1986}
}

@article{smith1980,
  author = {Smith, Reid G.},
  title = {The Contract Net Protocol: High-Level Communication and Control in a Distributed Problem Solver},
  journal = {IEEE Transactions on Computers},
  volume = {29}, number = {12}, pages = {1104--1113}, year = {1980},
  note = {Volume designation in the journal issue: C-29}
}

@article{grasse1959,
  author = {Grass{\'e}, Pierre-Paul},
  title = {La reconstruction du nid et les coordinations interindividuelles chez Bellicositermes natalensis et Cubitermes sp.},
  journal = {Insectes Sociaux}, volume = {6}, pages = {41--80}, year = {1959}
}

@book{dorigo2004,
  author = {Dorigo, Marco and St{\"u}tzle, Thomas},
  title = {Ant Colony Optimization},
  publisher = {MIT Press}, year = {2004}
}

@article{erman1980,
  author = {Erman, Lee D. and Hayes-Roth, Frederick and Lesser, Victor R. and Reddy, D. Raj},
  title = {The {Hearsay-II} Speech-Understanding System: Integrating Knowledge to Resolve Uncertainty},
  journal = {ACM Computing Surveys}, volume = {12}, number = {2}, pages = {213--253}, year = {1980}
}

@inproceedings{wu2023autogen,
  author = {Wu, Qingyun and Bansal, Gagan and Zhang, Jieyu and others},
  title = {{AutoGen}: Enabling Next-Gen {LLM} Applications via Multi-Agent Conversation},
  booktitle = {Conference on Language Modeling (COLM)},
  year = {2024}, eprint = {2308.08155}, archivePrefix = {arXiv}
}

@inproceedings{li2023camel,
  author = {Li, Guohao and Hammoud, Hasan Abed Al Kader and Itani, Hani and Khizbullin, Dmitrii and Ghanem, Bernard},
  title = {{CAMEL}: Communicative Agents for ``Mind'' Exploration of Large Language Model Society},
  booktitle = {Advances in Neural Information Processing Systems (NeurIPS)},
  volume = {36}, year = {2023}
}

@inproceedings{hong2024metagpt,
  author = {Hong, Sirui and Zhuge, Mingchen and Chen, Jonathan and others},
  title = {{MetaGPT}: Meta Programming for a Multi-Agent Collaborative Framework},
  booktitle = {International Conference on Learning Representations (ICLR)},
  year = {2024}
}

@inproceedings{guo2024mas,
  author = {Guo, Taicheng and Chen, Xiuying and Wang, Yaqi and Chang, Ruidi and Pei, Shichao and Chawla, Nitesh V. and Wiest, Olaf and Zhang, Xiangliang},
  title = {Large Language Model Based Multi-Agents: A Survey of Progress and Challenges},
  booktitle = {Proceedings of the Thirty-Third International Joint Conference on Artificial Intelligence (IJCAI)},
  pages = {8048--8057}, year = {2024},
  doi = {10.24963/ijcai.2024/890},
  url = {https://doi.org/10.24963/ijcai.2024/890}
}

@inproceedings{du2024debate,
  author = {Du, Yilun and Li, Shuang and Torralba, Antonio and Tenenbaum, Joshua B. and Mordatch, Igor},
  title = {Improving Factuality and Reasoning in Language Models through Multiagent Debate},
  booktitle = {Proceedings of the 41st International Conference on Machine Learning (ICML)},
  series = {PMLR}, volume = {235}, year = {2024}
}

@inproceedings{perez2022redteam,
  author = {Perez, Ethan and Huang, Saffron and Song, Francis and others},
  title = {Red Teaming Language Models with Language Models},
  booktitle = {Proceedings of EMNLP 2022},
  pages = {3419--3448}, year = {2022}
}

@inproceedings{liang2024divergent,
  author = {Liang, Tian and He, Zhiwei and Jiao, Wenxiang and others},
  title = {Encouraging Divergent Thinking in Large Language Models through Multi-Agent Debate},
  booktitle = {Proceedings of EMNLP 2024},
  year = {2024}
}

@misc{ganguli2022,
  author = {Ganguli, Deep and Lovitt, Liane and Kernion, Jackson and others},
  title = {Red Teaming Language Models to Reduce Harms: Methods, Scaling Behaviors, and Lessons Learned},
  year = {2022}, eprint = {2209.07858}, archivePrefix = {arXiv}
}

@inproceedings{chan2024chateval,
  author = {Chan, Chi-Min and Chen, Weize and Su, Yusheng and Yu, Jianxuan and Xue, Wei and Zhang, Shanghang and Fu, Jie and Liu, Zhiyuan},
  title = {{ChatEval}: Towards Better {LLM}-based Evaluators through Multi-Agent Debate},
  booktitle = {International Conference on Learning Representations (ICLR)},
  year = {2024}
}

@inproceedings{park2023,
  author = {Park, Joon Sung and O'Brien, Joseph C. and Cai, Carrie J. and Morris, Meredith Ringel and Liang, Percy and Bernstein, Michael S.},
  title = {Generative Agents: Interactive Simulacra of Human Behavior},
  booktitle = {Proceedings of the 36th Annual ACM Symposium on User Interface Software and Technology (UIST)},
  year = {2023}
}

@misc{packer2023,
  author = {Packer, Charles and Wooders, Sarah and Lin, Kevin and Fang, Vivian and Patil, Shishir G. and Stoica, Ion and Gonzalez, Joseph E.},
  title = {{MemGPT}: Towards {LLMs} as Operating Systems},
  year = {2023}, eprint = {2310.08560}, archivePrefix = {arXiv}
}

@article{sumers2024,
  author = {Sumers, Theodore R. and Yao, Shunyu and Narasimhan, Karthik and Griffiths, Thomas L.},
  title = {Cognitive Architectures for Language Agents},
  journal = {Transactions on Machine Learning Research}, year = {2024},
  eprint = {2309.02427}, archivePrefix = {arXiv}
}

@misc{chhikara2025,
  author = {Chhikara, Prateek and Khant, Dev and Aryan, Saket and Singh, Taranjeet and Yadav, Deshraj},
  title = {{Mem0}: Building Production-Ready {AI} Agents with Scalable Long-Term Memory},
  year = {2025}, eprint = {2504.19413}, archivePrefix = {arXiv}
}

@misc{xu2025amem,
  author = {Xu, Wujiang and Liang, Zujie and Mei, Kai and Gao, Hang and Tan, Juntao and Zhang, Yongfeng},
  title = {{A-MEM}: Agentic Memory for {LLM} Agents},
  year = {2025}, eprint = {2502.12110}, archivePrefix = {arXiv}
}

@misc{lin2025sleep,
  author = {Lin, Kevin and Snell, Charlie and Wang, Yu and Packer, Charles and Wooders, Sarah and Stoica, Ion and Gonzalez, Joseph E.},
  title = {Sleep-time Compute: Beyond Inference Scaling at Test-time},
  year = {2025}, eprint = {2504.13171}, archivePrefix = {arXiv}
}

@incollection{tulving1972,
  author = {Tulving, Endel},
  title = {Episodic and Semantic Memory},
  booktitle = {Organization of Memory},
  editor = {Tulving, Endel and Donaldson, Wayne},
  publisher = {Academic Press}, pages = {381--403}, year = {1972}
}

@inbook{atkinson1968,
  author = {Atkinson, Richard C. and Shiffrin, Richard M.},
  title = {Human Memory: A Proposed System and Its Control Processes},
  booktitle = {The Psychology of Learning and Motivation},
  volume = {2}, publisher = {Academic Press}, pages = {89--195}, year = {1968}
}

@inbook{baddeley1974,
  author = {Baddeley, Alan D. and Hitch, Graham},
  title = {Working Memory},
  booktitle = {The Psychology of Learning and Motivation},
  volume = {8}, publisher = {Academic Press}, pages = {47--89}, year = {1974}
}

@article{zhang2024memsurvey,
  author = {Zhang, Zeyu and Bo, Xiaohe and Ma, Chen and Li, Rui and Chen, Xu and Dai, Quanyu and Zhu, Jieming and Dong, Zhenhua and Wen, Ji-Rong},
  title = {A Survey on the Memory Mechanism of Large Language Model-Based Agents},
  journal = {ACM Transactions on Information Systems},
  volume = {43}, number = {6}, pages = {1--47}, year = {2025},
  doi = {10.1145/3748302}
}

@inproceedings{zhong2024memorybank,
  author = {Zhong, Wanjun and Guo, Lianghong and Gao, Qiqi and Ye, He and Wang, Yanlin},
  title = {{MemoryBank}: Enhancing Large Language Models with Long-Term Memory},
  booktitle = {Proceedings of the AAAI Conference on Artificial Intelligence},
  volume = {38}, number = {17}, pages = {19724--19731}, year = {2024}
}
